%% file: main.tex
\PassOptionsToPackage{table}{xcolor}
\documentclass{survey}
\input{layout.tex}
\definecolor{surveyRowRule}{HTML}{B8C4CF}
\newcommand{\surveyTableEndGuard}{\noalign{\nobreak\hrule height 0pt width 0pt\relax}}
\newcommand{\surveyDatasetDate}[3]{\textbf{#1}\par\nobreak #2\nobreakspace#3}
\renewcommand{\surveyTableTitle}[2]{\multicolumn{3}{@{}p{\linewidth}@{}}{\centering\normalsize\textbf{#1.}\enspace#2\par}}
\renewcommand{\surveyTableContinuation}[2]{\multicolumn{3}{@{}p{\linewidth}@{}}{\centering\small\textbf{#1}\enspace#2\enspace(\surveyContinued)\par}}
\newcommand{\surveyRowCarry}[3]{\label{sr:#2}\ifnum\getpagerefnumber{sr:#1}=\getpagerefnumber{sr:#2}\relax\else
    {\raggedright\itshape #3\par\normalfont\itshape(continued)\par}\fi}
\ExplSyntaxOn
\cs_new_eq:NN \survey_en_original_table_style: \surveyTableType
\cs_new:Npn \survey_en_record_sep: [#1]
  {
    \noalign{
      \nobreak \vskip \dimexpr #1/2-.17pt\relax \nobreak
      {\color{surveyRowRule}\hrule height .34pt\relax}
      \penalty 0 \vskip \dimexpr #1/2-.17pt\relax
    }
  }
\cs_new_eq:NN \survey_en_original_midrule: \midrule
\cs_new:Npn \survey_en_continuation_foot:
  { \noalign{\vbox to \dimexpr\aboverulesep+\heavyrulewidth+\belowbottomsep+1pt\relax{\vfil}} }
\cs_new:Npn \survey_en_midrule: #1
  {
    \ifx #1\endfoot
      \expandafter\survey_en_continuation_foot:
    \else
      \expandafter\survey_en_original_midrule:
    \fi #1
  }
\cs_set_protected:Npn \surveyTableType
  {
    \survey_en_original_table_style:
    \cs_set_eq:NN \addlinespace \survey_en_record_sep:
    \cs_set_eq:NN \midrule \survey_en_midrule:
  }
\ExplSyntaxOff
\hypersetup{pdftitle={\surveyTitleFirst\space\surveyTitleSecond}}

\renewcommand{\refname}{References}
\usepackage{needspace}
\begin{document}
\input{sections/front.tex}
\newpage
\input{sections/intro.tex}
\input{sections/text-pretraining.tex}
\input{sections/text-midtraining.tex}
\input{sections/vision-pretraining.tex}
\input{sections/vision-midtraining.tex}
\input{sections/outlook.tex}
\clearpage

\input{sections/references.tex}
\end{document}

%% file: layout.tex
\usepackage{mathpazo,fontspec,xeCJK,amsmath,amssymb,longtable,array,ragged2e}
\setCJKsansfont[BoldFont=FandolHei-Bold.otf]{FandolHei-Regular.otf}
\setCJKmonofont{FandolFang-Regular.otf}
\newfontfamily\surveyLatinDisplay[Scale=0.97,BoldFont=texgyreheros-bold.otf]{texgyreheros-bold.otf}
\newCJKfontfamily\surveyCJKDisplay[BoldFont=FandolHei-Bold.otf]{FandolHei-Bold.otf}
\renewcommand\tencentsanswseven[1]{{\surveyLatinDisplay\surveyCJKDisplay #1}}
\newfontfamily\surveyPinyin[BoldFont=lmroman10-bold.otf]{lmroman10-regular.otf}
\newcommand{\surveyTitleFirst}{The Data Foundations of Multimodal Intelligence: Part 1}
\newcommand{\surveyTitleSecond}{Constructing Text and Visual Data for Pretraining and Mid-training}
\newcommand{\surveyShortTitle}{Data Foundations of MLLMs}
\definecolor{surveytablehead}{HTML}{EAF2F8}
\newlength{\SurveyColSpace}
\newcommand{\surveyContinued}{continued}

\newcommand{\surveycircled}[1]{\textcircled{\scriptsize #1}}
\newcommand{\surveypicture}[1]{\includegraphics[width=\linewidth,height=.67\textheight,keepaspectratio]{#1}}
\newcommand{\surveyfigcaption}[2]{\begingroup\captionof*{figure}{\textbf{#1.}~#2}\endgroup}
\newcommand{\surveypanelcaption}[2]{\begingroup\captionof*{figure}{\textbf{#1}~#2}\endgroup}

\newcommand{\surveyTableType}{\FloatBarrier\fontsize{9.05}{11.2}\selectfont\setlength{\tabcolsep}{5pt}\setlength{\LTpre}{7pt}\setlength{\LTpost}{8pt}\setlength{\aboverulesep}{2pt}\setlength{\belowrulesep}{2.7pt}}
\newcommand{\surveyTableTitle}[2]{\multicolumn{3}{@{}p{\linewidth}@{}}{\RaggedRight\normalsize\textbf{#1.}\enspace #2}}
\newcommand{\surveyTableContinuation}[2]{\multicolumn{3}{@{}p{\linewidth}@{}}{\RaggedRight\small\textbf{#1}\enspace #2\enspace(\surveyContinued)}}

\AtBeginEnvironment{thebibliography}{}

%% file: sections/front.tex
\title{\surveyTitleFirst\\{\Large\surveyTitleSecond}}
\newcommand{\surveyAuthorRoster}[2]{#1{Di Yin}{1,*}, #1{Junru Lu}{1,*}, #1{Xinyi Dai}{1,*}, #1{Lingfeng Qiao}{1,*}#2#1{Yunjia Xi}{1}, #1{Qinglong Zhang}{1}, #1{Yun Liu}{1}, #1{Haoyu Cao}{1}, #1{Zhijun Chen}{2}}
\newcommand{\surveyPlainName}[2]{#1}
\DeclareRobustCommand{\surveyMarkedName}[2]{\mbox{#1\textsuperscript{#2}}}
\DeclareRobustCommand{\surveyBylineBreak}{\\}
\author{\surveyAuthorRoster{\surveyMarkedName}{\surveyBylineBreak}}
\affiliation{\textsuperscript{1}Tencent\qquad\textsuperscript{2}Independent Researcher}
\hypersetup{pdfauthor={\surveyAuthorRoster{\surveyPlainName}{, }}}
\abstract{Training corpora drawn from the same sources can supply different supervision. Extracting a table as prose may retain its values but lose their units. Keeping a search result in an agent's context does not require training the model to predict that result. We survey how such decisions shape text and visual data for pretraining and mid-training, including continued pretraining and annealing. For text, we examine web pages, specialist documents, books, code, and synthetic corpora, followed by multilingual alignment, long-context examples, and interaction trajectories. For vision, we trace how interleaved documents and videos are collected and how captions, spatial annotations, and multi-image tasks are derived from them. Within each category, we distinguish reuse of source material from reuse of methods, reconstruct the common processing steps, and compare the targets and verification procedures of individual datasets. These distinctions clarify what corpus statistics alone cannot establish: whether synthetic text adds independent evidence, whether evaluation data have been excluded, which material can be redistributed, and the model's exposure to each modality.}
\maketitle
\par\addvspace{12pt}\noindent
\includegraphics[width=\linewidth,keepaspectratio]{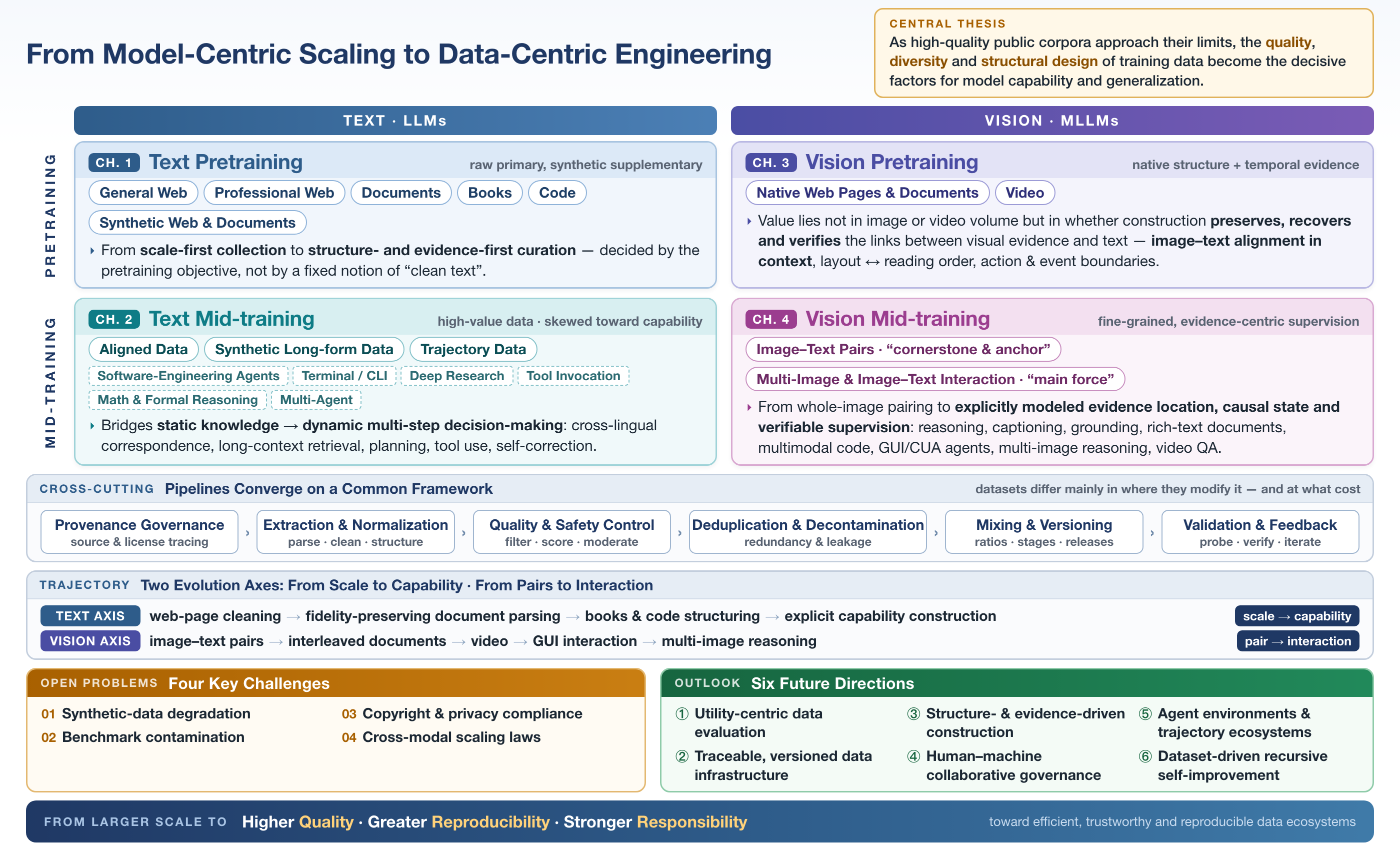}\par
\begingroup
  \renewcommand{\thefootnote}{*}\interfootnotelinepenalty=10000
  \footnotetext{Di Yin, Junru Lu, Xinyi Dai, and Lingfeng Qiao contributed equally and share first authorship.}\endgroup
\clearpage
\tableofcontents

%% file: sections/intro.tex
\section*{Introduction}\phantomsection\addcontentsline{toc}{section}{Introduction}

A web page can supply a passage of prose, a table with its column headings, or an illustration linked to a paragraph. Extracting the same page as plain text preserves the passage but can destroy the other two relationships. The choice matters before a model sees its first token: once a parser discards the column heading or the figure reference, a later quality filter cannot recover that evidence. Token counts do not capture this difference between corpora.

Comparisons across datasets also depend on what passed from one release to the next. Two corpora may share a crawl without sharing the same documents. A later project may adopt a filtering rule without using its predecessor's output, or retain the images but replace their captions. An et al.~\cite{r624} organize native multimodal models by how they fuse modalities and which outputs they generate. We instead compare training samples: what each sample retains from its source, what the model is asked to predict, and what evidence supports that target.

Chapters 1 and 2 cover text pretraining and mid-training. The distinction is clearest in code: a repository records definitions and their dependencies, whereas an agent trajectory records what happened after a command or edit. Chapters 3 and 4 make a related distinction for vision. A page or video preserves the context in which an observation was made. A grounding query, a comparison across images, or a question about an event specifies which part of that observation matters. We classify samples by their role, not datasets by an exclusive training stage.

For each category, we trace the chronology and documented dependencies, identify the construction steps that projects share, and compare the decisions at which they diverge. The figures distinguish data reuse from methodological influence. The tables link individual design choices to the problems they address and the conditions under which they apply. Dataset names and claims about their construction are referenced to the corresponding papers and dataset cards.

%% file: sections/text-pretraining.tex
\section{Text Pretraining}\label{sec:1}

Text pretraining draws on general and specialist web pages, primary documents, books, and source code. Each source preserves different relationships: a book links an argument to earlier chapters, while a repository links a function call to an implementation in another file. Synthetic corpora supplement these sources by rewriting material or making an intermediate reasoning step explicit. The question throughout this chapter is which of these relationships survives extraction, filtering, and sampling.

\subsection{General Web Data}\label{sec:1.1}

A web crawl samples publication and republication, not knowledge in proportion to its value. A syndicated article may appear on hundreds of pages, and a navigation menu may recur on every page of one site. A specialist discussion in a low-resource language may be captured only once. General web corpora draw their breadth from news, forums, tutorials, and other genres across sites, languages, and crawl dates. Deduplication and sampling determine how much of that breadth reaches the training mixture.

\subsubsection{Evolution and reuse lineage of general web corpora}\label{sec:1.1.1}

Figure 1(a) covers the early part of a timeline that lists 54 general web corpora by entry date since 2019. Entries are sparse in 2019-2022: news archives (RealNews \cite{r1}, CC-News \cite{r2}), the single-snapshot C4 \cite{r3}, OSCAR \cite{r4} and mC4 \cite{r5}, and the first mixed corpora The Pile \cite{r6}, ROOTS \cite{r9} and WuDaoCorpora \cite{r10}.

\begin{figure}[htb]
\centering
\surveypicture{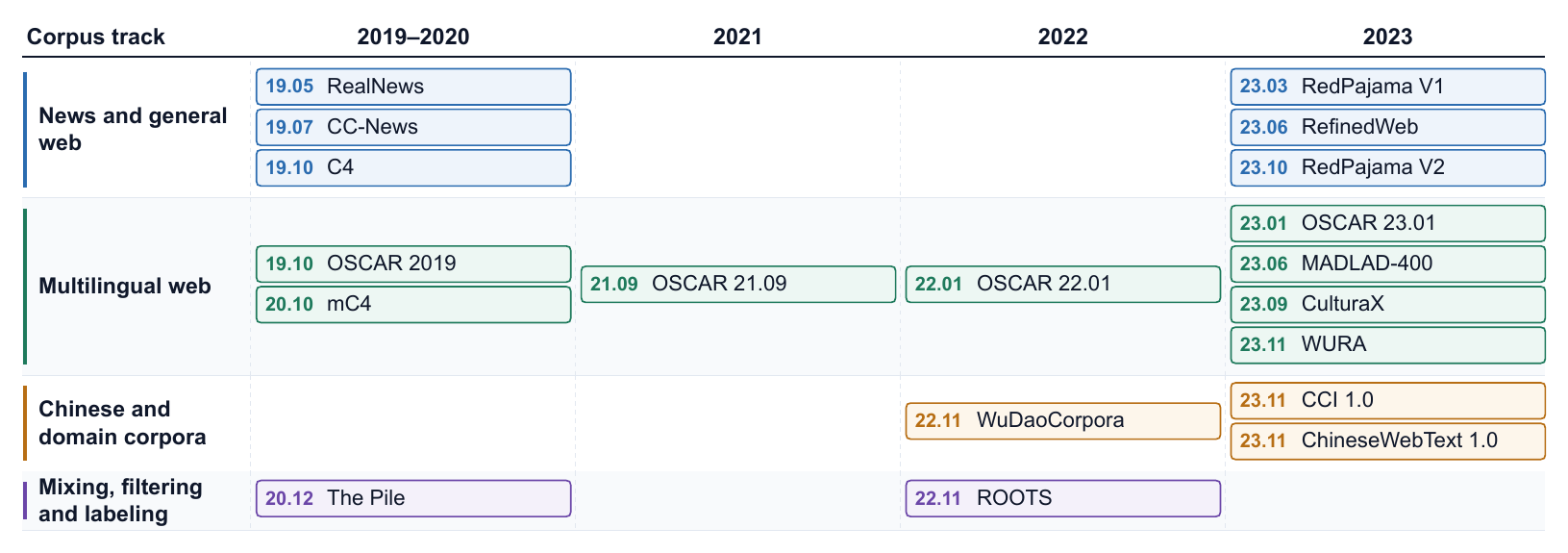}
\surveypanelcaption{Figure 1 (a)}{General web corpora, 2019 to 2023.}
\end{figure}

The figure lists more releases in 2023: after OSCAR 23.01 \cite{r11}, RedPajama V1/V2 \cite{r12}, RefinedWeb \cite{r14} and CulturaX \cite{r15}, CCI 1.0 \cite{r16}, ChineseWebText 1.0 \cite{r612} and WURA \cite{r18} appear at the end of the year.

\FloatBarrier

In 2024-2025 the field moves to refinement and iteration, with HPLT v1.2-v3.0 \cite{r20}, CCI 1.0-4.0, the FineWeb \cite{r24} family and the Nemotron-CC \cite{r34} series each updated two to three times within about a year.

\begin{figure}[htb]
\centering
\surveypicture{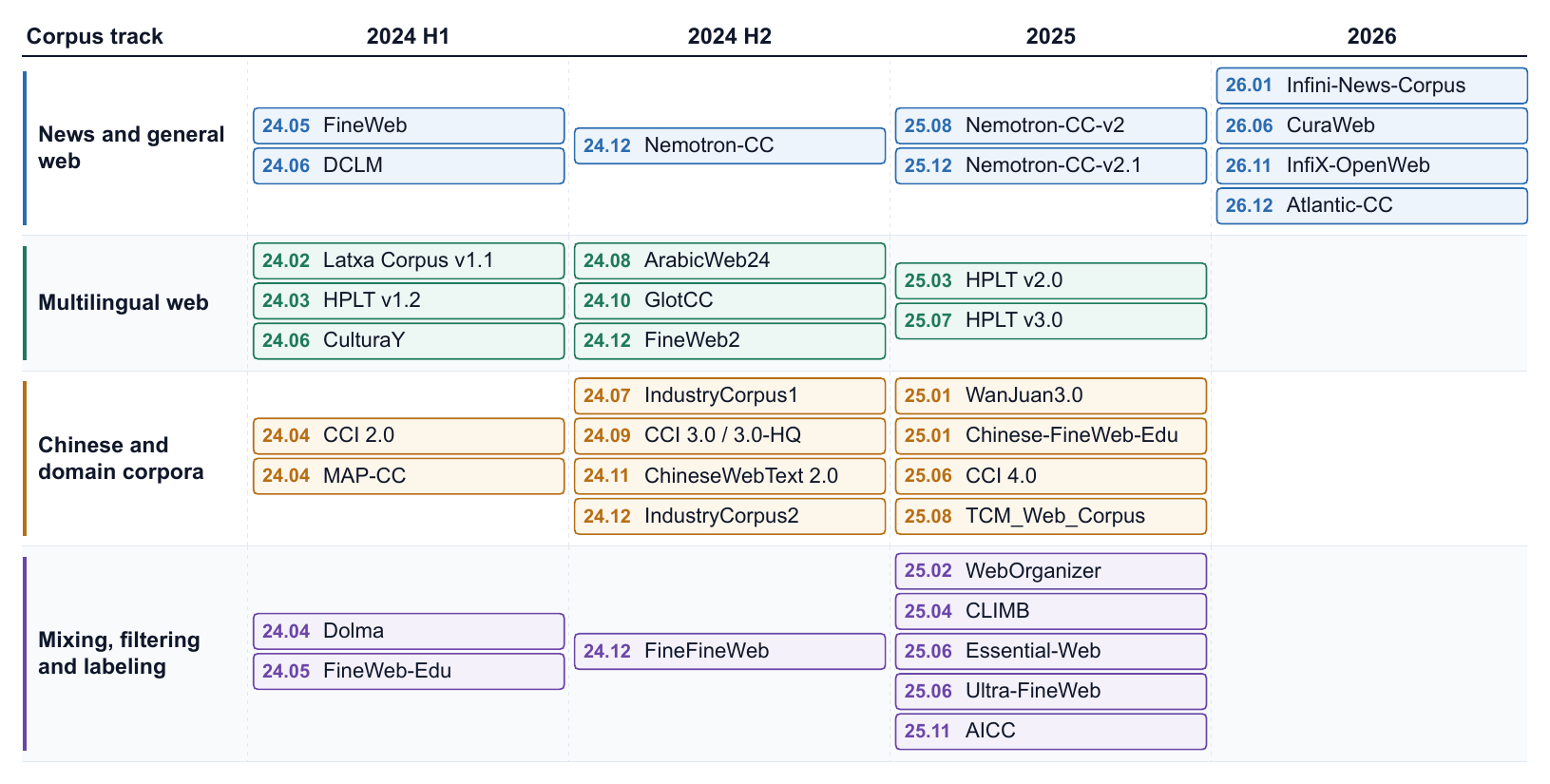}
\surveypanelcaption{Figure 1 (b)}{General web corpora, 2024 to 2026.}
\end{figure}

A shared date does not establish reuse. For example, Dolma \cite{r21}, CCI 2.0 \cite{r22} and MAP-CC \cite{r23} in April 2024 come from different sources and recipes (Figure 1(b)).

\FloatBarrier

Figure 2 groups upstream relations of general web corpora into three panels.

\begin{figure}[!htb]
\centering
\surveypicture{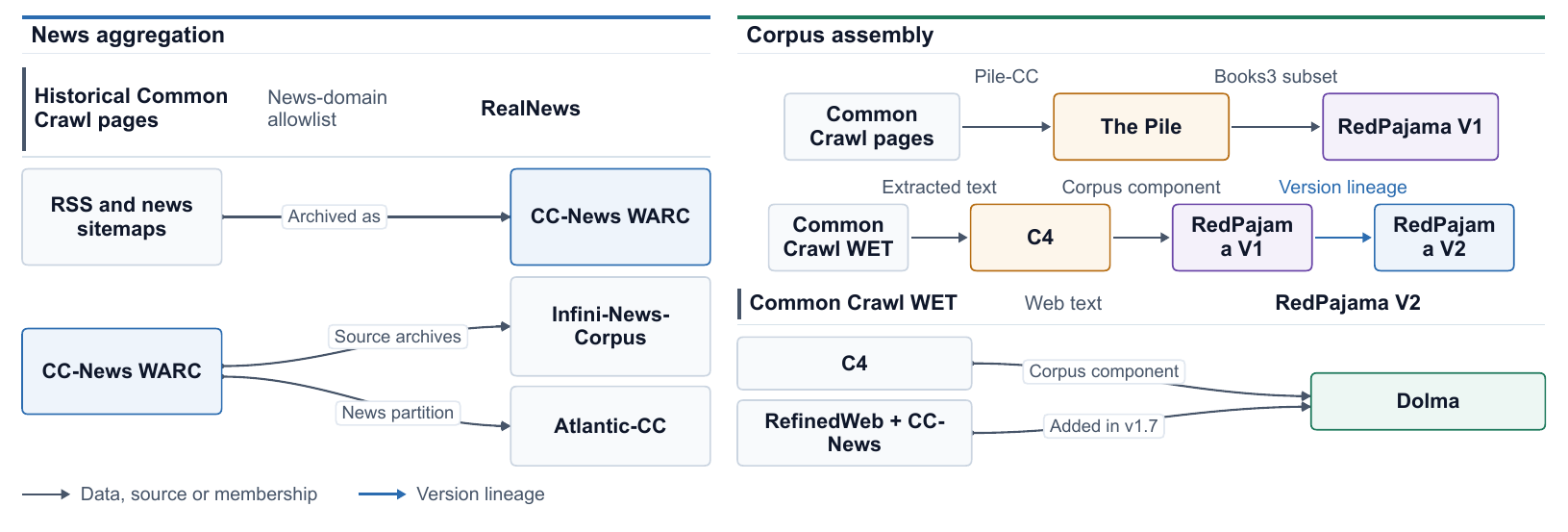}
\surveypanelcaption{Figure 2 (a)}{English web corpora: news archives and multi-source mixtures.}
\end{figure}

Figure 2(a) distinguishes a common crawl from a common training sample. RealNews \cite{r1} selects news pages from historical Common Crawl snapshots, whereas CC-News \cite{r2} collects news through feeds and sitemaps. C4 \cite{r3} and RedPajama V2 \cite{r12} both start from extracted web text in WET files. RedPajama V2 processes its own snapshots rather than inheriting the text of V1. Pile-CC is one component of The Pile \cite{r6}, and Dolma \cite{r21} combines several sources, including C4 and CC-News.

\FloatBarrier

Figure 2(b) distinguishes three kinds of reuse. FineWeb-Edu \cite{r24} and FineFineWeb \cite{r31} select or reorganize English text from FineWeb \cite{r24}. FineWeb2 \cite{r32} starts earlier, from non-English text retained during extraction. The DCLM \cite{r25} candidate pool supplies both WebOrganizer \cite{r37} and Essential-Web \cite{r40}. Nemotron-CC \cite{r34} has its own v2 and v2.1 releases. Together with smollm-corpus, it also supplies text for ClimbMix.

\begin{figure}[!htb]
\centering
\surveypicture{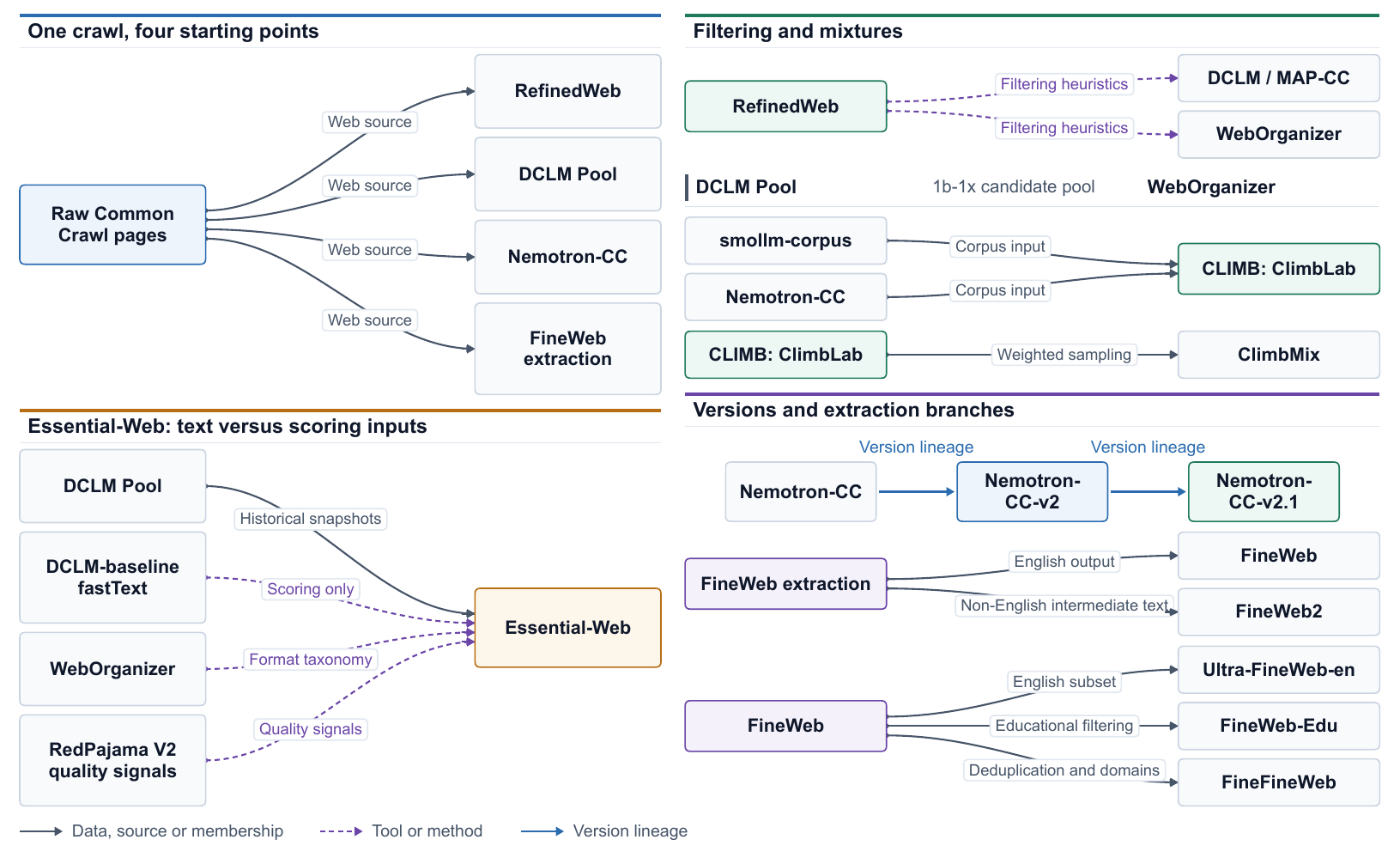}
\surveypanelcaption{Figure 2 (b)}{FineWeb, DCLM, and Nemotron: different uses of a common base.}
\end{figure}

FineWeb-Edu \cite{r24} selects English pages for their educational content. FineFineWeb \cite{r31} instead groups the English pages of FineWeb \cite{r24} by domain after cross-snapshot deduplication. FineWeb2 \cite{r32} neither translates nor refilters the finished English corpus. For DCLM \cite{r25}, the documents and the classifier are separate contributions: WebOrganizer \cite{r37} and Essential-Web \cite{r40} use the candidate pool, and Essential-Web also uses the quality classifier.

\FloatBarrier

Figure 2(c), ``Rebuilding from original sources vs. deriving from finished datasets'', notes that seemingly cognate entries are actually rebuilt independently: mC4 \cite{r5} and MADLAD-400 \cite{r13} only borrow the rules of C4, and AICC \cite{r46}, CuraWeb \cite{r49} and others are taken directly from Common Crawl WARC files or page snapshots.

\begin{figure}[htb]
\centering
\surveypicture{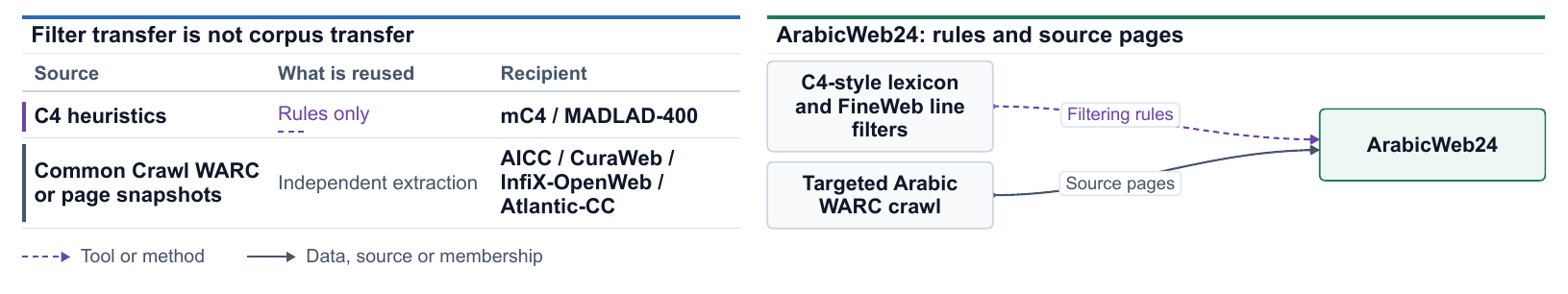}
\surveypanelcaption{Figure 2 (c)}{Rebuilding from original sources vs. deriving from finished datasets.}
\end{figure}

\FloatBarrier

C4 \cite{r3} selects contiguous English text using sentence and line features. OSCAR 2019 \cite{r4} instead identifies languages line by line and shuffles the lines for efficient multilingual processing (Figure 3(a)).

\begin{figure}[!htb]
\centering
\surveypicture{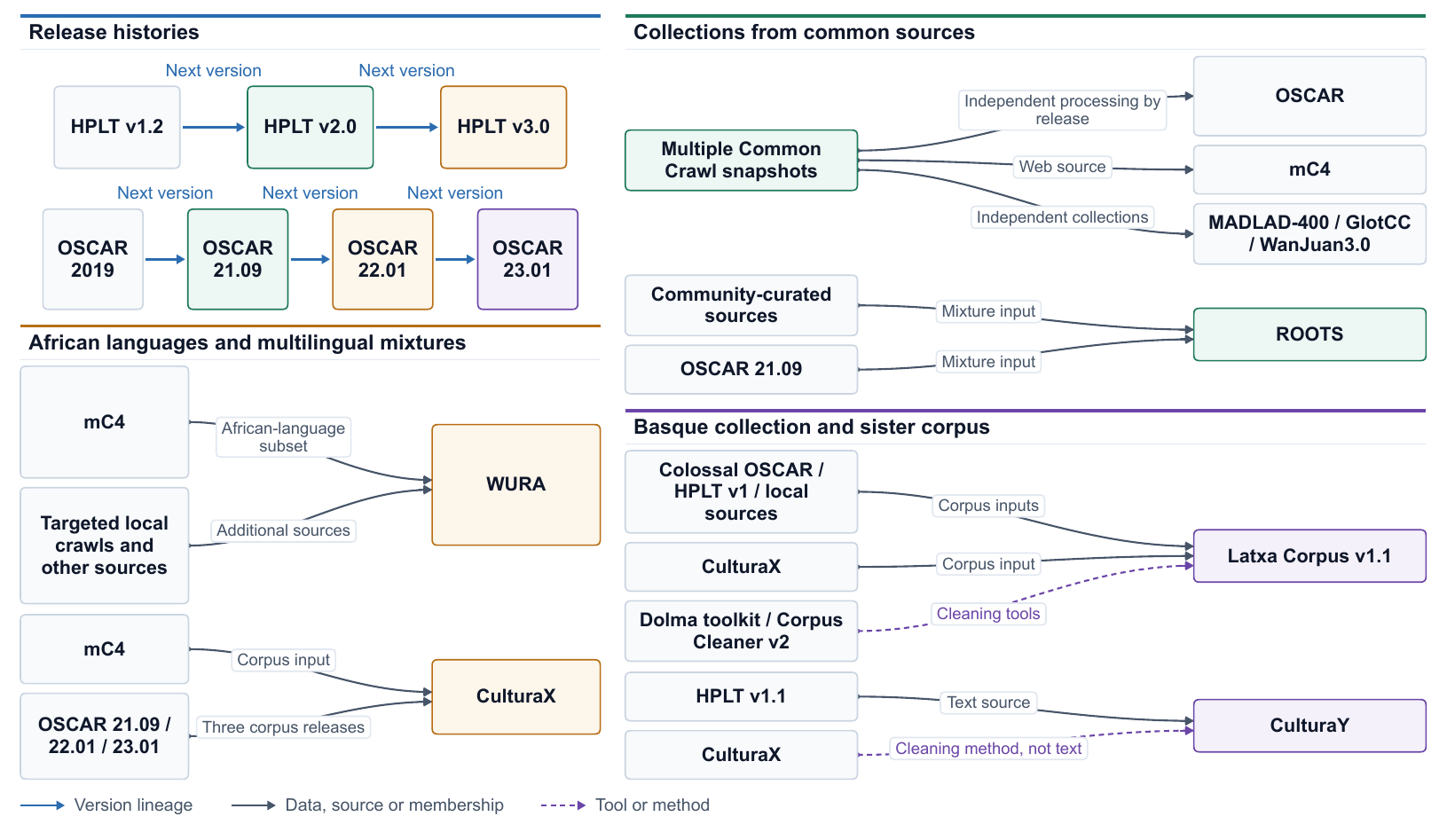}
\surveypanelcaption{Figure 3 (a)}{Multilingual web corpora: shared data, independent collections, and reused tools.}
\end{figure}

OSCAR 21.09 \cite{r7} restores document boundaries and preserves the order found on the source page. Version 22.01 also retains short sentences and mixed-language documents. Later releases changed the unit of processing. They did not reconstruct pages from the shuffled 2019 lines.

Another path is multi-source aggregation: CulturaX \cite{r15} genuinely merged mC4 \cite{r5} and three versions of OSCAR \cite{r4}, then validated language labels and cross-source deduplication. Its sister corpus, CulturaY \cite{r26}, used a similar method but actually input HPLT \cite{r20} v1.1, not CulturaX or HPLT v1.2 \cite{r20} (Figure 3(a)).

\FloatBarrier

Figure 3(b) separates the source of the documents from the software used to process them.

\begin{figure}[!htb]
\centering
\surveypicture{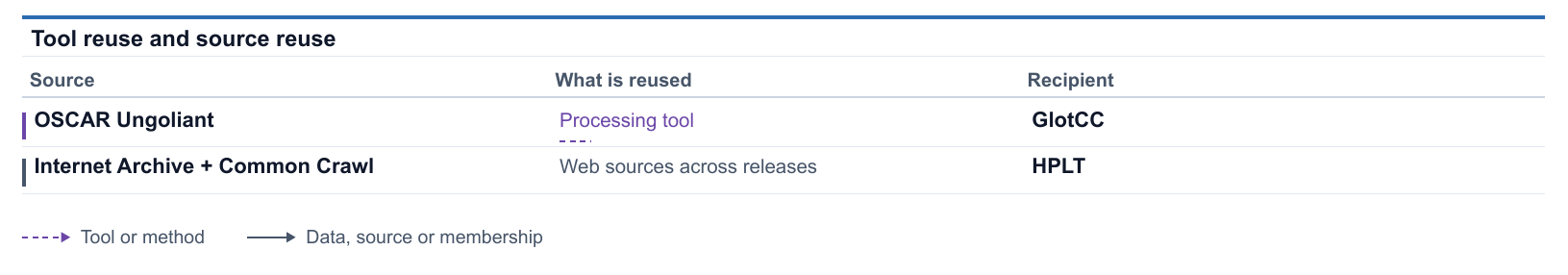}
\surveypanelcaption{Figure 3 (b)}{Supplementary sources: HPLT multi-version web pages and GlotCC.}
\end{figure}

GlotCC uses the OSCAR Ungoliant tool, while the HPLT releases draw on the Internet Archive and Common Crawl. Reusing the tool does not mean reusing the documents it processed for OSCAR.

\FloatBarrier

\begin{figure}[!htb]
\centering
\surveypicture{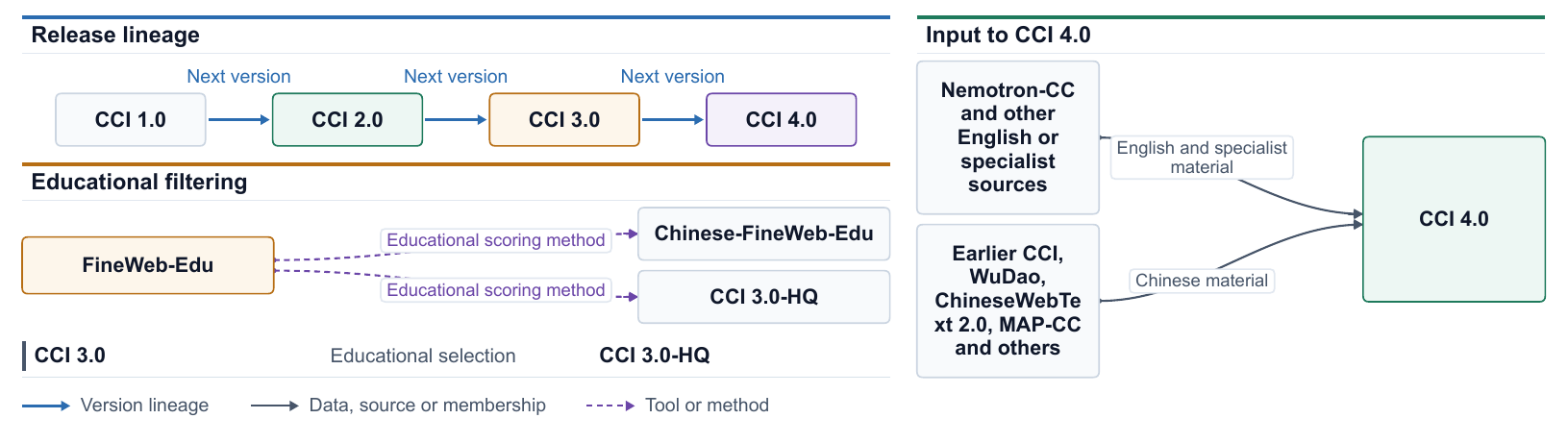}
\surveypanelcaption{Figure 3 (c)}{The CCI series: versions, educational selection, and borrowed scoring paradigms.}
\end{figure}

The CCI releases illustrate a different distinction (Figure 3(c)).

CCI 3.0-HQ selects educational material from CCI 3.0. Chinese-FineWeb-Edu borrows the FineWeb-Edu scoring approach, not the English text used to develop it.

The underlying Chinese web collections also differ in what they admit (Figure 3(d)).

\FloatBarrier

\begin{figure}[!htb]
\centering
\surveypicture{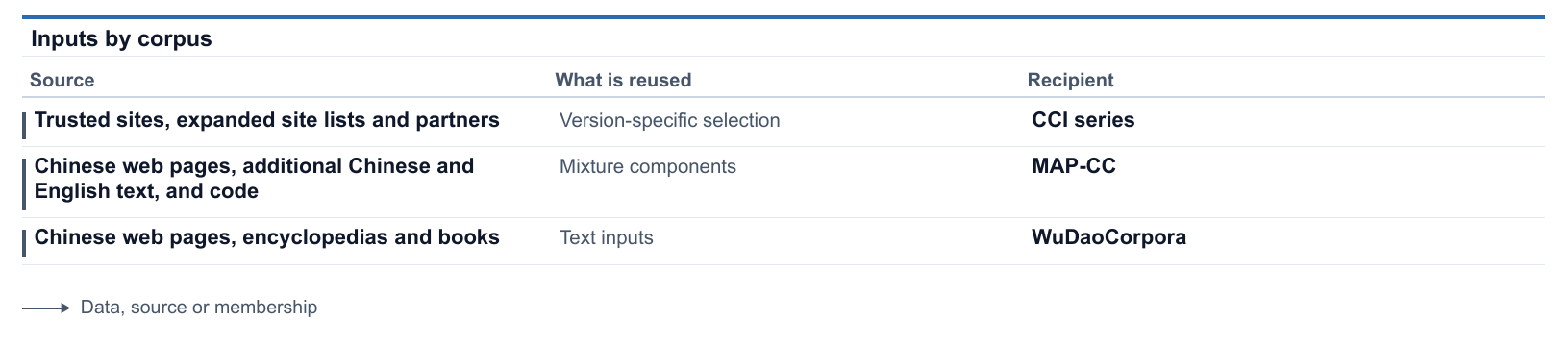}
\surveypanelcaption{Figure 3 (d)}{Chinese web bases: WuDaoCorpora, CCI source selection, and MAP-CC.}
\end{figure}

CCI selects sources by version, MAP-CC includes supplementary Chinese and English text and code, and the text component of WuDaoCorpora includes encyclopedia and book material as well as web pages.

\FloatBarrier

\begin{figure}[!htb]
\centering
\surveypicture{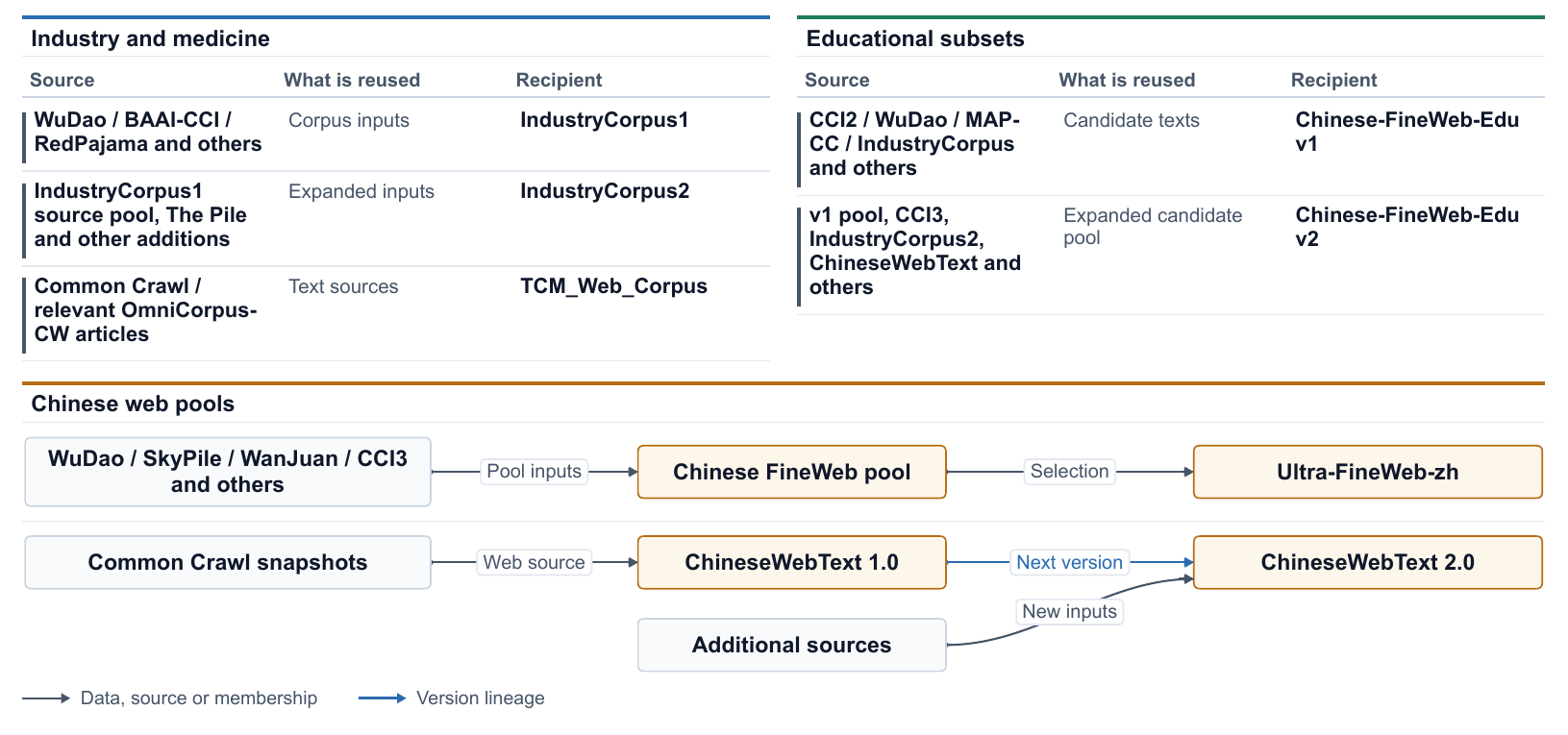}
\surveypanelcaption{Figure 3 (e)}{Chinese educational filtering and domain corpora: ChineseWebText, IndustryCorpus, and others.}
\end{figure}

The text in Chinese-FineWeb-Edu \cite{r36} comes from Chinese corpora. English FineWeb-Edu supplied the scoring approach, not the training text.

IndustryCorpus2 extends its source pool, while ChineseWebText 2.0 combines material from the earlier version with additional sources (Figure 3(e)).

\FloatBarrier

\subsubsection{Pipeline stages and key trade-offs for general web corpora}\label{sec:1.1.2}

The first extraction step depends on what the crawl retains (Figure 4(a)). A WARC record can preserve HTML structure. A WET record or a candidate pool already supplies extracted text, so the pipeline must check what survived upstream before applying language and quality filters.

\begin{figure}[htb]
\centering
\surveypicture{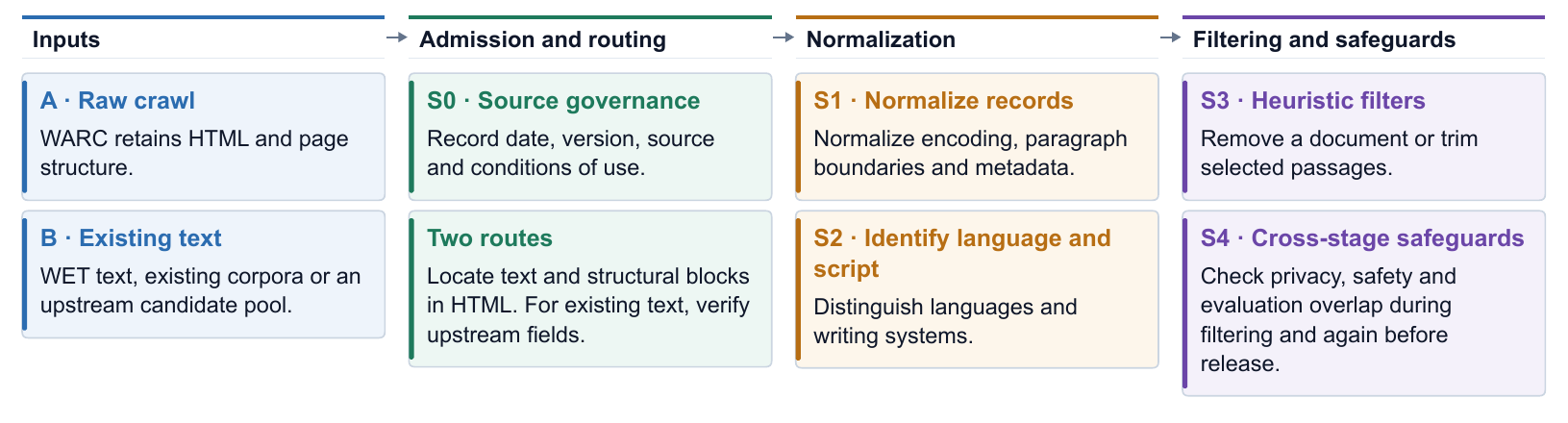}
\surveypanelcaption{Figure 4 (a)}{Web corpus construction: admission, extraction, and filtering (S0 to S4).}
\end{figure}

\FloatBarrier

Duplicate detection and duplicate removal serve different purposes.

\begin{figure}[!htb]
\centering
\surveypicture{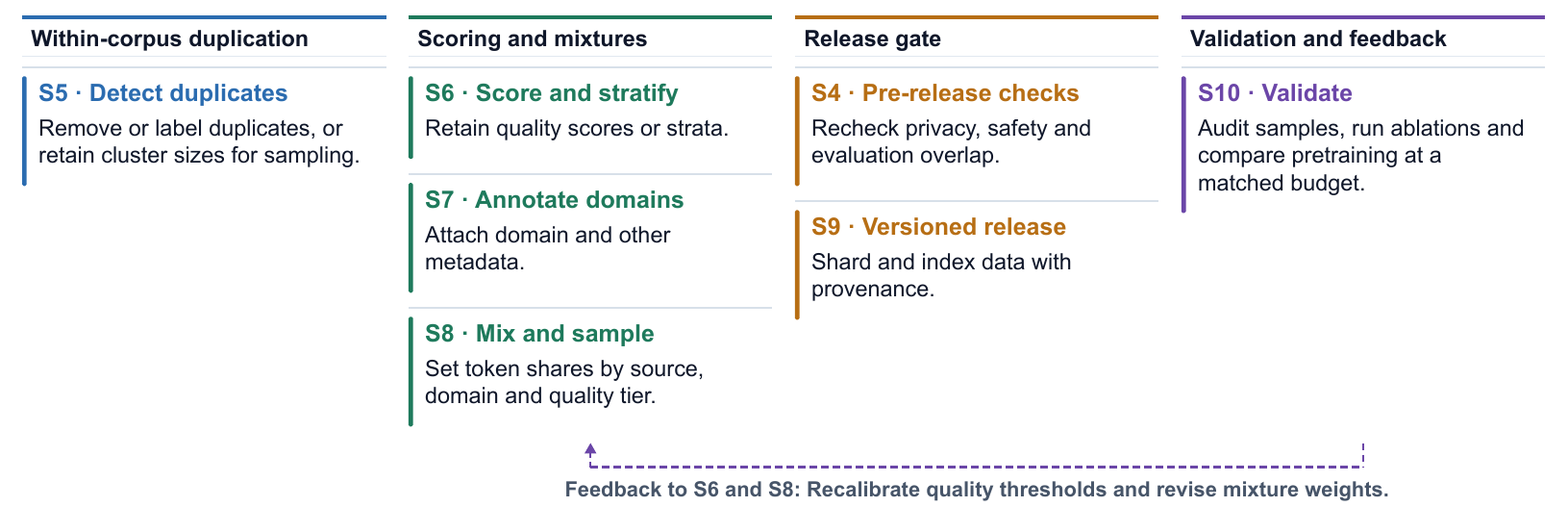}
\surveypanelcaption{Figure 4 (b)}{Back part: deduplication, scoring, mixing, and release (S5-S10).}
\end{figure}

RefinedWeb \cite{r14} removes long repeated substrings, FineWeb2 \cite{r32} retains cluster sizes for reweighting, and Infini-News-Corpus \cite{r48} retains reprints with matching hashes because their circulation is itself evidence (Figure 4(b)).

Quality scores and training utility also measure different things. FineWeb-Edu \cite{r24} scores educational content, CLIMB \cite{r39} searches over cluster proportions, and Ultra-FineWeb \cite{r41} compares candidate texts at a fixed model initialization against control corpora. Only the last comparison in Table 1 tests the training recipe.

\FloatBarrier

Table 1 identifies the input, operation, and observable output at each stage. The final column distinguishes checks that answer different questions.

\begingroup\surveyTableType
\setlength{\SurveyColSpace}{\dimexpr\linewidth-4\tabcolsep\relax}
\renewcommand{\arraystretch}{1.13}
\begin{longtable}{@{}>{\RaggedRight\arraybackslash}p{0.20\SurveyColSpace}>{\RaggedRight\arraybackslash}p{0.40\SurveyColSpace}>{\RaggedRight\arraybackslash}p{0.40\SurveyColSpace}@{}}
\surveyTableTitle{Table 1}{Eleven stages of the general pipeline for web corpora}\\[3pt]
\toprule
\rowcolor{surveytablehead}
\textbf{Stage} &
\textbf{Inputs, operations, and checkable outputs} &
\textbf{Questions that must be distinguished in comparison} \\
\midrule\endfirsthead
\surveyTableContinuation{Table 1}{Eleven stages of the general pipeline for web corpora}\\[2pt]
\toprule
\rowcolor{surveytablehead}
\textbf{Stage} &
\textbf{Inputs, operations, and checkable outputs} &
\textbf{Questions that must be distinguished in comparison} \\
\midrule\endhead
\midrule\endfoot
\bottomrule\endlastfoot
\textbf{S0: Source Governance and Admission} &
Select sources by snapshot, site, language, license or intended use. Record which sources were admitted and the dates they cover. &
News targeted crawling, full web archiving, and existing corpus reprocessing are different entry points. Whitelists can improve genre purity but may narrow representativeness.\allowbreak{} \\\addlinespace[3pt]
\textbf{S1: Main-Text Extraction and Normalization} &
Identify the body text from HTML in WARC files, preserving paragraphs or structural blocks. Repair encoding and whitespace in existing text, and align metadata. &
Navigational and preservation goals are not the same. When only WET is available, the lost table hierarchy in the original DOM cannot be recovered by ordinary text cleaning. \\\addlinespace[3pt]
\textbf{S2: Language and Script Identification} &
Predict language at the line, paragraph, or document level. Distinguish writing systems when necessary, aggregate sentence-\allowbreak{}level scores, or retain mixed-\allowbreak{}language tags. &
Raising the confidence threshold can reduce false positives but may systematically exclude low-resource languages and bilingual webpages. This should be checked per language. \\\addlinespace[3pt]
\textbf{S3: Heuristic Filtering} &
Remove obvious noise based on the number of valid lines, character composition, repeated n-grams, or template patterns. Trimming can also be done locally. &
Short pages do not necessarily mean poor content. High symbol density may also indicate mathematics or code. Adjustments can be made based on language, genre, or domain. \\\addlinespace[3pt]
\textbf{S4: Privacy, Safety, and Evaluation Isolation} &
Replace or remove personal identity information (PII). Independently annotate content risks. Check for overlaps with the text being evaluated or set temporal boundaries. &
Anonymization protects individuals, while decontamination protects evaluations. In-library deduplication cannot replace either. Adhering to site crawling agreements does not equate to obtaining redistribution permissions. \\\addlinespace[3pt]
\textbf{S5: Duplication Detection and Handling} &
URL normalization, full-text hashing, MinHash/LSH approximate matching, or substring/\allowbreak{}semantic matching. The resulting records identify representative documents, duplicates, or the sizes of duplicate clusters. &
Report the comparison range (single snapshot, cross-\allowbreak{}snapshot, cross-source) and deduplication granularity (document, paragraph, sentence). Releasing signatures does not guarantee the deletion of duplicate copies. \\\addlinespace[3pt]
\textbf{S6: Quality Assessment and Stratification} &
Estimate quality using statistical distributions, language model perplexity, discriminative classifiers, or distilled models. Produce scores, buckets, or selected subsets. &
Fluency, knowledge density, and educational value are different measurement goals. A model's preference for a certain style of writing does not prove its factual accuracy. \\\addlinespace[3pt]
\textbf{S7: Domain and Metadata Annotation} &
Associate documents with fields such as source, topic, genre, script, quality warnings, etc., allowing the same text to have multiple labels. &
Deletion is irreversible. Retaining labels allows different users to adjust thresholds. The accuracy of the labels themselves still needs to be sampled. \\\addlinespace[3pt]
\textbf{S8: Mixing and Sampling} &
Allocate training tokens by source, domain, quality tier, or semantic cluster, limiting repetition. Some schemes adjust weights based on the quality of deduplication clusters. &
Deduplication determines how many independent texts there are, while sampling determines how often each type of text appears during training. These should not be conflated. \\\addlinespace[3pt]
\textbf{S9: Sharding, Versioning, and Release} &
Slice the corpus by language, quality, or time, release the full text and metadata, hashes, or indices, and isolate restricted sources as needed. &
Distinguish between the original pool, the cleaned version, the publicly released version, and the training mix. Capacity, document count, and token count cannot be directly exchanged. \\\addlinespace[3pt]
\textbf{S10: Validation and Feedback} &
Use sampled examples, retention rates by stage, ablations or proxy-model training to revise the filters and mixture weights. &
Retention rate describes the filtering strength but does not directly prove training benefits. Ranking across projects is not advisable when models, tokenizers, budgets, and evaluations vary. \\
\surveyTableEndGuard
\end{longtable}\endgroup

\subsubsection{Design differences across general web corpora}\label{sec:1.1.3}

\textbf{(1) 2019 to 2022: From Web Snapshots to Boundary-Limited Training Documents} (Table 2)

For the early corpora in Table 2, the first distinction is the unit that survived extraction. A collection of shuffled lines and a collection of intact web documents can contain similar words without preserving the same context.

\begingroup\surveyTableType
\setlength{\SurveyColSpace}{\dimexpr\linewidth-4\tabcolsep\relax}
\renewcommand{\arraystretch}{1.13}
\begin{longtable}{@{}>{\RaggedRight\arraybackslash}p{0.2\SurveyColSpace}>{\RaggedRight\arraybackslash}p{0.45\SurveyColSpace}>{\RaggedRight\arraybackslash}p{0.35\SurveyColSpace}@{}}
\surveyTableTitle{Table 2}{Differentiated construction of general web corpora, 2019 to 2022}\\[3pt]
\toprule
\rowcolor{surveytablehead}
\textbf{Dataset / date} &
\textbf{Specific modifications} &
\textbf{Problems addressed} \\
\midrule\endfirsthead
\surveyTableContinuation{Table 2}{Differentiated construction of general web corpora, 2019 to 2022}\\[2pt]
\toprule
\rowcolor{surveytablehead}
\textbf{Dataset / date} &
\textbf{Specific modifications} &
\textbf{Problems addressed} \\
\midrule\endhead
\midrule\endfoot
\bottomrule\endlastfoot
\surveyDatasetDate{RealNews}{2019.05}{\cite{r1}} &
\surveycircled{1} Limit to approximately 5,000 news domains indexed by Google News.\par \surveycircled{2} Extract and encode domain names, date, author, title, and body text.\par \surveycircled{3} Train using data captured up to March 2019. Evaluate using data captured and published in April 2019. &
\surveycircled{1} News selection does not verify factual accuracy. \surveycircled{2} Modeling can be done by source and date without reverse-\allowbreak{}engineering metadata from the body text.\par \surveycircled{3} Prevent random splits from introducing post-\allowbreak{}evaluation information into training. \\\addlinespace[3pt]
\surveyDatasetDate{CC-News}{2019.07}{\cite{r2}} &
\surveycircled{1} Continuously discover new articles using RSS feeds and news site maps, archiving daily as WARC files.\par \surveycircled{2} Retain the original archives, and extract training subsets with headlines, titles, dates, and body text.\par \surveycircled{3} Derive training texts that can be used for URL normalization and body text approximate matching. &
\surveycircled{1} Shorten the latency in capturing news events by using shortened snapshots.\par \surveycircled{2} The original pages remain available when extraction rules change.\par \surveycircled{3} Distinguish between tracking parameter copies and modified headlines. Duplicates in the subset should not be generalized to the entire archive. \\\addlinespace[3pt]
\surveyDatasetDate{C4}{2019.10}{\cite{r3}}\label{sr:fill-2-3-0} &
\surveycircled{1} Retain documents with an English probability of \ensuremath{\geq}0.99 from a single WET file. &
\surveycircled{1} Clearly limit the input to English. \\
\surveyRowCarry{fill-2-3-0}{fill-2-3-1}{C4} &
\surveycircled{2} Filter by sentence-\allowbreak{}ending punctuation, short lines, sentence count, placeholders, and vocabulary. &
\surveycircled{2} Automatically remove navigation and shell pages without manual annotation. Strict punctuation and full-text vocabulary filtering may mistakenly delete non-essays and normal discussions. \\
\surveyRowCarry{fill-2-3-1}{fill-2-3-2}{C4} &
\surveycircled{3} Perform exact matching on consecutive three sentences across documents. &
\surveycircled{3} Even with different URLs, it can identify verbatim segments, but cannot identify rewrites based on this. \\\addlinespace[3pt]
\surveyDatasetDate{OSCAR 2019}{2019.10}{\cite{r4}} &
\surveycircled{1} Stream-\allowbreak{}decompress WET format, asynchronously execute cleaning, categorization, and writing.\par \surveycircled{2} Remove lines with fewer than 100 characters, then use fastText to classify the language per line.\par \surveycircled{3} Within each language, remove duplicates, shuffle, and split the lines. &
\surveycircled{1} Reduce intermediate writes and time spent waiting for disk access.\par \surveycircled{2} A pipeline can handle multiple languages, but short sentences may be deleted.\par \surveycircled{3} Facilitate streaming training, but at the cost of losing web page boundaries and original paragraph order. \\\addlinespace[3pt]
\surveyDatasetDate{mC4}{2020.10}{\cite{r5}} &
\surveycircled{1} Extend the single snapshot English design of C4 to 71 monthly snapshots.\par \surveycircled{2} Count valid lines instead of testing for Western punctuation at sentence ends. Identify the language with CLD3. \surveycircled{3} Perform cross-\allowbreak{}document hash deduplication on consecutive three lines. &
\surveycircled{1} Add non-English web page sources.\par \surveycircled{2} The filters rely less on English punctuation, but common confidence and document-count thresholds still limit coverage in low-resource languages.\par \surveycircled{3} Remove verbatim multi-line text. Unlike C4's three-\allowbreak{}sentence span, it cannot address machine translation artifacts. \\\addlinespace[3pt]
\surveyDatasetDate{The Pile}{2020.12}{\cite{r6}} &
\surveycircled{1} Parse 22 heterogeneous subsets separately, with Pile-CC extracting the body text from WARC, and papers handled in their original format.\par \surveycircled{2} Score pages for quality. Early near-deduplication operated within Pile-CC and OpenWebText2.\par \surveycircled{3} Weight each source and cap its repetitions. &
\surveycircled{1} Avoid damaging web parsing rules on professional text structures.\par \surveycircled{2} Prioritize processing subsets with higher redundancy, not implying full library cross-source deduplication.\allowbreak{}\par \surveycircled{3} Reserve a training share for small specialist sources without repeatedly sampling the same text. \\\addlinespace[3pt]
\surveyDatasetDate{OSCAR 21.09}{2021.09}{\cite{r7}}\label{sr:fill-2-7-0} &
\surveycircled{1} Use the Rust tool Ungoliant for parallel processing at the shard, web record, and sentence levels. &
\surveycircled{1} Reduce the cost of passing intermediate results between tools. \\
\surveyRowCarry{fill-2-7-0}{fill-2-7-1}{OSCAR 21.09} &
\surveycircled{2} Repair illegal bytes with alternative characters rather than deleting entire lines. &
\surveycircled{2} Preserve language samples with only local encoding damage. \\
\surveyRowCarry{fill-2-7-1}{fill-2-7-2}{OSCAR 21.09} &
\surveycircled{3} Stop line-level shuffling, writing the body text in order of the web pages, and recording offsets and line counts with a side index. &
\surveycircled{3} Re-establish continuous context while allowing pure text to be linked back to the corresponding web page. \\\addlinespace[3pt]
\surveyDatasetDate{OSCAR 22.01}{2022.01}{\cite{r8}} &
\surveycircled{1} Trim consecutive short lines only at the beginning and end of the document.\par \surveycircled{2} Weight sentence-level language predictions by length. Label mixed-language documents as \texttt{multi}.\par \surveycircled{3} Coexistently store the main text, source, and quality warnings in JSONL. Default to no deduplication.\allowbreak{} &
\surveycircled{1} Remove navigation and footers without sacrificing short phrases and dialogues within the main text.\par \surveycircled{2} No longer force bilingual pages into a single language category.\par \surveycircled{3} Provenance and the source distribution remain visible. Users decide which flagged items or duplicates to remove. \\\addlinespace[3pt]
\surveyDatasetDate{ROOTS}{2022.11}{\cite{r9}}\label{sr:fill-2-9-0} &
\surveycircled{1} Community and native speaker review sources and OSCAR webpages. Planned sources account for 62\%, with webpages supplementing at 38\%. &
\surveycircled{1} Reduce the bias of associating web visibility with language representation.\allowbreak{} \\
\surveyRowCarry{fill-2-9-0}{fill-2-9-1}{ROOTS} &
\surveycircled{2} Review licenses during sourcing, applying filtering rules by language. &
\surveycircled{2} Leave licensing issues to be handled at the collection end to minimize the misdeletion of the same vocabulary used by more than one community. \\
\surveyRowCarry{fill-2-9-1}{fill-2-9-2}{ROOTS} &
\surveycircled{3} Remove exact duplicates within sources and near-duplicates across them. Replace private values with placeholders that preserve their type. &
\surveycircled{3} Handle redundancy within and across sources separately. Redact private values without removing the surrounding syntax. \\\addlinespace[3pt]
\surveyDatasetDate{WuDaoCorpora}{2022.11}{\cite{r10}}\label{sr:fill-2-10-0} &
\surveycircled{1} Extract the main text using DOM structure and text density. Normalize the encoding, simplified and traditional forms, and full-width and half-width characters. &
\surveycircled{1} Character normalization prevents encoding or glyph differences from making the same passage appear distinct. \\
\surveyRowCarry{fill-2-10-0}{fill-2-10-1}{WuDaoCorpora} &
\surveycircled{2} Check length, punctuation density and the fraction of Chinese characters. Then remove duplicate documents and paragraphs. &
\surveycircled{2} The filters distinguish short passages from boilerplate and reprints rather than rejecting text on length alone. \\
\surveyRowCarry{fill-2-10-1}{fill-2-10-2}{WuDaoCorpora} &
\surveycircled{3} Combine rules with entity recognition to redact private information. More than 50 industry labels are available for sector-specific sampling. &
\surveycircled{3} Redaction limits exposure of personal information. Users can sample the Chinese material by industry rather than drawing uniformly from the collection. \\
\surveyTableEndGuard
\end{longtable}\endgroup

\textbf{(2) 2023: From Uniform Cleaning Rules to Language-Specific Thresholds and Quality Signals} (Table 3)

Table 3 distinguishes language identification from subsequent quality filtering. Identifying a page as being in a target language does not determine whether its sentences survive the filters applied to that language.

\begingroup\surveyTableType
\setlength{\SurveyColSpace}{\dimexpr\linewidth-4\tabcolsep\relax}
\renewcommand{\arraystretch}{1.13}
\begin{longtable}{@{}>{\RaggedRight\arraybackslash}p{0.2\SurveyColSpace}>{\RaggedRight\arraybackslash}p{0.45\SurveyColSpace}>{\RaggedRight\arraybackslash}p{0.35\SurveyColSpace}@{}}
\surveyTableTitle{Table 3}{Differentiated construction of general web corpora, 2023}\\[3pt]
\toprule
\rowcolor{surveytablehead}
\textbf{Dataset / date} &
\textbf{Specific modifications} &
\textbf{Problems addressed} \\
\midrule\endfirsthead
\surveyTableContinuation{Table 3}{Differentiated construction of general web corpora, 2023}\\[2pt]
\toprule
\rowcolor{surveytablehead}
\textbf{Dataset / date} &
\textbf{Specific modifications} &
\textbf{Problems addressed} \\
\midrule\endhead
\midrule\endfoot
\bottomrule\endlastfoot
\surveyDatasetDate{OSCAR 23.01}{2023.01}{\cite{r11}} &
\surveycircled{1} Precompute TLSH approximate fingerprints.\allowbreak{}\par \surveycircled{2} Add KenLM perplexity signals for harmful content for some languages. \surveycircled{3} Standardize language codes and use zstd to compress shards. &
\surveycircled{1} Users can adjust the near-dup threshold without recalculating the signatures.\par \surveycircled{2} The text itself provides adjustable risk signals beyond the domain name list.\par \surveycircled{3} Standard language codes reduce remapping, and compressed shards lower the cost of reading data during training. \\\addlinespace[3pt]
\surveyDatasetDate{RedPajama V1}{2023.03}{\cite{r12}} &
\surveycircled{1} Reconstruct seven categories of public sources based on existing recipes, directly reusing C4, with book sections drawn from Books3 in The Pile.\par \surveycircled{2} Web pages are de-\allowbreak{}duplicated by paragraph, tokenized by KenLM, and categorized. Papers are left with formulas, and Q\&A data retain questions and answers.\par \surveycircled{3} Uniformly record the main text and sources, and release small samples. &
\surveycircled{1} Identify which parts of the text are reused without miscounting The Pile as the entire library input. \surveycircled{2} Within the same mixture, different sources retain their meaningful information units.\par \surveycircled{3} Lower the threshold for source checking and small-scale replication experiments. \\\addlinespace[3pt]
\surveyDatasetDate{MADLAD-400}{2023.06}{\cite{r13}} &
\surveycircled{1} Perform semi-\allowbreak{}supervised document-\allowbreak{}level language identification after an initial screen on C4, then calculate the proportion of suspicious sentences.\par \surveycircled{2} Fix encoding issues for languages like Burmese, and manually audit to delete, merge, or rename incorrect languages. The Clean version retains 419 languages.\par \surveycircled{3} Publish the Noisy and Clean versions in parallel and include canary strings to track training exposure. &
\surveycircled{1} Investigate pages where the full label appears correct but individual passages contain other languages.\par \surveycircled{2} Correct errors that automatic detectors might repeatedly make across low-resource languages. \surveycircled{3} Stratification facilitates the trade-off between recall and purity, with canaries used for training exposure detection but not as a substitute for decontaminating the test set. \\\addlinespace[3pt]
\surveyDatasetDate{RefinedWeb}{2023.06}{\cite{r14}} &
\surveycircled{1} After filtering out substandard URLs, use Trafilatura to re-extract the main text from WARC.\par \surveycircled{2} Apply line-level and document-\allowbreak{}level rules to screen quality, not using a learning-\allowbreak{}based quality classifier.\par \surveycircled{3} Combine document MinHash, suffix array long substring matching, and cross-\allowbreak{}snapshot URL comparison. &
\surveycircled{1} Reduce template residue in pre-\allowbreak{}extracted WET. \par \surveycircled{2} Avoid treating ``encyclopedia-\allowbreak{}like'' styles as retention conditions. \surveycircled{3} Capture mild rewrites, long segments within different documents, and intra-page duplicates separately. \\\addlinespace[3pt]
\surveyDatasetDate{CulturaX}{2023.09}{\cite{r15}} &
\surveycircled{1} Merge mC4 with OSCAR 21.09, 22.01, 23.01, unify code, and revalidate language.\par \surveycircled{2} Estimate quantiles for character metrics and perplexity for each language.\par \surveycircled{3} Apply MinHash and URL deduplication for languages with over 100,000 samples, and relax processing for scarce languages. &
\surveycircled{1} Avoid the accumulation of old label errors with multi-\allowbreak{}dataset aggregation. \surveycircled{2} Do not use English writing habits to judge the ``abnormal'' texts of other languages.\par \surveycircled{3} Less aggressive deduplication preserves coverage of low-resource languages. Duplicate rates can therefore differ by language. \\\addlinespace[3pt]
\surveyDatasetDate{RedPajama V2}{2023.10}{\cite{r12}} &
\surveycircled{1} Retain the perplexity buckets of multiple periods of WET, including the tail.\par \surveycircled{2} Release over 40 structural, duplication, and model quality signals. \par \surveycircled{3} Single out cross-\allowbreak{}snapshot exact duplicate IDs and multiple MinHash signatures. &
\surveycircled{1} Do not limit users to fixed screening recipes of V1.\par \surveycircled{2} Use the same candidate pool for comparing different screening methods without rebuilding the foundation.\par \surveycircled{3} Reuse signatures with high computational cost. Pre-\allowbreak{}computation does not guarantee blurring deduplication of public text. \\\addlinespace[3pt]
\surveyDatasetDate{CCI 1.0}{2023.11}{\cite{r16}} &
\surveycircled{1} Limit the candidate pool to approximately 1,000 vetted station sources.\par \surveycircled{2} Decouple rule desensitization and quality, safety classification.\allowbreak{} \par \surveycircled{3} Use exact, fuzzy matching, and TF-IDF/BM25 retrieval for Chinese benchmark titles within and between libraries for deduplication.\allowbreak{} &
\surveycircled{1} Reduce the proportion of untrusted sources, but may also miss professional content on small stations.\par \surveycircled{2} Good text formatting does not guarantee the absence of privacy or content risks.\par \surveycircled{3} Specifically control for model overestimation due to test cases seen during training. In-library deduplication is insufficient to address this issue. \\\addlinespace[3pt]
\surveyDatasetDate{ChineseWeb\allowbreak{}Text 1.0}{2023.11}{\cite{r612}} &
\surveycircled{1} Report filtering rates for successive checks on line length, the share of Chinese characters, sensitive-word density and repeated 13-grams. Select simplified Chinese rather than converting every traditional character.\par \surveycircled{2} BERTEval combines document and token features for sorting and self-\allowbreak{}training, then distills to fastText.\par \surveycircled{3} Release continuous quality scores and a curated subset, with human review for information volume, fluency, coherence, and toxicity. &
\surveycircled{1} Track which rules changed the text and character distribution.\allowbreak{} \par \surveycircled{2} Address the issue of good text being mixed in random web negatives and reduce the full score evaluation cost. \par \surveycircled{3} Thresholds are adjustable, with human check points, without directly using model scores as quality ground truth. \\\addlinespace[3pt]
\surveyDatasetDate{WURA}{2023.11}{\cite{r18}} &
\surveycircled{1} Gradually inspect the domain contribution, target language stop words, and paragraph duplication rate for the mC4 African language subset.\par \surveycircled{2} Targetedly scrape local news and supplement it into the encyclopedia and previously under-\allowbreak{}covered languages. \surveycircled{3} Prefer the new scraped version for the same URL. Perform temperature sampling for low-resource languages during training of the segmenter. &
\surveycircled{1} Identify misclassified languages and low-\allowbreak{}information texts that filtering existing webpages cannot address.\par \surveycircled{2} Supplement with local context that cannot be added by filtering existing webpages. \surveycircled{3} Prioritize retention of more complete versions while protecting the lexical share of rare languages. Tokenization ratios do not equal full corpus training ratios. \\
\surveyTableEndGuard
\end{longtable}\endgroup

\textbf{(3) 2024: Reusable Foundation, Language-Specific Processing, and Secondary Refinement} (Table 4)

Table 4 distinguishes the construction of a base corpus from later selection within that corpus. FineWeb and FineWeb-Edu, for example, are not two independent crawls.

\begingroup\surveyTableType
\setlength{\SurveyColSpace}{\dimexpr\linewidth-4\tabcolsep\relax}
\renewcommand{\arraystretch}{1.13}
\begin{longtable}{@{}>{\RaggedRight\arraybackslash}p{0.2\SurveyColSpace}>{\RaggedRight\arraybackslash}p{0.45\SurveyColSpace}>{\RaggedRight\arraybackslash}p{0.35\SurveyColSpace}@{}}
\surveyTableTitle{Table 4}{Differentiated construction of general web corpora, 2024}\\[3pt]
\toprule
\rowcolor{surveytablehead}
\textbf{Dataset / date} &
\textbf{Specific modifications} &
\textbf{Problems addressed} \\
\midrule\endfirsthead
\surveyTableContinuation{Table 4}{Differentiated construction of general web corpora, 2024}\\[2pt]
\toprule
\rowcolor{surveytablehead}
\textbf{Dataset / date} &
\textbf{Specific modifications} &
\textbf{Problems addressed} \\
\midrule\endhead
\midrule\endfoot
\bottomrule\endlastfoot
\surveyDatasetDate{Latxa Corpus v1.1}{2024.02}{\cite{r19}} &
\surveycircled{1} Merge Basque-\allowbreak{}oriented grabs with Wikipedia, CulturaX, Colossal OSCAR, and HPLT v1. \par \surveycircled{2} Remove duplicate paragraphs in HPLT and re-evaluate Basque proportion and quality scores. \par \surveycircled{3} Use multi-\allowbreak{}granularity n-gram comparison to assess overlap. Exclude certain newspapers and books from the public version. &
\surveycircled{1} Retain the version with better source information when there is cross-\allowbreak{}database duplication. \surveycircled{2} Correct template duplicates, incorrect languages, and low-quality content separately for noisier sources.\par \surveycircled{3} Evaluate isolation and re-\allowbreak{}distribute licenses to address different issues. Do not mix preprint and public versions. \\\addlinespace[3pt]
\surveyDatasetDate{HPLT v1.2}{2024.03}{\cite{r20}} &
\surveycircled{1} Jointly use Internet Archive and Common Crawl.\par \surveycircled{2} Coarsely determine the document language, then validate paragraphs with FastSpell and a related language spell dictionary, and estimate fluency using a character language model. \par \surveycircled{3} Shard by domain hash. Fix the monolingual deduplication flaw in v1.1, distinguishing between deduplicated and cleaned versions. &
\surveycircled{1} Increase the coverage of sources beyond a single scraping archive.\par \surveycircled{2} Identify cases where the entire page is correctly labeled in one language but individual paragraphs are incorrectly labeled.\par \surveycircled{3} Pages in different languages on the same site can be partially aligned. Separate releases distinguish deduplication from further quality filtering. \\\addlinespace[3pt]
\surveyDatasetDate{Dolma}{2024.04}{\cite{r21}} &
\surveycircled{1} Apply different levels of toxicity filtering to web pages, social media text, and academic and book text.\par \surveycircled{2} Replace sparse privacy fields and remove documents with dense occurrences. Check for duplicates using URL, document, and paragraph-\allowbreak{}level checks.\par \surveycircled{3} In v1.7, reprocess existing text, incorporate sources like RefinedWeb and CC-News, and perform approximate deduplication to reduce the sampling weight of original web pages. &
\surveycircled{1} Reduce false positives for specialized vocabulary in general term sets.\par \surveycircled{2} Balance privacy risks, context integrity, and multi-\allowbreak{}granularity deduplication.\allowbreak{}\par \surveycircled{3} Handle changes in reprints and proportions introduced by new sources. Do not attribute these changes to earlier releases. \\\addlinespace[3pt]
\surveyDatasetDate{CCI 2.0}{2024.04}{\cite{r22}} &
\surveycircled{1} Broaden the boundary of the source station from 1.0, resulting in a candidate pool of approximately 8 TB being filtered to about 501 GB.\par \surveycircled{2} Model quality and safety separately. \surveycircled{3} Conduct document, paragraph, and cross-\allowbreak{}database comparisons, including rechecking with 1.0, and continue the decontamination process using a Chinese benchmark. &
\surveycircled{1} Expand long-tail coverage without simply relaxing the final quality criteria.\par \surveycircled{2} Identify concatenated texts and hidden risks that are not easily detected by a lexicon. \par \surveycircled{3} Distinguish incremental information in a relatively old database from test leaks. Comparing an old database does not necessarily mean including its full text. \\\addlinespace[3pt]
\surveyDatasetDate{MAP-CC}{2024.04}{\cite{r23}} &
\surveycircled{1} Adapt methods like RefinedWeb, CCNet, and Gopher for Chinese, checking tokenization, punctuation, lexical entropy, and ``expand/more'' patterns.\par \surveycircled{2} Use Bloom filters to check for identical documents, MinHash to check for similar documents, character overlaps, and edit distances to identify intra-page similarities.\allowbreak{} \surveycircled{3} Combine Chinese web pages with English, code, and other sources to form a training recipe. &
\surveycircled{1} Identify Chinese short navigation and low-\allowbreak{}information web pages without adopting the threshold values used for languages with space-delimited words.\par \surveycircled{2} The third tier specifically captures re-\allowbreak{}extraction of segments within the same paragraph due to missing words or layout differences. \par \surveycircled{3} The mixture includes material other than Chinese web pages. Its total token count therefore overstates the Chinese web component. \\\addlinespace[3pt]
\surveyDatasetDate{FineWeb}{2024.05}{\cite{r24}} &
\surveycircled{1} Combine Trafilatura, English detection, and Gopher/C4 rules.\par \surveycircled{2} Primarily perform MinHash document approximate deduplication within a single snapshot.\par \surveycircled{3} The approximately 15 trillion tokens of the English final product and the intermediate results before filtering can be used for subsequent construction.\allowbreak{} &
\surveycircled{1} The goal is a general English foundation, not pre-destined for educational use.\par \surveycircled{2} Reducing intra-batch reprints, although copies may persist across snapshots.\par \surveycircled{3} FineWeb-Edu and FineFineWeb use the English corpus, whereas FineWeb2 processes intermediate non-English text. \\\addlinespace[3pt]
\surveyDatasetDate{FineWeb-Edu}{2024.05}{\cite{r24}} &
\surveycircled{1} Approximately 500,000 documents were extracted from FineWeb, annotated with a 0-5 scale for concept explanation and educational value.\par \surveycircled{2} Train a scorer with about 110 million parameters on labels from Llama-3-70B-Instruct.\par \surveycircled{3} After thresholding, about 1.3 trillion tokens were filtered to retain those with a score of \ensuremath{\geq}3. &
\surveycircled{1} Smooth text and proper punctuation need not aid in understanding concepts. \surveycircled{2} Uniformly score the entire library without running the teacher model on each page.\par \surveycircled{3} Increasing educational density may reduce coverage. A selected subset need not suit every training objective. \\\addlinespace[3pt]
\surveyDatasetDate{DCLM}{2024.06}{\cite{r25}} &
\surveycircled{1} Fix the candidate pool and calculation tiers, compare WET, Trafilatura, and Resiliparse, and select Resiliparse. \surveycircled{2} Train fastText with high-quality question-\allowbreak{}answer pairs as positive examples and ordinary RefinedWeb pages as negative examples. \surveycircled{3} Conduct ablation studies at multiple model scales and check token overlap with 53 benchmark evaluations. &
\surveycircled{1} Evaluating extractors based on throughput and training results, rather than judging only the extracted text's appearance.\par \surveycircled{2} Ranking candidates with a discriminator. Training negative examples are not equivalent to the final product corpus.\par \surveycircled{3} Distinguish between data filtering benefits, scale effects, and question leakage. \\\addlinespace[3pt]
\surveyDatasetDate{CulturaY}{2024.06}{\cite{r26}} &
\surveycircled{1} Switching to HPLT v1.1, incorporating historical web pages from the Internet Archive as a significant source. \surveycircled{2} Reusing CulturaX's language verification, quantile, and perplexity filtering.\par \surveycircled{3} Performing URL exact and document approximate deduplication within the new pool. &
\surveycircled{1} Supplement the scraping distribution of CulturaX rather than re-filtering CulturaX.\par \surveycircled{2} Compare different archives under conditions of approximate processing standards.\par \surveycircled{3} Reduce duplicates within the corpus. This does not establish that sister corpora do not overlap. \\\addlinespace[3pt]
\surveyDatasetDate{IndustryCorpus1}{2024.07}{\cite{r27}} &
\surveycircled{1} Merge sources such as WuDaoCorpora, BAAI-CCI, and RedPajama, unify coding, and perform approximate deduplication across sources.\par \surveycircled{2} Categorize documents into 18 industries.\par \surveycircled{3} Retain line numbers, language confidence, perplexity, and risk metrics for the Chinese part. &
\surveycircled{1} Addressing the issue of the same webpage being redundantly included in multiple corpora. \surveycircled{2} Sampling by industry rather than solely by language.\par \surveycircled{3} Texts within the same industry can still be further filtered by quality. \\\addlinespace[3pt]
\surveyDatasetDate{ArabicWeb24}{2024.08}{\cite{r28}} &
\surveycircled{1} Targeted crawling of Arabic web pages and re-\allowbreak{}extraction of the main text from WARC files.\par \surveycircled{2} Document MinHash was performed in four parts, followed by sentence-\allowbreak{}level deduplication across the entire library. \surveycircled{3} Combining Arabic/\allowbreak{}English lexicons, FineWeb-\allowbreak{}style row filtering, and format cleaning. &
\surveycircled{1} Supplement the general web archive with targeted coverage of Arabic pages.\par \surveycircled{2} Control document-\allowbreak{}level comparison costs and identify cross-block duplicate sentences. This is not equivalent to global document approximate deduplication.\allowbreak{}\par \surveycircled{3} Handle mixed vocabulary, web navigation, and placeholder residues separately. \\\addlinespace[3pt]
\surveyDatasetDate{CCI 3.0 / 3.0-HQ}{2024.09}{\cite{r29}} &
\surveycircled{1} Expand sources with multiple institutions, retaining over ten dimensions of labels such as grammar, complexity, educational level, and domain in the basic version. \surveycircled{2} Refer to the FineWeb-Edu scale, annotate 145,000 documents with Qwen2-\allowbreak{}72B-\allowbreak{}Instruct, and distill a lightweight classifier.\par \surveycircled{3} Screen out 498 GB from the approximately 1,000 GB basic version, comparing the two versions under the same training settings. &
\surveycircled{1} Separate coverage expansion from generating a curated subset.\par \surveycircled{2} Learn educational scoring from Chinese samples without running a large model on the entire library. \par \surveycircled{3} Judge the effectiveness of curation based on training experiments rather than retention ratios. \\\addlinespace[3pt]
\surveyDatasetDate{GlotCC}{2024.10}{\cite{r30}} &
\surveycircled{1} Introduce GlotLID language-\allowbreak{}text labels, unknown text rejection, and non-\allowbreak{}linguistic noise categories in the Ungoliant engine of OSCAR.\par \surveycircled{2} Only label categories for some long-tail sources without full deletion, and limit privacy replacements to high-\allowbreak{}confidence types. \surveycircled{3} Precompute TLSH and sample audit language classification.\allowbreak{} &
\surveycircled{1} Avoid assigning unknown text to common languages. Reuse the engine rather than the OSCAR product. \surveycircled{2} Reduce the overall deletion rate and the false positives in cross-\allowbreak{}language privacy mode matching.\par \surveycircled{3} Allow users to set deduplication intensity and check the reliability of labels for rare languages simultaneously.\allowbreak{} \\\addlinespace[3pt]
\surveyDatasetDate{ChineseWeb\allowbreak{}Text 2.0}{2024.11}{\cite{r17}} &
\surveycircled{1} Before multimodal fusion, manually inspect the sources. \surveycircled{2} Add 11 categories of domain labels, toxicity labels, and toxicity probabilities in addition to the quality score. \surveycircled{3} Use rules and lightweight classifiers together, retaining continuous scores. &
\surveycircled{1} Avoid processing entire sources with noise by source.\par \surveycircled{2} Distinguish between ``readable but harmful'' and ``harmless but irrelevant,'' and do not use the same score to represent both. \surveycircled{3} Users can adjust quality, domain, and risk thresholds separately, rather than accepting a single fixed subset. \\\addlinespace[3pt]
\surveyDatasetDate{FineFineWeb}{2024.12}{\cite{r31}} &
\surveycircled{1} Perform precise and approximate deduplication across snapshots on FineWeb. \surveycircled{2} Establish seeds from high-\allowbreak{}frequency root domain names, then annotate pages to cover 67 niche domains. \surveycircled{3} Use fastText for coarse recall, BERT for fine screening, and iterate with mis-recalled samples as hard negative examples. &
\surveycircled{1} Reduce the overrepresentation of repeatedly sourced webpages in domain samples.\par \surveycircled{2} Domain names can be cheaply annotated, but they cannot replace the topic judgment of individual pages on that site.\par \surveycircled{3} The retrieval stages balance the cost of a full scan against the ability to find pages in narrow categories. \\\addlinespace[3pt]
\surveyDatasetDate{FineWeb2}{2024.12}{\cite{r32}} &
\surveycircled{1} Start from the non-English intermediate texts filtered out by the English filtering process, set language-\allowbreak{}specific reliability thresholds, and use proxy tokenizers when necessary. \surveycircled{2} Calibrate rules using the statistical distribution of each language, supplemented by high-\allowbreak{}affinity wordlists and URL whitelists.\par \surveycircled{3} After global deduplication within each language, adjust sampling based on cluster size and filtering pass rate. Run ablations on nine representative languages. &
\surveycircled{1} Avoid distorting low-resource languages with fixed thresholds and single tokenization methods, and do not translate the English final product.\par \surveycircled{2} Address the issues of language mislabeling and high-quality sites being mistakenly deleted. \surveycircled{3} Deduplication retains independent texts, while sampling moderately restores the training weight of high-quality common texts, without contradiction.\allowbreak{} \\\addlinespace[3pt]
\surveyDatasetDate{IndustryCorpus2}{2024.12}{\cite{r33}} &
\surveycircled{1} Augment the original pool with The Pile, mathematical, and code sources, expanding the industry categories from 18 to 31. \surveycircled{2} Train an industry classifier using balanced and multiple times consistently judged samples in both Chinese and English, and separately train a semantic quality scorer.\par \surveycircled{3} Release in high, medium, and low quality layers. &
\surveycircled{1} Augment domain knowledge and reduce the obscuring effect of broad industry labels onsub-\allowbreak{}industries\allowbreak{}.\allowbreak{} \surveycircled{2} Separate the estimation of ``which industry it belongs to'' from ``whether it has training value.''\par \surveycircled{3} Adjust the sampling proportions of different quality levels within the same industry during pretraining without treating industry categories as quality grades. \\\addlinespace[3pt]
\surveyDatasetDate{Nemotron-CC}{2024.12}{\cite{r34}} &
\surveycircled{1} Adopt jusText and discard some unnecessarily restrictive format checks.\allowbreak{}\par \surveycircled{2} Use both global document approximate deduplication and exact substring deduplication.\allowbreak{}\par \surveycircled{3} Combine three quality classifiers to grade into five categories, with rephrasing or expansion. Among 6.3 trillion tokens, 4.4 trillion are deduplicated original texts, and 1.9 trillion are synthetic texts. &
\surveycircled{1} Reduce the loss of long articles and non-standard formatted content. \surveycircled{2} Handle nearly full-page and cross-page long segments separately. \surveycircled{3} Mitigate the stylistic bias of a single classifier. While the training expressions have been expanded, it is not equivalent to increasing an equivalent number of independent webpages. \\
\surveyTableEndGuard
\end{longtable}\endgroup

\textbf{(4) 2025 to 2026: Organize the corpus by training utility, retaining structure and source evidence} (Table 5)

Table 5 illustrates why a higher filtering threshold is not invariably better. Selecting for educational explanations can narrow genre coverage. Removing reprints frees training tokens but erases evidence of dissemination. Adding languages increases coverage without establishing the accuracy of language identification. A useful comparison reports the source pool, the material removed, the sampling probabilities after filtering, and the training setup in which the resulting mixture was evaluated.

\begingroup\surveyTableType
\setlength{\SurveyColSpace}{\dimexpr\linewidth-4\tabcolsep\relax}
\renewcommand{\arraystretch}{1.13}
\begin{longtable}{@{}>{\RaggedRight\arraybackslash}p{0.2\SurveyColSpace}>{\RaggedRight\arraybackslash}p{0.45\SurveyColSpace}>{\RaggedRight\arraybackslash}p{0.35\SurveyColSpace}@{}}
\surveyTableTitle{Table 5}{Differentiated construction of general web corpora, 2025 to 2026}\\[3pt]
\toprule
\rowcolor{surveytablehead}
\textbf{Dataset / date} &
\textbf{Specific modifications} &
\textbf{Problems addressed} \\
\midrule\endfirsthead
\surveyTableContinuation{Table 5}{Differentiated construction of general web corpora, 2025 to 2026}\\[2pt]
\toprule
\rowcolor{surveytablehead}
\textbf{Dataset / date} &
\textbf{Specific modifications} &
\textbf{Problems addressed} \\
\midrule\endhead
\midrule\endfoot
\bottomrule\endlastfoot
\surveyDatasetDate{WanJuan3.0}{2025.01}{\cite{r35}}\label{sr:fill-5-1-0} &
\surveycircled{1} Adjust character and layout processing for five languages: Thai, Russian, Arabic, Korean, and Vietnamese, using language-\allowbreak{}specific KenLM coarse screening and multilingual BERT fine screening. &
\surveycircled{1} Separate the identification of poorly expressed text from fluent sentences in ads. \\
\surveyRowCarry{fill-5-1-0}{fill-5-1-1}{WanJuan3.0} &
\surveycircled{2} Integrate domain names, context word lists, and multi-label safety classifiers. \surveycircled{3} Lightweight models assign two-level topics. Language experts review both high- and low-scoring examples. &
\surveycircled{2} Address risks at the entire site level, semantic ambiguity, and content risks dependent on context.\par \surveycircled{3} Verify the judgments of the generic model in each language, while supporting sampling by topic. \\\addlinespace[3pt]
\surveyDatasetDate{Chinese-\allowbreak{}FineWeb-\allowbreak{}Edu}{2025.01}{\cite{r36}} &
\surveycircled{1} V1 incorporates CCI2, WuDao, MAP-CC, IndustryCorpus, etc. V2 adds CCI3, IndustryCorpus2, ChineseWeb\allowbreak{}Text, etc. \surveycircled{2} Annotate approximately 1 million seed texts with a Chinese educational scale, distill Qwen teacher to BGE scorer, and select with a 3-point threshold. \surveycircled{3} Combine SimHash and vector deduplication, compare with token-level random sampling. &
\surveycircled{1} The reused text is in Chinese. FineWeb-Edu provides the method, not the translation corpus. \surveycircled{2} Balancing the judgment of Chinese educational attributes and the cost of full-library inference.\par \surveycircled{3} Reducing cross-\allowbreak{}library reprints and controlling the training token count to test the screening effect. This refers to the pre-trained text of V1/V2. \\\addlinespace[3pt]
\surveyDatasetDate{WebOrganizer}{2025.02}{\cite{r37}} &
\surveycircled{1} Applying RefinedWeb rules and bloom filtering to the 1b-1x candidate pool of DCLM, resulting in approximately 200 billion tokens.\par \surveycircled{2} Cross-\allowbreak{}labeling 24 topics and 24 genres.\par \surveycircled{3} Releasing a large-scale rough label, a small-scale fine label, and the quality score, cluster information, and token count. &
\surveycircled{1} Texts come from a candidate pool, not a relabeled DCLM-BASELINE release.\allowbreak{}\par \surveycircled{2} Separate sampling of papers on the same scientific topic and forum discussions. \surveycircled{3} Researchers can fix quality thresholds and adjust stylistic proportions separately, without mixing the two variables. \\\addlinespace[3pt]
\surveyDatasetDate{HPLT v2.0}{2025.03}{\cite{r38}}\label{sr:fill-5-4-0} &
\surveycircled{1} Replace the previous extractor with Trafilatura.\par \surveycircled{2} Use improved OpenLID to distinguish languages and texts, with document-\allowbreak{}level WDS replacing paragraph-\allowbreak{}level fluency scores. &
\surveycircled{1} The proportion of fragmented material reports decreased from 39.6\% to 13.3\%, directly reflecting the change in the extraction results. \surveycircled{2} Besides language, the overall document quality is also evaluated. \\
\surveyRowCarry{fill-5-4-0}{fill-5-4-1}{HPLT v2.0} &
\surveycircled{3} Deduplicate by crawling sets, mark PII and robots.txt, and screen the Cleaned version according to the crawling agreement. Clean the monolingual corpus before mining parallel texts. &
\surveycircled{3} Limiting the deduplication calculation scope, recording the governance conditions, and reducing cross-language misalignment from template noise. \\\addlinespace[3pt]
\surveyDatasetDate{CLIMB}{2025.04}{\cite{r39}} &
\surveycircled{1} Cluster embeddings from Nemotron-CC and smollm-corpus. Remove low-quality clusters and merge the rest into ClimbLab's 20 semantic groups.\par \surveycircled{2} Experimenting with various proportions using a small model, then selecting the next round of candidates with a predictor. \surveycircled{3} Sampling from ClimbLab with selected weights to obtain ClimbMix. &
\surveycircled{1} No need to manually assign domain labels for each document. \surveycircled{2} Reduce the cost of training large models for each candidate proportion. \surveycircled{3} ClimbLab retains all semantic clusters for proportion experiments. ClimbMix is a specific recipe for a pretraining objective, not necessarily the optimal solution for all tasks. \\\addlinespace[3pt]
\surveyDatasetDate{Essential-\allowbreak{}Web}{2025.06}{\cite{r40}}\label{sr:fill-5-6-0} &
\surveycircled{1} Combine 89 DCLM Pool snapshots with 12 later snapshots. Remove exact duplicates within and across snapshots, then near-duplicates within each snapshot. &
\surveycircled{1} Clarifying which duplicates are handled across snapshots and which are only within a single batch. \\
\surveyRowCarry{fill-5-6-0}{fill-5-6-1}{Essential-\allowbreak{}Web} &
\surveycircled{2} High-\allowbreak{}confidence mathematical/\allowbreak{}programming pages can bypass character ratio and language filtering after basic length and repetition checks.\par \surveycircled{3} Distill models to assign 12-\allowbreak{}dimensional labels such as discipline, cognition, genre, content, and extraction quality to documents. &
\surveycircled{2} Avoiding the misalignment of formulas and code due to language features that are unlike prose. \surveycircled{3} Users can combine fields to extract domain-\allowbreak{}specific subsets without retraining classifiers each time. \\\addlinespace[3pt]
\surveyDatasetDate{Ultra-\allowbreak{}FineWeb}{2025.06}{\cite{r41}}\label{sr:fill-5-7-0} &
\surveycircled{1} The English is selected from FineWeb, while the Chinese comes from the Chinese FineWeb pool, which aggregates WuDao, SkyPile, WanJuan, and CCI3, and is separately scored. &
\surveycircled{1} Distinguish between Chinese and English sources and their rating distributions.\allowbreak{} \\
\surveyRowCarry{fill-5-7-0}{fill-5-7-1}{Ultra-\allowbreak{}FineWeb} &
\surveycircled{2} Starting from the same model checkpoint, conducting a controlled experiment with 30\% candidate corpus and 70\% fixed corpus, first validating the source of positive examples, then training the fastText filter. &
\surveycircled{2} Validate positive examples based on training performance rather than assuming certain styles are more beneficial. \\
\surveyRowCarry{fill-5-7-1}{fill-5-7-2}{Ultra-\allowbreak{}FineWeb} &
\surveycircled{3} Tune the threshold on the filtered examples. One run took about 110 H100 GPU hours. &
\surveycircled{3} Provide repeatable feedback with a smaller budget for revision screening. L2 web selections and L3 synthetic enhancements need separate statistics. \\\addlinespace[3pt]
\surveyDatasetDate{CCI 4.0}{2025.06}{\cite{r42}} &
\surveycircled{1} Chinese datasets CCI, WuDao, ChineseWeb\allowbreak{}Text 2.0, and MAP-CC are incorporated alongside Nemotron-CC after deduplication.\allowbreak{} \surveycircled{2} Chinese multi-\allowbreak{}classifiers are scored. Domain-\allowbreak{}filtering models are evaluated based on domain loss. \surveycircled{3} The base set, supplemental set, and inference set are separated. &
\surveycircled{1} Prevent the aggregation of reprints from being counted as independent information.\par \surveycircled{2} Do not adjudicate the loss distribution of general prose to decide on the handling of heterogeneous content such as professional terms and mathematics. \surveycircled{3} Clearly define the redistribution and usage boundaries. Synthesized reasoning materials are not counted as new native webpages. \\\addlinespace[3pt]
\surveyDatasetDate{HPLT v3.0}{2025.07}{\cite{r43}} &
\surveycircled{1} Provide pure text and structured XML in parallel.\par \surveycircled{2} Perform approximate deduplication across multiple collections for most languages. English, Russian, and Chinese are still batch-\allowbreak{}processed, retaining the size of duplicate clusters. \surveycircled{3} Publish webpage genres, WDS quality buckets, and filter sensitive credentials. Machine translation is additionally accounted for. &
\surveycircled{1} Preserve information that cannot be expressed in plain text, such as titles and paragraph levels. \surveycircled{2} Control the computational cost for large languages and allow reweighting. The range of deduplication varies by language.\par \surveycircled{3} Select the corpus for its quality and intended use. Distinguish coverage of a language in native texts from coverage added by translation. \\\addlinespace[3pt]
\surveyDatasetDate{TCM\_\allowbreak{}Web\_\allowbreak{}Corpus}{2025.08}{\cite{r44}}\label{sr:fill-5-10-0} &
\surveycircled{1} Approximately 30,000 traditional Chinese medicine terms were used to recall 96.4 GB from Common Crawl and related articles in OmniCorpus\allowbreak{}-\allowbreak{}CW.\allowbreak{}\par \surveycircled{2} A lightweight classifier was distilled using a 1-5 point scale, retaining samples with scores of 4-5, followed by vector deduplication to obtain approximately 21.2 GB. &
\surveycircled{1} A vocabulary improves narrow-field recall, but mentioning a term is not enough to prove expertise. \surveycircled{2} Distinguish between informative professional texts, soft articles, and reprints. Model scores do not equate to clinical fact verification.\allowbreak{} \\
\surveyRowCarry{fill-5-10-0}{fill-5-10-1}{TCM\_\allowbreak{}Web\_\allowbreak{}Corpus} &
\surveycircled{3} The time limit for crawling was set to be before the release of the exam questions used. &
\surveycircled{3} Reduce the risk of leaking exam questions by directly indexing webpages. \\\addlinespace[3pt]
\surveyDatasetDate{Nemotron-\allowbreak{}CC-\allowbreak{}v2}{2025.08}{\cite{r45}} &
\surveycircled{1} Add 8 new snapshots for the years 2024-2025 and perform joint deduplication with historical English corpora. \surveycircled{2} Update the synthetic rephrasing model and prompt templates, separately counting original and processed text. \surveycircled{3} Extend the generated Q\&A from English webpages to 15 languages. &
\surveycircled{1} Control separate processing of batches to avoid missing new or old snapshots.\par \surveycircled{2} Restating does not equal adding independent web facts, merely changing expression and organization.\allowbreak{}\par \surveycircled{3} Expanding multilingual training expressions, not the original collection coverage of 15 languages. \\\addlinespace[3pt]
\surveyDatasetDate{AICC}{2025.11}{\cite{r46}}\label{sr:fill-5-12-0} &
\surveycircled{1} Simplified HTML to determine block-level ``body/other,'' and map the result to the intact DOM.\par \surveycircled{2} Cluster pages by subdomain and template. Use model judgments on representative pages to derive reusable XPath/CSS rules. &
\surveycircled{1} Shorten the model input without allowing the model to freely rewrite the main text. \surveycircled{2} Avoid costly page-by-page inference. Material reports that about 0.4\% of pages require GPU determination.\allowbreak{} \\
\surveyRowCarry{fill-5-12-0}{fill-5-12-1}{AICC} &
\surveycircled{3} Restore formulas to LaTeX, preserve code indentation, and retain HTML with multiple lines and tables. &
\surveycircled{3} Prevent the text from appearing clean on the surface, but having damaged formula relationships, code meanings, or table hierarchies during extraction. \\\addlinespace[3pt]
\surveyDatasetDate{Nemotron-\allowbreak{}CC-\allowbreak{}v2.\allowbreak{}1}{2025.12}{\cite{r47}}\label{sr:fill-5-13-0} &
\surveycircled{1} Add three more snapshots, retaining global deduplication and five-tier quality ratings. &
\surveycircled{1} Update web pages while maintaining layer-wise comparability between versions. \\
\surveyRowCarry{fill-5-13-0}{fill-5-13-1}{Nemotron-\allowbreak{}CC-\allowbreak{}v2.\allowbreak{}1} &
\surveycircled{2} Extend the description of high-quality buckets in history, translating nine selected non-English texts into English and re-\allowbreak{}evaluating them. &
\surveycircled{2} Utilize early, less processed web pages and non-English sources. Translation directions differ from the English Q\&A expansion in v2. \\
\surveyRowCarry{fill-5-13-1}{fill-5-13-2}{Nemotron-\allowbreak{}CC-\allowbreak{}v2.\allowbreak{}1} &
\surveycircled{3} Increase semantic quality checks at the end after filtering, rewriting, and translation. &
\surveycircled{3} Capture fragmented text from preceding steps, with end-rate not being the noise rate of original web pages. \\\addlinespace[3pt]
\surveyDatasetDate{Infini-\allowbreak{}News-\allowbreak{}Corpus}{2026.01}{\cite{r48}} &
\surveycircled{1} Extract multilingual news from the original CC-News WARC, retaining record ID, crawl time, and summary. \surveycircled{2} Infini-News-Corpus retains reprints and their text hashes rather than deleting duplicates across the archive. \surveycircled{3} Parallel release of multiple model language predictions and news topics, indexed by year. &
\surveycircled{1} Each news item can be traced back to the original webpage, even after the text has been cleaned.\par \surveycircled{2} Republishing and co-\allowbreak{}submission counts are themselves observations in the dissemination research. Hashes still allow training users to remove repeats.\allowbreak{}\par \surveycircled{3} Support for temporal phrase retrieval. The original frequency retained for retrieval cannot be directly considered as a reasonable training weight. \\\addlinespace[3pt]
\surveyDatasetDate{CuraWeb}{2026.06}{\cite{r49}}\label{sr:fill-5-15-0} &
\surveycircled{1} Distinguish expression and content value with nine dimensions of quality and two levels of domain labels. Professional documents can bypass some rules but still require model evaluation. &
\surveycircled{1} Reduce the risk of formula and code deletion due to symbol density, rather than exempting professional pages entirely. \\
\surveyRowCarry{fill-5-15-0}{fill-5-15-1}{CuraWeb} &
\surveycircled{2} After literal deduplication, weight votes for multiple semantic relationships within clusters. &
\surveycircled{2} Do not delete independent technical content on lexical similarity alone. \\
\surveyRowCarry{fill-5-15-1}{fill-5-15-2}{CuraWeb} &
\surveycircled{3} Jointly sample content value and semantic diversity under a fixed token budget. &
\surveycircled{3} Mitigate the concentration on high-quality samples without excluding rare topics from the mixture. \\\addlinespace[3pt]
\surveyDatasetDate{InfiX-\allowbreak{}OpenWeb}{2026.11}{\cite{r50}}\label{sr:fill-5-16-0} &
\surveycircled{1} Exclude spam sites by domain purpose first, then remove duplicates and clear templates from the retained pages. \surveycircled{2} Independently execute model quality filtering and benchmark overlap checks. &
\surveycircled{1} Avoid spending granular rating computational power on low-quality sources across the entire site.\par \surveycircled{2} Lack of information and the presence of test questions are different issues. One score cannot exclude the other. \\
\surveyRowCarry{fill-5-16-0}{fill-5-16-1}{InfiX-\allowbreak{}OpenWeb} &
\surveycircled{3} Downsample overly dominant fields. &
\surveycircled{3} Correct for biases in commercial promotion and other fields after cleaning. An open English subset does not equate to the entire training data for the model. \\\addlinespace[3pt]
\surveyDatasetDate{Atlantic-CC}{2026.12}{\cite{r51}}\label{sr:fill-5-17-0} &
\surveycircled{1} Resiliparse calibrated the full run, preserving formulas, code, and tables. &
\surveycircled{1} Ensure that the extraction criteria reflect the goal of structural retention while preventing generative models from rewriting the text of every page. \\
\surveyRowCarry{fill-5-17-0}{fill-5-17-1}{Atlantic-CC} &
\surveycircled{2} fastText filtering, with small Transformer models routing high and low-scoring samples to ModernBERT only. \surveycircled{3} Cross-\allowbreak{}partition deduplication retained copy numbers and cluster sizes, evaluating overlapping texts in separate partitions. &
\surveycircled{2} Concentrate expensive inference on samples that are difficult to decide at earlier stages. \surveycircled{3} Support adaptive allocation based on repetition while ensuring that pollution is excluded during training and still traceable during auditing. \\
\surveyTableEndGuard
\end{longtable}\endgroup

\subsection{Professional Web Data}\label{sec:1.2}

Specialist web data change both exposure and the unit of evidence. A formula is more informative when its assumptions and derivation survive extraction. A programming tutorial loses the connection between an explanation and its implementation if the parser drops the code block. RedStone~\cite{r52} tested the contribution of web code by comparing web-only training with a mixture of 80\% general web and 20\% web code. In that setup, pass@1 rose from 1.25\% to 5.55\% on HumanEval and from 7.51\% to 13.11\% on MBPP. The comparison supports including web code in this recipe, not a universal mixing ratio.

\subsubsection{Chronology and upstream-downstream relations of domain web corpora}\label{sec:1.2.1}

Figure 5 arranges professional web corpora along three branches: encyclopedic, mathematical and code.

\begin{figure}[!htb]
\centering
\surveypicture{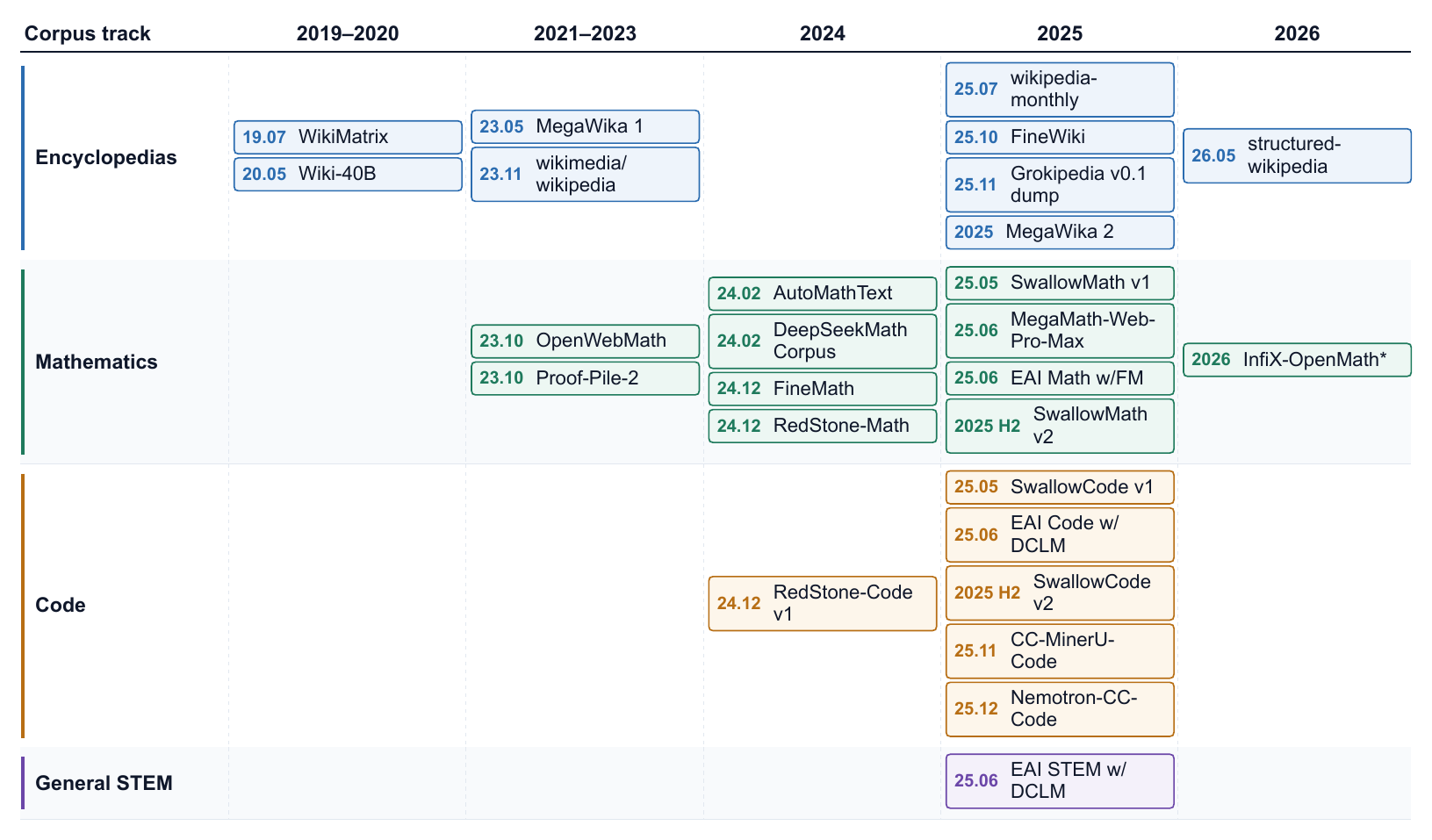}
\surveyfigcaption{Figure 5}{Temporal distribution of datasets and versions.}
\end{figure}

The encyclopedic branch starts earliest: after WikiMatrix \cite{r61} (2019.07) and Wiki-40B \cite{r62} (2020.05), MegaWika \cite{r63} and wikimedia/wikipedia \cite{r64} appear in 2023, followed in 2025 by the monthly wikipedia-monthly \cite{r65} snapshot, the structurally extracted structured-wikipedia \cite{r68}, FineWiki \cite{r66} and Grokipedia \cite{r67}. The mathematical branch concentrates in 2023-2025: OpenWebMath \cite{r55} and Proof-Pile-2 \cite{r56} appear in the same year, AutoMathText \cite{r57}, DeepSeekMath Corpus \cite{r58}, FineMath \cite{r59} and RedStone-Math \cite{r52} follow in 2024, and SwallowMath \cite{r53} v1/v2 and MegaMath-Web-Pro-Max \cite{r60} in 2025. The code branch begins with RedStone-Code v1 \cite{r52} (2024), followed in 2025 by SwallowCode \cite{r53}, CC-MinerU-Code \cite{r46} and Nemotron-CC-Code \cite{r54}. All three branches see second or supplementary versions in 2025, indicating that this stage is dominated by source expansion and version refinement. Months follow the entries in Tables 6 to 8 where specified. Later versions retain the available half-year or year. The asterisk marks InfiX-OpenMath as a scope reference, not a separately dated release.

\FloatBarrier

In Figure 6, solid arrows indicate transfers of corpus text.

\begin{figure}[!htb]
\centering
\surveypicture{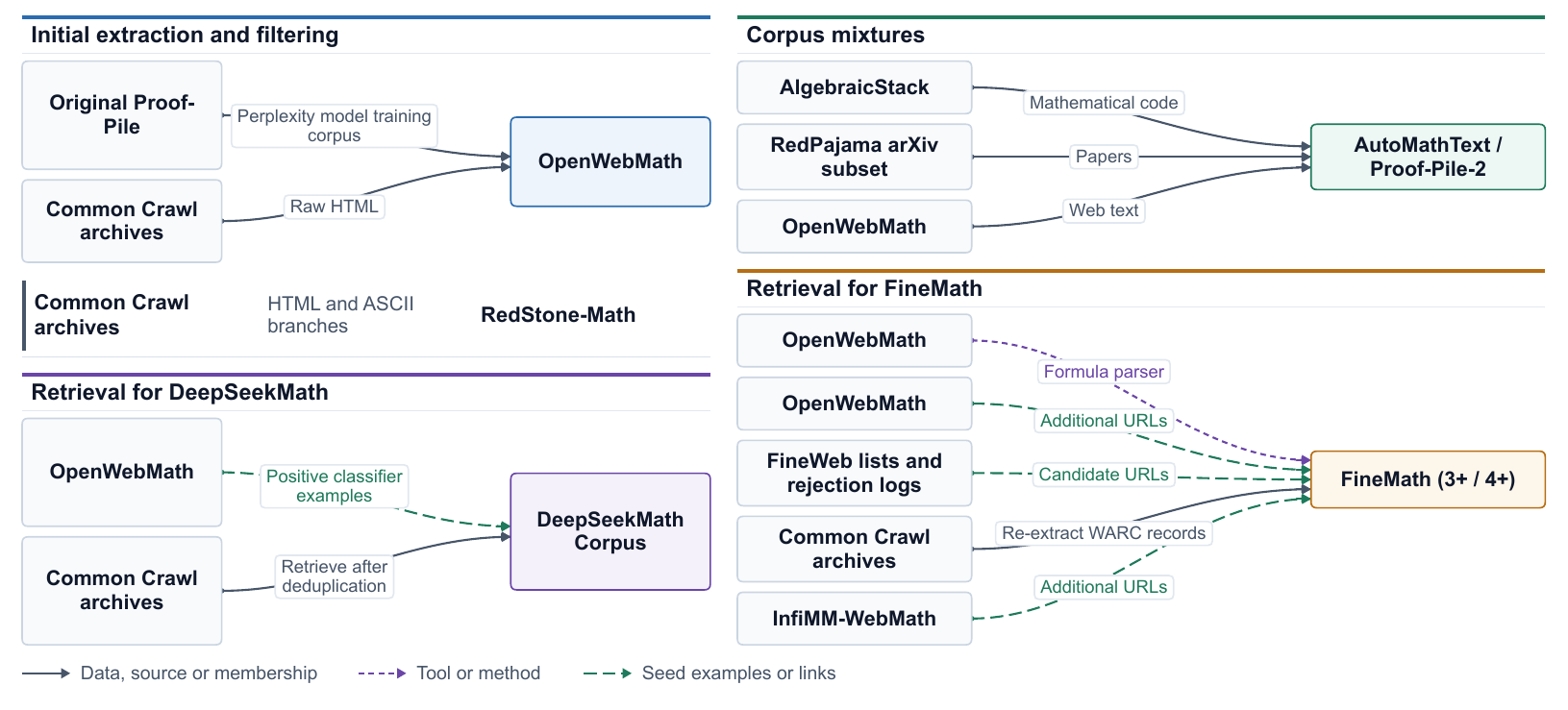}
\surveypanelcaption{Figure 6 (a)}{Mathematical web corpora: source text, retrieval inputs, and extraction methods.}
\end{figure}

Long dashes mark URLs or seed examples used for retrieval. Short dashes indicate a shared tool, classifier or prompt. OpenWebMath \cite{r55} supplies the page text itself to both Proof-Pile-2 \cite{r56} and AutoMathText \cite{r57}.

DeepSeekMath \cite{r58} \textbf{trains a recall classifier using it}, ultimately selecting web pages from Common Crawl. FineMath \cite{r59} \textbf{employs the URL and formula parsing pipeline to re-read the original web pages}. AlgebraicStack provides mathematical code for both Proof-Pile-2 and AutoMathText, but it does not imply that the latter directly adopts the entire Proof-Pile-2 (Figure 6(a)).

\FloatBarrier

\begin{figure}[!htb]
\centering
\surveypicture{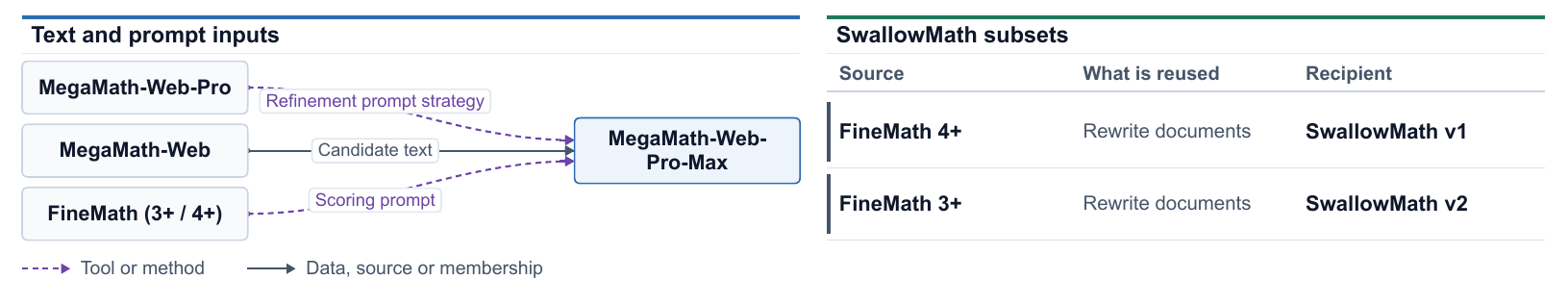}
\surveypanelcaption{Figure 6 (b)}{Document rewriting and reuse of scoring methods.}
\end{figure}

FineMath's subsequent uses are different: SwallowMath \cite{r53} modifies its documentation, EAI's math subset reuses its classifier, and MegaMath-Web-Pro-Max \cite{r60} borrows rating prompts (Figure 6(b)).

\begin{figure}[!htb]
\centering
\includegraphics[width=.95\linewidth]{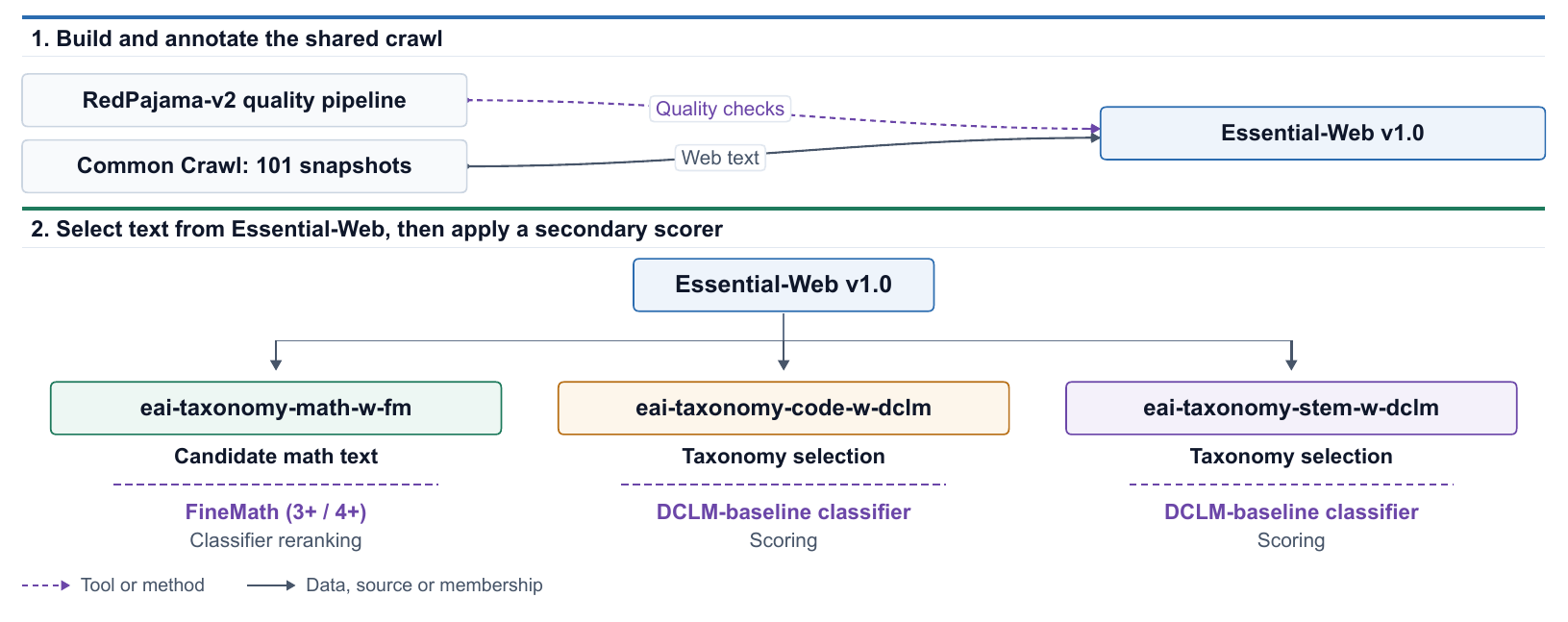}
\surveypanelcaption{Figure 6 (c)}{General annotation base and three domain subsets.}
\end{figure}

Figure 6(c) follows the same distinction through a shared base. Essential-Web supplies the documents for its mathematics, code, and general STEM subsets. FineMath and DCLM supply secondary scores for selection, not three additional collections of training text.

SwallowCode \cite{r53} uses two source pools (Figure 7(a)). Version 1 selects a small subset of Python files indexed by The Stack v2 \cite{r113}, whereas version 2 starts from the full collection.

\FloatBarrier

\begin{figure}[!htb]
\centering
\surveypicture{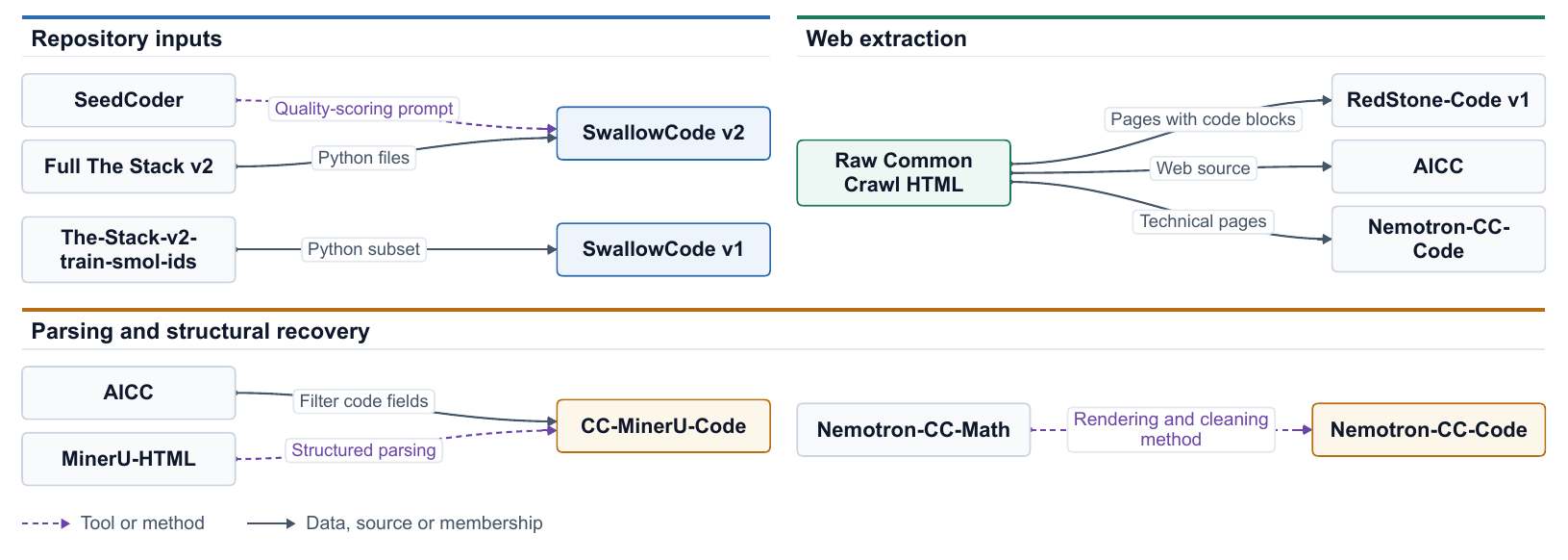}
\surveypanelcaption{Figure 7 (a)}{Code corpora: web pages and repository sources.}
\end{figure}

\FloatBarrier

For encyclopedia data, \texttt{wikipedia-monthly} directly reads the monthly dumps from Wikimedia, FineWiki \cite{r66} and \texttt{structured-wikipedia} parse Enterprise HTML snapshots.

\begin{figure}[!htb]
\centering
\surveypicture{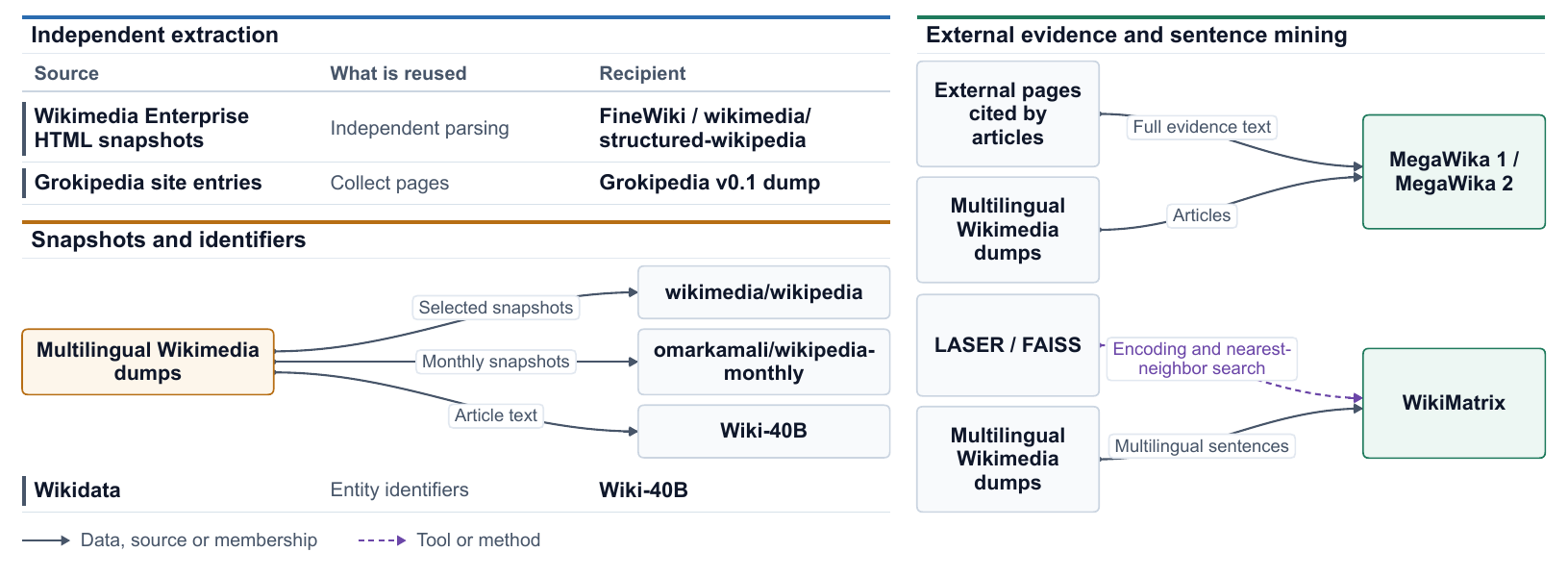}
\surveypanelcaption{Figure 7 (b)}{Encyclopedias: shared sources and independent construction.}
\end{figure}

Grokipedia \cite{r67}'s direct upstream is the station's published entries, some of which are adapted from English Wikipedia (Figure 7(b)).

\FloatBarrier

\subsubsection{From source triage to sample selection in domain pipelines}\label{sec:1.2.2}

\textbf{From source to usable text (S0 to S2).} First, determine the sample unit as a page, code file, sentence pair, legal provision, or paragraph with citations, then select an input that retains the necessary information. If the goal is the correspondence between code and explanation, start from HTML archives (WARC) with code boundaries, not text (WET) that has lost tags. If the goal is the relationship between patent claims and citations, official structured documents are more direct than re-fetching display pages. Then, use tags, URLs, domain names, or metadata to narrow down the candidates, and restore domain structure when removing navigation, ads, and other templates. Coarse screening and extraction are not fixed: RedStone-Math \cite{r52} first locates and then extracts labeled formulas, and for unlabeled ASCII formulas, it first obtains the main text and then filters (Figure 8(a)).

\begin{figure}[!htb]
\centering
\surveypicture{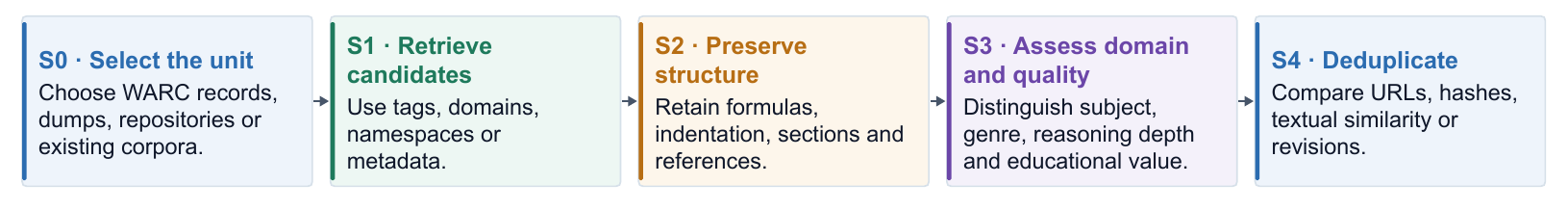}
\surveypanelcaption{Figure 8 (a)}{Specialist web corpora: source selection, retrieval, structural extraction, quality checks, and deduplication (S0 to S4).}
\end{figure}

\textbf{From candidate text to selectable samples (S3 to S5).} Domain relevance and learning value are distinct judgments. Pages containing mathematical symbols may not discuss mathematics. Web pages discussing mathematics may not provide learnable derivations. Projects choose rules, lightweight classifiers, large model scores, or multi-dimensional labels, and can release continuous scores rather than just subsets above a threshold. Deduplication addresses the issue of the same text or near-duplicate reappearances, which can be implemented by URL, exact hash, approximate text, or revision version. Some projects further rewrite, translate, or align the retained original texts. These operations change the sample's representation or organizational units, distinguishing them from faithful extraction, where a more organized format does not necessarily mean content verification.

\FloatBarrier

\textbf{From filtered samples to an auditable release (S6 to S7).} Internal deduplication of corpora, decontamination with test benchmarks, and train/validation splits address issues of duplicate sampling, question leakage, and cross-set associations, respectively, and are not interchangeable. For example, FineMath \cite{r59} checks for overlapping test question fragments, Wiki-40B \cite{r62} is divided by entities, and patent data can be split by time. At publication, URLs, revision numbers, sources, licenses, or quality scores allow users to verify their choices. Validation metrics must correspond to the claims: CC-MinerU-Code \cite{r46}, for instance, uses a character edit similarity of \textbf{0.9093} in the code block analysis from the referenced parsing evaluation, which measures the extent of code block recovery. It contrasts with the model code generation pass rate, which addresses a different issue (Figure 8(b)).

\begin{figure}[!htb]
\centering
\surveypicture{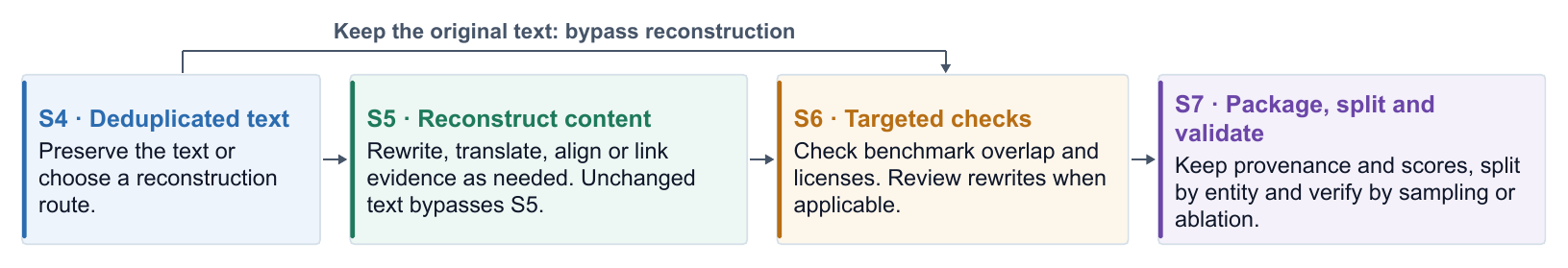}
\surveypanelcaption{Figure 8 (b)}{S5-S7: content reconstruction, targeted checks, and packaging and validation.}
\end{figure}

\FloatBarrier

\subsubsection{Construction differences across code, math, and STEM corpora}\label{sec:1.2.3}

\textbf{(1) Code: Code block fidelity, repository code rewriting, and programming documentation filtering} (Table 6)

The code corpora in Table 6 must first decide what to retain: a single program, the program with its documentation, or a document that explains an algorithm without a complete program. RedStone-Code \cite{r52}, CC-MinerU-Code \cite{r46}, and Nemotron-CC-Code \cite{r54} recover code and context from web pages, differing in their reliance on tag rules, structural parsing, or page rendering. SwallowCode \cite{r53} starts from repository files, focusing on whether the code can be read independently. EAI code subsets select texts based on subject, genre, and inference tags, without requiring every piece to contain a complete program. Code volume alone does not capture these differences.

Table 6 lists web-extracted programming corpora, taxonomy-filtered documentation, and LLM-rewritten repository Python code in entry-date order. For EAI, FDC denotes the subject taxonomy code and DCLM scores filter toward explanatory or Q\&A text.

\begingroup\surveyTableType
\setlength{\SurveyColSpace}{\dimexpr\linewidth-4\tabcolsep\relax}
\renewcommand{\arraystretch}{1.13}
\begin{longtable}{@{}>{\RaggedRight\arraybackslash}p{0.2\SurveyColSpace}>{\RaggedRight\arraybackslash}p{0.45\SurveyColSpace}>{\RaggedRight\arraybackslash}p{0.35\SurveyColSpace}@{}}
\surveyTableTitle{Table 6}{Differentiated construction of web-extracted and rewritten code corpora}\\[2pt]
\toprule
\rowcolor{surveytablehead}
\textbf{Dataset / date} &
\textbf{Construction and filtering} &
\textbf{Problems addressed and scope} \\
\midrule\endfirsthead
\surveyTableContinuation{Table 6}{Differentiated construction of web-extracted and rewritten code corpora}\\[2pt]
\toprule
\rowcolor{surveytablehead}
\textbf{Dataset / date} &
\textbf{Construction and filtering} &
\textbf{Problems addressed and scope} \\
\midrule\endhead
\midrule\endfoot
\bottomrule\endlastfoot
\surveyDatasetDate{RedStone-\allowbreak{}Code v1}{2024.12}{\cite{r52}} &
Coarse screening matches \texttt{<code} or \texttt{<pre} tags across 89 Common Crawl WARC snapshots while excluding version-diff pages such as \texttt{blame.php} and \texttt{diff.php}. Code-block recovery removes hidden nodes, restores boundaries from \texttt{<pre>} or \texttt{<tbody>} parents, verifies code via keyword, call, or assignment features, strips line numbers, and preserves surrounding text. &
WET extracts drop tag boundaries, and diff pages mix old and new code into incoherent snippets. Structural verification separates real programs from highlighted prose while preserving problem descriptions. \\\addlinespace[3pt]
\surveyDatasetDate{SwallowCode (v1 and v2)}{2025.05}{\cite{r53}} &
Version v1 starts from the Python subset of \texttt{The-Stack-v2-train-smol-ids}, filters with \texttt{compile()}, \texttt{pylint} ($\ge 7.0$), and comment rules, and runs two-pass Llama-3.3-70B rewriting (naming/docstrings, then imports and algorithm structure) to yield about 16.1B tokens. Version v2 scales to the full The Stack v2 Python split using Ruff formatting, length bounds, and SeedCoder~\cite{r650} 0-10 scoring, rewriting style and logic in a single Qwen3-235B pass followed by Ruff cleanup (about 49.8B tokens, Apache 2.0). &
Filtering removes unparseable files before rewriting addresses inconsistent style and context-dependent fragments, though syntax validity does not guarantee correct execution. Single-pass rewriting in v2 cuts two-pass inference cost and formatting variance when scaling coverage. \\\addlinespace[3pt]
\surveyDatasetDate{eai-\allowbreak{}taxonomy-\allowbreak{}code-\allowbreak{}w-\allowbreak{}dclm}{2025.06}{\cite{r40}} &
Selects Essential-Web v1.0 documents with primary subject prefixes 004, 005, or 51 (computer science, software, and mathematics), retains blogs, articles, forums, docs, tutorials, and Q\&A requiring at least basic reasoning, and enforces a DCLM score above 0.01811. &
Combining subject taxonomy with reasoning and DCLM filters retains algorithm explanations and related math alongside source code. The resulting 274M documents (564B tokens) include explanatory prose rather than pure source code. \\\addlinespace[3pt]
\surveyDatasetDate{CC-\allowbreak{}MinerU-\allowbreak{}Code}{2025.11}{\cite{r46}} &
A 0.6B model labels simplified HTML blocks with constrained decoding and maps them back to the full DOM, reusing XPath/CSS rules from representative pages per subdomain. Content Lists separate inline code, code blocks, and prose, merge highlighted spans, preserve indentation and blank lines, infer languages, render Markdown fences, and remove exact and near-duplicates with SHA-256 and MinHash-LSH. &
Template rule reuse lowers per-page inference cost without truncating source text, though constrained decoding fixes format rather than classification errors. Line-by-line reconstruction tracks web language, code language, and provenance across roughly 4.58M records. \\\addlinespace[3pt]
\surveyDatasetDate{Nemotron-\allowbreak{}CC-\allowbreak{}Code}{2025.12}{\cite{r54}} &
Fast recall selects programming candidates in Common Crawl before Lynx renders layout-preserving text. Phi-4 strips boilerplate, keeps code, configs, and API docs, and normalizes math to LaTeX, after which Qwen3-30B-A3B scores programming relevance and density on a 1-3 scale, retaining scores 2 and 3. &
Recall-before-render avoids rendering the whole crawl while preserving line breaks, indentation, and inline math in nested layouts. Separate cleaning and scoring exclude navigation or ad pages carrying only stray code snippets. \\
\surveyTableEndGuard
\end{longtable}\endgroup

\textbf{(2) STEM: Formula Reconstruction, Mathematical Derivation, and Interdisciplinary Filtering}

Mathematical corpora face three distinct issues: whether formulas can be restored, whether mathematical web pages can be fully retrieved, and whether retained solutions provide clear derivations. OpenWebMath \cite{r55} and RedStone-Math \cite{r52} address formula representation, DeepSeekMath \cite{r58} iteratively expands the recall range, while FineMath \cite{r59} and SwallowMath \cite{r53} improve derivation samples through hierarchical filtering and text rewriting. STEM filtering also depends on genre. An engineering standard may be useful even if it reads unlike a proof, while an incidental engineering term is insufficient for inclusion. The subset scores reasoning depth within subject and genre.

The EAI code, mathematics, and general STEM subsets in Tables 6 and 7 are selections from Essential-Web v1.0 \cite{r40}, not independent crawls. The pipeline removes exact duplicates across 101 crawl snapshots and near-duplicates within each snapshot. Pages with a math or web-code score above 0.3 bypass selected language and special-character filters. A distilled classifier with 0.5 billion parameters annotated 23.6 billion deduplicated Common Crawl documents across 12 dimensions, including subject, genre, reasoning depth, technical correctness, and extraction quality. Different queries and secondary scores select different views of that corpus. A document can satisfy more than one query, so the subset sizes are not additive.

\begingroup\surveyTableType
\setlength{\SurveyColSpace}{\dimexpr\linewidth-4\tabcolsep\relax}
\renewcommand{\arraystretch}{1.13}
\begin{longtable}{@{}>{\RaggedRight\arraybackslash}p{0.2\SurveyColSpace}>{\RaggedRight\arraybackslash}p{0.45\SurveyColSpace}>{\RaggedRight\arraybackslash}p{0.35\SurveyColSpace}@{}}
\surveyTableTitle{Table 7}{Differentiated construction of mathematical and STEM corpora}\\[3pt]
\toprule
\rowcolor{surveytablehead}
\textbf{Dataset / date} &
\textbf{Dataset-\allowbreak{}specific design} &
\textbf{Problems addressed} \\
\midrule\endfirsthead
\surveyTableContinuation{Table 7}{Differentiated construction of mathematical and STEM corpora}\\[2pt]
\toprule
\rowcolor{surveytablehead}
\textbf{Dataset / date} &
\textbf{Dataset-\allowbreak{}specific design} &
\textbf{Problems addressed} \\
\midrule\endhead
\midrule\endfoot
\bottomrule\endlastfoot
\surveyDatasetDate{OpenWebMath}{2023.10}{\cite{r55}}\label{sr:7-1-0} &
\surveycircled{1} S1 to S2: select pages by mathematical terms, commands or rendering tags. A modified Resiliparse extracts LaTeX from MathJax, MathML, scripts and image alt text without discarding the surrounding prose. &
\surveycircled{1} Avoid missing derivation steps due to different web page formula carriers or separating symbols from explanations.\allowbreak{} \\
\surveyRowCarry{7-1-0}{7-1-1}{OpenWebMath} &
\surveycircled{2} Contextual Filtering (S3-S4, S6): MathScore identifies mathematical context in the input removed of formulas, then performs English recognition, filters based on perplexity using an initial Proof-Pile KenLM model, performs SimHash deduplication, and manually reviews high-\allowbreak{}frequency domain names. &
\surveycircled{2} Distinguish between mathematical arguments and pages containing only currency symbols or numbers. The final corpus contains approximately 14.7 billion tokens. \\\addlinespace[3pt]
\surveyDatasetDate{Proof-Pile-2}{2023.10}{\cite{r56}}\label{sr:7-2-0} &
\surveycircled{1} S0 and S2: combine the RedPajama arXiv subset, OpenWebMath and AlgebraicStack, with about 29B, 15B and 11B tokens, respectively. Scientific papers retain LaTeX and theorem structure. &
\surveycircled{1} Cover formal proofs, natural language explanations, and executable calculations simultaneously. The general text included in training is not part of the fourth subset. \\
\surveyRowCarry{7-2-0}{7-2-1}{Proof-Pile-2} &
\surveycircled{2} Filtering Mathematical Code and Proofs (S3, S6): Collect materials from The Stack, public math repositories, and proof steps, filter by language, such as checking for imports in Python scientific computing libraries. Exclude steps with Isabelle theorem names that overlap with the PISA test set. &
\surveycircled{2} Distinguish between mathematical implementations and general engineering code. Theorem names can also identify proofs that are different in wording but belong to the same problem. \\\addlinespace[3pt]
\surveyDatasetDate{AutoMathText}{2024.02}{\cite{r57}}\label{sr:7-3-0} &
\surveycircled{1} Sequential Scoring (S3): Qwen-72B evaluates whether web pages, papers, or mathematical code exhibit mathematical thinking and facilitate mathematical learning. Normalized logits of two binary responses are multiplied to yield a score. &
\surveycircled{1} A low score on either dimension lowers the product. Mathematical subject matter does not by itself establish that a proof is correct or useful for training. \\
\surveyRowCarry{7-3-0}{7-3-1}{AutoMathText} &
\surveycircled{2} Retained Scoring (S7): Scores are organized by source, with two component scores and their product released for approximately 11.26 million documents. Low-scoring samples are not uniformly removed. &
\surveycircled{2} Users can adjust thresholds or organize difficulty based on training budgets without re-\allowbreak{}evaluating the entire library. \\\addlinespace[3pt]
\surveyDatasetDate{DeepSeekMath Corpus}{2024.02}{\cite{r58}}\label{sr:7-4-0} &
\surveycircled{1} Four rounds of retrieval (S1, S3): Train fastText using 500,000 data blocks from OpenWebMath as positive examples and general webpages as negative examples. Identify and incorporate URLs with more than 10\% mathematical content into the dataset. &
\surveycircled{1} Domain names and paths help identify new pages different from the original seed. By the fourth round, about 98\% of the content was already covered, indicating limited new additions. \\
\surveyRowCarry{7-4-0}{7-4-1}{DeepSeekMath Corpus} &
\surveycircled{2} De-\allowbreak{}duplication and Cleansing (S4, S6): Remove duplicates and filter out similar texts, also exclude pages overlapping with GSM8K, MATH, CMATH, and AGIEval baselines using 10-gram analysis. &
\surveycircled{2} Deduplication cannot exclude the possibility of independent pages restating the test questions, which need to be matched against a benchmark. The final corpus included approximately 35.5 million pages and 120 billion tokens. \\\addlinespace[3pt]
\surveyDatasetDate{FineMath}{2024.12}{\cite{r59}}\label{sr:7-5-0} &
\surveycircled{1} Supplement Recall and Re-\allowbreak{}Resolution (S0-S2): Retrieve the latest and most extensive version of the FineWeb URL from the WARC dataset. Re-examine URLs that were rejected from the initial evaluation with scores of at least 2 points, supplemented with OpenWebMath and InfiMM-\allowbreak{}WebMath URLs. &
\surveycircled{1} Braces are part of LaTeX syntax, and general filtering to recover mistakenly deleted pages cannot be remedied by improving the precision of the final score. \\
\surveyRowCarry{7-5-0}{7-5-1}{FineMath} &
\surveycircled{2} S3, S4 and S6: train a lightweight classifier with three-level labels. A five-point scale rewards stepwise derivations. Release the 3+ tier with 34B tokens and the 4+ tier with 9.6B, using MinHash-LSH deduplication and 13-gram benchmark checks. &
\surveycircled{2} The 4+ tier is part of 3+. Adding the tier sizes counts the 4+ material twice. \\\addlinespace[3pt]
\surveyDatasetDate{RedStone-\allowbreak{}Math}{2024.12}{\cite{r52}}\label{sr:7-6-0} &
\surveycircled{1} Tagged Formulas: Pre-screen and extract context for LaTeX, MathML, etc., using LatexWalker to check syntax. Retain only one source code or image alt text for the same formula, then extract context. &
\surveycircled{1} Preventing the repetition of representations being treated as different steps and excluding grammatically incomplete formulas. Passing a syntax check does not establish mathematical correctness. \\
\surveyRowCarry{7-6-0}{7-6-1}{RedStone-\allowbreak{}Math} &
\surveycircled{2} Untagged Formulas: Extract first, then screen using ASCII-Math, which takes the main text and roughly screens by the number of symbols hit. Train fastText with 100,000 positive examples from HTML-Math and general webpages as negative examples, retaining pages with a score greater than 0.5. &
\surveycircled{2} Recovering pure text-formula presentations from forums or blogs, yielding approximately 4.8 billion tokens, which complement the approximately 11.1 billion tokens from HTML paths. \\\addlinespace[3pt]
\surveyDatasetDate{SwallowMath (v1 and v2)}{2025.05}{\cite{r53}} &
v1 (S5-S6): Rewrite FineMath-4+. Llama-\allowbreak{}3.\allowbreak{}3-\allowbreak{}70B-\allowbreak{}Instruct removes forum metadata, resolves dangling references, and organizes step-by-step solutions into Markdown and LaTeX expressions. \par v2 (S0, S2, S5): Expand to FineMath-3+, first perform length filtering and extract mathematical text, then generate question-\allowbreak{}answer (approximately 13.6B tokens) and textbook-\allowbreak{}style (approximately 18.3B tokens) texts. &
Version 1 rewrites passages that refer to an earlier post or figure so they can stand alone. Added conditions must still match the original problem. A uniform format does not verify facts. \par The looser v2 threshold admits noisier pages. The two styles explain either a solution or the underlying concepts. \\\addlinespace[3pt]
\surveyDatasetDate{MegaMath-\allowbreak{}Web-\allowbreak{}Pro-\allowbreak{}Max}{2025.06}{\cite{r60}} &
\surveycircled{1} Layered Scoring (S1, S3): Sample from MegaMath-Web by year, score with Llama-\allowbreak{}3.\allowbreak{}1-\allowbreak{}70B-\allowbreak{}Instruct using FineMath criteria on a 0-5 scale, and take \ensuremath{\geq}3 as positive examples. After cleaning the classifier input, use fastText to score the entire pool with a 0.4 threshold.\par \surveycircled{2} Post-Recall Refinement (S3, S5): Adding long derivation seeds would reduce recall to about 20B tokens, so this was not adopted. The final recalled text was rewritten using MegaMath-\allowbreak{}Web-\allowbreak{}Pro strategies, resulting in over 70B tokens. &
\surveycircled{1} Stratified sampling covers pages from different years without scoring all 263.9 billion candidate tokens with the large model. \surveycircled{2} Avoiding over-\allowbreak{}prioritizing one derivation style during recall, maintaining coverage first and then improving the quality of the selected texts. \\\addlinespace[3pt]
\surveyDatasetDate{eai-\allowbreak{}taxonomy-\allowbreak{}math-\allowbreak{}w-\allowbreak{}fm}{2025.06}{\cite{r40}} &
\surveycircled{1} FDC Main or Secondary Labels with a Prefix of 51 Enter the Candidate Pool, Approximately 116 Million.\par \surveycircled{2} Only the Final Ranked Candidates Are Fine-Matched with the FineMath Classifier, Retaining Scores \ensuremath{\geq}3.25.\par \surveycircled{3} Use a Normalized Text 13-gram Bloom Filter to Check for Baseline Overlaps. &
The project reuses the FineMath classifier, not the FineMath documents. It selects from pages that upstream extraction retained, avoiding another pass of formula parsing over the full crawl. The resulting subset contains approximately 21.6 million pages and 34 billion tokens. \\\addlinespace[3pt]
\surveyDatasetDate{eai-\allowbreak{}taxonomy-\allowbreak{}stem-\allowbreak{}w-\allowbreak{}dclm}{2025.06}{\cite{r40}} &
\surveycircled{1} FDC Main and Secondary Labels Must Belong to the STEM Domain.\par \surveycircled{2} Exclude Judgments Based on Depth of Reasoning, Uncertainty, or Missing Values.\par \surveycircled{3} Set genre criteria by discipline. Engineering, for example, admits standards and lecture transcripts.\par \surveycircled{4} DCLM Score >0.01811. &
A single genre list can exclude engineering standards or admit unsuitable texts in other fields. Subject labels, discipline-specific genres and reasoning scores address different errors. The experiments used about 912 billion tokens, compared with 1,742 billion in the full release. \\
\surveyTableEndGuard
\end{longtable}\endgroup

\textbf{(3) Encyclopedic: Sentence Pairs, Full Entries, and Citation Relations} (Table 8)

Wikipedia datasets often come from the same knowledge source, but the learning units are different. WikiMatrix \cite{r61} uses cross-article matching to find parallel sentences, thus not aiming to preserve entire articles. Wiki-40B \cite{r62} retains paragraph and chapter boundaries to serve continuous text modeling. MegaWika \cite{r63} includes both the article and the external evidence it cites. Projects that parse entire articles have their own focuses: monthly dumps focus on update efficiency, FineWiki \cite{r66} on the preservation of tables and formulas, and structured-wikipedia \cite{r68} on maintaining the correspondence between the main text, tables, citations, and revision records (Table 8).

\begingroup\surveyTableType
\setlength{\SurveyColSpace}{\dimexpr\linewidth-4\tabcolsep\relax}
\renewcommand{\arraystretch}{1.13}
\begin{longtable}{@{}>{\RaggedRight\arraybackslash}p{0.2\SurveyColSpace}>{\RaggedRight\arraybackslash}p{0.45\SurveyColSpace}>{\RaggedRight\arraybackslash}p{0.35\SurveyColSpace}@{}}
\surveyTableTitle{Table 8}{Differentiated construction of encyclopedia corpora}\\[3pt]
\toprule
\rowcolor{surveytablehead}
\textbf{Dataset / date} &
\textbf{Dataset-\allowbreak{}specific design} &
\textbf{Problems addressed} \\
\midrule\endfirsthead
\surveyTableContinuation{Table 8}{Differentiated construction of encyclopedia corpora}\\[2pt]
\toprule
\rowcolor{surveytablehead}
\textbf{Dataset / date} &
\textbf{Dataset-\allowbreak{}specific design} &
\textbf{Problems addressed} \\
\midrule\endhead
\midrule\endfoot
\bottomrule\endlastfoot
\surveyDatasetDate{WikiMatrix}{2019.07}{\cite{r61}} &
\surveycircled{1} Cross-article sentence mining (S2 to S3): split and deduplicate sentences, check their language with fastText, and retrieve candidates in both directions using LASER embeddings. Ratio-margin scoring does not require articles to link to one another. \par\surveycircled{2} Retrieval and validation (S3 and S7): use a quantized FAISS index, release continuous scores, and compare thresholds in translation experiments. &
\surveycircled{1} Identify parallel expressions across articles and suppress high-\allowbreak{}frequency generic sentences that are similar to many sentences. \surveycircled{2} Avoid full pairwise comparisons to make large-scale matching feasible. There are approximately 135 million parallel sentence pairs, not webpages or tokens. \\\addlinespace[3pt]
\surveyDatasetDate{Wiki-40B}{2020.05}{\cite{r62}} &
\surveycircled{1} The narrative structure (S1-S2) is retained, with entries without corresponding Wikidata entities filtered, disambiguation and redirect pages resolved, tables and non-article sections removed, and boundary markers added. \surveycircled{2} Entity bucketing and vocabulary sampling (S7) is performed with a split of 90:5:5, and samples are taken in a language-\allowbreak{}balanced manner. &
\surveycircled{1} Serve continuous language modeling, at the cost of being unable to reconstruct deleted tables from the final product. Units are in characters, 40B.\par \surveycircled{2} Avoid the same entity appearing in different sets across languages and versions to reduce the dominance of high-\allowbreak{}resource languages in the shared vocabulary. \\\addlinespace[3pt]
\surveyDatasetDate{MegaWika (v1 and v2)}{2023.05}{\cite{r63}} &
In v1, passage-source pairs carry translations, event labels and generated questions. In v2, each citation has an offset within its sentence, and the article retains its headings and tables. The authors scored 50,000 web sources, sampling 1,000 in each of 50 languages, to train an XLM-R source-quality model. The public release includes code to retrieve cited text rather than redistributing that text inline. &
An article can cite a URL even when the cited text cannot be recovered. The quality score rates the retrieval and readability of that text, not the truth of its claims. The v2 pipeline supports incremental processing, but the paper does not report a schedule of completed monthly releases. \\\addlinespace[3pt]
\surveyDatasetDate{wikimedia/\allowbreak{}wikipedia}{2023.11}{\cite{r64}} &
Streaming Pure Text Snapshots (S0-S2, S7): Check the dump completion status, decompress by multistream index byte offsets. Retain non-empty, non-redirect entries in the main namespace. Clean media links with multilingual aliases, and release each record with its ID, URL, title and text. &
Avoid the memory overhead of decompressing the entire database and incomplete snapshots. Pure text is convenient for loading, but relationships are lost after removing references and tables, and cannot be reconstructed from the final product. \\\addlinespace[3pt]
\surveyDatasetDate{omarkamali\allowbreak{}/\allowbreak{}wikipedia-\allowbreak{}monthly}{2025.07}{\cite{r65}} &
For Monthly Rebuilds (S0, S2, S7): Resume official monthly dumps from breakpoints. Parse with syntax trees, deterministic rules, and vetted multilingual namespace labels, scheduling tasks by real-time memory, providing subsets of articles in different sizes. &
Handle memory peaks during snapshot disconnections, language-\allowbreak{}specific template name differences, and parallel parsing of complex templates. The update source is official snapshots, not the 2023 version pure text final product. \\\addlinespace[3pt]
\surveyDatasetDate{FineWiki}{2025.10}{\cite{r66}} &
\surveycircled{1} Pre-rendered Structural Extraction (S0, S2): Preserve titles, lists, code, tables, and formulas from Enterprise HTML. Save infoboxes as JSON, including has\_math for formula pages, retaining revision markers and original Wikitext. \surveycircled{2} Language and Fragment Filtering (S3): Verify writing systems and article languages, filtering short entries without infoboxes. &
\surveycircled{1} Prevent the loss of knowledge when deleting templates while retaining readable text, structured fields, and traceability evidence. \surveycircled{2} Remove untranslated English text from small language snapshots, but avoid mistakenly deleting items with complete infoboxes due to character count. \\\addlinespace[3pt]
\surveyDatasetDate{Grokipedia v0.1 dump}{2025.11}{\cite{r67}} &
Distinguish between Collection and Creation Sources (S0, S2, S6): Extract title levels, references, and segmented context of published entries, distinguishing between Wiki adaptations and site-\allowbreak{}licensed content. Document methods for constructing reference samples with high-edited Wiki entries. &
The web pages are truly sampled, and do not represent that the full texts are written by humans or consistent. The comparison concerns the dump and the contrastive sampling procedure. It does not establish that the full site is a human-curated encyclopedia or a verified pretraining corpus. \\\addlinespace[3pt]
\surveyDatasetDate{wikimedia/\allowbreak{}structured\allowbreak{}-\allowbreak{}wikipedia}{2026.05}{\cite{r68}}\label{sr:8-8-0} &
\surveycircled{1} Evidence and Revision Quality (S2-S3): Parse chapter, infobox, table, and reference sections from English and French Enterprise HTML, linking text with identifiers, retaining row and column metadata, and associating with Wikidata QIDs, revision versions, and the corresponding LiftWing scores. &
\surveycircled{1} Readers can locate the corresponding columns, statements, and revision versions. Risk scores are not fact labels. \\
\surveyRowCarry{8-8-0}{8-8-1}{wikimedia/\allowbreak{}structured\allowbreak{}-\allowbreak{}wikipedia} &
\surveycircled{2} Heterogeneous Structure Storage (S4, S7): Use Arrow for stable fields, JSON strings for deep or polymorphic fields, standardizing field order and schema. Keep the latest revision for each entry ID as recommended. &
\surveycircled{2} Avoid incompatibilities in field types across items. Version deduplication is a recommendation, not a guarantee of no duplicates before release. \\
\surveyTableEndGuard
\end{longtable}\endgroup

The intended target determines whether a cleaning step removes noise or evidence. Wiki-40B \cite{r62} removes tables to recover continuous prose. FineWiki \cite{r66} retains tables as a source of facts, and structured-wikipedia also preserves links between cells, headers, and textual references. A metric for article fluency cannot assess whether a table value is still traceable to the right header (Table 8).

\subsection{Document Data}\label{sec:1.3}

A web page about a document is not the document itself. A news summary of an annual report may quote a number but omit the accounting period, unit, and table heading. A paper abstract may omit the assumptions behind an equation, just as a report of a judgment may omit the reasoning connecting a ruling to the facts of the case. Collecting and parsing the primary document can recover those relationships. Scanned newspapers, theses, and non-English publications also extend historical and linguistic coverage. The relevant measures are therefore not just new tokens but the primary sources recovered, the structure retained, and the reliability of the resulting text.

\subsubsection{Source lineage of academic, legal, newspaper, and medical literature}\label{sec:1.3.1}

Figure 9 lists 19 document corpora. S2ORC \cite{r69} is the sole entry for 2020. The seven entries for 2023 are unarXive 2022 \cite{r70}, LeXFiles \cite{r71}, peS2o \cite{r73}, MultiLegalPile \cite{r74}, American Stories \cite{r72}, Duxiaoman FinCorpus \cite{r75}, and BBT-FinCorpus \cite{r76}. The figure lists three entries each for 2024 and 2025. In 2026 it lists Darwin-Science \cite{r83}, arXiv TeX Corpus Full \cite{r84}, French-Science-Commons \cite{r85}, DutchMedicalTextV3 \cite{r86}, and the September entry for arXiv Complete Corpus \cite{r618}.

\begin{figure}[!htb]
\centering
\surveypicture{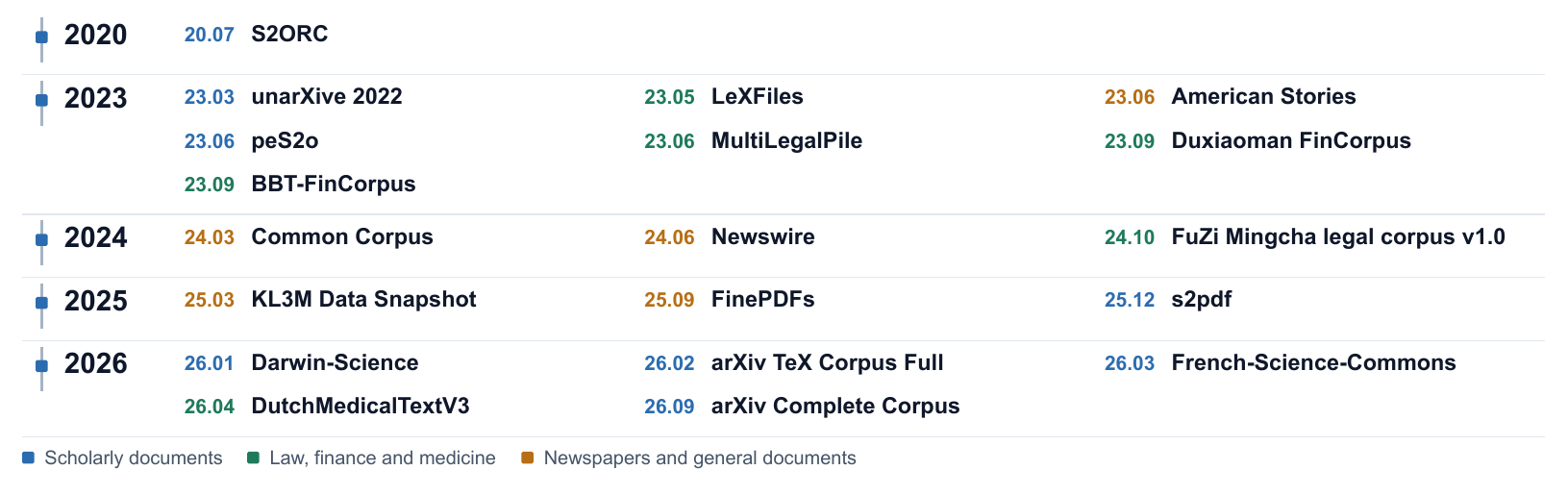}
\surveyfigcaption{Figure 9}{Timeline of document corpora and parsing tools.}
\end{figure}

Whereas several early collections are defined by discipline, FinePDFs \cite{r81} and s2pdf \cite{r82} address a different problem: which parts of a PDF can be recovered from a text layer or a page image. Scientific source archives and medical collections also differ in what their licenses permit projects to redistribute.

peS2o \cite{r73} obtains full text from S2ORC \cite{r69} and adds titles and abstracts from S2AG.

\FloatBarrier

Darwin-Science \cite{r83} includes subsets of S2ORC, arXiv \cite{r84} and PubMed Central through TxT360.

\begin{figure}[!htb]
\centering
\surveypicture{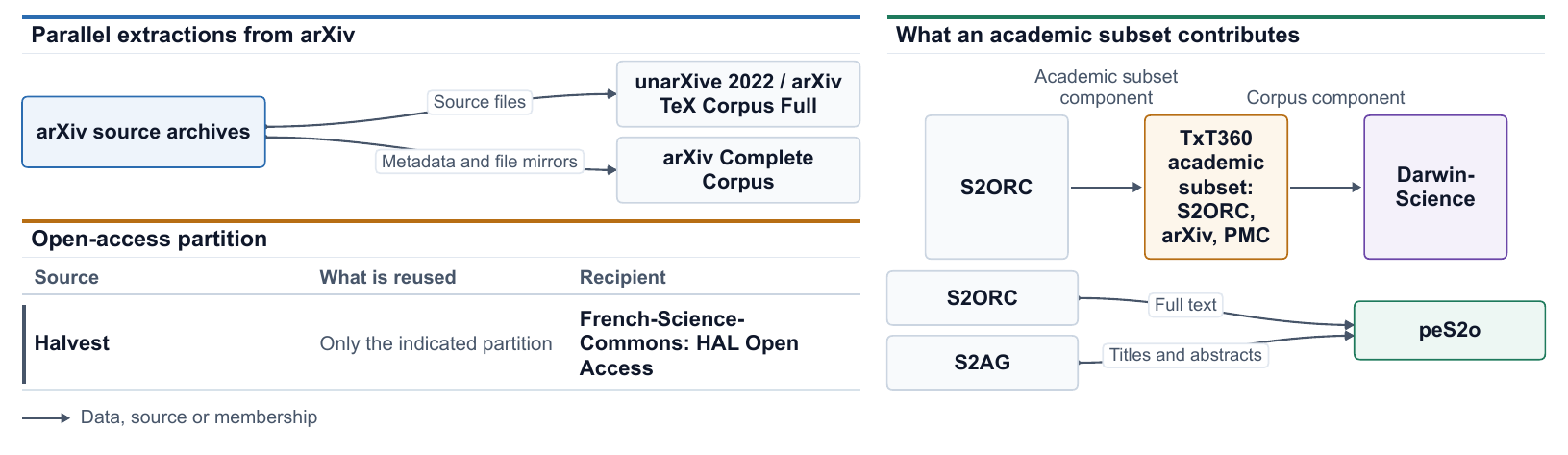}
\surveypanelcaption{Figure 10 (a)}{Document corpus dependencies: scientific archives, metadata, and collection subsets.}
\end{figure}

S2ORC is therefore an indirect source for Darwin-Science. Both unarXive 2022 \cite{r70} and arXiv TeX Corpus Full \cite{r84} process original arXiv source archives. They may cover the same papers, but neither release documents a transfer of processed records between the two. arXiv Complete Corpus \cite{r618} takes metadata from the arXiv OAI-PMH arXivRaw interface and submission files from the GCS mirror and S3 archives. Its August to September 2026 snapshot links metadata, version histories, submission files and rendered documents. It does not derive from either processed release (Figure 10(a)).

\FloatBarrier

The same distinction applies to other fields. LeXFiles \cite{r71} only includes the U.S. legislative part from Pile of Law \cite{r90}, while MultiLegalPile \cite{r74} uses the updated Pile of Law as one of its four components. American Stories \cite{r72} and Newswire \cite{r78} handle the scanned newspapers from Chronicling America: the former reassembles full reports, while the latter identifies independent dispatches from front-page reports. The commonality is the original newspapers, not a derived dataset.

\begin{figure}[!htb]
\centering
\surveypicture{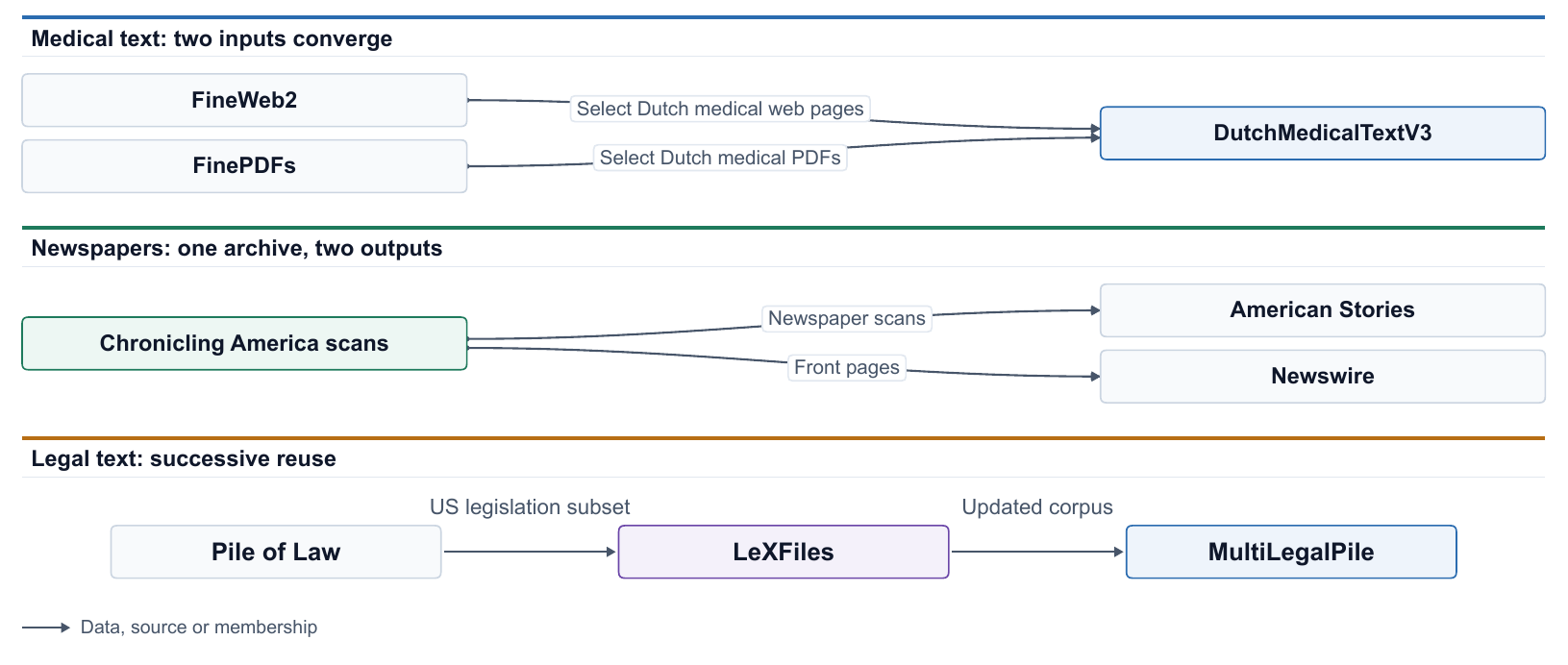}
\surveypanelcaption{Figure 10 (b)}{Legal literature, historical newspapers, and medical literature.}
\end{figure}

In contrast, DutchMedicalTextV3 \cite{r86} screens about 500,000 Dutch medical PDFs from FinePDFs \cite{r81}, with clear subset reuse relationships. French-Science-Commons \cite{r85} inherits only from the HAL Open Access partition of Halvest, not the entire library (Figure 10(b)).

\FloatBarrier

\subsubsection{Parsing paths and staged governance in document pipelines}\label{sec:1.3.2}

\textbf{Determine the collection targets and record units (S0-S2).} First, clarify the target language, discipline, legal domain, or genre, then define which sources can be included and which texts can be redistributed. Record the available source identifiers, versions, times, and licenses during collection. Exclude damaged files, unreadable archives, and identical binary copies before running expensive parsers. Here, ``identical'' must be defined: two files with different hashes can still be the preprint and published versions of the same paper. S2ORC \cite{r69} therefore identifies works by title and DOI, while FinePDFs \cite{r81} excludes identical PDFs at the file level. These treatments are not interchangeable (Figure 11(a)).

\begin{figure}[htb]
\centering
\surveypicture{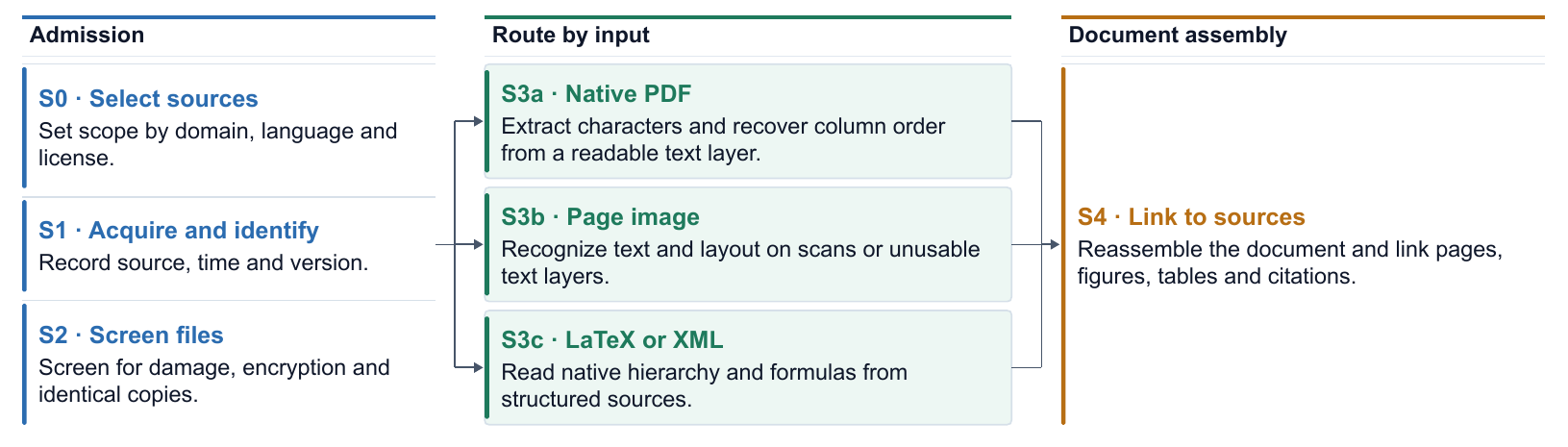}
\surveypanelcaption{Figure 11 (a)}{Document corpus construction: source selection, extraction by input format, and document assembly (S0 to S4).}
\end{figure}

\textbf{Parse by input conditions, then reconstruct semantic units (S3-S4).} For PDFs with available text layers, characters can be extracted directly, and the reading order can be restored based on the layout. For scanned pages lacking reliable character streams, region detection and optical character recognition (OCR) are needed, or the entire page can be recognized by a visual language model. When source files are available, such as LaTeX or XML, the original layers and formulas can be read directly to avoid reconstructing symbols from pixels. The results do not necessarily need to be unified as unmarked plain text: newspapers may need to reassemble titles, authorship, and multicolumn text into a coherent piece. Scientific texts may need to preserve formula source codes and in-text citations, and stored theses by page should carry document identifiers and page numbers to facilitate the restoration of the full text. \textbf{Preserve relationships first, then decide whether to discard,} to avoid excluding potentially useful representations during extraction.

\FloatBarrier

\textbf{Decide on repairs, exclusions, and mergers by target (S5-S8).} Length, language confidence, character distribution, and word probabilities can identify anomalies, but the granularity of the judgment should match the scope of the error: a single chapter of gibberish does not mean the entire paper is useless, and a block of unreadable ads does not mean the entire newspaper should be deleted. Correctable word breaks or scanning errors can be fixed first. Unreliable parts can be excluded. For nearly duplicate documents, general reprints can be identified by hash proximity, while modified telegrams require a combination of source semantics and dissemination time. Domain classification, educational value scoring, privacy identification, and license revalidation are configured by context. Figure 11(b) shows why thresholds depend on context: numerical density can flag noise in scientific prose, but a table of financial results may consist mainly of numbers.

\begin{figure}[htb]
\centering
\surveypicture{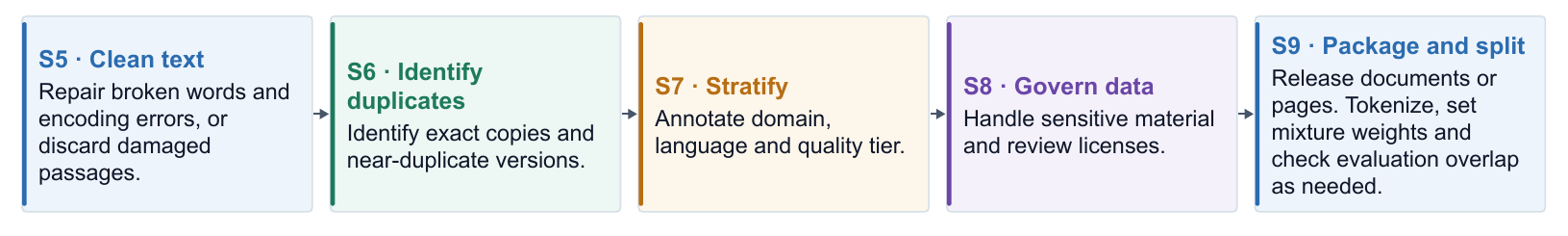}
\surveypanelcaption{Figure 11 (b)}{Back part: cleaning, deduplication, tiering, and packaging (S5-S9).}
\end{figure}

\textbf{Generate samples for pretraining and verification (S9).} The final representations can be JSONL, structured Markdown, or pre-tokenized Parquet with source indices. Tokenization, proportioning, and decontamination address three different issues: time slicing specifies which periods of literature are used to validate the model. Resampling changes the probability of each sub-corpus appearing in training without altering the original corpus composition. Decontamination checks for overlaps in designated evaluation texts. Whether to implement these steps and what thresholds to use should be reported in the project documentation, not generalized from one corpus to all.

\FloatBarrier

\subsubsection{Differentiated construction strategies by document type}\label{sec:1.3.3}

Table 9 compares the source documents, the relationships preserved by parsing, and the unit in which the corpus is released. A count of pages is not a count of complete documents.

\begingroup\surveyTableType
\setlength{\SurveyColSpace}{\dimexpr\linewidth-4\tabcolsep\relax}
\renewcommand{\arraystretch}{1.13}
\begin{longtable}{@{}>{\RaggedRight\arraybackslash}p{0.2\SurveyColSpace}>{\RaggedRight\arraybackslash}p{0.4\SurveyColSpace}>{\RaggedRight\arraybackslash}p{0.4\SurveyColSpace}@{}}
\surveyTableTitle{Table 9}{Differentiated construction of document corpora}\\[3pt]
\toprule
\rowcolor{surveytablehead}
\textbf{Dataset / date} &
\textbf{Dataset-\allowbreak{}specific design} &
\textbf{Problems addressed} \\
\midrule\endfirsthead
\surveyTableContinuation{Table 9}{Differentiated construction of document corpora}\\[2pt]
\toprule
\rowcolor{surveytablehead}
\textbf{Dataset / date} &
\textbf{Dataset-\allowbreak{}specific design} &
\textbf{Problems addressed} \\
\midrule\endhead
\midrule\endfoot
\bottomrule\endlastfoot
\surveyDatasetDate{S2ORC}{2020.07}{\cite{r69}}\label{sr:9-1-0} &
\surveycircled{1} Match paper versions by title similarity and DOI. &
\surveycircled{1} Preprints and published versions can reference the same scholarly work. \\
\surveyRowCarry{9-1-0}{9-1-1}{S2ORC} &
\surveycircled{2} Extract titles and authors using ScienceParse, and chapters and citations with Grobid. LaTeX provides formulas, tables, and text, without participating in metadata selection. \surveycircled{3} Prioritize metadata from open sources and complete information. In case of a tie, choose the combination with fewer sources. &
\surveycircled{2} Avoid introducing parser field weaknesses or improperly formatted author macros into the entire database.\par \surveycircled{3} Reduce inconsistencies in author, title, and abstract across different versions. \\
\surveyRowCarry{9-1-1}{9-1-2}{S2ORC} &
\surveycircled{4} Expand cited intervals, removing misidentified equation numbers. Assemble full papers or metadata and references based on open access status. &
\surveycircled{4} While controlling the release scope of the full text, ensure that non-\allowbreak{}full-\allowbreak{}text records contribute to the citation network. \\
\surveyRowCarry{9-1-2}{9-1-3}{S2ORC} &
\surveycircled{5} Harmonize the Jaccard similarity and inclusion degree of references using 3-gram character sequences. The highest score must exceed 0.8. &
\surveycircled{5} A total of 380.5 million cross-paper links were obtained, with 156.5 million traceable to the cited text. 81.1 million records are papers, not open full texts. \\\addlinespace[3pt]
\surveyDatasetDate{unarXive 2022}{2023.03}{\cite{r70}}\label{sr:9-2-0} &
\surveycircled{1} Flatten multi-file TeX projects using latexpand, then convert to XML and extend to JSON using Tralics. &
\surveycircled{1} Read section and formula boundaries from the source files rather than inferring them from the rendered PDF. \\
\surveyRowCarry{9-2-0}{9-2-1}{unarXive 2022} &
\surveycircled{2} Preserve nested sections, numbers, and types. Link references to references, figure captions, and original mathematical expressions within the text. \par \surveycircled{3} Parse references using GROBID and align internal URLs with OpenAlex. &
\surveycircled{2} Preserve in-text references to figures and equations. Captions stand in for figures and tables as text, not as images. \surveycircled{3} On the same arXiv source material from 1991 to 2020, reported citation-link completeness was 44.4\%, compared with 42.6\% for unarXive 2020. This measures citation linking, not full-text parsing accuracy. \\\addlinespace[3pt]
\surveyDatasetDate{LeXFiles}{2023.05}{\cite{r71}}\label{sr:9-3-0} &
\surveycircled{1} Incorporating six English legal systems and ten seed corpora into the same design, including statutes, cases, and contracts. The legal-c4 subset is saved separately and not included in the pre-training corpus. &
\surveycircled{1} Considering different sampling domains and genres, avoid equating legal webpages with legal statutes or judgments. \\
\surveyRowCarry{9-3-0}{9-3-1}{LeXFiles} &
\surveycircled{2} Setting the upper limit for American cases to 1965. &
\surveycircled{2} Minimize the influence of outdated early American case standards. No uniform time boundaries apply to other regions. \\
\surveyRowCarry{9-3-1}{9-3-2}{LeXFiles} &
\surveycircled{3} Configuring the sampling probability based on the size of the sub-database to the power of -0.5 and providing preset training/\allowbreak{}test splits along with contiguous sequences of 512 tokens. &
\surveycircled{3} The weight of US case samples decreased from 59.2\% to 34.7\%, while the weight of Canadian legislative samples increased from 0.2\% to 1.9\%. Adjusting exposure rates rather than the number of original documents. Blocks are adapted for shorter input windows. \\\addlinespace[3pt]
\surveyDatasetDate{American Stories}{2023.06}{\cite{r72}}\label{sr:9-4-0} &
\surveycircled{1} YOLOv8 identifies and locates eight types of layout objects (title, header, body, text line, etc.) for transcription.\allowbreak{} \surveycircled{2} MobileNetV3 distinguishes clear and ambiguous text, transcribing only clear text and skipping advertisements and tables. &
\surveycircled{1} Avoid entire-page Optical Character Recognition (OCR) misalignment of adjacent headlines, advertisements, and captions. \surveycircled{2} Do not incur transcription costs for incomprehensible text. This limitation prevents the dataset from fully representing the full content of a newspaper page. \\
\surveyRowCarry{9-4-0}{9-4-1}{American Stories} &
\surveycircled{3} EffOCR converts character or word recognition into a nearest-\allowbreak{}neighbor visual vector search.\par \surveycircled{4} Cross-column articles reassemble articles based on spatial positioning and semantic coherence. &
\surveycircled{3} Adapt for historical fonts to support parallel transcription on CPU. \surveycircled{4} Nearly 20 million scanned pages yield about 438 million structured articles. ``page'' and ``article'' represent different statistical units. \\\addlinespace[3pt]
\surveyDatasetDate{peS2o}{2023.06}{\cite{r73}}\label{sr:9-5-0} &
\surveycircled{1} Use full text for s2orc and abstract for s2ag. Metadata and content are sourced separately, with references and figures removed from the content path. \surveycircled{2} Full text employs paragraph-\allowbreak{}level voting with constraints of at least 500 words and five paragraphs. Chapters are excluded if their average log probability is below \ensuremath{-}20. Abstract constraints are set at 50-1,000 words. &
\surveycircled{1} Increase thematic coverage beyond limited full-text coverage while maintaining a continuous stream of text.\par \surveycircled{2} Identify local code pages without discarding other sections, avoiding the misuse of full-text thresholds for abstracts. \\
\surveyRowCarry{9-5-0}{9-5-1}{peS2o} &
\surveycircled{3} V2 detects abnormal spaces between characters in high-risk abstracts. Fragments exceeding four characters are discarded. \surveycircled{4} Training and validation sets are divided based on publication date. &
\surveycircled{3} Capture OCR distortions that conventional filtering would miss. The s2ag training set reduced from approximately 59.38 million to approximately 30.57 million.\par \surveycircled{4} Use December 1, 2022 as the cutoff. Use later publications for validation. \\\addlinespace[3pt]
\surveyDatasetDate{MultiLegal\allowbreak{}Pile}{2023.06}{\cite{r74}}\label{sr:9-6-0} &
\surveycircled{1} Combine the updated Pile of Law, EU laws retrieved by SPARQL, 29 source-\allowbreak{}specific documents, and webpages selected from mC4. &
\surveycircled{1} MultiLegalPile covers 24 languages and 17 jurisdictions. Bulk downloads, proprietary XML and unstructured web pages require different extraction methods. \\
\surveyRowCarry{9-6-0}{9-6-1}{MultiLegal\allowbreak{}Pile} &
\surveycircled{2} Legal experts write article/\allowbreak{}precedent references regular expressions by language and jurisdiction, with two rounds of sampling to correct false positives. &
\surveycircled{2} No need to run expensive classifiers on full web pages. The precision for English samples improves from 20\% to 85\%, and for French samples from 65\% to 100\%. \\
\surveyRowCarry{9-6-1}{9-6-2}{MultiLegal\allowbreak{}Pile} &
\surveycircled{3} Annotate genres, languages, and jurisdictions separately, listing legal\_mc4, retaining licenses for each subset. Partition with compressed JSONL. &
\surveycircled{3} Data is selected based on jurisdiction and licensing, avoiding the need to accept or reject sources by website alone. \\\addlinespace[3pt]
\surveyDatasetDate{Du Xiaomian FinCorpus}{2023.09}{\cite{r75}}\label{sr:9-7-0} &
\surveycircled{1} The texts are organized by business source: announcements, financial news, deep articles, and professional tests. A total of 60 GB of text includes announcements and \texttt{fin\_\allowbreak{}exam.\allowbreak{}jsonl}. &
\surveycircled{1} Original disclosures and news rephrasings, conceptual literature are distinguished and do not merge into ``financial text''. \\
\surveyRowCarry{9-7-0}{9-7-1}{Du Xiaomian FinCorpus} &
\surveycircled{2} The document source is annotated with \texttt{meta.source} to enable sampling configuration.\allowbreak{} \par \surveycircled{3} Standardize the notation for numbers, percentages and currencies. Remove boilerplate disclaimers and nearly identical reprints. &
\surveycircled{2} Same-venue flash news are controlled to avoid occupying other sources. \surveycircled{3} Header-\allowbreak{}mismatch, inconsistent numerical formats, and undisclosed de-\allowbreak{}duplication parameters for duplicated parsing templates. \\\addlinespace[3pt]
\surveyDatasetDate{BBT-\allowbreak{}FinCorpus}{2023.09}{\cite{r76}}\label{sr:9-8-0} &
\surveycircled{1} Construct a corpus of approximately 300 GB from multi-source Chinese financial texts. The main materials are about 2 TB of original announcement PDFs. &
\surveycircled{1} Extract financial content from the original announcement files. 2 TB represents one category of original file size, and 300 GB represents the corpus text size. \\
\surveyRowCarry{9-8-0}{9-8-1}{BBT-\allowbreak{}FinCorpus} &
\surveycircled{2} For such inputs, the materials summarize text layer extraction and OCR separation, cross-page table cell restoration, and precise or approximate duplicate removal of reprinted texts. &
\surveycircled{2} Address unnecessary full-page Optical Character Recognition (OCR) scans, misaligned cross-page numerical data, and repeated retransmission of financial articles. The two reported financial workflows do not establish which algorithms, thresholds or fields were specific to BBT-FinCorpus. \\\addlinespace[3pt]
\surveyDatasetDate{Common Corpus}{2024.03}{\cite{r77}}\label{sr:9-9-0} &
\surveycircled{1} Collect publicly available and open-\allowbreak{}licensed government, cultural, and scientific data sources, associating them with the institutions, years, and licenses. &
\surveycircled{1} Include overlooked public documents and retain selection criteria. \\
\surveyRowCarry{9-9-0}{9-9-1}{Common Corpus} &
\surveycircled{2} Reconstruct the reading order of PDF chapters by integrating language identification, statistical analysis of OCRoscope character sequences, and OCRerrcr word-level error detection. &
\surveycircled{2} Distinguish non-English texts and identify scrambled recognition errors. \\
\surveyRowCarry{9-9-1}{9-9-2}{Common Corpus} &
\surveycircled{3} Utilize OCRonos-\allowbreak{}Vintage to repair moderately damaged text, and exclude severely distorted text. &
\surveycircled{3} Avoid deleting historical records. \\
\surveyRowCarry{9-9-2}{9-9-3}{Common Corpus} &
\surveycircled{4} Screen for harmful content by considering historical and multilingual contexts, and perform document and paragraph deduplication across subsets. &
\surveycircled{4} Reduce the possibility of deleting legitimate documents and minimize the re-entry of archives into the corpus. \\\addlinespace[3pt]
\surveyDatasetDate{Newswire}{2024.06}{\cite{r78}}\label{sr:9-10-0} &
\surveycircled{1} For the difficult version of active learning, EffOCR or Tesseract is used based on the year. &
\surveycircled{1} Reconstruct the complete article from the front-page scan. \\
\surveyRowCarry{9-10-0}{9-10-1}{Newswire} &
\surveycircled{2} Source reprints are used as positive examples to train the semantic encoder for negative examples. &
\surveycircled{2} Distinguish between ``same article with modifications'' and ``same topic but different articles''. In the test, the semantic clustering adjustment Rand index was 91.5\%, while the LSH baseline was 73.7\%. \\
\surveyRowCarry{9-10-1}{9-10-2}{Newswire} &
\surveycircled{3} Newspaper publication times are excluded when selecting a representative version. &
\surveycircled{3} Not all duplicate contents are press releases. Not every reprinted version is complete. A total of 2,719,607 unique press releases were screened. \\
\surveyRowCarry{9-10-2}{9-10-3}{Newswire} &
\surveycircled{4} Clues are aggregated and structured to annotate the header, location, theme, and entity identity. &
\surveycircled{4} Enable cross-\allowbreak{}mentioning of the same historical figure and reporting locations across different articles without relying on a noisy version. \\\addlinespace[3pt]
\surveyDatasetDate{Fuzi Mingcha Legal Pretraining Corpus v1.0}{2024.10}{\cite{r79}} &
\surveycircled{1} Separate the organization of judgments, full regulations, and legal handbooks.\par \surveycircled{2} Replace sensitive entities with placeholders for documents. Remove web tags, formatting symbols, and editor notes for regulations.\par \surveycircled{3} Organize judgments by category and year. Clauses can be independent. The main text is stored in the instruction field, while the other two input and output fields are left blank. &
\surveycircled{1} Retain both the written norms and judicial application examples.\par \surveycircled{2} Reduce identity exposure while preserving roles such as ``plaintiff/\allowbreak{}defendant'' that are semantically useful. Inconsistencies in placeholder usage across batches, consecutive replacements, and missed identifications remain limitations, and should not be considered as complete anonymization.\allowbreak{}\par \surveycircled{3} Allow sampling of documents and legal provisions separately. Field names are merely packaging agreements, and samples remain unsupervised text. \\\addlinespace[3pt]
\surveyDatasetDate{KL3M Data Snapshot}{2025.03}{\cite{r80}} &
\surveycircled{1} Source head admission is based on three criteria: works that are not under copyright protection at the time of creation, those that have entered the public domain, or works that comply with a permissive license required by the project.\par \surveycircled{2} Original files, standardized representations, and Parquet partitions are saved in pre-\allowbreak{}tokenized form. Snapshots record identifiers pointing to intermediate representations.\allowbreak{} \surveycircled{3} Blank ratio, segment length of rows, and distribution of tokens are compared with the reference text. \surveycircled{4} Pre-\allowbreak{}tokenization is performed using a legal and financial text tokenizer. &
\surveycircled{1} Sources of evidence not clearly specified are excluded, which serves as the entry criterion for the project rather than a guarantee of risk-free operation for all scenarios. \surveycircled{2} Training samples can be traced back to their original files, and issues with format conversion can be pinpointed.\par \surveycircled{3} Comparing whitespace, line lengths and token distributions against reference texts helps distinguish damaged pages from ordinary domain-specific formatting.\par \surveycircled{4} Reduces excessive segmentation of legal citations, financial numbers, and terms to avoid re-analysis and tokenization each time the corpus is used for training. \\\addlinespace[3pt]
\surveyDatasetDate{FinePDFs}{2025.09}{\cite{r81}} &
\surveycircled{1} Detect PDFs and check for damaged, encrypted or duplicate files before parsing. \surveycircled{2} Character distributions, entropy and layout determine the extraction route. CPUs recover text and layout from readable text layers. GPUs process scans and damaged encodings page by page. \surveycircled{3} Repair broken words, remove headers and footers, check language confidence, deduplicate near matches and mask sensitive information. \surveycircled{4} A distilled educational scorer selects the FinePDFs-Edu subset. &
\surveycircled{1} Avoid redundant parsing of invalid or identical binary files. \surveycircled{2} Avoid two types of losses: computational overhead for full-image recognition and pure character extraction for scanned documents.\par \surveycircled{3} Control near-\allowbreak{}duplicate files missed by file-level deduplication and text extraction noise. \surveycircled{4} FinePDFs-Edu retains over 350 billion tokens from a source corpus of about 3 trillion tokens. Screening scores do not equate to the educational value of each document assessed by human. \\\addlinespace[3pt]
\surveyDatasetDate{s2pdf (Dolma 3 Scientific PDF Subset)}{2025.12}{\cite{r82}}\label{sr:9-14-0} &
\surveycircled{1} Using Anansi and similar open-source tools, files are uniquely identified by their file hashes and associated with the captured URI and timestamp. &
\surveycircled{1} Keep the provenance of each source PDF when merging copies. \\
\surveyRowCarry{9-14-0}{9-14-1}{s2pdf} &
\surveycircled{2} Transcribe each page with olmOCR. If it fails, use pdftotext instead. Reject a document when this fallback is needed on more than one page in 250. &
\surveycircled{2} Avoid losing long documents due to individual failed pages by limiting the proportion of rollback text. \\
\surveyRowCarry{9-14-1}{9-14-2}{s2pdf} &
\surveycircled{3} After approximate text de-\allowbreak{}duplication, the source URLs are backfilled. The two-level models first identify the document type and then use header information, co-\allowbreak{}occurrence of identifiers, and rules to identify possible private information. &
\surveycircled{3} Prevent disconnection of sources during deduplication and differentiate between publicly named records, blank tables, and records containing private information. \\
\surveyRowCarry{9-14-2}{9-14-3}{s2pdf} &
\surveycircled{4} Filter on language, educational score, numeric content per line and the fraction of table rows. Assign domain tags after filtering. The stricter release also requires a source URL. &
\surveycircled{4} Control the proportion of documents dominated by pure numbers or tables and preserve traceable long texts for long-context pre-training. The 9T source pool lists about 101 million scientific PDF documents and 972 billion tokens. Later training mixtures use subsets of this pool. \\\addlinespace[3pt]
\surveyDatasetDate{Darwin-\allowbreak{}Science}{2026.01}{\cite{r83}}\label{sr:9-15-0} &
\surveycircled{1} The L0 to L5 pipeline combines scanned books and journals with the academic subset of TxT360. L1 transcribes pages. L2 filters near-duplicates and screens documents by size, corrupted text, and language. &
\surveycircled{1} Source integration, format repair, and near-deduplication are distinct operations. The authors report removing approximately 22\% of documents as duplicates at L2. \\
\surveyRowCarry{9-15-0}{9-15-1}{Darwin-\allowbreak{}Science} &
\surveycircled{2} L3 labels twelve dimensions, maps documents to nine disciplines, and distinguishes books from papers. &
\surveycircled{2} Textbooks often explain steps that papers leave implicit. \\
\surveyRowCarry{9-15-1}{9-15-2}{Darwin-\allowbreak{}Science} &
\surveycircled{3} L4 removes layout noise and repairs formulas and tables while preserving theorems, code, and citations. &
\surveycircled{3} A broken layout and an omitted reasoning step call for different interventions. \\
\surveyRowCarry{9-15-2}{9-15-3}{Darwin-\allowbreak{}Science} &
\surveycircled{4} L5 expands implicit reasoning steps and explains terminology without continuing past the source passage. A separate 20-gram check compares the corpus against designated evaluation questions and answers. &
\surveycircled{4} L5 explanations are generated additions, not verbatim transcriptions. Darwin-Science contains 906.5 billion tokens, of which the authors released 496 billion. Exact matching against benchmarks cannot exclude semantic overlap. \\\addlinespace[3pt]
\surveyDatasetDate{arXiv TeX Corpus Full}{2026.02}{\cite{r84}}\label{sr:9-16-0} &
\surveycircled{1} Set checkpoints and integrity checks for the source code archives, focusing on seven mathematical and statistical categories. Exclude short and clearly withdrawn papers, and limit the time range. &
\surveycircled{1} Handle damaged archives and screen withdrawn or rejected papers and correction notices before release. \\
\surveyRowCarry{9-16-0}{9-16-1}{arXiv TeX Corpus Full} &
\surveycircled{2} Sequentially concatenate the .tex files. Deeply clean the versions by removing pure formatting commands, while retaining formulas and theorem-\allowbreak{}proof environments.\allowbreak{} The basic release version does not enforce compilation validation or command normalization.\allowbreak{} &
\surveycircled{2} Separate layout commands from source code that carries mathematical meaning. Retaining the source does not establish that every file compiles. \\
\surveyRowCarry{9-16-1}{9-16-2}{arXiv TeX Corpus Full} &
\surveycircled{3} Process multiple versions with content hashes and approximate deduplication, retaining those with substantive revisions. \surveycircled{4} Publish 820,510 paper records in JSONL format, with separate training and validation sets. Each record includes the paper identifier, subject classification, and LaTeX source code. &
\surveycircled{3} Avoid repetitive retransmission of unchanged data. Do not collapse genuine revision errors. \surveycircled{4} Readers can trace papers via identifiers and filter samples by discipline without extracting the full text from the original compressed package anew. \\\addlinespace[3pt]
\surveyDatasetDate{French-\allowbreak{}Science-\allowbreak{}Commons}{2026.03}{\cite{r85}}\label{sr:9-17-0} &
\surveycircled{1} Collect French academic papers and theses, saving freely distributable literature and HAL Open Access documents, recording terms. &
\surveycircled{1} Supplementary French scientific outputs. The availability of content does not equate to permission to use it freely. French accounts for approximately 80\% of the pages, not the entire database. \\
\surveyRowCarry{9-17-0}{9-17-1}{French-\allowbreak{}Science-\allowbreak{}Commons} &
\surveycircled{2} Render page by page and output Markdown containing formulas, tables, and footnotes using dots. OCR. &
\surveycircled{2} Reduce the risk of misordering double-\allowbreak{}column text, footnotes, and formulas during ordinary text extraction. \\
\surveyRowCarry{9-17-1}{9-17-2}{French-\allowbreak{}Science-\allowbreak{}Commons} &
\surveycircled{3} Retain 689 original sub-\allowbreak{}discipline tags, mapping them up to six macro-\allowbreak{}discipline categories. \surveycircled{4} Bind document IDs, titles, or DOIs per page, reassembling the full text by document ID and page number. &
\surveycircled{3} Simultaneously meet the needs of sub-\allowbreak{}discipline segmentation without losing the ability to compare sources statistically. \par \surveycircled{4} Allow for the partial processing and precise localization of hundreds of pages of theses. 1,248,860 documents correspond to 42,639,321 page records, and the number of pages should not be counted as the number of documents. \\\addlinespace[3pt]
\surveyDatasetDate{DutchMedicalTextV3}{2026.04}{\cite{r86}}\label{sr:9-18-0} &
\surveycircled{1} Categorize and segment ordinary and complex clinical texts into blocks, leaving room for translation. Some case reports are rewritten as discharge summaries.\par \surveycircled{2} Train a lightweight RobBERT classifier with 100,000 automatically annotated OSCAR samples to filter Dutch medical content from FineWeb2 and FinePDFs. \surveycircled{3} Pair Dutch and English summaries and abstracts of medical doctoral theses. Initially attempt native PDF extraction tools, switching to OCR when most pages lack text layers. &
\surveycircled{1} Distinguish translations and rewritten documents from authentic Dutch clinical records. \surveycircled{2} The lightweight classifier avoids scoring the entire archive with a large model. About 500,000 FinePDFs documents contribute 2.2 billion words. The public training split contains about 73.5 million rows across sources.\par \surveycircled{3} After checking the PDF producer, a fallback test identifies scans in documents of at least 15 pages when 75\% or more lack embedded text. The OCR decision is separate from language selection. \\
\surveyRowCarry{9-18-0}{9-18-1}{DutchMedicalTextV3} &
\surveycircled{4} Rectify looped coding and translation issues, and use DEDUCE to identify protected health information, retaining copyright notices from PMC sources. &
\surveycircled{4} Limit translation noise, protect patient privacy across sources and keep the license of each source traceable. \\\addlinespace[3pt]
\surveyDatasetDate{arXiv Complete Corpus}{2026.09}{\cite{r618}}\label{sr:9-19-0} &
\surveycircled{1} Read metadata from the arXiv OAI-PMH arXivRaw interface on 2026-08-30. Take submission files from the GCS mirror and S3 source archives as of 2026-09-05. Retrieve outstanding PDFs separately on either side of the snapshot cutoff. &
\surveycircled{1} Metadata, version history, submission files, and rendered documents share one snapshot, so subsets can be re-selected by version or file type rather than relying only on extracted text. \\
\surveyRowCarry{9-19-0}{9-19-1}{arXiv Complete Corpus} &
\surveycircled{2} One snapshot is released in nine configs: metadata, versions, and files are indexes. The paper\_text field gives one resolved TeX string per paper. The latex, source, pdf, and ps configurations keep file contents. &
\surveycircled{2} A one-off snapshot with no automatic refresh. Source packages are unversioned, and the newest held PDF may be older than the newest version arXiv reports. \\
\surveyRowCarry{9-19-1}{9-19-2}{arXiv Complete Corpus} &
\surveycircled{3} Records carry paper\_id, version, path, size, and SHA-256. The paper\_text field also stores the main file, file counts, and whether resolution used single, resolved or fallback mode. &
\surveycircled{3} paper\_text covers only 2,856,227 papers (90.71\%), retains LaTeX syntax, comments, and macros, and includes withdrawal stubs and mis-selected templates, so it needs filtering. PDFs cover 99.47\%, with gaps concentrated after 2026-08-14. \par \surveycircled{4} Licences vary by paper: 60.72\% are under the arXiv non-\allowbreak{}exclusive licence, and the compilation's CC0 dedication does not apply to the papers themselves. \\
\surveyTableEndGuard
\end{longtable}\endgroup

The SNFinLLM pipeline~\cite{r621} converts PDFs to text by parsing or OCR, splits or concatenates the text into chunks, and applies SimHash deduplication to those chunks. The continued-pretraining mixture combined 25B tokens of financial material with 55B tokens of general Chinese and 20B tokens of general English. Financial material accounted for one quarter of the 100B-token mixture.

\subsection{Book Data}\label{sec:1.4}

Book corpora preserve dependencies within a work: a character reappears several chapters later, a theorem invokes an earlier definition, or a later passage qualifies an argument. Fiction, textbooks, scholarly monographs, translations, and historical texts offer different kinds of continuity. Document length alone does not preserve any of them. A pipeline that scrambles reading order or shuffles sentences loses the original context, while repeated editions can give one work disproportionate weight. Sampling and evaluation both depend on the work, edition, chapter order, and split points.

\subsubsection{Chronology and shared-source or derivative relations of book corpora}\label{sec:1.4.1}

Figure 12 links each book corpus to its source.

\begin{figure}[!htb]
\centering
\surveypicture{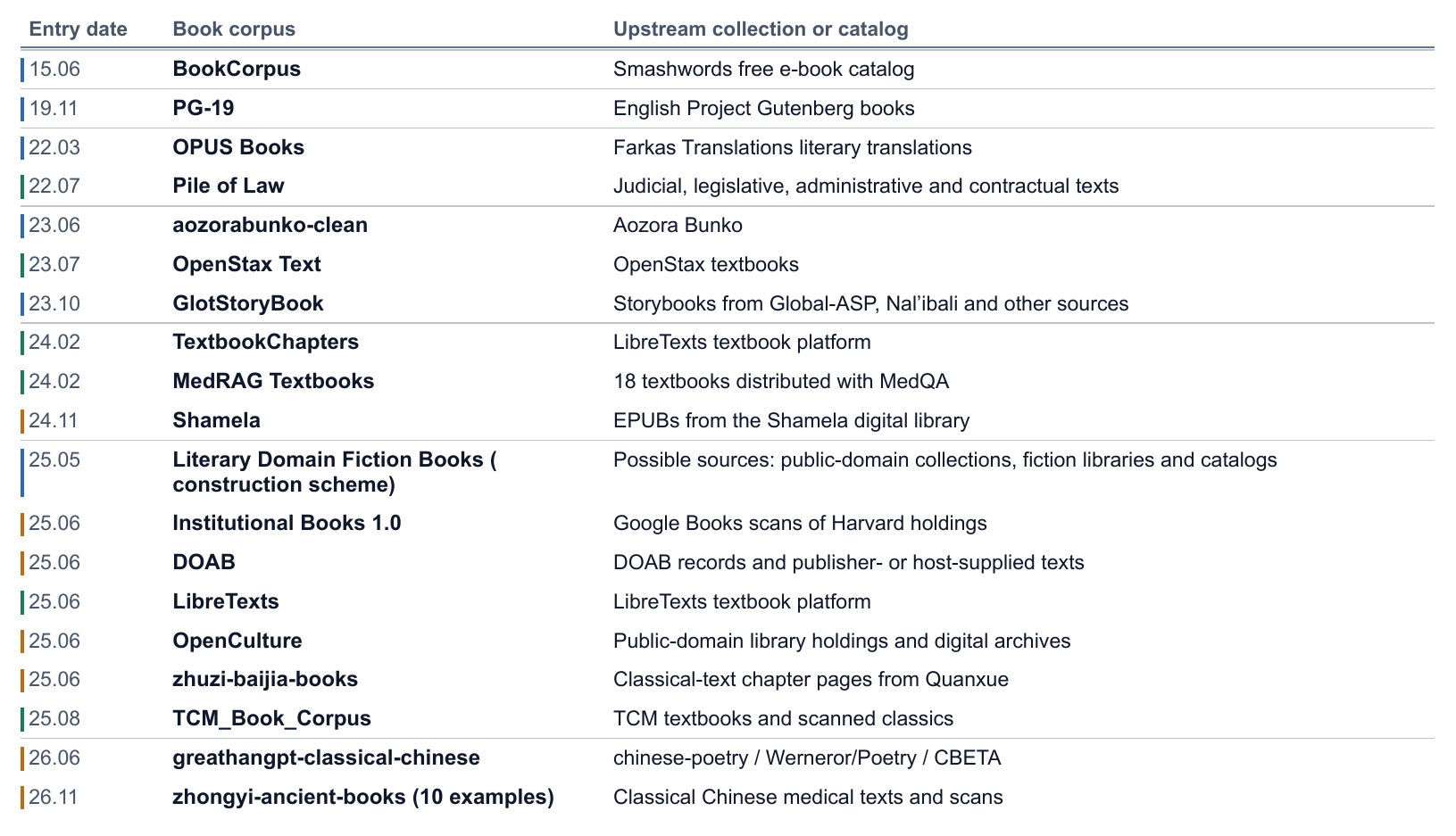}
\surveyfigcaption{Figure 12}{Timeline of book corpora (2015 to 2026) and their upstream sources.}
\end{figure}

BookCorpus \cite{r87} draws on free e-books from Smashwords, PG-19 \cite{r88} on English books from Project Gutenberg, and OPUS Books \cite{r89} on literary translations from Farkas Translations.

Later entries draw on institutional archives and specialist collections, including the judicial and administrative documents in Pile of Law \cite{r90}, OpenStax textbooks \cite{r91}, Aozora Bunko, the Shamela digital library \cite{r95}, and Google Books scans of Harvard holdings. Five entries share a June 2025 date: Institutional Books 1.0 \cite{r97}, the DOAB \cite{r98} and LibreTexts \cite{r98} subsets, OpenCulture \cite{r77}, and zhuzi-baijia-books \cite{r99}. These are independent book collections.

\FloatBarrier

Figure 13 distinguishes four easily confused kinds of reuse.

\begin{figure}[!htb]
\centering
\surveypicture{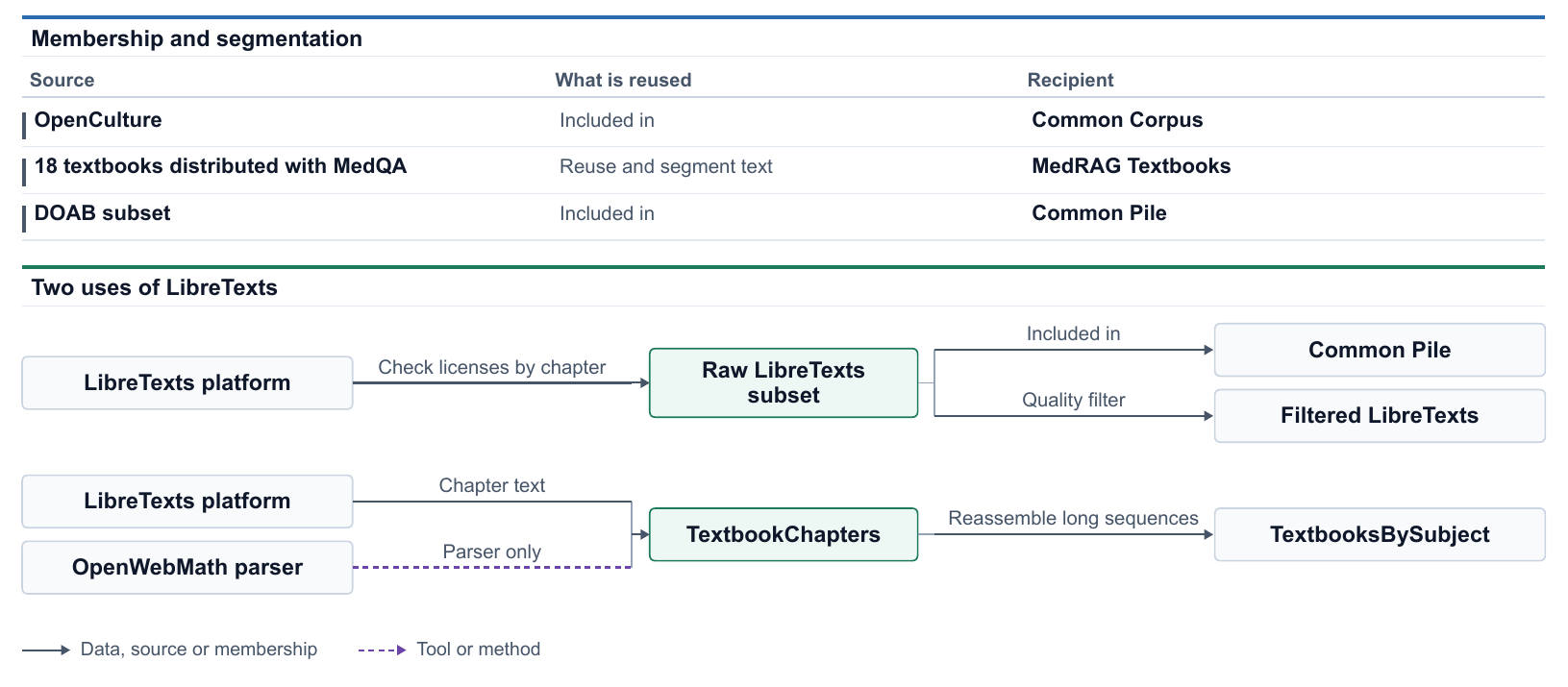}
\surveyfigcaption{Figure 13}{Same-source, derivative, tool-reuse, and collection-membership relationships.}
\end{figure}

TextbookChapters \cite{r93} takes the body text of the LibreTexts \cite{r98} platform, is reassembled into TextbooksBySubject and borrows only the OpenWebMath \cite{r55} parser, a case of material reuse plus tool reuse. The LibreTexts raw subset is quality-filtered into a filtered version, a reworking of the same source.

MedRAG Textbooks \cite{r94} segments the 18 textbooks distributed with MedQA for retrieval. The DOAB and LibreTexts subsets both contribute text to Common Pile \cite{r98}. OpenCulture belongs to Common Corpus \cite{r77}, a separate collection. Figure 13 labels these last links as collection membership, not derivation through a shared parser.

\FloatBarrier

\subsubsection{Front-end design and seven-stage pipeline for book corpora}\label{sec:1.4.2}

\textbf{Determine what can be included (S0 to S2).} First, determine the target language, genre, era, and expected sample units, then link bibliographic records with the corresponding full texts. Catalog entries, downloadable files, and freely redistributable texts are three different objects: DOAB \cite{r98} requires following external links to obtain the full text from the publisher or host institution. Different chapters of the same LibreTexts \cite{r98} textbook may be subject to different licenses. Therefore, source and rights information should be recorded at the smallest unit that can be independently verified. Collection completeness must be checked separately: for example, the replication process of BookCorpus \cite{r87} compares the extracted word count with the platform's nominal word count to identify cases where the full text was not downloaded but only a preview chapter was obtained (Figure 14). Keep source, license and edition records throughout.

\begin{figure}[htb]
\centering
\surveypicture{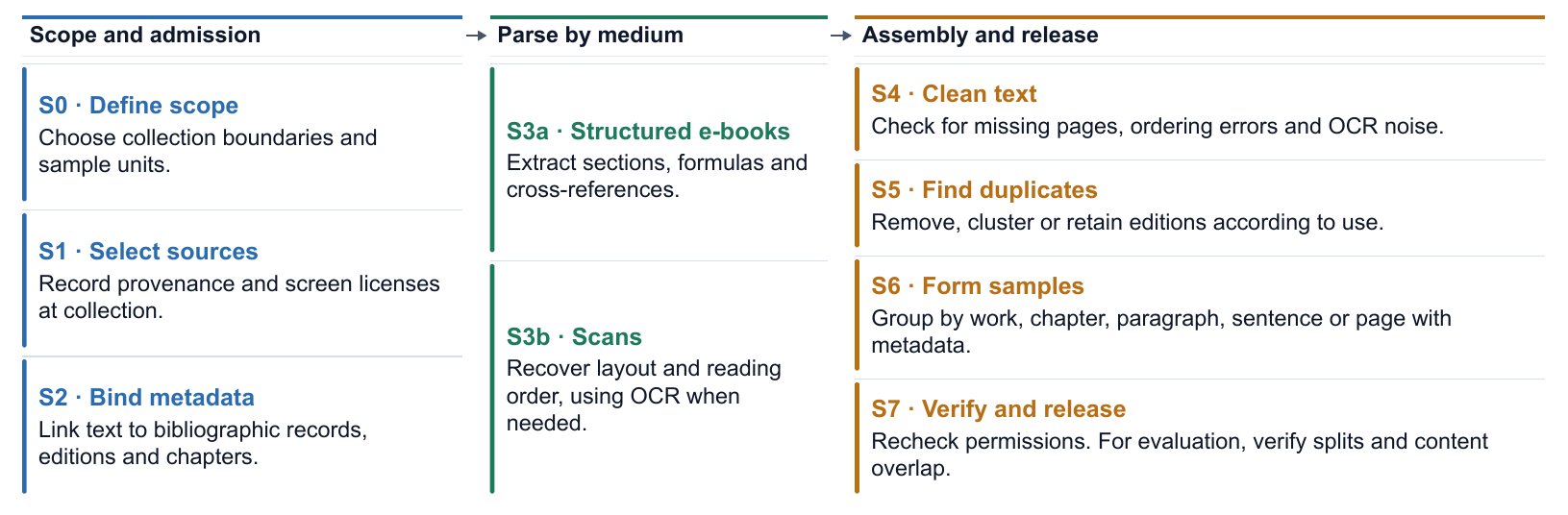}
\surveyfigcaption{Figure 14}{A preliminary design stage (S0) and seven processing stages (S1-S7) for book corpora.}
\end{figure}

\textbf{Deciding which information to remove, retain, or single out (S3-S5).} The primary task of parsing is to restore the reading order, while cleaning involves distinguishing between carrier noise and content. Headers, navigation, and scan artifacts are typically not part of the text, but subscripts and superscripts in formulas, historical spellings, or missing characters in ancient texts may be crucial evidence. The Qingkong Wenku corpus saves the original and the proofreading notes separately, rather than deleting them at the end of the file. Institutional \cite{r97} Books provides both the original OCR and the reconstructed text, allowing for verification. Repetition also needs to be defined by purpose: repeated downloads of the same file, the same work across different printings, or cross-references between works should not be handled with the same deletion rules.

\textbf{Determine the units the model sees and how to verify them (S6 to S7).} Whole books are suitable for retaining narrative and argumentation, chapters are convenient for organizing textbook content, sentence pairs are used to preserve translation relationships, and page numbers are useful for page-by-page verification with the scanned base. After splitting, retain the book ID, chapter path, paragraph number, or page number to restore context when needed. For evaluation purposes, distinguish between two types of overlaps: PG-19 \cite{r88} splits by the entire book to avoid cross-sets within the same book across different chapters. The accompanying evaluation for TCM\_Book\_Corpus \cite{r44} excludes titles with long exact matches to the textbook text after limiting the publication date of the textbooks. The former controls sample splitting, the latter verifies external evaluation content, and they cannot be substituted for each other.

\FloatBarrier

\subsubsection{Construction differences across textbooks, classics, and literature}\label{sec:1.4.3}

The appropriate deduplication unit depends on the use of the book. A textbook chapter mirrored on several sites can be redundant in a mixed pretraining corpus. Two editions with the same title may instead be distinct evidence for textual collation. Table 10 compares what each release identifies as the source edition, which surrounding text it preserves, and whether its processing changes the relation between an excerpt and the original work.

\begingroup\surveyTableType
\fontsize{9.05}{10.9}\selectfont
\setlength{\SurveyColSpace}{\dimexpr\linewidth-4\tabcolsep\relax}
\renewcommand{\arraystretch}{1.13}
\begin{longtable}{@{}>{\RaggedRight\arraybackslash}p{0.2\SurveyColSpace}>{\RaggedRight\arraybackslash}p{0.45\SurveyColSpace}>{\RaggedRight\arraybackslash}p{0.35\SurveyColSpace}@{}}
\surveyTableTitle{Table 10}{Differentiated construction of book corpora}\\[3pt]
\toprule
\rowcolor{surveytablehead}
\textbf{Dataset / date} &
\textbf{Dataset-\allowbreak{}specific design} &
\textbf{Problems addressed} \\
\midrule\endfirsthead
\surveyTableContinuation{Table 10}{Differentiated construction of book corpora}\\[2pt]
\toprule
\rowcolor{surveytablehead}
\textbf{Dataset / date} &
\textbf{Dataset-\allowbreak{}specific design} &
\textbf{Problems addressed} \\
\midrule\endhead
\midrule\endfoot
\bottomrule\endlastfoot
\surveyDatasetDate{BookCorpus (replication/\allowbreak{}audit)}{2015.06}{\cite{r87}} &
\surveycircled{1} S1: The Smashwords free novel database sets a word count threshold greater than 20,000 while preserving the genre of each book.\par \surveycircled{2} S2-S4: Prioritize extracting from TXT files. If necessary, extract from EPUB files. Compare actual word count with the target word count. \surveycircled{3} S5-S6: Identify duplicate works. Reproduce or mirror as per literature. Preserve the original order, with each line as a sentence, and maintain the book boundaries. &
\surveycircled{1} Exclude short entries to obtain a narrative that can span multiple chapters. Free access does not establish re-\allowbreak{}distribution rights, and length filtering does not eliminate genre bias. \surveycircled{2} Identify records that only obtained sample chapters, failed to decode, or extracted incomplete data.\par \surveycircled{3} Suppress duplicate uploads while allowing the extraction of adjacent sentences without mistakenly joining across books. The original scraping code is not public, and the reproducibility switch cannot be written as the original proven steps. \\\addlinespace[2.5pt]
\surveyDatasetDate{PG-19}{2019.11}{\cite{r88}}\label{sr:10-2-0} &
\surveycircled{1} S1, S4: Screen by chronological order and by English bibliographies. Segment paragraphs, preserve capital letters, numbers, rare words, and proper nouns, and do not replace them with unknown words. &
\surveycircled{1} Preserve proper names and surface forms required for long-\allowbreak{}distance anaphora in historical English texts. ``minimal intervention'' is not word-\allowbreak{}for-\allowbreak{}word.\allowbreak{} \\
\surveyRowCarry{10-2-0}{10-2-1}{PG-19} &
\surveycircled{2} S6-S7: Maintain original order for the entire text, divide into three groups of 28,602, 50, and 100 books respectively.\allowbreak{} \surveycircled{3} S7: Normalize the number of original words, compute word-level perplexity. &
\surveycircled{2} Avoid mixing chapters from the same book across datasets, also preserving distant context for evaluation. \surveycircled{3} Avoid generating perplexity confusion due to different subword counts from different tokenizers. \\\addlinespace[2.5pt]
\surveyDatasetDate{OPUS Books}{2022.03}{\cite{r89}}\label{sr:10-3-0} &
\surveycircled{1} S2-S3: Utilize literary translations from Farkas Translations. Some upstream sources have been manually proofread or aligned by paragraph, with each text encoded separately in XML by language. \surveycircled{2} S6: Sentence segmentation and assigning unique IDs, allowing one-to-one, one-to-many, and many-to-one alignments. XCES alignment files record ID pointers, which can link multiple translations through a shared language. &
\surveycircled{1} Start from existing translation relations without blindly searching for translations in unrelated books. \surveycircled{2} Adapt to phenomena of sentence splitting and merging during translation, allowing alignment adjustments without rewriting the monolingual text. \\
\surveyRowCarry{10-3-0}{10-3-1}{OPUS Books} &
\surveycircled{3} S4, S7: Filter out empty lines, severely imbalanced lengths, and low-\allowbreak{}confidence correspondences, providing structured alignments or parallel text formats. &
\surveycircled{3} Reduce misalignment in the corpus. Users can retain the original book structure or directly use sentence pairs as needed. \\\addlinespace[2.5pt]
\surveyDatasetDate{Pile of Law}{2022.07}{\cite{r90}}\label{sr:10-4-0} &
\surveycircled{1} S1-S2: Combines 35 subsets including judicial, legislative, administrative, and contractual data to verify public and licensing conditions. &
\surveycircled{1} Different legal genres retain their style. Their availability online does not give them a common license. \\
\surveyRowCarry{10-4-0}{10-4-1}{Pile of Law} &
\surveycircled{2} S4, S7: Retain pseudonyms in court documents, obscure traces, and scan for residual personal information. Establish a post-hoc removal channel. \surveycircled{3} S5, S7: Do not enforce global deduplication across subsets. Retain source, creation, and download timestamps. Split each subset into 75\% training and 25\% validation sets. &
\surveycircled{2} Utilize existing contextual privacy handling to reduce the risk of mistakenly deleting legal discussions based on keywords, and to respond to false negatives.\par \surveycircled{3} Preserve source proportions and allow sampling by domain. Separate source labels do not establish disjoint content. \\\addlinespace[2.5pt]
\surveyDatasetDate{aozorabunko-\allowbreak{}clean}{2023.06}{\cite{r575}}\label{sr:10-5-0} &
\surveycircled{1} S1 to S2, S5: Read the copyright marks from the Project Gutenberg directory, verify the book card URL, work ID, and character ID, and then perform exact deduplication by the main text. &
\surveycircled{1} Distinguish between three categories of issues: rights limitations, index mismatches, and text duplication. \\
\surveyRowCarry{10-5-0}{10-5-1}{aozorabunko-\allowbreak{}clean} &
\surveycircled{2} S3 to S4: Standardize encoding and line breaks, separate file headers and footers. Handle inline comments, phonetic annotations, foreign characters, and combining characters, and remove residual formatting symbols.\par \surveycircled{3} S6 to S7: Store the main text, base text, and production notes, book information in text, footnote, and meta fields. Filter by ``text usage type.'' &
\surveycircled{2} Avoid treating Chinese character pronunciations as duplicate word strings, and avoid simply removing symbols that could damage meaningful character forms. \surveycircled{3} Retain the ability to trace the original text while not mixing in proofreading personnel lists, and select materials based on new and old character forms and kana usage. \\\addlinespace[2.5pt]
\surveyDatasetDate{OpenStax Text (Resource Family)}{2023.07}{\cite{r91}}\label{sr:10-6-0} &
\surveycircled{1} S2-S3: semantic tags for web pages, CNXML, or PDF. \surveycircled{2} S3-S4: MathML workflow to LaTeX for processes, tables and lists to text. &
\surveycircled{1} Different carriers should not be uniformly extracted as PDFs, as this would abandon the hierarchical relationships in the source file.\par \surveycircled{2} Avoid losing formulaic relationships and avoid leaving ``see the previous figure'' references that cannot be resolved. \\
\surveyRowCarry{10-6-0}{10-6-1}{OpenStax Text} &
\surveycircled{3} S5-S7: paragraph-\allowbreak{}level matching of sister-\allowbreak{}textbooks, line-by-line text or version with path. &
\surveycircled{3} Matching passages can uncover substantial shared text even when book titles differ. Whole books and individual chapters support different sampling units. These practices span a family of resources rather than one documented release. \\\addlinespace[2.5pt]
\surveyDatasetDate{GlotStoryBook}{2023.10}{\cite{r92}}\label{sr:10-7-0} &
\surveycircled{1} S2, S6: Aggregate multiple children's story repositories, mapping 188 original language names to 180 ISO 639-3 codes, and label 23 scripts with GlotScript. &
\surveycircled{1} Merge language aliases while avoiding treating different writing systems of the same language as the same data. \\
\surveyRowCarry{10-7-0}{10-7-1}{GlotStoryBook} &
\surveycircled{2} S6: Construct Parallel IDs based on source and story numbers, and save the original order of pages or segments with Text Number, covering 822 parallel stories. &
\surveycircled{2} Retrieve multiple translations of the same story and locate corresponding paragraphs. Story IDs and paragraph sequences are not strict sentence-\allowbreak{}level alignments. \\
\surveyRowCarry{10-7-1}{10-7-2}{GlotStoryBook} &
\surveycircled{3} S7: Preserve author, translator, source file, and original license for each entry, and distinguish metadata licenses from text licenses. &
\surveycircled{3} Avoid applying open licenses to all story texts solely because the aggregate project is open. \\\addlinespace[2.5pt]
\surveyDatasetDate{TextbookChapters}{2024.02}{\cite{r93}}\label{sr:10-8-0} &
\surveycircled{1} S2-S3: Traverse the LibreTexts digital library, saving the path ``Subject-\allowbreak{}Book-\allowbreak{}Chapter'' and reuse the HTML-\allowbreak{}to-\allowbreak{}LaTeX parser of OpenWebMath. &
\surveycircled{1} To avoid losing hierarchical relationships with random web page crawling and to prevent general extractors from damaging formulas and subscripts. \\
\surveyRowCarry{10-8-0}{10-8-1}{TextbookChapters} &
\surveycircled{2} S4, S6: Remove navigation, metadata, and end-of-page references. Merge short chapters under 512 words in the original reading order.\par \surveycircled{3} S6-S7: Bind the main text to the original chapter path, enabling TextbooksBySubject to reorganize long sequences by book or subject. &
\surveycircled{2} To reduce irrelevant trailing content and to avoid separating definitions from their subsequent explanations due to overly short sections. \surveycircled{3} To still identify the original book source and combination rationale when reconstructing longer context from approximately 78,000 chapter units. \\\addlinespace[2.5pt]
\surveyDatasetDate{MedRAG Textbooks (retrieval corpus)}{2024.02}{\cite{r94}}\label{sr:10-9-0} &
\surveycircled{1} Dataset S2 and S6 directly reused MedQA 18, an English medical textbook, segmenting it naturally into chunks of no more than 1,000 characters each, resulting in 125,847 segments. &
\surveycircled{1} Splitting at natural boundaries helps readers retrieve local evidence without cutting a textbook paragraph arbitrarily. The length limit serves retrieval, not the choice of a pretraining window. \\
\surveyRowCarry{10-9-0}{10-9-1}{MedRAG Textbooks} &
\surveycircled{2} Tool S6 stored the segment ID, book title, and content, concatenating them into a contents file. \par \surveycircled{3} Tool S7 employed BM25 for indexing, producing a dense index and combining it with sorting. &
\surveycircled{2} Fragments can be traced back to the original textbook, and book titles can be used for retrieval. \surveycircled{3} To cover both term exact matches and semantic near-\allowbreak{}synonyms. The index is part of a companion system, not the original textbook text. \\\addlinespace[2.5pt]
\surveyDatasetDate{Shamela}{2024.11}{\cite{r95}}\label{sr:10-10-0} &
\surveycircled{1} S3, S5: Save sections with lightweight annotations. Cluster by author, title, and textual distance, and merge duplicates manually with full bibliographic information. \surveycircled{2} S4: Use MADAMIRA for orthographic normalization, context disambiguation, part-\allowbreak{}of-\allowbreak{}speech tagging, and stem reduction. &
\surveycircled{1} To reduce the risk of merging books with the same name but different content and to maintain a structure that editors can revise by hand.\par \surveycircled{2} To reduce the fragmentation of word frequency caused by rich inflectional variations and the omission of vowels. \\
\surveyRowCarry{10-10-0}{10-10-1}{Shamela} &
\surveycircled{3} S5: Mark frequent filler phrases and use skip-gram hashing to identify cross-\allowbreak{}document approximate reuse segments. \surveycircled{4} S6: Use author birth years as temporal proxies, record dual calendars. Bucket incomplete entries by century and train a 5-gram language model for perplexity\allowbreak{}-\allowbreak{}based automatic correction. &
\surveycircled{3} To distinguish clichés, citation spread, and full-text reuse, and to avoid pseudo-\allowbreak{}matches caused by shared clichés.\par \surveycircled{4} To propose verifiable date candidates when publication dates are insufficient. Author death years and model rankings do not equate to the actual year of publication. \\\addlinespace[2.5pt]
\surveyDatasetDate{Literary Domain Fiction Books (paradigm construction and sampling reference)}{2025.05}{\cite{r96}}\label{sr:10-11-0} &
\surveycircled{1} S0-S2: Quotas are designed based on chronological, genre, author background, and cultural impact. Texts from public full-texts, existing novel libraries, or bibliographic records are selected. \surveycircled{2} S4-S6: Duplicate identification is performed using book-\allowbreak{}title-\allowbreak{}author matching and MinHash with Locality Sensitive Hashing (LSH) at the paragraph or document level. Texts are organized along natural chapters or paragraphs. &
\surveycircled{1} To reduce the bias introduced by samples determined solely by bestseller lists or a single platform.\par \surveycircled{2} To identify renaming, re-editions, and partial reuse to avoid slicing narratives with fixed-length chunks. \\
\surveyRowCarry{10-11-0}{10-11-1}{Literary Domain Fiction Books} &
\surveycircled{3} S7: Dissipation is screened using perplexity and manually checked for chapters and metadata. If full-text distribution is not feasible, the release is limited to metadata or publicly suitable statistical features. &
\surveycircled{3} Smoothness does not replace completeness or rights verification.\allowbreak{} These are optional design choices for material aggregation, not claims about the scale, upstream, or implementation of a physical dataset. \\\addlinespace[2.5pt]
\surveyDatasetDate{Institutional Books 1.0}{2025.06}{\cite{r97}}\label{sr:10-12-0} &
\surveycircled{1} S1 to S3: Associate scanned images from Harvard's collections with original OCR and MARC 21 bibliographic records, cross-\allowbreak{}referencing with HathiTrust rights records to yield 983,004 public documents.\par \surveycircled{2} S4: Model the roles of lines on pages, combining static embeddings with a lightweight classifier to distinguish between text, titles, page numbers, etc., then reassemble paragraphs based on line class and hyphenation, preserving both the original and processed texts. &
\surveycircled{1} Right tracing records and external references are independent of file downloadability.\allowbreak{} \surveycircled{2} Reduce costs while preserving evidence for automatic repair verification.\allowbreak{} \\
\surveyRowCarry{10-12-0}{10-12-1}{Institutional Books 1.0} &
\surveycircled{3} S5: Use SimHash to mark about 41,000 similar or duplicate books, without directly deleting them.\par \surveycircled{4} S6 to S7: Distinguish between source fields and inferred fields. Combine book metadata and the longest 768-\allowbreak{}character slices to estimate the language distribution within volumes, complete the subject classification, and count page and volume tokens. &
\surveycircled{3} Suppress duplicate sampling without sacrificing archival value. \surveycircled{4} Differentiate facts from models to support sampling by language, discipline, and text volume. \\\addlinespace[2.5pt]
\surveyDatasetDate{DOAB (with the Common Pile subset as an example)}{2025.06}{\cite{r98}} &
\surveycircled{1} Retrieve DOAB metadata and select English books listed under CC BY or CC BY-SA. \surveycircled{2} Download the PDFs and use Marker to convert them to text. \surveycircled{3} Retain books whose front or back matter contains a manually approved open-license statement, and record the license with each example. &
\surveycircled{1} A directory entry does not by itself make a complete book available. \surveycircled{2} A license statement inside the book provides a second check on the catalogue metadata. \surveycircled{3} Per-document license records support later audits, but errors in upstream metadata can still propagate into the collection. \\\addlinespace[2.5pt]
\surveyDatasetDate{LibreTexts (Common Pile Subset)}{2025.06}{\cite{r98}}\label{sr:10-14-0} &
\surveycircled{1} S1-S2: Verify the whitelist chapter by chapter and write the permissions into metadata.\allowbreak{}license.\allowbreak{} &
\surveycircled{1} Avoid including different chapters from the same textbook inadvertently.\allowbreak{} \\
\surveyRowCarry{10-14-0}{10-14-1}{LibreTexts} &
\surveycircled{2} S4: Combine language recognition, short text filtering, inappropriate content classification, and personal identity information replacement. Filtering reduces 62,269 source records to 40,049. \surveycircled{3} S5, S7: Conduct cross-source duplication detection during the Common Pile multi-source hybrid stage. The training recipe upsamples the textbook subset by a factor of six. &
\surveycircled{2} Handle pages in non-target languages, those with titles only, and noisy/\allowbreak{}privacy information separately, retaining both original and filtered versions. \par \surveycircled{3} Identify duplicate entries not found within a single source. Increase the sampling share of textbooks in specific training mixtures. Oversampling is a training ratio, not sixfold independent passages. \\\addlinespace[2.5pt]
\surveyDatasetDate{OpenCulture (part of the Common Corpus)}{2025.06}{\cite{r77}}\label{sr:10-15-0} &
\surveycircled{1} S1-S2: Collect and retain batch data of suitable sources for the specified era and legal rules, including fields for institutions, languages, and licenses. &
\surveycircled{1} Time lines of multi-\allowbreak{}institutional literature without shared copyright must preserve the source. \\
\surveyRowCarry{10-15-0}{10-15-1}{OpenCulture} &
\surveycircled{2} S4: OCRoscope assesses inconsistencies between short fragments and full texts to identify noise and exclude severely damaged instances, while undamaged instances are corrected by OCRonos. &
\surveycircled{2} Damage and unreadability should not be discarded together, and the error rate of the noise scoring proxy should be avoided. \\
\surveyRowCarry{10-15-1}{10-15-2}{OpenCulture} &
\surveycircled{3} S3-S4: Segmentext identifies headers, paragraphs, and layout components, and employs a dedicated process to detect harmful expressions in historical texts. &
\surveycircled{3} Content risk should be handled separately from structural issues. \surveycircled{4} The total size of Common Corpus is not equivalent to the size of the OpenCulture subset. \\\addlinespace[2.5pt]
\surveyDatasetDate{zhuzi-\allowbreak{}baijia-\allowbreak{}books}{2025.06}{\cite{r99}} &
\surveycircled{1} S2-S3: Learning Encouragement Network (S2) and Section Pages (S3) aggregate text and map headings in Markdown. \surveycircled{2} S4-S6: Editions with annotations and pure original versions, no translation. \surveycircled{3} S7: Independent entries by book title, mapping titles and content. &
\surveycircled{1} Preserve the natural segmentation points of ancient texts to avoid mistaking web navigation or cross-page links as part of the original text.\par \surveycircled{2} Distinguish between annotations and ancient texts based on the task, while retaining both reading formats.\par \surveycircled{3} Facilitate the retrieval of the corresponding chapter from the training fragments. The material does not provide a complete crawler, and specific decoder and field splitting recommendations are not reported as implemented algorithms. \\\addlinespace[2.5pt]
\surveyDatasetDate{TCM\_\allowbreak{}Book\_\allowbreak{}Corpus}{2025.08}{\cite{r44}}\label{sr:10-17-0} &
\surveycircled{1} S1: Retain only Chinese medical books published in 2021 or earlier, creating a temporal gap with later test evaluations. \surveycircled{2} S3 to S4: Use MinerU to parse scanned layouts, separating text from illustrations, and removing covers, tables of contents, and end references. About 5,000 candidates are ultimately retained as 3,256 books. &
\surveycircled{1} Reduce the risk of directly including newer test questions, but the date early does not exclude the reuse of original sentences from textbooks.\par \surveycircled{2} Minimize the misordering of the main text caused by vertical layout, double columns, and mixed text and images. Statistical analysis of book subsets should not include image branches. \\
\surveyRowCarry{10-17-0}{10-17-1}{TCM\_\allowbreak{}Book\_\allowbreak{}Corpus} &
\surveycircled{3} S7: Follow Med-PaLM 2's anti-\allowbreak{}pollution practices, removing test samples that match the book corpus exactly for at least 64 characters. &
\surveycircled{3} Detect word-by-word overlaps that time filters cannot exclude while retaining the original text of the textbook. This rule cannot be used to exclude semantic overlaps. \\\addlinespace[2.5pt]
\surveyDatasetDate{great\_\allowbreak{}hangpt\_\allowbreak{}classical\_\allowbreak{}chinese}{2026.06}{\cite{r100}} &
\surveycircled{1} S2-S3: Merge datasets from Chinese-\allowbreak{}Poetry, Werneror/\allowbreak{}Poetry, and CBETA sources, unify heterogeneous objects, retain \texttt{source}.\par \surveycircled{2} S6: Map 21 sub-period tags to five historical stages plus ``Unclassified'', retain sub-periods. \surveycircled{3} S6-S7: Provide full-text and paragraph views, count characters and paragraphs, read by era and field in Parquet format. &
\surveycircled{1} Allow the use of a common pattern for poetry, classics, and Buddhist texts while retaining the basis for identifying source biases. \surveycircled{2} Support cross-\allowbreak{}database comparative studies by era without forcing the dating of texts with uncertain dates. The classification framework does not imply an actual balance among different categories.\par \surveycircled{3} Support filtering by length, organizing sequences, and sampling by era. The number of records in different views cannot be summed as independent works. \\\addlinespace[2.5pt]
\surveyDatasetDate{zhongyi-\allowbreak{}ancient-\allowbreak{}books}{2026.11}{\cite{r101}}\label{sr:10-19-0} &
\surveycircled{1} S2, S5: Maintain separate directories and book\_ids for works with the same title but different editions, not merging by title. &
\surveycircled{1} Preserve the differences between variants so that editions can be compared against a base text. \\
\surveyRowCarry{10-19-0}{10-19-1}{zhongyi-\allowbreak{}ancient-\allowbreak{}books} &
\surveycircled{2} S3 to S6: Markdown corresponds page titles to the original PDF. Retain traditional characters, variant characters, missing character boxes, and suspected OCR errors, without forcing modern punctuation. &
\surveycircled{2} Allow the editor to identify original characters, missing characters, and OCR errors page by page. Here, retaining noise is more valuable than guessing corrections. \\
\surveyRowCarry{10-19-1}{10-19-2}{zhongyi-\allowbreak{}ancient-\allowbreak{}books} &
\surveycircled{3} S7: Use volume tables, bibliographies and file lists to link sampled texts to their volumes, pages and files. &
\surveycircled{3} Make small examples verifiable and scalable. The material supports the organization of examples but does not imply the existence of large-scale automatic correction or duplicate removal systems. \\
\surveyTableEndGuard
\end{longtable}\endgroup

\subsection{Code Data}\label{sec:1.5}

Section~\ref{sec:1.2.3} (Table 6) covers programming pages extracted from web crawls and single-file web-style code rewriting. This section examines code corpora built directly from source repositories, version-control histories, and program execution. Across this survey, code data are divided by \textbf{whether examples contain a multi-turn agent interaction and error-recovery loop}. All non-interactive code corpora appear in this section across three groups: static source code (Table 11a), augmented code corpora (Table 11b), and offline version changes (Table 11c), even though cross-repository context, single-run execution traces, and pull-request corpora are often scheduled during late-stage pretraining annealing and mid-training. Interactive software-engineering trajectories driven by live container errors and test feedback across turns appear in Section~\ref{sec:2.3.1}.

\subsubsection{Evolution paths and reuse patterns in code corpora}\label{sec:1.5.1}

Before multilingual repository archives became standard, 2020 to 2023 code corpora explored cross-language translation and competitive-programming judge submissions. TransCoder~\cite{r102} paired monolingual GitHub function training with 852 unit-tested trilingual GeeksforGeeks evaluation groups, TransCoder-ST~\cite{r104} filtered candidate translations with generated unit tests, and TransCoder-IR~\cite{r106} compiled C++, Java, Go, and Rust files into normalized LLVM IR as a shared bridge. CodeNet~\cite{r103} gathered AIZU and AtCoder submissions with 13 judge verdicts, runtime, and memory while removing cross-contest duplicate prompts via token-similarity graphs. XLCoST~\cite{r107} aligned multilingual programs at the comment-segmented snippet level, and CodeTransOcean~\cite{r111} organized Rosetta Code translations across mainstream and 37 niche languages alongside cross-framework deep-learning migrations and manually verified execution tasks. These resources now serve mainly as targeted translation or algorithmic evaluation sets, while large-scale code training since 2022 has followed the three groups in Figure 15.

\begin{figure}[!htb]
\centering
\surveypicture{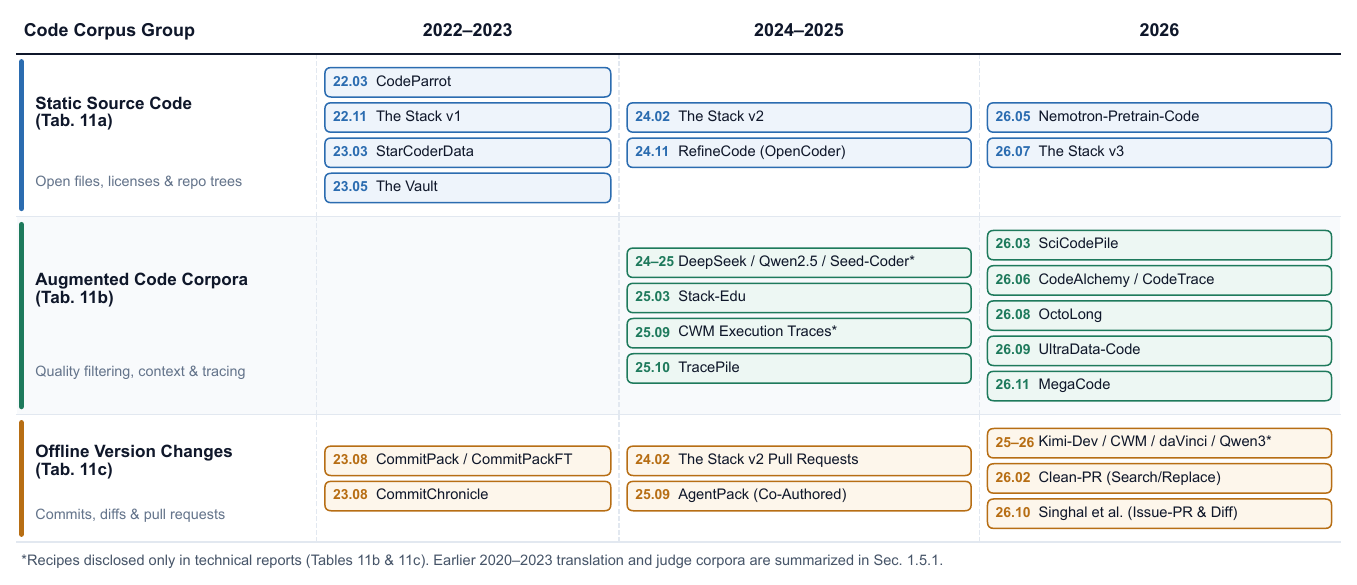}
\surveyfigcaption{Figure 15}{Chronology of static, augmented and version-change code corpora.}
\end{figure}

Static corpora differ in what they preserve from a repository. CodeParrot~\cite{r105} and The Stack v1~\cite{r108} anchor the 2022 entries. StarCoderData~\cite{r109}, The Vault~\cite{r110}, The Stack v2~\cite{r113} and RefineCode~\cite{r649} extend this history to repository structure. In 2026, Nemotron-Pretraining-Code~\cite{r651} updates metadata pointers, whereas The Stack v3~\cite{r611} distributes multilingual source inline. Augmented corpora change what a single example contains. Stack-Edu~\cite{r116}, SciCodePile~\cite{r576} and UltraData-Code~\cite{r118,r662} select for domain or quality. OctoLong~\cite{r117} and MegaCode~\cite{r119} assemble context within or across repositories. CWM Python traces~\cite{r653}, TracePile~\cite{r677} and CodeAlchemy~\cite{r652} add execution traces or rewritten code. DeepSeek-Coder~\cite{r112}, Qwen2.5-Coder~\cite{r114} and Seed-Coder~\cite{r650} describe their recipes in technical reports. Offline change data preserve edits rather than agent interactions. The timeline runs from CommitPack~\cite{r648} and CommitChronicle~\cite{r663} in August 2023 to The Stack v2 Pull Requests~\cite{r113}, edits co-authored by people and agents in AgentPack~\cite{r667}, Clean-PR~\cite{r670} and the Singhal et al. recipe~\cite{r630}. Starred entries denote PR-based recipes documented only in technical reports~\cite{r653,r654,r655,r656}. The earlier translation and competitive-programming resources are discussed separately above.

\FloatBarrier

Figure 16 mirrors the section layout in two rows: the top row covers static and augmented code corpora (Tables 11a-11b) and the bottom row covers offline version changes (Table 11c).

\begin{figure}[!htb]
\centering
\surveypicture{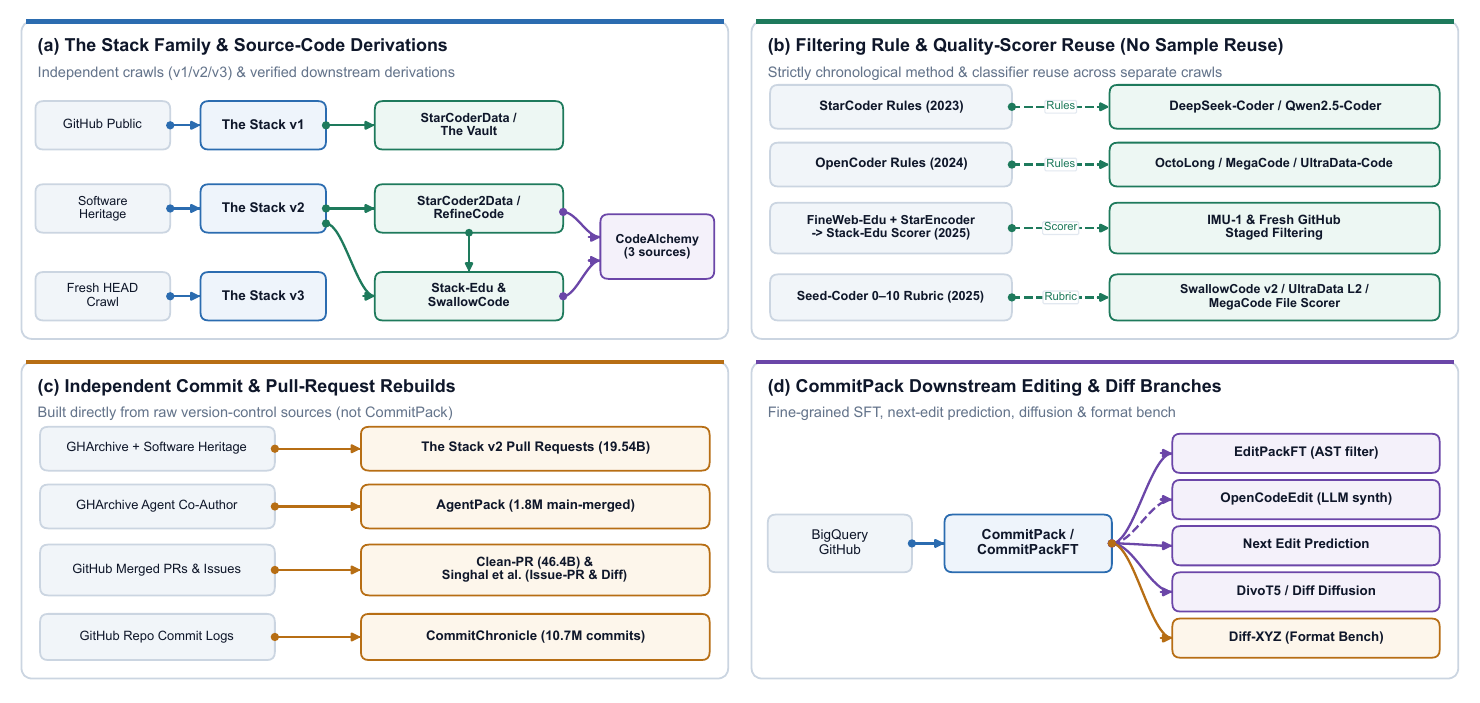}
\surveyfigcaption{Figure 16}{Sources, derivations and method reuse in code corpora.}
\end{figure}

Panel (a) traces The Stack to three separately collected sources. Version 1~\cite{r108} uses public GitHub repositories, v2~\cite{r113} uses Software Heritage, and v3~\cite{r611} uses fresh default-branch snapshots. StarCoderData~\cite{r109} and The Vault~\cite{r110} use v1. StarCoder2Data, the non-GitHub portion of RefineCode~\cite{r649} and both SwallowCode releases~\cite{r53} use v2 (Table 6). Stack-Edu~\cite{r116} selects educational code from StarCoder2Data. CodeAlchemy~\cite{r652} draws on The Stack v2 (smol), RefineCode and Stack-Edu for synthesis. Panel (b) follows filters, not files. DeepSeek-Coder~\cite{r112} and Qwen2.5-Coder~\cite{r114} borrow filtering rules from StarCoder~\cite{r109}. OctoLong~\cite{r117}, the OPC branch of MegaCode~\cite{r119} and the algorithmic heuristics in UltraData-Code~\cite{r118,r662} reuse language-specific rules from OpenCoder~\cite{r649}. Stack-Edu~\cite{r116} uses the FineWeb-Edu distillation setup with StarEncoder. IMU-1~\cite{r678} applies the resulting educational classifiers to a fresh GitHub crawl. The 0-to-10 rubric from Seed-Coder~\cite{r650} also appears in SwallowCode v2~\cite{r53}, UltraData-Code L2~\cite{r662} and MegaCode~\cite{r119}. Panel (c) compares independent collections of changes. The Stack v2 Pull Requests~\cite{r113} combines GHArchive events with Software Heritage blobs. AgentPack~\cite{r667} identifies agent co-authors in GHArchive and retrieves main-branch merges. Clean-PR~\cite{r670} and the Singhal et al. recipe~\cite{r630} collect merged PRs and linked issues from GitHub. CommitChronicle~\cite{r663} extracts commit histories directly from repositories, not from CommitPack. Panel (d) shows actual derivatives of CommitPack~\cite{r648}: EditPackFT~\cite{r664} filters edits by syntax tree, OpenCodeEdit~\cite{r668} synthesizes examples, and Next Edit Prediction~\cite{r666} targets the next edit. DivoT5~\cite{r665} and Diff Diffusion~\cite{r671} construct diffusion paths, while Diff-XYZ~\cite{r669} tests diff formats. Solid arrows identify sources of samples. Dashed arrows indicate reused filters or scorers, or instructions synthesized by a model.

\FloatBarrier
\subsubsection{General processing pipeline for code corpora}\label{sec:1.5.2}

\textbf{Select sampling units, licenses, and base commits.} Stage 1 defines the sample unit and its identifiers (Figure 17(a)). File and repository snapshots retain relative paths and default-branch commit hashes. For commits and pull requests, the pipeline aligns diffs against the parent of the first pull-request commit rather than trusting nominal base metadata, while dropping bot accounts, unmerged drafts, and broken patches. Cross-repository dependency pipelines run AST and LSP lookups inside installable environments rather than guessing from package names. Collection checks then enforce licensing and opt-out rules and strip binaries, decoding errors, and vendored directories. Licensing is an admission rule rather than a quality score: The Stack v1~\cite{r108} restricts to permissive licenses, whereas The Heap~\cite{r115} collects copyleft repositories across 57 languages and audits overlap against five public code corpora to obtain evaluation candidates less likely to overlap permissive training pools.

\begin{figure}[htb]
\centering
\surveypicture{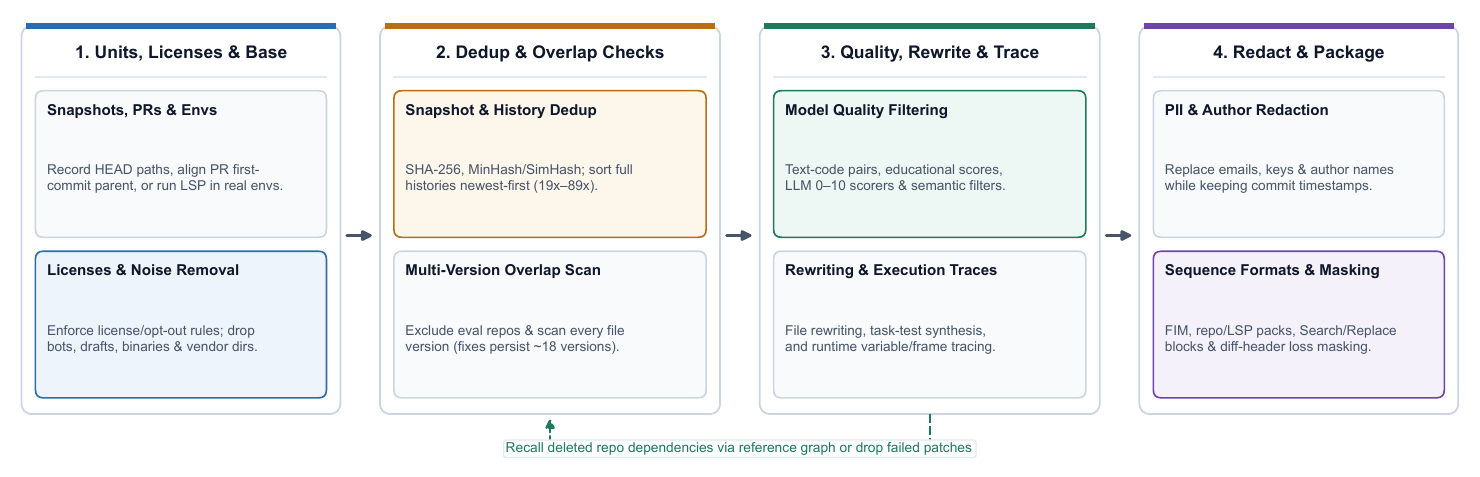}
\surveypanelcaption{Figure 17 (a)}{Code extraction, filtering and verification.}
\end{figure}

\FloatBarrier

Figure 17(b) distinguishes static code, offline version histories and interactive traces. A recorded diff is not a record of tool feedback during a repair attempt.

\textbf{Deduplicate files and check benchmark overlap.} On snapshot corpora, SHA-256 removes exact copies and MinHash/LSH or SimHash detects near-duplicates, while repository pipelines can retain cluster IDs or recall mistakenly deleted dependencies and build configs via reference connectivity.

\begin{figure}[!htb]
\centering
\surveypicture{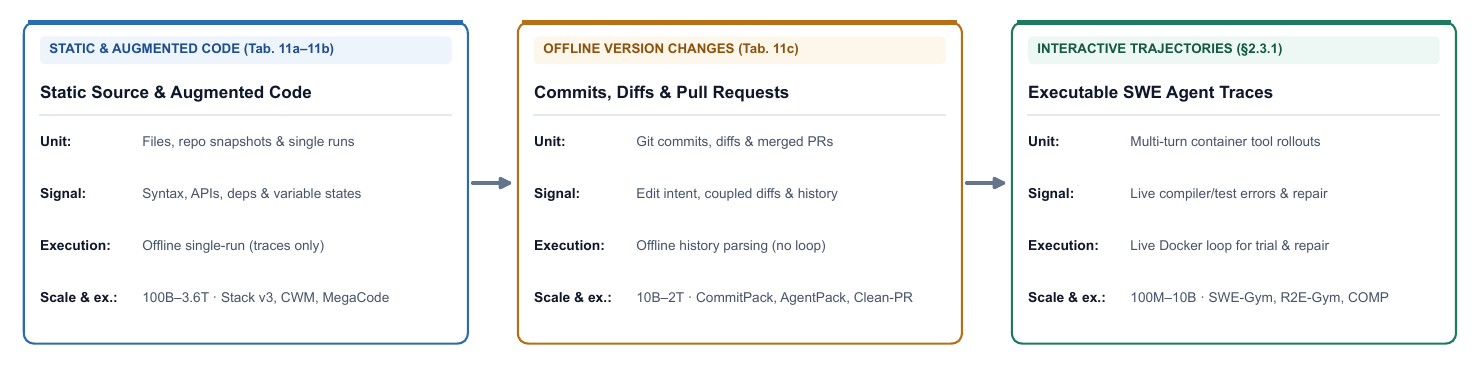}
\surveypanelcaption{Figure 17 (b)}{Static code, offline revisions and interactive traces (Section~\ref{sec:2.3.1}).}
\end{figure}

Including full per-file commit histories breaks snapshot deduplication. In an audit across 306 random repositories, 25 mature projects, and the 12 SWE-bench repositories, Chopra~\cite{r672} reports that nine in ten tokens survive each commit unchanged, so full histories repeat current code by a median of $19\times$ in typical projects and $89\times$ in mature ones. Exact deduplication removes none of this repetition. Standard near-deduplication cuts repetition to roughly $2\times$, but timestamp-blind cluster selection keeps an outdated file version for half of all files unless versions are sorted newest-first beforehand. Benchmark overlap checks face a similar multi-version issue: merged SWE-bench fixes persist across a median of 18 later versions of the edited files, so single-snapshot checks cannot prevent leakage without scanning every historical version~\cite{r672}.

\textbf{Filter code quality, rewrite code, and collect execution traces.} Line length, character ratios and syntax checks can remove minified bundles without distinguishing boilerplate from informative code. The Vault~\cite{r110} trains CodeBERT to match code with descriptions, using 13 rules to generate negative docstrings. Stack-Edu~\cite{r116} distills educational scores into language-specific StarEncoder models and calibrates its cutoffs during annealing. Seed-Coder~\cite{r650} scores files in parallel on a scale from 0 to 10. Nemotron-CC-Code~\cite{r54} scores code density (Table 6). UltraData-Code L2~\cite{r118,r662} selects for algorithmic content. At a 10B-token budget, the 1B model trained on L2 outscored its L1 counterpart by 7.80 percentage points on EvalPlus pass@1 and 5.13 on MultiPL-E pass@1. Rewriting and synthesis provide different targets. SwallowCode~\cite{r53} rewrites individual files for readability and structure (Table 6). UltraData-Code L3~\cite{r662} contains 150B tokens of tasks, analyses, answers and tests. Replacing half of L2 with L3 raised EvalPlus and MultiPL-E pass@1 by a further 8.42 and 8.07 percentage points. Execution traces preserve intermediate states absent from source text alone. TRACED~\cite{r673} contains 121k C traces collected by stepping through GDB. NExT~\cite{r674} records variable values in inline comments, whereas SemCoder~\cite{r675} represents the behavior of individual functions. One Python corpus~\cite{r676} follows opcode execution across 300k functions and 1.5M runs. From 2025 to 2026 the units of collection also diverged. CWM~\cite{r653} traces more than 120M Python functions and about 70k historical commits across 21k repository images. TracePile~\cite{r677} reports 2.6M chain-of-execution samples totaling 19B tokens. CodeTrace, part of CodeAlchemy~\cite{r652}, instruments more than 1.3M files in 14 languages for 7.4B trace tokens.

\textbf{Redact sensitive fields and package training sequences.} Emails, keys, credentials, and author names are replaced via rules or entity models such as StarPII while preserving commit and review timestamps. Packaging varies by corpus group. Static code uses file FIM windows, import-graph topological concatenation, LSP symbol summaries, or multi-hop external dependency chains. Version-change corpora serialize round-trip verified Search/Replace blocks, import-coupled multi-file edits, or chronological single-file histories while masking commit hashes, dates, and repetitive diff headers from the loss. On 1,000 real CommitPackFT triples across five languages, Diff-XYZ~\cite{r669} shows that Search/Replace blocks outperform unified diffs for larger models while smaller open models gain little from format changes, matching Clean-PR's~\cite{r670} representation choice. As shown in Figure 17(b), this section covers static and augmented code (Tables 11a-11b) alongside offline version changes (Table 11c), none of which involve multi-turn agent decision or repair loops. Execution tracing may run a fixed program once offline in a sandbox or container image to record stack frames and variable values, but contains no iterative agent edits driven by error feedback. Interactive software-engineering trajectories with live compiler and test feedback across turns appear in Section~\ref{sec:2.3.1}.

\subsubsection{Differentiated construction across three groups of code corpora}\label{sec:1.5.3}

The three tables below separate corpora by construction objective: Table 11a covers general-purpose open-source collection, deduplication, and repository archiving, Table 11b covers augmented corpora built to raise per-sample density via domain or quality filtering, dependency context, rewriting, or execution tracing, and Table 11c covers offline commit, diff, and pull-request histories. For multi-layer model recipes such as CWM~\cite{r653}, Table 11b focuses on Python execution-trace construction while the final row of Table 11c summarizes pull-request diff ablations.

\subparagraph*{(1) Static Source Code}

Table 11a lists the eight open static source-code and repository-archive corpora in the first group of Figure 15 in chronological order, contrasting inline source distribution against archive or metadata pointers, licensing rules, and repository tree recovery.

\begingroup\surveyTableType
\setlength{\SurveyColSpace}{\dimexpr\linewidth-4\tabcolsep\relax}
\renewcommand{\arraystretch}{1.13}
\begin{longtable}{@{}>{\RaggedRight\arraybackslash}p{0.2\SurveyColSpace}>{\RaggedRight\arraybackslash}p{0.45\SurveyColSpace}>{\RaggedRight\arraybackslash}p{0.35\SurveyColSpace}@{}}
\surveyTableTitle{Table 11a}{(1) Static source code corpora}\\[2pt]
\toprule
\rowcolor{surveytablehead}
\textbf{Dataset / date} &
\textbf{Construction and filtering} &
\textbf{Problems addressed and scope} \\
\midrule\endfirsthead
\surveyTableContinuation{Table 11a}{(1) Static source code corpora}\\[2pt]
\toprule
\rowcolor{surveytablehead}
\textbf{Dataset / date} &
\textbf{Construction and filtering} &
\textbf{Problems addressed and scope} \\
\midrule\endhead
\midrule\endfoot
\bottomrule\endlastfoot
\surveyDatasetDate{CodeParrot}{2022.03}{\cite{r105}} &
Select Python files from BigQuery snapshots by suffix, size and text type. Remove exact duplicates after ignoring whitespace, then filter on line length, alphabetic content and generated-file markers. Both raw and filtered streams use end-of-file separators. &
Removing formatting variants and generated files reduces 180 GB to about 50 GB and lowers padding overhead. Raw file counts are not counts of distinct examples. \\\addlinespace[3pt]
\surveyDatasetDate{The Stack v1}{2022.11}{\cite{r108}} &
Collects permissively licensed GitHub repositories with a queryable opt-out mechanism, applies large-scale file-level deduplication against forks, templates, and vendored copies, and distributes 6.4 TB of standalone source files with metadata for 358 languages. &
Turns source licensing and developer opt-outs into an operational workflow while curbing over-sampling of frequent clones and supplying a base library for downstream derivations such as StarCoderData and The Vault. \\\addlinespace[3pt]
\surveyDatasetDate{StarCoderData}{2023.03}{\cite{r109}} &
Selects 86 programming languages from The Stack v1.2, adds cleaned GitHub issues, commits, and Jupyter notebooks with bot traffic removed, applies StarPII to redact sensitive entities, and screens files for overlap with known benchmarks. &
Language-specific checks catch noise generic rules miss. Retain discussions and edits without letting bot templates dominate the token budget. Filtering benchmark overlap is a separate operation from redacting private information. \\\addlinespace[3pt]
\surveyDatasetDate{The Vault}{2023.05}{\cite{r110}} &
Traverses ASTs on a subset of The Stack to extract classes, functions, and docstrings, saves first sentences alongside full docstrings, trains a CodeBERT filter with 13-rule negative examples, and partitions splits by repository after benchmark overlap checks. &
Distinguish function summaries from inline comments. The 243M figure counts uncommented code examples, not pairs. The filters catch docstrings that read well but describe the wrong code and limit repository leakage across splits. \\\addlinespace[3pt]
\surveyDatasetDate{The Stack v2}{2024.02}{\cite{r113}} &
Reconstructs directory trees and relative paths from the Software Heritage archive graph to group files by repository, formats training sequences with repository and file delimiters (omitting paths in half the samples) in random intra-repo order with 16K FIM windows, and distributes file IDs pointing to external archive text. &
Restores project co-occurrence for isolated archive blobs and preserves file boundaries without relying on topological sorting or fixed path priors, though users bear the retrieval cost of materializing full source files from Software Heritage. \\\addlinespace[3pt]
\surveyDatasetDate{RefineCode (OpenCoder)}{2024.11}{\cite{r649}} &
Combines fresh GitHub crawls (755B tokens), Jupyter notebooks (11B), and non-GitHub data from The Stack v2 (120B) with about 75B code-related web tokens recalled iteratively via fastText and URL-domain discovery, applying over 130 language-specific rules across 607 languages (960B tokens total). &
Provides a reproducible 960B-token cleaning workflow whose per-language heuristics are widely reused downstream. Public Hugging Face artifacts release metadata pointers for reconstruction rather than inline raw source text. \\\addlinespace[3pt]
\surveyDatasetDate{Nemotron-\allowbreak{}Pretraining-\allowbreak{}Code (v1-v3)}{2026.05}{\cite{r651}} &
Incremental GitHub source-code metadata releases for the Nemotron 3 family, with v3 adding 146.3M newly crawled files (173B tokens, cutoff September 2025) under CC-BY-4.0 metadata pointers (\texttt{commit\_id}, \texttt{rel\_path}, \texttt{language}) to link the records to versions v1 and v2. &
Supports reproducible incremental corpus updates without redistributing raw source files, contrasting directly with inline-source releases such as The Stack v3 because users must hydrate files from GitHub. \\\addlinespace[3pt]
\surveyDatasetDate{The Stack v3}{2026.07}{\cite{r611}} &
Re-collects single default-branch GitHub HEAD snapshots (August 2025 cutoff) using one repository-array record per project to preserve multilingual trees. The training split inlines UTF-8 source code (15.9 TB, roughly 3.6T tokens across 713 languages and 173M repositories), while the full archive (113.7 TB, 770 languages, 224M repositories) retains duplicate cluster IDs, location stubs, per-file licenses, and opt-outs. &
Avoids splitting multilingual projects across per-language tables and eliminates v2's external hydration overhead. Location stubs show that a path existed without retaining its body, letting researchers choose ready-made splits or custom filtering. \\
\surveyTableEndGuard
\end{longtable}\endgroup

The corpora in Table 11a reflect three recurring design choices. First, sample granularity shifted from standalone files (CodeParrot~\cite{r105}, The Stack v1~\cite{r108}) to whole-repository directory trees (The Stack v2~\cite{r113} and the per-repository file arrays of The Stack v3~\cite{r611}) so multilingual projects are not split apart across per-language tables. Second, distribution trades convenience against compliance overhead: The Stack v1 and the training split of The Stack v3 inline UTF-8 source text for immediate use, whereas The Stack v2, RefineCode~\cite{r649}, and Nemotron-Pretraining-Code~\cite{r651} release archive IDs or repository pointers, shifting hydration cost and link-rot risk to downstream users. Third, heuristic cleaning solves scale, licensing, and basic deduplication yet cannot separate boilerplate utilities from informative implementations or supply external library definitions and runtime state, motivating the augmented corpora in Table 11b.

\subparagraph*{(2) Augmented Code Corpora}

Table 11b groups the second category of Figure 15 into domain and quality filtering, intra- and cross-repository context, and code rewriting and execution tracing, with pretraining recipes disclosed only in technical reports consolidated in the final row (matching Table 11c).

\begingroup\surveyTableType
\setlength{\SurveyColSpace}{\dimexpr\linewidth-4\tabcolsep\relax}
\renewcommand{\arraystretch}{1.13}
\begin{longtable}{@{}>{\RaggedRight\arraybackslash}p{0.2\SurveyColSpace}>{\RaggedRight\arraybackslash}p{0.45\SurveyColSpace}>{\RaggedRight\arraybackslash}p{0.35\SurveyColSpace}@{}}
\surveyTableTitle{Table 11b}{(2) Augmented code corpora}\\[2pt]
\toprule
\rowcolor{surveytablehead}
\textbf{Dataset / date} &
\textbf{Construction and filtering} &
\textbf{Problems addressed and scope} \\
\midrule\endfirsthead
\surveyTableContinuation{Table 11b}{(2) Augmented code corpora}\\[2pt]
\toprule
\rowcolor{surveytablehead}
\textbf{Dataset / date} &
\textbf{Construction and filtering} &
\textbf{Problems addressed and scope} \\
\midrule\endhead
\midrule\endfoot
\bottomrule\endlastfoot
\rowcolor{surveytablehead!45}\multicolumn{3}{@{}l}{\textbf{Domain and quality filtering}} \\\addlinespace[2pt]
\surveyDatasetDate{Stack-Edu}{2025.03}{\cite{r116}} &
Scores 15 languages and markup formats from StarCoder2Data on a 0-5 scale for readability, clarity, and explanation completeness, distills teacher annotations into per-language StarEncoder regressors for full-scale filtering, and calibrates thresholds via annealing ablations (Java $\ge 2$, others $\ge 3$), retaining 125B of about 450B candidate tokens. &
Separates non-garbage files from pedagogically informative code without running large teachers over the entire corpus, while per-language thresholds prevent under-representing specific languages. \\\addlinespace[3pt]
\surveyDatasetDate{SciCodePile}{2026.03}{\cite{r576}} &
Expands 198 scientific-computing seeds into 213 search queries and filters roughly 1.31 million candidate repositories via metadata and README semantics down to 37,737 repositories. Pretraining source code (F1) strips build artifacts and vendored directories before SimHash deduplication (about 125 GB), accompanied by project summaries, core-algorithm functions, and 200 executable evaluation tasks. &
Balances recall of terminology variants against false positives from README-only mentions, separates domain pretraining source from derived companion resources, and isolates scientific algorithms from generic utilities without mixing test tasks into F1. \\\addlinespace[3pt]
\surveyDatasetDate{UltraData-\allowbreak{}Code}{2026.09}{\cite{r118,r662}} &
L0 stores about 192M repository snapshots. L1 clusters similar files by extension and retains roughly half of each connected component. L2 uses semantic vectors in 11 languages to select about 400B tokens by file role, relevance and quality. L3 generates about 150B tokens of tasks, analyses, answers and tests from L2 seeds. &
Keeping multiple files per cluster retains implementation diversity. Report L3 synthetic text separately from source code. Controlled ablations on a 1B model trained for 10B tokens measure the contributions of L2 and L3~\cite{r662}. \\\addlinespace[4pt]
\rowcolor{surveytablehead!45}\multicolumn{3}{@{}l}{\textbf{Intra- and cross-repository context}} \\\addlinespace[2pt]
\surveyDatasetDate{OctoLong Cross-\allowbreak{}Repository Code Corpus}{2026.08}{\cite{r117}} &
Selects installable Python projects with declared dependencies via SEART and OpenCoder~\cite{r649} screening, resolves third-party definitions via AST and LSP up to 10 hops or 128K tokens, discards chains with fewer than 5 hops or under 60\% resolution rate, and serializes deep-to-direct dependencies ahead of seed code. &
Grounds cross-repository resolution in real installable environments rather than package-name heuristics and separates multi-hop dependency chains from arbitrary long text. Its roughly 6.2B cross-repository tokens should not be equated with mixed-source totals. \\\addlinespace[3pt]
\surveyDatasetDate{MegaCode}{2026.11}{\cite{r119}} &
Crawls repositories by creation date with vendored directories excluded and retains build scripts and configs (Gold) under controlled exact deduplication. Rule filtering forms the OPC branch before reference-connectivity recall (Cite) restores mistakenly removed dependencies, repository scoring supplements standalone files, and LSP extracts symbols, types, calls, diagnostics, and summaries across multiple pack formats. &
Limit duplication from vendored code without removing shared build configurations. Repair broken references without relaxing global filters. Of roughly 320B tokens, 310B come from source code and 10B from repository context. \\\addlinespace[4pt]
\rowcolor{surveytablehead!45}\multicolumn{3}{@{}l}{\textbf{Code rewriting and execution tracing}} \\\addlinespace[2pt]
\surveyDatasetDate{CWM Python Execution Traces}{2025.09}{\cite{r653}} &
Fuzzing and Llama3-70B generate inputs for more than 120M Python functions. Record stack frames and local variables line by line, replacing unchanged values with ellipses. Run unit tests and about 70k historical commits in over 21k executable repository images, with at most 4 commits per repository. Attach descriptions in natural language to the traces. &
Aligns source code with runtime memory transitions as observation-action sequences so models learn single-function and repository-level execution semantics without invoking external interpreters at test time. Summarizes a report-disclosed tracing pipeline without distributing the complete corpus separately. \\\addlinespace[3pt]
\surveyDatasetDate{TracePile}{2025.10}{\cite{r677}} &
Covers mathematics, classical algorithms, and competitive programming by assembling 2.6M samples (roughly 19B tokens) of explicit chain-of-execution rationales, variable-tracing questions, and code rewritings for continual pretraining and fine-tuning. &
Exposes intermediate execution reasoning often hidden in raw source code and tests whether explicit execution-chain supervision transfers across algorithmic and general reasoning tasks. \\\addlinespace[3pt]
\surveyDatasetDate{CodeAlchemy}{2026.06}{\cite{r652}} &
CodeAlchemy rewrites Stack-Edu, The Stack v2 (smol) and RefineCode across 15 languages, reporting over 500B synthetic tokens plus 350B reasoning tokens. Four strategies target code quality (CodeEnhance), questions and answers (CodeQA), developer workflows (CodeDev) and dialogue (CodeDialogue). The fifth strategy is instrumented execution tracing. CodeTrace reports 7.4B trace tokens from more than 1.3M files across 14 languages and 5,000 libraries. &
Combines large-scale multi-strategy rewriting with multilingual runtime state tracking, enabling a 3B model to reach 83.5\% on HumanEval while introducing DevEval and TraceEval to expose execution gaps. \\\addlinespace[4pt]
\rowcolor{surveytablehead!45}\multicolumn{3}{@{}l}{\textbf{Pretraining recipes disclosed only in technical reports}} \\\addlinespace[2pt]
\surveyDatasetDate{DeepSeek-Coder / Qwen2.5-Coder / Seed-Coder Recipes}{2024.01-2025.06}{\cite{r112,r114,r650}} &
DeepSeek-Coder orders files by their import graph and deduplicates repositories with MinHash/LSH. Its reported mixture is 87:10:3, and V2 extends context to 128K. Qwen2.5-Coder draws on source code, pull requests, commits, notebooks, 118B pruned web docs and execution-checked synthetic code. Its reported mixture is 70:20:10, with 10-gram decontamination. Seed-Coder uses parallel model scoring from 0 to 10 instead of manual rules per language. The 6T-token pool includes files, repositories, 74M commits and code extracted from the web. &
Documents how closed pretraining pipelines moved from topological repository packing to model-centric automated curation, with Seed-Coder's 0-10 scoring rubric reused by SwallowCode v2, UltraData-Code L2, and MegaCode. \\
\surveyTableEndGuard
\end{longtable}\endgroup

The three enhancement practices in Table 11b have distinct limits. Quality filters remain bounded by what exists in public repositories and require per-language threshold calibration. Dependency-context builders resolve missing definitions across files or libraries while still representing static code. SwallowCode~\cite{r53} illustrates rewriting in Table 6. Execution traces retain runtime state, as in TRACED~\cite{r673}, NExT~\cite{r674}, SemCoder~\cite{r675}, and Armengol-Estap\'e et al.~\cite{r676}. Rewriting can homogenize style. A function trace need not capture behavior at project scale.

\subparagraph*{(3) Offline Version Changes}

Table 11c lists the large-scale open commit, diff, and pull-request corpora and documented pipelines in the third group of Figure 15, with pull-request continual-training recipes disclosed only in technical reports consolidated in the final row (matching Table 11b).

\begingroup\surveyTableType
\setlength{\SurveyColSpace}{\dimexpr\linewidth-4\tabcolsep\relax}
\renewcommand{\arraystretch}{1.13}
\begin{longtable}{@{}>{\RaggedRight\arraybackslash}p{0.2\SurveyColSpace}>{\RaggedRight\arraybackslash}p{0.45\SurveyColSpace}>{\RaggedRight\arraybackslash}p{0.35\SurveyColSpace}@{}}
\surveyTableTitle{Table 11c}{(3) Offline version-change corpora}\\[2pt]
\toprule
\rowcolor{surveytablehead}
\textbf{Dataset / date} &
\textbf{Construction and filtering} &
\textbf{Problems addressed and scope} \\
\midrule\endfirsthead
\surveyTableContinuation{Table 11c}{(3) Offline version-change corpora}\\[2pt]
\toprule
\rowcolor{surveytablehead}
\textbf{Dataset / date} &
\textbf{Construction and filtering} &
\textbf{Problems addressed and scope} \\
\midrule\endhead
\midrule\endfoot
\bottomrule\endlastfoot
\surveyDatasetDate{CommitPack / CommitPackFT (OctoPack)}{2023.08}{\cite{r648}} &
Pair pre-commit code, a commit message and post-commit code for permissively licensed single-file Git changes in BigQuery. CommitPack covers 350 languages and 4 TB. Imperative-message and reference filters yield CommitPackFT: 2 GB across 277 languages. &
Turns version-control history into edit-instruction supervision with open pretraining and fine-tuning splits. Single-file scope keeps messages tied to diffs, yet isolated commits omit project history and terse messages remain noisy. \\\addlinespace[3pt]
\surveyDatasetDate{CommitChronicle}{2023.08}{\cite{r663}} &
PyDriller collects commits since 2017 from 11.9k permissively licensed GitHub repositories. Remove bots and duplicates, anonymize author identities and split by project. The release retains author and timestamp sequences for 10.7M commits in 20 languages. &
Supplies the longitudinal repository history omitted by CommitPack so models can interpret incremental changes in the context of prior project commits. \\\addlinespace[3pt]
\surveyDatasetDate{The Stack v2 Pull Requests}{2024.02}{\cite{r113}} &
Aggregates GHArchive pull-request events and review comments, reconstructs roughly 300M raw PRs (15 TB base code) by fetching base and head commits from Software Heritage, removes bots, non-permissive licenses, opted-out repos, unmerged PRs, and empty diffs, and caps sequence length at 100K characters to yield 3.3M PRs (19.54B tokens, alongside 11.06B tokens from GitHub issues). &
The open pretraining mixture includes tens of billions of tokens of multi-round code review and local diffs. Pull requests preserve exchanges across revisions that isolated single-file commits omit. \\\addlinespace[3pt]
\surveyDatasetDate{AgentPack}{2025.09}{\cite{r667}} &
Identifies commits and pull requests co-authored by Claude Code, OpenAI Codex, and Cursor Agent in April to October 2025 GHArchive events, shallow-clones 1.5 TB of repositories, and retains only changes merged into the primary branch, producing 1.8M co-authored code edits (over 60 GB of merged code). &
Counters terse, tangled human commits by pairing explicit agent-written intent and rationale with implicit maintainer vetting via main-branch merges, outperforming human-only commit corpora in fine-tuning for code edits. \\\addlinespace[3pt]
\surveyDatasetDate{Clean-PR}{2026.02}{\cite{r670}} &
Starts from 16.4M raw GitHub pull requests (8.6 TB across 274k repositories), excludes SWE-bench repositories for decontamination, filters bots and non-core files, augments intent from linked issues, and converts diffs into round-trip verified minimal Search/Replace edit blocks, releasing 3.05M verified PRs across 12 languages (46.4B tokens) and a 2.02M repo-balanced training split (17.7B tokens). &
Converts noisy multi-file PR patches into validated edit supervision, releasing the full verified corpus and lifting SWE-bench Lite by 13.6\% and Verified by 12.3\% under a simplified Agentless workflow. \\\addlinespace[3pt]
\surveyDatasetDate{Singhal et al. Open Midtraining Recipe (Issue-PR \& Diff)}{2026.10}{\cite{r630}} &
Collects 12.1M merged pull requests from repositories with at least 10 stars (200B-2T tokens depending on repository context depth), checks issue-patch alignment via a structured LLM judge while masking boilerplate formatting from loss, and builds two explicit diff layers: multi-file edits coupled on the import graph and chronological single-file code-evolution sequences from initial state through commit series to final state. &
Dissects repository context, semantic issue-patch vetting, coupled cross-file edits, and long-range state tracking in an open recipe built to prime base models in preparation for post-training on agent tasks. \\\addlinespace[3pt]
\surveyDatasetDate{Pull-Request Continual-Training Recipes Disclosed Only in Technical Reports (Kimi-Dev / CWM / daVinci-Dev / Qwen3-Coder-Next)}{2025.09-2026.02}{\cite{r653,r654,r655,r656}} &
Consolidates four closed-corpus model recipes: Kimi-Dev (150B mix with 50B Agentless diff/patch tokens and 20B tokens of PR packs), CWM (PR diffs alongside execution traces in a 5T-token training stage at 131K context), daVinci-Dev (68.6B tokens from PRs and 3.1B raw tokens from live rollouts), and Qwen3-Coder-Next (about 600B tokens of repository-level code, with PR tasks described separately). The Qwen report lists 370 programming languages and a context length of 262,144 tokens. &
The reports describe closed data without including undisclosed sets in the open totals. CWM ablations link non-interactive PR data to better localization and patch priors. In daVinci-Dev, low-cost PR data plus a small set of live runs outperforms larger offline-only training budgets. \\
\surveyTableEndGuard
\end{longtable}\endgroup

CommitPack also supplies smaller editing datasets (Figure 16(d)). EditPackFT~\cite{r664} uses AST checks to retain 22.6K Python edits. OpenCodeEdit~\cite{r668} generates 20K edit triplets with concise and detailed instructions, whereas Next Edit Prediction~\cite{r666} preserves the sequence of multi-hunk edits. DivoT5~\cite{r665} and Diff Diffusion~\cite{r671} build intermediate diffusion paths. Diff-XYZ~\cite{r669} evaluates diff-format understanding. The larger offline corpora in Table 11c record edit intent and multi-file patch structure at scales of tens to hundreds of billions of tokens. They do not show how an agent responds to a tool result, compiler diagnostic or failed test. Section~\ref{sec:2.3.1} examines trajectories that preserve those interactions.

\subsection{Synthetic Web and Document Data}\label{sec:1.6}

Synthetic web and document corpora control the context in which a target occurs, not merely the file format in which it is stored. Seeds may be source passages, code, textbooks, topic lists, or restricted vocabularies. Outputs include stories, tutorials, tables, dialogues, question-answer pairs, and explanations of errors (Table 13 and Section 1.6.4). A restricted vocabulary changes which words a short story requires. A worked solution can expose an intermediate step that the source omitted. A paraphrase may provide another expression of the same fact without adding independent evidence. These are different objectives. Evaluating them calls for task-specific comparisons at comparable training budgets, together with checks on factual fidelity, template repetition, and departure from the source distribution.

\subsubsection{Three inheritance patterns and lineage in synthetic corpora}\label{sec:1.6.1}

Figure 18 lists controlled synthetic corpora by year.

\begin{figure}[!htb]
\centering
\surveypicture{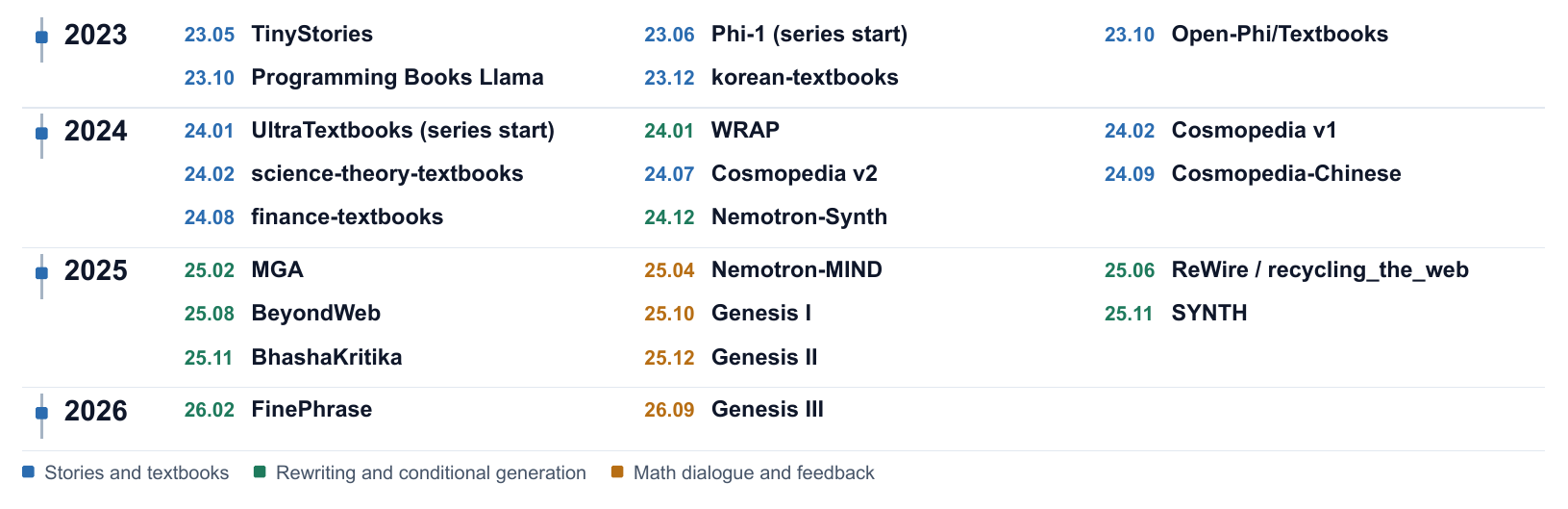}
\surveyfigcaption{Figure 18}{Timeline of representative datasets and methods.}
\end{figure}

The 2023 entries include TinyStories \cite{r120} and the Phi family, alongside Open-Phi/Textbooks \cite{r122}, Programming Books Llama \cite{r123} and korean-textbooks \cite{r124}. The 2024 releases include both textbook generation and web rewriting: Cosmopedia \cite{r127} v1 appeared in February and v2 in July, followed by Cosmopedia-Chinese \cite{r129} in September. The timeline also includes finance-textbooks \cite{r130} and the December entry for Nemotron-Synth \cite{r34}. The largest group falls in 2025, including MGA \cite{r131}, Nemotron-MIND \cite{r132}, ReWire \cite{r577}, BeyondWeb \cite{r133} and Genesis I and II in October and December. FinePhrase \cite{r136} and the September release of Genesis III appear in 2026. Dates mark entries, not dependencies. The June 2023 entry is Phi-1. Table 12 instead cites the September 2023 report on Phi-1.5.

BeyondWeb and SYNTH \cite{r134} are independent entries for 2025.

\FloatBarrier

\begin{quote}
\textbf{Textbook generation illustrates three kinds of reuse.} TinyStories \cite{r120} influenced Phi's approach to controlled generation, not necessarily the text in its training corpus. Open-Phi/Textbooks \cite{r122} and Programming Books Llama \cite{r123} both follow the textbook approach and share the \texttt{textbook\_quality} toolchain. Neither fact establishes that one generated the other's data. UltraTextbooks \cite{r125}, in contrast, incorporates upstream corpora directly (Figure 19(a)).
\end{quote}

\begin{figure}[htb]
\centering
\surveypicture{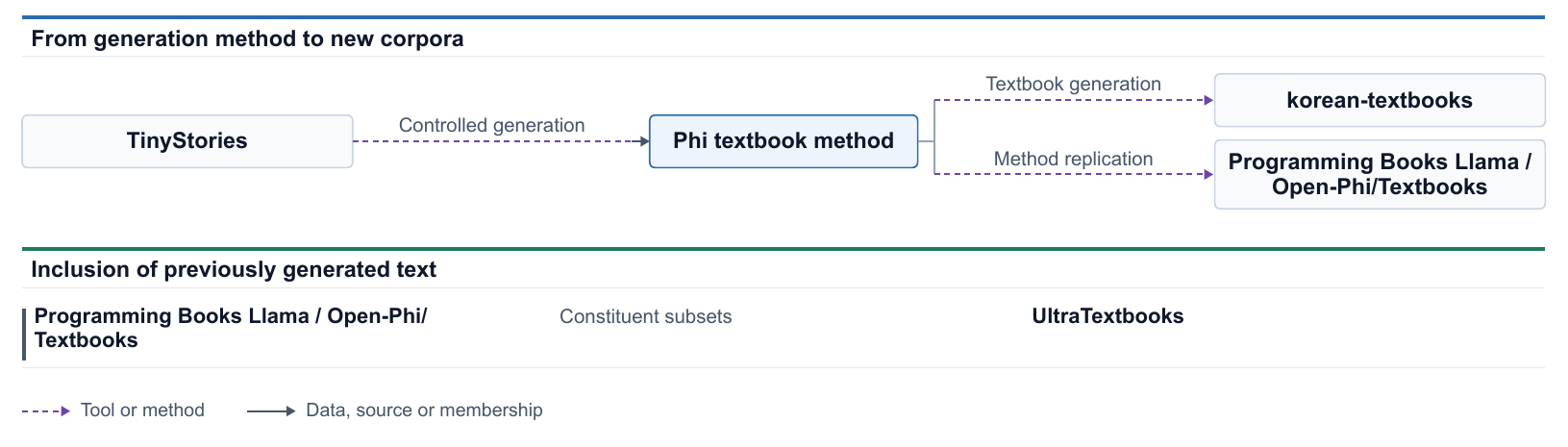}
\surveypanelcaption{Figure 19 (a)}{Synthetic corpora: textbook generation methods and aggregation of existing subsets.}
\end{figure}

\FloatBarrier

\begin{quote}
\textbf{A shared project name does not establish a shared corpus.} Cosmopedia v2 \cite{r127} revised the topic and audience distributions of v1 while retaining some course and story subsets. Cosmopedia-Chinese \cite{r129} adapted the method to Chinese encyclopedias, question-answer material, and blogs rather than translating the English corpus. BhashaKritika \cite{r135} did translate English Cosmopedia documents, but translation was only one of its five production routes (Figure 19(b)).
\end{quote}

\begin{figure}[htb]
\centering
\surveypicture{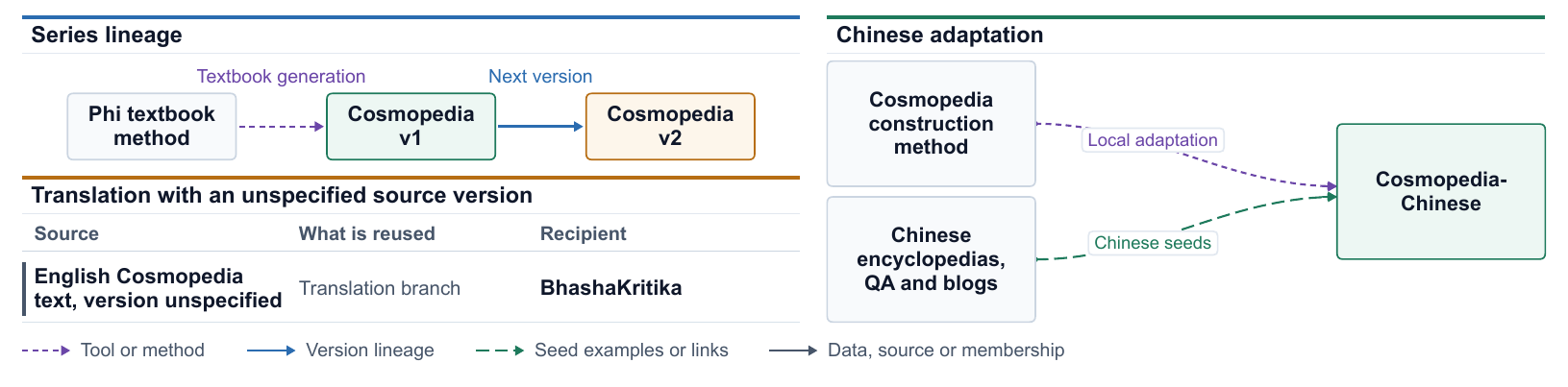}
\surveypanelcaption{Figure 19 (b)}{Cosmopedia: versions, localization, and translation.}
\end{figure}

\FloatBarrier

\begin{quote}
\textbf{\textbullet{} Web rewriting is a set of parallel designs, not a validated lineage.} WRAP \cite{r126} rewrites C4 \cite{r3} chunks, ReWire \cite{r577} draws from DCLM-RefinedWeb \cite{r25}, and FinePhrase \cite{r136} processes FineWeb-Edu \cite{r24} educational webpages. The initial version of Nemotron-MIND \cite{r132} draws from OpenWebMath \cite{r55}. Subsequent iterations switch to Nemotron-CC-Math-4+ \cite{r34} with Phi-4 as the generator (Figure 19(c)).
\end{quote}

\begin{figure}[htb]
\centering
\surveypicture{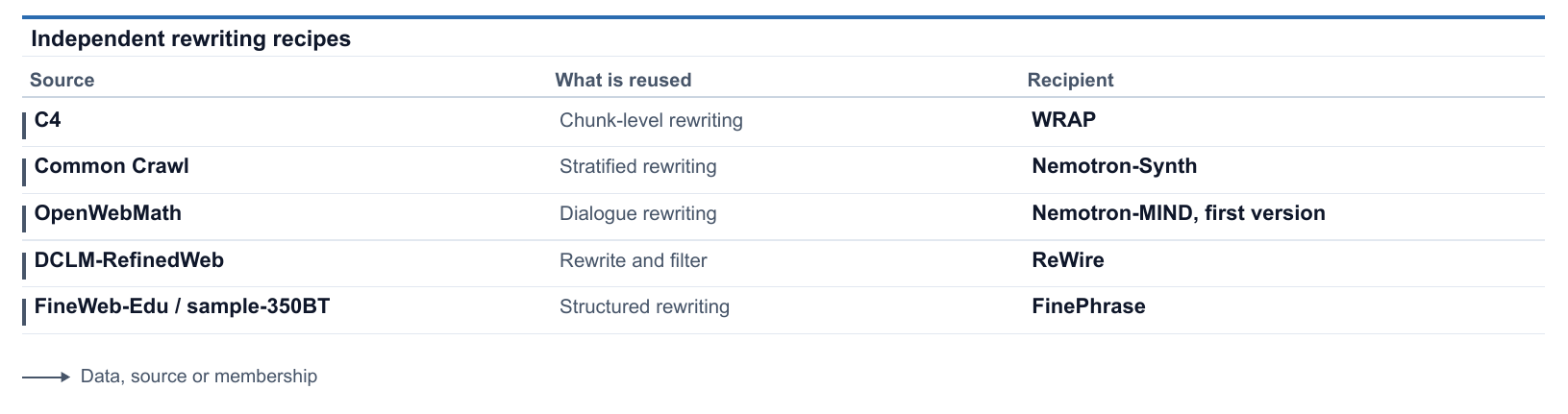}
\surveypanelcaption{Figure 19 (c)}{Web rewriting and mathematical dialogue.}
\end{figure}

\FloatBarrier

\begin{quote}
\textbf{A comparison corpus is not a seed corpus.} Genesis I, II, and III generate questions, collect student answers, and use the answers to guide explanations. Genesis II adds a branch for correct answers, and Genesis III attributes errors to named categories. Cosmopedia v2 \cite{r127} serves as a control in the latter two studies, not as the source of the questions (Figure 19(d)).
\end{quote}

\begin{figure}[htb]
\centering
\surveypicture{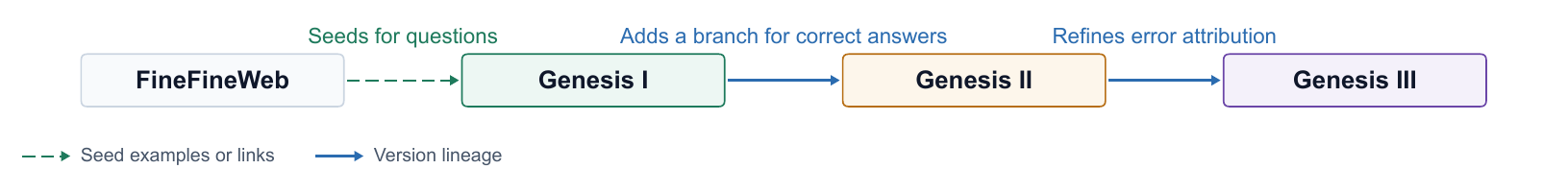}
\surveypanelcaption{Figure 19 (d)}{The Genesis series.}
\end{figure}

\FloatBarrier

The seed is not always a named upstream corpus (Figure 19(e)). MGA extracts genre and audience from the document being rewritten.

\begin{figure}[htb]
\centering
\surveypicture{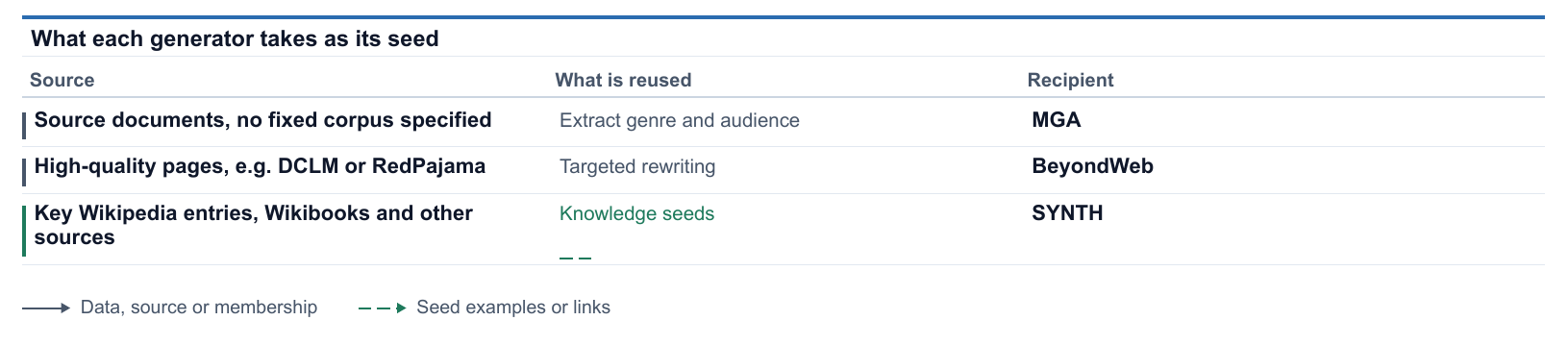}
\surveypanelcaption{Figure 19 (e)}{Other known sources.}
\end{figure}

BeyondWeb uses high-quality web material for targeted rewriting, while SYNTH starts from sources including Wikipedia and Wikibooks.

\FloatBarrier

\subsubsection{Synthesis pipeline from seed selection to text generation}\label{sec:1.6.2}

\textbf{Source selection and generation planning, stages S1 to S4.} A vocabulary list limits the difficulty of a story but supplies no facts to verify. A source passage supports a factual check on a rewrite, whereas an outline determines coverage without supplying evidence for each chapter. After extraction and filtering, builders can specify topic, audience, genre, and role (Table 13). Open-Phi \cite{r122} fixes the outline of a book and retrieves material for each section. Cosmopedia \cite{r127} v2 instead adjusts how often topics and audiences occur across the corpus (Figure 20(a)).

\begin{figure}[htb]
\centering
\surveypicture{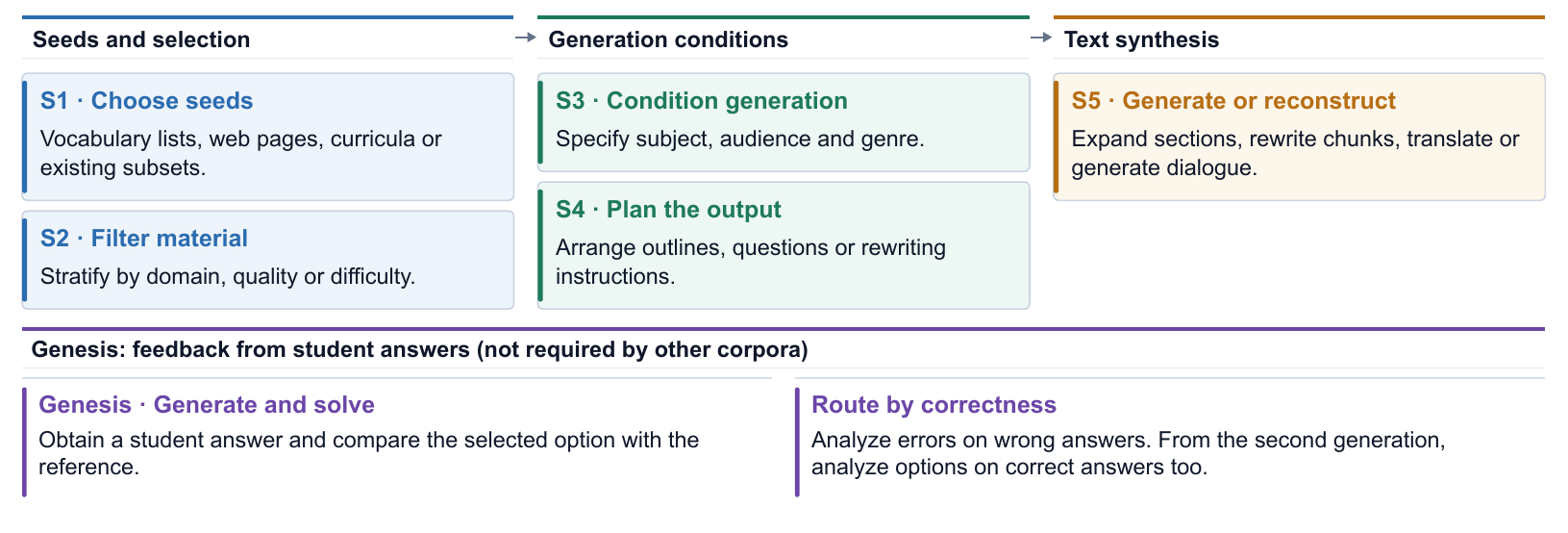}
\surveypanelcaption{Figure 20 (a)}{Synthetic corpus construction: seed selection, generation conditions, and text generation (S1 to S5).}
\end{figure}

Long-tail facts can survive on pages that a quality filter would otherwise discard. The ElephantBench construction procedure~\cite{r623} represents these pages as nodes in a document graph. Knowledge-point clustering and entity retrieval identify candidate document pairs. Support edges connect documents about the same fact. Conflict edges connect documents that disagree about the same attribute of an entity. Each account is checked against its source and authoritative public sources before human review. Youtu-VL 2.0~\cite{r620} used this procedure to construct 220,000 long-tail pretraining records comprising 3B tokens from verified conflict edges and their surrounding subgraphs. The training corpus reused the construction procedure, not the benchmark questions.

\FloatBarrier

\textbf{Text generation and quality control (S5 to S7).} WRAP \cite{r126} shortens and rewrites fragments, keeping the unit small enough to retain local detail. Generating a whole textbook requires a different unit of planning: one outline links sections that can be generated separately and assembled in order. The check depends on the failure. Format rules detect truncation and missing options. Execution or symbolic calculation can verify some answers. When quality is not reducible to a formal test, projects use model scores and human review of a sample.

\begin{figure}[htb]
\centering
\surveypicture{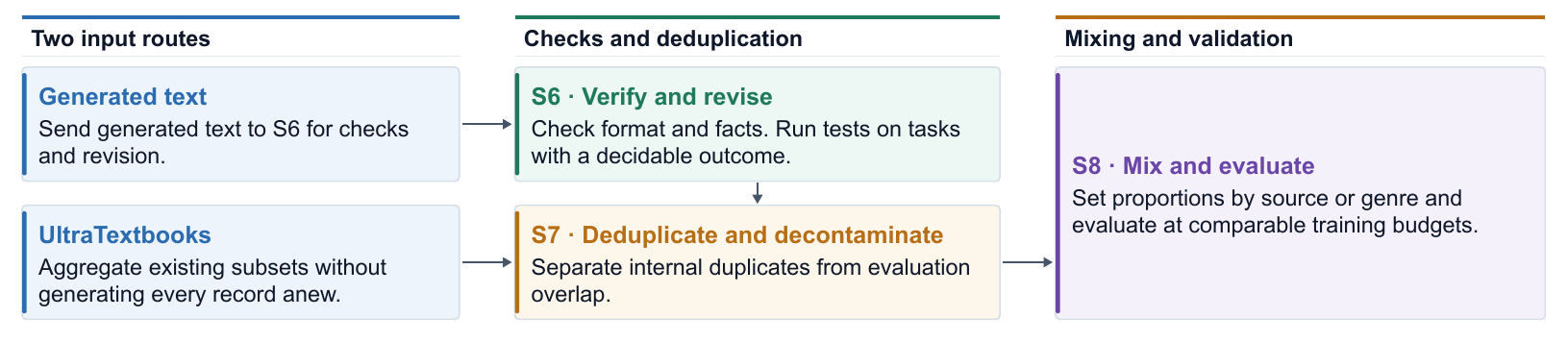}
\surveypanelcaption{Figure 20 (b)}{Back part: validation, deduplication, and assembly (S6-S8).}
\end{figure}

\textbf{Internal deduplication and benchmark decontamination are also distinct operations}: the former identifies redundant samples within the corpus, while the latter checks whether the training text overlaps with external evaluation questions. Question banks used as seeds require a separate check against evaluation items (Figure 20(b)).

\textbf{Corpus assembly, effect validation, and exceptions (S8).} For a single genre, tasks like controlled continuation can be used to test the target capability. For multi-source corpora, the sources, genres, and sampling ratios should be recorded and compared with the original or other synthetic recipes. The original and rewritten halves of WRAP \cite{r126} are an experimental setup, not a universal optimal ratio. The pure synthetic setting of TinyStories \cite{r120} serves to isolate variables. The process can also have shortcuts or feedback: UltraTextbooks \cite{r125} directly aggregate existing subsets without re-executing prompt design and text generation. Genesis uses student responses to generated questions to choose which answers, errors, and distractors the next textbook should explain.

\FloatBarrier

\subsubsection{Where generation decisions occur: a comparative view}\label{sec:1.6.3}

Table 12 compares where a generator receives the information that guides its output. Open-Phi \cite{r122} sets an outline before drafting. Nemotron-Synth \cite{r34} uses the quality score of the source page to select a rewriting operation. Genesis observes a student's answer before choosing the explanation. The three decisions control, respectively, coherence within a book, the treatment of heterogeneous web pages, and the match between explanations and errors. Neither generator size nor token count distinguishes these objectives.

\begingroup\surveyTableType
\fontsize{9.05}{11.45}\selectfont
\setlength{\SurveyColSpace}{\dimexpr\linewidth-4\tabcolsep\relax}
\renewcommand{\arraystretch}{1.13}
\begin{longtable}{@{}>{\RaggedRight\arraybackslash}p{0.2\SurveyColSpace}>{\RaggedRight\arraybackslash}p{0.45\SurveyColSpace}>{\RaggedRight\arraybackslash}p{0.35\SurveyColSpace}@{}}
\surveyTableTitle{Table 12}{Differentiated construction of synthetic web and document corpora}\\[3pt]
\toprule
\rowcolor{surveytablehead}
\textbf{Dataset / date} &
\textbf{Dataset-\allowbreak{}specific design} &
\textbf{Problems addressed} \\
\midrule\endfirsthead
\surveyTableContinuation{Table 12}{Differentiated construction of synthetic web and document corpora}\\[2pt]
\toprule
\rowcolor{surveytablehead}
\textbf{Dataset / date} &
\textbf{Dataset-\allowbreak{}specific design} &
\textbf{Problems addressed} \\
\midrule\endhead
\midrule\endfoot
\bottomrule\endlastfoot
\surveyDatasetDate{TinyStories}{2023.05}{\cite{r120}}\label{sr:12-1-0} &
\surveycircled{1} S1-S3: Use a basic vocabulary set with a language scope of 1,500 words, without using original web pages as fact seeds. \par \surveycircled{2} S4: Randomly select nouns, verbs, and adjectives. Incorporate narrative features. Some are first abstracted summaries before expansion. &
\surveycircled{1} On small models with limited capacity, the basic language organization and extensive knowledge memorization are as much as possible separated. \par \surveycircled{2} Not only change the things involved in the story, but also change the structure of the plot. The combination of words is not necessarily equivalent to the repetition of the story. \\
\surveyRowCarry{12-1-0}{12-1-1}{TinyStories} &
\surveycircled{3} S5: Combine the use of GPT-3.5 and GPT-4. \par \surveycircled{4} S8: No initial test continuation prompt. Evaluate grammar, creativity, coherence, and plot by GPT-4. &
\surveycircled{3} Balance the cost of batch generation with the supply of more complex narratives. \par \surveycircled{4} Identify plot issues that cannot be reflected by surface matching or perplexity. This is an evaluation of the model's continuation ability, not an evaluation of the entry score for each training story. \\\addlinespace[2.5pt]
\surveyDatasetDate{Phi Series Methods}{2023.09}{\cite{r121}}\label{sr:12-2-0} &
\surveycircled{1} S1-S4: Early corpora are organized with concept explanations, code textbooks, and exercises. Later versions cover more subjects and include filtered web pages. \par \surveycircled{2} S2: For example, with Phi-4, evaluate the educational potential of webpages first, then screen paragraphs. Use the consistency of multiple answers to assist in selecting difficulty. &
\surveycircled{1} Avoiding preliminary concepts and derivations. \par \surveycircled{2} Eliminating low-value paragraphs spanning entire pages. \\
\surveyRowCarry{12-2-0}{12-2-1}{Phi Series Methods} &
\surveycircled{3} S4-S5: Use different roles to rewrite the same source content as Q\&A, debates, or step-by-step analyses. Reverse-\allowbreak{}engineer the requirements from real code, then generate code based on these requirements and compare. \surveycircled{4} S6: Combine criticism-\allowbreak{}revision with executable tests and symbolic verification.\allowbreak{} &
\surveycircled{3} Enhancing explanatory perspectives to alleviate mismatch issues.\par \surveycircled{4} Reducing the retention probability of erroneous samples to validate determinable parts. \par \surveycircled{5} Mechanisms do not retroactively influence subsequent versions of Phi-1. \\\addlinespace[2.5pt]
\surveyDatasetDate{Open-\allowbreak{}Phi/\allowbreak{}Textbooks}{2023.10}{\cite{r122}}\label{sr:12-3-0} &
\surveycircled{1} S3: Diversify and remove duplicates in topic titles for academic fields.\par \surveycircled{2} S4: Generate a chapter directory to parse the structural analysis. \par \surveycircled{3} S5: Search for textbook\_\allowbreak{}quality, retrieve SciPhi wiki data, or generate content. Retain outlines section by section. &
\surveycircled{1} Reduce redundant consumption of the book generation budget due to identical topic repetitions. \par \surveycircled{2} Prevent thematic drift, concept omissions, and improper sequencing across chapters.\par \surveycircled{3} Mitigate output length limitations and provide verifiable references for professional terms and definitions. Retrieval is not sentence-\allowbreak{}by-\allowbreak{}sentence fact verification.\allowbreak{} \\
\surveyRowCarry{12-3-0}{12-3-1}{Open-\allowbreak{}Phi/\allowbreak{}Textbooks} &
\surveycircled{4} S5, S8: Concatenate subsections based on the directory, record themes and source models. &
\surveycircled{4} Support resume functionality and facilitate the distinction between retrieval-\allowbreak{}generated and purely generated samples. \\\addlinespace[2.5pt]
\surveyDatasetDate{Programming Books Llama}{2023.10}{\cite{r123}}\label{sr:12-4-0} &
\surveycircled{1} S5: Combining approximately 70 million wordpieces from GPT-3.5 and approximately 330 million wordpieces from CodeLlama-\allowbreak{}34B within the same programming textbook framework. &
\surveycircled{1} Reduce the external generation cost required to expand specialized corpora. \\
\surveyRowCarry{12-4-0}{12-4-1}{Programming Books Llama} &
\surveycircled{2} S4-S5: Retrieval of technical documentation and requiring concept explanations, code blocks, and application scenarios for each section of the directory. The directory model and expansion model can be configured separately. \par \surveycircled{3} S5: Recording the generation status based on themes and model versions. &
\surveycircled{2} Make up for the problems of having code without principles and having definitions without usage.\par \surveycircled{3} Reduce redundant requests during concurrent or resuming runs. \\
\surveyRowCarry{12-4-1}{12-4-2}{Programming Books Llama} &
\surveycircled{4} S6: Scoring code quality, curriculum standards, educational value, and content depth. &
\surveycircled{4} Identify coding fluency scores that easily miss missing codes and superficial samples. Requiring code to be runnable does not necessarily mean that it has been verified segment by segment. \\\addlinespace[2.5pt]
\surveyDatasetDate{korean-\allowbreak{}textbooks}{2023.12}{\cite{r124}}\label{sr:12-5-0} &
\surveycircled{1} S1, S3: With multiple sources of topics such as encyclopedia Q\&A, MMLU subject subsets, complex tasks, and programming data, rather than solely generated by the model. &
\surveycircled{1} Expanding the coverage of subject areas in Korean teaching materials. When interpreting performance on related benchmarks, overlapping with the evaluation corpus should be checked. \\
\surveyRowCarry{12-5-0}{12-5-1}{korean-\allowbreak{}textbooks} &
\surveycircled{2} S4-S5: Use Gemini Pro to generate Korean classroom lectures and Phi/Epsilon dual-role debates. Coding questions can also be converted into technical principle explanations.\allowbreak{} \par \surveycircled{3} S6: Beyond the original library, the community education version uses an educational quality classifier to score 0-5, retaining at least samples with a score of 3 or higher. &
\surveycircled{2} Providing comprehensive system explanations, arguments, and counterarguments, rather than limiting Korean corpora to a single teaching style.\par \surveycircled{3} Addressing the uneven educational value within the original library. Placeholders and translation styles still need to be separately checked, and filtering in the derived library cannot be considered a step executed in the original version. \\\addlinespace[2.5pt]
\surveyDatasetDate{UltraTextbooks v1/v2}{2024.01}{\cite{r125}}\label{sr:12-6-0} &
\surveycircled{1} S1, S8: Directly aggregate the synthesized textbooks from Open-Phi, the math quality screening corpus AutoMathText, and mini-peS2o academic papers.\par \surveycircled{2} S2, S8: Limit the main papers and synthesized textbook subsets in v2, and add medical and chemical textbooks with explanations, code, and outputs contained in executable notebooks. &
\surveycircled{1} Reusing existing sources avoids generating every record anew and retains both human-written material and synthetic explanations. \surveycircled{2} Downsampling limits the influence of the largest subsets and leaves room for specialist textbooks and code. \\
\surveyRowCarry{12-6-0}{12-6-1}{UltraTextbooks v1/v2} &
\surveycircled{3} S8: Standardize the text format. Version 2 also records the source. &
\surveycircled{3} Source labels support selective sampling and ablation. The collection is not the output of a single generator. \\\addlinespace[2.5pt]
\surveyDatasetDate{WRAP}{2024.01}{\cite{r126}}\label{sr:12-7-0} &
\surveycircled{1} S1, S5: Split the original C4 text into fragments of about 300 tokens, rewrite them with a frozen small model, and then merge them into training sequences. &
\surveycircled{1} To avoid omissions of details in lengthy rewrites while preventing losses in sequence utilization from short fragments. \\
\surveyRowCarry{12-7-0}{12-7-1}{WRAP} &
\surveycircled{2} S4: Design four styles of text around the same source: popular, encyclopedic, refined professional, and Q\&A.\par \surveycircled{3} S8: Sample originals and rewrites in a 1:1 ratio. Compare uniform and mixed rewriting styles. &
\surveycircled{2} To change the context of learning for the same fact by placing it in different syntactic structures and question formats, rather than introducing new facts. \surveycircled{3} To retain exposure to genuine webpage expressions to assess whether local gains from a single style can be maintained across tasks. \\\addlinespace[2.5pt]
\surveyDatasetDate{Cosmopedia v1/v2}{2024.07}{\cite{r127}}\label{sr:12-8-0} &
\surveycircled{1} S1, S3: v1 combines a curated course catalog with clustered web seed clusters.\par \surveycircled{2} S5, S7: batch-\allowbreak{}generated with Mixtral. Version 1 uses MinHash to eliminate near-\allowbreak{}duplicates and n-grams to check for baseline overlaps. &
\surveycircled{1} Consider both real web pages and course directories. \surveycircled{2} Handle production throughput, in-database redundancy, and test leakage separately. \\
\surveyRowCarry{12-8-0}{12-8-1}{Cosmopedia v1/v2} &
\surveycircled{3} S3-S4: v2 retains the main generator and expands to over 34,000 topics using BISAC book classification. Middle school, university, and mixed audiences are allocated 40\%/30\%/30\%. \surveycircled{4} S1, S5: v2 retains some v1 content and generates additional code textbooks from Python snippets in AutoMathText.\allowbreak{} &
\surveycircled{3} Allocate budget to topics and audience rather than the generator. \surveycircled{4} Supplement code examples and algorithm explanations.\allowbreak{} \\\addlinespace[2.5pt]
\surveyDatasetDate{science-\allowbreak{}theory-\allowbreak{}textbooks (based on sample structure visibility)}{2024.02}{\cite{r128}} &
\surveycircled{1} S3: Samples are organized around interdisciplinary concepts or hypothetical theories, rather than merely rephrasing existing textbook entries.\par \surveycircled{2} S4: Multiple original theories, hypothetical scenarios, historical narratives, and detailed course outlines can coexist within a single record. &
\surveycircled{1} Offering rare interdisciplinary problem settings to illustrate concept combinations and hypothesis derivations.\par \surveycircled{2} Separating theoretical statements, scenario derivations, and instructional organization.\allowbreak{} Hypothetical theories are not validated scientific facts. Segment models, temperature segments, paired scripts, and disambiguation algorithms cannot be inferred from sample structures. \\\addlinespace[2.5pt]
\surveyDatasetDate{Cosmopedia\allowbreak{}-\allowbreak{}Chinese}{2024.09}{\cite{r129}}\label{sr:12-10-0} &
\surveycircled{1} S1: Seed with Chinese encyclopedias, knowledge Q\&A, technical blogs, and Chinese Wikipedia, not translating English textbooks. &
\surveycircled{1} Retain Chinese sources, terminology, and application scenarios. \\
\surveyRowCarry{12-10-0}{12-10-1}{Cosmopedia\allowbreak{}-\allowbreak{}Chinese} &
\surveycircled{2} S3-S5: Set audiences and genres for middle school textbooks, university textbooks, general stories, children's stories, and step-by-step tutorials. Long text generators expand on concepts from excerpts, without requiring word-\allowbreak{}for-\allowbreak{}word repetition. &
\surveycircled{2} Allow a concept to be explained in layman's terms or in depth, alleviating the issue of lengthy expansions. \\
\surveyRowCarry{12-10-1}{12-10-2}{Cosmopedia\allowbreak{}-\allowbreak{}Chinese} &
\surveycircled{3} S4, S6-S7: Exclude ads, privacy information, and placeholder images in prompts. Post-process abnormal formatting, truncation, and near-\allowbreak{}duplicates\allowbreak{}.\allowbreak{} &
\surveycircled{3} Avoid copying webpage remnants and large template texts into the corpus. Cleaning cannot guarantee the accuracy of expanded facts, nor can it completely eliminate stylistic uniformity. \\\addlinespace[2.5pt]
\surveyDatasetDate{finance-\allowbreak{}textbooks (as visible from the sample structure)}{2024.08}{\cite{r130}}\label{sr:12-11-0} &
\surveycircled{1} S1, S3: identifiable topics such as financial artificial intelligence and bank and financial stability. &
\surveycircled{1} Enable coverage of the financial branch to be checked by topic. \\
\surveyRowCarry{12-11-0}{12-11-1}{finance-\allowbreak{}textbooks} &
\surveycircled{2} S4: content is carried by continuous paragraphs around themes rather than retaining isolated terms or isolated questions. The original repository lacks detailed construction documentation.\allowbreak{} &
\surveycircled{2} Provide cross-\allowbreak{}sentence context for terms and mechanisms. Only the final product cannot verify the use of a three-level outline, a specific teacher model, formula validation, or semantic deduplication, nor can these conventional assumptions be listed as proven innovations in the library. \\\addlinespace[2.5pt]
\surveyDatasetDate{Nemotron-\allowbreak{}Synth}{2024.12}{\cite{r34}}\label{sr:12-12-0} &
\surveycircled{1} S1-S2: High-recall extraction of Common Crawl text, first deduplication, then scored by multiple quality classifiers, divided into 20 buckets from 0 to 19. &
\surveycircled{1} Reducing premature loss of usable information during extraction of body text or single threshold filtering. \\
\surveyRowCarry{12-12-0}{tight-nemotronsynth-at-3}{Nemotron-\allowbreak{}Synth} &
\surveycircled{2} S2, S4: For partially low-scoring but usable texts, perform encyclopedic repairs. For the highest scoring bucket, augment with diversified QA, distillation, knowledge extraction, and knowledge lists. &
\surveycircled{2} Addressing low-scoring texts by resolving ``unreadability'' and high-scoring texts by resolving ``repeated use of the same expression''. Tasks for generating text differ based on text scores. \\
\surveyRowCarry{tight-nemotronsynth-at-3}{12-12-1}{Nemotron-\allowbreak{}Synth} &
\surveycircled{3} S4, S6: Tasks require retaining numbers and proper names, and set length constraints to separate~generated~filler~text. &
\surveycircled{3} Reducing the risk of losing key information during compression, avoiding the misinterpretation of uniform length thresholds as affecting short Q\&A or long analyses. \\
\surveyRowCarry{12-12-1}{12-12-2}{Nemotron-\allowbreak{}Synth} &
\surveycircled{4} S1, S8: Subsequent versions expand to higher-\allowbreak{}quality buckets and introduce question translation. &
\surveycircled{4} Expanding coverage of sources and languages. Subsequent expansions are not included in the initial size. \\\addlinespace[2.5pt]
\surveyDatasetDate{MGA (method entry)}{2025.02}{\cite{r131}}\label{sr:12-13-0} &
\surveycircled{1} S3: A small model proposes genres and audiences suited to each source document rather than drawing from a fixed list of roles and styles. &
\surveycircled{1} A document-specific choice reduces reliance on a manual template list and the chance of applying a template that does not suit the document. \\
\surveyRowCarry{12-13-0}{12-13-1}{MGA} &
\surveycircled{2} S4 to S5: Rewrite each source document for five genre and audience combinations. MGA generated 770B synthetic tokens from the 195B-token fineweb-edu-dedup subset of SmolLM-Corpus, or about 3.9 times the size of that subset. &
\surveycircled{2} The five new documents offer different ways to present the source. The 3.9-fold ratio counts rewritten tokens alone, not original and rewritten text together. That count measures neither new facts nor gains in model performance. \\\addlinespace[2.5pt]
\surveyDatasetDate{Nemotron-\allowbreak{}MIND}{2025.04}{\cite{r132}}\label{sr:12-14-0} &
\surveycircled{1} S1, S4: the initial version rewrites OpenWebMath documents into seven roles of dialogues, distinguishing explicit knowledge gaps, implicit gaps, and no significant gaps. \par \surveycircled{2} S4, S8: compares settings such as student explanations, peer collaboration or debate, or joint discussions between professors. &
\surveycircled{1} Web mathematics texts omit definitions, background, and intermediate steps.\par \surveycircled{2} Distinction between ``explanation by experts'' and ``peer collaboration in solving.'' \\
\surveyRowCarry{12-14-0}{12-14-1}{Nemotron-\allowbreak{}MIND} &
\surveycircled{3} S6: due to overly broad scoring by general models, rules are used to identify interrupted, repetitive, improperly formatted, and derivations not fully developed text.\par \surveycircled{4} S1, S5: Later iterations keep the same roles but change the sources of the mathematics and the models that generate the text. &
\surveycircled{3} Identification of conversational breakdowns that are difficult to distinguish by fluency scores. \par \surveycircled{4} Replication of dialogue design from new sources. \\\addlinespace[2.5pt]
\surveyDatasetDate{ReWire/recycling\_\allowbreak{}the\_\allowbreak{}web}{2025.06}{\cite{r577}}\label{sr:12-15-0} &
\surveycircled{1} S1-S2: Sample from DCLM-\allowbreak{}RefinedWeb, which has already undergone rule cleaning and global deduplication but has not yet been filtered by model quality. &
\surveycircled{1} For pages that initially received low scores due to poor layout or narrative quality, a second chance is provided by not simply reusing the discarded pages. \\
\surveyRowCarry{12-15-0}{12-15-1}{ReWire/recycling\_\allowbreak{}the\_\allowbreak{}web} &
\surveycircled{2} S4-S5: Treat the original text as a draft, first identify the purpose of writing and gaps, then retain valid details and fill in explanations. Require rewrites to be no shorter than the original. &
\surveycircled{2} Avoid summarizing fragmented manuscripts into shorter ones without thorough quality assurance. There is still a risk of factual discrepancies.\allowbreak{} \\
\surveyRowCarry{12-15-1}{12-15-2}{ReWire/recycling\_\allowbreak{}the\_\allowbreak{}web} &
\surveycircled{3} S6: Reorder rewrite results with a custom fastText classifier to retain the top 10\%. \surveycircled{4} S8: Mix high-scoring original texts with high-scoring rewrites and check for overlap in their source documents. &
\surveycircled{3} Filter out low-quality products from free expansion, but classification scores do not verify the facts.\par \surveycircled{4} Distinguish between newly sourced documents and reused high-quality pages: about 81.7\% of the source documents in the reselected rewrite dataset are not included in the original high-scoring set. \\\addlinespace[2.5pt]
\surveyDatasetDate{BeyondWeb (generation framework)}{2025.08}{\cite{r133}}\label{sr:12-16-0} &
\surveycircled{1} S1 to S2: Hold a 10B-token high-quality web pool fixed. Compare rewrites of those pages against rewrites of other pages sampled at random from RedPajama. &
\surveycircled{1} Rewriting the high-quality pages gave higher downstream accuracy in this comparison. ReWire instead asks whether rewriting can recover useful text from pages already rejected by a quality filter. \\
\surveyRowCarry{12-16-0}{12-16-1}{BeyondWeb} &
\surveycircled{2} S4: Change the task, style or organization of a page. A passage can become a multiple-choice question, a technical explanation can become a dialogue, and scattered instructions can be reordered into a procedure. &
\surveycircled{2} The three operations change different things: a question changes what the reader must answer, a dialogue changes the voice, and a procedure changes the order in which the information is presented. \\
\surveyRowCarry{12-16-1}{12-16-2}{BeyondWeb} &
\surveycircled{3} S5: Compare rewriters of different sizes and model families. The size ablation trains the same 1B downstream model on 10B rewritten tokens and 10B high-quality web tokens. \surveycircled{4} S8: For the long runs, each synthetic recipe contributes 40\% of training tokens, with 60\% from real web text. &
\surveycircled{3} With 1B, 3B and 8B Llama rewriters, downstream accuracy averaged 47.3\%, 48.8\% and 49.2\% across 14 tasks. At this budget of 20B tokens, moving from 3B to 8B added 0.4 percentage points.\par \surveycircled{4} At 1T training tokens, the 1B model scored 57.4\% with BeyondWeb and 52.5\% with QA WRAP. Because the two recipes change both seed data and prompts, the comparison cannot separate their effects. \\\addlinespace[2.5pt]
\surveyDatasetDate{QVAC Genesis I}{2025.10}{\cite{r578}}\label{sr:12-17-0} &
\surveycircled{1} S1-S4: The QVAC Genesis I pipeline selects seed passages from FineFineWeb by subject and difficulty. After quality screening, QwQ-32B generates four multiple-choice questions per segment, each with four options and a reference answer. &
\surveycircled{1} Turn consecutive web pages into learning units with reference answers. \\
\surveyRowCarry{12-17-0}{12-17-1}{QVAC Genesis I} &
\surveycircled{2} S5-S6: Qwen3-\allowbreak{}1.\allowbreak{}7B-\allowbreak{}Base uses natural language to answer questions and extracts the final options for comparison with the reference answers. Only incorrect questions are used for solution generation. &
\surveycircled{2} Let the difficulties exposed by the student model determine where the generation budget is allocated, rather than equally expanding every knowledge point. \\
\surveyRowCarry{12-17-1}{12-17-2}{QVAC Genesis I} &
\surveycircled{3} S4-S5: Pair incorrect solutions with reference answers and explain the correction in textbook passages, popular science articles, Q\&A or teacher-student dialogues. \surveycircled{4} S6-S8: Nine subdomains are controlled, and manual checks are performed for format validation, deduplication, and edge cases. &
\surveycircled{3} Show readers where the error occurs and why it is invalid, rather than only the correct letter. \surveycircled{4} Alleviate the sampling bias caused by different error rates across subjects and uncover ambiguities in automatic question generation. \\\addlinespace[2.5pt]
\surveyDatasetDate{SYNTH}{2025.11}{\cite{r134}}\label{sr:12-18-0} &
\surveycircled{1} S1: Core to about 50,000 important Wikipedia entries, supplemented with professional entries from Wikidata, and practical guides, and segmented semantically.\allowbreak{} \par  \surveycircled{2} S3-S4: Reverse-\allowbreak{}engineer questions from paragraphs, retrieving up to ten relevant fragments. Deliberately include questions with erroneous premises. &
\surveycircled{1} Replace indiscriminate web scraping with a limited, traceable knowledge source.\par \surveycircled{2} Tasks require both segment-\allowbreak{}level synthesis and correction of question assumptions, not always simply copying a segment. \\
\surveyRowCarry{12-18-0}{12-18-1}{SYNTH} &
\surveycircled{3} S5: Teachers can see the original text and answer, reconstructing the explanation from the question to the answer in reverse. Distinguish six categories of tasks: memory, retrieval, arithmetic, editing, constraint writing, and multi-turn dialogue. &
\surveycircled{3} Provide explicit intermediate explanations for small models. These are constructed texts, not observations of the actual solving process. \\
\surveyRowCarry{12-18-1}{12-18-2}{SYNTH} &
\surveycircled{4} S6, S8: Perform rule or symbolic checks for tasks that can be determined, eliminating forced derivations and false citations, and retaining seed addresses, constraints, and generation fields. &
\surveycircled{4} Evaluate calculations, citation accuracy and sample reliability as distinct issues.\allowbreak{} \\\addlinespace[2.5pt]
\surveyDatasetDate{BhashaKritika}{2025.11}{\cite{r135}} &
\surveycircled{1} S3-S5: use blind testing to select prompt languages, and decide for each of the ten Indian languages whether to generate directly or start with English generation and translate the result.\par \surveycircled{2} S1, S4: combine document rewriting, Cosmopedia translation, character generation, mathematical explanation, and topic retrieval paths. Translation branches translate each English document into one target language per document.\par \surveycircled{3} S3-S5: embed characters in local life scenarios. Find underrepresented indigenous themes through similarity searches. Explain mathematical texts by first introducing concepts and then explaining methods. \surveycircled{4} S6: sequentially check language identity, rule anomalies, fluency, content quality, and bias. Use language-\allowbreak{}specific KenLM, word embedding association tests, and anti-\allowbreak{}stereotype samples for targeted processing. &
\surveycircled{1} Unequal quality of the same generator across different languages. \par \surveycircled{2} Expand coverage with a fixed budget. \par \surveycircled{3} Addressing underrepresented local niche topics and mathematical principles in translations.\allowbreak{}\par \surveycircled{4} Addressing language mismatch, machine-\allowbreak{}translated jargon, content emptiness, and cultural stereotypes separately. \\\addlinespace[2.5pt]
\surveyDatasetDate{QVAC Genesis II}{2025.12}{\cite{r579}}\label{sr:12-20-0} &
\surveycircled{1} S5-S6: In addition to the first-\allowbreak{}generation error branches, options-\allowbreak{}level analysis is added, providing explanations for correct answers and individually explaining distractors. \par \surveycircled{2} S1, S8: Re-generated university physics literature into 19 subdomains. &
\surveycircled{1} Retain correctly answered questions and examine the misconception represented by each distractor. Choosing the correct option does not establish that every alternative is understood.\par \surveycircled{2} Direct additional generation to knowledge gaps in particular subjects. \\
\surveyRowCarry{12-20-0}{12-20-1}{QVAC Genesis II} &
\surveycircled{3} S8: In addition to accuracy, the effective response rate is recorded, which involves extracting the unique answer from the responses and comparing the two branches with mixed corpora. &
\surveycircled{3} Across ten new subjects, the option-level and failure analyses used 53.82 and 53.64 billion tokens, respectively. Their valid-answer rates were 98.44\% and 81.16\%. Validity is not accuracy. The combined condition uses roughly twice the data and is not an equal-budget comparison. \\\addlinespace[2.5pt]
\surveyDatasetDate{FinePhrase}{2026.02}{\cite{r136}}\label{sr:12-21-0} &
\surveycircled{1} S1-S2: Directly reuse the FineWeb-Edu sample-350BT subset. \par \surveycircled{2} S4: Rewrite the same-source documents into FAQs, mathematical/\allowbreak{}logical questions, tables, and step-by-step tutorials. &
\surveycircled{1} Lower the cost of constructing a classifier for each topic.\par \surveycircled{2} Present concept questions, quantity relations, entity attributes, and sequence operations separately to avoid mere word substitution without structural change. \\
\surveyRowCarry{12-21-0}{12-21-1}{FinePhrase} &
\surveycircled{3} S5: Reduce the cost of generation by using SmolLM2-\allowbreak{}1.\allowbreak{}7B-\allowbreak{}Instruct and Suffix-32. \par \surveycircled{4} S8: Select 90 variables and publish in four formats. &
\surveycircled{3} Ensure that large-scale structured rewriting does not rely solely on large models.\par \surveycircled{4} Distinguish the contributions of format, generator, and generator-\allowbreak{}pairing, and allow users to reconfigure various text types according to pretraining objectives. \\\addlinespace[2.5pt]
\surveyDatasetDate{QVAC Genesis III}{2026.09}{\cite{r580}}\label{sr:12-22-0} &
\surveycircled{1} S4, S6: Balance correct options and exclude non-\allowbreak{}compliant questions. Use CompassJudger-\allowbreak{}2-\allowbreak{}32B to extract answers only.\par \surveycircled{2} S5-S6: Invalid or incorrect answers are not analyzed for misinterpretation. Named causes are marked. &
\surveycircled{1} Control location prediction to avoid conflating answer extraction and correctness determination.\allowbreak{} \par \surveycircled{2} Recycle ambiguous response samples to clarify concept errors. \\
\surveyRowCarry{12-22-0}{12-22-1}{QVAC Genesis III} &
\surveycircled{3} S4-S5: Parse embedded complete question stems and options. \surveycircled{4} S7-S8: Report near duplicates and overlap with baselines. Compare against Qwen, Llama, SmolLM, and Gemma architectures.\allowbreak{} &
\surveycircled{3} Sample document analysis to identify and understand the specific errors and reasons for incorrect answers, reducing disconnection from the context.\par \surveycircled{4} Separating internal redundancy, evaluation leakage, and architectural applicability testing does not establish that all paraphrases have been excluded.\allowbreak{} \\
\surveyTableEndGuard
\end{longtable}\endgroup

\subsubsection{Conditioning attributes of synthetic outputs: topic system, audience, genre, and role}\label{sec:1.6.4}

Synthetic outputs cannot be described by a single genre label such as ``textbook'' or ``dialogue''. The same genre can target different audiences, cover different topics, and be voiced by different roles. The same generator also switches among several sets of conditioning attributes. By the conditions explicitly controlled during generation, synthetic results can be organized into four categories (Table 13): the topic system determines what knowledge is generated, audience and difficulty determine whom it addresses, genre and presentation form determine how samples are organized, and role and narrative perspective determine who speaks. The four can be set separately or combined as generation conditions: MGA \cite{r131} binds a ``genre-audience'' pair as its condition. Cosmopedia v2 \cite{r127} keeps the main generator fixed while adjusting the sampling ratios of topics and audiences. Nemotron-MIND \cite{r132} varies both sources and roles.

A generator can vary one attribute without changing the others, or condition a rewrite on a combination such as genre and audience.

\begingroup\surveyTableType
\setlength{\SurveyColSpace}{\dimexpr\linewidth-4\tabcolsep\relax}
\renewcommand{\arraystretch}{1.13}
\begin{longtable}{@{}>{\RaggedRight\arraybackslash}p{0.2\SurveyColSpace}>{\RaggedRight\arraybackslash}p{0.45\SurveyColSpace}>{\RaggedRight\arraybackslash}p{0.35\SurveyColSpace}@{}}
\surveyTableTitle{Table 13}{Conditioning attributes of synthetic corpora}\\[3pt]
\toprule
\rowcolor{surveytablehead}
\textbf{Conditioning attribute} &
\textbf{Typical values or organization} &
\textbf{How datasets use the attribute} \\
\midrule\endfirsthead
\surveyTableContinuation{Table 13}{Conditioning attributes of synthetic corpora}\\[2pt]
\toprule
\rowcolor{surveytablehead}
\textbf{Conditioning attribute} &
\textbf{Typical values or organization} &
\textbf{How datasets use the attribute} \\
\midrule\endhead
\midrule\endfoot
\bottomrule\endlastfoot
\textbf{Topic system} &
Determines what knowledge is generated and which disciplines and conceptual levels are covered. Values may be a topic tree (coarse-\allowbreak{}to-\allowbreak{}fine hierarchical topics), a discipline taxonomy (e.g., MMLU subject subsets), BISAC book categories, or entities and relations from a knowledge graph such as Wikidata. &
Open-Phi \cite{r122} removes duplicate titles by discipline branching and then parses the outline section by section. Cosmopedia v2 \cite{r127} expands more than 34,000 topics with BISAC. The korean-\allowbreak{}textbooks \cite{r124} draws topics from encyclopedic QA, MMLU subject subsets, and others. SYNTH \cite{r134} centres on key Wikipedia entries and adds specialist entries via Wikidata. The Genesis series \cite{r578}\cite{r579} controls quotas over nine to nineteen subfields. \\\addlinespace[3pt]
\textbf{Audience and difficulty} &
Determines language difficulty, assumed prior knowledge, and depth of explanation. Levels include toddlers, primary and middle school, university, and professional (expert), and can be refined by the learning stage within the relevant field of study. &
Cosmopedia\allowbreak{}-\allowbreak{}Chinese \cite{r129} sets separate audiences for toddler stories, middle-\allowbreak{}school textbooks, and university textbooks. Cosmopedia v2 \cite{r127} allocates 40\%/30\%/30\% to middle-\allowbreak{}school, university, and mixed audiences. MGA \cite{r131} extracts a ``genre-\allowbreak{}audience'' pair adaptively from each source text. Genesis II \cite{r579} regenerates content in weaker subject areas, including university physics. \\\addlinespace[3pt]
\textbf{Genre and presentation form} &
Determines how samples are organized and supervised. Common values include textbook or teaching material, story, dialogue, question answering (QA/FAQ), tutorial, and table, as well as multiple-\allowbreak{}choice items, debates, entry lists, and error explanations.\allowbreak{} &
WRAP \cite{r126} designs four styles: popular, encyclopedic, concise professional, and QA. TinyStories \cite{r120} generates stories from a controlled vocabulary. Nemotron-\allowbreak{}Synth \cite{r34} augments text through QA, distillation, knowledge extraction, and knowledge lists. FinePhrase \cite{r136} rewrites sources into FAQs, math and logic problems, tables, and step-by-step tutorials. Genesis I \cite{r578} generates textbooks, popular-\allowbreak{}science articles, QA, or teacher-\allowbreak{}student dialogues in addition to questions with four options. \\\addlinespace[3pt]
\textbf{Role and narrative perspective} &
Determines who asks, explains, or rebuts, and the resulting tone, epistemic stance, and dialogue structure. Options include large persona pools in the style of Persona Hub, expert identities such as virtual scholars, or relational settings such as teacher-\allowbreak{}student, peers, and participants on opposing sides of a debate. &
Nemotron-MIND \cite{r132} rewrites mathematical documents in seven dialogue formats, including teacher-student explanations, peer collaboration or debate, and discussions between two professors. The Phi family \cite{r121} presents the same material through QA, debate or step-by-step analysis. The korean-textbooks corpus \cite{r124} stages a debate between Phi and Epsilon. BhashaKritika \cite{r135} places the speakers in familiar local settings. \\
\surveyTableEndGuard
\end{longtable}\endgroup

Topic, audience, genre, and narrative role make different properties of a synthetic corpus testable. A topic hierarchy exposes gaps in coverage. An audience specification constrains assumed prior knowledge, while genre and role influence whether the text explains, asks a follow-up question, or presents a counterargument. Reports that describe these choices make it possible to distinguish gains in factual coverage from changes in expression or reasoning practice.

\subsection*{Chapter Summary}\phantomsection\addcontentsline{toc}{subsection}{Chapter Summary}

A useful text corpus retains the evidence its training objective requires. General web pipelines trade repetition against coverage. Specialist documents and books require extraction that preserves formulas, layout, and reading order. Code often requires the repository rather than the file as the unit of analysis. Synthetic text can expose steps or underrepresented facts, but newly generated tokens are not independent evidence by default. The relevant comparison is what each operation removes, retains, or reweights, and how that change is tested.

%% file: sections/text-midtraining.tex
\section{Text Mid-training}\label{sec:2}

Text mid-training changes the mixture to make particular dependencies more frequent. Parallel data connect expressions across languages. Long-context examples link targets to evidence beyond the local window. Trajectories place an action after the observation on which it depends. The underlying sources may overlap with pretraining data. What changes is how samples are selected, assembled, and scored.

\subsection{Aligned Data}\label{sec:2.1}

Multilingual alignment can hold at the level of a sentence, paragraph, document, or record. Web pages on the same topic need not be translations. Curated parallel corpora preserve an existing correspondence, whereas machine translation produces a new rendering of a source. A translation used alone supplies target-language text. Pairing it with the source makes cross-language correspondence observable. Whole documents also retain discourse order, terminology, and references across sentences. Sentence pairs offer more precise local alignment but cannot supply context that has been discarded. Document-linked paragraphs occupy an intermediate position. Several translations of one source do not constitute independent knowledge, and structural alignment alone does not establish translation fidelity.

\subsubsection{Parallel evolution of discovery-based and generation-based alignment}\label{sec:2.1.1}

Figure 21 groups resources by period and construction route.

\begin{figure}[!htb]
\centering
\surveypicture{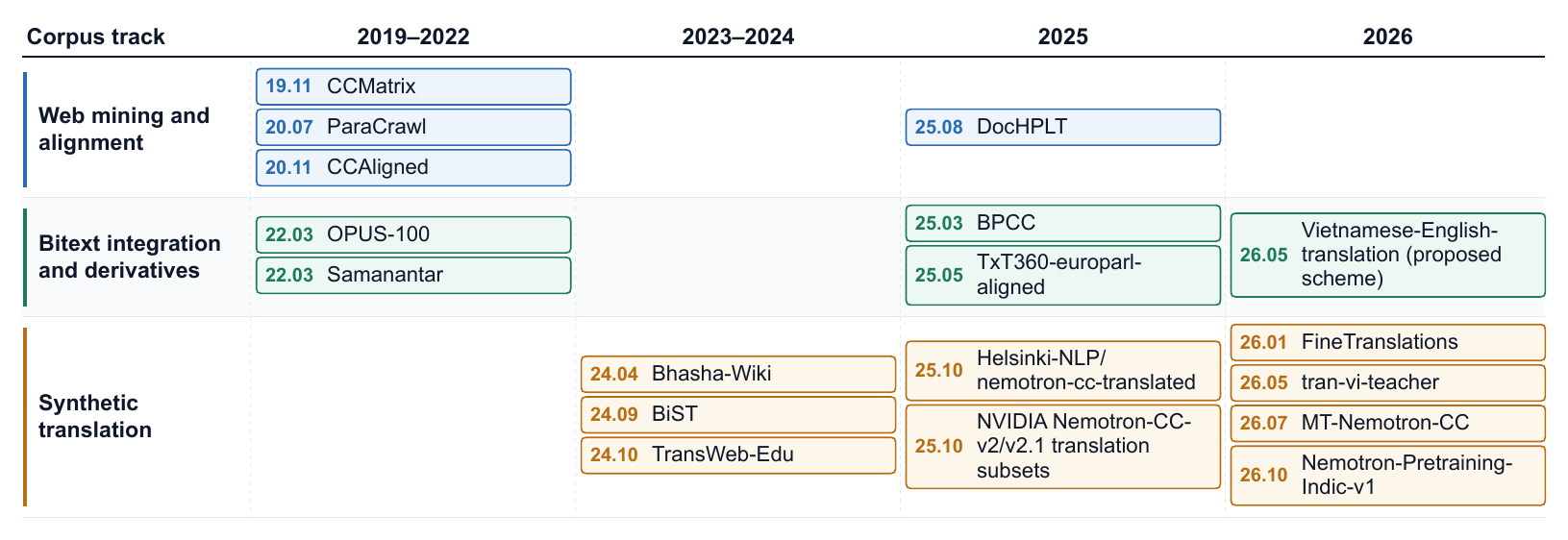}
\surveyfigcaption{Figure 21}{Timeline of alignment and translation data (2019 to 2026), arranged by entry month.}
\end{figure}

The date next to each resource identifies its entry, not a dependency. Months are used for positioning, not uniformly interpreted as the first public release or paper publication date. For example, OPUS-100 \cite{r140}'s document title is 2022.03, with the text noting it was first proposed in a 2020 paper, and the chart retains this distinction. The 2025.10 entry involves two different release entities, so they are marked separately. The May 2026 entry describes a proposed Vietnamese-English construction method.

On the timeline, two parallel development paths are visible, rather than one replacing the other sequentially. The first path involves \textbf{discovering existing correspondences} from web pages: CCMatrix \cite{r137} searches for translations in a global monolingual sentence pool, CCAligned \cite{r139} locates documents using URL clues, and DocHPLT \cite{r147} retains full-page context with sentence-level annotations. The second path involves \textbf{generating correspondences directly} from selected original texts: Bhasha-Wiki \cite{r142} translates English Wikipedia into six Indian languages, TransWeb-Edu \cite{r144} translates the same educational webpages into nine languages, and FineTranslations \cite{r149} reverses the process by translating multilingual webpages into English. The differences between the two are not just in scale: the former deals with ``whether candidate texts are mutually translated,'' while the latter deals with ``whether generated texts faithfully retain the original.''

Figure 22 distinguishes the transfer of a corpus from the reuse of a model or processing pipeline. An arrow runs from a resource to the project that uses it. Dashed purple arrows indicate model or pipeline reuse. Dotted amber arrows mark proposed sources, not verified transfers. The figure shows the principal inputs, not every dependency.

\FloatBarrier

CCMatrix \cite{r137}, ParaCrawl \cite{r138}, and CCAligned \cite{r139} mine Common Crawl independently of any demonstrated reuse among the three.

\begin{figure}[htb]
\centering
\surveypicture{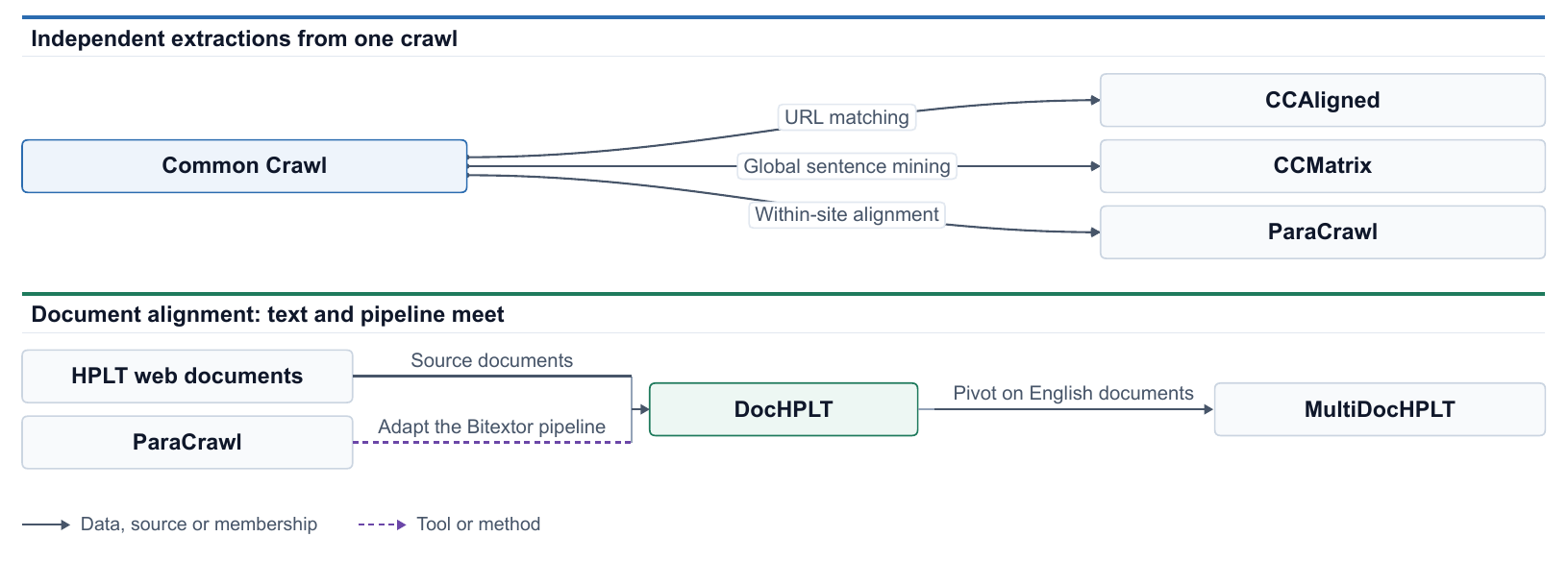}
\surveypanelcaption{Figure 22 (a)}{Alignment corpora: mining Common Crawl sentence pairs and aligning HPLT documents.}
\end{figure}

DocHPLT \cite{r147} takes its text from HPLT \cite{r20} and adapts the ParaCrawl extraction pipeline to retain whole documents (Figure 22(a)).

\FloatBarrier

Samanantar \cite{r141} and OPUS-100 \cite{r140} both draw on OPUS \cite{r89}, but the documented transfer of sentence pairs is from Samanantar to BPCC-Mined \cite{r145}. Bhasha-Wiki \cite{r142} uses the IndicTrans2 translation model, not the BPCC sentence pairs as its encyclopedia source (Figure 22(b)).

\begin{figure}[htb]
\centering
\surveypicture{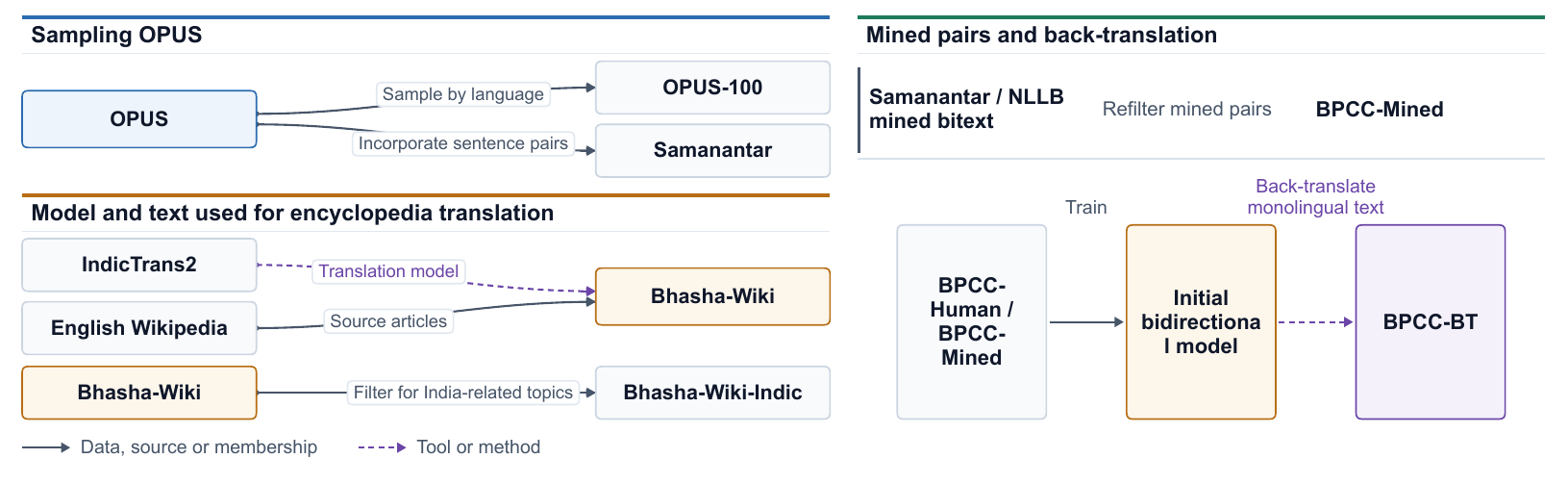}
\surveypanelcaption{Figure 22 (b)}{Parallel corpora and Indian-language resources: OPUS, BPCC, and Bhasha-Wiki.}
\end{figure}

\FloatBarrier

Figure 22(c) distinguishes new translations from records that were already parallel.

\begin{figure}[!htb]
\centering
\surveypicture{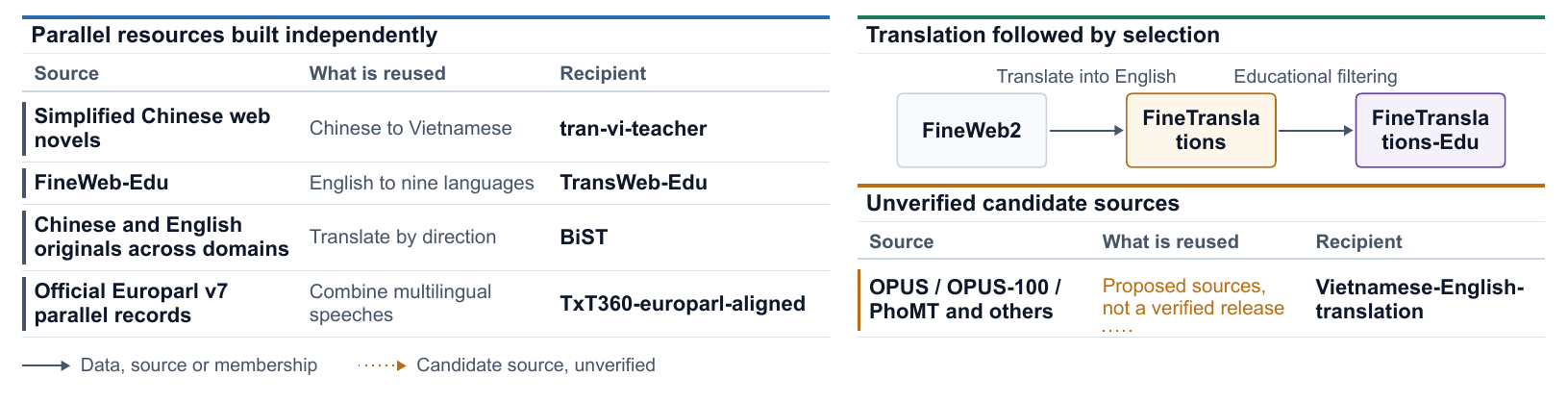}
\surveypanelcaption{Figure 22 (c)}{Educational web pages, parliamentary records, and domain texts.}
\end{figure}

TransWeb-Edu translates English web text, FineTranslations translates into English from other languages, and the Europarl resource groups multilingual records of the same speech.

\FloatBarrier

The neural machine translation branch of MT-Nemotron-CC \cite{r152} is also published as Helsinki-NLP/nemotron-cc-translated \cite{r148}. Adding the two releases would count that branch twice. NVIDIA's Nemotron-CC-v2/v2.1 translations \cite{r45} are distinct from Helsinki-NLP's translations from English into other languages \cite{r148} (Figure 22(d)).

\begin{figure}[htb]
\centering
\surveypicture{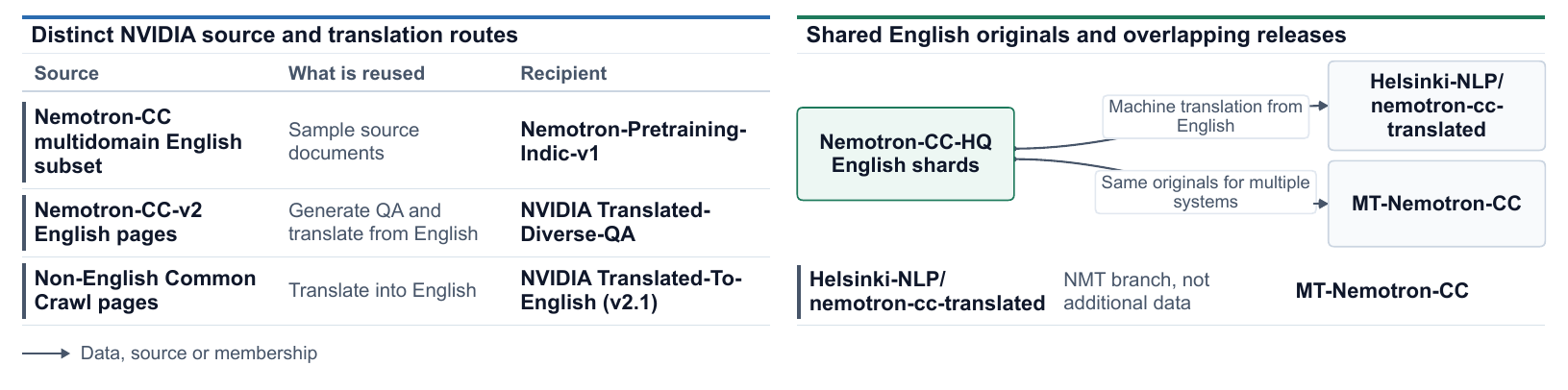}
\surveypanelcaption{Figure 22 (d)}{The Nemotron series: shared sources and branch attribution.}
\end{figure}

\FloatBarrier

\subsubsection{From source preparation to pair verification in alignment data}\label{sec:2.1.2}

\textbf{Choose the source and the unit of alignment.} Mining a web crawl requires extracting the main text, identifying its language, and checking for duplicates across snapshots.

\begin{figure}[!htb]
\centering
\surveypicture{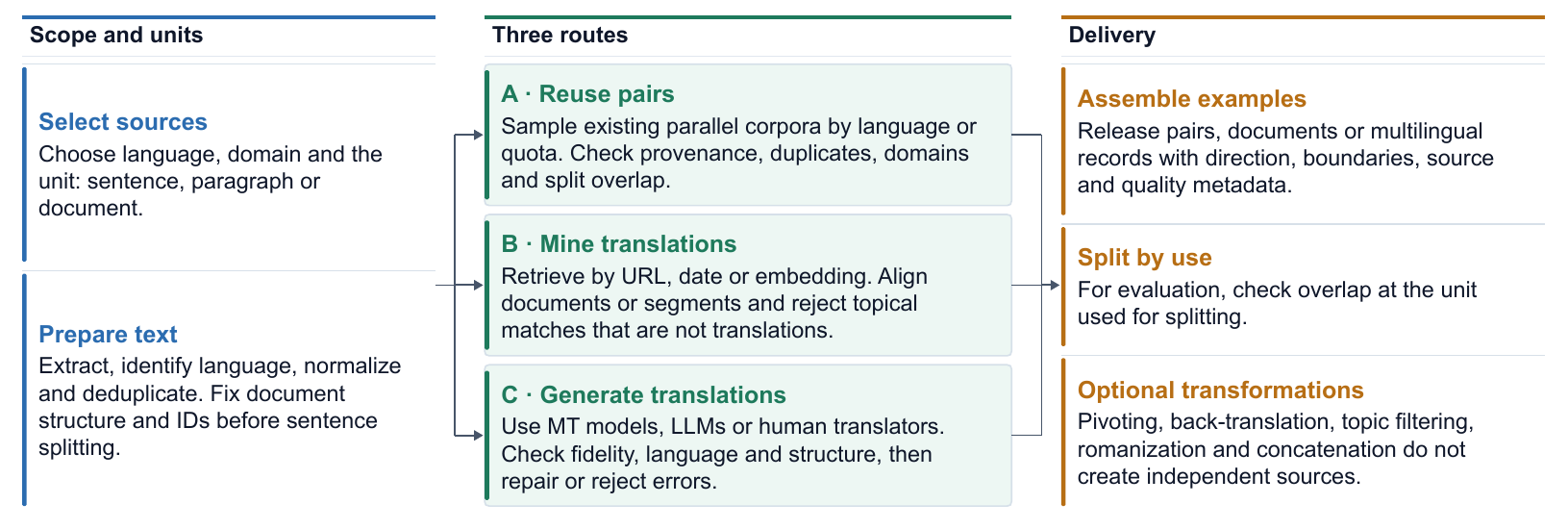}
\surveyfigcaption{Figure 23}{General processing pipeline for alignment data.}
\end{figure}

An existing parallel corpus already supplies candidate pairs.

For synthetic translation, screening source texts before translation avoids spending the translation budget on material that would later be discarded. Sentence mining can begin with sentence segmentation. Document translation needs stable document and paragraph identifiers before segmentation so that speakers and pronoun antecedents can be recovered after translation (Figure 23).

\textbf{Verify the type of alignment claimed.} In a parallel corpus, stratified checks can reveal duplicates and segmentation errors. On the open web, a shared topic is not sufficient evidence of translation. URLs, dates, document boundaries, or vector retrieval narrow the candidate pool before bidirectional matching, dynamic programming, or semantic scoring. A synthetic translation comes with a known source, but it can still add or omit content, use the wrong language, or damage the document structure. BPCC \cite{r145} uses professional translators for some local conversational material. At larger scales, translation models supply candidates for filtering, retranslation, or correction. A format check cannot establish fidelity to the source.

\textbf{Preserve document boundaries when the training objective requires them.} Releasing translations as ordered documents supports target-language pretraining and cross-lingual in-context learning. Sentence and paragraph views serve other purposes, including local alignment, translation training, and evaluation. Leakage checks must match the unit: OPUS-100 \cite{r140} checks for shared monolingual content across language pairs, while DocHPLT \cite{r147} also compares English source documents. Pivoting through English, back-translation, topic filtering, romanization, and multilingual concatenation can change the available pairs, scripts, or context lengths. None adds independent source text.

\subsubsection{Parallel-corpus integration, sentence mining, and synthetic translation compared}\label{sec:2.1.3}

{\emergencystretch=1.5em Table 14 distinguishes sentence alignment from document alignment. CCMatrix and Samanantar release sentence pairs. CCAligned, Bhasha-Wiki and TransWeb-Edu retain or reconstruct article boundaries, and DocHPLT links sentences and paragraphs back to their documents. Helsinki-NLP/nemotron-cc-translated and MT-Nemotron-CC preserve paragraph order and document boundaries when translating English into several languages. TxT360-europarl-aligned instead concatenates multilingual segments into contexts averaging about 63,000 words. Nemotron-Pretraining-Indic-v1 keeps entire documents shorter than 4,096 tokens. Sentence pairs directly test cross-lingual retrieval and lexical or syntactic correspondence. Document translations also retain discourse structure and long-range dependencies. A sentence-pair count alone does not identify the translation direction or establish that either relationship survived.\par}

\begingroup\surveyTableType
\setlength{\SurveyColSpace}{\dimexpr\linewidth-4\tabcolsep\relax}
\renewcommand{\arraystretch}{1.13}
\begin{longtable}{@{}>{\RaggedRight\arraybackslash}p{0.2\SurveyColSpace}>{\RaggedRight\arraybackslash}p{0.45\SurveyColSpace}>{\RaggedRight\arraybackslash}p{0.35\SurveyColSpace}@{}}
\surveyTableTitle{Table 14}{Differentiated construction of alignment and translation data}\\[3pt]
\toprule
\rowcolor{surveytablehead}
\textbf{Dataset / date} &
\textbf{Dataset-\allowbreak{}specific design} &
\textbf{Problems addressed} \\
\midrule\endfirsthead
\surveyTableContinuation{Table 14}{Differentiated construction of alignment and translation data}\\[2pt]
\toprule
\rowcolor{surveytablehead}
\textbf{Dataset / date} &
\textbf{Dataset-\allowbreak{}specific design} &
\textbf{Problems addressed} \\
\midrule\endhead
\midrule\endfoot
\bottomrule\endlastfoot
\surveyDatasetDate{CCMatrix}{2019.11}{\cite{r137}}\label{sr:14-1-0} &
\surveycircled{1} Without pre-\allowbreak{}assigning web pages: by sentence and phrase-level disambiguation, LASER maps each language to a common vector space. &
\surveycircled{1} Recover equivalent translations regardless of URLs or document structures. \\
\surveyRowCarry{14-1-0}{14-1-1}{CCMatrix} &
\surveycircled{2} Scoring candidate sentence pairs based on the ratio of cosine similarity to the average similarity of their neighboring sentences, and combining bidirectional retrieval with threshold selection. &
\surveycircled{2} Minimize the influence of navigation terms, idioms, and other seemingly similar phrases on many candidates. \\
\surveyRowCarry{14-1-1}{14-1-2}{CCMatrix} &
\surveycircled{3} Independently building FAISS inverted and dot-product quantization indexes for each language, allowing direct queries for non-English queries. &
\surveycircled{3} Global retrieval avoids an English pivot while limiting memory use and compute. \\\addlinespace[3pt]
\surveyDatasetDate{ParaCrawl}{2020.07}{\cite{r138}}\label{sr:14-2-0} &
\surveycircled{1} Crawl multilingual sites beyond the pages available in public snapshots. &
\surveycircled{1} Supplementing the coverage of bilingual pages by a general web crawler. \\
\surveyRowCarry{14-2-0}{14-2-1}{ParaCrawl} &
\surveycircled{2} Initially match documents using URL or machine-\allowbreak{}translated TF-IDF similarity, then align at the sentence level. Different versions are evolved using Hunalign, Bleualign to Vecalign. &
\surveycircled{2} Align translations despite irregular URLs and mismatched sentence boundaries, without comparing all sentence pairs. \\
\surveyRowCarry{14-2-1}{14-2-2}{ParaCrawl} &
\surveycircled{3} Combine hard rules, Bicleaner scores and repeated n-gram penalties. Some releases also anonymize personal information and filter harmful content. &
\surveycircled{3} Handling obvious format errors, semantic mismatches, excessive template repetition, and publishing risks separately. \\\addlinespace[3pt]
\surveyDatasetDate{CCAligned}{2020.11}{\cite{r139}}\label{sr:14-3-0} &
\surveycircled{1} Cross-\allowbreak{}snapshot normalization of URLs, prioritizing the preservation of the longest text for the same address. &
\surveycircled{1} Reduce duplicate versions on the same page and truncate the main text. \\
\surveyRowCarry{14-3-0}{14-3-1}{CCAligned} &
\surveycircled{2} Remove language markers from the domain, path, or query parameters. Only include documents if the remaining URL matches and the language markers align with the language identification results.\par \surveycircled{3} Connect non-English documents via shared English URLs, extending sentence-\allowbreak{}level mining as an extension rather than a necessary step in a full document corpus. &
\surveycircled{2} URL matching is cheaper than comparing all document embeddings but excludes sites without language-specific URL patterns. \par \surveycircled{3} Expand non-English document relationships without misidentifying shared English pages as fully translated. \\\addlinespace[3pt]
\surveyDatasetDate{OPUS-100}{2022.03}{\cite{r140}}\label{sr:14-4-0} &
\surveycircled{1} Selecting English and 99 other languages based on availability from OPUS, merging domains without manual domain balancing. &
\surveycircled{1} Establish a unified multi-\allowbreak{}lingual comparison scope while preserving the domain distribution of the sources. \\
\surveyRowCarry{14-4-0}{14-4-1}{OPUS-100} &
\surveycircled{2} Randomly sampling up to 100,000 sentence pairs for each language pair, with each set having up to 2,000 pairs for development and testing. &
\surveycircled{2} Limit the size of high-\allowbreak{}resource languages without over-\allowbreak{}advancing their numerical advantages in training. Quotas are not equal for all languages. \\
\surveyRowCarry{14-4-1}{14-4-2}{OPUS-100} &
\surveycircled{3} Separate training and development sentences across all language pairs. &
\surveycircled{3} Check for the same English sentence across target languages. Bilingual deduplication alone can miss this overlap. \\\addlinespace[3pt]
\surveyDatasetDate{Samanantar}{2022.03}{\cite{r141}}\label{sr:14-5-0} &
\surveycircled{1} Merge OPUS and publicly available Indian corpora, discarding duplicates. For new sources, candidates are limited by news month, synchronized subtitles from videos, and scanned documents with URLs. Scanned documents are also merged into contiguous paragraphs by Optical Character Recognition (OCR). &
\surveycircled{1} Subtitles, contemporaneous news and scanned government documents can contribute parallel text without requiring the same retrieval method for all three. \\
\surveyRowCarry{14-5-0}{14-5-1}{Samanantar} &
\surveycircled{2} For IndicCorp pools without document correspondence, first use FAISS to quantitatively recall, followed by full-\allowbreak{}precision LaBSE for re-\allowbreak{}computation. Constrained channels use LAS > 0.75, unconstrained searches use LAS > 0.80. &
\surveycircled{2} A larger search pool produces more plausible but incorrect matches. Adjust the acceptance threshold as recall expands. \\
\surveyRowCarry{14-5-1}{14-5-2}{Samanantar} &
\surveycircled{3} Derive Indian language pairs from the same English sentence. If both sides have multiple variants, only one combination is randomly retained, and samples are stratified by native speaker to verify the quality. &
\surveycircled{3} Supplementing direct sentence pairs between Indian languages to avoid excessive duplication within a hub and providing independent validation for threshold adjustments through manual review. \\\addlinespace[3pt]
\surveyDatasetDate{Bhasha-Wiki}{2024.04}{\cite{r142}}\label{sr:14-6-0} &
\surveycircled{1} After segmenting the text into sentences by removing navigational, bibliographical, and other non-content information from a single English snapshot, adapt it for very long sentences. Then, translate it into six Indian languages using IndicTrans2. &
\surveycircled{1} Retain more encyclopedia text while avoiding non-content translation and truncated long sentences. \\
\surveyRowCarry{14-6-0}{14-6-1}{Bhasha-Wiki} &
\surveycircled{2} Reconstruct the article in the original sentence order and paragraph structure, retaining the original entry IDs, URLs, and length statistics. &
\surveycircled{2} Preserve context at the entry and paragraph level, supporting multi-\allowbreak{}lingual backtracking and length filtering. \\
\surveyRowCarry{14-6-1}{14-6-2}{Bhasha-Wiki} &
\surveycircled{3} For Bhasha-\allowbreak{}Wiki-\allowbreak{}Indic, first recall candidates using Indian-\allowbreak{}related keywords, then refine them with a few-shot topic classifier. &
\surveycircled{3} Increase the proportion of local topics within subsets. Only content from the English source can be selected, and content missing from the source cannot be created. \\\addlinespace[3pt]
\surveyDatasetDate{BiST}{2024.09}{\cite{r143}}\label{sr:14-7-0} &
\surveycircled{1} Setting up separate English-\allowbreak{}to-\allowbreak{}Chinese and Chinese-\allowbreak{}to-\allowbreak{}English directions. Each direction samples from real source languages, selects domains, and retains paragraphs, using prefix and MinHash for disambiguation.\allowbreak{} &
\surveycircled{1} Avoid reverting synthesized translations to ``natural original'' by reversing the sentence structure. Reduce template repetition and eliminate issues with single-\allowbreak{}sentence samples lacking context for pronouns. \\
\surveyRowCarry{14-7-0}{14-7-1}{BiST} &
\surveycircled{2} Assign source texts to different translation models and record the model and output length per example.\par \surveycircled{3} Upon failure, distinguishing the cause: source texts that are not suitable for translation are directly discarded. Normal source texts that are missed, repeated, or rejected by the model are retried by a different model a limited number of times. &
\surveycircled{2} Minimize the dominance of a single generation style by allowing cross-\allowbreak{}reviews of generation sources. \surveycircled{3} Discard unusable sources early. Retry valid texts when a single translation attempt fails. \\\addlinespace[3pt]
\surveyDatasetDate{TransWeb-Edu}{2024.10}{\cite{r144}}\label{sr:14-8-0} &
\surveycircled{1} Sample the English source from the 100-billion-token FineWeb-Edu subset. &
\surveycircled{1} Allocating limited translation budgets to educational texts, supplementing sources such as textbooks and popular science for the target language. \\
\surveyRowCarry{14-8-0}{14-8-1}{TransWeb-Edu} &
\surveycircled{2} Keep the order of sentences, paragraphs, and line breaks. Translate individual sentences with NLLB-200-1.3B using greedy decoding in batches of 4,096. &
\surveycircled{2} Increasing translation throughput under model length constraints. \\
\surveyRowCarry{14-8-1}{14-8-2}{TransWeb-Edu} &
\surveycircled{3} Reassemble documents separately for each of the nine target languages. &
\surveycircled{3} Preserving paragraph boundaries and sentence order does not mean the translation model used cross-sentence context. \\\addlinespace[3pt]
\surveyDatasetDate{BPCC}{2025.03}{\cite{r145}}\label{sr:14-9-0} &
\surveycircled{1} BPCC-Human juxtaposes professional translators' encyclopedic sentences with local colloquial dialogues and integrates existing human-\allowbreak{}annotated corpora. &
\surveycircled{1} Simultaneously address the translation gap for rare languages and the lexical mismatch between written encyclopedic language and spoken language. \\
\surveyRowCarry{14-9-0}{14-9-1}{BPCC} &
\surveycircled{2} BPCC-Mined adds new mined pairs and refilters Samanantar and NLLB using multilingual embeddings, margin scores and LaBSE thresholds.\par \surveycircled{3} Deduplicate across subsets. Exclude a pair if either side overlaps the external test set. &
\surveycircled{2} Prevent misalignment due to copying old corpora during expansion and false matches due to frequent sentences. \par \surveycircled{3} Different translations of one source sentence must not span training and evaluation sets. \\
\surveyRowCarry{14-9-1}{14-9-2}{BPCC} &
\surveycircled{4} Train a preliminary bidirectional model using human and mined data to back-\allowbreak{}translate single-\allowbreak{}column BPCC-BT into single-\allowbreak{}column format. &
\surveycircled{4} Add translated monolingual material to natural bitext and label its synthetic origin. \\\addlinespace[3pt]
\surveyDatasetDate{TxT360-\allowbreak{}europarl-\allowbreak{}aligned}{2025.05}{\cite{r146}} &
\surveycircled{1} Starting from the multilingual fragments of the Europarl v7 parallel parliamentary records and official translations, with English anchor sentences, the existing multi-\allowbreak{}lingual segments are directly concatenated without generating new translations.\allowbreak{}\par \surveycircled{2} Each sample is randomly shuffled and reordered, with language blocks separated by language names, and the permutations and source file numbers are recorded.\par \surveycircled{3} The exact and approximate duplicate removal is integrated into TxT360. &
\surveycircled{1} Link related speeches into longer contexts. The reported mean is 63,000 words, not tokens. \par \surveycircled{2} Avoided a language consistently appearing at the beginning or end while preserving recognizable language boundaries. \par \surveycircled{3} Reduce duplication between selected sources and material already used for pretraining. \\\addlinespace[3pt]
\surveyDatasetDate{DocHPLT}{2025.08}{\cite{r147}}\label{sr:14-11-0} &
\surveycircled{1} Modify Bitextor to solidify document-\allowbreak{}paragraph-\allowbreak{}sentence structure, retaining unmatched sentences and recording mappings with cesAlign. \par \surveycircled{2} Remove disruptive MinHash and URL deduplication, merging across languages. &
\surveycircled{1} Avoiding the gaps in paragraphs, fragmented references, and version cross-links caused by first extracting isolated sentences and then piecing the document. \par \surveycircled{2} Retain revision and publication context without storing redundant copies of each page. \\
\surveyRowCarry{14-11-0}{14-11-1}{DocHPLT} &
\surveycircled{3} Provide alignment density, combining quality and contextual scores to derive MultiDocHP\allowbreak{}LT.\allowbreak{} &
\surveycircled{3} Alignment density separates full translations from occasional sentence matches. Users can select by quality or pivot to non-English pairs. An experimental threshold does not define the full release. \\\addlinespace[3pt]
\surveyDatasetDate{Helsinki-\allowbreak{}NLP/\allowbreak{}nemotron-\allowbreak{}cc-\allowbreak{}translated}{2025.10}{\cite{r148}} &
\surveycircled{1} Selected the Nemotron-\allowbreak{}CC-\allowbreak{}HQ English split for batch translation into 36 target languages using OPUS-MT and HPLT-MT models based on Marian-NMT. Version v1.0 covers all languages.\par \surveycircled{2} Preserve document and paragraph boundaries across languages. OPUS supplies the sentence alignments. &
\surveycircled{1} Source filtering limits the replication of low-quality material across languages, while lower inference costs extend coverage to low-resource languages.\par \surveycircled{2} Support document pretraining and sentence alignment without reconstructing documents from isolated translations. \\\addlinespace[3pt]
\surveyDatasetDate{NVIDIA Nemotron-\allowbreak{}CC-\allowbreak{}v2/\allowbreak{}v2.\allowbreak{}1 translation subset}{2025.10}{\cite{r45}}\label{sr:fill-14-13-0} &
\surveycircled{1} Translate QA into 15 languages after generating several pairs per English page. &
\surveycircled{1} Vary questions about one source rather than repeating its paragraphs verbatim. \\
\surveyRowCarry{fill-14-13-0}{fill-14-13-1}{NVIDIA Nemotron-\allowbreak{}CC-\allowbreak{}v2/\allowbreak{}v2.\allowbreak{}1 translation subset} &
\surveycircled{2} The multi-\allowbreak{}lingual-\allowbreak{}to-\allowbreak{}English path first cleans non-English webpages, and then translates into English, reusing the English integrated quality classifier to bucket the selected translations, and then prompts multiple rewrite suggestions for the selected translations.\allowbreak{} &
\surveycircled{2} Translated non-English web content into English and utilized mature English quality tools to rewrite. The goal was to reduce the translation style. \\
\surveyRowCarry{fill-14-13-1}{fill-14-13-2}{NVIDIA Nemotron-\allowbreak{}CC-\allowbreak{}v2/\allowbreak{}v2.\allowbreak{}1 translation subset} &
\surveycircled{3} The NeMo translation workflow is described as FAITH validating fidelity, completeness, and fluency. &
\surveycircled{3} Check omissions, altered numbers and broken formatting. The report does not establish that every historical version used the same threshold. \\\addlinespace[3pt]
\surveyDatasetDate{FineTranslations}{2026.01}{\cite{r149}}\label{sr:14-14-0} &
\surveycircled{1} Select FineWeb2 languages in which Bible and Wikipedia documents together account for less than half the corpus. Process up to 50 billion source tokens per language, not 50 billion across all languages. &
\surveycircled{1} Limit the influence of dominant genres and high-resource languages. \\
\surveyRowCarry{14-14-0}{14-14-1}{FineTranslations} &
\surveycircled{2} Translate into English with Gemma 3 27B, flag unusable text, and limit input chunks to 512 tokens. &
\surveycircled{2} Reducing invalid inferences, repetitive long-\allowbreak{}document generation, and loss of coherence in block translations.\allowbreak{} \\
\surveyRowCarry{14-14-1}{14-14-2}{FineTranslations} &
\surveycircled{3} On a formatting failure, retain the aligned prefix and mark the early stop.\par \surveycircled{4} Score educational quality with ModernBERT and select the top tenth for FineTranslations-Edu. &
\surveycircled{3} Keep an aligned prefix after a late error, but do not label the truncated output as a complete translation. \surveycircled{4} Correcting the distribution mismatch in the native English webpage classifier when transferring to translate to a target English. \\\addlinespace[3pt]
\surveyDatasetDate{Vietnamese\allowbreak{}-\allowbreak{}English-\allowbreak{}translation (General Item Entry)}{2026.05}{\cite{r150}} &
Possible processing steps:\par \surveycircled{1} Normalize Vietnamese to NFC. Convert VNI or TCVN3 input to UTF-8 where necessary.\par \surveycircled{2} For bilingual webpages, first translate the document and then the sentence, using semantic scores alongside length and language rules.\par \surveycircled{3} Divide the collections by source articles.\par The listed OPUS, PhoMT, bilingual websites, and back-\allowbreak{}translation are optional sources, but no actual adoption records are provided for any specific publication. &
\surveycircled{1} To avoid different sequences being treated as distinct due to different character combinations for tone-bearing words.\par \surveycircled{2} Account for translations that reorder text within the same web page.\par \surveycircled{3} Keep similar fragments of one article within a split. The source describes adaptations of a translation workflow, not a new method, corpus size or measured gain. \\\addlinespace[3pt]
\surveyDatasetDate{tran-\allowbreak{}vi-\allowbreak{}teacher}{2026.05}{\cite{r151}}\label{sr:14-16-0} &
\surveycircled{1} The Chinese web novels are divided into paragraph blocks by different levels of Gemini teachers, and the Vietnamese within the tags are extracted. &
\surveycircled{1} Retain continuous dialogue and narrative instead of splitting at every sentence. \\
\surveyRowCarry{14-16-0}{14-16-1}{tran-\allowbreak{}vi-\allowbreak{}teacher} &
\surveycircled{2} Require normal termination, closed tags, matching line counts and no residual Chinese characters. Cap output at 3,000 characters and the target-to-source character ratio at 5.\par \surveycircled{3} Source paragraphs are hashed for duplicate removal, prioritizing Pro translations over Flash and Flash-Lite translations, ultimately retaining 347,259 entries. &
\surveycircled{2} Intercepted truncation, explanatory fragments, line misalignment, source text remnants, and abnormal expansions. Rules have been manually approved as they do not equate to literary translation quality. \par \surveycircled{3} Choose one translation by reproducible priorities to avoid repeating the same source passage. \\\addlinespace[3pt]
\surveyDatasetDate{MT-\allowbreak{}Nemotron-\allowbreak{}CC}{2026.07}{\cite{r152}}\label{sr:14-17-0} &
\surveycircled{1} Translate Nemotron-CC-HQ batches with Tower-Plus-72B, Tower-Plus-9B, OPUS-MT or HPLT-MT according to the target language. The dedicated NMT branch covers 36 languages. &
\surveycircled{1} Choose the system by language to balance coverage, quality and inference cost. \\
\surveyRowCarry{14-17-0}{14-17-1}{MT-\allowbreak{}Nemotron-\allowbreak{}CC} &
\surveycircled{2} The release preserves \texttt{warc\_record\_id}. The parallel split contains the intersection of line-aligned translations, and the additional split retains other available documents. Other splits provide all translations or the best translation by language. &
\surveycircled{2} Providing strictly comparable samples while not discarding the effective outputs of other languages due to the absence of translation for a particular language. \\
\surveyRowCarry{14-17-1}{14-17-2}{MT-\allowbreak{}Nemotron-\allowbreak{}CC} &
\surveycircled{3} Compare translation systems on identical source content using a fluency-sensitive evaluation. &
\surveycircled{3} Reducing interference from source content differences on model comparison, and supplementing the evaluation of translation style differences that are insensitive to the style of translated English. \\\addlinespace[3pt]
\surveyDatasetDate{Nemotron-\allowbreak{}Pretraining-\allowbreak{}Indic-\allowbreak{}v1}{2026.10}{\cite{r153}}\label{sr:14-18-0} &
\surveycircled{1} Sampled from the English sources of the Nemotron-CC series, retaining the entire text for original texts shorter than 4,096 tokens, distinguishing between translatable content and elements that need to be preserved such as formulas, code, links, and numerical formats. &
\surveycircled{1} Sentence-by-sentence translation can fragment technical documents or disrupt structured material such as code. \\
\surveyRowCarry{14-18-0}{14-18-1}{Nemotron-\allowbreak{}Pretraining-\allowbreak{}Indic-\allowbreak{}v1} &
\surveycircled{2} Categorized by language and writing system into three branches: priority languages are translated using MQM multi-\allowbreak{}dimensional adjudication, rewriting and re-reviewing when scores are below 75. Another approach involves direct filtering, overlapping window reconstruction, or bridge text conversion. &
\surveycircled{2} To avoid imposing the same generation and repair rules on all languages, balancing translation completeness, stability under low-resource conditions, and reliability of the target language. \\
\surveyRowCarry{14-18-1}{14-18-2}{Nemotron-\allowbreak{}Pretraining-\allowbreak{}Indic-\allowbreak{}v1} &
\surveycircled{3} Transcribed 12 languages from native text translations into Latin script, resulting in configurations of 22 languages and 34 language-\allowbreak{}writing combinations. Source IDs are used to clear repeated attempts. &
\surveycircled{3} To minimize semantic drift when directly generating romanized text from English. The content of the original text and the transliteration should be considered as a single unit of knowledge. \\
\surveyTableEndGuard
\end{longtable}\endgroup

\subsection{Synthetic Long-form Data}\label{sec:2.2}

Native long texts and synthetic long-context tasks serve different purposes. Books, papers, reports, newspapers, and repositories contain naturally occurring arguments, references, and dependencies. Synthetic tasks add a target whose evidence must be retrieved at a distance: an answer spread across passages, a fact placed among distractors, or a conclusion that requires combining several observations. A mixture can retain native long texts as its foundation and use synthetic examples for particular gaps. Whether a targeted construction transfers to the intended task must be tested at a comparable training budget.

Sequence length does not establish how much context a target requires. Many next tokens in a long document remain predictable from the preceding sentence. A synthetic example can leave the original book, script, or paper intact and instead change the target: a summary aligned to the document, a source-grounded answer, facts placed at known locations, or a statistic computed over the text. Moving an evidence span tests positional retrieval. Distributing complementary spans tests integration. Appending a summary or count tests a different dependency again.

\subsubsection{Sources and dependencies of long-context synthetic data}\label{sec:2.2.1}

Figure 24 dates each release without inferring descent from its position on the timeline.

\begin{figure}[htb]
\centering
\surveypicture{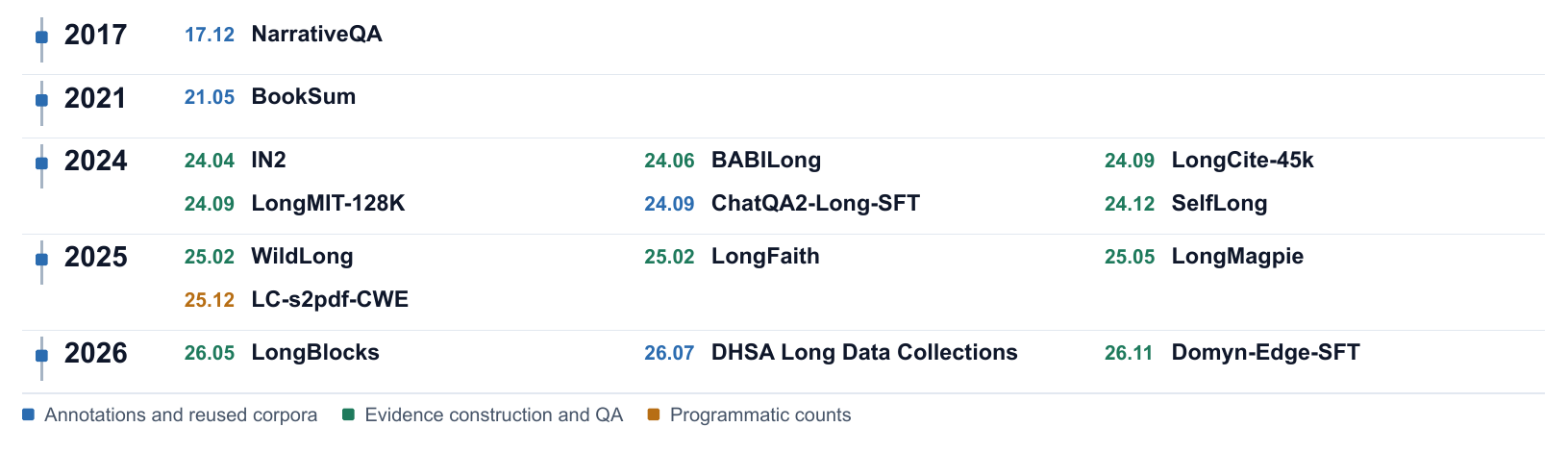}
\surveyfigcaption{Figure 24}{Reported release dates for long-context datasets.}
\end{figure}

Figure 25 uses solid arrows for documented data transfers and dashed arrows for method reuse. Branches from the same node share a source. Their placement does not imply that any branch supplied data to another.

\FloatBarrier

NarrativeQA \cite{r154} in December 2017 and BookSum \cite{r155} in May 2021 both used Project Gutenberg works, but the former wrote questions and answers based on plot summaries, while the latter aligned introductory summaries with different levels of text within the books. Sharing the books does not establish that either collection used the other's annotations. A later release does document reuse: the 32K-128K part of ChatQA2-Long-SFT \cite{r160} inherited the summaries and questions from NarrativeQA, while its shorter part aggregated other ready-made resources, including Long Data Collections.

\begin{figure}[htb]
\centering
\surveypicture{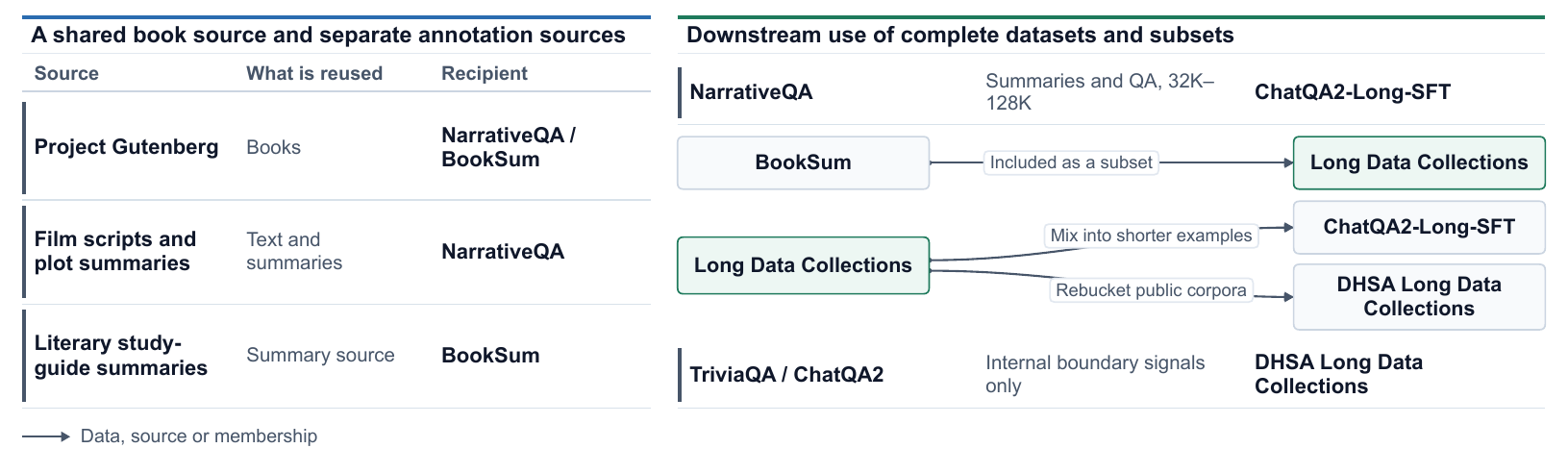}
\surveypanelcaption{Figure 25 (a)}{Long-context data: reuse of source works, summaries, and existing datasets.}
\end{figure}

In 2026, the DHSA Long Data Collections \cite{r166} similarly used these collections as upstream sources and retained the BookSum subset. Figure 25(a) traces two paths: ``\textbf{NarrativeQA \ensuremath{\rightarrow} ChatQA2-Long-SFT's longer part}'' and ``\textbf{BookSum \ensuremath{\rightarrow} Long Data Collections \ensuremath{\rightarrow} DHSA Long Data Collections}''. The internal sampling used by DHSA \cite{r166} to construct boundary signals also involved ChatQA2. The DHSA description does not name the ChatQA2 subset, so Figure 25(a) does not identify it as ChatQA2-Long-SFT.

\FloatBarrier

Figure 25 lists the primary inputs required for the construction mechanism, not an exhaustive mix. Specifically, there is no direct connection between LC-s2pdf-CWE \cite{r82} and Domyn-Edge-SFT \cite{r167}: sampling from a pool containing a subset does not prove that the subset was sampled.

\begin{figure}[htb]
\centering
\surveypicture{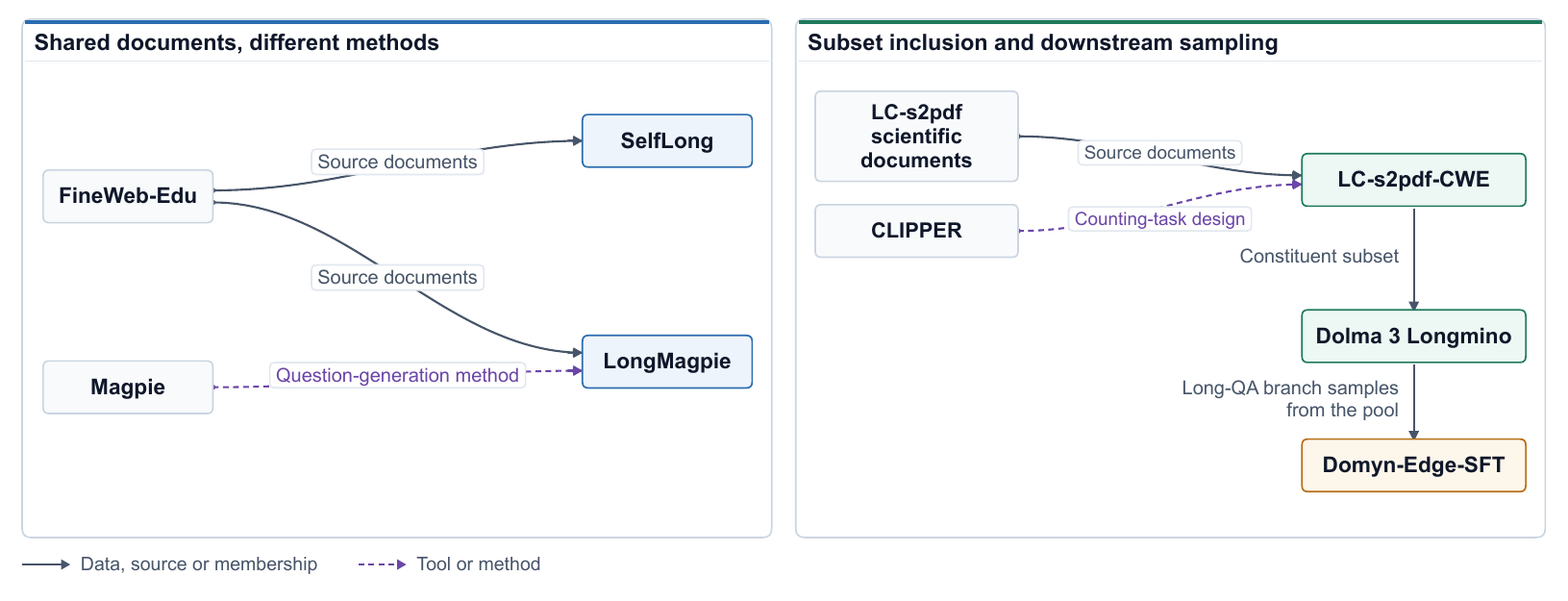}
\surveypanelcaption{Figure 25 (b)}{Shared corpora, method borrowing, and data-pool sampling.}
\end{figure}

Two additional relationships are easily confused with direct inheritance. First, both SelfLong \cite{r161} and LongMagpie \cite{r164} draw from FineWeb-Edu \cite{r24}, but SelfLong constructs answers through retrieval and recursive summarization, while LongMagpie triggers questions using dialogue turn annotations. The latter draws on \textbf{Magpie's method}, not SelfLong's samples. Second, LC-s2pdf-CWE \cite{r82} is part of \textbf{Dolma 3 Longmino} \cite{r21}, while Domyn-Edge-SFT \cite{r167}'s long-form QA branch samples seed documents from the \textbf{Longmino data pool}. This establishes a connection to the same data pool but does not confirm that Domyn sampled the CWE (Figure 25(b)).

\FloatBarrier

IN2 \cite{r156} and BABILong \cite{r157} both distribute clues across long contexts, but IN2 scrambles fragments while BABILong preserves the order of facts. Similar means do not constitute data inheritance (Figure 25(c)).

\begin{figure}[htb]
\centering
\surveypicture{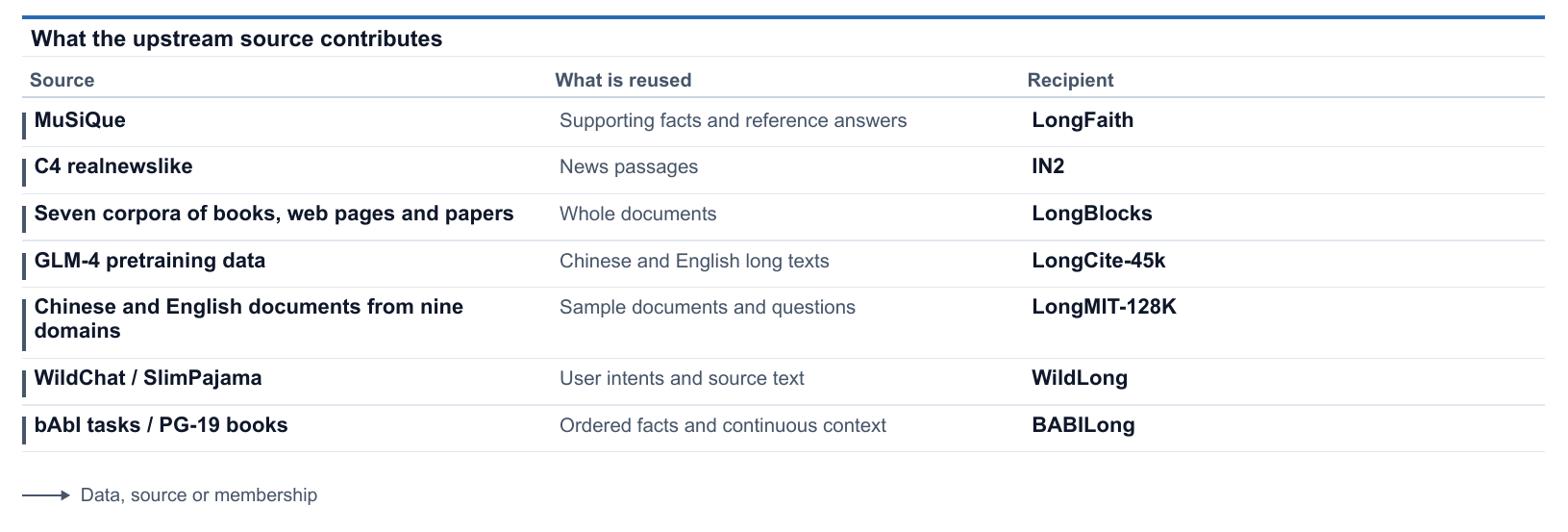}
\surveypanelcaption{Figure 25 (c)}{Main upstream sources of the remaining datasets.}
\end{figure}

\FloatBarrier

\subsubsection{From evidence units to target signals in long-form synthesis}\label{sec:2.2.2}

\textbf{Determine the units of correspondence between text and target.} First, distinguish between two scopes: what text the final sample presents to the model and what evidence is actually used to construct the target. For NarrativeQA \cite{r154}, these can be the entire work and the plot summary, respectively.

\begin{figure}[htb]
\centering
\surveypicture{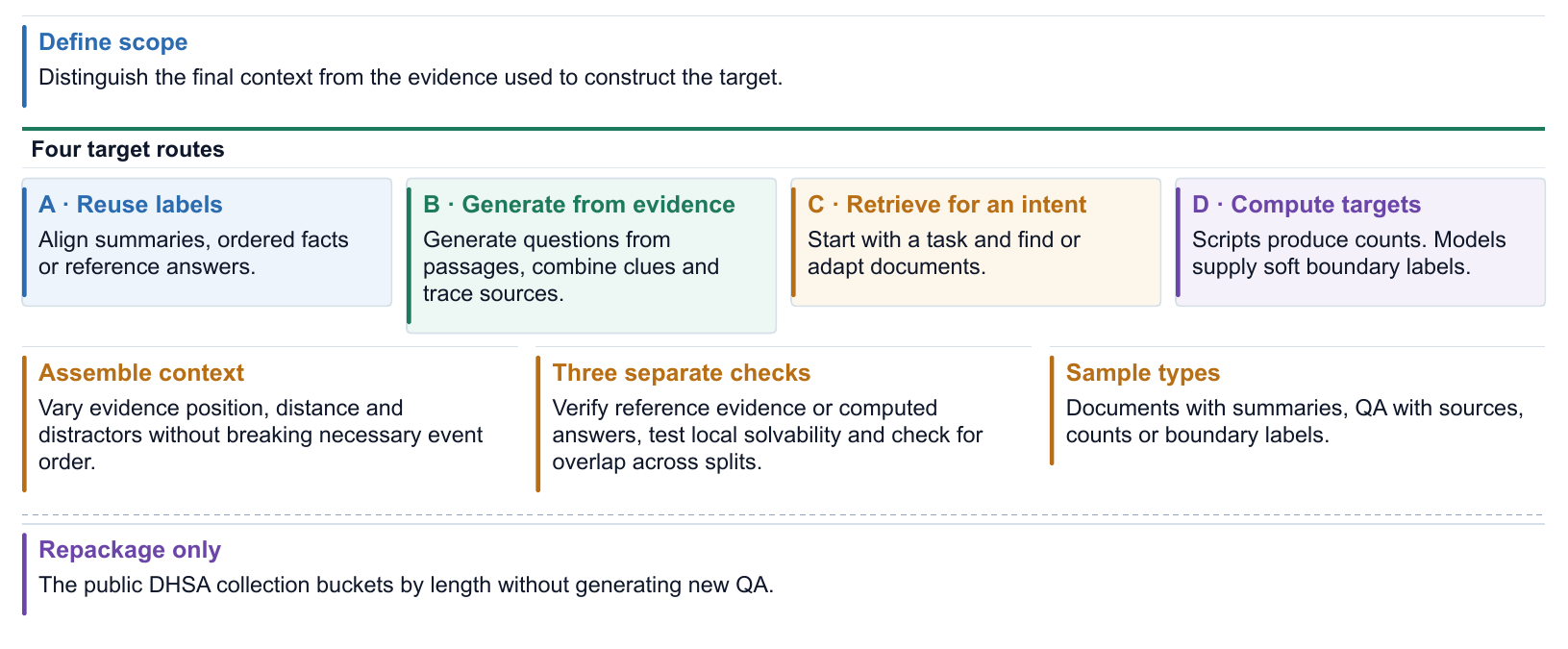}
\surveyfigcaption{Figure 26}{Construction pipeline organized by source of the target signal.}
\end{figure}

For LC-s2pdf-CWE \cite{r82}, they are the original scientific document and the specified count partition. The former requires verifying that the summary matches the original in telling the same story, while the latter requires fixing the count range and terms. Mixing these scopes can lead to writing answerable questions from summaries as requiring full-text reading or mistaking partition truth values as full-text word frequencies (Figure 26).

\textbf{Choose the construction route to match the target.} Existing annotations can link a source paragraph to a summary sentence in BookSum \cite{r155} or ordered facts to an answer in BABILong \cite{r157}. Without an existing target, questions and answers can be generated from evidence snippets before the surrounding context is assembled. WildLong \cite{r162} instead infers intent from real requests and adapts questions to source documents. Targets need not be text: counts provide deterministic integer labels, while changes in a frozen model's attention can supply soft boundary labels. The latter measure model behavior, not an independently verified semantic boundary.

\textbf{Assemble context and control difficulty.} Adjustable variables include sequence length, evidence position, distance between evidence, and the similarity between distractors and the target. Which variables can be randomized depends on which changes still yield valid answers: IN2 \cite{r156} can randomize complementary information fragments, but BABILong \cite{r157} can only randomize insertion positions, not the order of events that determine the final state. SelfLong \cite{r161} generates answers on local summaries but delivers samples that restore the original document without an intermediate summary. LongFaith \cite{r163}, on the other hand, restores documents with distractors and removes the standard answer from the input. These operations change the difficulty of evidence retrieval while avoiding leaving auxiliary information used to generate the target as a shortcut to the solution.

\textbf{Separately validate the target, dependencies, and data isolation.} ``Answers are evidence-based,'' ``must utilize distant evidence,'' and ``no overlap with evaluation samples'' are three different issues. The first can be addressed with manual verification, evidence numbering, or programmatic true value checks. The second can be checked by verifying whether a response can be generated based solely on local fragments, as in the local solvability filtering of LongBlocks \cite{r165}. The third requires data partitioning by work, inheritance by source, or detection of overlap with evaluation text. Length binning or packaging for sampling does not replace any of these checks. Quality control does not need to be concentrated at the end: IN2 \cite{r156} performs overlap checks before extracting evidence and interfering snippets, while LongMIT-128K \cite{r159} first validates multi-hop questions before filling in long background.

\FloatBarrier

\subsubsection{Differentiated designs of long-form synthesis strategies}\label{sec:2.2.3}

Most entries in Table 15 add targets to existing books, scientific papers, or web pages rather than generating the long source text itself. Summaries, dispersed facts, answers with citations, and computed statistics each make a different dependency verifiable. Such examples concentrate supervision for retrieval, reading comprehension, or reasoning over multiple passages. They complement rather than replace naturally occurring long-range dependencies.

\begingroup\surveyTableType
\setlength{\SurveyColSpace}{\dimexpr\linewidth-4\tabcolsep\relax}
\renewcommand{\arraystretch}{1.13}
\begin{longtable}{@{}>{\RaggedRight\arraybackslash}p{0.20\SurveyColSpace}>{\RaggedRight\arraybackslash}p{0.45\SurveyColSpace}>{\RaggedRight\arraybackslash}p{0.35\SurveyColSpace}@{}}
\surveyTableTitle{Table 15}{Differentiated construction of synthetic long-form data}\\[3pt]
\toprule
\rowcolor{surveytablehead}
\textbf{Dataset / date} &
\textbf{Dataset-\allowbreak{}specific design} &
\textbf{Problems addressed} \\
\midrule\endfirsthead
\surveyTableContinuation{Table 15}{Differentiated construction of synthetic long-form data}\\[2pt]
\toprule
\rowcolor{surveytablehead}
\textbf{Dataset / date} &
\textbf{Dataset-\allowbreak{}specific design} &
\textbf{Problems addressed} \\
\midrule\endhead
\midrule\endfoot
\bottomrule\endlastfoot
\surveyDatasetDate{NarrativeQA}{2017.12}{\cite{r154}}\label{sr:15-1-0} &
\surveycircled{1} The annotators verify the original work against the Wikipedia synopsis of the story at the work level. They only read the synopsis and do not read the full text. &
\surveycircled{1} Reducing the risk of misalignment between works and minimizing opportunities for direct sentence copying from long texts. \\
\surveyRowCarry{15-1-0}{15-1-1}{NarrativeQA} &
\surveycircled{2} Ask open-ended questions about motives, causes and event order. Exclude yes-or-no questions and avoid copying the synopsis. Two people independently supply reference answers to each question. &
\surveycircled{2} Reducing the space for answering based on surface-\allowbreak{}level overlap or one-liner guessing and allowing for reasonable free expression in dual-answer scenarios. \\
\surveyRowCarry{15-1-1}{15-1-2}{NarrativeQA} &
\surveycircled{3} Keep the synopsis and full work as alternative inputs to the same question. Partition samples by story. &
\surveycircled{3} The questions stay fixed across the summary and full-text conditions. A story and its summary always belong to one split. \\\addlinespace[3pt]
\surveyDatasetDate{BookSum}{2021.05}{\cite{r155}}\label{sr:15-2-0} &
\surveycircled{1} Split the original text by chapters, remove the introduction, and manually map the abstracts. &
\surveycircled{1} Avoid conflating comments with plot summaries to alleviate inconsistencies in chapter boundaries across versions. \\
\surveyRowCarry{15-2-0}{15-2-1}{BookSum} &
\surveycircled{2} At the book and chapter levels, align using metadata and titles. At the paragraph level, compute similarity and use the Gale-Shapley stable matching algorithm. &
\surveycircled{2} Derive more granular targets from existing chapter-\allowbreak{}level summaries when no full-\allowbreak{}paragraph-\allowbreak{}level summaries are available, without requiring abstract summaries to reuse entire sentences. \\
\surveyRowCarry{15-2-1}{15-2-2}{BookSum} &
\surveycircled{3} Full verification with spot checks, mapping by book. &
\surveycircled{3} Control alignment errors and prevent leakage of summaries across different granularities for the same work. \\\addlinespace[3pt]
\surveyDatasetDate{IN2}{2024.04}{\cite{r156}}\label{sr:15-3-0} &
\surveycircled{1} C4 realnews-\allowbreak{}like data source, generating details questions with 128 tokens. The integration question depends on two fragments. &
\surveycircled{1} Distinguish between ``finding a single fact'' and ``combining multiple facts,'' avoiding the use of single-point searches to replace multi-hop integration. \\
\surveyRowCarry{15-3-0}{15-3-1}{IN2} &
\surveycircled{2} Evidence and irrelevant fragments are randomly mixed, with samples ranging from 4K to 32K in length. Short samples are retained. \par \surveycircled{3} Overlapping candidates for evidence and background are filtered using a 10-gram overlap. &
\surveycircled{2} Break the pattern of evidence being concentrated at the beginning or end, and avoid excessive concentration in the length distribution.\allowbreak{} \surveycircled{3} Prevent content that has been removed from being reintroduced through perturbation fragments. \\\addlinespace[3pt]
\surveyDatasetDate{BABILong}{2024.06}{\cite{r157}}\label{sr:15-4-0} &
\surveycircled{1} Stack the 20 reasoning tasks of bAbI on top of the PG-19 continuous book background, randomly selecting the positions of sentence insertions while maintaining the original order of bAbI facts. &
\surveycircled{1} Retaining state changes and causal sequences even when expanding evidence intervals to preserve tasks with their original answers, rather than just requiring the recovery of a sentence. \\
\surveyRowCarry{15-4-0}{15-4-1}{BABILong} &
\surveycircled{2} Extract continuous background with a word budget, setting up a no-\allowbreak{}background control and multiple length categories, with the highest standard being 10M words. &
\surveycircled{2} Changing the level of interference within the same inference rule to distinguish the difficulty of the task from the impact of long background. \\
\surveyRowCarry{15-4-1}{15-4-2}{BABILong} &
\surveycircled{3} Split tasks and background sources without overlap. Fix the sampling seeds for evaluation. &
\surveycircled{3} Keeping the original splits limits reuse of tasks or background passages across partitions. Fixed seeds give the models identical background passages. \\\addlinespace[3pt]
\surveyDatasetDate{LongCite-45k}{2024.09}{\cite{r158}} &
\surveycircled{1} Number sentences and blocks of Chinese and English long texts. First generate unquoted responses, and then split them into independent statements.\par \surveycircled{2} Each statement first searches for candidate blocks and identifies supporting blocks, and then selects the original sentence numbers that directly support the statement from within the block. \surveycircled{3} Merge and sort citations, and discard samples with citation statements accounting for less than 20\% of the total. &
\surveycircled{1} Avoid the need to select citation numbers in the long text while generating answers. \surveycircled{2} Narrow the scope of evidence search while refining paragraph-\allowbreak{}level relevance to traceable sentence-\allowbreak{}level sources.\par \surveycircled{3} Exclude answers lacking supporting evidence. Coverage serves as a screening criterion but does not prove the correctness of the remaining citations. \\\addlinespace[3pt]
\surveyDatasetDate{LongMIT-128K}{2024.09}{\cite{r159}}\label{sr:15-6-0} &
\surveycircled{1} Establishing top-10 nearest neighbors for each document based on bilingual vectors, traversing the graph to sample document paths and generating single-hop questions first, then sampling within and across documents based on question similarity. &
\surveycircled{1} Reduce pairs of documents that are similar in topic but have no combinable relationship, while maintaining internal coherence and cross-\allowbreak{}document diversity. \\
\surveyRowCarry{15-6-0}{15-6-1}{LongMIT-128K} &
\surveycircled{2} Synthesizing answers without repeating full documents or additional inference explanations and maintaining step-by-step reasoning in synthesized answers.\par \surveycircled{3} Continuously scoring factual accuracy, logical consistency, number of hops, and clarity with a threshold of 8.5/10 for screening and adding background only after validation, up to 128K tokens. &
\surveycircled{2} Avoid long inputs hindering problem merging, and reduce the overhead of reprocessing the original text. \surveycircled{3} Remove samples that are pseudo-\allowbreak{}multi-\allowbreak{}hop or unclear before expansion, to avoid requiring the generator to synthesize and verify simultaneously in a long interfering background. \\\addlinespace[3pt]
\surveyDatasetDate{ChatQA2-\allowbreak{}Long-\allowbreak{}SFT}{2024.09}{\cite{r160}}\label{sr:15-7-0} &
\surveycircled{1} Change the data sources based on length: aggregate the LongAlpaca\allowbreak{}12k and OpenOrca GPT-4 subsets of Long Data Collections below 32K. For the 32K-128K range, reuse the NarrativeQA corpus. &
\surveycircled{1} Focusing on constructing new samples in the less sampled ultra-long intervals. \\
\surveyRowCarry{15-7-0}{15-7-1}{ChatQA2-\allowbreak{}Long-\allowbreak{}SFT} &
\surveycircled{2} Concatenate relevant paragraphs for the same work and randomly insert a standard summary into them, while retaining existing questions. \par \surveycircled{3} Exclude NarrativeQA from the corresponding long-text evaluation. &
\surveycircled{2} Changing the key clues positions without re-labeling the entire book. Due to the summarization itself supporting answering, this design provides location signals in the long background without guaranteeing that every question requires reading the full text. \par \surveycircled{3} Avoiding attributing generalization ability to familiarity with reused sources. \\\addlinespace[3pt]
\surveyDatasetDate{SelfLong}{2024.12}{\cite{r161}}\label{sr:15-8-0} &
\surveycircled{1} SelfLong uses random text fragments to generate tasks and search terms and filters near-duplicate instructions at cosine similarity above 0.85. It combines results from multiple queries by reciprocal rank fusion and selects 1 to 100 documents. &
\surveycircled{1} Reduce redundant topics while allowing individual tasks to be associated with varying numbers of documents. \\
\surveyRowCarry{15-8-0}{15-8-1}{SelfLong} &
\surveycircled{2} Recursively compress documents to the point where the abstract can fit into a short window. Use it to generate answers, and finally retain only the original search document and task. \par \surveycircled{3} Alternatively, from 2K-32K word units, reverse-\allowbreak{}engineer the writing instructions with thematic, structural, and length requirements, using the original text as the target. &
\surveycircled{2} Have short-window generators produce long input samples without providing the refined answer clues to the final reader.\par \surveycircled{3} Separate the construction of ``reading long'' and ``writing long'' to compensate for the long output signal lacking from the long input paired with short answers. \\\addlinespace[3pt]
\surveyDatasetDate{WildLong}{2025.02}{\cite{r162}}\label{sr:15-9-0} &
\surveycircled{1} The WildLong pipeline extracts 13-dimensional request metadata from long WildChat conversations and groups the requests into 10 document categories. Weighted walks on attribute co-occurrence graphs select 6 fields per task template. &
\surveycircled{1} Reduce unreasonable requests generated by arbitrary concatenations of user intents, genres, and formats. \\
\surveyRowCarry{15-9-0}{15-9-1}{WildLong} &
\surveycircled{2} The authors resample the SlimPajama text according to the distribution of document types in realistic conversations, and then generate responses by adapting specific templates to the documents. &
\surveycircled{2} Simultaneously constrain the overall distribution of tasks and the answerability of individual tasks to avoid requiring information that the document does not provide. \\
\surveyRowCarry{15-9-1}{15-9-2}{WildLong} &
\surveycircled{3} Pairing documents of the same type yields comparison or synthesis tasks, with 100,000 single-document and 50,000 multi-document examples. &
\surveycircled{3} Expand cross-\allowbreak{}document tasks while retaining comparable genres for comparison. \\\addlinespace[3pt]
\surveyDatasetDate{LongFaith}{2025.02}{\cite{r163}}\label{sr:15-10-0} &
\surveycircled{1} Use MuSiQue questions with different hop counts. Generate answers and stepwise explanations from the questions, reference answers and supporting facts. &
\surveycircled{1} Tying each reasoning step to its source passage discourages fabricated intermediate facts drawn from unrelated text. \\
\surveyRowCarry{15-10-0}{15-10-1}{LongFaith} &
\surveycircled{2} When assembling, replace the supporting facts with complete documents containing distractors, removing the standard answers from the input. \par \surveycircled{3} Change the visibility of truth values, reference prompts, or context to construct three types of low-fidelity candidate explanations and pair them with the high-\allowbreak{}fidelity explanation. &
\surveycircled{2} To prevent the direct revelation of truth to readers and retain the requirement to identify evidence from long backgrounds.\par \surveycircled{3} To distinguish between ``fact errors,'' ``conclusions supported but not annotated,'' and ``conclusions based on existing knowledge conflicting with the document''. LongFaith constructs conditions that expose these risks without assuming every candidate is incorrect. \\\addlinespace[3pt]
\surveyDatasetDate{LongMagpie}{2025.05}{\cite{r164}}\label{sr:15-11-0} &
\surveycircled{1} Append user annotations to the end of the document, with the model continuing the response for questions and sampling from the same document multiple times. &
\surveycircled{1} Reduce reliance on seed questions and manually crafted template types. \\
\surveyRowCarry{15-11-0}{15-11-1}{LongMagpie} &
\surveycircled{2} End sentences with question marks and select questions within 1,500 characters. \par \surveycircled{3} LongMagpie shuffles candidate documents to introduce distractors. For short p-Mix examples, extra documents are sampled probabilistically. &
\surveycircled{2} Use low-cost rules to eliminate outputs from models that continue to write from the original text rather than asking questions. This rule does not verify the truthfulness of the answers. \surveycircled{3} Increasing the difficulty of retrieval does not necessarily increase the inference hops. Mixed packaging retains the short input form. \\\addlinespace[3pt]
\surveyDatasetDate{LC-s2pdf-CWE}{2025.12}{\cite{r82}} &
\surveycircled{1} The CLIPPER-inspired pipeline selects scientific documents with at least 32,768 but fewer than 65,536 tokens. It divides each into two to eight sections near natural text boundaries. \par \surveycircled{2} For each section, select five frequent single-word noun phrases. Prompt the model to ask how often each one occurs within that section.\par \surveycircled{3} The subset retains the source texts and appends the questions to approximately 71,300 documents. &
\surveycircled{1} Clearly define the text boundaries for statistical tasks to avoid treating any truncated fragments as counting ranges.\par \surveycircled{2} Separate precise numerical calculations from diverse language expressions to prevent the generation model from guessing word frequencies. \par \surveycircled{3} Add a cross-\allowbreak{}position aggregation target to lengthy scientific texts that can be computed. The standard answer corresponds to a specified partition, not the full document unconditionally.\allowbreak{} \\\addlinespace[3pt]
\surveyDatasetDate{LongBlocks}{2026.05}{\cite{r165}}\label{sr:15-13-0} &
\surveycircled{1} Extract complete documents from seven sources: books, web pages, papers, encyclopedias, code, and communities, and evenly distribute them among abstract, cross-\allowbreak{}paragraph retrieval, multi-hop reasoning, integrated question-\allowbreak{}answering, and document classification tasks. \par \surveycircled{2} Restrict the language and output format, record multiple teacher models' explanations and answers for the same question. &
\surveycircled{1} To avoid the composition of samples being dominated by language, domain, or a single search query type.\par \surveycircled{2} Preserve multiple answers under a common input without considering the single teacher's statement as the sole reference. \\
\surveyRowCarry{15-13-0}{15-13-1}{LongBlocks} &
\surveycircled{3} Perform MinHash-LSH near-\allowbreak{}duplicate detection on the questions to screen out models based on insufficient evidence, incomplete answers, or partial solutions, and then check and evaluate the overlap with the documents, ultimately retaining 193,219 entries. &
\surveycircled{3} To constrain the necessity of repetition, answer quality, long-term dependencies, and test contamination. The local solvability checks directly target samples where the input is long but the question does not require a long text. \\\addlinespace[3pt]
\surveyDatasetDate{DHSA Long Data Collections}{2026.07}{\cite{r166}}\label{sr:15-14-0} &
\surveycircled{1} The public dataset continues to use the Long Data Collections of Together AI, standardizing the segmentation with a uniform tokenizer. Text samples are counted as text, and samples with target answers are counted as prompt. They are divided into six mutually exclusive intervals ranging from <8K to \ensuremath{\geq}128K.\par \surveycircled{2} An independent internal process combines this collection with TriviaQA and ChatQA2 for sampling. Dense attention of a frozen model is used to compare the subsequent attention received by four word tokens on either side of each candidate boundary, mapping it to a continuous soft label. &
\surveycircled{1} Make the input spans from multiple sources comparable, avoiding counting the length of the target answer as part of the prompt span. \par \surveycircled{2} Obtain boundary signals related to the model without requiring manual annotation at every point, and avoid representing all boundaries with fixed blocks or binary hard labels. \\
\surveyRowCarry{15-14-0}{15-14-1}{DHSA Long Data Collections} &
\surveycircled{3} Offline save the soft labels and extract the key vectors of each layer through a single forward pass at the time of use. &
\surveycircled{3} Reduce the storage cost of intermediate layer features. The bucketed corpora published publicly and the internal-\allowbreak{}derived tags are not the same product. \\\addlinespace[3pt]
\surveyDatasetDate{Domyn-\allowbreak{}Edge-\allowbreak{}SFT}{2026.11}{\cite{r167}} &
\surveycircled{1} The dataset builders aggregate publicly available multi-task data and extract full documents from Dolma 3 Longmino to construct cross-\allowbreak{}segment integration questions and text spans or numerical questions verifiable by available code.\par \surveycircled{2} A tool-interaction branch combines approximately 200 real tools with stateful simulated services and progressively reveals the user's goal. Checks on factual support and call correctness reduce 25,543 trajectories to 12,647. \par \surveycircled{3} Each successive tier adds longer samples and retains a downsampled portion of the preceding tier's shorter samples. &
\surveycircled{1} Questions connect distant passages within a long document. Some answers can be checked without a model judge. \par \surveycircled{2} Multi-turn records capture state changes, tool discovery and call results. Filtering removes unsupported claims and incorrect calls. \par \surveycircled{3} The 64K, 128K and 512K tiers increase the share of long examples without replacing the shorter ones entirely. \\
\surveyTableEndGuard
\end{longtable}\endgroup

\subsection{Trajectory Data}\label{sec:2.3}

Agent trajectories record how agents interact with their environments over the course of a task. Even a detailed solution in conventional pretraining corpora may omit what the solver knew at each step and what prompted a change of plan. By preserving this context, trajectories allow language models to learn how agents use tools, plan ahead, and revise their decisions in response to feedback~\cite{r629}. Controlled studies have reported downstream gains from incorporating trajectories into mid-training~\cite{r619,r630,r647}.

A trajectory corpus can span many domains and languages yet expose a model to a narrow range of decisions. A million search tasks that succeed on the first attempt offer little guidance on when to refine a query, verify a claim, or pursue an alternative approach. Coverage also depends on task difficulty, interaction length, available actions, observation formats, and outcomes. Filtering trajectories solely by final success can discard valuable examples of how agents diagnose errors and recover from unsuccessful attempts~\cite{r201,r647}.

When converting trajectories into mid-training data, researchers need to preserve the provenance and timing of observations and decide which tokens contribute to the training loss. A tool response may be essential context for choosing the next action, even when predicting its contents token by token offers little benefit~\cite{r619}. Graphical interface corpora face a related boundary between synchronized input logs and actions inferred from screen recordings (Section~\ref{sec:4.2.1}).

The following subsections examine six overlapping categories of trajectory data, organized by task and interaction pattern (Sections~\ref{sec:2.3.1} to \ref{sec:2.3.6}, Tables~16-21). Where available, the discussion separates direct evidence from mid-training from related findings in SFT and RL.

\subsubsection{Software Engineering and Code Agents}\label{sec:2.3.1}

Unlike the static source code, single-run execution traces, and offline commit or pull-request corpora in Section~\ref{sec:1.5}, software-engineering trajectories record how an agent builds and revises code across successive rounds of search, editing, execution, and error recovery. Ordered interaction traces preserve feedback-driven choices: a failed test may indicate a logic bug or a missing dependency, and even a run that ends in an incorrect patch can contain valid localization steps. Repository repair, test generation, and code review often start from the same issue description and code snapshot while verifying different deliverables. Repair evaluates a candidate patch against tests. Test generation holds a reference patch fixed to test whether a new test distinguishes the faulty and repaired versions. Code review checks both the accept or reject verdict and its diagnostic reasoning~\cite{r169,r171,r192}. Interpreting any software-engineering trace requires knowing what the agent could see, what artifact it produced, and which check assigned the label.

\paragraph{Timeline and task lineage of software-engineering trajectories}\label{sec:2.3.1.1}

Figure 27 traces two changes in software-engineering data: more executable tasks and a wider range of task sizes.

\begin{figure}[!htb]
\centering
\surveypicture{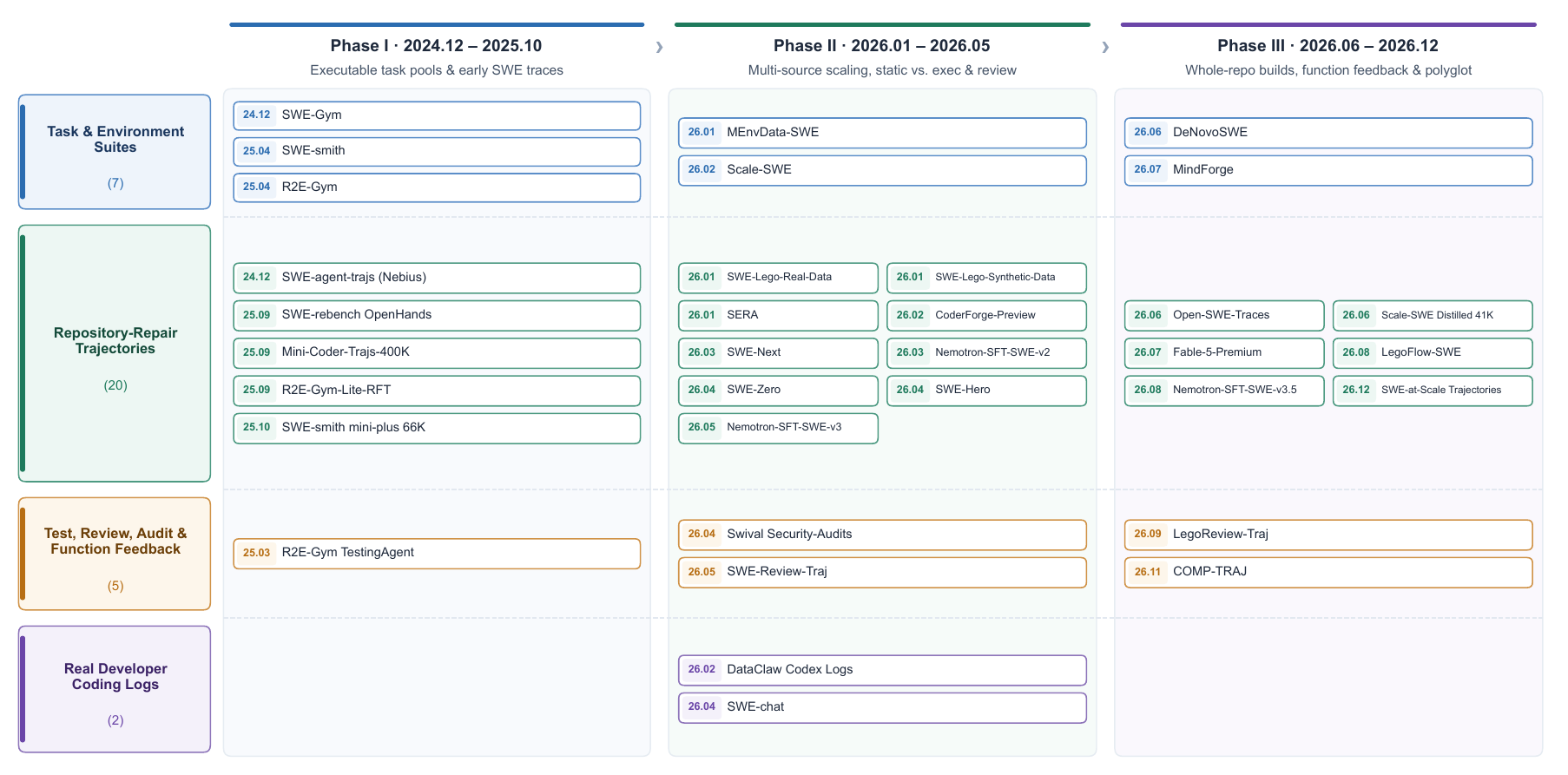}
\surveyfigcaption{Figure 27}{Timeline of software-engineering tasks, environments, and trajectory collections.}
\end{figure}

In late 2024, SWE-Gym~\cite{r169} restored historical repository dependencies so candidate patches could be tested, while SWE-agent-trajectories~\cite{r170} released multi-model repair rollouts. In 2025, scaling moved to enlarging verifiable task pools along two paths. R2E-Gym~\cite{r171} reconstructed issues and tests from real commits, whereas SWE-smith~\cite{r172} injected test-detectable defects into healthy container images. The first route depends on the completeness of project history, while the second depends on fault generators and existing test coverage. By 2026, task granularity expanded in both directions. DeNovoSWE~\cite{r195} and MindForge~\cite{r197} scaled tasks to building whole repositories or programs from scratch, while COMP-TRAJ~\cite{r201} narrowed the unit to single test-covered functions. Clear execution feedback after each edit thus offers another way to build informative mid-training sequences beyond longer horizons alone. The timeline covers 34 representative resources, including both task environments and trajectory releases. SWE-Zero and SWE-Hero appear separately because they allow different actions at collection time. Listed months group related work in time and do not establish exact release dates or dependencies.

\FloatBarrier

Reuse across software-engineering datasets occurs at three levels: tasks, environments, and trajectories (Figure 28).

\begin{figure}[!htb]
\centering
\surveypicture{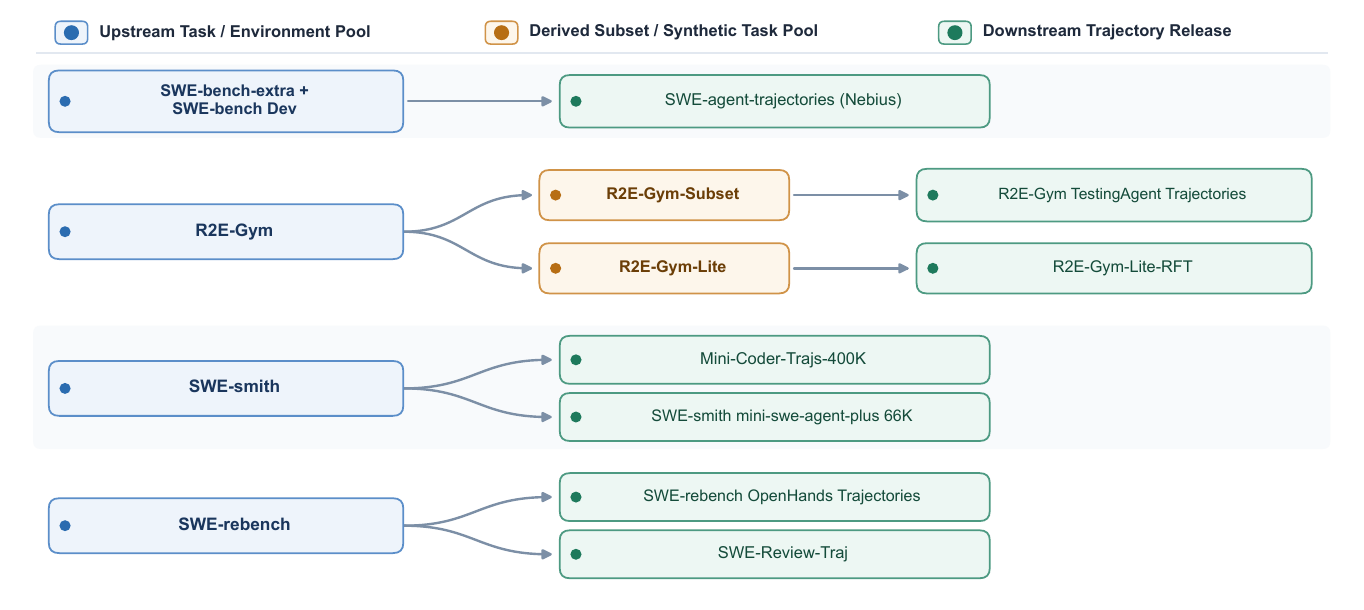}
\surveypanelcaption{Figure 28 (a)}{Software task pools and independently sampled trajectories.}
\end{figure}

A shared upstream source does not mean that two datasets contain the same traces. At the task level, Mini-Coder and mini-swe-agent-plus independently sample new trajectories on SWE-smith issues~\cite{r176,r178}. Arrows point from a source to a downstream dataset, and a plus sign joins combined sources. Independent rollouts on the same task pool, shared tool interfaces, or similar fault-injection methods do not imply shared trajectories.

\FloatBarrier

At the aggregation level, CoderForge-Preview~\cite{r183} collects attempts across three upstream pools alongside a reward-filtered subset, Nemotron-SFT-SWE-v2~\cite{r640} separates multi-turn traces from single-step subtasks, and SWE-Zero and SWE-Hero~\cite{r189} draw from a shared pool under static and containerized execution permissions.

\begin{figure}[htb]
\centering
\surveypicture{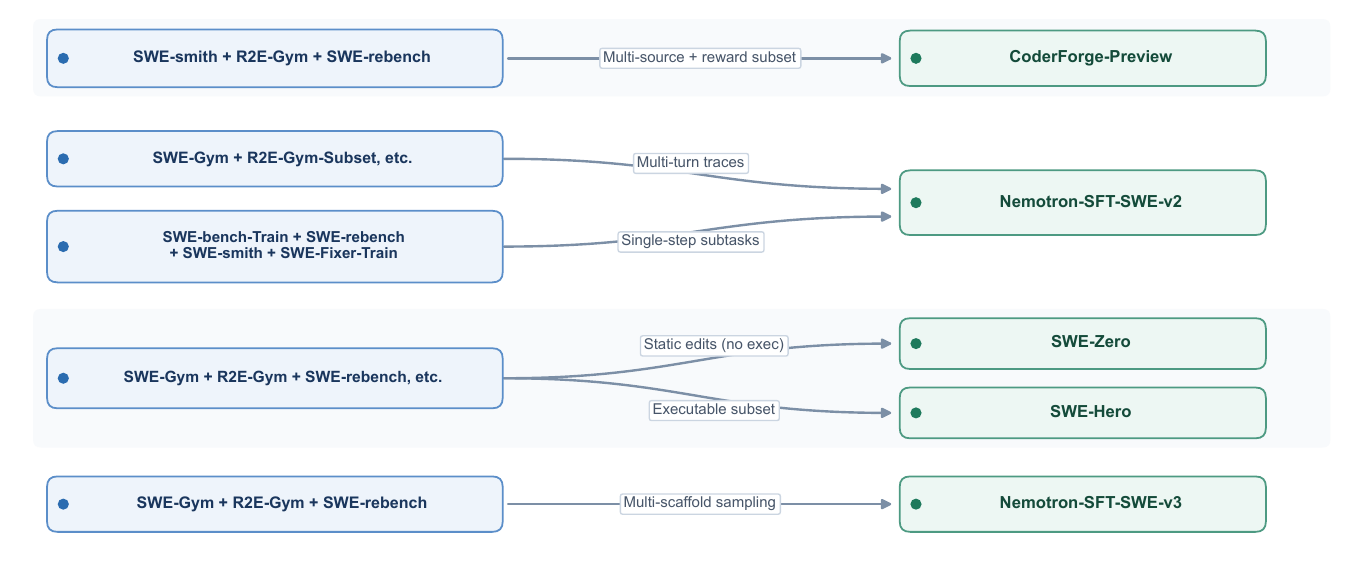}
\surveypanelcaption{Figure 28 (b)}{Joint sources such as SWE-Gym and their downstream trajectories.}
\end{figure}

\FloatBarrier

The downstream releases in Figure 28(c) use SWE-rebench-V2 or Scale-SWE material. A shared task identifier does not establish that two releases contain the same interaction log. At the environment level, COMP-TRAJ~\cite{r201} reuses runnable containers from SWE-rebench, SWE-Gym, and DockSmith to define new function-completion tasks. Checking for overlap or contamination therefore requires comparing repository snapshots, task identifiers, and interaction logs separately.

\begin{figure}[htb]
\centering
\surveypicture{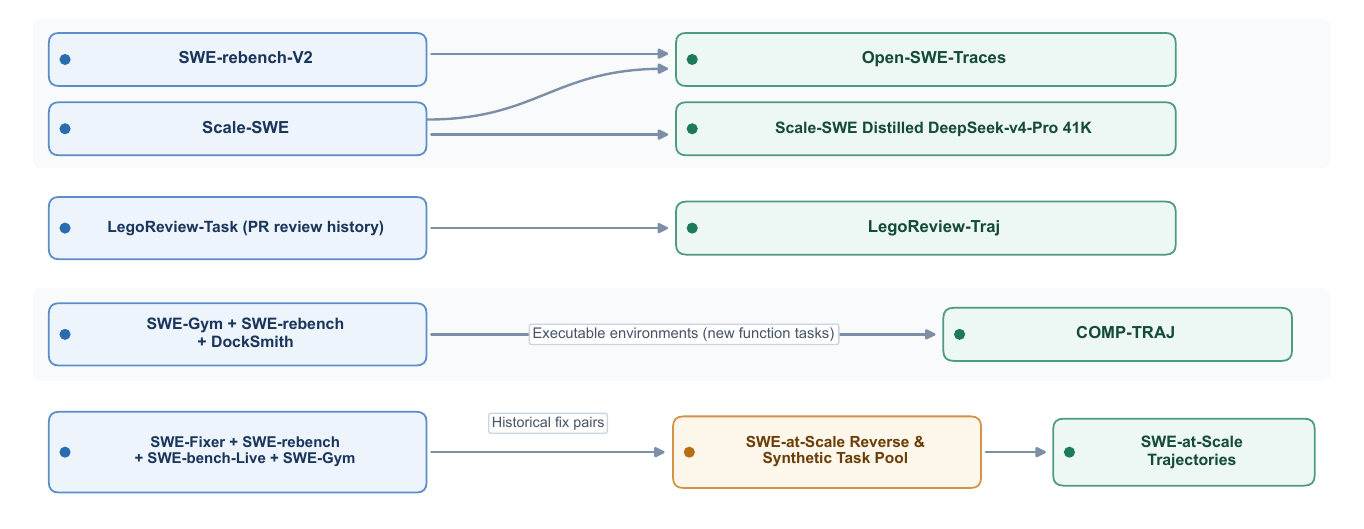}
\surveypanelcaption{Figure 28 (c)}{SWE-rebench-V2, Scale-SWE, and subsequent trajectories.}
\end{figure}

\FloatBarrier
\paragraph{Task construction, trajectory sampling, and verification}\label{sec:2.3.1.2}

Figure 29 outlines the two main acquisition paths and shared processing stages. Its central distinction separates validating that a task and environment work from verifying whether a candidate attempt succeeded. Task-driven collection (Path A) controls the initial state and what the agent can see, at the cost of environment setup. Curating existing developer logs (Path B) retains authentic requirement changes and human intervention even when the original runtime can no longer be reproduced.

\begin{figure}[htb]
\centering
\surveypicture{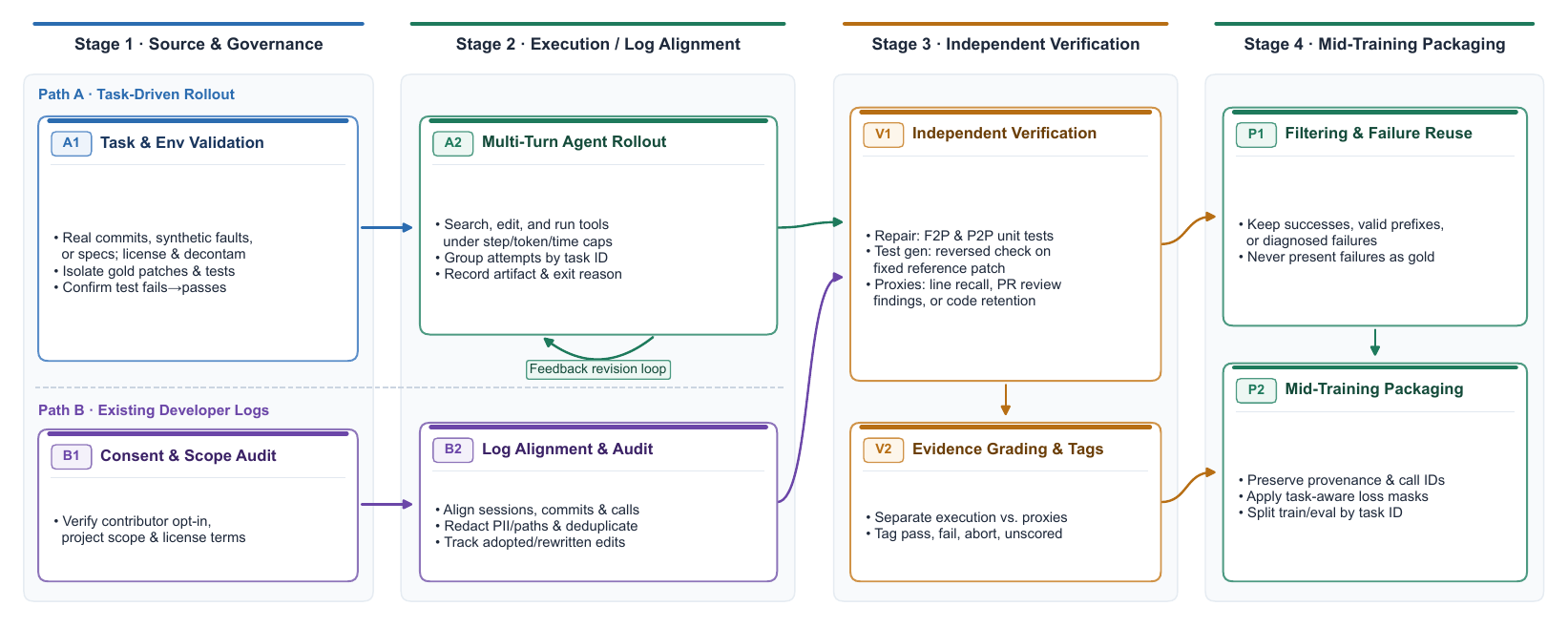}
\surveyfigcaption{Figure 29}{Construction and verification of software trajectories.}
\end{figure}

\textbf{Tasks and environments.} Historical repair tasks align an issue report, a pre-fix commit, implementation changes, and test changes within one runtime environment. Builders check licenses within scope and exclude repositories, commits, or issues that overlap with evaluation benchmarks, then confirm that the target test fails before the reference patch and passes afterward. Sharing container images across versions or repository quarters lowers setup costs, though each reused snapshot still needs an executability check~\cite{r169,r186}. Reference patches, hidden tests, and later commits that reveal the fix must stay hidden from the solver.

\textbf{Sampling and recording.} Task-driven collection groups repeated attempts under a shared task identifier while recording each run's initial snapshot, tool calls, actual outputs, and deliverables in order. Those diagnostics explain whether a test failure led to a code edit or a dependency fix. For developer sessions shared in the wild, SWE-chat~\cite{r190} links conversation checkpoints to Git commits so that proposed agent edits can be separated from changes kept in the final codebase. Reusing such logs also requires checking redistribution licenses and removing personal identifiers.

\textbf{Verification and inclusion.} Passing a reference repair establishes that the task environment is valid, whereas each candidate patch needs its own check. Fail-to-pass (F2P) tests check whether the target defect is fixed, and pass-to-pass (P2P) tests check for regressions within the test suite's coverage. Test-generation tasks reverse this check by holding a reference fix constant to test whether a new test distinguishes the faulty and fixed versions. Agent-written tests must similarly separate defect detection from whether the candidate patch passes its own test~\cite{r639}. Recording what was checked, which verifier produced the label, and why each run ended keeps test failures, interrupted runs, and missing scores separate when preparing mid-training examples.

\paragraph{How software engineering trajectories are collected and verified}\label{sec:2.3.1.3}

Table 16 follows the order of Figure 27 across 34 representative resources, spanning executable task environments, repair trajectories, test-generation and code-review traces, and real developer session logs. Listed months group related work in time, and counts for multi-version releases refer to the versions specified in each row.

\begingroup\surveyTableType
\setlength{\SurveyColSpace}{\dimexpr\linewidth-4\tabcolsep\relax}
\renewcommand{\arraystretch}{1.13}
\begin{longtable}{@{}>{\RaggedRight\arraybackslash}p{0.2\SurveyColSpace}>{\RaggedRight\arraybackslash}p{0.45\SurveyColSpace}>{\RaggedRight\arraybackslash}p{0.35\SurveyColSpace}@{}}
\surveyTableTitle{Table 16}{Construction and verification of software-engineering and code-agent datasets}\\[3pt]
\toprule
\rowcolor{surveytablehead}
\textbf{Dataset / date} &
\textbf{Task sources and construction} &
\textbf{What the evidence establishes} \\
\midrule\endfirsthead
\surveyTableContinuation{Table 16}{Construction and verification of software-engineering and code-agent datasets}\\[2pt]
\toprule
\rowcolor{surveytablehead}
\textbf{Dataset / date} &
\textbf{Task sources and construction} &
\textbf{What the evidence establishes} \\
\midrule\endhead
\midrule\endfoot
\bottomrule\endlastfoot
\surveyDatasetDate{SWE-Gym}{2024.12}{\cite{r169}} &
SWE-Gym Raw contains 64,689 candidate instances. Restoring historical dependencies by version yielded 2,438 executable tasks from 11 Python repositories. The Lite subset contains 230 tasks. &
Reference changes and tests establish reproducibility. A task can yield multiple attempts, so this is a task count. \\\addlinespace[3pt]
\surveyDatasetDate{SWE-\allowbreak{}agent-\allowbreak{}trajectories (Nebius)}{2024.12}{\cite{r170}} &
Several models run SWE-agent on SWE-bench-extra and the SWE-bench development split. Of 80,036 recorded attempts, 13,389 are labeled resolved and 66,647 unresolved. &
The counts describe attempts, not independent tasks. An unresolved attempt may still localize or reproduce a defect, but that step needs its own check. \\\addlinespace[3pt]
\surveyDatasetDate{R2E-Gym TestingAgent Trajectories}{2025.03}{\cite{r171,r637}} &
A testing agent explores the repository and writes tests to reproduce a reported issue. The public test-generation split contains 2,281 records. &
Running the same test before and after a reference repair checks whether it distinguishes the versions. The deliverable is a test, not a repair patch. \\\addlinespace[3pt]
\surveyDatasetDate{SWE-smith}{2025.04}{\cite{r172}} &
Tasks share a working container image for each repository. The pipeline introduces defects through model edits, syntax tree transformations, or reversals of earlier changes, then uses test failures to describe the issue. &
A defect qualifies only if the change breaks a previously passing test. Shared images reduce setup costs, but defects outside test coverage do not qualify. \\\addlinespace[3pt]
\surveyDatasetDate{R2E-Gym}{2025.04}{\cite{r171}} &
The pipeline mines behavioral changes from commits, reuses or synthesizes tests, and reconstructs issues from diffs and execution logs. Of 8,135 tasks, 4,578 form R2E-Gym-Subset after excluding repositories in the SWE-bench test set. &
Execution on both versions constrains issue reconstruction even when the commit has no separate issue report. The subset counts tasks, not successful repairs. \\\addlinespace[3pt]
\surveyDatasetDate{SWE-rebench OpenHands Trajectories}{2025.09}{\cite{r175,r639}} &
OpenHands attempts SWE-rebench tasks. Of 67,074 trajectories, 32,161 pass the reference tests. &
Separate fields record whether agent-written tests distinguish the original and reference versions and whether the proposed patch passes those tests. Self-tests can disagree with independent checks. \\\addlinespace[3pt]
\surveyDatasetDate{Mini-\allowbreak{}Coder-\allowbreak{}Trajs-\allowbreak{}400K}{2025.09}{\cite{r176}} &
After filling in missing SWE-smith issue descriptions and filtering for Docker compatibility, the authors sample eight attempts per issue across about 52,400 distinct issues~\cite{r625}. The public release contains 396,515 records with task identifiers and verification flags. &
The paper reports that about 20\% of generated trajectories were correct. Both successful and failed attempts are used in training, preserving diverse search paths for the same issue. \\\addlinespace[3pt]
\surveyDatasetDate{R2E-\allowbreak{}Gym-\allowbreak{}Lite-\allowbreak{}RFT}{2025.09}{\cite{r171}} &
Using unit tests for rejection sampling on the Lite subset, the paper collects 3,321 successful trajectories across 2,048 distinct environments, capping each run at 40 steps, 32K tokens, and 10 minutes, with 90 seconds allowed per action. &
R2E-Gym-Lite-RFT keeps only demonstrations that pass the tests, unlike Mini-Coder, which retains all runs. Several passing runs can share an environment. \\\addlinespace[3pt]
\surveyDatasetDate{SWE-smith mini-\allowbreak{}swe-\allowbreak{}agent-\allowbreak{}plus 66K (Kwai-Klear)}{2025.10}{\cite{r178}} &
The release contains 65,994 end-to-end attempts collected with mini-swe-agent-plus on SWE-smith issues. The records retain the instance ID and message history. &
Identifiers link attempts to issues. The public schema does not give a separate independent test result for each patch, so the row count alone cannot establish the number of successful repairs. \\\addlinespace[3pt]
\surveyDatasetDate{SWE-\allowbreak{}Lego-\allowbreak{}Real-\allowbreak{}Data}{2026.01}{\cite{r180}} &
The pipeline reconstructs the pre-fix repository from issues and pull requests and hides later history that could reveal the solution. The paper reports 18,409 tasks and 5,010 valid trajectories in Table 3. &
Reference patches touch 3.7 files on average. Finding all target files establishes localization. A repair still needs to pass the failure and regression tests. \\\addlinespace[3pt]
\surveyDatasetDate{SWE-\allowbreak{}Lego-\allowbreak{}Synthetic-\allowbreak{}Data}{2026.01}{\cite{r180}} &
Tasks share a base image per repository. Function rewrites or syntax tree transformations introduce faults, and test logs inform the issue description. The paper lists 13,710 tasks and 9,100 valid traces in its Table 3. &
Reference patches touch 1.0 file on average, compared with 3.7 for historical tasks. The two sources thus differ in how often a repair spans multiple files. \\\addlinespace[3pt]
\surveyDatasetDate{MEnvData-SWE}{2026.01}{\cite{r181}} &
MEnvAgent retrieves images by version and date, repairs dependencies incrementally, and rebuilds environments where necessary. The study reports 3,005 tasks across 942 repositories and ten languages, and 3,872 solution trajectories for training. &
Checking both repository versions validates the task environment. A separate check on the teacher's patch distinguishes setup failures from unsuccessful repairs. \\\addlinespace[3pt]
\surveyDatasetDate{SERA}{2026.01}{\cite{r182}} &
A first rollout produces a reference patch and issue description from a target function and defect type. After resetting the repository, a second rollout solves the task from the description alone. Patches are compared by line-level recall, and long traces are filtered by the fraction of steps fitting the context window. &
Provides a cheap, computable proxy where test suites are absent. A recall of 1 means every reference edit is covered, but extra faulty edits remain possible and correctness is unproven. \\\addlinespace[3pt]
\surveyDatasetDate{CoderForge\allowbreak{}-\allowbreak{}Preview}{2026.02}{\cite{r183}} &
The release groups 258,134 trajectories by source (SWE-smith, SWE-rebench, and R2E-Gym) and provides message and tokenized representations. &
The \texttt{filtered\_\allowbreak{}reward1} split contains 155,144 positive-reward records. Neither the filtered view nor a reformatted copy counts as another attempt. \\\addlinespace[3pt]
\surveyDatasetDate{Scale-SWE}{2026.02}{\cite{r184}} &
Different agents build environments, generate tests and write issues. The study reports about 100,000 verified tasks after testing each faulty version against its repair. &
Paired runs screen out tests that fail to reproduce the defect. Later collections of solver trajectories use these tasks as inputs. \\\addlinespace[3pt]
\surveyDatasetDate{DataClaw Personal Codex Logs}{2026.02}{\cite{r185}} &
The contributor exported 1,297 Codex sessions, one per record. The card describes replacing absolute paths with project-relative paths and hashing usernames. &
The logs document one contributor's workflow. They neither represent developers at large nor independently validate the edits. \\\addlinespace[3pt]
\surveyDatasetDate{SWE-Next}{2026.03}{\cite{r186}} &
SWE-Next shares dependency environments across commits from the same repository and quarter while restoring the source snapshot for each task. The study reports 2,308 tasks with 3,693 trajectories selected from 8,454 runs. &
The selection includes both clean successes and recoveries. A passing final test can follow several failed attempts and revisions. \\\addlinespace[3pt]
\surveyDatasetDate{Nemotron-\allowbreak{}SFT-\allowbreak{}SWE-\allowbreak{}v2}{2026.03}{\cite{r640}} &
The release combines 46,278 OpenHands trajectories with 209,976 agentless examples for localization, repair, and test generation. &
The 256,254 records include both kinds of supervision. A ranked file list or a patch edit is a local target, not a full interaction. \\\addlinespace[3pt]
\surveyDatasetDate{SWE-Zero}{2026.04}{\cite{r189}} &
Agents read and edit project files without executing the code. The authors exclude empty patches, test edits and other invalid runs. They retain two traces per task for about 150,000 tasks, giving 300,000 traces in total. &
Static traces preserve search and editing decisions. A well-formed, nonempty patch gives no test result. \\\addlinespace[3pt]
\surveyDatasetDate{SWE-Hero}{2026.04}{\cite{r189}} &
The authors select about 13,500 containerized instances from the same task pool and verify the environments using reference patches. Agents can run tests. About 13,200 trajectories remain after filtering. &
Unlike SWE-Zero, these records show how agents respond to execution feedback. Inclusion does not require the proposed patch to resolve the issue. \\\addlinespace[3pt]
\surveyDatasetDate{SWE-chat}{2026.04}{\cite{r190}} &
SWE-chat links session checkpoints that developers opt to share to Git commits, checks redistribution rights, and removes personal information. It compares the parent commit, intermediate edits, and the final commit. &
The comparison distinguishes retained edits from those rewritten or deleted by developers. Retention measures adoption rather than functional correctness. \\\addlinespace[3pt]
\surveyDatasetDate{Swival Security-\allowbreak{}Audits Traces}{2026.04}{\cite{r191}} &
The release collects Swival sessions from security reviews of open-source software. Each trace documents an agent conversation. &
The card documents review activity rather than independent confirmation of every finding. Session counts therefore do not measure confirmed issues. \\\addlinespace[3pt]
\surveyDatasetDate{Nemotron-\allowbreak{}SFT-\allowbreak{}SWE-\allowbreak{}v3}{2026.05}{\cite{r641}} &
NVIDIA reports 237,970 records across frameworks such as OpenHands, SWE-agent and mini-SWE-agent. &
Tool interfaces and message formats vary across frameworks. Compare lengths only after defining an action consistently. \\\addlinespace[3pt]
\surveyDatasetDate{SWE-\allowbreak{}Review-\allowbreak{}Traj}{2026.05}{\cite{r192,r642}} &
Reviewers assess 14,156 candidate pull requests generated from SWE-rebench issues. Comparing each decision with the patch's test outcome leaves 8,914 trajectories with correct decisions. &
A correct decision accepts a working patch or requests changes to an unsuccessful one. Diagnosis quality and the usefulness of revision advice require separate checks. \\\addlinespace[3pt]
\surveyDatasetDate{Open-\allowbreak{}SWE-\allowbreak{}Traces}{2026.06}{\cite{r194}} &
The original study covers nine languages and two agent frameworks. The later v2.0 configuration spans five frameworks. The public index~\cite{r626} lists 151,219, 263,226, 235,391, and 489,109 rows for v1.0, v1.1, v1.2, and v2.0, respectively. &
The 1,138,945 rows sum all four configurations without deduplication across versions. The \texttt{resolved} field distinguishes success (1), failure (0), and a missing result ($-1$). \\\addlinespace[3pt]
\surveyDatasetDate{Scale-SWE Distilled DeepSeek-\allowbreak{}v4-\allowbreak{}Pro 41K}{2026.06}{\cite{r184,r643}} &
The authors sample about 41,000 solutions with trajectories by running DeepSeek-v4-Pro-High on tasks already in Scale-SWE. &
The 41,000 trajectories use a different teacher from the earlier collection of about 71,000 DeepSeek-V3.2 trajectories. Both numbers count runs, not upstream tasks. \\\addlinespace[3pt]
\surveyDatasetDate{DeNovoSWE}{2026.06}{\cite{r195}} &
Agents implement a system in an empty repository from a specification derived from the original interfaces and components. The solver cannot see the original source or acceptance tests. The collection contains 4,818 tasks. &
The required fraction of tests passed drops from 0.90 to 0.60 as difficulty increases, retaining partial solutions to harder tasks. \\\addlinespace[3pt]
\surveyDatasetDate{Fable-\allowbreak{}5-\allowbreak{}Premium (saidutta69)}{2026.07}{\cite{r196}} &
The first release provides 12,730 records in two formats: chat messages and native agent traces. &
Both formats represent the same collection. Cleaning and format checks do not substitute for executing the code. \\\addlinespace[3pt]
\surveyDatasetDate{MindForge}{2026.07}{\cite{r197}} &
Agents infer requirements by running reference programs without access to their source, then design and implement replacements. Across 562 programs, 973 of 1,001 trajectories fit the 256K-token SFT window. &
The reference supplies observable behavior. Analyses of exploration and design should distinguish the collected trajectories from those used for training. \\\addlinespace[3pt]
\surveyDatasetDate{LegoFlow-SWE}{2026.08}{\cite{r198}} &
Two prompt variants share 5,000 task IDs across eight languages. On the original prompts, GLM-5.2 generated 4,753 trajectories with OpenHands SDK and 5,014 with OpenCode, with 1,350 and 1,430 positive rewards respectively. All 9,767 trajectories are released. &
The 2,780 positive rewards count passing attempts rather than unique tasks solved. A reward of 0 covers both test failures and missing verifier scores. \\\addlinespace[3pt]
\surveyDatasetDate{Nemotron-\allowbreak{}SFT-\allowbreak{}SWE-\allowbreak{}v3.\allowbreak{}5}{2026.08}{\cite{r199}} &
The release contains 5,115 trajectory records collected with OpenCode. The tasks require coordinated changes across files and artifacts, including source code, tests, documentation, and configuration. &
The OpenCode tasks expose dependencies across artifacts. The dataset card does not establish that the records are a filtered subset of v3 or provide regression-test evidence for every change. \\\addlinespace[3pt]
\surveyDatasetDate{LegoReview\allowbreak{}-\allowbreak{}Traj}{2026.09}{\cite{r200,r644}} &
The collection reconstructs initial and approved pull request snapshots. Of 154,412 teacher trajectories, 59,338 qualify for training: 45,775 on defect tasks and 13,563 on clean tasks. &
Defect reviews are checked against individual findings supported by the history. Clean reviews must accept the change without raising high-priority findings. Both contribute training examples. \\\addlinespace[3pt]
\surveyDatasetDate{COMP-TRAJ}{2026.11}{\cite{r201}} &
COMP-SYNTH masks the bodies of test-covered functions from three repository sources. The model revises its completions using test feedback. Failed attempts receive diagnostic annotations. &
Summing Table 3 of the paper, 272,549 of 453,680 function tasks passed their associated tests within 20 attempts. The count refers to tasks, not test executions. \\\addlinespace[3pt]
\surveyDatasetDate{SWE-at-Scale Trajectories}{2026.12}{\cite{r202}} &
Sampled from SWE-at-Scale, the release contains 3,018 repair trajectories across 77 repositories whose patches passed both F2P and P2P checks, split into 2,723 training and 295 validation trajectories with repositories disjoint across splits. &
All 3,018 trajectories carry language labels, while 2,770 carry error-type labels. Error-type shares therefore use the smaller denominator, and one trajectory can carry multiple error labels. \\
\surveyTableEndGuard
\end{longtable}\endgroup

In Table 16, what a label proves depends on the check that produced it. The same candidate patch can receive opposite verdicts under different checks. Under SERA's line-level recall~\cite{r182}, reproducing every reference edit gives a recall of 1 even if an extra edit breaks regression tests. Conversely, a different correct implementation can pass F2P and P2P tests with little textual overlap. Code review must separate verdicts from explanations, because a reviewer may reject a faulty patch for the wrong reason~\cite{r192}. Code retention in real developer sessions measures user adoption rather than functional correctness~\cite{r190}. Controlled mid-training ablations show the incremental gain of adding interactive trajectories on top of non-interactive code data. At a fixed 100-billion-token mid-training budget followed by identical full SFT, Singhal et al.~\cite[Table~2]{r630} found that adding agentic traces to native repository, pull-request, and build-log corpora raised Nemotron 3.5 Lightning's SWE-bench Verified pass@1 from 60.5\% to 63.5\%. On Qwen3-8B-Base with an identical SFT stage, COMP-TRAJ~\cite[Table~5]{r201} raised pass@1 from 29.2\% (SFT only) to 33.5\% (static function completion mid-training), 36.9\% (successful execution-feedback trajectories), and 38.4\% (adding diagnosis-augmented failures). At larger scale, frontier recipes similarly pair the execution-trace and offline commit or pull-request corpora in Tables 11b-11c with live containerized trajectories from Table 16: CWM~\cite{r653} combines Python execution traces, pull-request diffs, and Docker agent rollouts, while daVinci-Dev~\cite{r655} collects about 74,000 live trajectories containing 3.1B raw tokens. Upsampling successful traces gives 4.5B tokens of exposure alongside 68.6B PR tokens, for 73.1B mid-training tokens in total. The authors report higher SWE-bench Verified scores than Kimi-Dev~\cite{r654} with a smaller mid-training budget. This comparison does not isolate the effect of the live traces. Qwen3-Coder-Next~\cite{r656} also trains on repository and PR data.

Sampling and filtering choices strongly affect both coverage and how failed runs contribute to training. Holding the SFT budget at 500 function-localization trajectories, Hybrid-Gym~\cite[Fig.~4]{r634} showed that sampling one trace per repository yielded higher SWE-bench resolution than drawing all 500 from seven large repositories. Because containerization excludes many long-tail repositories, SWE-rebench V2~\cite{r633} relaxes star and issue thresholds for scarce programming languages, while Youtu-LLM~\cite{r619} builds statically verifiable localization and refactoring tasks where runnable images are unavailable. After sampling, keeping only successes gives more weight to easy tasks. In SWE-Gym's 7B experiments~\cite{r169}, capping successes at two per instance reduced the training set from 172 to 62 trajectories while maintaining SWE-bench Lite resolution at 9.7\% versus 9.3\% uncapped. For failed runs, Mini-Coder distillation~\cite{r625} achieved stronger downstream performance when training on all traces even though only about 20\% were correct. Keeping the failures also increased the training set, so the comparison does not isolate their value at a fixed token budget. In mid-training, Youtu-LLM~\cite[Fig.~6]{r619} branches one evaluated alternative from the prefix before the first critical edit or test in a failed trace. In an RL ablation on SWE-bench Verified holding retry budgets and evaluation feedback constant, FC-SWE~\cite[Table~2]{r636} showed that withholding the failed patch, verifier feedback, and prior history from the second training attempt reduced conditional recovery from 19.0\% to 12.6\%. These results favor balancing coverage across repositories, languages, and difficulty while turning diagnosed failures into structured recovery data rather than imitating raw failed paths.

\subsubsection{Terminal and Command Line Agents}\label{sec:2.3.2}

A terminal trajectory takes one stateful task execution as its unit, rather than an isolated command or a finished script. The initial container and prompt set what the agent can observe, commands and arguments record its actions, and stdout, stderr, and later inspections record their effects. A failed file read may come from a wrong path or missing permissions. Only the follow-up checks, edits, and retries show how the agent tells the two apart. Some releases also store task plans, final-state test outcomes, or repeated attempts on the same task, keeping planning and recovery supervision traceable.

\paragraph{Timeline and environment sources of terminal trajectory datasets}\label{sec:2.3.2.1}

Terminal trajectory work has moved from adapting existing code and Q\&A benchmarks into containers toward scalable executable environments and controlled multi-teacher sampling (Figure 30). Between September and December 2025, early releases ported Q\&A, competition, and command benchmarks into sandboxes using Terminus-2, including the MLFoundations~\cite{r203,r204,r205,r206} and DCAgent~\cite{r179,r207,r208,r209} collections and OpenThoughts-Agent-v1-SFT~\cite{r210}. In the first half of 2026, work shifted toward scalable environment construction and data recipes. Nemotron-Terminal-Corpus~\cite{r211}, TerminalTraj~\cite{r212}, LiteCoder-Terminal-SFT~\cite{r213}, TMax-SFT~\cite{r217}, and OpenThoughts-Agent-SFT-100K~\cite{r218} expanded the task pool by adapting templates, building Docker images or synthesizing skills. Nemotron-SFT-OpenCode-v1~\cite{r188} tested CLI instruction adherence and dynamic skill loading, and Terminal-Lego~\cite{r215,r216,r645} introduced controlled multi-teacher comparisons on one verified pool. In October and November 2026, TerminalHorizon-3K~\cite{r219}, Open-Athena's GLM-5.3 TMax \& SWE-smith $k=8$ traces~\cite{r220}, and MiMo Dual-Harness SFT (dyyyyyyyy)~\cite{r221} focused on multi-stage dependencies, repeated sampling on the same task, and dual-harness comparisons. The timeline groups the 22 representative resources in Table 17 into three design tracks: adapted benchmarks, scalable environment suites, and matched-teacher, long-horizon, or dual-harness collections. Listed months show chronological order.

\begin{figure}[htb]
\centering
\surveypicture{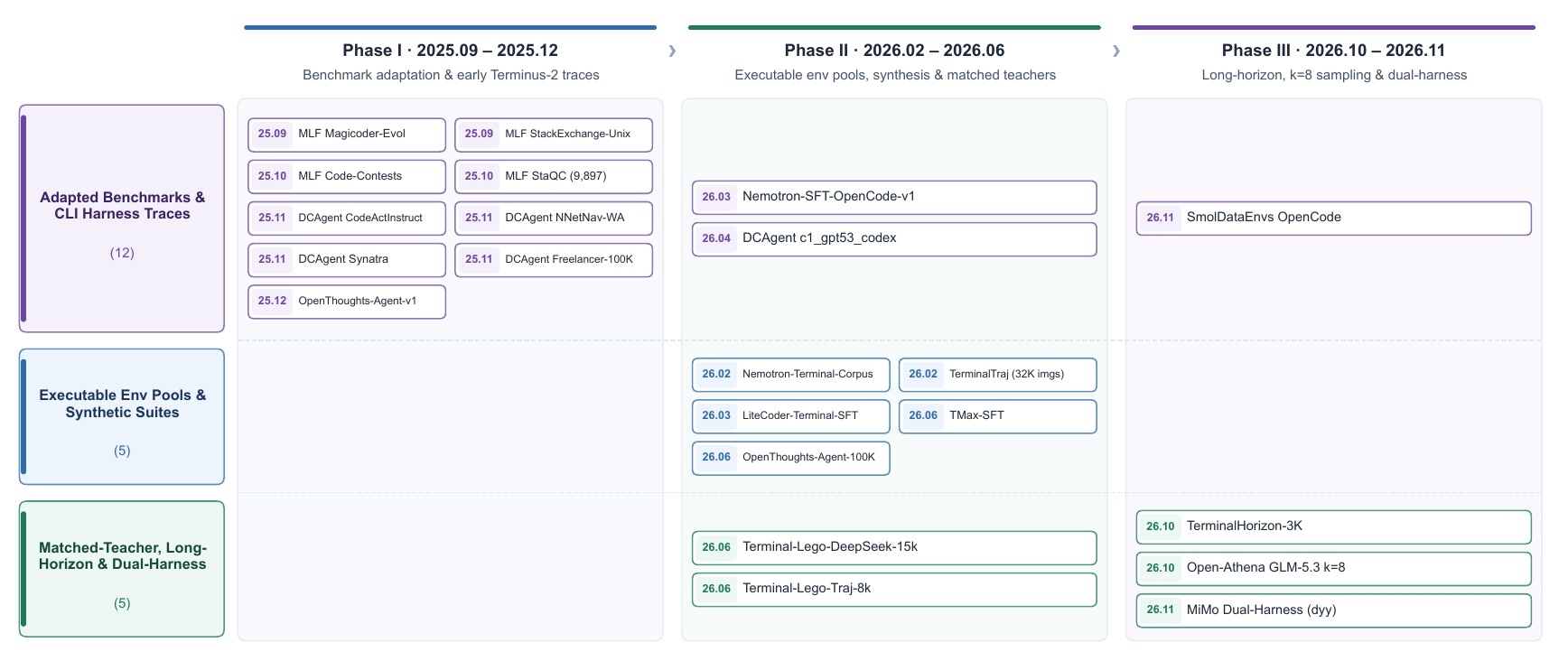}
\surveyfigcaption{Figure 30}{Timeline of terminal and command-line agent datasets.}
\end{figure}

\FloatBarrier

Comparisons across terminal corpora must separate environment reuse, sampling intersections, and distinct data recipes (Figure 31).

\begin{figure}[!htb]
\centering
\surveypicture{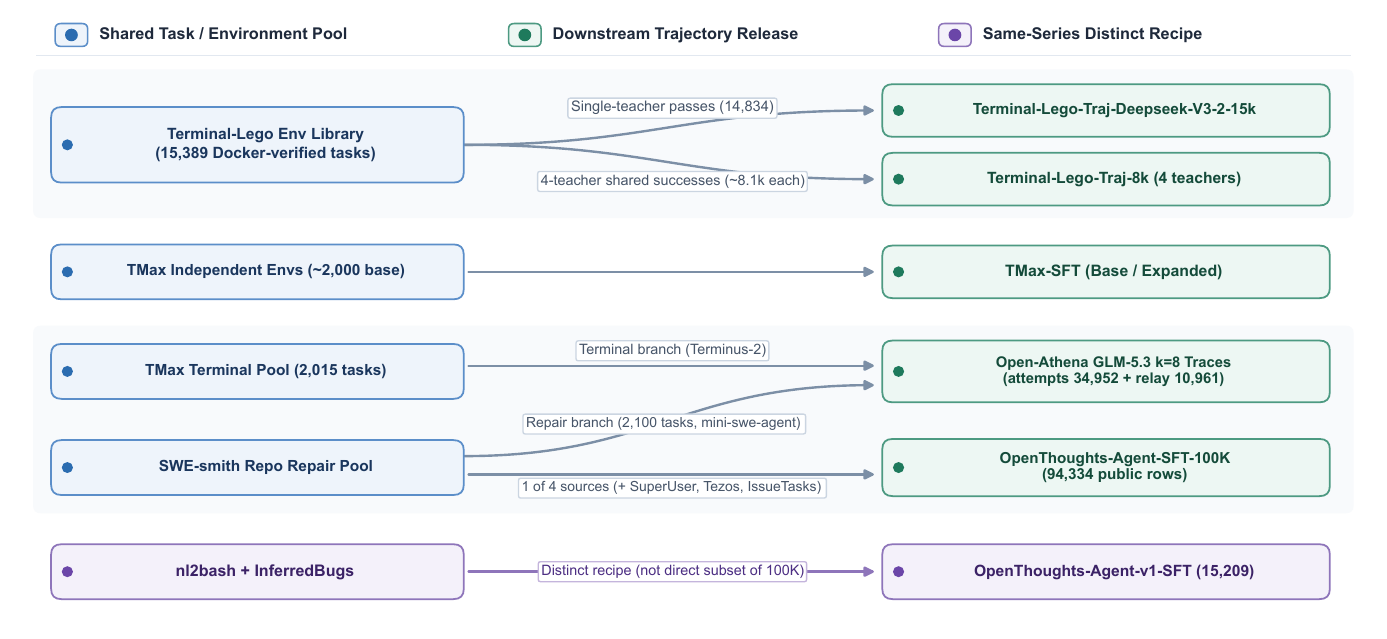}
\surveyfigcaption{Figure 31}{Documented cross-source relationships among terminal trajectory datasets.}
\end{figure}

Both Terminal-Lego releases draw from the same 15,389 Docker-verified tasks~\cite{r645}. The 15k release collects DeepSeek-V3.2 successes (14,834 public rows)~\cite{r215}, whereas the 8k release restricts to tasks solved by all four teachers (about 8.1k per teacher and 33,218 total public rows)~\cite{r216}. The 8k set is a matched intersection rather than a subset filtered from the 15k traces. TMax-SFT~\cite{r217} uses about 2,000 independent base environments, whereas Open-Athena's $k=8$ trace release~\cite{r220} re-runs GLM-5.3 across TMax (2,015 tasks) and SWE-smith (2,100 tasks) rather than reusing TMax-SFT traces. OpenThoughts-Agent-v1-SFT~\cite{r210} builds on nl2bash and InferredBugs, whereas the 100K release~\cite{r218} switches to four different task sources (SWE-smith, StackExchange-SuperUser, StackExchange-Tezos, and IssueTasks) rather than simply expanding v1. Arrows indicate reuse of task or environment pools. Sharing an execution harness such as Terminus-2 or Harbor does not imply sample inheritance.

\FloatBarrier
\paragraph{From task construction to pre-sampling checks in terminal pipelines}\label{sec:2.3.2.2}

A bootable container is not enough: Figure 32 separates environment checks from checks on the task outcome.

\begin{figure}[htb]
\centering
\surveypicture{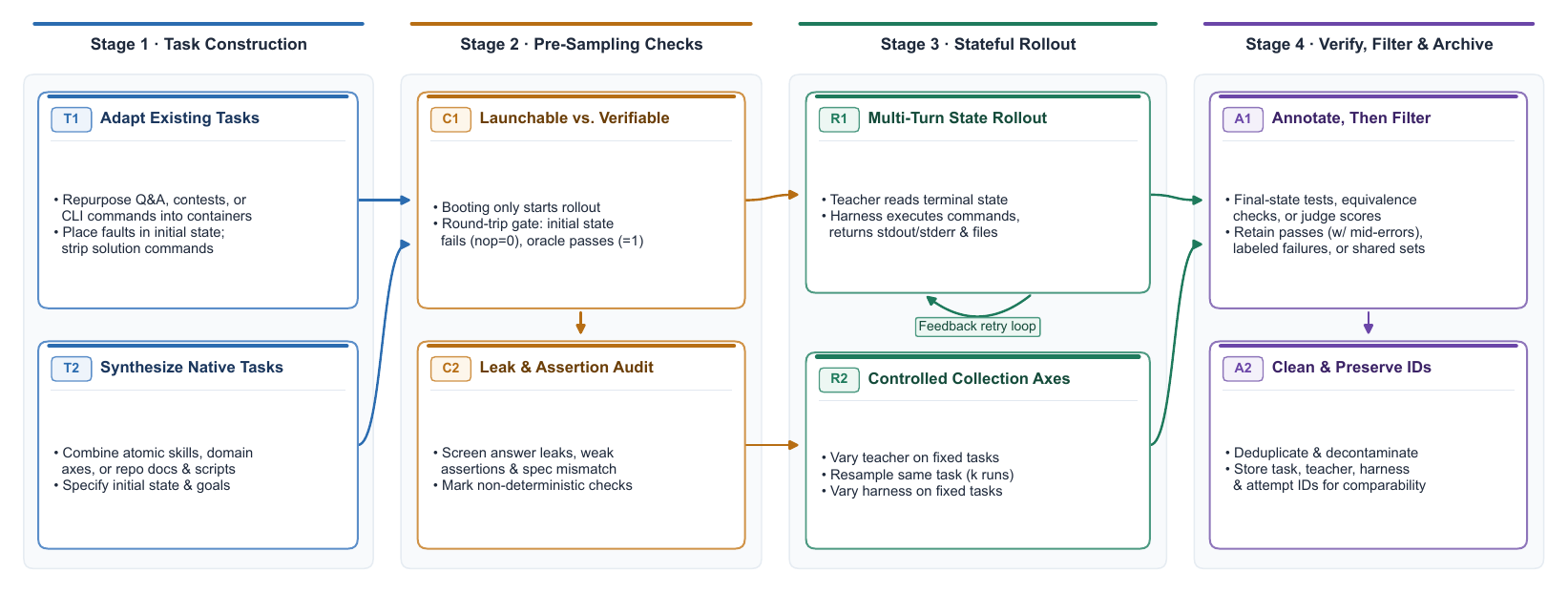}
\surveyfigcaption{Figure 32}{Terminal tasks, execution and archiving.}
\end{figure}

\textbf{Task construction and sandboxing.} Terminal tasks come from adaptation or native synthesis. Adaptation ports existing Q\&A posts, coding contests, or CLI commands into containers with explicit inputs, dependencies, and acceptance tests. Native synthesis builds tasks from atomic skill combinations, domain constraints, or repository docs and scripts. Both routes must define the initial visible state, modifiable targets, and completion checks. When turning a system-administration post into a task, the fault belongs in the initial container and the fix belongs in the state test, not in the prompt.

\textbf{Pre-sampling validation and auditing.} A booting container only shows that interaction can start. It does not confirm that a valid solution exists or that the verifier works. Where reference solutions and deterministic tests exist, round-trip checks verify that the untouched state fails (\texttt{nop=0}) and that the reference solution passes (\texttt{oracle=1}). Builders also audit for answer leaks, mismatches between instructions and tests, and weak assertions~\cite{r217,r645}. Without deterministic tests, label each rollout as judge-reviewed or unverified.

\textbf{Stateful multi-turn rollout.} A teacher model chooses commands from the current terminal state while the harness runs them and returns stdout, stderr, and filesystem or process updates. Keeping this alternating record shows how later outputs overturn earlier assumptions. Collection designs vary along three separate dimensions: changing teachers on fixed tasks to compare policies, resampling one teacher $k$ times to expand path coverage, or changing harnesses on fixed tasks to isolate tool interfaces. Each design answers a different question.

\textbf{Outcome annotation, filtering, and archiving.} Outcomes come from final-state tests over files, processes, or services, equivalence checks, or model judges. Inclusion depends on the research goal. Retaining passing traces with intermediate errors supports recovery demonstrations, keeping labeled failures exposes difficult states, and restricting to a shared task set supports cross-teacher comparison. Before release, builders remove malformed outputs, duplicates, answer leaks, and benchmark overlaps. Keeping task, teacher, harness, and attempt identifiers separates additional tasks from additional attempts on the same task.

\paragraph{Comparing terminal datasets by construction and verification}\label{sec:2.3.2.3}

Table 17 follows the order of Figure 30 across 22 representative terminal and CLI agent resources, spanning adapted benchmarks, scalable container suites, and multi-teacher, long-horizon, or dual-harness trajectory releases. Counts separate independent task environments, public rows, and filtered training subsets.

\begingroup\surveyTableType
\setlength{\SurveyColSpace}{\dimexpr\linewidth-4\tabcolsep\relax}
\renewcommand{\arraystretch}{1.13}
\begin{longtable}{@{}>{\RaggedRight\arraybackslash}p{0.2\SurveyColSpace}>{\RaggedRight\arraybackslash}p{0.45\SurveyColSpace}>{\RaggedRight\arraybackslash}p{0.35\SurveyColSpace}@{}}
\surveyTableTitle{Table 17}{Construction and verification of terminal and command-line agent datasets}\\[3pt]
\toprule
\rowcolor{surveytablehead}
\textbf{Dataset / date} &
\textbf{Task sources and construction} &
\textbf{What the evidence establishes} \\
\midrule\endfirsthead
\surveyTableContinuation{Table 17}{Construction and verification of terminal and command-line agent datasets}\\[2pt]
\toprule
\rowcolor{surveytablehead}
\textbf{Dataset / date} &
\textbf{Task sources and construction} &
\textbf{What the evidence establishes} \\
\midrule\endhead
\midrule\endfoot
\bottomrule\endlastfoot
\surveyDatasetDate{MLFoundations Magicoder-\allowbreak{}Evol Terminus-2 Traces}{2025.09}{\cite{r203}} &
The pipeline adapts single-turn code instructions from Magicoder-Evol-Instruct-110K into containerized tasks with explicit file deliverables, sampled via Terminus-2 (9,982 public training rows). &
The solver cannot see the reference solution. Task tests determine which traces pass, preserving diagnostic and revision steps absent from static code answers. \\\addlinespace[3pt]
\surveyDatasetDate{MLFoundations StackExchange-\allowbreak{}Unix Terminus-2 Traces}{2025.09}{\cite{r204}} &
The builders select container-reproducible Unix \& Linux Q\&A tasks, pre-set faulty files, directories, or processes, and strip solution commands from prompts (9,987 public training rows). &
Final files, exit codes and system state determine correctness rather than the precise sequence of commands. Different CLI solutions can pass, but posts tied to specific hardware are excluded. \\\addlinespace[3pt]
\surveyDatasetDate{MLFoundations Code-\allowbreak{}Contests Terminus-2 Traces}{2025.10}{\cite{r205}} &
The collection turns CodeContests I/O cases into containerized write, compile, test, and debug sessions and rechecks completion in the scaffold. The public split lists 10,000 training rows. &
Original judges label final outcomes while the trace records iterative debugging and edge-case checks unavailable from a submitted answer alone. \\\addlinespace[3pt]
\surveyDatasetDate{MLFoundations StaQC Terminus-2 Traces}{2025.10}{\cite{r206}} &
The pipeline converts Stack Overflow StaQC Python and data-processing Q\&A pairs into file-output tasks, capturing slow command outputs via keystrokes, waits, and polling across 9,897 records. &
Waiting and polling prevent early screen reads from labeling slow commands as empty output. Run and trial identifiers preserve execution and correction order. \\\addlinespace[3pt]
\surveyDatasetDate{DCAgent CodeActInstruct Terminus-2 Traces}{2025.11}{\cite{r207}} &
The release extracts high-level goals from CodeActInstruct, drops original Python replies and preset tool calls, and re-executes tasks in Linux containers (9,996 public training rows). &
Fresh execution avoids inheriting Python-interpreter assumptions. For open-ended tasks without unit tests, trajectory length or valid syntax alone does not verify that the task was completed. \\\addlinespace[3pt]
\surveyDatasetDate{DCAgent NNetNav-WA Terminus-2 Traces}{2025.11}{\cite{r208}} &
The pipeline ports task descriptions discovered by NNetNav-WA on WebArena into Terminus-2 sandboxes and resamples interactions (6,004 public training rows). &
Web actions and CLI actions are not equivalent. Because open-ended tasks often lack unique patches, external judges rather than self-reported completion are required. \\\addlinespace[3pt]
\surveyDatasetDate{DCAgent Synatra Terminus-2 Traces}{2025.11}{\cite{r209}} &
The builders convert tutorial-derived Synatra goals into sandboxed tasks with completed setup prerequisites and collect 9,998 public training rows. &
Post-execution state tests, verification logs, and error-recovery turns add executable supervision missing from static tutorials. \\\addlinespace[3pt]
\surveyDatasetDate{DCAgent Freelancer-\allowbreak{}Projects-\allowbreak{}100K Traces}{2025.11}{\cite{r179}} &
Collected under the Terminus-2 Linux command-line harness, the training split contains 97,024 shell-command traces linking conversations to tasks, agents, models, episodes, and run identifiers. &
The Terminus-2 metadata identifies the task, trial and run for each trace. The data card gives no single acceptance test shared by all deliverables. \\\addlinespace[3pt]
\surveyDatasetDate{OpenThoughts-\allowbreak{}Agent-\allowbreak{}v1-\allowbreak{}SFT}{2025.12}{\cite{r210}} &
The release pairs nl2bash command composition with InferredBugs C\# and Java repair under a 64K-context, 32-turn budget (15,209 public training rows). &
Unstable or slow containers are removed, but deterministic verifiers are not required on every task. This trades strict final-state testing for broader source coverage. \\\addlinespace[3pt]
\surveyDatasetDate{Nemotron-\allowbreak{}Terminal-\allowbreak{}Corpus}{2026.02}{\cite{r211}} &
Terminal-Task-Gen combines benchmark adaptation (math, code, SWE) with native synthesis (seed rewrites or 3-5 atomic skills) using domain-specific container images prepared in advance. &
The authors compare unfiltered, complete-only, and success-only filtering after cleaning and deduplication. Tasks without tests must stay separate from test failures so recovery traces are not dropped silently. \\\addlinespace[3pt]
\surveyDatasetDate{TerminalTraj}{2026.02}{\cite{r212}} &
The pipeline screens repositories by license, build config, and lightweight scoring (lifting Docker build success from 9\% to 17\%) to build 32,325 images across eight languages, sampling 4 rollouts per task. &
Outcome validation retains 50,733 verified trajectories. Checking final environment states accepts alternative valid command sequences while rejecting runs that miss the target state. \\\addlinespace[3pt]
\surveyDatasetDate{LiteCoder-\allowbreak{}Terminal-\allowbreak{}SFT}{2026.03}{\cite{r213}} &
The authors synthesize executable terminal tasks across 10 domains without relying on external repositories, collecting 11,255 expert trajectories across Terminus-2, OpenHands, and Claude Code and releasing a further 602 environments for RL. &
Sampling across multiple scaffolds separates problem solving from a single tool format. Review of error adjustments and decontamination screen out accidental passes and benchmark overlap. \\\addlinespace[3pt]
\surveyDatasetDate{Nemotron-\allowbreak{}SFT-\allowbreak{}OpenCode-\allowbreak{}v1}{2026.03}{\cite{r188}} &
Built for the OpenCode CLI framework, the release pairs requests with and without an \texttt{AGENTS.md} file across general, \texttt{bash\_only\_tool}, \texttt{agent\_skills}, and clarification-question splits, using Qwen3-Coder-480B to generate the traces. &
Controlled CLI splits separate adherence to project instructions from bash-only tool use, dynamic skill loading, and clarification behavior. Simulated replies are not observed user feedback. \\\addlinespace[3pt]
\surveyDatasetDate{DCAgent c1\_\allowbreak{}gpt53\_\allowbreak{}codex}{2026.04}{\cite{r214}} &
The c1 subset of OpenThoughts-Agent names GPT-5.3-Codex as its teacher and contains 9,868 publicly released training records. &
Explicit teacher and recipe labels separate teacher changes from task-source changes. Without a dedicated technical report, project-wide defaults should not be treated as verified subset-specific changes. \\\addlinespace[3pt]
\surveyDatasetDate{Terminal-\allowbreak{}Lego-\allowbreak{}Traj-\allowbreak{}Deepseek-\allowbreak{}V3-\allowbreak{}2-\allowbreak{}15k}{2026.06}{\cite{r215,r645}} &
The authors convert StackOverflow Q\&A into 15,389 Docker round-trip verified tasks (initial state fails, reference solution passes). DeepSeek-V3.2 rollouts yield 14,834 public trajectories. &
The authors call the inspect, act and verify cycle Environment-Grounded Supervision (EGS). A round-trip check excludes tasks already solved before the first action. \\\addlinespace[3pt]
\surveyDatasetDate{Terminal-\allowbreak{}Lego-\allowbreak{}Traj-\allowbreak{}8k}{2026.06}{\cite{r216,r645}} &
Four teachers run on the same 15,389-task pool under Terminus-2, retaining the shared-success intersection (about 8.1k per teacher and 33,218 total public rows). &
Holding tasks and harness fixed isolates trajectory teachability, tracked via Target Observation Ratio (TOR). Findings apply only to the shared-success subset. \\\addlinespace[3pt]
\surveyDatasetDate{TMax-SFT}{2026.06}{\cite{r217}} &
The authors synthesize tasks across six configuration axes (role, language, task and command complexity, fixtures, and verifier types), covering about 2,000 independent base environments as well as Tmax-13k and the expanded mixtures. &
Before sampling, the authors check for answer leaks, mismatches between instructions and tests, and weak assertions. Report traces for base environments and multi-source expansions separately. \\\addlinespace[3pt]
\surveyDatasetDate{OpenThoughts-\allowbreak{}Agent-\allowbreak{}SFT-\allowbreak{}100K}{2026.06}{\cite{r218}} &
After testing 95 task sources, the team selects a four-source mix (SWE-smith, StackExchange-SuperUser, StackExchange-Tezos, and IssueTasks) and releases 94,334 public training rows. &
The mix balances repo repair with system administration while filtering timeouts, nested runs, and short traces. Teacher benchmark rank does not directly predict student SFT gain. \\\addlinespace[3pt]
\surveyDatasetDate{TerminalHorizon-\allowbreak{}3K}{2026.10}{\cite{r219}} &
The pipeline uses 5 categories (27 long-horizon patterns), runs independent trial agents to catch shortcut tasks, and chains stage-dependent requirements. Two rollouts across 1,535 environments yield 2,852 verified trajectories (mean 52.8 turns). &
Environment count, attempt count, and retained traces answer different questions. Real long-horizon supervision comes from cross-stage state dependencies rather than chaining unrelated subtasks. \\\addlinespace[3pt]
\surveyDatasetDate{Open-Athena GLM-5.3 TMax \& SWE-smith k=8 Traces}{2026.10}{\cite{r220}} &
Released by Open-Athena for the Marin SFT shootout, GLM-5.3 runs in Harbor sandboxes on TMax (2,015 tasks, Terminus-2) and SWE-smith (2,100 tasks, mini-swe-agent). The release provides plain 8-attempt \texttt{attempts} (34,952 rows) and student-handover \texttt{relay} (10,961 rows), totaling 45,913 rows. &
Repeated sampling distinguishes reproducible fixes from chance successes. Report counts and domain differences separately: the two branches use different harnesses, and \texttt{attempts} and \texttt{relay} generate runs differently. \\\addlinespace[3pt]
\surveyDatasetDate{MiMo Dual-Harness SFT (dyyyyyyyy)}{2026.11}{\cite{r221}} &
DeepSeek-V4-Flash-0731 runs under both mini-swe-agent and Claude Code (here Claude Code is the harness, not an Anthropic model). The release contains 2,711 conversations (including 92 subagent logs) from 2,619 successful trials over 1,754 distinct tasks. &
Running one model under two harnesses separates transferable solving steps from harness formatting. The release keeps successful trials only, and conversation count exceeds unique tasks. \\\addlinespace[3pt]
\surveyDatasetDate{SmolDataEnvs OpenCode Traces}{2026.11}{\cite{r222}} &
Qwen3.5-397B-A17B solves SmolDataEnvs data-analysis tasks through OpenCode, split by underlying Kaggle dataset. The \texttt{full} config releases 2,307 solved tasks (2,238 trained on), alongside \texttt{500} and \texttt{1k} subsets. &
Splitting by underlying table prevents leakage across paraphrased prompts. Released rows (2,307) should stay separate from trained rows (2,238), with numerical or symbolic checks on the answers. \\
\surveyTableEndGuard
\end{longtable}\endgroup

The releases in Table 17 target three distinct goals: task supply, trajectory volume, and cross-teacher comparability. TerminalTraj~\cite{r212} enlarges independent task supply by scaling container builds. Open-Athena's $k=8$ trace release~\cite{r220} multiplies attempts ($k=8$) and relay handovers on fixed pools. Terminal-Lego 8k~\cite{r216,r645} narrows to a four-teacher shared-success intersection to control for task difficulty. Passing attempts over total attempts measure per-run reliability, whereas tasks solved at least once measure task coverage under a fixed sampling budget. A shared-success subset isolates style differences but cannot estimate either rate on the full pool. Terminal-Lego~\cite{r645} also shows that the highest-scoring standalone teacher does not necessarily produce the most teachable trajectories for student SFT. Grounded pre- and post-action observations therefore matter beyond final pass rate alone.

\subsubsection{Deep Research and Web Search}\label{sec:2.3.3}

A deep-research trajectory links a task to successive retrieval decisions and the evidence returned at each step. An empty search, conflicting accounts, or an unresolved entity can motivate a revised query, while different paths can still reach the same answer. Factual tasks often end in a short verifiable answer, whereas open-ended investigations may require a report with passage-level or section-level citations. Keeping source identifiers, event order, and boundaries between actions and observations makes query revision and evidence integration observable.

\paragraph{Timeline and dependencies of deep-research data}\label{sec:2.3.3.1}

Deep-research data did not move in one direction from short QA to long reports. Work branched along three lines: multi-hop task synthesis, report and browser workflows, and search-behavior modeling (Figure 33).

\begin{figure}[!htb]
\centering
\surveypicture{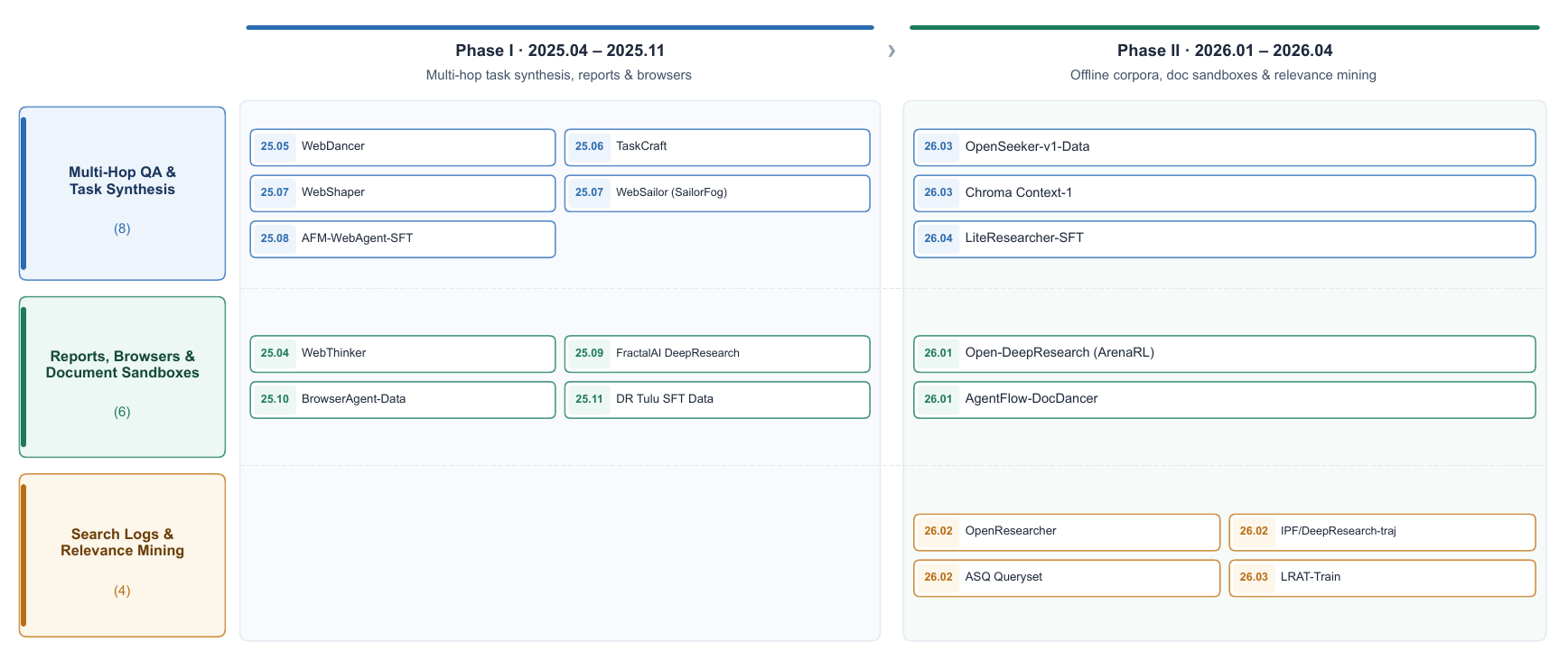}
\surveyfigcaption{Figure 33}{Timeline of deep-research and web-search trajectory datasets.}
\end{figure}

In April 2025, WebThinker~\cite{r581} already covered both short answers and research reports. Over the next few months, WebDancer~\cite{r582}, TaskCraft~\cite{r223}, WebShaper~\cite{r224}, and WebSailor~\cite{r583} focused on building tasks that genuinely require multi-step retrieval through web traversal, atomic task chaining, formal set constraints, and entity obfuscation. Later in 2025, FractalAI DeepResearch-SFT~\cite{r225} and DR Tulu~\cite{r227} studied how retrieved evidence enters cited reports, while BrowserAgent-Data~\cite{r226} moved collection into a real browser. Early 2026 saw further specialization: OpenResearcher~\cite{r230} fixed an offline corpus to compare multiple paths per query, ASQ~\cite{r231} logged native search behavior directly, and LRAT~\cite{r232} extracted document relevance supervision from browsing traces. The timeline groups the 18 trajectory resources in Table 18 into three tracks by design focus.

\FloatBarrier

Figure 34 separates framework reuse, question reuse, and pipeline reuse.

\begin{figure}[!htb]
\centering
\surveypicture{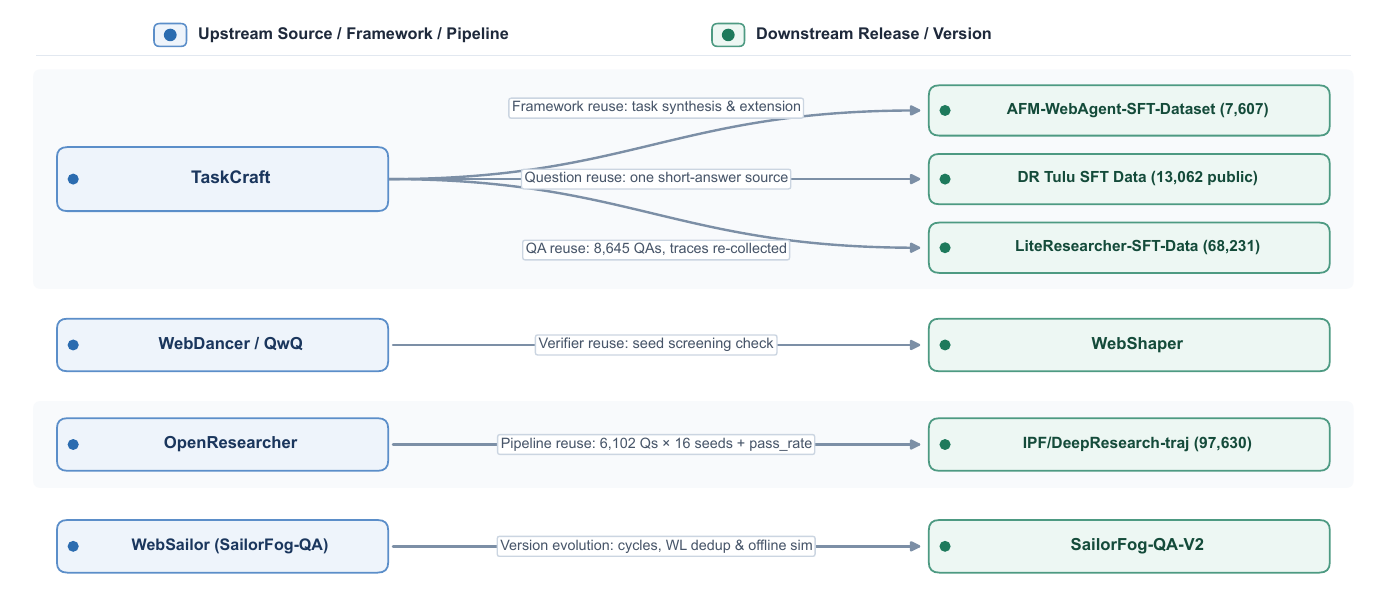}
\surveyfigcaption{Figure 34}{Documented direct dependencies and version links in deep-research data.}
\end{figure}

Three downstream releases connect to TaskCraft~\cite{r223} in different ways. AFM-WebAgent-SFT-Dataset~\cite{r174} adopts TaskCraft's depth and breadth synthesis framework. DR Tulu~\cite{r227} uses TaskCraft as one source of short-answer prompts. LiteResearcher~\cite{r234} takes 8,645 question-answer pairs from TaskCraft, discards the original traces, and re-collects trajectories under a unified tool interface. WebShaper~\cite{r224} uses the WebDancer and QwQ verifier to screen seeds, not to import WebDancer's question bank. IPF/\allowbreak{}DeepResearch-traj~\cite{r584} runs the OpenResearcher~\cite{r230} pipeline on 6,102 queries across 16 seeds and adds correctness and pass-rate labels, so the two releases should not be summed as independent counts. SailorFog-QA-V2 updates WebSailor's original data engine~\cite{r583} with graph cycles, topology deduplication, and an offline simulator. Solid arrows identify what a downstream project reused (framework, questions, verifier, or pipeline). Similar tools or methods alone do not establish a data dependency.

\FloatBarrier
\paragraph{Evidence scoping, interaction logging, and verification}\label{sec:2.3.3.2}

Figure 35 groups deep-research data construction into four stages. A correct answer is not a necessary filter for every kind of search record.

\begin{figure}[htb]
\centering
\surveypicture{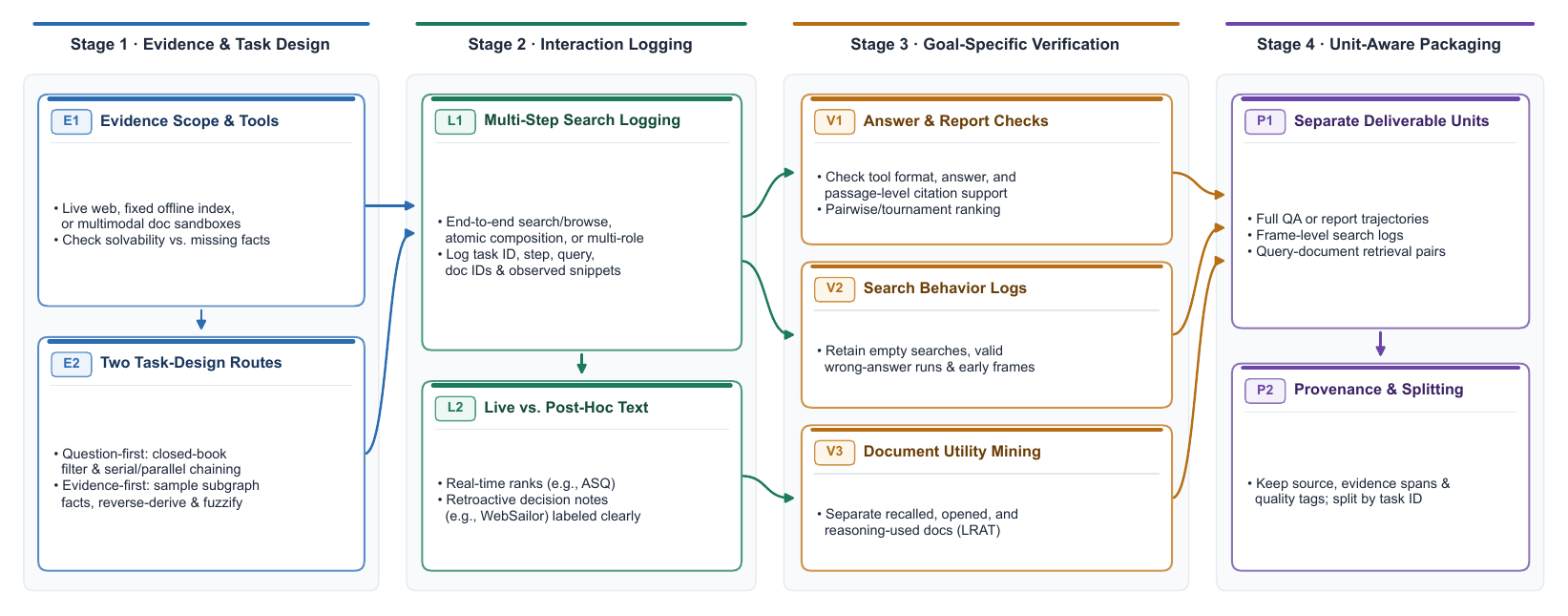}
\surveyfigcaption{Figure 35}{Constructing search and research trajectories.}
\end{figure}

\textbf{Evidence environments and task design.} Live web search supports open retrieval paths, but page contents can change between runs. Fixed offline corpora make replay reproducible when the needed evidence is present. Document sandboxes must make tables, figures, and footnotes addressable alongside body text. Task design works from either end. A question-first pipeline screens existing questions for tool-free solvability and chains subtasks to raise difficulty. An evidence-first pipeline gathers sourced facts across pages or entity subgraphs and derives questions that require combining them. Both routes must separate an unsolved task from an unsolvable one. OpenSeeker~\cite{r233}, for example, checks both closed-book answering and full-subgraph answering to distinguish a broken evidence chain from a difficult but answerable question.

\textbf{Interaction logging and visibility boundaries.} On a given task, builders may collect end-to-end search and browse rollouts, compose verified atomic steps, or serialize multi-role collaborations. A minimal comparable record stores the task identifier, step order, queries or tool actions, and the document identifiers, page states, or text returned at that step. Long traces must separate what the agent saw at decision time from text added later. ASQ~\cite{r231} records document rankings as retrieval happens, whereas WebSailor~\cite{r583} generates concise decision notes retroactively from recorded actions and observations. Only the real-time log records behavior as it occurred.

\textbf{Goal-specific verification and packaging.} When the target is reliable question answering, checks should cover tool syntax, answer accuracy, and passage-level citation support separately. Open reports rely on section-to-source checks or multi-dimensional pairwise ranking~\cite{r228}. When the target is search behavior or document relevance, filtering by final-answer accuracy discards needed observations. OpenResearcher~\cite{r230} keeps valid wrong-answer completions, ASQ~\cite{r231} keeps empty searches and frames before early stops, and LRAT~\cite{r232} distinguishes documents that were retrieved, opened, and actually used in later reasoning. Complete trajectories, frame-level logs, reports, and retrieval pairs should be packaged separately with their generation methods and quality markers. Counts are comparable only within the same unit.

\paragraph{Comparing deep-research datasets by construction and verification}\label{sec:2.3.3.3}

Table 18 follows the order of Figure 33 across 18 deep-research and web-search trajectory releases. Counts refer to trajectories, reports, search frames, or retrieval pairs according to each release's deliverable unit.

\begingroup\surveyTableType
\setlength{\SurveyColSpace}{\dimexpr\linewidth-4\tabcolsep\relax}
\renewcommand{\arraystretch}{1.13}
\begin{longtable}{@{}>{\RaggedRight\arraybackslash}p{0.2\SurveyColSpace}>{\RaggedRight\arraybackslash}p{0.45\SurveyColSpace}>{\RaggedRight\arraybackslash}p{0.35\SurveyColSpace}@{}}
\surveyTableTitle{Table 18}{Construction and verification of deep-research and web-search datasets}\\[3pt]
\toprule
\rowcolor{surveytablehead}
\textbf{Dataset / date} &
\textbf{Task sources and construction} &
\textbf{What the evidence establishes} \\
\midrule\endfirsthead
\surveyTableContinuation{Table 18}{Construction and verification of deep-research and web-search datasets}\\[2pt]
\toprule
\rowcolor{surveytablehead}
\textbf{Dataset / date} &
\textbf{Task sources and construction} &
\textbf{What the evidence establishes} \\
\midrule\endhead
\midrule\endfoot
\bottomrule\endlastfoot
\surveyDatasetDate{WebThinker}{2025.04}{\cite{r581}} &
The pipeline removes complex questions already solved without search, then samples multiple paths per task covering search, clicks, section drafting, outline checks, and full-text editing. &
Candidate selection ranks answer or report quality first and favors shorter traces only when tool counts match and length differs beyond a threshold. This flags redundant search without trading away quality. \\\addlinespace[3pt]
\surveyDatasetDate{WebDancer}{2025.05}{\cite{r582}} &
The authors combine CRAWLQA (top-down link traversal for counting and intersection tasks) with E2HQA (bottom-up entity replacement to deepen hops), recording short and long traces under one search and browse interface. &
Check actions, answers and reasoning against the observed pages. Verification can reject even a correct answer if no observed page supports it. \\\addlinespace[3pt]
\surveyDatasetDate{TaskCraft}{2025.06}{\cite{r223}} &
The workflow builds single-call atomic tasks from web pages, images, and PDFs filtered by tool necessity, then extends depth by chaining outputs into inputs or breadth by merging parallel sub-questions. &
Post-extension checks verify source inclusion, unambiguous substitution, and absence of answer leaks while saving component steps. Composed traces should not be read as single end-to-end rollouts. \\\addlinespace[3pt]
\surveyDatasetDate{WebShaper}{2025.07}{\cite{r224}} &
Formalize constraints through knowledge projections and set operations before writing prompts. Expand only leaf constants on offline Wikipedia graphs and solve each question five times. &
Keeping the formal graph lets errors be traced to specific reasoning nodes, while five-way sampling filters incorrect, hallucinated, and repetitive paths. \\\addlinespace[3pt]
\surveyDatasetDate{WebSailor (SailorFog-QA / V2)}{2025.07}{\cite{r583}} &
The pipeline samples subgraphs around rare entities and obscures dates, numbers, and names. Version 2 adds cycles, Weisfeiler-Leman topology deduplication, noise, and an offline Wikipedia simulator, filtering for over five calls and at most 32k tokens. &
Obfuscation blocks direct proper-noun shortcuts and the simulator reduces reliance on live search. Concise decision notes written backward from actions and observations are retrospective explanations rather than the teacher's original reasoning. \\\addlinespace[3pt]
\surveyDatasetDate{AFM-\allowbreak{}WebAgent-\allowbreak{}SFT-\allowbreak{}Dataset}{2025.08}{\cite{r174}} &
The builders adopt TaskCraft's depth and breadth synthesis with strict superset checks, serialize multi-role Chain-of-Agents planning and execution into one trace, and release 7,607 public training trajectories. &
Eight role tags separate thought, planning, actions, and environment returns, keeping handovers traceable and removing prompts that grow longer without adding search steps of greater difficulty. \\\addlinespace[3pt]
\surveyDatasetDate{FractalAI DeepResearch-\allowbreak{}SFT (Fathom-\allowbreak{}DeepResearch)}{2025.09}{\cite{r225}} &
Starting from 100 curated seeds, Fathom-Search-4B generates about 2,500 open-ended questions. A teacher breaks down sub-questions, assigns evidence from traces, and writes reports with deduplicated trace URLs (2,457 public examples). &
Separating evidence collection from report writing avoids concatenating raw logs chronologically. A valid URL in a chapter still does not prove that the cited page supports the claim. \\\addlinespace[3pt]
\surveyDatasetDate{BrowserAgent-\allowbreak{}Data}{2025.10}{\cite{r226}} &
The agent runs a real browser on a local Wikipedia snapshot using element-ID accessibility trees and 12 atomic actions, with 6-step and 30-step budgets. Among four rollouts per question with mixed outcomes, the release keeps the correct trace with the longest reasoning sequence by step count. &
Real browser traces retain clicking, scrolling, and tab switches that summary APIs hide. Preferring longer correct runs contrasts with WebThinker's preference for shorter paths, showing that step count is not a universal quality metric. \\\addlinespace[3pt]
\surveyDatasetDate{DR Tulu SFT Data}{2025.11}{\cite{r227}} &
The mix pairs long-form prompts screened from OpenScholar and SearchArena with short-answer tasks from TaskCraft and 916 hard browsing questions. About 16,000 examples were built in full, with 13,062 released publicly under license constraints. &
Both short answers and open reports cite passages in support of individual claims. Distinguish the public release from the larger internal mixture. \\\addlinespace[3pt]
\surveyDatasetDate{Open-\allowbreak{}DeepResearch (ArenaRL)}{2026.01}{\cite{r228}} &
The authors hold out 100 expert-selected real test questions from the expanded bilingual prompts. They summarize pages over 2,500 characters long, revise failed traces using feedback and construct baseline trajectories for comparison. &
Tournament-style relative ranking compares seven dimensions with swapped candidate order to reduce position bias, while completion rates expose truncation failures that fluency scores miss. \\\addlinespace[3pt]
\surveyDatasetDate{AgentFlow-\allowbreak{}DocDancer}{2026.01}{\cite{r229}} &
The pipeline converts PDFs into XML outlines with sections, tables, and image captions, explores across pages to derive multi-element questions without page-number cues (including unanswerable items), and re-runs an independent solver to keep about 5,000 traces. &
Charts and footnotes become searchable evidence alongside text. Re-solving from the outline alone checks whether a solver can locate evidence from content rather than relying on author knowledge. \\\addlinespace[3pt]
\surveyDatasetDate{OpenResearcher}{2026.02}{\cite{r230}} &
During index building only, the authors retrieve about 10,000 supporting documents using questions and answers and merge them with 15 million FineWeb documents. Rollouts hide answers, run search, open, and find across 16 random seeds per query, and yield over 97,000 traces. &
The offline corpus balances evidence availability against large-scale distractors. Filtering drops malformed or unfinished runs but retains valid wrong-answer trajectories that record dead ends and query revisions. \\\addlinespace[3pt]
\surveyDatasetDate{IPF/\allowbreak{}DeepResearch-\allowbreak{}traj}{2026.02}{\cite{r584}} &
Running the OpenResearcher pipeline on 6,102 MiroVerse-v0.1 questions across 16 seeds produces 97,630 full trajectories with normalized short answers and semantic or numerical correctness labels. &
Per-question \texttt{pass\_rate} and Pass@k ground difficulty in observed solver performance rather than prompt length, isolating 1,226 medium-difficulty questions with pass rates in [0.25, 0.75]. \\\addlinespace[3pt]
\surveyDatasetDate{ASQ (Agentic Search Queryset)}{2026.02}{\cite{r231}} &
The authors keep native prompts unchanged and log queries, reflections, and returned document IDs and ranks at every step in a two-level frame and trace layout without duplicating full text. &
Preserving empty searches and frames captured before early termination avoids survivorship bias and separates empty results, parsing failures, and wrong answers. \\\addlinespace[3pt]
\surveyDatasetDate{LRAT Trajectories (LRAT-Train)}{2026.03}{\cite{r232}} &
Four retrievers run on the same seed questions. The agent sees the first 64 tokens of each candidate document as a preview and reads the full text only when opened. The main experiment derives 91,713 retrieval pairs from 26,482 correct trajectories. &
Opened documents are candidate positives and unopened same-round results serve as negatives, weighted by a saturating function of post-browse reasoning length. The 91,713 count measures derived pairs and is not a trajectory count. \\\addlinespace[3pt]
\surveyDatasetDate{OpenSeeker\allowbreak{}-\allowbreak{}v1-\allowbreak{}Data}{2026.03}{\cite{r233}} &
The pipeline builds local entity subgraphs from hyperlinks, obfuscates entities, and applies paired closed-book and full-subgraph checks to drop trivial or unsolvable items. Generation compresses older turns, while storage strips helper summaries to restore raw pages. &
Paired filtering separates easy recall questions from broken evidence chains, and stripping helper summaries prevents training from relying on clean abstracts unavailable during live search. \\\addlinespace[3pt]
\surveyDatasetDate{Chroma Context-1}{2026.03}{\cite{r585}} &
The authors mine clues from web pages, financial filings, patents, and emails (emails for evaluation only), link tasks recursively through answers, verify extracted sentences in each source, and add distractor documents. &
Short verbatim sentence checks catch false negatives during construction, while failure analysis separates evidence that was never found from evidence that was found but not used to answer. \\\addlinespace[3pt]
\surveyDatasetDate{LiteResearcher-\allowbreak{}SFT-\allowbreak{}Data}{2026.04}{\cite{r234}} &
The collection merges source-masked single-hop tasks, anonymous-subgraph multi-hop tasks, and external QAs (including 8,645 from TaskCraft), re-collects trajectories under one search and browse tool, and keeps 68,231 traces after seven filters. &
Re-collection removes interface differences across sources, while the seven checks separate content errors, environment faults, and formatting noise. \\
\surveyTableEndGuard
\end{longtable}\endgroup

The acceptance rule determines what a retained search trace means (Table 18). WebDancer~\cite{r582} requires a correct answer and supported reasoning. ASQ~\cite{r231} records an incomplete or empty search as an observation. LRAT~\cite{r232} estimates whether an opened document aided later reasoning. Filtering all three by final-answer accuracy would discard the main observations in the latter two. LRAT extracts 91,713 retrieval training pairs from 26,482 correct trajectories, separating trajectory counts from derived pairs. Under a matched 10,000-example comparison, pairs from trajectories ending in wrong answers still beat the base retriever across three agent models (with smaller gains than pairs from correct runs), showing that intermediate document selection carries signal independent of final accuracy~\cite[Table~3]{r232}. Relative to the 128K-context Youtu-LLM baseline, adding deep research trajectories raised the average APT-DR score from 27.5\% to 30.9\% and the Action score from 33.9\% to 41.5\%~\cite[Fig.~20]{r619}.

\subsubsection{Tool Invocation and Environment Interaction}\label{sec:2.3.4}

Tool-use records range from a request paired with a function and its arguments to a multi-turn sequence of calls, observations, and decisions. Some releases include failed calls, initial and target states, or resettable environments and verifiers. An order identifier may need to come from a previous lookup. Missing information may call for a clarification rather than another invocation. A read following a successful write should reflect the change. A simulated response can demonstrate consistency with a tool specification, whereas execution, independent replay, or a final-state check provides different evidence about whether the action took effect.

\paragraph{Timeline and parallel routes of tool-calling trajectories}\label{sec:2.3.4.1}

The timeline reflects parallel development across multiple routes rather than a one-way move from simulation to real execution (Figure 36).

\begin{figure}[!htb]
\centering
\surveypicture{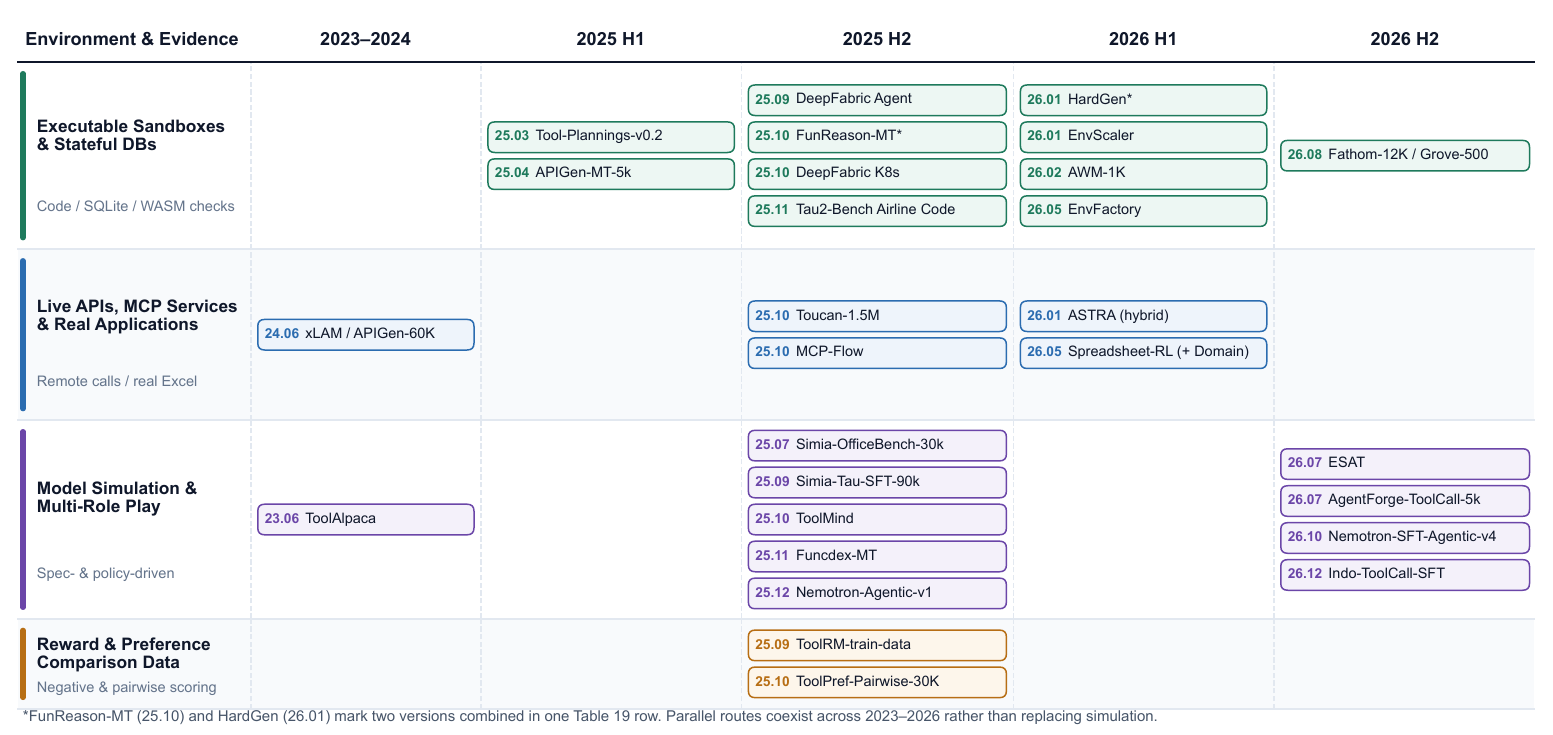}
\surveyfigcaption{Figure 36}{Tool-use resources by date and environment.}
\end{figure}

In 2023, ToolAlpaca~\cite{r236} adopted multi-turn model simulation. In 2024, APIGen~\cite{r586} validated shorter call samples against real execution returns. In 2025, APIGen-MT~\cite{r238} extended checks to database state after a full conversation, while Simia~\cite{r240} seeded model-simulated observations from existing trajectories. That same year, Toucan~\cite{r243} and MCP-Flow~\cite{r244} connected directly to live MCP services. In 2026, AWM~\cite{r588}, EnvFactory~\cite{r255}, and Fathom-12K~\cite{r259} grounded state in executable code or SQLite databases, while ESAT~\cite{r257} studied how much cross-turn consistency a specification-driven simulator can hold without a backend. A clearer comparison axis than release date is \textbf{who maintains the environment and what evidence establishes task completion}. Months follow the original entry dates. Entries in the same month are not ordered, and conference dates are not treated as data release dates. APIGen and xLAM-60K, as well as APIGen-MT and its 5k release, represent methods and outputs rather than separate counts. FunReason-MT (25.10) and HardGen (26.01) appear under their respective months and share one row in Table 19.

\FloatBarrier

\begin{figure}[!htb]
\centering
\surveypicture{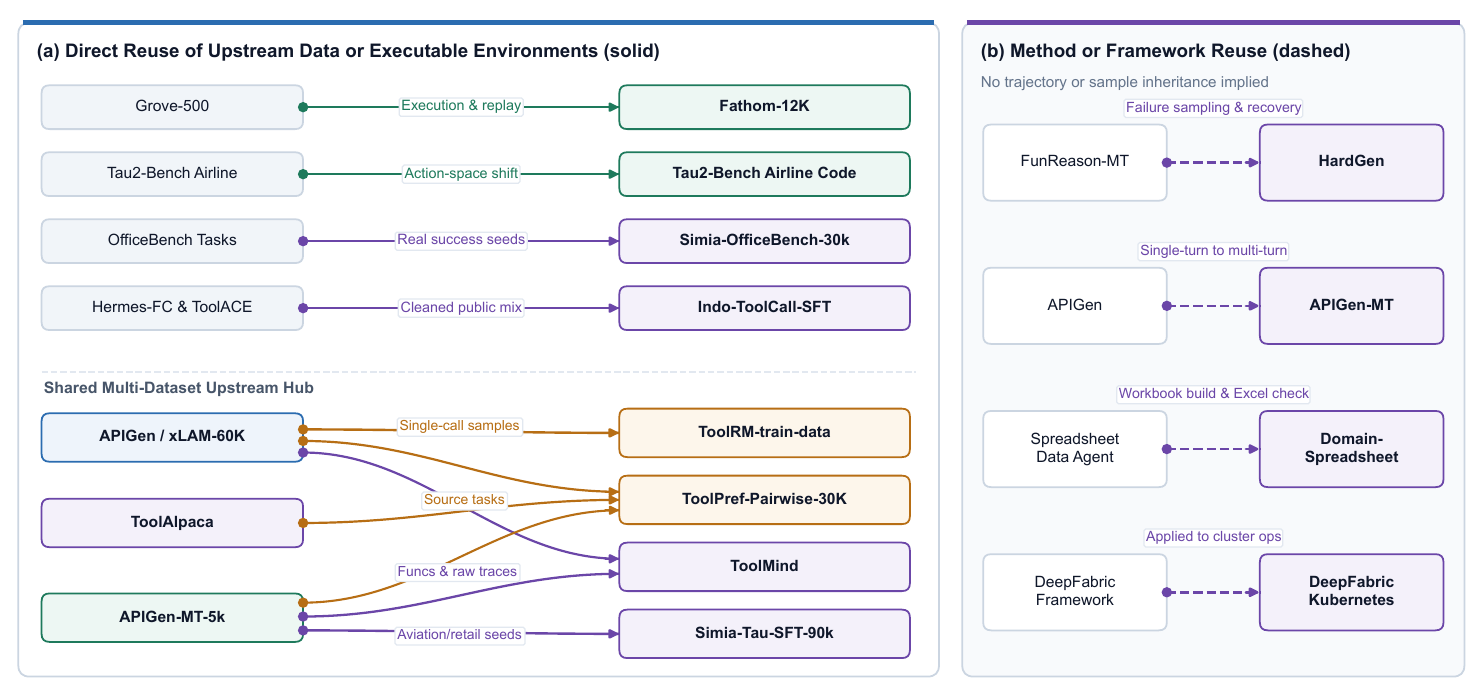}
\surveyfigcaption{Figure 37}{Data reuse and method reuse in tool-use corpora.}
\end{figure}

Figure 37 separates data reuse from method reuse. In panel (a), APIGen/xLAM-60K~\cite{r586} supplies examples to ToolRM-train-data~\cite{r241}, ToolMind~\cite{r246}, and ToolPref-Pairwise-30K~\cite{r247}. APIGen-MT-5k~\cite{r238} supplies seed trajectories to Simia-Tau-SFT-90k~\cite{r240}. Grove-500 and OfficeBench supply executable environments or seed instances to Fathom-12K and Simia-OfficeBench. In panel (b), HardGen extends the failure-sampling and recovery method of FunReason-MT~\cite{r245}, and the two DeepFabric releases concern tool calling~\cite{r242,r248}. Their common framework is not evidence that they share trajectories or a particular execution configuration.

\FloatBarrier
\paragraph{Defining tools and state, and collecting observations}\label{sec:2.3.4.2}

\textbf{(1) Define tools, state, and tasks.} Specify the available tools, their inputs and outputs, and the constraints imposed by policy, user visibility, and initial state (Figure 38). AWM~\cite{r588} starts from user tasks and infers SQLite schema requirements. APIGen-MT~\cite{r238} and HardGen~\cite{r245} work backward from valid call chains or computable outcomes to requests that hide intermediate steps. Distractor tools, missing arguments, unavailable tools, and execution errors call for distinct responses and should be labeled separately. Projects such as AWM-1K and Grove-500 also release tasks, environment code, and verifiers as standalone environment assets that should not be counted as collected trajectories.

\begin{figure}[!htb]
\centering
\surveypicture{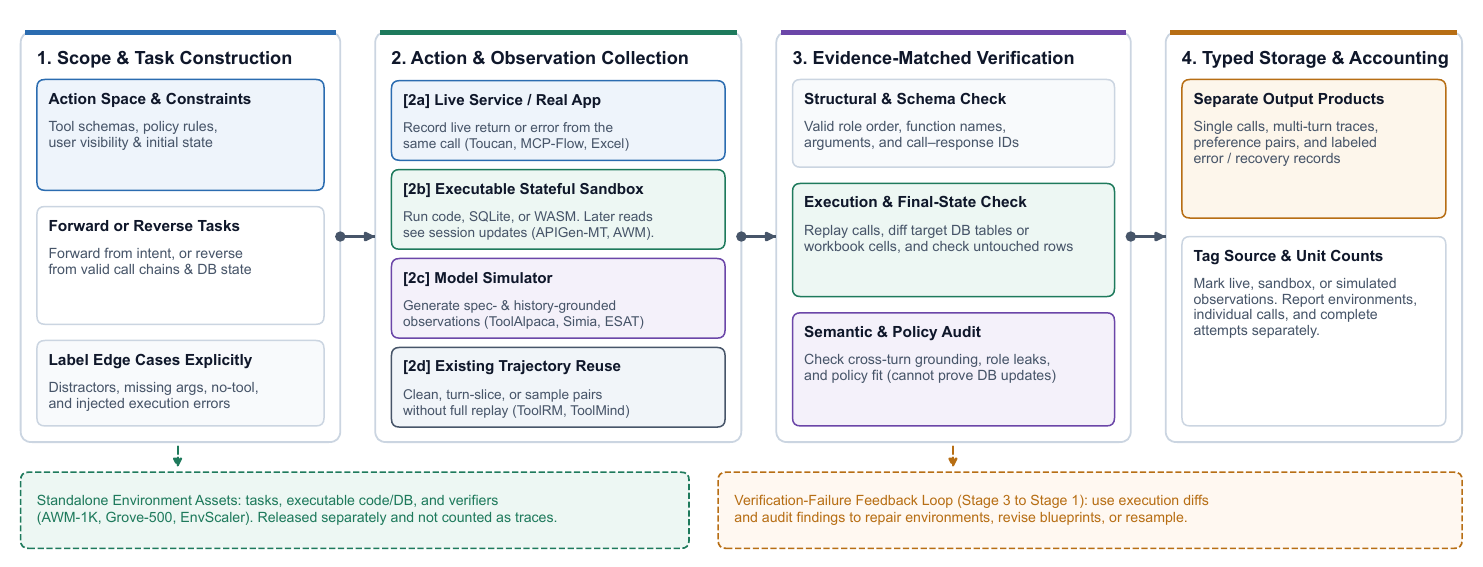}
\surveyfigcaption{Figure 38}{Tool-use examples from live, executable and simulated environments.}
\end{figure}

\textbf{(2) Generate actions and retain the source of observations.} With live services or local applications, calls and return values should come from the same execution. With programmable sandboxes, later reads should access the state updated in the current session. With model simulators, the simulator needs the interface specification and relevant history. Existing trajectories can also be cleaned, turn-sliced, or paired into new records without replaying every interaction. A tool-response field is only a message role, not an evidence type. The same JSON field can hold a live return value or a simulated observation.

\textbf{(3) Match the check to the claim.} A call can carry valid arguments and run without error yet update the wrong order. Schema checks show that a call is well formed. Execution logs show that it ran. Verifying task completion requires comparing final database state or target workbook cells against the requested change, including which records must stay untouched, and feeding failures back into environment or blueprint repair. With simulated observations alone, audits can check cross-turn references, role boundaries, and policy compliance, but cannot prove a persistent external update. Reports should count environments, individual calls, and complete attempts separately.

\FloatBarrier
\paragraph{Design differences in tool-calling and environment-interaction data}\label{sec:2.3.4.3}

Table 19 distinguishes standalone environment assets, single-call examples, sliced turn records, preference pairs, and full multi-turn trajectories, and states what each verification layer actually establishes.

\begingroup\surveyTableType
\setlength{\SurveyColSpace}{\dimexpr\linewidth-4\tabcolsep\relax}
\renewcommand{\arraystretch}{1.13}
\begin{longtable}{@{}>{\RaggedRight\arraybackslash}p{0.2\SurveyColSpace}>{\RaggedRight\arraybackslash}p{0.45\SurveyColSpace}>{\RaggedRight\arraybackslash}p{0.35\SurveyColSpace}@{}}
\surveyTableTitle{Table 19}{Differentiated construction of tool-calling and environment-interaction data}\\[2pt]
\toprule
\rowcolor{surveytablehead}
\textbf{Dataset / date} &
\textbf{Task sources and construction} &
\textbf{What the evidence establishes} \\
\midrule\endfirsthead
\surveyTableContinuation{Table 19}{Differentiated construction of tool-calling and environment-interaction data}\\[2pt]
\toprule
\rowcolor{surveytablehead}
\textbf{Dataset / date} &
\textbf{Task sources and construction} &
\textbf{What the evidence establishes} \\
\midrule\endhead
\midrule\endfoot
\bottomrule\endlastfoot
\surveyDatasetDate{ToolAlpaca}{2023.06}{\cite{r236}} &
The authors expand public tool names and summaries into OpenAPI 3.0 specifications and retain 426. User, assistant and executor roles simulate tool returns, errors and clarification turns. Checks on structure and completion leave 3,938 multi-turn instances. &
The pipeline handles uneven tool documentation without live credentials and removes syntactically valid loops or unfinished runs. Because a language model acts as executor, outputs cannot confirm real-time data or certify exact numerical results. \\\addlinespace[3pt]
\surveyDatasetDate{xLAM / APIGen-60K}{2024.06}{\cite{r586}} &
The release describes 3,539 REST APIs and 134 Python functions under one schema, sampling candidate tools, seed queries, distractor tools, parallel calls, and non-applicable cases. Three stages check JSON format, real execution, and semantic match to produce 60,000 samples. &
Heterogeneous interfaces share one generation and verification flow, separating misspelled arguments, runtime errors, and wrong-answer calls while breaking the shortcut that listed tools must be called. The 60,000 count measures function-calling examples rather than complete conversations with multiple turns. \\\addlinespace[3pt]
\surveyDatasetDate{Tool-\allowbreak{}Plannings-\allowbreak{}v0.\allowbreak{}2}{2025.03}{\cite{r237}} &
The records include a \texttt{tool\_plan} before each call, local IDs linking calls and returns, and an \texttt{is\_tool\_error} flag. The four cases cover single turns, multiple turns, unavailable tools and missing parameters. English and Russian specifications share the same executable Python functions. The \texttt{full\_dataset} contains 9,746 unique records: 9,546 for training and 100 each for validation and test. The same training records are also distributed in four configurations, one for each case. &
Local IDs trace return values in parallel or chained calls, while the four classes separate refusal, clarification, and runtime failure across two languages under fixed semantics. Injected tool errors do not reflect natural failure rates. \\\addlinespace[3pt]
\surveyDatasetDate{APIGen-MT-5k}{2025.04}{\cite{r238}} &
The pipeline samples APIs, policies, database records, and personas, validates atomic tasks, and combines actions backward into complex requests while separating blueprint design from simulated multi-turn play. Execution diffs, policy unit tests, and judge reviews refine blueprints into 5,000 multi-turn trajectories. &
Hiding APIs and databases from the simulated user prevents internal ID leakage and incompatible step chains. Final database diffs and response checks catch both unexecuted promises and omitted results. \\\addlinespace[3pt]
\surveyDatasetDate{Simia-\allowbreak{}OfficeBench-\allowbreak{}SFT-\allowbreak{}30k}{2025.07}{\cite{r240}} &
The authors filter real successful runs from 76 OfficeBench tasks for completeness, logic, and format, then prompt a model with tool specs and rules to generate full cross-application requests, calls, feedback, and answers in one pass. Format parsing and invalid-tool removal leave about 29.6k open trajectories. &
Real seed runs anchor basic interaction patterns without deploying every cross-app software stack, and schema filtering removes invented tool names. Application feedback in the synthesized traces remains simulated rather than live software output. \\\addlinespace[3pt]
\surveyDatasetDate{ToolRM-\allowbreak{}train-\allowbreak{}data}{2025.09}{\cite{r241}} &
The authors merge APIGen, SGD, and \texttt{xlam-irrelevance} across single-turn, multi-turn, and irrelevant prompts, renaming tools and parameters and shuffling schema keys. Eleven models supply inconsistent negative calls, and one error per prompt is paired with the reference answer to build a 180k experimental set and a 459k extended set. &
Renaming reduces memorization of familiar tool names, while multi-model sampling captures realistic errors and avoids overweighting hard prompts. Negatives are judged against reference calls rather than independent final-state checks. \\\addlinespace[3pt]
\surveyDatasetDate{Simia-\allowbreak{}Tau-\allowbreak{}SFT-\allowbreak{}90k}{2025.09}{\cite{r240}} &
The pipeline takes APIGen-MT aviation and retail trajectories as seeds, audits goals, causal order, and format, and prompts a model with specs, policies, and one seed to synthesize new multi-turn dialogues in one pass. Independent sampling and field checks expand roughly 5,000 seeds into 91,204 trajectories. &
Expansion follows grounded workflows without deploying and resetting customer databases for each example. Simulated terminal states in the augmented trajectories do not inherit the execution verification of the seed runs. \\\addlinespace[3pt]
\surveyDatasetDate{DeepFabric Agent Tool Calling}{2025.09}{\cite{r242}} &
DeepFabric generates tool-use examples from topic graphs. Its documented agent mode records calls to sandboxed components and their returned values. The public project description does not identify the generator settings for each record in the named collection. &
A sandbox can return a reproducible response from a mocked service. Executing that component does not show that the external service was contacted. Framework documentation alone does not establish how each record was generated. \\\addlinespace[3pt]
\surveyDatasetDate{Toucan-1.5M}{2025.10}{\cite{r243}} &
Of 2,851 candidate MCP specifications, 495 servers pass transport, authentication and live-functionality checks. Several models draft and score tasks before different agents call the remote tools. Filters check for timeouts and answer quality. Separate subsets cover zero-call tasks, personas and follow-up requests. &
Filtering removes documented services that fail at runtime, so the 1.5M traces capture scaled live remote interactions alongside abstention and follow-up cases. Restricting to authentication-free servers limits domain coverage. \\\addlinespace[3pt]
\surveyDatasetDate{MCP-Flow}{2025.10}{\cite{r244}} &
The pipeline discovers servers across six marketplaces, deduplicates by tool-description sets rather than server names, and validates deployment. It writes prompts that hide tool names, replaces file and URL placeholders with valid entities, filters high lexical overlap, and splits unseen servers and tools. &
Description-based deduplication resolves cross-market duplicates, and valid entities cut false failures from broken paths. Complete execution traces are not guaranteed across all 68,733 instruction-call pairs and are reported separately as 6,439 traces across 356 responding servers. \\\addlinespace[3pt]
\surveyDatasetDate{FunReason-MT / HardGen}{2025.10}{\cite{r245}} &
The authors sample valid call chains along a tool dependency graph with persistent state, wrap atomic calls into composite tools to write hidden-step queries backward, and refine traces against atomic ground truth in a sandbox. The HardGen extension (2026.01) adds failure-driven sampling and error responses, growing from about 16k-17k to roughly 27k trajectories. &
Targeted graph sampling reaches deep tools that random exploration misses while keeping intermediate steps verifiable. Failure-driven sampling adds explicit error-recovery branches instead of scaling happy paths alone. \\\addlinespace[3pt]
\surveyDatasetDate{ToolMind}{2025.10}{\cite{r246}} &
The pipeline links outputs to input parameters across xLAM-60K and other sources, with model review of each link. Random walks cap visits to popular functions, and three roles simulate the exchanges. Public traces undergo the same cleaning. After whole-trace screening, each slice ends at a valid assistant turn and keeps its history. &
Visit caps limit oversampling of popular tools. Turn-level checks catch errors that a successful final state can hide. The 368,611 examples count slices, not conversations: 163,180 come from synthetic traces and 205,431 from augmented public traces. Only the synthetic observations are generated in simulation. \\\addlinespace[3pt]
\surveyDatasetDate{ToolPref-\allowbreak{}Pairwise-\allowbreak{}30K}{2025.10}{\cite{r247}} &
The release merges seven sources, slices traces into history-response turns, and selects reference calls using tool returns and schemas. Five models are sampled per context and scored on call count, duplicates, and argument overlap, excluding all-pass or all-fail items to balance 30,000 preference pairs. &
Turn slicing turns heterogeneous datasets into comparable local decisions that distinguish omissions, duplicate calls, and partial argument matches. Score gaps measure alignment with reference calls rather than database state diffs. \\\addlinespace[3pt]
\surveyDatasetDate{DeepFabric Kubernetes Tool Calling}{2025.10}{\cite{r248}} &
The Qwen-formatted Kubernetes collection exposes a serialized text field containing dialogue and tool definitions. The published viewer lists 1,000 rows. This count applies to the Qwen-formatted release, not to the number of distinct cluster environments. &
A serialized tool exchange is not a production cluster log. Neither the execution settings nor the origin of individual examples can be inferred from the serialization. \\\addlinespace[3pt]
\surveyDatasetDate{Funcdex-\allowbreak{}MT-\allowbreak{}Function-\allowbreak{}Calling}{2025.11}{\cite{r249}} &
The pipeline organizes single tools, 10 application toolkits, and 5 cross-app bundles, deduplicates scenarios semantically, and builds user personas and outlines. A custom markup language and context-free grammar constrain role and call-response order during decoding, followed by independent quality filtering to keep 1,787 conversations (1,487 train and 300 test). &
The grammar prevents missing returns and role swaps, but semantic validity needs a separate check. The release emphasizes successful serial calls. It does not cover parallel calls within a turn and contains few examples of error recovery. \\\addlinespace[3pt]
\surveyDatasetDate{Tau2-\allowbreak{}Bench-\allowbreak{}Airline With Code Agents}{2025.11}{\cite{r250}} &
The authors run dedicated tool APIs and a Python interpreter on the same airline tasks, moving API-embedded rules into policy documents in the Verified version. Expected database hashes from reference actions verify final states offline alongside communication checks, logging per-table diffs for both successes and failures (500 initial and 996 Verified traces). &
Holding tasks fixed isolates the effect of changing the action space, allowing direct database code edits to be verified without matching API sequences. Per-table diffs expose partial side effects such as updating bookings without adjusting seat inventory. \\\addlinespace[3pt]
\surveyDatasetDate{Nemotron-\allowbreak{}Agentic-\allowbreak{}Tool-\allowbreak{}Use-\allowbreak{}v1}{2025.12}{\cite{r251}} &
The release splits policy-heavy \texttt{interactive\_agent} (19,028 traces) from larger \texttt{tool\_calling} (316,094 traces), using multiple models as user, assistant, and tool environment. Independent judges audit tool choice, role goals, and policy compliance at turn and trajectory levels across all 335,122 records. &
Separating subsets prevents generic calls from crowding out policy-following workflows, and turn-level judging catches early fabricated arguments masked by fluent endings. All environment responses come from multi-model simulation. \\\addlinespace[3pt]
\surveyDatasetDate{EnvScaler}{2026.01}{\cite{r252}} &
The framework extracts stateful business domains from text tasks, implements entities, rules, and operations as Python classes tested jointly by actors and checkers, and samples compatible initial states and tasks. Goals are decomposed into executable final-state Boolean checks that filter trajectories. &
Testing before rollout catches environment defects and references to missing objects. Grading subgoals permits different valid call orders. The authors report 191 environments and 9,022 trajectories, two different units of analysis. \\\addlinespace[3pt]
\surveyDatasetDate{ASTRA}{2026.01}{\cite{r253}} &
The trajectory line runs bounded walks on intra-server call graphs with parameter provenance checks, calling deployed servers live and using a stateful simulator with 20\% injected failures for doc-only tools. A separate environment line converts multi-hop QA into dependency graphs with verified sub-tool code. &
Hybrid execution preserves undeployable tool domains while adding labeled failure cases, and QA decomposition turns ground-truth answers into testable tool behaviors. Its roughly 54.8k trajectories and 6,596 environments come from separate pipelines, so the former cannot be assumed to run inside the latter. \\\addlinespace[3pt]
\surveyDatasetDate{Agent World Model / AWM-1K}{2026.02}{\cite{r588}} &
Scenario-derived tasks constrain the SQLite schemas, seed rows and read-write permissions. The pipeline generates FastAPI/MCP server code and repairs it iteratively from errors. The release supplies code validators and model judges that compare database states. &
Task-first synthesis ensures environments can actually solve target tasks while resettable SQLite databases curb state drift and live side effects. Public assets consist of 1,000 environments, 10,000 tasks, and over 35,000 executable tools rather than an equal number of collected traces. \\\addlinespace[3pt]
\surveyDatasetDate{EnvFactory}{2026.05}{\cite{r255}} &
Separate builders and testers implement stateful services from real API materials and check loading, business logic and state consistency. Dependency graphs identify internal parameters that require prior calls. The pipeline turns call chains into prompts, separates user and agent permissions and selects the best final states. &
Testing catches services that boot with broken business logic, stops models from fabricating internal IDs, and prevents role permission leaks. Its 85 environments contain 842 tools, and full dialogues must be counted separately from step-level records. \\\addlinespace[3pt]
\surveyDatasetDate{Spreadsheet-\allowbreak{}RL (with Domain-\allowbreak{}Spreadsheet)}{2026.05}{\cite{r256}} &
The authors define 5,928 training tasks from real help-forum posts, initial workbooks, and follow-up clarifications, using a coding agent inside a real Excel engine to locate minimal answer regions, build target workbooks, and filter formula errors or hardcoded values via recalculation. A companion evaluation benchmark (Domain-Spreadsheet, 1,660 tasks) applies the same live Excel validation across finance, supply chain, HR, sales, and real estate curricula. &
Forum threads preserve practical constraints. A coincidentally correct number does not validate a broken formula. The 5,928 training tasks are workbook problems, not tool conversations. Domain-Spreadsheet is a separate held-out benchmark for transfer across industries. \\\addlinespace[3pt]
\surveyDatasetDate{ESAT}{2026.07}{\cite{r257}} &
The pipeline samples low-frequency items across 360 buckets combining difficulty, operation type, reasoning focus, app count, and API budget. A backend-free simulator conditions only on same-app history with fixed time and persona, adds list distractors, and applies input checks, output schema checks, read-only history consistency audits, and full-trace voting. &
Bucketed sampling curbs head-API dominance, and list distractors prevent queries from returning only the target item while layering checks without a backend. Write responses do not receive the same semantic audit as reads, so textual consistency does not prove persistent state updates. \\\addlinespace[3pt]
\surveyDatasetDate{AgentForge\allowbreak{}-\allowbreak{}MultiTurn-\allowbreak{}ToolCall-\allowbreak{}5k}{2026.07}{\cite{r258}} &
The authors hand-define 41 tools across 8 domains and run a fixed-seed program to generate 625 dialogues per domain (5,000 dialogues and 18,481 calls). Later calls reference prior outputs, preset failures such as stockouts or schedule conflicts trigger recovery branches, and difficulty and recovery flags are explicitly labeled. &
Fixed-seed generation makes domain balance reproducible and attaches observable corrective actions to errors rather than bare error codes. The 1,523 recovery dialogues (30.5\%) reflect a designed sampling rate rather than a natural online failure rate. \\\addlinespace[3pt]
\surveyDatasetDate{Fathom-12K (environment: Grove-500)}{2026.08}{\cite{r259}} &
The authors seed workflows from public script-backed skill packages and reimplement self-contained specs, SQLite data, deterministic backends, and tests. Pilot runs triage environment fixes versus harder tasks across regular, missing-tool, missing-arg, error-recovery, and long-context categories, followed by fresh-database replay and three-part audits of completion, assistant grounding, and user knowledge boundaries. &
Reimplementation preserves real workflow logic without upstream repo dependencies, while replay and audits exclude both unexecuted completion claims and hidden-info leaks by simulated users. The 12,745 verified trajectories (105,364 tool calls) rest on 500 executable environments. \\\addlinespace[3pt]
\surveyDatasetDate{Nemotron-\allowbreak{}SFT-\allowbreak{}Agentic-\allowbreak{}v4}{2026.10}{\cite{r260}} &
The release separates general \texttt{tool\_calling} (549,605 records) from \texttt{knowledge\_agent} (84,957 records), where policy or task documents are supplied during interaction. Persona-grounded multi-role simulation logs reasoning traces, parallel or serial calls, and tool outputs, checking arguments, order, and responses against the documents. &
The two subsets distinguish choosing a valid call from deciding whether policy permits it. The 634,562 conversation records do not ship with a separate document corpus or backend service. \\\addlinespace[3pt]
\surveyDatasetDate{Indo-\allowbreak{}ToolCall-\allowbreak{}SFT}{2026.12}{\cite{r261}} &
The pipeline first computes deterministic arguments from anchor-date, currency, and contact rules by program, then prompts a writer model to rephrase only the Indonesian, English, or code-switched text. Entity checks, blind solving by a second model, arbitration, hard-case supplementation, and similarity, tool, and date-range splits isolate the evaluation set. &
Separating programmatic labels from localization keeps rephrasing from silently altering amounts, dates, or contacts and separates rule generalization from surface cues. The base release contains 24,333 training records and 245 validation records. \\
\surveyTableEndGuard
\end{longtable}\endgroup

Tool-calling corpora also face strong distributional skew in which tools actually get called (Table 19). In ToolCPT's audit of Toucan~\cite[Table~1]{r631}, the most frequent tool received 2,927 calls while 36.41\% of tools were never called. In SFT scaling experiments, DIVE~\cite[Fig.~3]{r632} showed that expanding the tool pool from one domain to four with 12,000 examples beat scaling search and browsing data to 48,000 examples on out-of-distribution benchmarks. Evaluating tool-calling traces therefore requires checking observed tool frequencies and cross-domain combinations rather than total record counts or nominal tool lists alone.

\subsubsection{Mathematical and Formal Reasoning}\label{sec:2.3.5}

Formal proof traces record local hypotheses, open goals, tactics, and resulting proof states. Tool-integrated mathematical reasoning instead interleaves natural-language analysis, Python or SymPy calls, and interpreter output. Both expose intermediate quantities that can be checked outside the model. The scope of that check matters. A proof assistant can certify a proof of the formal statement without certifying that the statement translates the original problem faithfully. Executable code and a correct final answer also do not establish the validity of every intermediate explanation.

\paragraph{Evolution and sources of math and formal-reasoning trajectories}\label{sec:2.3.5.1}

The 2023 entries illustrate two collection approaches (Figure 39). LeanDojo/ReProver~\cite{r262} extracts tactics and premises from existing proofs, whereas ToRA-Corpus~\cite{r263} records new tool interactions during problem solving.

\begin{figure}[!htb]
\centering
\surveypicture{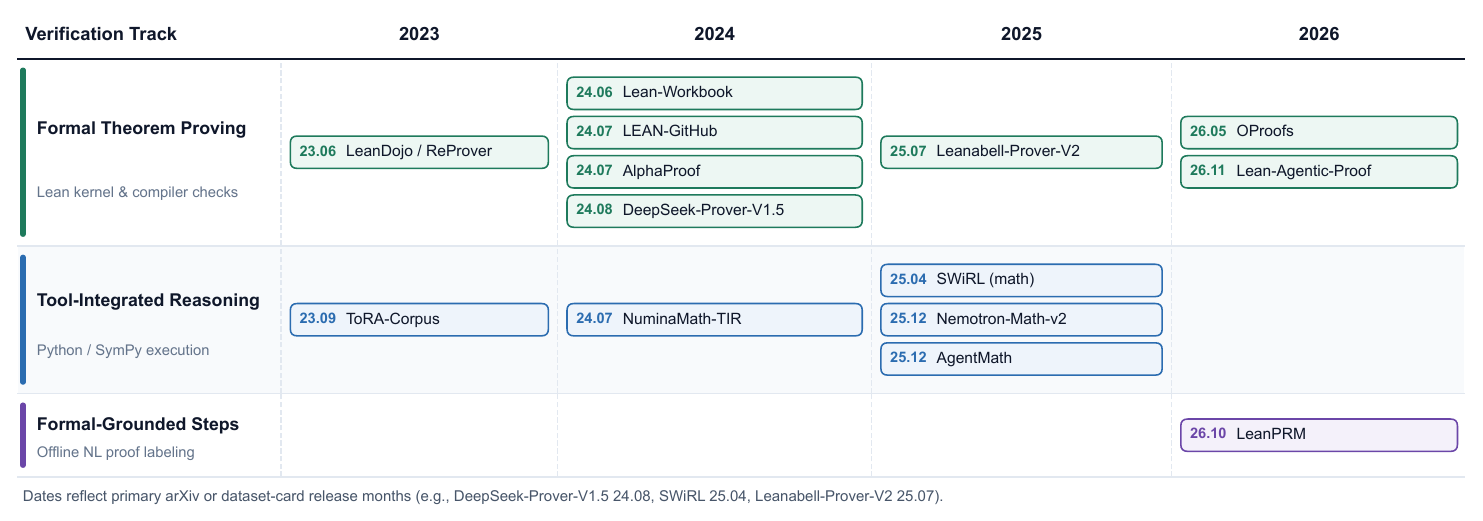}
\surveyfigcaption{Figure 39}{Mathematical and formal reasoning trajectories by verification target.}
\end{figure}

The 2024 releases use different sources of supervision. Lean-Workbook~\cite{r646,r264} and AlphaProof~\cite{r267} expand the pool of formal statements. LEAN-GitHub~\cite{r265} draws on public Lean 4 repositories, NuminaMath-TIR~\cite{r266} selects problems suited to numerical checks, and DeepSeek-Prover-V1.5~\cite{r589} splits verified proofs at intermediate states. In 2025, SWiRL~\cite{r590} filtered individual steps, Leanabell-Prover-V2~\cite{r270} fed Lean compiler diagnostics into multi-turn RL repair, Nemotron-Math-v2~\cite{r268} crossed reasoning depth with Python availability, and AgentMath~\cite{r591} replaced heavy calculations inside long solutions with real code execution. The 2026 releases diverge on when diagnostics are exposed: OProofs~\cite{r269} and Lean-Agentic-Proof-Trajectories~\cite{r272} return tool and compiler feedback to guide repair, whereas LeanPRM~\cite{r271} withholds diagnostics until generation finishes so that the first mathematical error stays intact for step annotation. Months follow primary arXiv or dataset-card release dates, with no order implied within the same month.

\FloatBarrier

Problem reuse must be kept distinct from trajectory inheritance (Figure 40).

\begin{figure}[!htb]
\centering
\surveypicture{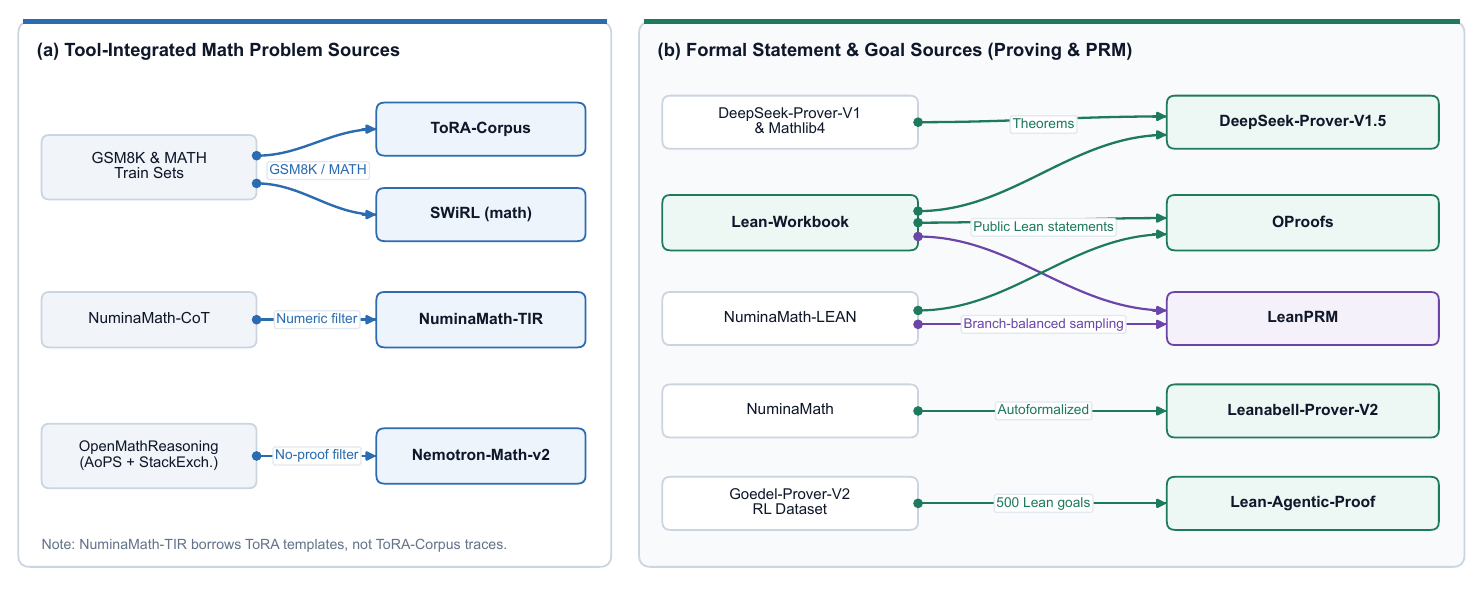}
\surveyfigcaption{Figure 40}{Sources of problems and formal statements.}
\end{figure}

NuminaMath-TIR~\cite{r266} draws its problems from NuminaMath-CoT and borrows ToRA's interaction templates without reusing ToRA-Corpus~\cite{r263} traces. DeepSeek-Prover-V1.5~\cite{r589} draws theorems from Lean-Workbook~\cite{r646} and uses LeanDojo's extraction tooling~\cite{r262} without inheriting ReProver Trace. NuminaMath, NuminaMath-CoT, NuminaMath-TIR, and NuminaMath-LEAN name distinct resources. DeepSeek-Prover-V1.5, OProofs and LeanPRM share Lean-Workbook statements but choose their own sampling policies. The arrows identify sources of problems or theorem statements, not necessarily sources of completed proofs.

\FloatBarrier
\paragraph{Task environments and ordered action-feedback collection}\label{sec:2.3.5.2}

\begin{figure}[!htb]
\centering
\surveypicture{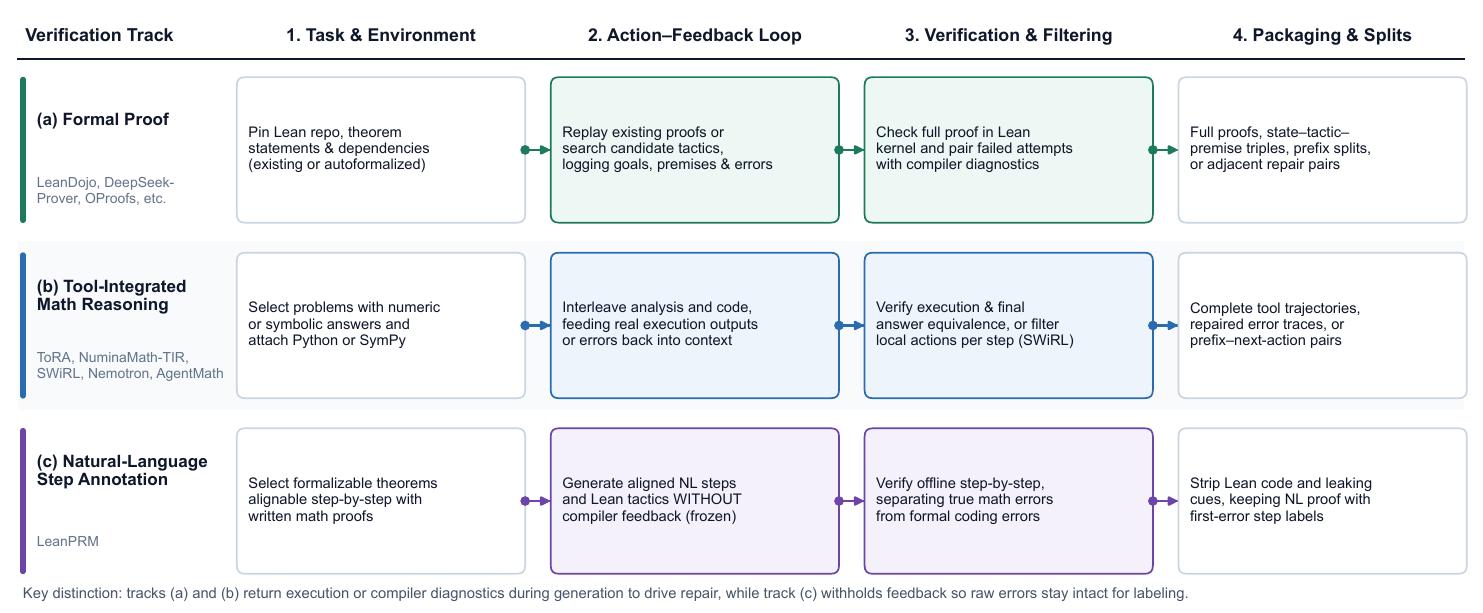}
\surveyfigcaption{Figure 41}{Verification-centered pipeline across (a) formal theorem proving, (b) tool-integrated mathematical reasoning, and (c) natural-language step annotation.}
\end{figure}

\textbf{(1) Define tasks and execution environment.} Formal-proof inputs include Lean repositories with complete proofs, theorem libraries with declarations only, or candidate statements translated from natural-language problems (Figure 41). Existing proofs support compilation replay, while bare declarations require proof search. Tool-reasoning pipelines start from problems with numerical or symbolic reference answers and attach a Python or SymPy interpreter. Step-level annotation of open-ended written proofs instead requires aligning natural-language steps with formal tactics.

\textbf{(2) Record actions and feedback in order.} Replaying an existing proof exposes goals before and after each tactic and the premises used. In synthetic rollouts, a solver updates its next tactic or program after observing a new goal, computed output, or diagnostic message. Online feedback returned during generation shapes subsequent actions, whereas offline verification labels frozen steps after the fact. LeanPRM~\cite{r271} chooses offline checking so the generator does not fix the raw errors being labeled.

\textbf{(3) Choose the unit of verification.} For a complete formal proof, check whether the Lean kernel accepts it. For a tool-assisted solution, check code execution and compare the final value or expression against the reference. For step supervision, evaluate the local decision. Failed attempts therefore take three routes: unresolved errors can be dropped, failed steps followed by verified repair provide recovery context, and valid prefixes before an error can still be retained.

\textbf{(4) Package and split examples.} A single corpus may export full traces, records of proof states, tactics and premises, prefixes paired with the next action, adjacent repair pairs, or code-stripped natural-language step labels. Quality checks must match the record unit: decontaminate problem statements against benchmarks, deduplicate theorem signatures or repair transitions, and tag generated actions separately from environment output. Holding out unfamiliar premises tests premise generalization rather than detecting benchmark question overlap.

\paragraph{Formal proof, tool-integrated reasoning, and step annotation compared}\label{sec:2.3.5.3}

Table 20 orders entries by the primary preprint or dataset-card month and separates formal proof traces, tool-integrated math trajectories, and natural-language step labels, and specifies what each verification layer establishes.

\begingroup\surveyTableType
\setlength{\SurveyColSpace}{\dimexpr\linewidth-4\tabcolsep\relax}
\renewcommand{\arraystretch}{1.13}
\begin{longtable}{@{}>{\RaggedRight\arraybackslash}p{0.2\SurveyColSpace}>{\RaggedRight\arraybackslash}p{0.45\SurveyColSpace}>{\RaggedRight\arraybackslash}p{0.35\SurveyColSpace}@{}}
\surveyTableTitle{Table 20}{Differentiated construction of mathematical and formal-reasoning trajectory data}\\[2pt]
\toprule
\rowcolor{surveytablehead}
\textbf{Dataset / date} &
\textbf{Task sources and construction} &
\textbf{What the evidence establishes} \\
\midrule\endfirsthead
\surveyTableContinuation{Table 20}{Differentiated construction of mathematical and formal-reasoning trajectory data}\\[2pt]
\toprule
\rowcolor{surveytablehead}
\textbf{Dataset / date} &
\textbf{Task sources and construction} &
\textbf{What the evidence establishes} \\
\midrule\endhead
\midrule\endfoot
\bottomrule\endlastfoot
\surveyDatasetDate{LeanDojo / ReProver Trace}{2023.06}{\cite{r262}} &
LeanDojo pins the repository revision and toolchain. At compile time it extracts states before and after each tactic and resolves premise names from syntax and information trees. An independent index records declaration locations. The release checks theorem initialization and provides a \texttt{novel\_premises} split. &
The records separate premise retrieval from tactic selection and prevent environment setup failures from being counted as proof failures. The holdout split specifically evaluates generalization to unfamiliar premises. \\\addlinespace[3pt]
\surveyDatasetDate{ToRA-Corpus}{2023.09}{\cite{r263}} &
The authors interleave natural-language analysis and Python or SymPy code on GSM8K and MATH training problems, feeding real execution outputs or errors back into context. Greedy decoding covers standard items before extra sampling targets unsolved problems, expanding multi-solution and error-recovery traces with per-problem caps and joint answer-and-error checks. &
Interpreter feedback lets a solver revise a derivation rather than submit one script. Targeted sampling adds difficult problems and correction steps without treating one solution as the only valid path. \\\addlinespace[3pt]
\surveyDatasetDate{Lean-\allowbreak{}Workbook (InternLM2.\allowbreak{}5-\allowbreak{}StepProver)}{2024.06}{\cite{r646,r264}} &
Lean-Workbook iteratively translates and filters contest math problems into about 57k formal-informal Lean 4 pairs plus 21 new IMO problems~\cite{r646}. InternLM2.5-StepProver then applies critic-guided best-first search across over 20,000 CPU days of expert iteration to expand searched proofs~\cite{r264}, and downstream projects including DeepSeek-Prover-V1.5, OProofs, and LeanPRM reuse its theorem statements. &
The collection scales competition-grade formal statements and searched proofs. Downstream sampling rules such as branch-balanced selection belong to the respective downstream projects rather than the original workbook. \\\addlinespace[3pt]
\surveyDatasetDate{LEAN-GitHub}{2024.07}{\cite{r265}} &
LEAN-GitHub extracts proof states and tactics by compiling nearly all public Lean 4 repositories on GitHub, not just Mathlib. &
The repositories broaden topic coverage beyond Mathlib. InternLM-math-plus reaches 48.8\% pass@1 and 54.5\% pass@64 on the Lean 4 miniF2F test set after fine-tuning. The study also reports improvements on ProofNet and Putnam. \\\addlinespace[3pt]
\surveyDatasetDate{NuminaMath\allowbreak{}-\allowbreak{}TIR}{2024.07}{\cite{r266}} &
The authors select roughly 70k numerical or explicit-expression problems from the 860k-problem NuminaMath-CoT pool and use ToRA-style templates with GPT-4 across three retry rounds to collect real Python interactions, keeping selected error-repaired paths. Integer exact match, model-based expression checks, and n-gram decontamination yield 72,441 training and 99 test records. &
Filtering pairs each problem type with a checkable output and retains the steps of code repair. For complex expressions, agreement under a model-based check is not a formal equivalence proof. \\\addlinespace[3pt]
\surveyDatasetDate{AlphaProof project corpus}{2024.07}{\cite{r267}} &
The team samples multiple formal statements from about one million natural-language math problems, filtering syntax and type errors while generating both each proposition and its negation. Starting from Mathlib human proofs, tree search iteratively collects Lean-verified proofs and adds relaxed or difficulty-shifted auxiliary variants for hard problems. &
Autoformalization turns unproved problems into automatically verifiable proof or disproof targets even when a translation shifts the original wording. Auxiliary variants supply structured intermediate goals on hard problems. \\\addlinespace[3pt]
\surveyDatasetDate{DeepSeek-\allowbreak{}Prover-\allowbreak{}V1.\allowbreak{}5 synthesized trajectory}{2024.08}{\cite{r589}} &
The theorem pool combines Mathlib4, V1 synthetic theorems, and Lean-Workbook with test items removed and Lean verification enforced. Verified proofs receive global plans and tactic explanations (keeping both commented and uncommented modes), and tactic positions plus surrounding states define valid truncation points for state insertion. &
Truncating a completed proof creates continuation and tree-search examples at intermediate goals. The prefix records moves already made. The inserted state specifies the outstanding proof obligations. \\\addlinespace[3pt]
\surveyDatasetDate{SWiRL (math subset)}{2025.04}{\cite{r590}} &
The authors sample five step-bounded SymPy trajectories per problem across roughly 7,500 GSM8K items and split each $T$-action trace into $T$ records pairing each prefix with its current action. The experiments compare unfiltered data, each filter on its own, and the intersection of the outcome and process filters. The process filter scores only the current action. &
Step slicing narrows evaluation from a full answer to a single reasoning or tool step. Process filtering retains sound local actions inside runs that end in wrong answers instead of projecting final outcome labels onto every turn. \\\addlinespace[3pt]
\surveyDatasetDate{Leanabell-\allowbreak{}Prover-\allowbreak{}V2 project corpus}{2025.07}{\cite{r270}} &
Candidate Lean proofs are routed by compiler outcome, feeding theorem, reasoning, code, and diagnostics back for repair and requiring recompilation before acceptance. Records are formatted into reflection, post-error continuation, first-pass success, and code-completion modes with feedback-token loss masking, alongside autoformalized NuminaMath goals filtered to 1/8-1/2 pass rates over eight attempts. &
Recompilation prevents unverified edits from counting as successful repairs, and pass-rate filtering targets solvable goals with room to fail. Separate feedback masking distinguishes generating edits from reading compiler logs. \\\addlinespace[3pt]
\surveyDatasetDate{Nemotron-\allowbreak{}Math-\allowbreak{}v2}{2025.12}{\cite{r268}} &
The dataset merges 85k curated AoPS problems with 262k StackExchange-Math problems, drops proof-only items and benchmark overlaps, and crosses high, medium, and low reasoning depths with Python TIR on and off to generate 7.5M traces. An independent judge verifies final answers, removes items exceeding 0.8 low-depth pass rate, and keeps mode and length metadata. &
Sampling across reasoning depths and tool modes separates trace length from code execution while controlling the budget. Adding community problems improves results on benchmarks such as HLE-Math without reducing competition accuracy. \\\addlinespace[3pt]
\surveyDatasetDate{AgentMath}{2025.12}{\cite{r591}} &
Exact match, 4-gram MinHash, and embedding similarity remove benchmark overlap before hard problems and verified long solutions are rewritten in 3,000-token chunks, turning only compute-heavy steps into code. Sandbox execution replaces simulated outputs, reverts failed edits, filters trivial calls via line-count proxies, builds verified error-repair traces, and constructs a challenge pool by dropping 8-of-8 solved problems. &
Rewrite long derivations in chunks rather than dropping intermediate steps. Separate checks cover execution, factual output, context consistency and call necessity. Interpreter outputs remain distinct from model actions. The number of lines does not establish whether a call was necessary. \\\addlinespace[3pt]
\surveyDatasetDate{OProofs}{2026.05}{\cite{r269}} &
Public Lean statements and autoformalized web and repository theorems share an index of verified theorem-proof pairs for later retrieval. Multi-turn records keep goals, references, failed proofs, diagnostics and revisions, excluding empty or unchanged edits. Domain and difficulty tags accompany statements alongside math pretraining documents. The public card lists 6,804,694 formal theorem-proof records. &
Retrieval makes proven lemmas and tactics available in later rounds. Repair traces retain local corrections that disappear from a completed proof. Domain and difficulty tags allow sampling within each stratum. \\\addlinespace[3pt]
\surveyDatasetDate{LeanPRM}{2026.10}{\cite{r271}} &
The authors sample formal statements across multiple sources (with branch or difficulty balancing on selected pools) and align natural-language proof steps one-to-one with Lean tactics while withholding compiler feedback. Offline step-by-step checks separate mathematical errors from syntax errors (allowing one bounded fix for syntax only), label the first math error and all later steps negative, and strip code and leaking wording to yield 10,634 proofs and 152k labeled steps. &
Withholding feedback preserves raw mathematical errors without human annotation, lifting Qwen3-4B exact step-label accuracy on LeanPRM-Bench from 48.2\% to 74.7\% versus 60.3\% with PRM800K. Negative labels after the first error mark an invalid prefix rather than claiming every later sentence is false in isolation. \\\addlinespace[3pt]
\surveyDatasetDate{Lean-\allowbreak{}Agentic-\allowbreak{}Proof-\allowbreak{}Trajectories}{2026.11}{\cite{r272}} &
Four runs on 500 distinct Lean goals from the Goedel-Prover-V2 RL dataset reported 368 solved goals. Verifying original statements, permitted axioms, proof files, and paired tool logs while keeping one trace per goal left 264 candidates, and removing 15 benchmark overlaps and six traces over the 131k-token limit yielded 243 training trajectories (1,854 paired tool calls). &
The trajectories record more than completed Lean proofs: they include actual exchanges with tools for file access and editing, proof checking, state inspection, Mathlib search and Python execution. \\
\surveyTableEndGuard
\end{longtable}\endgroup

\subsubsection{General Multi-Scenario and Multi-Agent Data}\label{sec:2.3.6}

Cross-domain trajectories share a decision structure even when they use different tools. A failed test may prompt a code edit, just as an uninformative search may prompt a new query. Multi-agent records must also specify who acted, when control changed hands, and what context the next participant received. For training, a sandbox error, a model-generated error message, and a retrospective reconstruction of a published argument should not carry the same evidential status. Counts by source, domain and interaction depth describe the mixture better than its total size.

\paragraph{Timeline and source relations of multi-scenario and multi-agent trajectories}\label{sec:2.3.6.1}

By 2024, projects already differed in how they varied instructions, represented actions and connected agents to environments (Figure~42).

\begin{figure}[!htb]
\centering
\surveypicture{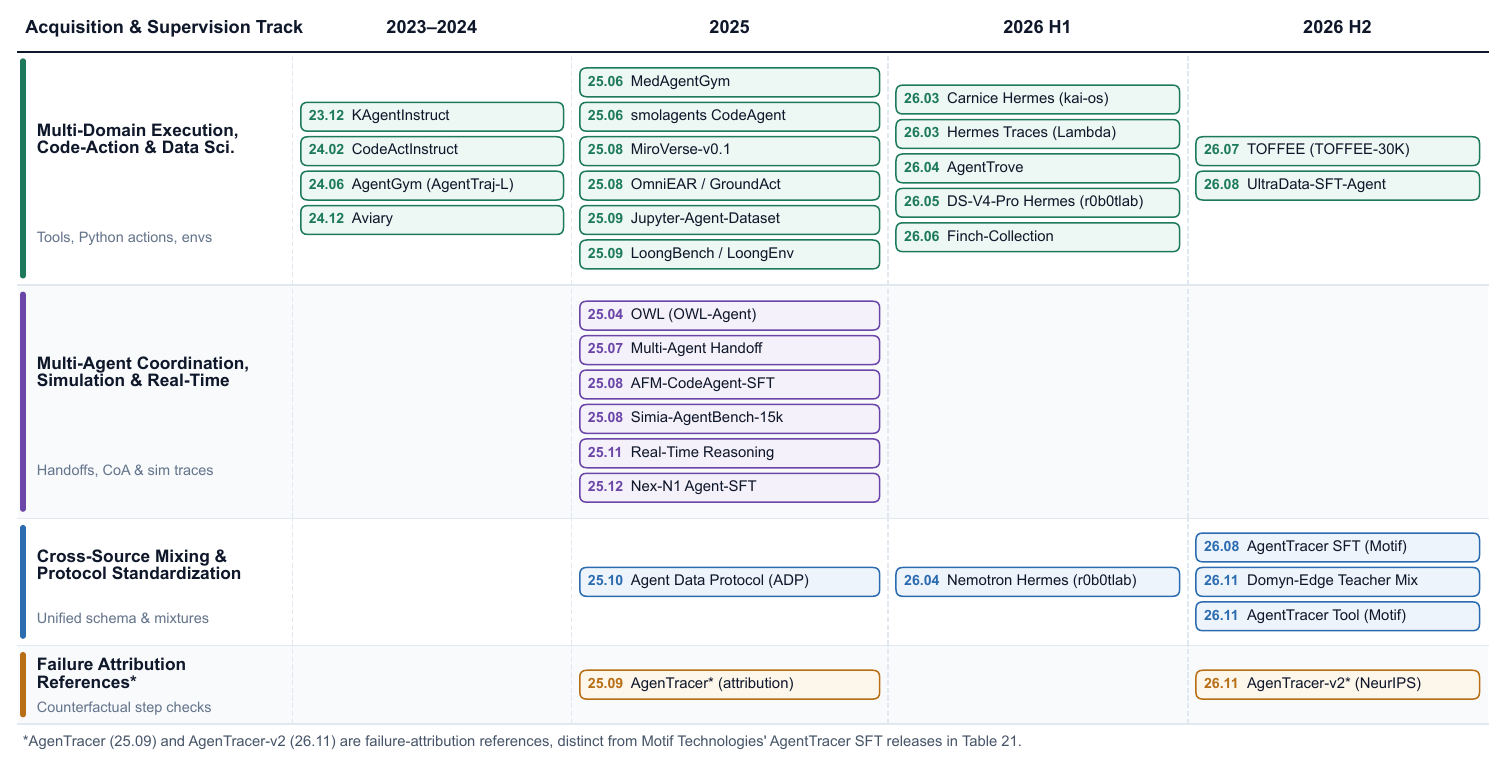}
\surveyfigcaption{Figure 42}{Collection and supervision of multi-agent trajectories over time.}
\end{figure}

KAgentInstruct~\cite{r273} varied prompt templates on the same tasks to separate task skill from prompt memorization, CodeActInstruct~\cite{r168} unified multi-domain actions in executable Python, and AgentGym~\cite{r274} and Aviary~\cite{r275} exposed unified interfaces across diverse environments. In 2025, multi-agent coordination (OWL~\cite{r239}, Multi-Agent Handoff~\cite{r277}, AFM-CodeAgent~\cite{r174,r638}), code-as-action and data-analysis corpora (smolagents CodeAgent~\cite{r173}, Jupyter-Agent~\cite{r177}, MedAgentGym~\cite{r276}, Project Loong~\cite{r587}), live tool execution (MiroVerse~\cite{r278}), embodied and real-time simulation (OmniEAR~\cite{r592}, Real-Time Reasoning~\cite{r279}), model-simulated environments (Simia~\cite{r240}), and stock trajectory standardization (ADP~\cite{r593}) developed in parallel. Entries in 2026 expanded multi-tool orchestrator collections under the Hermes harness~\cite{r254,r282,r283,r193} and narrowed the unit of record and verification: AgentTrove~\cite{r284} separated a full exploration archive from curated subsets, Finch-Collection~\cite{r285} logged score deltas across adjacent candidate solutions, and the AgenTracer studies~\cite{r627,r628} isolated outcome-changing failure steps. These differences reflect branching research goals rather than a single linear lineage. Entries follow original entry months with no ordering within the same month. Starred AgenTracer works are failure-attribution references and are distinct from Motif Technologies' AgentTracer SFT releases in Table 21.

\FloatBarrier

Figure 43 distinguishes three relations that are easily conflated. First, in direct in-table reuse, Nemotron-Nano Hermes Agent Traces (r0b0tlab)~\cite{r283} draws its \texttt{lambda-kimi} and \texttt{lambda-glm51} subsets from Hermes Agent Reasoning Traces (Lambda)~\cite{r282} while mixing in additional sources, so it is neither an official NVIDIA release nor a renamed copy of the Lambda set.

\begin{figure}[!htb]
\centering
\surveypicture{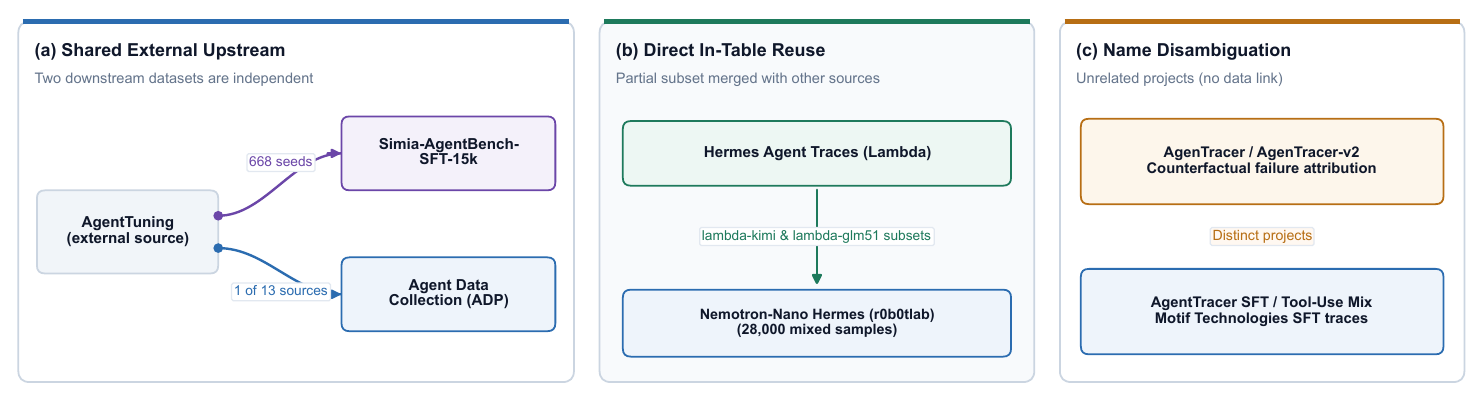}
\surveyfigcaption{Figure 43}{Shared sources, partial reuse and project-name disambiguation.}
\end{figure}

Second, in shared upstream reuse, Simia-AgentBench-SFT-15k~\cite{r240} expands 668 real AgentTuning traces as seeds and Agent Data Collection~\cite{r593} includes AgentTuning as one of 13 input sources without either deriving from the other, while OmniEAR and GroundAct~\cite{r592} are two names for the same project. Third, \textbf{AgenTracer} and \textbf{AgentTracer} are unrelated projects. AgenTracer~\cite{r627} uses counterfactual replay and fault injection to locate failure-inducing agents and steps in TracerTraj, and AgenTracer-v2~\cite{r628} uses deterministic rollback in Tracer-Flywheel to generate about 8,000 annotated failure trajectories. The similarly named AgentTracer releases from Motif Technologies~\cite{r288,r290} in Table 21 instead provide conversations for supervised fine-tuning. Two releases that use the same upstream source need not depend on one another.

\FloatBarrier
\paragraph{Task definition, trajectory acquisition, and evidence verification}\label{sec:2.3.6.2}

\textbf{Task definition and trajectory acquisition.} Construction starts by specifying goals, visible context, allowable actions, multi-agent handoff rules, and completion criteria (Figure 44). The central choice is who produces the next observation. In execution collection, actions go to live tools, sandboxes, or simulators that return real observations. In model simulation, a model generates both actions and simulated observations from tool specs, rules, and seed traces. In stock reuse, curators standardize existing logs without re-executing tools. Paths can also be combined, such as keeping questions and ground truth from public QA sets and re-running them inside a unified harness.

\begin{figure}[htb]
\centering
\surveypicture{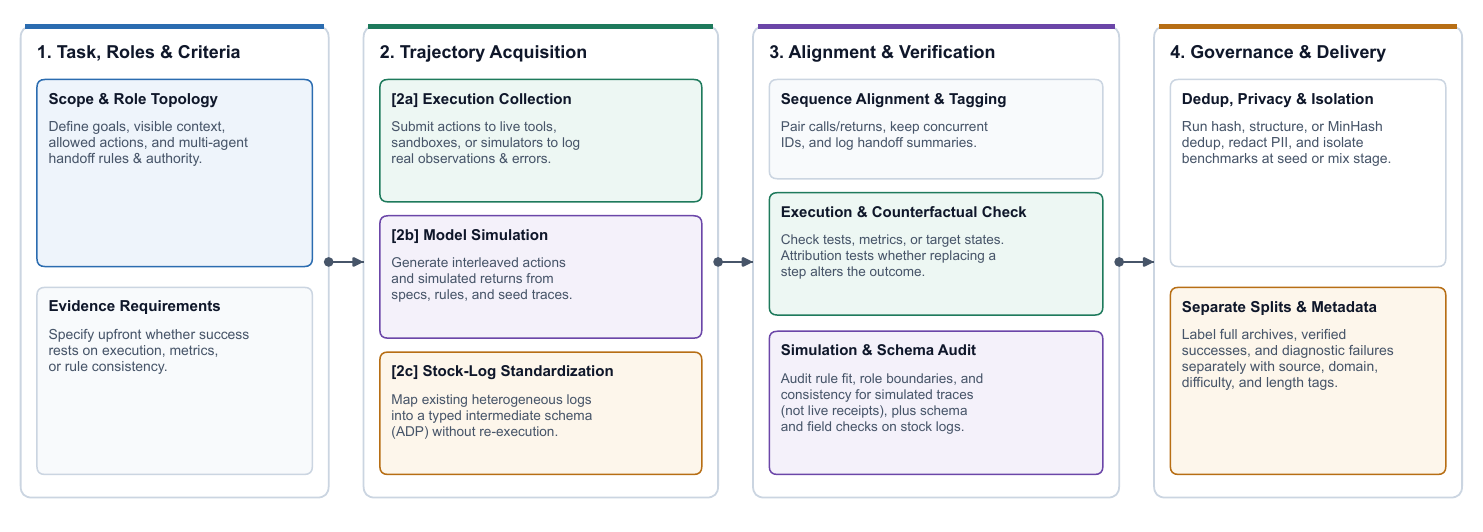}
\surveyfigcaption{Figure 44}{Acquisition and verification of multi-agent records.}
\end{figure}

\textbf{Sequence alignment and evidence verification.} Interaction logs must separate instructions, actions, and observations, pair calls with returns, track concurrent call IDs, and preserve control transfers and handoff summaries across agents. Verification must match the claim. Schema checks confirm only parseability, whereas unit tests, query results, or target states establish task completion. Attributing a failure to a single step further requires checking whether replacing that step changes the outcome. Consistent simulated observations still do not equal real tool receipts.

\textbf{Quality governance and corpus arrangement.} Deduplication, privacy redaction, and benchmark isolation can run at the seed, trajectory, or final mixture stage. Filtering depends on downstream use. Collecting positive demonstrations filters by final state, error-recovery data must distinguish mid-run recovery from total failure, and failure attribution requires keeping failed runs intact. Full archives, verified success subsets, and diagnostic failure splits should therefore be labeled separately alongside source, domain, difficulty, and length metadata.

\paragraph{Differentiated designs of multi-scenario trajectory datasets}\label{sec:2.3.6.3}

Table 21 covers multi-domain execution traces, multi-agent handoff and simulation corpora, and cross-source protocol mixtures, separating task instances, state transitions, and full conversations.

\begingroup\surveyTableType
\setlength{\SurveyColSpace}{\dimexpr\linewidth-4\tabcolsep\relax}
\renewcommand{\arraystretch}{1.13}
\begin{longtable}{@{}>{\RaggedRight\arraybackslash}p{0.2\SurveyColSpace}>{\RaggedRight\arraybackslash}p{0.45\SurveyColSpace}>{\RaggedRight\arraybackslash}p{0.35\SurveyColSpace}@{}}
\surveyTableTitle{Table 21}{Differentiated construction of general multi-scenario and multi-agent trajectory data}\\[2pt]
\toprule
\rowcolor{surveytablehead}
\textbf{Dataset / date} &
\textbf{Task sources and construction} &
\textbf{What the evidence establishes} \\
\midrule\endfirsthead
\surveyTableContinuation{Table 21}{Differentiated construction of general multi-scenario and multi-agent trajectory data}\\[2pt]
\toprule
\rowcolor{surveytablehead}
\textbf{Dataset / date} &
\textbf{Task sources and construction} &
\textbf{What the evidence establishes} \\
\midrule\endhead
\midrule\endfoot
\bottomrule\endlastfoot
\surveyDatasetDate{KAgentInstruct (KwaiAgents)}{2023.12}{\cite{r273}} &
The authors factor system prompts into six slots (persona, instruction, tools, memory, goal, and output format), cluster queries to draft candidate templates, and screen 18,005 templates against mature baselines on planning, tool selection, and argument filling. Memory slots include irrelevant turns, conflicting facts, and invalid calls alongside rule-ordered multi-turn dialogues. &
Varying templates tests competence beyond a single prompt and excludes phrasing that cannot be parsed. The memory tests ask whether earlier information is used when later rules require it, not merely whether that information is present. \\\addlinespace[3pt]
\surveyDatasetDate{CodeActInstruct}{2024.02}{\cite{r168}} &
CodeActInstruct represents actions as executable Python in 7,139 multi-turn interactions spanning question answering, mathematics, programming, table reasoning, and embodied tasks. &
The tasks share a code-action interface, but are not confined to repository-level software engineering. Some check the answer directly. Others require the environment to reach a specified state. \\\addlinespace[3pt]
\surveyDatasetDate{AgentGym (AgentTraj-L)}{2024.06}{\cite{r274}} &
The platform wraps 14 environments and 89 task types as standalone services and mixes native prompts, rule generation, model expansion, crowdsourcing, and human or heuristic demos where strong models struggle. Filtering by environment success signals while isolating AgentEval yields 14,485 trajectories in AgentTraj-L. &
Service wrappers avoid a new collector for each environment. People supply demonstrations where expert models fail. Outcome checks on an isolated benchmark distinguish finishing a conversation from solving its task. \\\addlinespace[3pt]
\surveyDatasetDate{Aviary (Environment and Accompanying Data)}{2024.12}{\cite{r275}} &
The authors cast static scientific problems as language decision processes with actions, observations, and rewards. Literature QA builds split-specific paper pools with distractors, open scientific tasks use external simulation metrics, and sampling weights adapt to historical pass rates to prioritize harder problems. &
Interactive episodes reveal how agents gather evidence and limit retrieval shortcuts. Grading allows multiple valid scientific solutions. Sampling limits the share of easy, high-scoring demonstrations. \\\addlinespace[3pt]
\surveyDatasetDate{OWL (OWL-Agent)}{2025.04}{\cite{r239}} &
The framework combines retrieval, table, math, and multimodal tasks from four sources under separate planner, coordinator, and worker roles that log decomposition, execution, and replanning. Filtering by ground-truth answers, semantic judges, or similarity yields 1,599 expert trajectories and 1,009 comparison pairs in the paper, with 1,564 planner conversations on the public \texttt{OWL-SFT} card. &
Multi-domain tasks keep planning from overfitting to one tool family and separate high-level plan quality from worker execution. Public documentation provides no evidence of reusing LoongBench examples. \\\addlinespace[3pt]
\surveyDatasetDate{MedAgentGym}{2025.06}{\cite{r276}} &
The release unifies 72,413 task instances across 129 categories and 12 biomedical scenarios into questions, verifiable outcomes, and optional external resources, checked via execution output signatures, server responses, or predictive metrics. Step-by-step hints are stripped, statistical parameters are perturbed and recomputed, 10-gram checks remove benchmark overlap, and debugging runs inside isolated sandboxes. &
Outcome signatures avoid grading by literal code similarity, while hint removal prevents copying solution outlines. In-distribution and out-of-distribution splits test transfer, and task counts do not equal collected trajectory counts. \\\addlinespace[3pt]
\surveyDatasetDate{smolagents CodeAgent Traces}{2025.06}{\cite{r173}} &
The collection records multi-turn Python code-action traces across SimpleQA (14,164), Frames (8,904), MATH (5,362), and SciBench (4,535), linking each question, model, source, and message sequence to a reference answer and prediction (32,965 \texttt{train} and 17,073 \texttt{filtered} rows). &
Using Python code blocks as an action syntax spans QA, multi-hop search, math, and science rather than software engineering. The \texttt{is\_correct} field grades only the final answer, so step analysis requires the full message sequence. \\\addlinespace[3pt]
\surveyDatasetDate{Multi-Agent Handoff Synthetic Dataset}{2025.07}{\cite{r277}} &
Handoff graphs connect specialist roles and their tools. Each handoff records the next role and a context summary. Simulated users change goals, withhold facts and trigger multi-hop transfers or follow a planned route. Sender and receiver views of the 2,199 public records support audits of timing, summary fidelity and loops. &
Structured handoffs distinguish control transfer from ordinary replies and cover cases where agents should not transfer immediately. Dual-perspective checks isolate premature handoffs from repeated questioning caused by lossy summaries. \\\addlinespace[3pt]
\surveyDatasetDate{AFM-\allowbreak{}CodeAgent-\allowbreak{}SFT-\allowbreak{}Dataset}{2025.08}{\cite{r174,r638}} &
Chain-of-Agents distills multi-agent traces from LiveCodeBench, Codeforces, Skywork-OR1, ReTool and DAPO-Math. The records preserve planning, code generation, execution and reflection across roles. The paper reports 59,929 filtered examples. The public index lists 59,939 training records. &
Competitive coding tasks use unit tests while math tasks use answer checks inside one multi-role distillation trace. Study and release counts measure trajectories rather than individual tool calls. \\\addlinespace[3pt]
\surveyDatasetDate{MiroVerse-\allowbreak{}v0.\allowbreak{}1}{2025.08}{\cite{r278}} &
The authors extract cross-document facts from hyperlink subgraphs, prune external links, and make entity and time constraints indirect. Across 11 open-source seed sets, only questions and ground truth are kept for fresh tool rollouts under single-agent and master-worker setups, separating main and browsing traces while filtering loops, invalid calls, and repeated external errors. &
Indirect constraints limit keyword shortcuts. Re-execution puts heterogeneous sources under the same tool conditions. A matching final answer cannot rescue a run that fails process checks. \\\addlinespace[3pt]
\surveyDatasetDate{OmniEAR / GroundAct (EAR-Bench / GA-Bench)}{2025.08}{\cite{r592}} &
Scene graphs encode spatial relations, object attributes and tool capabilities. Task goals and assertions are generated together. Load constraints make some tasks require collaboration without asking for it explicitly. Rule checks, two human reviews and expert simulation leave 1,500 scenes and 16,592 task instances. The public card counts 30,225 records. &
Physical preconditions rule out plausible-sounding actions that cannot be executed. Explicit teamwork instructions remain distinct from an agent's decision to coordinate. Replaying the simulation exposes contradictory or unsolvable tasks. \\\addlinespace[3pt]
\surveyDatasetDate{Simia-\allowbreak{}AgentBench\allowbreak{}-\allowbreak{}SFT-\allowbreak{}15k}{2025.08}{\cite{r240}} &
The pipeline starts with 668 real AgentTuning traces checked for completeness, logic and format. Given valid tools, state rules and examples, a model generates interleaved actions and simulated observations in one pass. Deterministic syntax repair and removal of out-of-scope tools accompany the expansion to 15,000 traces. &
Real seeds supply the interaction format without requiring a live backend at each turn. Syntax and tool-scope checks constrain the simulated exchanges but do not verify their returns against a live service. \\\addlinespace[3pt]
\surveyDatasetDate{Jupyter-\allowbreak{}Agent-\allowbreak{}Dataset}{2025.09}{\cite{r177}} &
Synthesizes data-analysis QA pairs and executable notebook traces from Kaggle notebooks and linked data files. The release contains 51,389 synthetic notebooks in both explicit-reasoning and non-reasoning variants. &
The \texttt{executor\_\allowbreak{}type} field distinguishes E2B sandbox execution from LLM simulation. Simulated outputs preserve dialogue structure but do not verify execution on real data files. \\\addlinespace[3pt]
\surveyDatasetDate{Project Loong: LoongBench / LoongEnv}{2025.09}{\cite{r587}} &
The collection organizes 8,729 seeds across 12 reasoning domains into questions, reference answers, and Python solvers, then expands questions via rewriting, recursion, and added constraints. Verifiers check symbolic equivalence, units, or tolerances, audit hardcoded answers, and compare solver outputs against solutions written in natural language. &
Program checks prevent runnable code from passing without performing the required calculation and catch mismatches between prose reasoning and code output. The release provides multi-domain verifiable reasoning and code-solving environments rather than conversations about a customer service request. \\\addlinespace[3pt]
\surveyDatasetDate{Agent Data Protocol / Agent Data Collection}{2025.10}{\cite{r593}} &
A strongly typed intermediate protocol connects 13 sources, separating API calls, code, and message actions from text and webpage observations. Raw archives remain intact as each source maps to the intermediate schema and then to target harnesses, with field checks and downsampling of oversized sources. &
Typed schemas prevent webpage states, code, and calls from collapsing into plain text and cut $D \times A$ source-to-harness converters down to $D + A$ traceable adapters while curbing head-source dominance. \\\addlinespace[3pt]
\surveyDatasetDate{Real-Time Reasoning Traces}{2025.11}{\cite{r279}} &
Built on RealtimeGym, the release records step-by-step states, actions, scores, and optional reasoning traces across three evolving environments (Freeway, Snake, and Overcooked) under three cognitive loads, four token-pressure budgets (4k-32k), eight seeds, and three agent modes (reactive, planning, and agile). &
Interactive game episodes test when to act immediately versus continue planning as environment state changes under finite token budgets. Step scores reflect simulated environment progress rather than a measurement of elapsed time. \\\addlinespace[3pt]
\surveyDatasetDate{Nex-N1 Agent-SFT}{2025.12}{\cite{r280}} &
The system builds multi-layer role topologies automatically with natural-language context isolation, uses inverse-frequency sampling across task types, and exports seven formats. Visual deliverables receive binary checks, and long logs undergo windowed audits for invalid tools, loops, and false completion claims. &
Automated topology generation lowers multi-agent setup and context overhead, while inverse-frequency sampling reduces dependence on one tool protocol. Windowed audits separate claimed completion from verified deliverables. \\\addlinespace[3pt]
\surveyDatasetDate{Carnice GLM-5 Hermes Traces (kai-os)}{2026.03}{\cite{r254}} &
The collector filters prompts requiring private accounts or hidden state, attaches starter fixtures where needed, and routes local, web, and long-horizon prompts through isolated Hermes workspaces covering terminal, filesystem, code, browser, and web-search tools. Host paths are normalized across raw, base kept (1,780), strict high-quality (1,627), and rejected splits. &
Isolation prevents cross-task state leakage and avoids blaming models for missing setup, while separate splits preserve failures for auditing or DPO. The 1,627 strict traces are a subset of the 1,780 kept traces and cannot be summed. \\\addlinespace[3pt]
\surveyDatasetDate{Hermes Agent Reasoning Traces (Lambda)}{2026.03}{\cite{r282}} &
The collector configures per-teacher tool and reasoning parsers, preserves concurrent tool calls, and runs live actions across terminal, filesystem, and browser tools to log returns, errors, and fixes under role-separated schemas (7,055 \texttt{glm-5.1} and 7,646 \texttt{kimi} public rows). Community filtered variants screen parseability, recovery, and outcome checks. &
Preserving concurrent invocations avoids reading parallel calls as sequential dependencies, and live execution grounds strategy changes. Raw collection remains distinct from community-filtered derivatives. \\\addlinespace[3pt]
\surveyDatasetDate{Nemotron-\allowbreak{}Nano Hermes Agent Traces (r0b0tlab)}{2026.04}{\cite{r283}} &
Curated by r0b0tlab to fine-tune Nemotron-3-Nano as a local Hermes agent (not an official NVIDIA release), the dataset mixes Kimi and GLM live execution traces from Lambda with two additional reasoning and targeted synthetic sources while tagging provenance. Content hashing, dialogue-structure dedup, MinHash filtering, and category resampling produce 28,000 samples retaining full dialogues, initial tasks, and IDs linking calls to responses. &
Multi-source mixing covers complex reasoning and tool workflows absent from one collector, while multi-level deduplication catches both verbatim copies and reworded duplicate workflows without mismatching repeated call returns. \\\addlinespace[3pt]
\surveyDatasetDate{AgentTrove}{2026.04}{\cite{r284}} &
The project organizes 219 sub-datasets inside a shared execution harness and sandbox across multiple teachers while varying turn budgets and history summaries. It archives 1,696,847 (about 1.7M) successful and failed runs with provenance and outcome metadata, alongside a 100,000-trace curated subset built from controlled ablations, depth, and source quality. &
Unified execution separates task-source, teacher, and budget effects, while keeping the failure denominator identifies tasks where success is scarce. Curated splits let teams test source quality rather than assuming the full archive consists entirely of successful attempts. \\\addlinespace[3pt]
\surveyDatasetDate{DeepSeek-\allowbreak{}V4-\allowbreak{}Pro Hermes Traces (r0b0tlab)}{2026.05}{\cite{r193}} &
The card reports 19,331 multi-turn ChatML and Hermes reasoning traces from DeepSeek V4 Pro across four token-length tiers (2K-16K), spanning 138K calls across terminal, file, code-execution, web-search, memory, session-search, skill-management, task-delegation, and scheduling tools. &
Length tiers support selection by context budget across a broad multi-tool orchestrator suite. A complete JSON-repaired message sequence does not independently establish task success. \\\addlinespace[3pt]
\surveyDatasetDate{Finch-\allowbreak{}Collection}{2026.06}{\cite{r285}} &
Across 371 open optimization tasks requiring non-trivial search with executable continuous scorers, the pipeline conditions on parent solutions, search history, and evaluation feedback to produce local edits or full rewrites, treating each state transition as one example. Filtering invalid scorers and crashes yields 156,731 valid transitions labeled as improved, tied, or degraded relative to the parent. &
Transition-level grading compares candidates without requiring a unique optimum and distinguishes local refinement from broad rewriting. Crash filtering separates degraded solutions from broken evaluators. \\\addlinespace[3pt]
\surveyDatasetDate{TOFFEE (TOFFEE-30K)}{2026.07}{\cite{r286}} &
The builders extract only underlying file structures from seven benchmarks without reusing original questions or answers, then screen tasks for accessibility, solvability, stability, and non-triviality. Model reasoning depth adapts dynamically to task state and budget, with acceptance requiring both intermediate evidence and correct final answers across 30,000 records. &
Using file schemas without benchmark prompts reduces contamination while avoiding unsolvable synthetic tables. Evidence checks filter out paths that guess the final answer without supporting steps. \\\addlinespace[3pt]
\surveyDatasetDate{UltraData-\allowbreak{}SFT-\allowbreak{}Agent-\allowbreak{}2609}{2026.08}{\cite{r287}} &
The curators sample each task type across multiple harnesses, tool schemas, and prompt constraints, tagging difficulty, language, and deliverable type. Acceptance matches the deliverable (numeric checks, test suites, file openability, or evidence tracing) inside a nine-dimensional check for format, behavior, outcomes, privacy, and contamination, keeping redacted error-recovery chains while masking individual flawed turns. &
Cross-harness sampling reduces framework lock-in, and deliverable checks stop well-formatted traces with broken artifacts from passing. Turn-level masking avoids discarding whole long trajectories on the basis of one failed action. \\\addlinespace[3pt]
\surveyDatasetDate{AgentTracer SFT Trajectories (Motif)}{2026.08}{\cite{r288}} &
Motif Technologies reports 1,023 multi-turn Kimi-K3 trajectories: 400 document QA, 300 retrieval, 299 tool use and 24 software engineering. &
Each record includes tool schemas, step-level calls, and trajectory-level evaluation metadata. An outcome label alone does not identify which step caused a failure. \\\addlinespace[3pt]
\surveyDatasetDate{Domyn-Edge Teacher Agentic Mix}{2026.11}{\cite{r289}} &
The public \texttt{sft} configuration combines tool use, software engineering, reasoning, deep research, and function calling into 5,562,889 training conversations and 291,167 test conversations. &
The 5,854,056 conversations (57.60 billion tokens) span both splits and count conversations rather than unique tasks. Source and license fields support comparisons across contributing providers. \\\addlinespace[3pt]
\surveyDatasetDate{AgentTracer Tool-Use SFT Mix (Motif)}{2026.11}{\cite{r290}} &
The release contains 5,756 SFT records: 4,162 multi-hop QA, 1,221 web search, 180 memory, 101 multi-turn tool use, 89 abstention, and 3 single-turn tool use. &
The web search records retain calls, reasoning, and answers but replace tool outputs with placeholders. Original search observations are not recoverable from these fields. \\
\surveyTableEndGuard
\end{longtable}\endgroup

Table 21 illustrates why the size of a release alone does not measure exposure to a behavior. Domyn-Edge~\cite{r289} includes a held-out test split, and the web search subset of Motif's AgentTracer Tool-Use SFT Mix~\cite{r290} omits the original tool results. To measure supervision for error recovery, count training sequences that preserve both the observed error and a subsequent correction, and check whether the correction contributes to the loss. Under matched post-training settings, the full agentic mid-training stage improved Youtu-LLM 2B on five of six benchmarks. This comparison does not isolate multi-scenario trajectories from the other trajectory types. Adding the stage raised SWE-bench Verified single-attempt resolution from 12.4\% to 17.7\% while BFCL V3 dipped from 59.3\% to 58.0\%~\cite[Table~14]{r619}. On general failure reuse, EEF~\cite{r635} selects useful actions from failed expert demonstrations while removing harmful steps. Multi-scenario corpora thus benefit from isolating transferable process supervision rather than mixing unfiltered logs.

\subsection*{Chapter Summary}\phantomsection\addcontentsline{toc}{subsection}{Chapter Summary}

Mid-training makes specific relationships more frequent or more explicit. Document-aligned translations preserve cross-sentence references that isolated sentence pairs discard. Synthetic long-context tasks attach verifiable targets to native long texts rather than replacing those texts. Agent trajectories record how decisions change after an observation, across software engineering, terminal use, web research, tool calling, mathematical reasoning, and multi-agent interaction. Two design choices cut across these settings: which events are observed rather than simulated, and which recorded tokens contribute to the loss. Neither is determined by trajectory length alone.

%% file: sections/vision-pretraining.tex
\section{Vision Pretraining}\label{sec:3}

A web document supplies the order in which text and images appeared. A video supplies observations of a scene over time. Both retain relationships that disappear when the material is split into independent image-caption pairs. Paired images and captions can still contribute to pretraining, particularly when the target is a local correspondence. Chapter 4 groups paired and multi-image tasks by the supervision they provide, irrespective of training stage.

\subsection{Native Web Pages and Documents}\label{sec:3.1}

The sampling unit in a native multimodal corpus may be a web page, a rendered PDF page, or an entire document. On the web, paragraphs, illustrations, and captions occur in a recorded order. In a PDF, text and page coordinates locate an equation or table. In a paper or textbook, a figure number or subfigure label may bind an illustration to a passage several paragraphs away. Each source also has failure modes: proximity on a web page is weak evidence of relevance, and a correct PDF text layer need not give the correct reading order. Sample construction determines which of these relationships remain available to the model.

Separate text and image filters cannot detect a clean paragraph paired with the wrong illustration. A document parser should preserve direct evidence of the association, such as a DOM position, page coordinates, or a LaTeX figure reference. If the anchor is lost, sentence-image matching estimates a correspondence rather than recovering an observed one. A release can record that distinction, impose a confidence threshold, or omit the uncertain pair.

\subsubsection{Two evolution routes of multimodal web and document corpora}\label{sec:3.1.1}

On the timeline, two parallel paths can be distinguished.

\begin{figure}[!htb]
\centering
\surveypicture{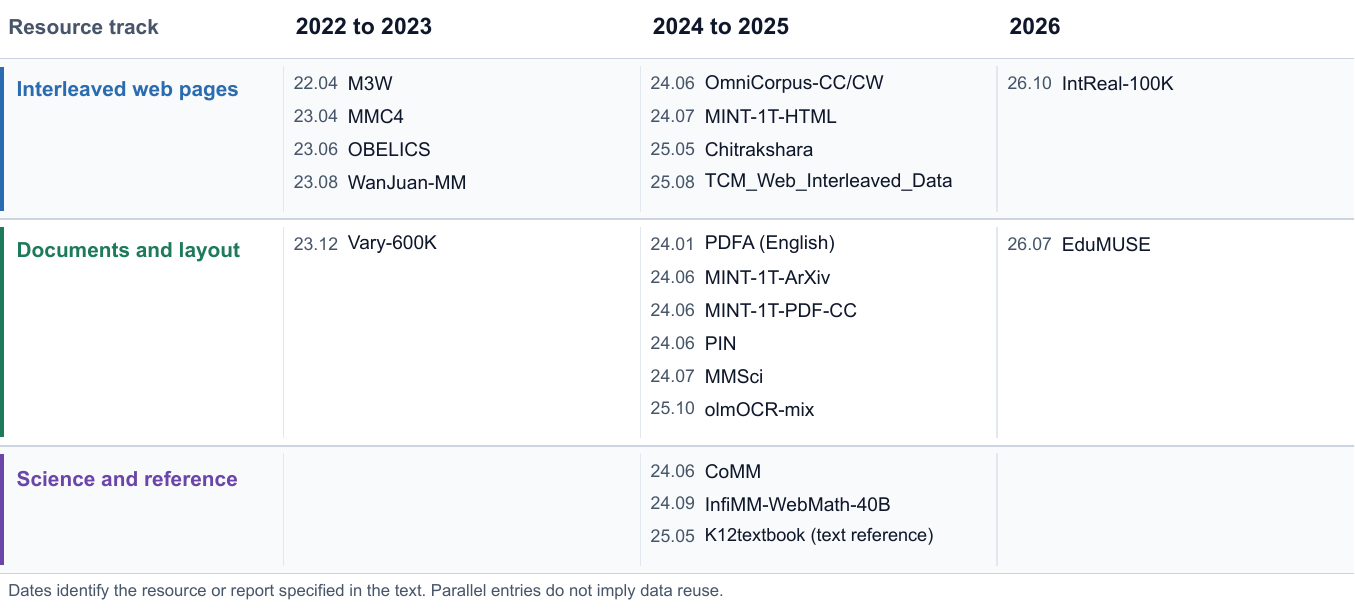}
\surveyfigcaption{Figure 45}{Chronology of interleaved web and document data.}
\end{figure}

M3W \cite{r291} preserves the order of text and images on web pages. MMC4 \cite{r594} starts from C4 text and assigns images to sentences using CLIP features. The resulting positions are inferred, not observed in the original page. The OBELICS paper \cite{r292} reports 141 million Common Crawl web documents with 353 million interleaved images and 115 billion text tokens. Document collections preserve other evidence. Vary-600K restores paragraphs, PDFA \cite{r295} recovers multi-column reading order, and PIN \cite{r299} pairs local illustrations with an image of the overall layout. In the June and July 2024 MINT-1T subsets, similar output sequences can come from HTML node order, PDF coordinates or explicit LaTeX figure references. CoMM \cite{r296} asks whether individually plausible pairs also form a coherent tutorial or story. Figure 45 shows chronology, not inheritance. OBELICS and PIN are dated by their first preprints. The October 2025 olmOCR-mix entry compares releases 0225 and 1025. Table 22 includes MinerU and K12-KGraph as related resources without using nearby dates to infer their release dates.

\FloatBarrier

Figure 46 shows two kinds of upstream relation for multimodal web and document corpora: incorporating existing samples and following a processing pipeline. In Figure 46(a), PIN \cite{r299} combines DocLayNet \cite{r430}, OBELICS \cite{r292} and MMC4 \cite{r594}, and MMC4 itself rebuilds pairs by locating original images from C4 \cite{r3} text via URL. MINT-1T-HTML \cite{r301} and Chitrakshara \cite{r304} borrow only the pipeline or framework of OBELICS and do not reuse its samples. Common Crawl use, a shared hashing algorithm or compatible output formats do not establish a transfer of samples. Nor is K12textbook a documented data source for K12-KGraph.

\begin{figure}[htb]
\centering
\surveypicture{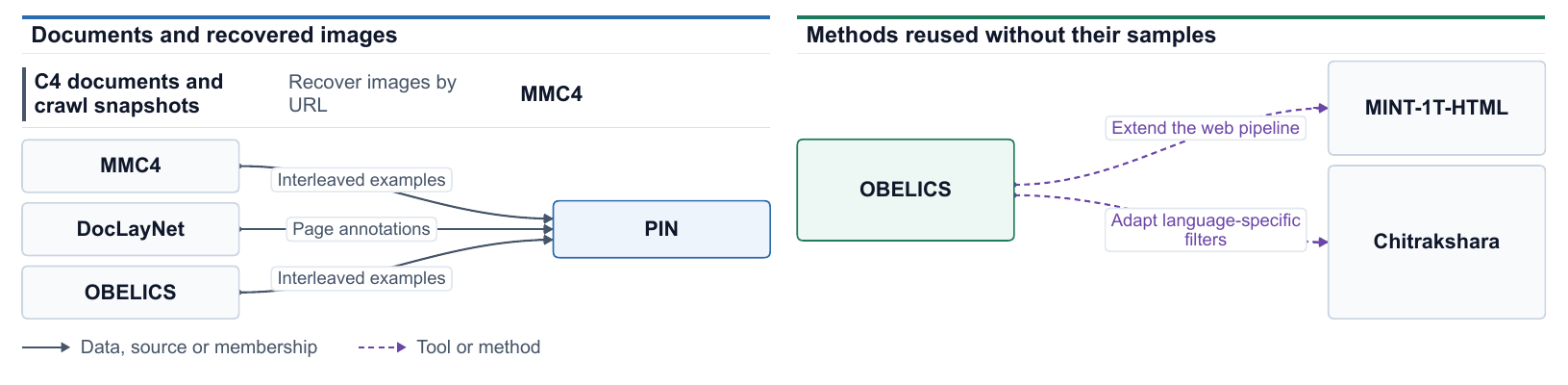}
\surveypanelcaption{Figure 46 (a)}{Source documents, samples and processing methods.}
\end{figure}

\FloatBarrier

In Figure 46(b), SafeDocs PDF only provides raw documents to PDFA \cite{r295}, and OpenWebMath \cite{r55} contributes only positive examples for the initial classifier of InfiMM-WebMath-40B \cite{r302}. TCM\_Web\_Interleaved\_Data \cite{r44} reuses the filtered articles of TCM\_Web\_Corpus \cite{r44}, while M3W \cite{r291} and WanJuan-MM \cite{r293} borrow only the cleaning and filtering pipelines of MassiveWeb and WanJuan.

\begin{figure}[htb]
\centering
\surveypicture{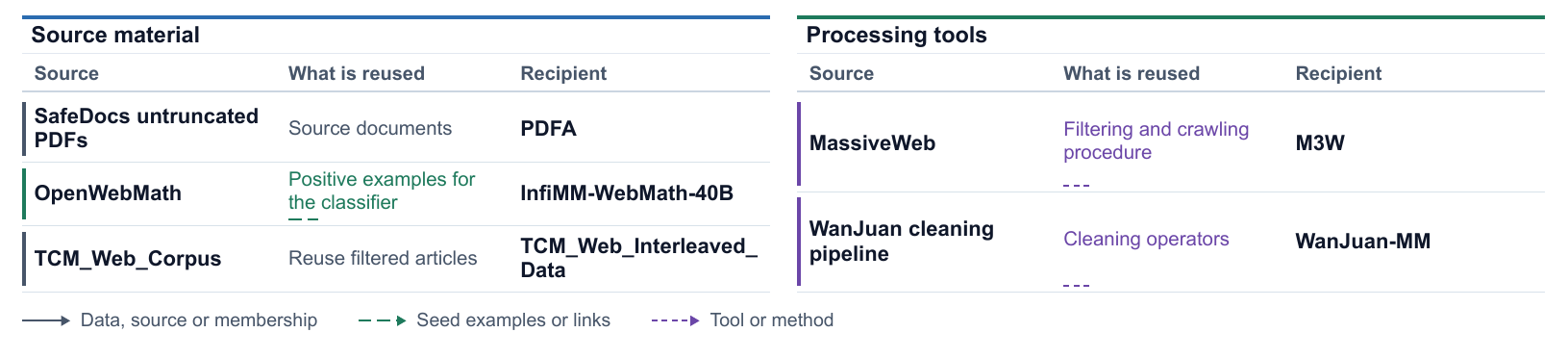}
\surveypanelcaption{Figure 46 (b)}{Document supply and reuse of processing tools.}
\end{figure}

\FloatBarrier

\subsubsection{Preserving structural evidence and choosing the sampling unit}\label{sec:3.1.2}

\textbf{(1) Define the source and sampling unit.} Start with the relationship the task requires. A multi-image reference needs the positions of paragraphs and illustrations. Page transcription needs a page image and a reliable text layer or annotation. A composite scientific figure or textbook exercise may also need subfigure labels, exercise numbers, or chapter indices. Record URLs, snapshots, and article or page identifiers before filtering damaged files, blank pages, or material outside the intended language or source domain (Figure 47).

\begin{figure}[htb]
\centering
\surveypicture{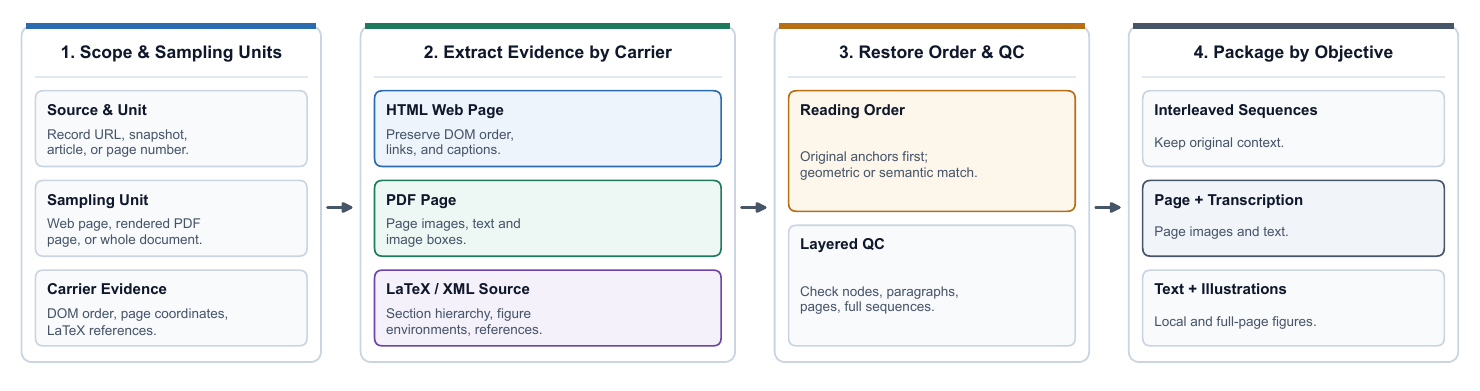}
\surveyfigcaption{Figure 47}{Construction pipeline centered on preserving structural evidence.}
\end{figure}

\textbf{(2) Parse by carrier and retain evidence for establishing corresponding relationships.} For HTML, simplify the Document Object Model (DOM), extract the body, headings, illustrations, and captions, and preserve the order of nodes. For native PDF, extract words or text blocks with bounding boxes, and render the page synchronously when necessary, but this method cannot be directly applied to scanned pages without a reliable text layer. For structured sources like LaTeX or XML, parse the document hierarchy and image references, and expand subfiles when necessary. It is inappropriate to flatten this into pure text too early: once node positions, page coordinates, or source code references are lost, it will be difficult to infer the relationships that were originally directly readable.

\textbf{(3) Recover reading order and choose an alignment unit.} DOM order and LaTeX figure environments provide direct anchors. If only page coordinates survive, columns and blocks must be reordered before images can be linked to adjacent text. When the original anchors are unavailable, matching is best confined to the document that supplied the image. MMC4 links images to sentences, MMSci distinguishes panels within composite figures, and EduMUSE retrieves evidence for an exercise from the same chapter. A whole-image similarity score cannot verify all three associations.

\textbf{(4) Hierarchically control quality and clearly define the scope of filtering.} Node-level rules handle broken links, small icons, and gibberish, while paragraph or page-level rules address template residues, redundant content, and extreme proportions of text to images. Sequence-level checks determine if the entire document is coherent. Different sources may have different meanings for the same threshold: MINT-1T's HTML subset considers images with a width-to-height ratio over 2:1 as candidates for banner noise, while the PDF subset relaxes the upper limit to 3:1 to preserve wide research figures. The Youtu-VL 2.0 pipeline~\cite{r620} removes images that fail its size or aspect-ratio checks but retains documents with usable images. If no image in a document can be decoded, the pipeline discards the whole document. Privacy checks, rights holder withdrawals, evaluation overlap checks, and cross-snapshot deduplication address separate risks.

\textbf{(5) Package the evidence required by the task.} Document-context modeling calls for an interleaved sequence with paragraph boundaries. Page recognition may instead require a page image paired with text, coordinates, or structural tags. Local crops and full-page images can coexist when both are needed. Release statistics should distinguish image URLs from downloaded files, unique images from repeated occurrences, and the full collection from its subsets.

\subsubsection{Construction differences across multimodal web and document datasets}\label{sec:3.1.3}

\begingroup\surveyTableType
\setlength{\SurveyColSpace}{\dimexpr\linewidth-4\tabcolsep\relax}
\renewcommand{\arraystretch}{1.13}
\begin{longtable}{@{}>{\RaggedRight\arraybackslash}p{0.2\SurveyColSpace}>{\RaggedRight\arraybackslash}p{0.45\SurveyColSpace}>{\RaggedRight\arraybackslash}p{0.35\SurveyColSpace}@{}}
\surveyTableTitle{Table 22}{Differentiated construction of multimodal web and document data}\\[3pt]
\toprule
\rowcolor{surveytablehead}
\textbf{Dataset / date} &
\textbf{Dataset-\allowbreak{}specific design} &
\textbf{Problems addressed} \\
\midrule\endfirsthead
\surveyTableContinuation{Table 22}{Differentiated construction of multimodal web and document data}\\[2pt]
\toprule
\rowcolor{surveytablehead}
\textbf{Dataset / date} &
\textbf{Dataset-\allowbreak{}specific design} &
\textbf{Problems addressed} \\
\midrule\endhead
\midrule\endfoot
\bottomrule\endlastfoot
\surveyDatasetDate{M3W}{2022.04}{\cite{r291}}\label{sr:22-1-0} &
\surveycircled{1} Continue the web scraping of MassiveWeb along the document hierarchy to extract images and record their insertion positions within the text. &
\surveycircled{1} Do not split multi-page webpages into isolated samples devoid of context. \\
\surveyRowCarry{22-1-0}{22-1-1}{M3W} &
\surveycircled{2} Mark images and image blocks with <image> and <EOC> tags. Randomly select consecutive 256 tokens at a time, retaining up to the first 5 images. &
\surveycircled{2} Mark block boundaries while keeping adjacent content within the token budget. \\
\surveyRowCarry{22-1-1}{22-1-2}{M3W} &
\surveycircled{3} With the corpus, randomly select either the previous or next image with equal probability, without altering the stored original order. &
\surveycircled{3} Random attention accommodates either text-first or image-first ordering. It is an augmentation, not a location label. \\\addlinespace[3pt]
\surveyDatasetDate{MMC4}{2023.04}{\cite{r594}}\label{sr:22-2-0} &
\surveycircled{1} Trace back to the Common Crawl snapshot of April 2019 using the C4 document URL to recover the original HTML and candidate images. &
\surveycircled{1} Reusing cleaned text without being constrained by its raw text format. \\
\surveyRowCarry{22-2-0}{22-2-1}{MMC4} &
\surveycircled{2} Split the text into sentences and use CLIP ViT-L/14 to compute the similarity matrix of all images and sentences within a page, then use the Jonker-Volgenant algorithm to find the global linear assignment. &
\surveycircled{2} Avoiding greedy matching across images to assign them to the same sentence. \\
\surveyRowCarry{22-2-1}{22-2-2}{MMC4} &
\surveycircled{3} Eliminate low-scoring matches and form subsets based on match confidence and image conditions. &
\surveycircled{3} Global optimality does not guarantee reliability for every pair, thus pruning low-scoring pairs is still necessary. \\\addlinespace[3pt]
\surveyDatasetDate{OBELICS}{2023.06}{\cite{r292}}\label{sr:22-3-0} &
\surveycircled{1} First perform language recognition, approximate deduplication, and text quality screening on multiple webpage snapshots, then download the images. &
\surveycircled{1} Avoid consuming download resources on low-quality or duplicated web pages. \\
\surveyRowCarry{22-3-0}{22-3-1}{OBELICS} &
\surveycircled{2} Simplify the DOM by removing non-content nodes and preserving line breaks, and extract text and images in the simplified order. &
\surveycircled{2} Strip web templates without losing paragraph breaks or image positions. \\
\surveyRowCarry{22-3-1}{22-3-2}{OBELICS} &
\surveycircled{3} Filter images, paragraphs, and entire documents separately, then clean by URL, image sets, domain names, and duplicate rows, and handle creator exit requests. &
\surveycircled{3} A single document score cannot identify all four issues: noisy images, repeated page filler, image galleries, and exclusions requested by rights holders. \\\addlinespace[3pt]
\surveyDatasetDate{WanJuan-MM}{2023.08}{\cite{r293}}\label{sr:22-4-0} &
\surveycircled{1} Combine Chinese encyclopedia, news and self-media articles. Use site-specific text selectors and WanJuan operators for cleaning and near-deduplication. &
\surveycircled{1} Minimizing false parsing of comments, navigation, and source declarations by a unified parser across different sites. \\
\surveyRowCarry{22-4-0}{22-4-1}{WanJuan-MM} &
\surveycircled{2} Keep the original order in news articles. For encyclopedia entries, place the lead summary before the main image and the remaining text after it. &
\surveycircled{2} Aligning entity definitions with main images using a wiki structure while preserving the narrative order of news. \\
\surveyRowCarry{22-4-1}{22-4-2}{WanJuan-MM} &
\surveycircled{3} For self-media articles, require no more than 15 images and at least twice the number of characters in the text compared to the number of images. &
\surveycircled{3} Image density is cheap to measure, but it cannot verify a neighboring passage as an image description. \\\addlinespace[3pt]
\surveyDatasetDate{Vary-600K}{2023.12}{\cite{r294}} &
\surveycircled{1} Synchronize the generation of page images, text, and character positions from native Chinese and English PDFs using PyMuPDF.\par \surveycircled{2} Combine BERT with context and position to determine whether a line is part of the same paragraph, using <lb> to explicitly distinguish paragraphs.\par \surveycircled{3} The extended version of Vary, which recompiles LaTeX formulas, tables, and text with multiple templates, and generates corresponding Markdown. This extension is not included in the Vary-600K, which consists of approximately 600,000 pages. &
\surveycircled{1} Transcribe from the source text layer rather than annotating every page manually. \surveycircled{2} Repair paragraph breaks caused by visual wrapping before interpreting model-specific markup. \surveycircled{3} Synthetic layouts supplement supervision. The core release is not exclusively synthetic. \\\addlinespace[3pt]
\surveyDatasetDate{PDFA (English subset)}{2024.01}{\cite{r295}}\label{sr:22-6-0} &
\surveycircled{1} Use the untruncated PDF downloaded upstream from SafeDocs as the source. &
\surveycircled{1} Repairing file damage caused by truncation at 1 MB in the original scraping. \\
\surveyRowCarry{22-6-0}{22-6-1}{PDFA} &
\surveycircled{2} Extract word and image boxes. Smooth the histogram of word-box left edges, detect peaks, and restore column order. Identify image boxes that overlap text. &
\surveycircled{2} Preventing multi-column text runs and distinguishing images from backgrounds. \\
\surveyRowCarry{22-6-1}{22-6-2}{PDFA} &
\surveycircled{3} Reject files over 100 MB and pages that take more than 500 ms to render. Verify decoding and retain coordinates in JSON so pages can be rendered on demand. &
\surveycircled{3} Reducing the probability of slow pages dragging batch processing by avoiding saving bitmap pages for multiple resolutions. \\\addlinespace[3pt]
\surveyDatasetDate{CoMM}{2024.06}{\cite{r296}}\label{sr:22-7-0} &
\surveycircled{1} The Tutorial for Directed Collection and Visual Storytelling generates story text for the original image sequence of StoryGen. \surveycircled{2} Score textual progression and completeness separately. Compare adjacent images as well as the entire sequence. &
\surveycircled{1} Increase the proportion of documents with clear steps or narrative relationships.\allowbreak{}\par \surveycircled{2} Distinguish between ``subject coherence with operational progress'' and ``jumping scenes'' as well as ``repeated frames.'' \\
\surveyRowCarry{22-7-0}{22-7-1}{CoMM} &
\surveycircled{3} CoMM filters obvious mismatches with CLIP, then checks whether each remaining image and text pair fits the preceding passage. &
\surveycircled{3} Filter samples where individual images or sentences seem relevant but the entire tutorial is misaligned. \\\addlinespace[3pt]
\surveyDatasetDate{MINT-\allowbreak{}1T-\allowbreak{}PDF-\allowbreak{}CC}{2024.06}{\cite{r297}}\label{sr:22-8-0} &
\surveycircled{1} From the WAT metadata of Common Crawl, PDF links are extracted with a limit of 50 MB and 50 pages, and pages without extractable text are removed. &
\surveycircled{1} Capping download and parsing costs can exclude long documents and scans. \\
\surveyRowCarry{22-8-0}{22-8-1}{MINT-\allowbreak{}1T-\allowbreak{}PDF-\allowbreak{}CC} &
\surveycircled{2} The text block bounding boxes are divided and sorted, and images are inserted at the nearest text block. &
\surveycircled{2} Recover interleaved sequences without HTML or source code. Spatial proximity alone cannot establish semantic relevance. \\
\surveyRowCarry{22-8-1}{22-8-2}{MINT-\allowbreak{}1T-\allowbreak{}PDF-\allowbreak{}CC} &
\surveycircled{3} Allow image aspect ratios up to 3:1. Remove duplicate paragraphs and frequent images within a snapshot, retain only the first occurrence of an image in each article, and process personal identifiers. &
\surveycircled{3} Keep wide research figures, remove repeated page headers and screen for personal information. Removing duplicates within a snapshot does not eliminate copies in other snapshots. \\\addlinespace[3pt]
\surveyDatasetDate{MINT-\allowbreak{}1T-\allowbreak{}ArXiv}{2024.06}{\cite{r297}}\label{sr:22-9-0} &
\surveycircled{1} Obtain the full LaTeX source code and accompanying images of the paper, identify the main file, and expand the input and include files. &
\surveycircled{1} Reconstruct the context of papers that have been fragmented into subfiles. \\
\surveyRowCarry{22-9-0}{22-9-1}{MINT-\allowbreak{}1T-\allowbreak{}ArXiv} &
\surveycircled{2} Remove the preamble, bibliography and selected citation or table markers. TexSoup locates figure environments so figures can be inserted in source order. &
\surveycircled{2} When there is explicit source code reference, the location of the image does not need to be guessed based on the coordinates of the PDF. The order of the source code is recorded, not the final pagination position of the floating body. \\
\surveyRowCarry{22-9-1}{22-9-2}{MINT-\allowbreak{}1T-\allowbreak{}ArXiv} &
\surveycircled{3} No additional web-text heuristics, image-safety filters or large-scale text deduplication are applied. &
\surveycircled{3} Over-\allowbreak{}cropping of standard scientific texts is reduced, but this cannot be used to conclude that the data does not contain repetition or risk. \\\addlinespace[3pt]
\surveyDatasetDate{OmniCorpus\allowbreak{}-\allowbreak{}CC/\allowbreak{}CW}{2024.06}{\cite{r298}}\label{sr:22-10-0} &
\surveycircled{1} English webpages and Chinese websites share a streamlined representation, retaining code, tables, lists, and quality metadata besides images. &
\surveycircled{1} Preserve each page's structure when aggregating material across languages. \\
\surveyRowCarry{22-10-0}{22-10-1}{OmniCorpus\allowbreak{}-\allowbreak{}CC/\allowbreak{}CW} &
\surveycircled{2} Text de-\allowbreak{}duplication is prioritized before image downloads, using Bloom filters to merge duplicate URL requests, and allocating resources based on actual throughput for each stage. &
\surveycircled{2} Reducing repeated downloads and visual scoring at the webpage level, avoiding bottlenecks caused by average allocation of resources at various stages. \\
\surveyRowCarry{22-10-1}{22-10-2}{OmniCorpus\allowbreak{}-\allowbreak{}CC/\allowbreak{}CW} &
\surveycircled{3} Residual noise is discovered through manual sampling and validated for the misdeletion rate of filtering rules on bilingual annotated samples. &
\surveycircled{3} Detect site- and language-specific boilerplate that a general filter may miss, such as links inviting the reader to continue. \\\addlinespace[3pt]
\surveyDatasetDate{PIN}{2024.06}{\cite{r299}}\label{sr:22-11-0} &
\surveycircled{1} Convert papers, technical websites, and existing datasets into Markdown, and fill in missing charts based on anchors using the parsed source HTML. &
\surveycircled{1} Avoid the disappearance of the content when the images are removed. \\
\surveyRowCarry{22-11-0}{22-11-1}{PIN} &
\surveycircled{2} Store local content images and global page images: PDFs are rendered per page, while web pages are rendered in a holistic manner. &
\surveycircled{2} Local crops preserve chart details. Full-page images preserve layout and reduce the need to segment code or tables by hand. \\
\surveyRowCarry{22-11-1}{22-11-2}{PIN} &
\surveycircled{3} Record inter-\allowbreak{}textual graphic frequency (ITIF), text length, and markup signals. &
\surveycircled{3} Users can change the sampling density without parsing the sources again. \\\addlinespace[3pt]
\surveyDatasetDate{MMSci}{2024.07}{\cite{r300}}\label{sr:22-12-0} &
\surveycircled{1} The homepage and infographic pages of \_Nature Communications\_\allowbreak{} extract full articles, high-\allowbreak{}resolution original figures, and captions. &
\surveycircled{1} Minimizing clarity loss and misplaced annotations from PDF screenshots. \\
\surveyRowCarry{22-12-0}{22-12-1}{MMSci} &
\surveycircled{2} Composite captions are split alphabetically and indexed correspondingly. Complete articles and captions are not discarded. &
\surveycircled{2} Match each panel of a composite image to its own experimental conditions and results, not a single common description. \\
\surveyRowCarry{22-12-1}{22-12-2}{MMSci} &
\surveycircled{3} The articles are divided into samples, training approximately 128,600 complete papers woven with original figures and captions by paragraphs. &
\surveycircled{3} Split by document to reduce repeated illustrations across sets while retaining the text needed to interpret a scientific chart. \\\addlinespace[3pt]
\surveyDatasetDate{MINT-1T-HTML}{2024.07}{\cite{r301}}\label{sr:22-13-0} &
\surveycircled{1} Extending the coverage of web snapshots from May 2017 to April 2024, pages without images or exceeding 30 images are excluded. &
\surveycircled{1} Broaden coverage without admitting image-only galleries as text documents. \\
\surveyRowCarry{22-13-0}{22-13-1}{MINT-1T-HTML} &
\surveycircled{2} Apply text filters, identify the language, check image safety and replace personal identifiers. &
\surveycircled{2} Distinguish between language identification and quality evaluation, avoiding treating a specific model's style preference as the sole standard of quality. \\
\surveyRowCarry{22-13-1}{22-13-2}{MINT-1T-HTML} &
\surveycircled{3} Each snapshot identifies redundant paragraphs using 13-gram and Bloom filters, and extracts 2\% of webpage templates based on the frequency of repeated images. &
\surveycircled{3} Handle repetition at the paragraph, template, and image levels within memory constraints, while avoiding deleting any reasonable reuse of illustrations.\allowbreak{} \\\addlinespace[3pt]
\surveyDatasetDate{InfiMM-\allowbreak{}WebMath-\allowbreak{}40B}{2024.09}{\cite{r302}}\label{sr:22-14-0} &
\surveycircled{1} Customize Resiliparse to extract LaTeX formulas, mathematical symbols, and image positions. &
\surveycircled{1} Extract formulas as content rather than discarding them as layout noise. \\
\surveyRowCarry{22-14-0}{22-14-1}{InfiMM-\allowbreak{}WebMath-\allowbreak{}40B} &
\surveycircled{2} Train a high-recall classifier with positive examples from OpenWebMath, and distill the mathematical quality scores from the large model to a lightweight classifier for refinement.\par \surveycircled{3} Combine text similarity\allowbreak{}-\allowbreak{}based duplicate removal within snapshots and adjacent snapshots, URL removal, and frequency and page density filtering of image chains to organize images in the original order. &
\surveycircled{2} Screen for mathematical exposition rather than isolated mathematical vocabulary. \surveycircled{3} The metadata contain 85 million image URLs. The training experiment downloaded about 14 million distinct images, which occupy about 28 million positions when reinserted into documents. \\\addlinespace[3pt]
\surveyDatasetDate{MinerU data engine (supplementary method)}{2024.09}{\cite{r595}} &
\surveycircled{1} To resample based on layout, document type, element density, and language. \surveycircled{2} Use layout, formula and table experts to propose labels. Single-task models verify or rewrite them for page analysis, OCR, formula recognition and table recognition. &
\surveycircled{1} To prevent common single-column text from obscuring pages with dense formulas, across-column pages, and complex tables.\par \surveycircled{2} Verify each kind of layout element separately. A general OCR result is not a verified label for every structure. The engine is not documented as an upstream source for the Vary-600K corpus. \\\addlinespace[3pt]
\surveyDatasetDate{K12textbook (plain text reference)}{2025.05}{\cite{r303}} &
\surveycircled{1} The release contains textbook text only. Split by chapter, remove headers and footers, and clean the text.\par \surveycircled{2} Organize chapter texts into readable corpora without counting diagrams, illustration frames, or textbook questions as deliverables.\allowbreak{} &
\surveycircled{1} Retain the teaching sequence while removing page-induced breaks and repeated headings. \surveycircled{2} A textbook may contain images even when the release preserves only its text. Such a release does not supply aligned image-text examples. \\\addlinespace[3pt]
\surveyDatasetDate{Chitrakshara}{2025.05}{\cite{r304}}\label{sr:22-17-0} &
\surveycircled{1} Stream documents from 95 Common Crawl archives covering 11 Indian languages. &
\surveycircled{1} Address the issue of low proportion of target language in a single crawl. \\
\surveyRowCarry{22-17-0}{22-17-1}{Chitrakshara} &
\surveycircled{2} Adapt the OBELICS DOM simplification procedure to preserve headings, illustrations, and captions. Use language-specific stopword density and repetition rules in place of the English perplexity threshold. &
\surveycircled{2} Minimize false deletions of naturally expressed content by direct migration of English quality criteria to other languages. \\
\surveyRowCarry{22-17-1}{22-17-2}{Chitrakshara} &
\surveycircled{3} Derive interleaved document pairs (IL) and image-text pairs (Cap) from the same sources. Cap requires at least five words of alternative text. &
\surveycircled{3} Preserve long-context descriptions and local descriptions from the same page without classifying images without effective explanations as annotated samples. \\\addlinespace[3pt]
\surveyDatasetDate{TCM\_\allowbreak{}Web\_\allowbreak{}Interleaved\_\allowbreak{}Data}{2025.08}{\cite{r44}} &
\surveycircled{1} The annotated articles and temporal boundaries from the TCM\_\allowbreak{}Web\_\allowbreak{}Corpus are inherited, and the illustrations are extracted from the original layout.\par \surveycircled{2} First, QR codes, avatars, and advertisements are removed, and then multimodal models are used to annotate samples for training domain-\allowbreak{}specific visual classifiers. Hashing and visual features are then used to deduplicate and verify overlaps.\par \surveycircled{3} For selected images, generate a description using the surrounding paragraphs and retain it with the image. &
\surveycircled{1} Retain the medical article context and control temporal overlap. \surveycircled{2} An image appearing in a medical article does not make the image medically informative. Deduplication also limits repeated exposure to the same medicinal image. \surveycircled{3} Count newly generated descriptions separately from the source document pairs they supplement. \\\addlinespace[3pt]
\surveyDatasetDate{olmOCR-mix}{2025.10}{\cite{r305}}\label{sr:22-19-0} &
\surveycircled{1} Sample native PDFs and historical scans. The 1025 version adds handwritten and typewritten pages and removes duplicates and evaluation documents at page and document level. \surveycircled{2} Anchor the teacher's transcription with the rendered page, extractable characters, page dimensions and coordinates. &
\surveycircled{1} Compensate for the distribution bias where modern electronic documents do not represent historical archives.\par \surveycircled{2} Characters in a reliable text layer can verify a visual transcription. Scanned pages without such a layer do not supply the same anchors. \\
\surveyRowCarry{22-19-0}{22-19-1}{olmOCR-mix} &
\surveycircled{3} To output the text in the reading order, while also recording metadata such as direction, tables, or figures. &
\surveycircled{3} Separate page layout attributes from the main text to reduce the loss of rotations, disordered structures, or table structures. \\\addlinespace[3pt]
\surveyDatasetDate{K12-KGraph (supplementary resources)}{2026.05}{\cite{r596}}\label{sr:22-20-0} &
\surveycircled{1} Link illustrations, exercises and concepts by book, chapter and section. Record coordinates for local evidence separately from whole-image references. &
\surveycircled{1} Avoid treating all figures within a section as explanations for all concepts. \\
\surveyRowCarry{22-20-0}{22-20-1}{K12-KGraph} &
\surveycircled{2} Use textbook sentences as evidence for each relation. Distinguish illustrations that explain a concept from images required to solve a question. &
\surveycircled{2} Enable visual dependencies in textbooks to be locatable and traceable, rather than merely co-occurring with text. \\
\surveyRowCarry{22-20-1}{22-20-2}{K12-KGraph} &
\surveycircled{3} The authors merge entities within the same textbook and across disciplines, and check for loops in prerequisites and have experts verify them. &
\surveycircled{3} Reduce duplicate concepts and conflicting prerequisites across chapters. The graph taxonomy is not a property of the K12textbook text collection. \\\addlinespace[3pt]
\surveyDatasetDate{EduMUSE}{2026.07}{\cite{r306}}\label{sr:22-21-0} &
\surveycircled{1} Retain the section, paragraph and illustration hierarchy of 39 OpenStax books, including annotations, alternative text and links to official answers. &
\surveycircled{1} To preserve the teaching hierarchy and distinguish between figure accompaniments for the question stem and background section accompaniments. \\
\surveyRowCarry{22-21-0}{22-21-1}{EduMUSE} &
\surveycircled{2} The authors select from the 15,297 questions with official answers within the same chapter candidate sections, choosing the section that maximizes the conditional log-likelihood of the model's reference answer. &
\surveycircled{2} Select sections by whether they help answer the question, not by title or topic similarity alone. The model selects the context. No human verifies that it is the only possible source. \\\addlinespace[3pt]
\surveyDatasetDate{IntReal-100K}{2026.10}{\cite{r307}}\label{sr:22-22-0} &
\surveycircled{1} IntReal-100K samples content according to four categories: planning, knowledge, tutorials, and stories, and use different short edge thresholds for web pages and lower-resolution animations. &
\surveycircled{1} Differentiate between native domain resolution and truly low-quality materials. \\
\surveyRowCarry{22-22-0}{22-22-1}{IntReal-100K} &
\surveycircled{2} Apply separate thresholds to individual images and mean sequence quality. Filter on face presence and use adjacent-frame features to remove near-duplicates. &
\surveycircled{2} Remove irrelevant faces or repeated frames, without deleting characters maintaining continuity in biographies or stories. \\
\surveyRowCarry{22-22-1}{22-22-2}{IntReal-100K} &
\surveycircled{3} The authors use visual descriptions to supplement the original content, with the original facts serving as the standard, and record the global planning and the role of individual images separately. &
\surveycircled{3} Describe changes visible in illustrations but absent from the source text. The comparison concerns sample design, not measured training gains. \\
\surveyTableEndGuard
\end{longtable}\endgroup

\subsection{Video Data}\label{sec:3.2}

Video supervision depends on the time interval associated with the label. A frame can show a hand and a cup without revealing whether the hand is picking the cup up or putting it down. Ordered frames, speech, environmental sound, and on-screen text provide different evidence for the action. A scene label can be assigned to a clip, a procedural step to an interval, and a motion description to a sequence of views. More frames do not necessarily mean more evidence: adjacent frames may repeat, narration may anticipate the visible event, and an edit may interrupt the action.

Temporal annotations also delimit the claims a dataset can support. Object tracks can expose motion, occlusion, and changes in viewpoint. A sequence of actions and outcomes can support questions about what followed an intervention, but temporal succession alone does not establish causality. Selecting the interval and recording how the annotation was aligned to it are therefore at least as important as reporting the duration of a video.

\subsubsection{Evolution of video data viewed through supervision units}\label{sec:3.2.1}

ActivityNet \cite{r308} and HACS \cite{r310} focus on action instances in untrimmed videos, while YouCook2 \cite{r309} and COIN \cite{r311} decompose complete tasks into steps. WebVid-2M paired stock videos with weak captions in the April 2021 paper. The May 2022 revision reports the WebVid-10M extension \cite{r312}. QVHighlights \cite{r313} instead distinguishes temporal relevance to a query from highlight saliency. Subsequent releases took different approaches to clip captioning: InternVid \cite{r314} and Panda-70M \cite{r315} seek to generate text that matches the visuals at scale. MiraData \cite{r317} and CI-VID \cite{r323} preserve continuous long shots and cross-shot context, while OmniCorpus-YT \cite{r318} and Multimodal Textbook \cite{r320} convert videos into sequential readable text and image documents. Figure 48 places these alternatives side by side. YouCook2 and HACS have entry dates of March and December 2017, distinct from their AAAI 2018 and ICCV 2019 publications. Vidi is dated by the start of the series, not by a simultaneous release of all versions.

\begin{figure}[htb]
\centering
\surveypicture{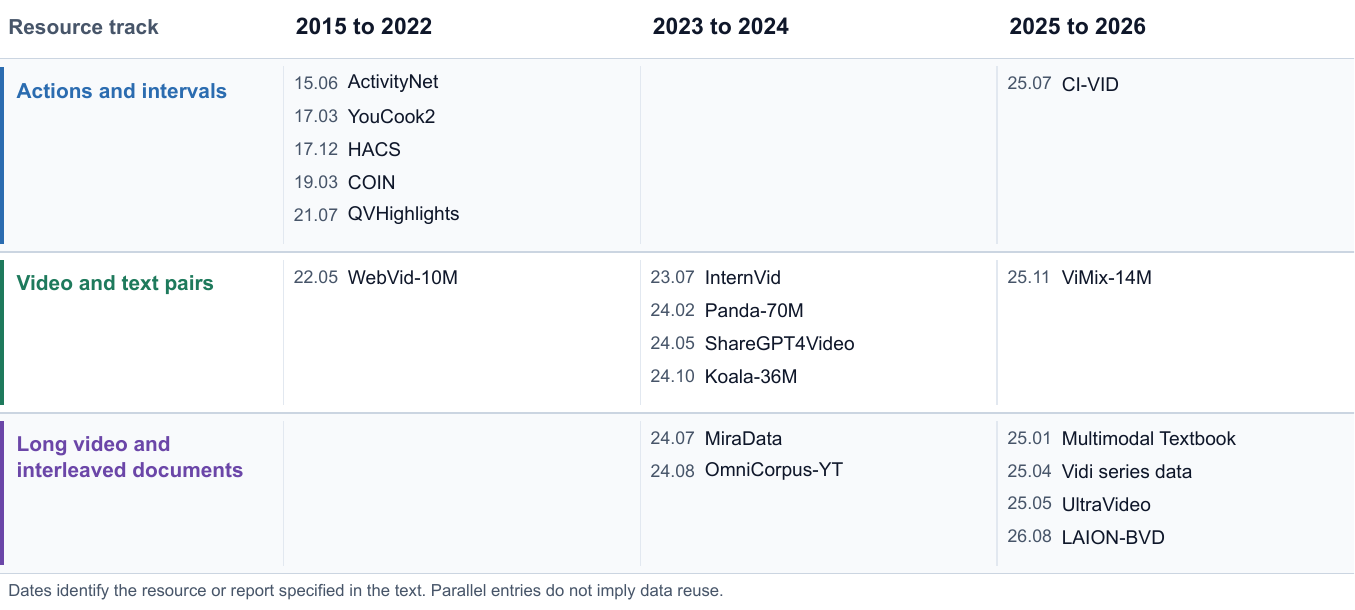}
\surveyfigcaption{Figure 48}{Video resources by date and supervision unit.}
\end{figure}

\FloatBarrier

Figure 49(a) separates material reuse from vocabulary and model reuse. \textbf{Category reuse} does not equate to video reuse: HACS \cite{r310} reuses the 200 action categories from ActivityNet \cite{r308} v1.3 but re-retrieves the videos. \textbf{Model reuse} is not the same as content reuse: MiraData \cite{r317} generates basic short descriptions using the subtitles model from Panda-70M \cite{r315}, with one of its explicitly listed content sources being HD-VILA-100M. ShareGPT4Video \cite{r316} directly selects videos from sources like Panda-70M. HD-VILA-100M appears as an upstream source rather than an additional entry among the 18 resources in Figure 48.

\begin{figure}[htb]
\centering
\surveypicture{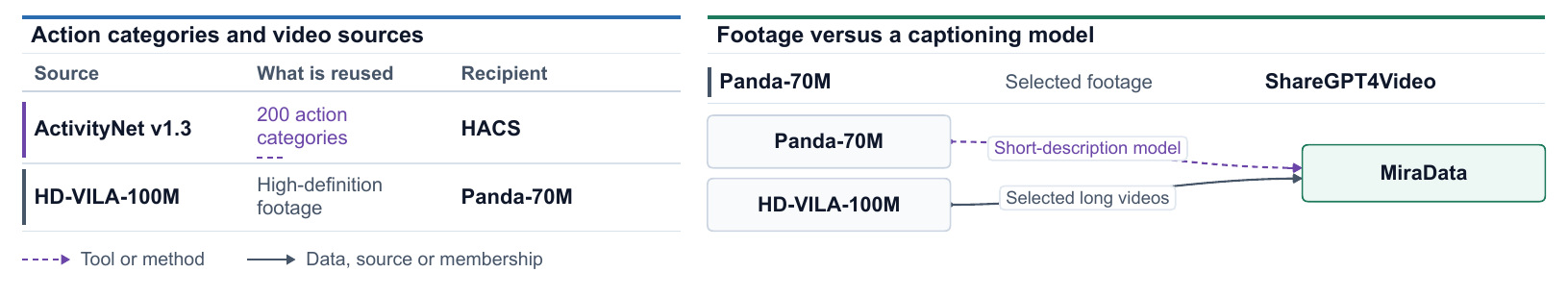}
\surveypanelcaption{Figure 49 (a)}{Video sources, action categories and captioning models.}
\end{figure}

\FloatBarrier

Figure 49(b) distinguishes two uses of an upstream video collection. ViMix-14M \cite{r324} explicitly lists InternVid-10M-FLT, not the full InternVid corpus \cite{r314}. OmniCorpus-YT \cite{r318,r298} extracts frames and transcribes audio from videos sourced through HD-VILA-100M, InternVid, YT-Temporal-1B and HowTo100M. UltraVideo \cite{r322} uses Koala-36M \cite{r319} both to screen candidate source videos and to derive topics from captions for a separate UHD search. Neither route makes the distributed 720p clips native 4K or 8K footage. Two extensions discussed in Table 23 are not depicted in Figure 49: WebVid-10M scales up the collection protocol of WebVid-2M \cite{r312}, and YouCook2-BB adds boxes to objects in the recipe descriptions of YouCook2 \cite{r309}.

\begin{figure}[htb]
\centering
\surveypicture{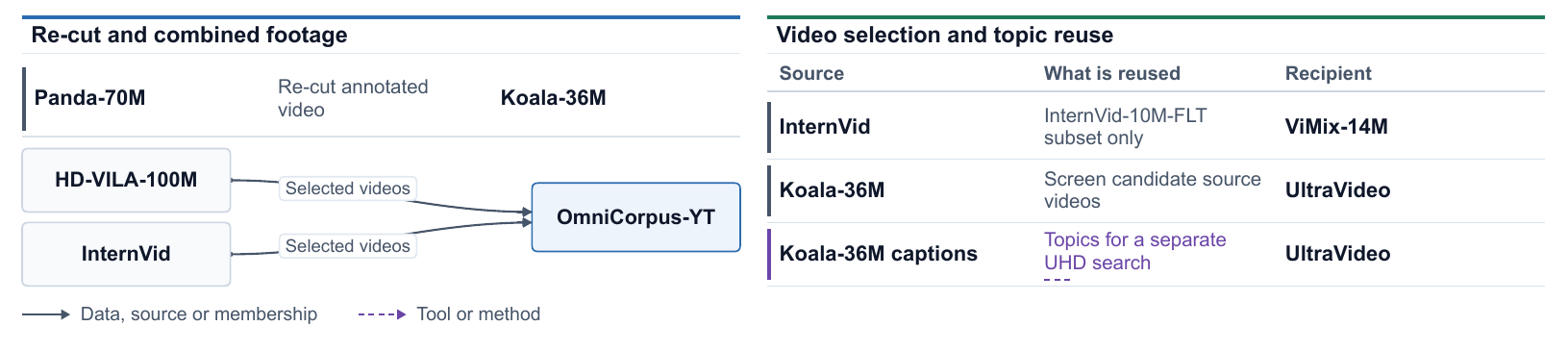}
\surveypanelcaption{Figure 49 (b)}{Re-cut video, reused subsets and search cues.}
\end{figure}

\FloatBarrier

\subsubsection{Temporal units, sampling, and three supervision branches}\label{sec:3.2.2}

\textbf{First determine the time units, then identify the noise.} During the collection phase, actions can be retrieved based on a verb list or knowledge points, reused from public corpora, or directly obtained from video clips and their web descriptions. Entering the processing pipeline, the first step is to determine the context that should be retained for the samples: segment descriptions typically require a sample to have a coherent visual context, which can be segmented by shots. Action localization requires retaining the untrimmed video, marking instances on the original timeline, and cross-shot generation requires preserving or restoring the order of adjacent segments. Therefore, shot boundaries do not equate to action or step boundaries. Cleaning can be combined with signals such as resolution, exposure, motion magnitude, text occlusion, and redundancy, but the meaning of the same metric depends on the goal: large areas of text may hinder natural video generation, while blackboards and formulas are evidence that must be retained in teaching corpora (Figure 50). \textbf{Temporal evidence is extracted rather than simply stacking frames.} Uniform frame sampling provides a stable computational budget. Sampling key frames based on semantic changes or structural differences between frames focuses the budget on action transitions, scene changes, or updates to the board. On visual sequences, timestamps can be added for timestamps, OCR, environmental sounds, or clip titles. Timestamps provide an alignment point, not a guarantee of semantic consistency: the lecturer may be explaining a formula, but the shot only shows their face. Discarding irrelevant frames while retaining the explanation better preserves the continuity of the argument than deleting entire segments.

\begin{figure}[htb]
\centering
\surveypicture{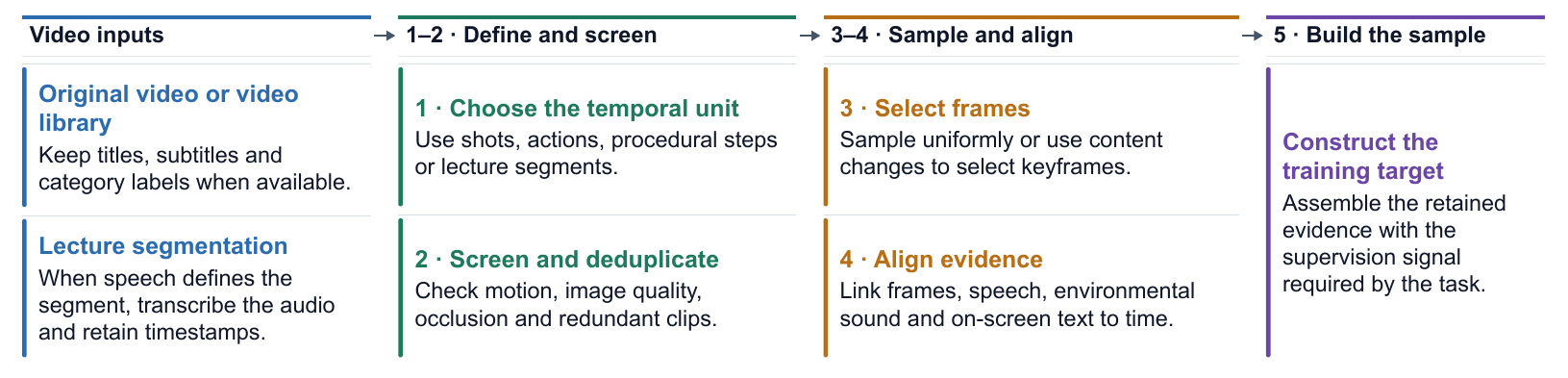}
\surveypanelcaption{Figure 50 (a)}{Temporal units, sampling and evidence alignment.}
\end{figure}

\FloatBarrier

\textbf{Select the annotation format based on evidence and recheck the final paired results.} Manually confirmed categories, positive and negative labels, and action start and end points are suitable for describing events and their boundaries. Existing alternative texts, single-model generation, or multiple candidate selections can form clip-text pairs. Local descriptions can be summarized over time into longer subtitles or interleaved with frames and original clips into sequences. Correspondingly, quality control should focus on the errors of concern: boundary annotations can check the inter-annotator IoU, automatic descriptions can verify their alignment with the video, and cross-shot samples need to validate consistency of the subject. If multiple segments are generated from the same source video, isolating training and evaluation by source video can prevent adjacent content from leaking across sets. If different tasks have different quality preferences, maintaining separate quality scores for each task without enforcing a uniform threshold to delete samples is acceptable.

\begin{figure}[htb]
\centering
\surveypicture{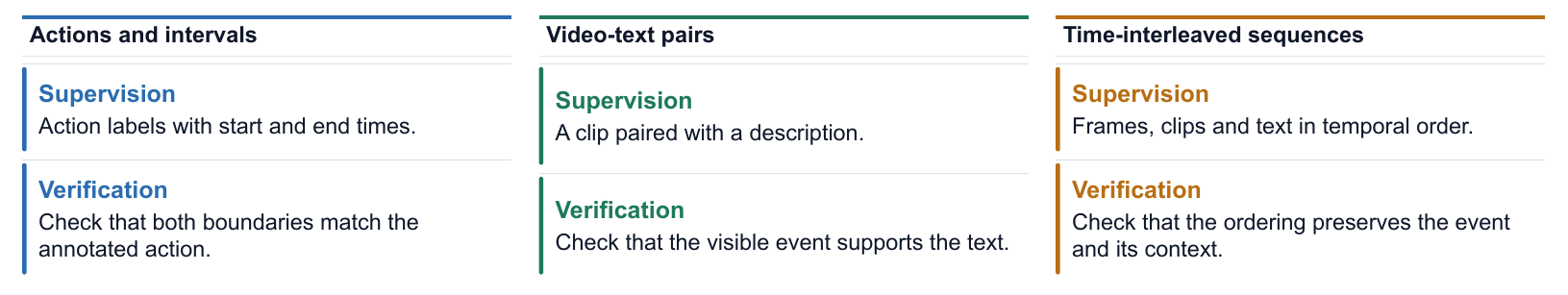}
\surveypanelcaption{Figure 50 (b)}{Video supervision and the corresponding verification target.}
\end{figure}

\FloatBarrier

\subsubsection{Differentiated construction strategies for video datasets}\label{sec:3.2.3}

\begingroup\surveyTableType
\setlength{\SurveyColSpace}{\dimexpr\linewidth-4\tabcolsep\relax}
\renewcommand{\arraystretch}{1.13}
\begin{longtable}{@{}>{\RaggedRight\arraybackslash}p{0.2\SurveyColSpace}>{\RaggedRight\arraybackslash}p{0.45\SurveyColSpace}>{\RaggedRight\arraybackslash}p{0.35\SurveyColSpace}@{}}
\surveyTableTitle{Table 23}{Differentiated construction of video data}\\[3pt]
\toprule
\rowcolor{surveytablehead}
\textbf{Dataset / date} &
\textbf{Dataset-\allowbreak{}specific design} &
\textbf{Problems addressed} \\
\midrule\endfirsthead
\surveyTableContinuation{Table 23}{Differentiated construction of video data}\\[2pt]
\toprule
\rowcolor{surveytablehead}
\textbf{Dataset / date} &
\textbf{Dataset-\allowbreak{}specific design} &
\textbf{Problems addressed} \\
\midrule\endhead
\midrule\endfoot
\bottomrule\endlastfoot
\surveyDatasetDate{ActivityNet}{2015.06}{\cite{r308}}\label{sr:23-1-0} &
\surveycircled{1} The American Time Use Survey lexicon supplies the activity categories. Keep actions recognizable on video and broaden the search with synonyms and terms in different languages. &
\surveycircled{1} Cover activities beyond sports and isolated actions, but exclude categories with no visible evidence. \\
\surveyRowCarry{23-1-0}{23-1-1}{ActivityNet} &
\surveycircled{2} Crowdworkers verify the category before marking all matching action intervals in the untrimmed video. &
\surveycircled{2} Separate search hits from the actual occurrence of actions, retaining multiple instances of background and interim occurrences before and after the action. \\
\surveyRowCarry{23-1-1}{23-1-2}{ActivityNet} &
\surveycircled{3} Conduct independent annotations to check consistency using interval Intersection Over Union (IoU) and include pre-\allowbreak{}annotated test samples. &
\surveycircled{3} Identify ambiguous boundaries and unreliable crowdsourced results. \\\addlinespace[3pt]
\surveyDatasetDate{YouCook2}{2017.03}{\cite{r309}}\label{sr:23-2-0} &
\surveycircled{1} YouCook2 retains complete third-person cooking demonstrations for 89 recipes. &
\surveycircled{1} Preserve links between steps and limit the influence of popular recipes. \\
\surveyRowCarry{23-2-0}{23-2-1}{YouCook2} &
\surveycircled{2} Annotators write an imperative sentence in their own language for each step, independently of shot cuts. A second annotator verifies the start and end times.\par \surveycircled{3} The expanded version of YouCook2-BB extracts food and kitchenware noun phrases from imperative sentences and adds object bounding boxes. &
\surveycircled{2} Neither a camera cut nor out-of-sync narration reliably identifies a procedural boundary. \surveycircled{3} Further associate ``when to execute which step'' with ``which object is being operated in the scene.'' \\\addlinespace[3pt]
\surveyDatasetDate{HACS}{2017.12}{\cite{r310}}\label{sr:23-3-0} &
\surveycircled{1} ActivityNet v1.3 uses multi-\allowbreak{}classifiers to identify consistent disagreements for 200-class multi-label classification, yielding 2-second candidate clips. &
\surveycircled{1} Spend the annotation budget on representative and ambiguous clips rather than randomly inspecting background footage. \\
\surveyRowCarry{23-3-0}{23-3-1}{HACS} &
\surveycircled{2} The Clips subset involves manual annotation of actions, retaining challenging negative examples. &
\surveycircled{2} The same scene can appear simultaneously with positive and negative examples to avoid equating ``pool'' with ``swimming.'' \\
\surveyRowCarry{23-3-1}{23-3-2}{HACS} &
\surveycircled{3} The Segments subset annotates the full video boundaries, isolating data from the original videos. &
\surveycircled{3} The authors balance large-scale action classification and fine-grained localization to reduce discrepancies in boundary scopes and leakage from common segments. \\\addlinespace[3pt]
\surveyDatasetDate{COIN}{2019.03}{\cite{r311}}\label{sr:23-4-0} &
\surveycircled{1} Establish a tripartite lexicon of ``domain-task-step,'' with experts cross-validating steps within tasks and setting a minimum number of videos for each task. &
\surveycircled{1} Normalize names for the same operation across instructors, improving coverage of less common tasks. \\
\surveyRowCarry{23-4-0}{23-4-1}{COIN} &
\surveycircled{2} Two annotators label and refine frames. A third revises action boundaries on the continuous video. &
\surveycircled{2} More efficient than dragging the entire timeline, compensating for missed quick actions due to low frame rates. \\
\surveyRowCarry{23-4-1}{23-4-2}{COIN} &
\surveycircled{3} Statistics are collected on missing steps and sequence discrepancies within authentic tutorials. &
\surveycircled{3} Differentiate between standardized steps and actual execution paths, not treating skips or reordering as errors. \\\addlinespace[3pt]
\surveyDatasetDate{QVHighlights}{2021.07}{\cite{r313}}\label{sr:23-5-0} &
\surveycircled{1} With a context of 150 seconds of video, have annotators write free queries and select all relevant intervals on a two-second grid, allowing discontinuous hits. &
\surveycircled{1} An event can intermittently appear, and a single continuous interval either misses a hit or includes unrelated content. \\
\surveyRowCarry{23-5-0}{23-5-1}{QVHighlights} &
\surveycircled{2} The second batch of annotators only evaluates the five-level saliency of already marked relevant clips, retaining three independent scores per clip. Another sample is used to verify the Intersection-\allowbreak{}over-\allowbreak{}Union (IoU) of the intervals. &
\surveycircled{2} A relevant interval need not be the preferred highlight. Multiple scores preserve disagreement over which moment best represents the event. \\\addlinespace[3pt]
\surveyDatasetDate{WebVid-10M}{2022.05}{\cite{r312}}\label{sr:23-6-0} &
\surveycircled{1} Obtain videos and uploader-\allowbreak{}generated alternatives or titles from commercial content websites, without relying on spoken word transcriptions.\allowbreak{} &
\surveycircled{1} Source descriptions emphasize visible subjects, actions and scenes without relying on precisely timed ASR transcripts. \\
\surveyRowCarry{23-6-0}{23-6-1}{WebVid-10M} &
\surveycircled{2} Extend the scale of WebVid-2M data collection protocol, preserving short phrases, complete sentences, and search terms among other original expressions. &
\surveycircled{2} The method produces millions of pairs without manual rewriting, but inherits low resolution, watermarks and uneven caption detail from preview videos. \\\addlinespace[3pt]
\surveyDatasetDate{InternVid}{2023.07}{\cite{r314}}\label{sr:23-7-0} &
\surveycircled{1} Combine action word table retrieval with cross-topic and cross-region channel data collection, and remove duplicates with existing open video IDs. &
\surveycircled{1} Balance action coverage, thematic diversity, and cross-\allowbreak{}database repetition. \\
\surveyRowCarry{23-7-0}{23-7-1}{InternVid} &
\surveycircled{2} After frame segmentation, use BLIP-2 to generate rough descriptions for intermediate frames. Another path first describes multiple frames with Tag2Text, then summarizes them in chronological order.\par \surveycircled{3} Form subsets based on video-text matching scores and aesthetic quality. &
\surveycircled{2} Single frames offer inexpensive coverage. Cumulative summaries add actions and state changes that no frame shows alone. \surveycircled{3} Separate the assessment of ``whether the text is correct'' from ``whether the scene is suitable for generation,'' avoiding conflating the two quality goals. \\\addlinespace[3pt]
\surveyDatasetDate{Panda-70M}{2024.02}{\cite{r315}}\label{sr:23-8-0} &
\surveycircled{1} Panda-70M takes long videos from HD-VILA-100M, detects shot boundaries and uses frame features to reject inconsistent clips or merge adjacent clips that depict the same scene. &
\surveycircled{1} Balance internal consistency and action integrity within clips to address issues of overly fragmented scene transitions and pure shot cuts. \\
\surveyRowCarry{23-8-0}{23-8-1}{Panda-70M} &
\surveycircled{2} Eight teachers propose captions using video, individual frames, subtitles or metadata such as titles. Human annotators select captions for 100,000 videos. A selector trained on those judgments then chooses captions for the full collection. \surveycircled{3} A student learns from the selected captions. During training, metadata and subtitles are each included independently with probability 0.5. The student can caption a video without either text input at inference. &
\surveycircled{2} Human preferences guide the selector without requiring annotators to compare every caption in the collection.\par \surveycircled{3} Once the teacher outputs have been distilled, expansion need not rerun all teachers. Videos without metadata can still receive captions. \\\addlinespace[3pt]
\surveyDatasetDate{ShareGPT4Video}{2024.05}{\cite{r316}}\label{sr:23-9-0} &
\surveycircled{1} Filter open-domain, egocentric, street-scene and high-aesthetic video using semantic embeddings. Select keyframes by semantic changes between frames. &
\surveycircled{1} Limit repeated scenes and redundant frames under the frame budget. \\
\surveyRowCarry{23-9-0}{23-9-1}{ShareGPT4Video} &
\surveycircled{2} Describe the first frame of a sliding window, then describe changes relative to the previous frame and description. Aggregate the local records into segment or subclip captions. &
\surveycircled{2} Timestamp object motion, pose changes and camera movement so that a cropped clip can reuse the relevant descriptions. \\
\surveyRowCarry{23-9-1}{23-9-2}{ShareGPT4Video} &
\surveycircled{3} Manually review about 40,000 detailed descriptions, then train ShareCaptioner-Video to expand annotations. &
\surveycircled{3} Human reviewers exclude severe hallucinations before scaling caption generation with costly visual models. \\\addlinespace[3pt]
\surveyDatasetDate{MiraData}{2024.07}{\cite{r317}}\label{sr:23-10-0} &
\surveycircled{1} Directly collect high-dynamic long shots, segmenting them with a low threshold to use Qwen-VL-Chat and DINOv2 to determine if adjacent segments can be merged, with a threshold of approximately 40 seconds. &
\surveycircled{1} Avoid false cuts caused by fast motion or lighting changes while retaining a continuous view of the event. \\
\surveyRowCarry{23-10-0}{23-10-1}{MiraData} &
\surveycircled{2} Screen for aesthetics, motion, color, and safety. &
\surveycircled{2} To avoid including nearly static, abnormal exposure, or low-quality segments merely based on their duration. \\
\surveyRowCarry{23-10-1}{23-10-2}{MiraData} &
\surveycircled{3} Arrange eight frames into a 2\ensuremath{\times}4 grid, using short descriptions generated by the Panda-70M subtitle model to produce descriptions of the subject, background, camera movement, and style, before synthesizing them into a full subtitle. &
\surveycircled{3} To enable text to distinguish between changes caused by the subject moving and those caused by the camera moving, thereby compensating for the limitations of single-\allowbreak{}sentence subtitles for long videos. \\\addlinespace[3pt]
\surveyDatasetDate{OmniCorpus\allowbreak{}-\allowbreak{}YT}{2024.08}{\cite{r318}}\label{sr:23-11-0} &
\surveycircled{1} Integrate four video sources, merging representative frames with subtitles or transcripts according to timestamps to create storyboards, rather than providing a single sentence for the entire segment. &
\surveycircled{1} Keep the visual context referred to by the narrative, including continuous web interactions and household tasks. \\
\surveyRowCarry{23-11-0}{23-11-1}{OmniCorpus\allowbreak{}-\allowbreak{}YT} &
\surveycircled{2} Uniformly encapsulate them into a streaming structure, allowing sparse frame extraction based on budget or splitting into text-image pairs. &
\surveycircled{2} The same document can adapt to different lengths and input forms of contexts. \\
\surveyRowCarry{23-11-1}{23-11-2}{OmniCorpus\allowbreak{}-\allowbreak{}YT} &
\surveycircled{3} Score text fluency separately from visual quality. Check repeated opening and closing scenes and preserve metadata for each component. &
\surveycircled{3} Handle spoken text noise and repetitive frames separately to avoid a single modality removal rule replacing another. \\\addlinespace[3pt]
\surveyDatasetDate{Koala-36M}{2024.10}{\cite{r319}} &
\surveycircled{1} The CSS classifier on Panda-70M detects sudden cuts and smooth transitions using color differences, structural similarities, and temporal smoothness features. \surveycircled{2} GPT-4V generates multi-\allowbreak{}dimensional descriptions, while LLaVA trains multi-\allowbreak{}dimensional descriptions of subjects, actions, environments, and camera movements. \surveycircled{3} The TSA network integrates static and dynamic features along with multiple metrics to produce a training suitability score VTSS. In addition to screening, quality metrics are also explicit conditions for the generation models. &
\surveycircled{1} Reducing residual transitions and cutaways to prevent editing jumps from being mistaken as natural motion.\par \surveycircled{2} Compared with short subtitles, detailed captions constrain both actions and camera style while limiting annotation cost.\par \surveycircled{3} Do not reject a whole clip solely on one low score. Retain quality differences among the selected samples. \\\addlinespace[3pt]
\surveyDatasetDate{Multimodal Textbook}{2025.01}{\cite{r320}}\label{sr:23-13-0} &
\surveycircled{1} Search according to a four-tier structure of ``discipline-course-sub-course-topic,'' filtering and polishing explanations based on relevance, knowledge density, and transcription quality. &
\surveycircled{1} Select classroom materials by knowledge coverage rather than popularity and remove pauses in narration. \\
\surveyRowCarry{23-13-0}{23-13-1}{Multimodal Textbook} &
\surveycircled{2} Segment the explanation and retain useful text even when the accompanying image does not support it. &
\surveycircled{2} Even when the instructor's close-up does not provide visual cues, the derivation process can be preserved. \\
\surveyRowCarry{23-13-1}{23-13-2}{Multimodal Textbook} &
\surveycircled{3} Detect changes in blackboard structure using structural similarity (SSIM), extract and remove duplicates of formulas and text using OCR, then interweave frames, OCR, and explanations, and mark boundaries when stitching videos. &
\surveycircled{3} Capture steps that are semantically similar but have changed symbols to ensure correspondence between board work and oral arguments, and avoid misinterpreting different courses as continuous processes. \\\addlinespace[3pt]
\surveyDatasetDate{Vidi series data}{2025.04}{\cite{r321}}\label{sr:23-14-0} &
\surveycircled{1} Applying sliding window motion to images with descriptions and concatenating short audio clips with descriptions to construct ``interval\ensuremath{\rightarrow}description'' and ``description\ensuremath{\rightarrow}interval'' samples. &
\surveycircled{1} Recover verifiable event intervals without labeling every second of the video. \\
\surveyRowCarry{23-14-0}{23-14-1}{Vidi series data} &
\surveycircled{2} Vidi2 adds temporal coordinates to image-level spatial annotations to form trajectories.\par \surveycircled{3} By segmenting real long videos based on scene boundaries and subtitle points, six-\allowbreak{}dimensional visual descriptions and sentence-\allowbreak{}level subtitles are used to construct prediction and localization samples. &
\surveycircled{2} Pair the time of an event with its location to supervise joint spatiotemporal grounding. \surveycircled{3} Use real events and natural clips to compensate for the distribution difference of synthesized motion, and distinguish between ``seen events'' and ``heard statements.'' This exclusionary practice does not include the VUE series annotated data in the training set. \\\addlinespace[3pt]
\surveyDatasetDate{UltraVideo}{2025.05}{\cite{r322}} &
\surveycircled{1} Derive topics from Koala-36M descriptions. Combine source-video screening with separate 4K and 8K searches and human review. After adaptive shot detection, compare the end frames to catch gradual transitions. \surveycircled{2} Screen occlusion, borders, exposure and color, then check suitability for training, bounds on motion, visual distractions and caption alignment. \surveycircled{3} Open models generate nine component descriptions and an overall caption. Training examples can combine the fields in different ways. &
\surveycircled{1} High resolution does not by itself ensure topic coverage or continuous shots.\par \surveycircled{2} Distinguishing pixel-level imperfections from semantic-\allowbreak{}level interference, both excluding static clips and avoiding treating severe shakes as valid motion. \surveycircled{3} Tie shot changes, lighting, atmosphere and camera motion to specific textual conditions rather than a single summary of the scene. \\\addlinespace[3pt]
\surveyDatasetDate{CI-VID}{2025.07}{\cite{r323}}\label{sr:23-16-0} &
\surveycircled{1} Preserve shot order from the source video. Start a new sequence below 0.6 visual similarity and skip redundant shots above 0.8. Also bound the difference in shot indices and the elapsed time between shots. &
\surveycircled{1} Neither combine unrelated scenes together nor treat nearly identical shots as genuine continuations of an event. \\
\surveyRowCarry{23-16-0}{23-16-1}{CI-VID} &
\surveycircled{2} Identify common entities in each segment and verify that they are visible. For recurring characters, check identity with a second model. &
\surveycircled{2} Similar-looking shots may depict different people or objects. Identity checks help reject such false continuations. \\
\surveyRowCarry{23-16-1}{23-16-2}{CI-VID} &
\surveycircled{3} For a sequence of $n$ clips, generate $n$ individual descriptions and $n-1$ descriptions of adjacent pairs. Interleave them with the clips in temporal order. &
\surveycircled{3} Local subtitles explain the content of individual shots, while combined subtitles indicate what has been retained and changed between frames, providing clear conditions for cross-shot generation. \\\addlinespace[3pt]
\surveyDatasetDate{ViMix-14M}{2025.11}{\cite{r324}} &
\surveycircled{1} Combine seven source datasets: InternVid-10M-FLT, VideoUFO, VidGen-1M, Kinetics-700, Something-Something V2, OpenVideo and UCF-101. \surveycircled{2} Generate short, medium and long captions from visual frames, using reliable labels or titles where available. \par \surveycircled{3} Retain five quality scores rather than imposing the same threshold on every metric. &
\surveycircled{1} Reduce dependency on potentially unstable links, and supplement the coverage gap between general videos, fine-grained interactions, and professional photography. \surveycircled{2} Preserve the domain information of the original tags while alleviating the constraints of monolithic text granularity and off-screen narration.\par \surveycircled{3} Allow users to choose quality and diversity, avoiding the permanent removal of edge samples useful for certain tasks during database construction.\allowbreak{} \\\addlinespace[3pt]
\surveyDatasetDate{LAION-BVD}{2026.08}{\cite{r325}}\label{sr:23-18-0} &
\surveycircled{1} From webpage metadata of Common Crawl, duplicates are removed and relevant video links are selected, distributedly acquiring original audio-visual content, and synchronously saving metadata such as titles and subtitles. \surveycircled{2} Process the same source pool by modality. Split video into scenes and remove static material, extract audio tracks, and retain images at scene changes. A separate audio subset samples each source video. &
\surveycircled{1} Avoiding the size bottleneck of searching for topics one by one.\par \surveycircled{2} One collection supports multiple sample types. Sampling by source video limits the contribution of repeated audio subsets. \\
\surveyRowCarry{23-18-0}{23-18-1}{LAION-BVD} &
\surveycircled{3} Separate modal-specific text descriptions are generated using visual, audio, and image description models, indexing and distributing them separately from the much larger media files. &
\surveycircled{3} A video title cannot substitute for a description of a sound event or an individual frame. Separate distribution of indices reduces the storage and bandwidth needed for the raw media. \\
\surveyTableEndGuard
\end{longtable}\endgroup

\subsection*{Chapter Summary}\phantomsection\addcontentsline{toc}{subsection}{Chapter Summary}

A document and a video can both be intact as files yet unusable for the intended objective. An extracted illustration may no longer correspond to its caption. A clip may omit the event named in its narration. For interleaved documents, the essential checks concern reading order, layout, and references between text and images. For video, they concern temporal alignment, action boundaries, and whether the sampled frames contain the relevant change. Neither check can be replaced by a count of images or hours.

%% file: sections/vision-midtraining.tex
\section{Vision Mid-training}\label{sec:4}

Image-text pairs and interleaved sequences expose different evidence. A caption or referring expression can directly associate a phrase with an object in one image. A document containing several images can require the model to resolve references across paragraphs or compare evidence across views. Collections of independent pairs do not by themselves specify those cross-image dependencies. Conversely, a long interleaved sequence need not identify which region supports a particular claim. The choice of training mixture should follow the target capability rather than an assumed ranking of the two formats.

\subsection{Image-Text Pairs}\label{sec:4.1}

The unit of an image-text pair is the association, not necessarily one caption per image. A photograph may have several descriptions, a region may have a referring expression, and a question may require an answer grounded in a particular object. Large collections can extend concept coverage, including rare objects and specialist vocabulary. Explicit correspondences support alignment in pretraining and can be reused in supervised fine-tuning for captioning, grounding, or reasoning. When the task requires a long textual context or comparison across images, the original relationships must also be present in the sample.

\subsubsection{Visual and Spatial Reasoning}\label{sec:4.1.1}

A spatial reasoning question specifies more than a set of objects. Counting chairs beside a table first requires locating the table and determining which chairs satisfy the relation. Inferring the direction of camera motion requires a reference frame, not merely a change in pixel position. Photographs, rendered scenes, 3D scans, and video can support these tasks, as can chart values or game states. Regional annotations identify the relevant evidence, geometric relations constrain the answer, and executable programs can verify some derivations. Measured geometry, monocular estimates, and generated explanations are not equivalent labels. Only eligible training splits should enter a corpus.

\paragraph{Parallel routes and dependencies in visual-spatial reasoning data}\label{sec:4.1.1.1}

\begin{figure}[!htb]
\centering
\surveypicture{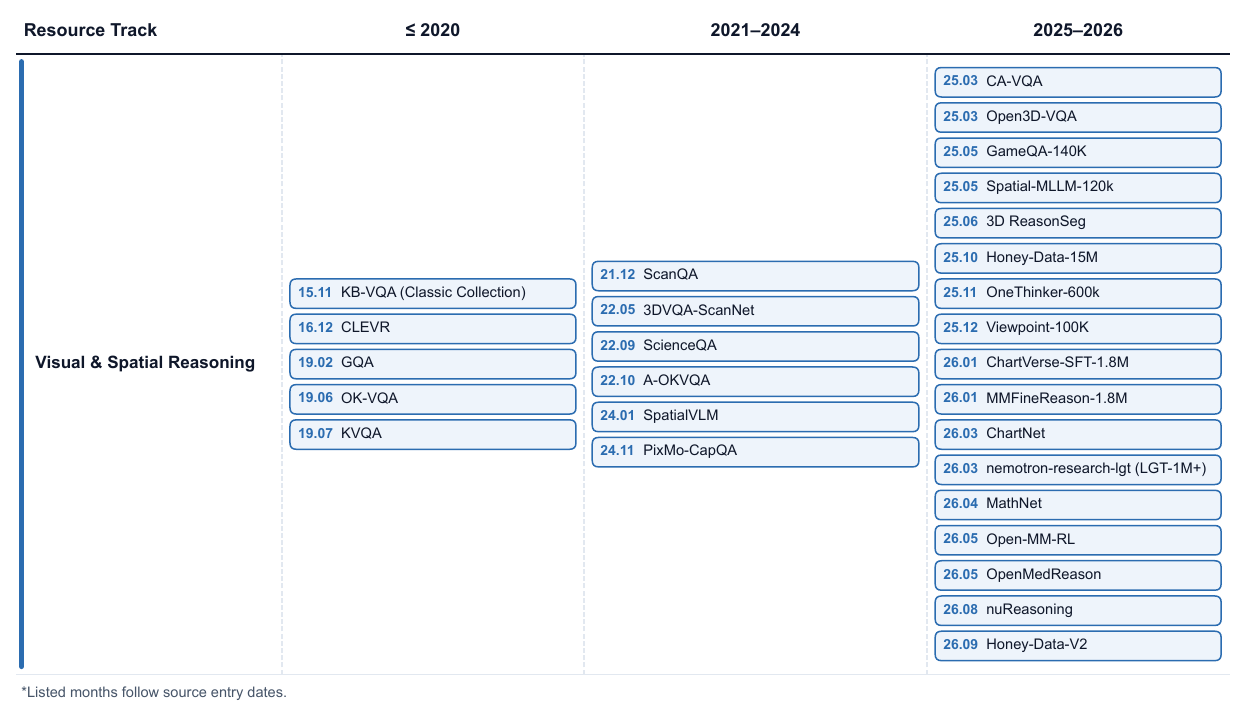}
\surveyfigcaption{Figure 51}{Timeline of visual and spatial reasoning datasets.}
\end{figure}

Figure 51 distinguishes the date of a resource from the date of a later discussion. The November 2025 KB-VQA entry reviews a task family, but the classic dataset dates to 2015. FVQA has only a year in the cited account. KVQA, OK-VQA and A-OKVQA are dated by their original papers: AAAI 2019, June 2019 and ECCV 2022, respectively. For Honey-Data-15M, the chart uses the October 2025 entry, not the November date on a later discussion of V2.

Visual reasoning corpora test different kinds of evidence. CLEVR \cite{r327} controls compositional difficulty with executable programs. GQA \cite{r328} applies related operations to scenes in real photographs. ScanQA \cite{r329} and 3DVQA-ScanNet use the same indoor scan collection for different ends: free-form human answers in one case and queries with reproducible geometric answers in the other. In KB-VQA \cite{r326} and in scientific, mathematical and medical QA, an image can identify the object or supply a value without containing all the facts needed for the answer. Figure 51 also distinguishes what can be checked in multiview video, programmatic charts and mixed corpora.

Arrows point from source to user, indicating only the materials, annotations, samples, or versions reused as noted in the diagram. For example, Spatial-MLLM-120k: about 70,000 question-answer pairs are built from ScanNet geometric and video metadata, while another 50,000 are from ScanQA and SQA3D training questions and answers, which cannot be summed to 120,000 new annotations. GameQA-140K is one of the multiple sources for MMFineReason-1.8M, but not its entire puzzle data. Conversely, 3DVQA-ScanNet borrows CLEVR's programmatic approach, while A-OKVQA extends the open knowledge tasks of OK-VQA. Neither comparison documents a transfer of samples. Honey-Data-15M uses PixMo material, but the available source description does not identify PixMo-CapQA as a direct input.

\begin{figure}[!htb]
\centering
\surveypicture{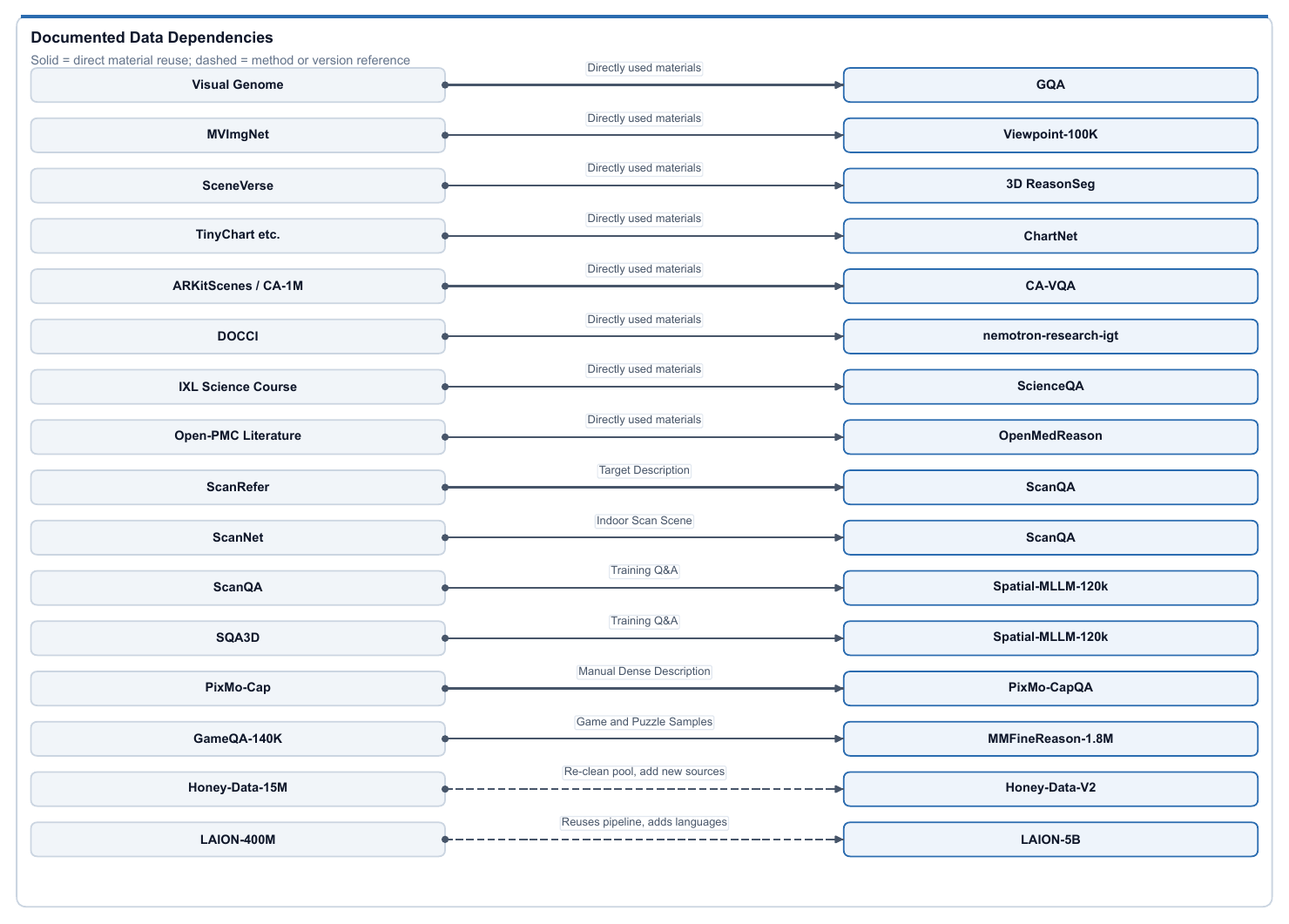}
\surveyfigcaption{Figure 52}{Documented data dependencies.}
\end{figure}

Figure 52 groups dependencies of visual question answering and grounding data into three sets. In A, ScanNet is the common upstream of ScanRefer \cite{r396}, ScanQA \cite{r329}, 3DVQA-ScanNet and Spatial-MLLM-120k \cite{r337}: object descriptions from ScanRefer enter ScanQA. All Spatial-MLLM-120k videos depict ScanNet training scenes. About 70,000 QA pairs are newly constructed from geometry and video metadata. The remaining questions come from the ScanQA and SQA3D training sets, so 120,000 is not the number of new annotations. In B, PixMo-Cap \cite{r378} and GameQA-140K \cite{r338} enter downstream sets as dense human captions and as game and puzzle samples respectively. Honey-Data-V2 \cite{r351} only re-cleans the original pool and adds new sources. Panel C shows three sources of material rather than finished QA pairs: GQA \cite{r328} uses Visual Genome, CA-VQA \cite{r335} uses ARKitScenes and CA-1M, and 3D ReasonSeg builds on SceneVerse annotations.

\paragraph{Evidence-centred task construction and verification}\label{sec:4.1.1.2}

The process summarizes common problems that different datasets need to address, rather than assuming they are generated in the same order (Figure 53).

\begin{figure}[htb]
\centering
\surveypicture{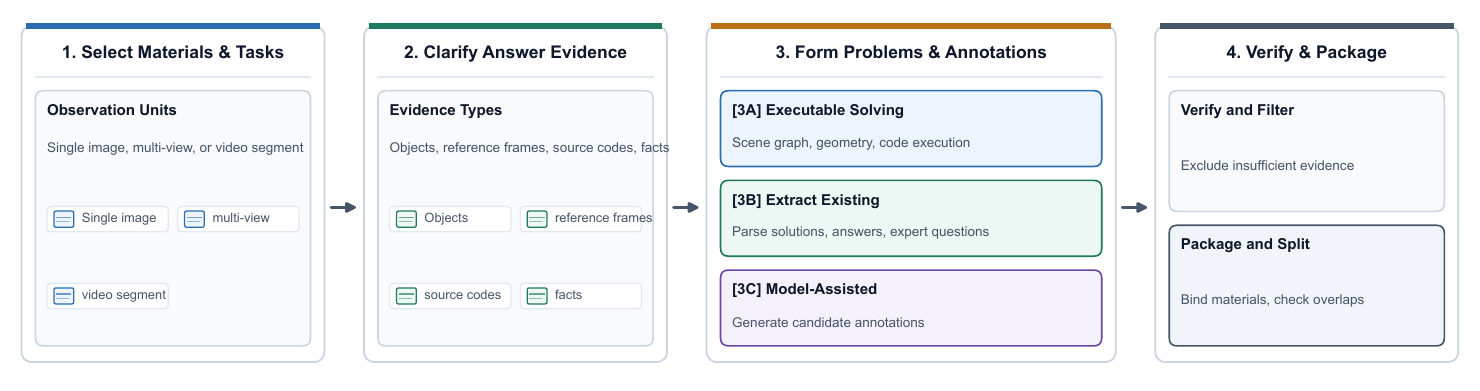}
\surveyfigcaption{Figure 53}{Evidence-centric general construction pipeline.}
\end{figure}

The first step is to determine the task and the unit of observation: whether a single image, two perspectives of the same object, or a continuous video segment constitutes a sample.

The second step is to specify evidence sufficient to answer. For distance questions, this means clarifying the reference frame, units, and whether ``distance'' refers to the distance between the centers of two objects or the shortest distance between surfaces. For knowledge questions, it involves distinguishing between entities visible in the image and external facts that cannot be read from pixels. If this step is unclear, two different answers may each conform to a reasonable definition, and subsequent majority voting cannot eliminate this ambiguity.

The third step involves forming the problem and annotations, which can be achieved through three combinable paths. \textbf{Executable Solving} computes answers on scene graphs, 3D geometry, or game rules, or it can first execute code to obtain numerical values and then reverse-engineer the questions, as in ChartVerse. \textbf{Original Annotations and Manual Judgments} parse answers from existing solutions or are generated by observers based on their observations, suitable for tasks with multiple reasonable formulations. \textbf{Model-Assisted Generation} generates candidate contents based on dense descriptions, original Q\&A, or literature. The model does not necessarily provide the final answer, as in ScanQA \cite{r329}, which retains the questions proposed by the model but discards all its candidate answers.

The verification method for the fourth step depends on the nature of the evidence: for procedural samples, it checks if the answers are reproducible. For geometric samples, it verifies the target identity, visibility, reference frame, and threshold. For knowledge questions, check the conclusion against its cited source. Open-ended questions may need several valid reference answers. The Youtu-VL 2.0 pretraining pipeline~\cite{r620} records entities, coordinates, and dependencies at each step of a spatial reasoning task. When an executable sketch represents the spatial state, the verifier renders it and varies its inputs to test which quantities change and which remain fixed. A correct final answer alone does not verify those intermediate states. Semantic deduplication, answer resampling, and no-image blind testing address sample duplication or statistical shortcuts but do not replace the above verification. Finally, the questions, explanations, bounding boxes, or retrieval tags are re-bound to the original materials. When there are multiple perspectives or shared upstream scenarios, the overlap should be checked by scene or source, not just by ``different prompts.''

\paragraph{Knowledge-, scene-, and 3D-geometry reasoning data compared}\label{sec:4.1.1.3}

\begingroup\surveyTableType
\setlength{\SurveyColSpace}{\dimexpr\linewidth-4\tabcolsep\relax}
\renewcommand{\arraystretch}{1.13}
\begin{longtable}{@{}>{\RaggedRight\arraybackslash}p{0.2\SurveyColSpace}>{\RaggedRight\arraybackslash}p{0.45\SurveyColSpace}>{\RaggedRight\arraybackslash}p{0.35\SurveyColSpace}@{}}
\surveyTableTitle{Table 24}{Differentiated construction of visual and spatial reasoning data}\\[3pt]
\toprule
\rowcolor{surveytablehead}
\textbf{Dataset / date} &
\textbf{Dataset-\allowbreak{}specific design} &
\textbf{Problems addressed} \\
\midrule\endfirsthead
\surveyTableContinuation{Table 24}{Differentiated construction of visual and spatial reasoning data}\\[2pt]
\toprule
\rowcolor{surveytablehead}
\textbf{Dataset / date} &
\textbf{Dataset-\allowbreak{}specific design} &
\textbf{Problems addressed} \\
\midrule\endhead
\midrule\endfoot
\bottomrule\endlastfoot
\surveyDatasetDate{KB-VQA (Classic Collection)}{2015.11}{\cite{r326}} &
\surveycircled{1} Map the object categories in the image to DBpedia entities and triplets.\par \surveycircled{2} Construct three different-\allowbreak{}depth knowledge questions using manual templates and substitute visual references for explicit entity names. &
\surveycircled{1} The pictured object identifies the entity to look up. The question cannot be reduced to a text-only encyclopedia query. \surveycircled{2} Recognizing the object is distinct from knowing a fact about it. The graph and templates limit which facts can be tested. \\\addlinespace[3pt]
\surveyDatasetDate{CLEVR}{2016.12}{\cite{r327}}\label{sr:24-2-0} &
\surveycircled{1} Render images from the same set of scene parameters and generate scene graphs based on camera perspectives, eliminating objects severely occluded. &
\surveycircled{1} Determine which attributes and relations are discernible in the scene. \\
\surveyRowCarry{24-2-0}{24-2-1}{CLEVR} &
\surveycircled{2} Compose 90 question families from typed functions. Execute each program for the answer, then check that references are unique and conditions are not redundant. &
\surveycircled{2} Distinguish between failures in filtering, relation lookup, and counting, rather than merely recording correctness. \\
\surveyRowCarry{24-2-1}{24-2-2}{CLEVR} &
\surveycircled{3} Perform rejection sampling within the family. CoGenT varies shape and color combinations, while CLEVR-Humans fix the image and substitute questions written by people. &
\surveycircled{3} Test the difficulties introduced by frequency shortcuts, unseen attribute combinations, and non-template language. \\\addlinespace[3pt]
\surveyDatasetDate{FVQA}{2017}{\cite{r597}} &
\surveycircled{1} Select candidate subgraphs from DBpedia, ConceptNet, and WebChild based on visual concepts.\par \surveycircled{2} Have annotators select supporting facts first, then reverse-\allowbreak{}engineer the questions based on these facts, and retain the corresponding triples. &
\surveycircled{1} The three graphs cover facts that no one graph supplies. \surveycircled{2} A reviewer can inspect the stored triple to tell whether a correct answer is supported by the relevant fact. \\\addlinespace[3pt]
\surveyDatasetDate{GQA}{2019.02}{\cite{r328}}\label{sr:24-4-0} &
\surveycircled{1} Clean the object and relation word tables of Visual Genome, merge duplicate bounding boxes, and supplement spatial edges based on box positions. &
\surveycircled{1} Minimize interference from synonymous tags, duplicate instances, and missed relations for program execution. \\
\surveyRowCarry{24-4-0}{24-4-1}{GQA} &
\surveycircled{2} Write human question patterns into probabilistic grammars and traverse and validate references on real scene graphs. \surveycircled{3} Smooth answer distributions based on local semantics. Preserve function programs, target boxes, and cross-\allowbreak{}question logical entailments. &
\surveycircled{2} Generate multi-step questions with clear referents in real scenes. \surveycircled{3} Suppress frequent answers for specific question types and check if answers to complex questions align with their sub-\allowbreak{}problems.\allowbreak{} \\\addlinespace[3pt]
\surveyDatasetDate{OK-VQA}{2019.06}{\cite{r616}} &
\surveycircled{1} Do not specify one knowledge graph. Allow open-domain knowledge and commonsense as the basis.\par \surveycircled{2} Have crowdsourced workers freely ask questions based on the image, requiring answers beyond what is directly visible in the image, covering multiple domains of life and science. &
\surveycircled{1} Avoid the influence of a single schema's entity and relation vocabulary. \surveycircled{2} Expand natural phrasing and knowledge coverage. Unlike FVQA, not every question is associated with a verifiable schema path. \\\addlinespace[3pt]
\surveyDatasetDate{KVQA}{2019.07}{\cite{r617}} &
\surveycircled{1} Use named characters in the image as knowledge entry points, linking to Wikidata entities.\par \surveycircled{2} Instantiate multiple entities and multiple relations within the same problem, rather than querying the attributes of a single object. &
\surveycircled{1} The answer requires the person's identity, not the category label for a person. \surveycircled{2} Multi-hop questions require the solver to combine relations among named entities. \\\addlinespace[3pt]
\surveyDatasetDate{ScanQA}{2021.12}{\cite{r329}}\label{sr:24-7-0} &
\surveycircled{1} Use the target descriptions generated by ScanRefer as seed questions and discard candidate answers generated by T5. &
\surveycircled{1} Reduce the risk of text generation models fabricating three-\allowbreak{}dimensional facts. \\
\surveyRowCarry{24-7-0}{24-7-1}{ScanQA} &
\surveycircled{2} Have at least three annotators review the highlighted three-\allowbreak{}dimensional scenes and require at least two approvals before moving on to rewrite and answer. &
\surveycircled{2} Exclude questions that are unanswerable, ambiguous, or too simplistic. \\
\surveyRowCarry{24-7-1}{24-7-2}{ScanQA} &
\surveycircled{3} Save the free answers and related three-\allowbreak{}dimensional box IDs from multiple observers. &
\surveycircled{3} Identify the object of interest while avoiding conflating ``brown'' and ``deep brown'' as factual discrepancies.\allowbreak{} \\\addlinespace[3pt]
\surveyDatasetDate{3DVQA-\allowbreak{}ScanNet}{2022.05}{\cite{r330}}\label{sr:24-8-0} &
\surveycircled{1} Extract aligned three-\allowbreak{}dimensional boxes from ScanNet instance segmentation, building a spatial relationship graph based on contact, containment, distance, or direction projections. \surveycircled{2} Bind five templates to executable queries to compute answers such as counts, existence, attributes, identity, or location. &
\surveycircled{1} Convert real point clouds into queryable relations, rather than approximating three-\allowbreak{}dimensional relations with two-\allowbreak{}dimensional overlaps. \surveycircled{2} Reduce manual labeling per question and ensure results are computable under a given geometric definition. Answers are still constrained by box and threshold precision. \\
\surveyRowCarry{24-8-0}{24-8-1}{3DVQA-\allowbreak{}ScanNet} &
\surveycircled{3} Balance the types of problems and their answers. &
\surveycircled{3} Prevent blanket answers of ``yes'' or guesses for common counts. \\\addlinespace[3pt]
\surveyDatasetDate{ScienceQA}{2022.09}{\cite{r331}} &
\surveycircled{1} Keep the question, choices, available image or text context, and answer. Distinguish the general subject lecture from the explanation for this question. \surveycircled{2} Remove or adapt tasks that require audio, dragging or other interaction. Experts review the questions and participants try them. \surveycircled{3} Keep grade and skill labels at their original levels of detail. &
\surveycircled{1} Distinguish background knowledge from the evidence used to reach a specific answer. \surveycircled{2} Preserve the information needed to solve the question in a static format. \surveycircled{3} Skill labels support error analysis. Only 10,332 of the 21,208 questions have an image, so the full collection is not an image QA set. \\\addlinespace[3pt]
\surveyDatasetDate{A-OKVQA}{2022.10}{\cite{r332}} &
\surveycircled{1} Continue open-domain knowledge question answering by adding multiple-\allowbreak{}choice questions.\par \surveycircled{2} A-OKVQA collects natural language reasons in addition to the answers. &
\surveycircled{1} A fixed set of answer choices makes responses easier to compare. \surveycircled{2} Human-written rationales show how annotators connect visual cues to common sense. Readers can examine a rationale, but it is not an executable proof. \\\addlinespace[3pt]
\surveyDatasetDate{SpatialVLM}{2024.01}{\cite{r333}} &
\surveycircled{1} Screen scenes with depth and multiple entities from network photos to distinguish similar instances using open vocabulary and object-level descriptions.\allowbreak{}\par \surveycircled{2} Map masks to monocular depth to reconstruct point clouds and correct vertical directions using the normal of the support plane.\par \surveycircled{3} Generate qualitative relation questions and quantitative questions with physical units based on the centroid and three-\allowbreak{}dimensional bounding boxes. &
\surveycircled{1} Filter out scenes without spatial interactions and distinguish similar objects. \surveycircled{2} Correcting camera tilt and using monocular depth approximates geometry without sensor measurements. \surveycircled{3} A numeric answer gives an estimated distance, not a physical measurement. The questions are not restricted to left and right. \\\addlinespace[3pt]
\surveyDatasetDate{PixMo-CapQA}{2024.11}{\cite{r334}}\label{sr:24-12-0} &
\surveycircled{1} Collected through manual narration transcription of dense descriptions, transcribed and cleaned to an average of about 196 words. &
\surveycircled{1} Retain quantity, attributes, location, and local text with a lower burden of entry. \\
\surveyRowCarry{24-12-0}{24-12-1}{PixMo-CapQA} &
\surveycircled{2} Pure text models only read the descriptions and generate single or multi-round Q\&A based on the theme and interaction style. &
\surveycircled{2} The text model sees a description rather than the image itself. Varying interaction styles limits repetition in the questions. \\
\surveyRowCarry{24-12-1}{24-12-2}{PixMo-CapQA} &
\surveycircled{3} Bind the samples back to the original image ID and filter out phrases like ``based on the description'' etc. &
\surveycircled{3} Eliminate explicit prompts from intermediate text sources. Human descriptions may omit details without reliable basis. \\\addlinespace[3pt]
\surveyDatasetDate{CA-VQA}{2025.03}{\cite{r335}}\label{sr:24-13-0} &
\surveycircled{1} Supplement texture for CA-1M, transform to camera coordinates, preserve occlusion. \par \surveycircled{2} Select up to four frames, pair with depth sensors, align using CA-VQA. \par \surveycircled{3} Determine the shortest central camera distance, frame using CA-VQA. &
\surveycircled{1} Avoid equating visible contours in the current view with the full size of the object. \surveycircled{2} Distinguish contributions from additional viewpoints and depth sources on the same question. \surveycircled{3} Reduce inconsistencies in cross-\allowbreak{}benchmarking definitions and expand the scale range of indoor samples. \\
\surveyRowCarry{24-13-0}{24-13-1}{CA-VQA} &
\surveycircled{4} Construct depth calculation for positioning, exclude models without correct responses. &
\surveycircled{4} Ensure depth measurements are verifiable, reducing the probability that test questions are guessed based on linguistic priors. Blind testing filters do not mean training pools adhere to this rule. \\\addlinespace[3pt]
\surveyDatasetDate{Open3D-VQA}{2025.03}{\cite{r336}} &
\surveycircled{1} Mix real and digital twin city aerial photography, organizing seven tasks by observer-\allowbreak{}independent, drone-\allowbreak{}centered, viewpoint transformation, and object-\allowbreak{}centered perspectives.\allowbreak{} \surveycircled{2} Extract descriptions, masks, and three-\allowbreak{}dimensional geometry from images. Replace predictions with true values for depth, pose, or segmentation when available, or rewrite descriptions after projecting known three-\allowbreak{}dimensional bounding boxes.\par \surveycircled{3} Manually verify the positioning. All real aerial samples are reserved for testing. &
\surveycircled{1} Extend indoor near-field question answering to city-scale, distinguishing reference frames. \surveycircled{2} Intercept error propagation in both geometric estimation and target naming stages. \surveycircled{3} Assess the ability to transfer from simulation to real-world scenarios independently, without mixing real-world test samples in training. \\\addlinespace[3pt]
\surveyDatasetDate{Spatial-\allowbreak{}MLLM-\allowbreak{}120k}{2025.05}{\cite{r337}}\label{sr:24-15-0} &
\surveycircled{1} Form the ScanNet frames into a 2D video, and compute supervision values from aligned grids, room contours, and oriented bounding boxes. &
\surveycircled{1} Separate the three-\allowbreak{}dimensional evidence available at annotation time from the two-\allowbreak{}dimensional input visible to the model. \\
\surveyRowCarry{24-15-0}{24-15-1}{Spatial-\allowbreak{}MLLM-\allowbreak{}120k} &
\surveycircled{2} Generate appearance order questions using the time when each pixel becomes visible for the first time, and define direction questions using position, orientation, and target triplets. &
\surveycircled{2} Changing the order of views or the observer's orientation can change which answer is correct. \\
\surveyRowCarry{24-15-1}{24-15-2}{Spatial-\allowbreak{}MLLM-\allowbreak{}120k} &
\surveycircled{3} Mix about 70,000 self-built questions with approximately 50,000 existing training questions and exclude scenes from the VSI-Bench evaluation set. &
\surveycircled{3} Control scene leakage when reusing corpora to avoid crossing the training and evaluation boundaries when changing the question stem within the same room. \\\addlinespace[3pt]
\surveyDatasetDate{GameQA-140K}{2025.05}{\cite{r338}}\label{sr:24-16-0} &
\surveycircled{1} Code2Logic reuses game rules, simultaneously rendering the initial board, executing state transitions or searches, and recording the intermediate trajectory alongside the answer. &
\surveycircled{1} Ensure that the screenshots, operations, and answers come from the same legitimate state, without assuming the best move from the screenshot alone. \\
\surveyRowCarry{24-16-0}{24-16-1}{GameQA-140K} &
\surveycircled{2} Control the complexity of the scene and the complexity of the problem separately, extending from goal perception to state prediction and strategy optimization.\allowbreak{}\par \surveycircled{3} Only input the trajectory and rewritten answer explanations, and perform rule checks. Retain 10 games from 30 for domain-\allowbreak{}specific testing. &
\surveycircled{2} Distinguish between ``difficult to read the screen'' and ``many inference steps'' as two types of difficulty. \surveycircled{3} Enrich the description without re-\allowbreak{}recognizing the image, and test whether the inference can be transferred to unseen games. \\\addlinespace[3pt]
\surveyDatasetDate{3D ReasonSeg}{2025.06}{\cite{r339}} &
\surveycircled{1} Combine the instance description of SceneVerse with the cloud point center and size, requiring the question stem not to directly name the target.\par \surveycircled{2} Record the ID of related objects beyond the question, explanation, and answer, and bind the conclusion to the target segmentation mask. \surveycircled{3} Review with geometric rules to filter directional words without reference, fictional instances, and circular arguments. &
\surveycircled{1} Prevent localization based solely on class names. \surveycircled{2} Ensure intermediate reference objects and final segmentation objects can be verified. \surveycircled{3} Distinguish plausible descriptions from actual geometrically valid targets, avoiding the use of ambiguous ``right'' in global point clouds. \\\addlinespace[3pt]
\surveyDatasetDate{Honey-\allowbreak{}Data-\allowbreak{}15M}{2025.10}{\cite{r340}} &
\surveycircled{1} Deduplicate a pair only when its image perceptual hash and instruction fingerprint both match.\par \surveycircled{2} first filter format and image-text mismatch, basic perceptual questions skip explanation expansion. \surveycircled{3} for the remaining samples, generate short explanations first, validate against objective answers or open semantics. Those failing or from specified difficult sources enter long explanation generation and secondary verification.\allowbreak{} &
\surveycircled{1} Honey-Data-15M retains multiple questions about the same figure without adding redundant reasoning to reading and localization tasks.\allowbreak{} \surveycircled{2} In these tasks, unnecessary inference can introduce ambiguity.\par \surveycircled{3} The pipeline reserves costly generation for difficult questions and constrains rewrites to stay close to the original answer. A failed first attempt establishes neither question difficulty nor answer correctness. \\\addlinespace[3pt]
\surveyDatasetDate{OneThinker\allowbreak{}-\allowbreak{}600k}{2025.11}{\cite{r341}} &
\surveycircled{1} The joint curatorship of images and videos encompasses questions, descriptions, spatiotemporal localization, tracking, and segmentation.\allowbreak{}\par \surveycircled{2} A unified structure is employed to express timestamps, sequence of bounding boxes, and positive and negative landmark points. Segmentation masks are connected via bounding boxes, keyframes, and landmark points. \surveycircled{3} For generated annotations, task-\allowbreak{}specific validation is adopted, such as equivalence of numerical values, overlap of localization, and structural validity. &
\surveycircled{1} Avoid fragmenting image question answering and video perception into disjoint tasks. \surveycircled{2} Ensure that the text interface can express ``when, where, which target'' without misinterpreting prompts as final masks.\par \surveycircled{3} Do not judge spatial or temporal correctness by textual similarity alone. \\\addlinespace[3pt]
\surveyDatasetDate{Viewpoint-\allowbreak{}100K}{2025.12}{\cite{r342}}\label{sr:24-20-0} &
\surveycircled{1} Viewpoint-100K samples two MVImgNet frames of the same static object with horizontal viewing angles differing by 20\ensuremath{^\circ} to 100\ensuremath{^\circ}. &
\surveycircled{1} Avoid frames that are nearly identical or too dissimilar to correspond. \\
\surveyRowCarry{24-20-0}{24-20-1}{Viewpoint-\allowbreak{}100K} &
\surveycircled{2} Camera extrinsics provide relative translation and rotation for questions about camera-center translation, object-center translation, and camera yaw.\par \surveycircled{3} Manual templates and known answers guide generation of approximately 1,000 auxiliary explanations. &
\surveycircled{2} Prevent the appearance of object appearance motion as camera motion, and explicitly verify the reference frame transformation.\allowbreak{} \surveycircled{3} Focus on visible surfaces and perspective changes. Auxiliary explanations are not new pose truth values. \\\addlinespace[3pt]
\surveyDatasetDate{ChartVerse\allowbreak{}-\allowbreak{}SFT-\allowbreak{}1.\allowbreak{}8M}{2026.01}{\cite{r343}}\label{sr:24-21-0} &
\surveycircled{1} Construct a complexity metric RPE by exploiting the feature differences in the results of redrawing the same chart multiple times. Iteratively generate and render high-\allowbreak{}complexity chart code. &
\surveycircled{1} Minimize overrepresentation of simple graphics and fixed styles. \\
\surveyRowCarry{24-21-0}{24-21-1}{ChartVerse\allowbreak{}-\allowbreak{}SFT-\allowbreak{}1.\allowbreak{}8M} &
\surveycircled{2} First, execute the source code to obtain the answer, then generate a problem by reversing the calculation logic. Only provide the solver with the source code and the problem to re-solve. &
\surveycircled{2} Avoid the disconnect between question intent and numerical answers resulting from guessing answers from images. \\
\surveyRowCarry{24-21-1}{24-21-2}{ChartVerse\allowbreak{}-\allowbreak{}SFT-\allowbreak{}1.\allowbreak{}8M} &
\surveycircled{3} Generate an explanation from the rendered image and verify using the same numerical value. The main set retains all validated difficulty levels. &
\surveycircled{3} Distinguish between ``program correctness'' and ``image-based correctness,'' and do not remove questions from the main set based on their ease. \\\addlinespace[3pt]
\surveyDatasetDate{MMFineReason-\allowbreak{}1.\allowbreak{}8M}{2026.01}{\cite{r344}}\label{sr:24-22-0} &
\surveycircled{1} Synthesize sources from mathematics, science, and games, including GameQA-140K, and unify the problem statements and image specifications.\allowbreak{} &
\surveycircled{1} Supplement specific challenging sources instead of merely increasing the total number of QA pairs. \\
\surveyRowCarry{24-22-0}{24-22-1}{MMFineReason-\allowbreak{}1.\allowbreak{}8M} &
\surveycircled{2} Generate dense image descriptions and organize answers through extraction, establishment, execution, and validation. \surveycircled{3} Derive a more challenging subset based on the pass rate of answers generated by smaller proxy models, adhering to the original answer, format, and repetition fragment rules. &
\surveycircled{2} Ensure there are corresponding texts for visual facts and operations on facts. \surveycircled{3} Remove repetitions, loops, and conclusion drift, and distinguish between ``verified correct'' and ``difficult for specific models''. Proxy difficulty is not universal difficulty. \\\addlinespace[3pt]
\surveyDatasetDate{nemotron-\allowbreak{}research-\allowbreak{}lgt (LGT-1M+)}{2026.03}{\cite{r345}} &
\surveycircled{1} The pipeline overlays open-vocabulary boxes on regions covered by dense DOCCI descriptions and generates questions without disclosing coordinates or labels. \surveycircled{2} Group up to five questions about the same image and retain those with consistent solutions.\par \surveycircled{3} A visual model drafts the conclusion and a text model expands the description. A final check filters duplicate questions and identifies ambiguous wording. &
\surveycircled{1} Ask about more than the most prominent subject in each image.\par \surveycircled{2} Ensure that questions require integration of multiple local facts, not just different phrasing. \surveycircled{3} Retain the visual starting point for extended reasoning. Consistency in multiple answers is a measure of stability, not independent facts. \\\addlinespace[3pt]
\surveyDatasetDate{ChartNet}{2026.03}{\cite{r346}}\label{sr:24-24-0} &
\surveycircled{1} Seed Diagram Inference Code, revise the data sequence, graph type, and plotting library. &
\surveycircled{1} ChartNet varies chart styles and numerical values while retaining the theme. \\
\surveyRowCarry{24-24-0}{24-24-1}{ChartNet} &
\surveycircled{2} Exclude unrendered data by checking labels and legends. \surveycircled{3} Verify the five-element group of graphs, code, CSV, summary, and questions by manual inspection of bounding boxes. A subset of actual graph representations is confirmed. &
\surveycircled{2} Question construction excludes values invisible to the reader. Successful execution does not establish chart readability.\par \surveycircled{3} The underlying data, plotted positions, and explanations can be cross-checked, and synthetic images can be compared with their source charts. \\\addlinespace[3pt]
\surveyDatasetDate{MathNet}{2026.04}{\cite{r347}}\label{sr:24-25-0} &
\surveycircled{1} Synthesize the question stem, formulas, and figures from the multi-\allowbreak{}language Olympiad manuals and official solutions, converting them into LaTeX, and have mathematics experts verify each question individually.\allowbreak{} &
\surveycircled{1} Reduce symbol misinterpretation and caption mismatch in historical scans. \\
\surveyRowCarry{24-25-0}{24-25-1}{MathNet} &
\surveycircled{2} Select 10,000 anchor questions, each constructed with one math equivalence positive example and three surface-\allowbreak{}similar, logically different negative examples. &
\surveycircled{2} Use equivalence of mathematical structures rather than variable names or superficial similarity as the search criterion. \\
\surveyRowCarry{24-25-1}{24-25-2}{MathNet} &
\surveycircled{3} Set tasks for solving, equivalence retrieval, and solving with retrieved evidence. &
\surveycircled{3} Differentiate between not finding an appropriate example and being unable to solve a problem even after finding an example. Visual analysis is applicable to parts requiring images or page evidence. \\\addlinespace[3pt]
\surveyDatasetDate{Open-MM-RL}{2026.05}{\cite{r348}} &
\surveycircled{1} Domain experts create questions about single images, multiple panels, or related research images and remove direct answer hints.\par \surveycircled{2} Answers are expressed as verifiable numbers, symbols, or choices. \surveycircled{3} Experts independently review the questions in two rounds for image sufficiency and validity of the derivation. &
\surveycircled{1} Avoid summarizing conclusions based solely on figure annotations, and require cross-\allowbreak{}subfigure integration of dispersed evidence. \surveycircled{2} Reduce the interference of open-ended phrasing on scoring.\par \surveycircled{3} Verify the validity of the question itself beyond the final answer, especially suitable for scientific charts where a single local reading cannot suffice for answering. \\\addlinespace[3pt]
\surveyDatasetDate{OpenMedReason}{2026.05}{\cite{r349}} &
\surveycircled{1} Combine about 196,000 examples based on Open-PMC case images and text with about 254,000 existing medical QA pairs. \surveycircled{2} A medical vision model drafts a description from the image, then uses the published case context to connect visual evidence and medical knowledge to a clinical inference and answer. \surveycircled{3} Check agreement with the source case, support for the conclusion and whether the explanation adds information. The held-out set has its own detailed scoring criteria. &
\surveycircled{1} Differentiate between verifiable clinical evidence that can be traced back to the original text and recognition of medical images more generally.\par \surveycircled{2} Avoid the risk of substituting textbook knowledge for case imaging evidence.\par \surveycircled{3} A correct choice can lack supporting evidence, and an explanation can simply repeat the question. Tracing claims to a source does not validate clinical efficacy. \\\addlinespace[3pt]
\surveyDatasetDate{nuReasoning}{2026.08}{\cite{r350}}\label{sr:24-28-0} &
\surveycircled{1} Select long-tail events from real driving logs. Each 20-second clip records synchronized camera views and the state of the vehicle. &
\surveycircled{1} Distinguish between rare visual events that may trigger avoidance or deceleration.\allowbreak{} \\
\surveyRowCarry{24-28-0}{24-28-1}{nuReasoning} &
\surveycircled{2} Multiple camera targets are aligned with 3D boxes, and spatial states, actual decisions, and counterfactual action alternatives are annotated at different temporal frequencies. \surveycircled{3} After revision by two experts and re-review, sensitive identifiers are anonymized, and samples are drawn from the generated question-\allowbreak{}answer pool to balance the distribution.\allowbreak{} &
\surveycircled{2} Separate observable geometric changes, actual actions, and hypothetical actions that have not occurred to avoid attributing counterfactuals as observed facts.\par \surveycircled{3} Reduce the bias in automatic explanations and control for repetitive question types within the dataset. \\\addlinespace[3pt]
\surveyDatasetDate{Honey-\allowbreak{}Data-\allowbreak{}V2}{2026.09}{\cite{r351}}\label{sr:24-29-0} &
\surveycircled{1} Reclean the V1 pool before adding new sources. Fix missing final-turn answers and ambiguous normalization of localization coordinates. &
\surveycircled{1} Avoid format and coordinate errors spreading with each version update. \\
\surveyRowCarry{24-29-0}{24-29-1}{Honey-\allowbreak{}Data-\allowbreak{}V2} &
\surveycircled{2} Have multiple models independently generate responses to the same instruction, retaining up to three responses that pass the fidelity test. \surveycircled{3} Preserve sample-level source information. Separately count 44.3 million samples and 100.3 million question-\allowbreak{}answer pairs. &
\surveycircled{2} Keep distinct faithful ways to express the same conclusion rather than prescribing one model's wording.\par \surveycircled{3} Support source auditing and sampling, and avoid misinterpreting multi-round sample numbers as question pairs. \\
\surveyTableEndGuard
\end{longtable}\endgroup

\subsubsection{Image Captioning}\label{sec:4.1.2}

A caption's scope depends on what was observed. Several people may describe the same photograph independently, multiple views of a product may share a description, and a radiology report may refer to an examination rather than one image. Web alt text establishes a page-level association, a region caption identifies a location, and an observer's emotional response describes a judgment rather than a visible fact. Pair counts hide these distinctions. Contrastive training uses the association between modalities, caption prediction conditions text on an image, and text-to-image generation tests whether a visual output satisfies a description. Each use requires a different reading of the same pair.

\paragraph{Timeline, dating ambiguities, and reuse in image-captioning data}\label{sec:4.1.2.1}

Figure 54 plots the 43 captioning resources listed in Table 25. LAION-400M and LAION-5B are separate releases.

\begin{figure}[!htb]
\centering
\surveypicture{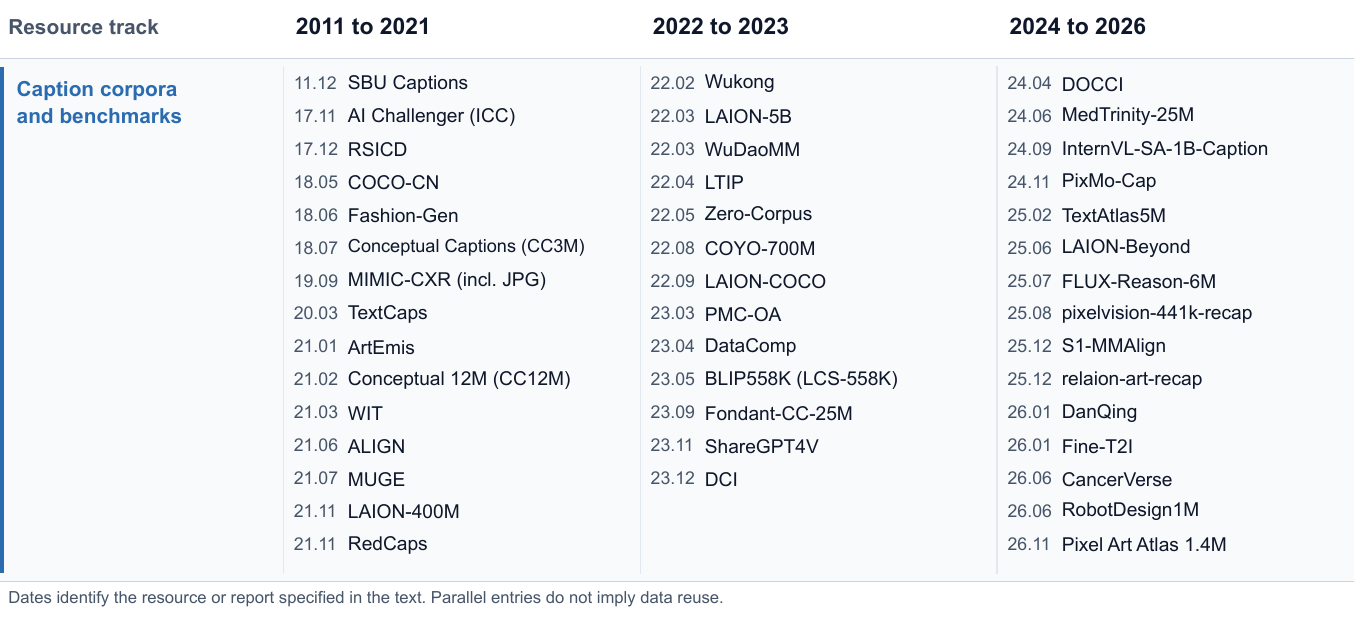}
\surveyfigcaption{Figure 54}{Temporal distribution of image captioning datasets.}
\end{figure}

Upstream corpora and subsets mentioned only for context do not add to the count. Dates identify the entries used in the figure, not necessarily the first public release of a dataset.

Figure 54 dates the resource being compared. COCO-CN \cite{r380} was described in May 2018, and the Conceptual Captions paper \cite{r366} appeared at ACL in July 2018. CC12M \cite{r359} later relaxed the CC3M collection rules. It was not made by expanding the released CC3M pairs: the authors intended separate collections and report an overlap of about 63,000 URLs. Zero was described with CCMB in May 2022 \cite{r357}. The LAION-5B release announcement \cite{r615} preceded the creation of LAION-COCO captions using LAION-2B-en images \cite{r368}. DOCCI is dated by its April 2024 preprint \cite{r374}, InternVL-SA-1B-Caption by its September 2024 caption-file upload rather than its source images \cite{r370}, and LAION-Beyond by its CVPR 2025 paper rather than a later dataset card \cite{r387}.

\FloatBarrier

Solid lines indicate the actual use of upstream images, text materials, or splits. Dashed lines only indicate the adoption of the pipeline, not the copying of upstream samples. Thick solid lines indicate the use of the vocabulary of existing corpora as a reference. For example, TextCaps and TextVQA share images and data splits, but TextCaps re-collects descriptions that require reading scene text. DCI and InternVL-SA-1B-Caption both use SA-1B images, but DCI binds artificial descriptions to masks, while InternVL-SA-1B-Caption generates bilingual descriptions, and they are not derived from each other. LAION-Beyond uses the LAION vocabulary to define concept groups, not by randomly sampling evaluation samples from LAION images. Only the shared use of web snapshots, similar models, or similar annotation methods does not constitute data dependency, so no lines are drawn.

\begin{figure}[htb]
\centering
\surveypicture{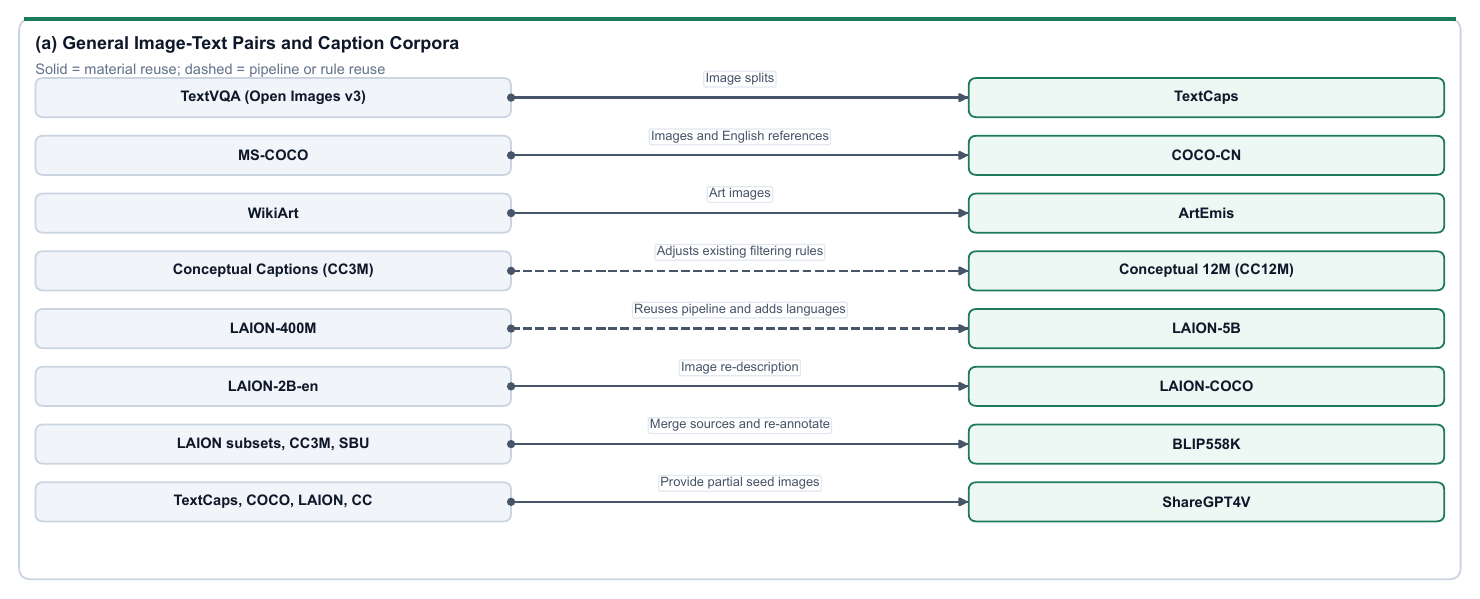}
\surveypanelcaption{Figure 55 (a)}{General image-text pairs and caption corpora.}
\end{figure}

\FloatBarrier

Reuse in Figure 55 mostly occurs at the level of images or image pools rather than finished samples.

\begin{figure}[!htb]
\centering
\surveypicture{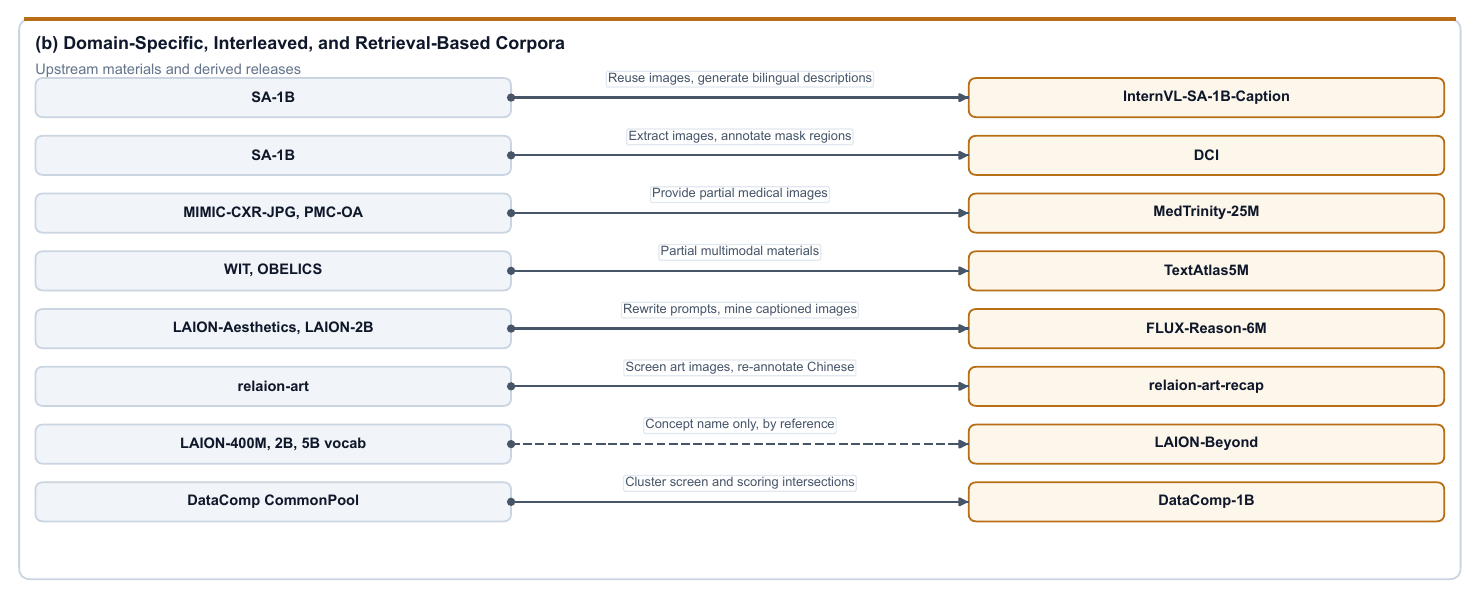}
\surveypanelcaption{Figure 55 (b)}{Domain-specific, interleaved, and retrieval-based corpora.}
\end{figure}

In A, TextVQA and TextCaps \cite{r356} share Open Images images and splits, COCO-CN \cite{r380} reuses MS-COCO images and English reference sentences, and ArtEmis \cite{r358} is built on WikiArt artworks. CC12M and LAION-5B \cite{r615} adjust rules or extend languages on the CC3M and LAION-400M \cite{r363} pipelines, while LAION-COCO \cite{r368}, BLIP558K \cite{r372} and ShareGPT4V \cite{r375} collect new captions from LAION or other existing image collections.

\FloatBarrier

In Figure 55(b), SA-1B is used in different ways by InternVL-SA-1B-Caption \cite{r370} (bilingual captions) and DCI \cite{r376} (mask-region annotations). TextAtlas5M \cite{r379} and FLUX-Reason-6M \cite{r381} take subsets or rewrite prompts. LAION-Beyond \cite{r387} only refers to the concept vocabulary of the LAION releases, and a thick solid line is not equivalent to sample reuse.

\paragraph{Paired units as the starting point for caption pipelines}\label{sec:4.1.2.2}

Figure 56 starts with the entity to which a caption belongs. A product record may describe several views, a report may cover an entire examination, and a result in a composite figure may apply to only one panel. Once that unit is fixed, the text may be extracted from a page or business record, written or spoken by an observer, generated from images or regions, or used as the prompt from which an image was rendered. These routes can coexist in a dataset. Their provenance should remain distinguishable.

\begin{figure}[htb]
\centering
\surveypicture{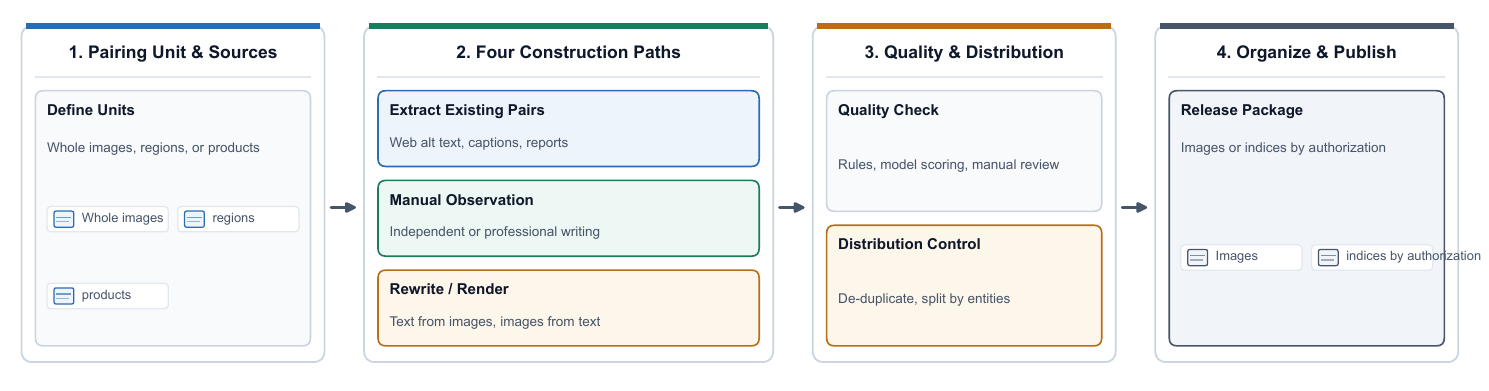}
\surveyfigcaption{Figure 56}{Construction pipeline starting from the pairing unit.}
\end{figure}

Quality checks should align with the text's source. For web samples, length, frequency, and image dimensions can cost-effectively exclude templates and icons but do not prove text-image consistency. Visual label matching, cross-modal scoring, or manual sampling address the latter. For regional or synthetic samples, more discerning checks are whether text can be localized to the correct region, and whether quantity, orientation, and font constraints are realized in the image. Specific goals can even reverse filtering: TextCaps \cite{r356} actively retains samples that ``must read the image text,'' while DanQing \cite{r385} reduces samples that merely copy the visible text by capping scores. The former requires reading signals, while the latter hopes they do not dominate general text-image alignment. Distribution control and splitting must be considered separately: deduplication targets identical or nearly identical samples, while leakage prevention targets different samples behind the same entity. Therefore, Fashion-Gen \cite{r354} splits by item, MIMIC-CXR \cite{r355} by patient, and WIT \cite{r360} by unique image. Images or indices are provided at release based on source licenses, and version, source, and quality check fields are retained when possible.

\paragraph{General, domain-specific, and interleaved caption data compared}\label{sec:4.1.2.3}

\begingroup\surveyTableType
\setlength{\SurveyColSpace}{\dimexpr\linewidth-4\tabcolsep\relax}
\renewcommand{\arraystretch}{1.13}
\begin{longtable}{@{}>{\RaggedRight\arraybackslash}p{0.2\SurveyColSpace}>{\RaggedRight\arraybackslash}p{0.45\SurveyColSpace}>{\RaggedRight\arraybackslash}p{0.35\SurveyColSpace}@{}}
\surveyTableTitle{Table 25}{Differentiated construction of image captioning data}\\[3pt]
\toprule
\rowcolor{surveytablehead}
\textbf{Dataset / date} &
\textbf{Dataset-\allowbreak{}specific design} &
\textbf{Problems addressed} \\
\midrule\endfirsthead
\surveyTableContinuation{Table 25}{Differentiated construction of image captioning data}\\[2pt]
\toprule
\rowcolor{surveytablehead}
\textbf{Dataset / date} &
\textbf{Dataset-\allowbreak{}specific design} &
\textbf{Problems addressed} \\
\midrule\endhead
\midrule\endfoot
\bottomrule\endlastfoot
\surveyDatasetDate{SBU Captions}{2011.12}{\cite{r352}}\label{sr:fill-25-1-0} &
\surveycircled{1} The SBU Captions curators pair terms for objects, attributes, actions, background materials, and scenes to form targeted Flickr queries. &
\surveycircled{1} Expand the scale using existing paired data, while also ensuring that the search covers describable concepts. \\
\surveyRowCarry{fill-25-1-0}{fill-25-1-1}{SBU Captions} &
\surveycircled{2} The curators filter titles based on the distribution of human-\allowbreak{}generated descriptions and require at least two visual words and one preposition. &
\surveycircled{2} Exclude file names, tag strings, and certain personal narratives. Prepositions serve as proxy signals for spatial relationships, but they do not guarantee the truthfulness of the description. \\
\surveyRowCarry{fill-25-1-1}{fill-25-1-2}{SBU Captions} &
\surveycircled{3} The records retain source URLs, user descriptions, and uploader identifiers. &
\surveycircled{3} Support isolation of similar photos based on uploaders. Linking to images still carries a risk of failure. \\\addlinespace[3pt]
\surveyDatasetDate{AI Challenger (ICC)}{2017.11}{\cite{r353}}\label{sr:fill-25-2-0} &
\surveycircled{1} For scene and action retrieval, one image should be summarized into one sentence. Priority is given to scenes involving multiple objects and excluding images with either too few or too many subjects. &
\surveycircled{1} Balance between complexity and recognizability of scenes. \\
\surveyRowCarry{fill-25-2-0}{fill-25-2-1}{AI Challenger} &
\surveycircled{2} Each image is independently described by five native Chinese speakers, requiring coverage of subject attributes, scenes, and actions. &
\surveycircled{2} Provide multiple natural Chinese versions for the same content, rather than relying on literal English translations.\allowbreak{} \\
\surveyRowCarry{fill-25-2-1}{fill-25-2-2}{AI Challenger} &
\surveycircled{3} A validation set and two test sets with different purposes are established. &
\surveycircled{3} Keep development comparisons separate from the final blind test so repeated debugging cannot influence that evaluation. \\\addlinespace[3pt]
\surveyDatasetDate{RSICD}{2017.12}{\cite{r598}}\label{sr:fill-25-3-0} &
\surveycircled{1} Resize 10,921 remote-sensing images to 224 by 224 pixels. A common image size does not equalize the ground area represented by each pixel. &
\surveycircled{1} A fixed pixel grid does not fix the ground area covered by one pixel. \\
\surveyRowCarry{fill-25-3-0}{fill-25-3-1}{RSICD} &
\surveycircled{2} The annotation guidelines emphasize visible objects and spatial relations rather than absolute directions or size judgments without a reference. &
\surveycircled{2} Relative descriptions are less sensitive to rotation or the choice of an image center. \\
\surveyRowCarry{fill-25-3-1}{fill-25-3-2}{RSICD} &
\surveycircled{3} When an image had fewer than five distinct descriptions, the authors randomly duplicated existing sentences to reach five caption entries. &
\surveycircled{3} Five stored captions need not represent five independent observations. Repeated references should not be counted as additional annotation diversity. \\\addlinespace[3pt]
\surveyDatasetDate{COCO-CN}{2018.05}{\cite{r380}}\label{sr:fill-25-4-0} &
\surveycircled{1} On MS-COCO images, recommend five Chinese candidate sentences and five tags, allowing annotators to adopt, edit, or rewrite them. &
\surveycircled{1} Alleviate the burden of zero-shot typing while not treating machine translation as the final Chinese version. \\
\surveyRowCarry{fill-25-4-0}{fill-25-4-1}{COCO-CN} &
\surveycircled{2} Prioritize covering different images to supplement local content in sentences that are not fully covered with Chinese tags. \surveycircled{3} Manually recheck and resubmit for testing images, and translate additional English reference sentences for test images. &
\surveycircled{2} Balance image coverage and local details within limited working hours.\par \surveycircled{3} Both the 22,218 sentences originally written and the 5,000 sentences tested for high-quality translation can be distinguished, totaling 27,218 sentences. \\\addlinespace[3pt]
\surveyDatasetDate{Fashion-Gen}{2018.06}{\cite{r354}} &
\surveycircled{1} Photograph each item from one to six viewpoints in the same studio. Link all views and the paragraph description to the item.\par \surveycircled{2} Have professional stylists describe texture, cut, and texture, and include main category, subcategory, season, and pairing relationships.\allowbreak{} \surveycircled{3} Divide items rather than photos, and provide multi-\allowbreak{}resolution files. &
\surveycircled{1} Control for lighting and background variations while preserving details visible from a single perspective. \surveycircled{2} Distinguish products with similar exteriors but different techniques or styles, extending this to cross-\allowbreak{}product combinations.\allowbreak{} \surveycircled{3} Prevent cross-series instances of the same product from different angles, and adapt to varying computational resource budgets. \\\addlinespace[3pt]
\surveyDatasetDate{Conceptual Captions (CC3M)}{2018.07}{\cite{r366}}\label{sr:fill-25-6-0} &
\surveycircled{1} Web alternative text is screened for part-\allowbreak{}of-\allowbreak{}speech, syntactic structure, length, and template features, with image tags verified against text entities. &
\surveycircled{1} Select natural image captions rather than headlines or strings of keywords. \\
\surveyRowCarry{fill-25-6-0}{fill-25-6-1}{Conceptual Captions} &
\surveycircled{2} Specific proper nouns are abstracted into superordinate terms through named entity recognition and knowledge graphs, and specific dates are removed. &
\surveycircled{2} Making ``a celebrity attended an event on a certain day'' a more general description supported by the image, but losing entity names and granular knowledge. \\
\surveyRowCarry{fill-25-6-1}{fill-25-6-2}{Conceptual Captions} &
\surveycircled{3} Remove exact and near duplicates of images reserved for evaluation. &
\surveycircled{3} Reducing baseline contamination risk. Strict filtering also limits sample retention. \\\addlinespace[3pt]
\surveyDatasetDate{MIMIC-CXR (with JPG version)}{2019.09}{\cite{r355}}\label{sr:fill-25-7-0} &
\surveycircled{1} The curators link chest X-rays to the corresponding reports and split the records by patient. &
\surveycircled{1} Preserve multi-\allowbreak{}perspective information from a single check to avoid overlapping patient data across datasets. \\
\surveyRowCarry{fill-25-7-0}{fill-25-7-1}{MIMIC-CXR} &
\surveycircled{2} De-identification covers reports, DICOM headers, and patient identifiers embedded in pixels. Dates are shifted for each patient.\par \surveycircled{3} The JPG release standardizes grayscale display and extracts four states from reports: positive, negative, uncertain, and unspecified. &
\surveycircled{2} Protect patient identity while retaining the interval between visits. \surveycircled{3} Reduce image reading costs and prevent misclassification of ``unmentioned'' or ``cannot exclude'' as negative. Automatic tagging is not a manual diagnosis per image. \\\addlinespace[3pt]
\surveyDatasetDate{TextCaps}{2020.03}{\cite{r356}} &
\surveycircled{1} Recycled TextVQA images annotated by OCR and manual verification, divided into segments.\par \surveycircled{2} Independent blind tests must rely on reading to write sentences, allowing quotation, interpretation, or inference, and providing magnification tools.\par \surveycircled{3} Each sentence is voted by five people in the majority and mixed with known-\allowbreak{}quality review samples. Automatic OCR, text boxes, and partial manual true values are also provided. &
\surveycircled{1} Using the same source images makes reading comprehension and captioning comparable. \surveycircled{2} For instance, determining which team leads based on the score, rather than just listing numbers. \surveycircled{3} TextCaps excludes generic captions that do not require reading, helping distinguish recognition errors from errors of interpretation. \\\addlinespace[3pt]
\surveyDatasetDate{ArtEmis}{2021.01}{\cite{r358}} &
\surveycircled{1} For each WikiArt artwork, annotators select the dominant emotion and describe the visual evidence for it. \surveycircled{2} Each image is independently judged by at least five people, preserving the divergence of positive and negative reactions. \surveycircled{3} Version v2 adds visually similar pairs that evoke opposite emotions. &
\surveycircled{1} Link tags such as ``sadness'' to identifiable colors, expressions, or compositions, rather than treating emotions as object attributes. \surveycircled{2} Preserve the distribution of individual feelings to avoid erasing reasonable differences through majority voting.\par \surveycircled{3} Supplement samples for rare emotions and samples that are difficult to classify based on appearance alone. \\\addlinespace[3pt]
\surveyDatasetDate{Conceptual 12M (CC12M)}{2021.02}{\cite{r359}}\label{sr:fill-25-10-0} &
\surveycircled{1} Relative to CC3M, CC12M expands the text length range from 3 to 20 words to 3 to 256 words, relaxes the aspect-ratio constraint, and drops the preposition requirement. \surveycircled{2} Cross-modal checks still compare visual tags against the text. &
\surveycircled{1} To reduce false deletions of long descriptions and unconventional compositions, and to expand recall.\par \surveycircled{2} Relaxing single-modal rules does not mean accepting completely unrelated pairs. \\
\surveyRowCarry{fill-25-10-0}{fill-25-10-1}{Conceptual 12M} &
\surveycircled{3} Less frequent substitution with hypernyms preserves specific landmarks, brands, and species. Separate rules apply to personal names. &
\surveycircled{3} To mitigate the loss of long-tail knowledge due to name generalization. This comes at the cost of higher residual noise. \\\addlinespace[3pt]
\surveyDatasetDate{WIT}{2021.03}{\cite{r360}} &
\surveycircled{1} Combine the extraction of wiki body annotations, attribution explanations, alternative text, and context of entries and sections, rather than merging them into a single field. \surveycircled{2} Verify open licenses, downsample high-\allowbreak{}frequency images across entries, and control language coverage. \surveycircled{3} WIT divides samples into 108 language groups based on unique images. &
\surveycircled{1} Distinguish between ``what is displayed in the image'' and ``why this image is used for this item''. Keep entity references in their multilingual context.\par \surveycircled{2} Mitigate the risk of a dominant distribution of generic icons. \surveycircled{3} Prevent the same image from appearing in a different segment after changing the language. \\\addlinespace[3pt]
\surveyDatasetDate{ALIGN}{2021.06}{\cite{r361}} &
\surveycircled{1} ALIGN filters web pairs by image dimensions, text length, and frequency rather than computing cross-modal similarity for every pair.\allowbreak{}\par \surveycircled{2} The pipeline removes images associated with over 1,000 distinct texts and texts shared by over 10 images.\par \surveycircled{3} The authors use contrastive learning on approximately 1.8 billion pairs and retain proper nouns in the original alt text. &
\surveycircled{1} Reduce the cost of pairwise inference to make processing of billions feasible. \surveycircled{2} Identify website buttons and template text using the frequency of anomalies in multi-to-one and one-to-many cases. \surveycircled{3} Expand coverage of tail cases, but the size of specific pairs cannot prove their correctness. \\\addlinespace[3pt]
\surveyDatasetDate{MUGE}{2021.07}{\cite{r599}}\label{sr:fill-25-13-0} &
\surveycircled{1} Cover multiple e-commerce categories, removing promotional language, watermarks, and captions that do not match their image.\par \surveycircled{2} Manually review and rewrite the merchant's description for description tasks. Generate concise phrases for appearance tasks. For search tasks, only retain true queries and pure product images, and allow one query to correspond to multiple positive sample images. &
\surveycircled{1} The annotations exclude information not visible in the image, such as price promotions, from visual attributes. \surveycircled{2} MUGE distinguishes visual descriptions, generation conditions, and search intent to limit shortcuts through product titles. \\
\surveyRowCarry{fill-25-13-0}{fill-25-13-1}{MUGE} &
\surveycircled{3} Isolate products using image fingerprints and clustering of similar items. &
\surveycircled{3} The split reduces leakage across views of the same item. Search-pair counts do not necessarily equal description counts.\allowbreak{} \\\addlinespace[3pt]
\surveyDatasetDate{RedCaps}{2021.11}{\cite{r362}}\label{sr:fill-25-14-0} &
\surveycircled{1} The dataset consists of 350 communities, each featuring a photo and descriptive title. Samples are selected after at least six months of posting, combining voting and review statuses. &
\surveycircled{1} Move some quality controls forward to community selection, rather than relying solely on post-hoc scoring. \\
\surveyRowCarry{fill-25-14-0}{fill-25-14-1}{RedCaps} &
\surveycircled{2} Titles containing device, resolution, or account identifiers are removed, with a small number of titles retaining the community name as a weak label. &
\surveycircled{2} Reduce meta-label noise while preserving thematic signals. Community names are not per-image descriptions.\allowbreak{} \\
\surveyRowCarry{fill-25-14-1}{fill-25-14-2}{RedCaps} &
\surveycircled{3} High-risk communities are excluded, and inappropriate content is filtered using facial recognition, with indexing being the only allowed content. &
\surveycircled{3} Lower the risk of involuntary appearances but strictly detect samples that may be mistakenly deleted. \\\addlinespace[3pt]
\surveyDatasetDate{LAION-400M}{2021.11}{\cite{r363}}\label{sr:fill-25-15-0} &
\surveycircled{1} The LAION-400M pipeline extracts English alt text and image URLs from Common Crawl, then applies low-cost rules and pair deduplication.\allowbreak{} &
\surveycircled{1} Extract candidate pairs from image URLs and nearby web text. \\
\surveyRowCarry{fill-25-15-0}{fill-25-15-1}{LAION-400M} &
\surveycircled{2} CLIP ViT-B/32 scores image-text cosine similarity, with a reported filtering threshold of 0.30.\par \surveycircled{3} The curators distribute downloading and scoring across workers and publish an index with URLs, dimensions, and quality fields. &
\surveycircled{2} Filter pairs by image-text similarity. The release contains about 413 million pairs. \surveycircled{3} Users can filter the metadata without redistributing the images. The score is a model estimate, and broken links can make indexed images unavailable. \\\addlinespace[3pt]
\surveyDatasetDate{Wukong}{2022.02}{\cite{r364}} &
\surveycircled{1} A total of 20,000 Chinese seed words are directly queried, with each word retaining up to 1,000 pairs.\par \surveycircled{2} Image dimensions, proportions, and text lengths are constrained, and duplicate text occurrences more than ten times are removed. Names are anonymized without using CLIP thresholds for filtering. \surveycircled{3} A Wukong-Test is constructed through manual verification.\allowbreak{} &
\surveycircled{1} Avoid translation loss idioms and local context, and limit the monopoly of popular words on sampling. \surveycircled{2} At a low cost, exclude navigation and templates, and do not inherit the threshold of a specific text image scorer. \surveycircled{3} Separate the quality requirements of large-scale weak supervision from the search evaluation. \\\addlinespace[3pt]
\surveyDatasetDate{WuDaoMM}{2022.03}{\cite{r365}}\label{sr:fill-25-17-0} &
\surveycircled{1} The subsequently withdrawn WuDaoMM preprint reported about 600 million weakly related web pairs and 50 million more closely matched image-text pairs. &
\surveycircled{1} Treat weak web co-occurrence separately from closer image-text matches. \\
\surveyRowCarry{fill-25-17-0}{fill-25-17-1}{WuDaoMM} &
\surveycircled{2} The reported pipeline combined source credibility and cross-modal similarity with deduplication, Chinese text cleaning, and privacy checks. &
\surveycircled{2} Source and similarity scores distinguish coverage from alignment quality. \\
\surveyRowCarry{fill-25-17-1}{fill-25-17-2}{WuDaoMM} &
\surveycircled{3} The authors described a base subset of 5 million strongly matched pairs sampled across 19 categories. These figures describe the reported collection, not independently verified availability. &
\surveycircled{3} Balancing the base subset across categories keeps the largest categories from dominating the base subset. \\\addlinespace[3pt]
\surveyDatasetDate{LAION-5B}{2022.03}{\cite{r615}}\label{sr:fill-25-18-0} &
\surveycircled{1} The webpage extraction and image-text scoring process is continued, with samples categorized into English, other languages, and those whose language is undetermined.\allowbreak{} \surveycircled{2} English samples use CLIP with a threshold of 0.28, while other samples use multi-\allowbreak{}lingual models with a threshold of 0.26. &
\surveycircled{1} The multilingual release contains approximately 5.85 billion image-text pairs.\par \surveycircled{2} English and non-English pairs use different similarity models and thresholds. \\
\surveyRowCarry{fill-25-18-0}{fill-25-18-1}{LAION-5B} &
\surveycircled{3} Metadata such as watermarks are expanded, and aesthetics scores are used for subsequent derived subsets. &
\surveycircled{3} Users can select subsets for particular generation tasks. The undetermined-language group is not itself a language. \\\addlinespace[3pt]
\surveyDatasetDate{LTIP}{2022.04}{\cite{r291}}\label{sr:fill-25-19-0} &
\surveycircled{1} Collecting fewer than ten sites with extensive English descriptions, removing ambiguous dates and locations from the images. &
\surveycircled{1} In the statistical literature, the average description length is 20.5 tokens, exceeding ALIGN's 12.4. The increase comes from source selection not from mechanically lengthening captions. \\
\surveyRowCarry{fill-25-19-0}{fill-25-19-1}{LTIP} &
\surveycircled{2} Using visual embeddings for near-\allowbreak{}matching exclusion to avoid images similar to established benchmarks. &
\surveycircled{2} Prevent near-\allowbreak{}duplicate contamination by incorporating verified baselines, and do not extend this to unverified ones. \\
\surveyRowCarry{fill-25-19-1}{fill-25-19-2}{LTIP} &
\surveycircled{3} Using uniform image tags and text block terminators to encode single-image text pairs into sequences compatible with M3W. &
\surveycircled{3} Address the differences in input formats between single-image pairs and pairs formed from overlaid images. \\\addlinespace[3pt]
\surveyDatasetDate{Zero-Corpus}{2022.05}{\cite{r357}} &
\surveycircled{1} Image-search clicks determine the ranking of candidate pairs. \surveycircled{2} The pipeline aggregates search terms, page titles, and adjacent text for matching image content. \surveycircled{3} Sampling yields approximately 23 million pairs and a subset of about 2.3 million pairs. &
\surveycircled{1} Screen out some accidental co-\allowbreak{}occurrences by leveraging actual search behaviors. Clicking is a proxy for relevance, not a verification of facts. \surveycircled{2} At the same time, preserve the search intent, webpage theme, and local details. \surveycircled{3} Provide samples for different computational budgets. \\\addlinespace[3pt]
\surveyDatasetDate{COYO-700M}{2022.08}{\cite{r367}}\label{sr:fill-25-21-0} &
\surveycircled{1} A three-level screening process is applied, using ``image perceptual hashing + text'' for duplicate removal, and compared against multiple baselines. \surveycircled{2} Two CLIP scores are computed but not uniformly truncated. &
\surveycircled{1} Avoiding the deletion of duplicate pairs while retaining different statements for the same image to reduce benchmark overlap.\par \surveycircled{2} Retain rare concepts for users to assess. \\
\surveyRowCarry{fill-25-21-0}{fill-25-21-1}{COYO-700M} &
\surveycircled{3} Meta-\allowbreak{}attributes such as aesthetics, watermark, security, facial count, and text length accompany each other in the release.\allowbreak{} &
\surveycircled{3} Permitting different screening conditions for retrieval and generation tasks, without fixing one threshold for both uses. \\\addlinespace[3pt]
\surveyDatasetDate{LAION-COCO}{2022.09}{\cite{r368}}\label{sr:fill-25-22-0} &
\surveycircled{1} For LAION-2B-en images, generate 40 candidates with BLIP, first selecting the top five with one CLIP architecture, and then reordering one with another architecture.\allowbreak{} \surveycircled{2} Refine the candidates with grammatical adjustments, and adjust the generation style based on human-\allowbreak{}written COCO descriptions.\allowbreak{} &
\surveycircled{1} Reducing the risk of selecting inappropriate image descriptions solely through a single sample or a single scorer.\par \surveycircled{2} Converting marketing phrases into more fluent scene statements. \\
\surveyRowCarry{fill-25-22-0}{fill-25-22-1}{LAION-COCO} &
\surveycircled{3} Publish the best description, alternatives, and original webpage text simultaneously.\allowbreak{} &
\surveycircled{3} Preserving the possibility of comparison or mixing the original text with generated text. COCO serves as a style reference here, not the source of these images. \\\addlinespace[3pt]
\surveyDatasetDate{PMC-OA}{2023.03}{\cite{r369}} &
\surveycircled{1} Parsing open access paper XMLs and using an image classifier to distinguish medical images from statistical charts. \surveycircled{2} Detecting and cropping composite figure sub-images, identifying numbers. \surveycircled{3} Splitting long captions into numbered sub-captions, pairing them one by one, and discarding items that cannot align. &
\surveycircled{1} Identify biomedical figures without assuming that every illustration is clinical.\par \surveycircled{2} Split compound figures into panels and align the corresponding caption fragments.\par \surveycircled{3} The resulting 1.65 million image-text pairs reduce the chance of assigning an adjacent panel's modality, tissue, or lesion description to the wrong image. \\\addlinespace[3pt]
\surveyDatasetDate{DataComp}{2023.04}{\cite{r371}} &
\surveycircled{1} Provide a range of CommonPool candidate pools, complemented by feature sets, privacy-\allowbreak{}preserving mechanisms, and a reduced evaluation set.\par \surveycircled{2} For a fixed architecture and training budget in each size, compare different selection strategies.\par \surveycircled{3} Take the intersection of high-scoring CLIP samples and target visual distributions obtained through clustering\allowbreak{}-\allowbreak{}based selection in DataComp-1B. &
\surveycircled{1} Provide comparable starting points for different budgets. \surveycircled{2} Separate the role of data selection from variations in models and training recipes. \surveycircled{3} Consider both ``text matching'' and ``image distribution suitability'' simultaneously. The candidate pool is not the final training subset. \\\addlinespace[3pt]
\surveyDatasetDate{BLIP558K (LCS-558K)}{2023.05}{\cite{r372}}\label{sr:fill-25-25-0} &
\surveycircled{1} Gather images from LAION, CC3M, and SBU, filter out noise based on the frequency of noun phrases, and limit the quantity of common concepts sampled. &
\surveycircled{1} Reduce concept redundancy within a budget of approximately 558,000 images. \\
\surveyRowCarry{fill-25-25-0}{fill-25-25-1}{BLIP558K} &
\surveycircled{2} Use BLIP to rewrite concise English descriptions uniformly. \surveycircled{3} Preserve the sources, original web texts, and synthesized texts, and use a unified input format. &
\surveycircled{2} Provide a more consistent initial alignment for visual features and language representations.\allowbreak{} \surveycircled{3} Trace back to the original text, distinguishing changes caused by paraphrasing, rather than treating synthesized sentences as manual annotations. \\\addlinespace[3pt]
\surveyDatasetDate{Fondant-\allowbreak{}CC-\allowbreak{}25M}{2023.09}{\cite{r373}} &
\surveycircled{1} Screen pages based on their placement in the footer or sidebar, rather than solely determining whether the license is present.\par \surveycircled{2} Retain source page, license type, and location. Deduplicate by image URL and set removal channels.\par \surveycircled{3} Check licenses on a manual sample. Caption generation and visual deduplication are optional later steps. &
\surveycircled{1} Reduce the risk of misjudging references to third-party materials in the text as full-page authorizations.\allowbreak{} \surveycircled{2} Facilitate tracing and verification, but same-image different locations may still lead to duplication. \surveycircled{3} Differentiate between published indexes and selectable processing results. Page-level recognition does not equal image-level right confirmation.\allowbreak{} \\\addlinespace[3pt]
\surveyDatasetDate{ShareGPT4V}{2023.11}{\cite{r375}} &
\surveycircled{1} The datasets COCO, LAION, TextCaps, and WikiArt are sampled, with prompts designed based on their sources. GPT-4V generates approximately 100,000 seeds. \surveycircled{2} Seeds are trained on Share-\allowbreak{}Captioner, generating approximately 1246,000 partial text (PT) descriptions from multiple image sources with unified prompts. &
\surveycircled{1} Match the caption to the image source: emphasize visible text in text-bearing images and style in paintings.\par \surveycircled{2} Avoid over-relying on a single expensive teacher to expand the supply of long descriptions. The world knowledge provided by the teacher should be explained separately from the visible evidence. \\\addlinespace[3pt]
\surveyDatasetDate{DCI}{2023.12}{\cite{r376}}\label{sr:fill-25-28-0} &
\surveycircled{1} Sample from SA-1B and use edge-\allowbreak{}assisted SAM to extract masks and arrange the masks in a hierarchy. &
\surveycircled{1} The mask hierarchy identifies the region to which each local caption refers. \\
\surveyRowCarry{fill-25-28-0}{fill-25-28-1}{DCI} &
\surveycircled{2} Initially provide a concise summary by human annotators, then describe from leaves to parent nodes, and finally complete cross-zone relationships. Allow skipping meaningless masks. \surveycircled{3} sDCI generates multiple short summaries for long annotations and creates difficult negative examples through attribute replacement, layout changes, or vocabulary rearrangement.\allowbreak{} &
\surveycircled{2} Annotating both regions and their relationships reduces ambiguity in a single whole-image description. \surveycircled{3} Short summaries fit shorter text encoders. Negative captions test whether a model binds an attribute to the correct object. \\\addlinespace[3pt]
\surveyDatasetDate{DOCCI}{2024.04}{\cite{r374}}\label{sr:fill-25-29-0} &
\surveycircled{1} Actively capture 15,000 photos of the same subject and scene, with slight differences in quantity, position, occlusion, or lighting. &
\surveycircled{1} Ensure that generic phrases cannot distinguish adjacent samples. \\
\surveyRowCarry{fill-25-29-0}{fill-25-29-1}{DOCCI} &
\surveycircled{2} Group them by similarity and assign them to the same annotator, sequentially outlining points, writing coherent drafts, and checking images.\par \surveycircled{3} Manually review spatial elements, text within images, and optical details, averaging about 136 English words per review. &
\surveycircled{2} Provide direct references for batch images to facilitate writing distinctions with consistent vocabulary. \surveycircled{3} Obtain retrievable long descriptions rather than elongating text by adding adjectives. \\\addlinespace[3pt]
\surveyDatasetDate{MedTrinity\allowbreak{}-\allowbreak{}25M}{2024.06}{\cite{r377}} &
\surveycircled{1} Integrate multi-source medical images and modalities, organ metadata, and use bounding boxes or masks when no annotations are available, employing domain models to locate the region of interest (ROI).\par \surveycircled{2} Generate full-image, local, and regional descriptions based on the ROI positions, areas, and the accompanying medical literature.\par \surveycircled{3} Train a specialized descriptor with approximately 200,000 seed samples to form image-\allowbreak{}RoI-\allowbreak{}text triplets. &
\surveycircled{1} Reuse data with only image or location annotations, without accompanying reports. \surveycircled{2} Provide spatial references and background knowledge for professional text generation to avoid generating modal names only. \surveycircled{3} Lower the cost of individual image expert writing and large model invocation. Descriptions are not equivalent to clinical measurements.\allowbreak{} \\\addlinespace[3pt]
\surveyDatasetDate{InternVL-\allowbreak{}SA-\allowbreak{}1B-\allowbreak{}Caption}{2024.09}{\cite{r370}}\label{sr:fill-25-31-0} &
\surveycircled{1} The de-\allowbreak{}identified images from SA-1B are directly reused, and the InternVL model is used to batch-\allowbreak{}generate missing text from the original database. &
\surveycircled{1} Convert existing segmented images into textual and visual materials without re-sampling the images. \\
\surveyRowCarry{fill-25-31-0}{fill-25-31-1}{InternVL-\allowbreak{}SA-\allowbreak{}1B-\allowbreak{}Caption} &
\surveycircled{2} Both Chinese and English prompts are constrained to single sentences, writing only visible content. &
\surveycircled{2} Control the output structure and imagination to avoid attributing hallucinations based on the prompt words. \\
\surveyRowCarry{fill-25-31-1}{fill-25-31-2}{InternVL-\allowbreak{}SA-\allowbreak{}1B-\allowbreak{}Caption} &
\surveycircled{3} English full-image subsets, Chinese single-image subsets, and multi-image descriptions in Chinese and English are organized separately. &
\surveycircled{3} Support single-image description and sequential image correspondence simultaneously. This does not mean that all images have bilingual pairings. \\\addlinespace[3pt]
\surveyDatasetDate{PixMo-Cap}{2024.11}{\cite{r378}}\label{sr:fill-25-32-0} &
\surveycircled{1} Include about 70 topics such as photos, screenshots, sketches, and charts, with annotators speaking rather than typing their descriptions. &
\surveycircled{1} Spoken descriptions remove the need to type while inspecting the image. \\
\surveyRowCarry{fill-25-32-0}{fill-25-32-1}{PixMo-Cap} &
\surveycircled{2} Guide observations with seven questions on positioning, text, lighting, and background. Adjust the requirement from three individuals each speaking for at least 60 seconds to one person speaking for at least 90 seconds. \surveycircled{3} Transcribe the audio and merge and edit the text with a pure text model, preventing visual models from completing the scene. &
\surveycircled{2} Prompts direct attention to position, text, lighting, and other details an annotator might overlook. \surveycircled{3} People observe the image. A text model edits their transcripts. The reported 712,000 images and 1.3 million descriptions count different units. \\\addlinespace[3pt]
\surveyDatasetDate{TextAtlas5M}{2025.02}{\cite{r379}}\label{sr:fill-25-33-0} &
\surveycircled{1} Generate text-only scenes, interleaved images and text, and images with text overlays. Record the characters, boxes and fonts. &
\surveycircled{1} Known positions and characters allow separate checks on what was written and where it appeared. \\
\surveyRowCarry{fill-25-33-0}{fill-25-33-1}{TextAtlas5M} &
\surveycircled{2} For real slides, papers, covers and scenes, correct OCR errors and multi-column reading order. Send disagreements for human review.\par \surveycircled{3} Represent the scene and the requested text together. Reserve a hierarchical test set for manual verification. &
\surveycircled{2} Real documents supply layouts that the generator need not invent. OCR correction and reading-order checks address missing or misplaced characters. \surveycircled{3} A single description specifies the scene to draw, the words to render and where they belong. \\\addlinespace[3pt]
\surveyDatasetDate{LAION-Beyond}{2025.06}{\cite{r387}}\label{sr:fill-25-34-0} &
\surveycircled{1} Check whether each concept name occurs in the LAION-400M caption vocabulary. Match seen and unseen names within the same parent category. &
\surveycircled{1} Try to distinguish the novelty and domain differences of concept names. \\
\surveyRowCarry{fill-25-34-0}{fill-25-34-1}{LAION-Beyond} &
\surveycircled{2} Collecting samples that can be visually identified. Samples in the group unseen by names are retained with both text and images, while those seen by names are used as image references. \surveycircled{3} Further screening concepts using the 2B and 5B word sets. &
\surveycircled{2} A benchmark for evaluating concept generalization across corpus scales.\par \surveycircled{3} The absence of a name in the vocabulary does not prove that the visual object has never appeared in an image. \\\addlinespace[3pt]
\surveyDatasetDate{FLUX-\allowbreak{}Reason-\allowbreak{}6M}{2025.07}{\cite{r381}}\label{sr:fill-25-35-0} &
\surveycircled{1} After rephrasing existing descriptions, the images are generated anew, with a focus on expanding imagined scenes and scenes containing text. &
\surveycircled{1} Increase coverage of rare complex combinations and precise rendering requirements in web data. \\
\surveyRowCarry{fill-25-35-0}{fill-25-35-1}{FLUX-\allowbreak{}Reason-\allowbreak{}6M} &
\surveycircled{2} Scoring is done on six dimensions: entities, styles, composition, text, imagination, and emotion. Text distortion is also checked. Descriptions and creative logic explanations specific to the generated images are provided. \surveycircled{3} Chinese characters to be included in the image are retained during translation. &
\surveycircled{2} Distinguish different description focus points and synthetic artifacts. The model's generation is the explanation, not the actual author's recorded thoughts.\par \surveycircled{3} Avoid translation changes to the on-screen text, which is a supervised target. \\\addlinespace[3pt]
\surveyDatasetDate{pixelvision-\allowbreak{}441k-\allowbreak{}recap}{2025.08}{\cite{r382}} &
\surveycircled{1} The community repository identifies a collection of about 441,000 images recaptioned with Qwen2.5-VL-3B. \surveycircled{2} The captions supplement sparse tags with natural-language descriptions. The public name identifies the captioning model but does not document the generation prompts or filtering rules. &
\surveycircled{1} A generated description can name the subject, composition, and visual style that a sparse tag list leaves implicit. \surveycircled{2} The available description does not establish the upstream image collections, prompts, or filtering steps. We therefore do not infer a dependency from the project name alone. \\\addlinespace[3pt]
\surveyDatasetDate{S1-MMAlign}{2025.12}{\cite{r383}} &
\surveycircled{1} Extract research figures, captions, and references from the TeX document environment and PDF layout separately. The latter associates figures with explanatory text through geometric proximity.\par \surveycircled{2} Supply original captions, paper title, abstract, and local references to the visual language model for rewrites.\par \surveycircled{3} Retain original captions, enhanced descriptions, and paper identifiers simultaneously.\allowbreak{} &
\surveycircled{1} Compatible with source codeless literature, reducing misalignments in multi-column layouts. \surveycircled{2} Enable short annotations like ``fusion experiment results'' to elucidate comparison objects and experimental contexts. \surveycircled{3} Distinguish trends observed on the images from the authors' explanations in the text and verify them against the sources. \\\addlinespace[3pt]
\surveyDatasetDate{relaion-\allowbreak{}art-\allowbreak{}recap}{2025.12}{\cite{r384}}\label{sr:fill-25-38-0} &
\surveycircled{1} The pipeline screens the relaion-art subset by resolution, watermark probability, and URL availability, then performs server-side checks. &
\surveycircled{1} Avoid the computational cost of reasoning for low-quality images and dead links. \\
\surveyRowCarry{fill-25-38-0}{fill-25-38-1}{relaion-\allowbreak{}art-\allowbreak{}recap} &
\surveycircled{2} Qwen3-VL-Flash generates Chinese art descriptions under an input pixel budget.\allowbreak{} \surveycircled{3} The records store the original webpage content, the Chinese recaption, and fields for aesthetics and watermarks. &
\surveycircled{2} At a lower cost, supplement media, subject, composition, and tone, which may also miss brush strokes for small input sizes. \surveycircled{3} Support comparison with the original and re-labeled versions. The release indexes 2,007,213 image-caption pairs rather than redistributing the images. \\\addlinespace[3pt]
\surveyDatasetDate{DanQing}{2026.01}{\cite{r385}} &
\surveycircled{1} Sample Chinese web snapshots from 2024-2025 based on downloadability, Chinese readability, simplification and simplification standardization, and text information entropy. \surveycircled{2} Jointly assess ambiguity and image information entropy, and cluster duplicates in the visual feature space.\par \surveycircled{3} Set upper and lower bounds for Chinese-CLIP scores rather than solely discarding low-scoring ones. &
\surveycircled{1} Reduce stale links and repeated text.\par \surveycircled{2} Excluding low-\allowbreak{}information images and near-\allowbreak{}duplicates\allowbreak{}.\allowbreak{} \surveycircled{3} The lower bound targets mismatched samples, while the upper bound targets samples where the text in the image is a direct copy of the text in the image. This range falls within the scoring criteria of this project and should not be compared with other CLIP thresholds. \\\addlinespace[3pt]
\surveyDatasetDate{Fine-T2I}{2026.01}{\cite{r386}}\label{sr:fill-25-40-0} &
\surveycircled{1} Fine-T2I combines tasks, themes, styles, and templates to synthesize prompts. A separate branch captions professional photographs and keeps descriptions at both lengths. &
\surveycircled{1} Consider both controllable composition and real-world distribution, avoiding lumping different length prompts without regard to their length. \\
\surveyRowCarry{fill-25-40-0}{fill-25-40-1}{Fine-T2I} &
\surveycircled{2} The pipeline applies separate aesthetic thresholds to synthetic images and photographs. A vision-language model checks counts, negation, spatial elements, characters, and structural artifacts. \surveycircled{3} Metadata record the task, style, and generator version. &
\surveycircled{2} Supplement the recognition of aesthetics issues such as ``beautiful scenes but incorrect objects, relationships, or text.''\par \surveycircled{3} Support stratified sampling by source and conditions. This does not equate to manual verification of each image. \\\addlinespace[3pt]
\surveyDatasetDate{CancerVerse}{2026.06}{\cite{r388}}\label{sr:fill-25-41-0} &
\surveycircled{1} CancerVerse anchors longitudinal 3D CT scans to the diagnosis date and links scans to reports, clinical data, and available pathology results. Negative controls support follow-up validation of the target cancer type.\par \surveycircled{2} Volumes are standardized for orientation and spacing, with scan protocols retained and each patient assigned to one split. &
\surveycircled{1} Extending single-view descriptions to depict disease progression over time and healthy controls. Healthy controls do not mean the complete absence of disease. \surveycircled{2} Preserving true acquisition differences to avoid cross-set issues for the same patient. \\
\surveyRowCarry{fill-25-41-0}{fill-25-41-1}{CancerVerse} &
\surveycircled{3} Physicians delineate voxels slice by slice, independently review the annotations, and adjudicate disagreements. The release reports modality availability. &
\surveycircled{3} Differentiating report-level descriptions, lesion locations, and diagnostic criteria. This longitudinal screening resource cannot be treated as independent annotations for all volumes and clinical fields. \\\addlinespace[3pt]
\surveyDatasetDate{RobotDesign1M}{2026.06}{\cite{r389}}\label{sr:fill-25-42-0} &
\surveycircled{1} Extract diagrams, CAD renderings, and captions from academic papers using expanded seed terms to search specialist journals. &
\surveycircled{1} Choose design figures rather than treating every plot or experimental photograph as a design image. \\
\surveyRowCarry{fill-25-42-0}{fill-25-42-1}{RobotDesign1M} &
\surveycircled{2} Train an integrated classifier with 32,000 annotated images. Remove a candidate duplicate only if the images are close visual matches and their descriptions are nearly identical. \surveycircled{3} Extract explicit citation references to figure numbers from the text and cross-\allowbreak{}reference them with the original document. &
\surveycircled{2} Requiring agreement in both image and text reduces the chance of merging visually similar but structurally distinct designs.\par \surveycircled{3} References in the source text supplement short captions. The roughly one million design image-text pairs and the derived question-answer pairs must be reported as separate outputs. \\\addlinespace[3pt]
\surveyDatasetDate{Pixel Art Atlas 1.4M}{2026.11}{\cite{r390}} &
\surveycircled{1} The generator combines 6,194 core themes with attribute phrases to produce uniform 16\ensuremath{\times}16 semi-transparent sprites using a pixel-art model. \surveycircled{2} Filtering removes abnormal samples while retaining themes, prompts, and the original project splits. \surveycircled{3} The release provides image records and global palette indices. &
\surveycircled{1} Under strict resolution and transparency channel constraints, balance style coverage, batch reading, and low storage costs.\par \surveycircled{2} The annotations reflect the generation intention rather than individual visual facts. The training and validation topics are not strictly isolated, and this cannot be used to claim topic generalization.\allowbreak{} \\
\surveyTableEndGuard
\end{longtable}\endgroup

\subsubsection{Spatial Grounding}\label{sec:4.1.3}

Spatial grounding associates a linguistic expression with visual evidence at a known location: a point, box, mask, 3D instance, or track. Several expressions may identify one instance, and a plural expression may identify several. A negative example may have no match. Two chairs in one image illustrate the difference between knowing the category and identifying the black swivel chair to the left of a white desk. Region-text pairs support local matching, and coordinates can become prediction targets. Points locate instances without specifying their contours, oriented boxes need not distinguish front from back, and pointer traces record gestures rather than contours.

\paragraph{Timeline, reused imagery, and re-annotation in spatial grounding data}\label{sec:4.1.3.1}

\begin{figure}[!htb]
\centering
\surveypicture{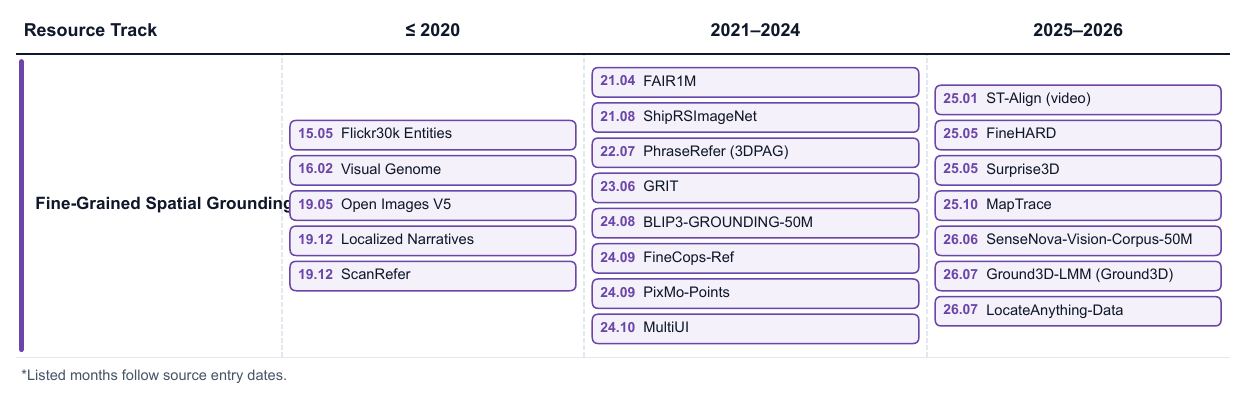}
\surveyfigcaption{Figure 57}{Temporal distribution of fine-grained spatial grounding data.}
\end{figure}

Dates are primarily based on the item titles of relevant literature, not uniformly interpreted as formal publication dates. HRSC2016 and ShipRSImageNet, listed under the same ``2016'' title, are separately noted as 2016 and 2021 in the text, so they are listed separately. Localized Narratives are dated December 2019 by item, with its paper published in ECCV 2020. GRIT is an accompanying corpus of Kosmos-2 and is charted by its original paper (arXiv:2306.14824, June 2023). MultiUI is dated October 2024 by item, with the conference year for the paper being 2025. Years alone do not imply a month. ReferIt3D and PhraseRefer are counted by series, while ST-Align refers only to spatiotemporal video alignment data, not the image-genome pair dataset with the same name.

Figure 57 lists spatial grounding resources by year since 2015. In 2015-2020 image-text referring dominates: Flickr30k Entities \cite{r391} (2015), Visual Genome (2016), Open Images V5 \cite{r394}, Localized Narratives \cite{r395} and ScanRefer \cite{r396} (2019), and ReferIt3D \cite{r397} (2020). After 2021 remote-sensing, 3D and multimodal grounding appear in parallel, such as FAIR1M \cite{r600} and ShipRSImageNet \cite{r398} (2021), PhraseRefer \cite{r601} (2022) and GRIT \cite{r399} (2023). The figure lists further resources in each of the next three years: BLIP3-GROUNDING-50M \cite{r400}, FineCops-Ref \cite{r401}, PixMo-Points \cite{r402} and MultiUI \cite{r403} appear in 2024. The 2025 entries are ST-Align \cite{r404}, FineHARD \cite{r405}, Surprise3D \cite{r406} and MapTrace \cite{r407}. The following year adds SenseNova-Vision-Corpus-50M \cite{r602}, Ground3D-LMM \cite{r408} and LocateAnything-Data \cite{r409}. The year links show order only, not descent.

The arrows identify the images, scenes or annotations supplied by an upstream project. A shared publication date or research question is not evidence of reuse.

\begin{figure}[htb]
\centering
\surveypicture{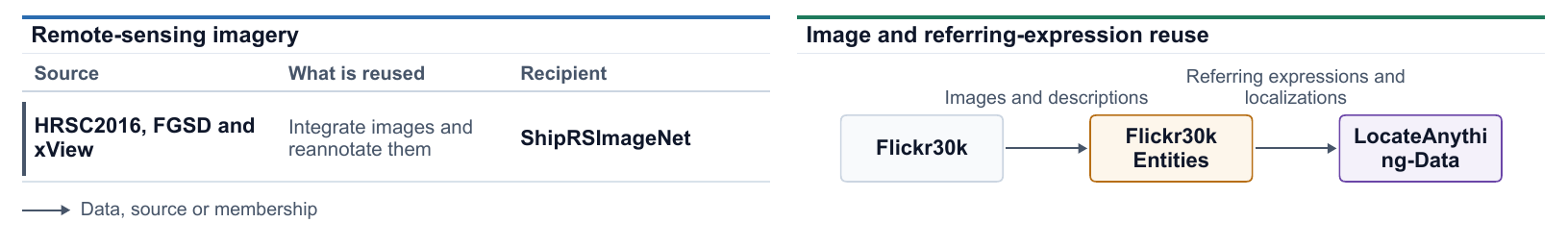}
\surveypanelcaption{Figure 58 (a)}{Remote-sensing imagery and referring-expression annotations.}
\end{figure}

\FloatBarrier

Figure 58(b) separates the original scans from the annotations attached to each 3D instance.

\begin{figure}[htb]
\centering
\surveypicture{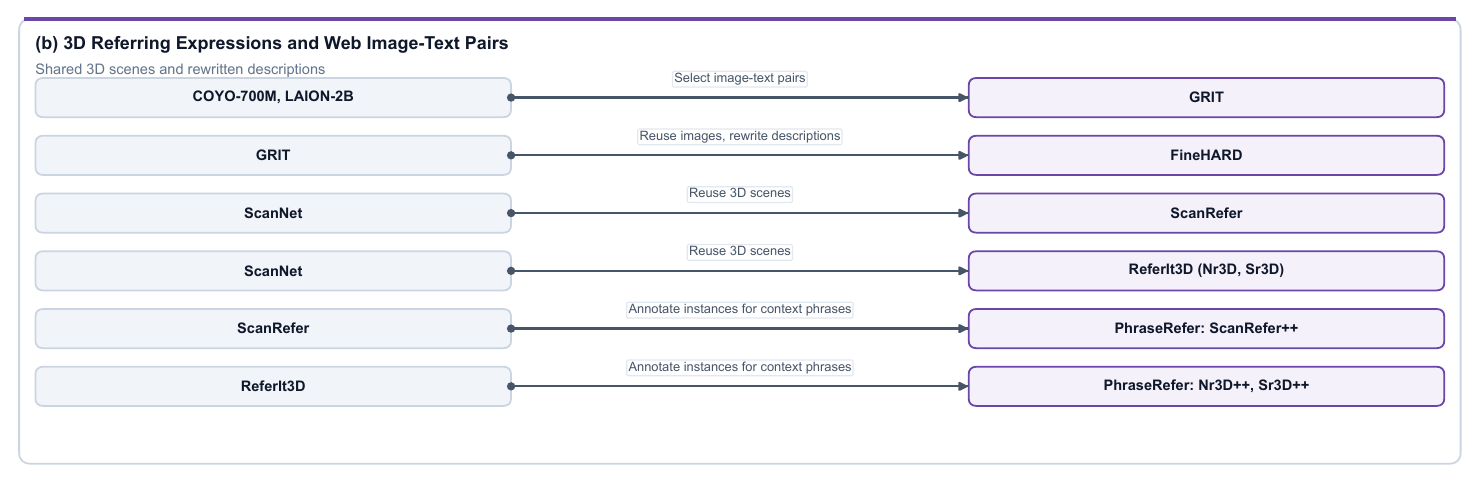}
\surveypanelcaption{Figure 58 (b)}{3D referring expressions and web image-text pairs.}
\end{figure}

\begin{quote}
\textbf{\textbullet{} Reusing original referential annotations and enhancing annotation granularity.} ScanRefer \cite{r396} and ReferIt3D \cite{r397} both use ScanNet as their scene foundation, with no direct inheritance relationship supported by literature. PhraseRefer \cite{r601} explicitly reuses the sentences and instances from both: ScanRefer corresponds to ScanRefer++, while Nr3D and Sr3D correspond to Nr3D++ and Sr3D++ respectively. PhraseRefer adds phrase-to-instance mappings, not new scans.
\end{quote}

\FloatBarrier

Open Images V5 retains categories, boxes and relations from V4. The link in Figure 58(c) denotes annotation inheritance rather than a new collection of the underlying photographs.

\begin{figure}[htb]
\centering
\surveypicture{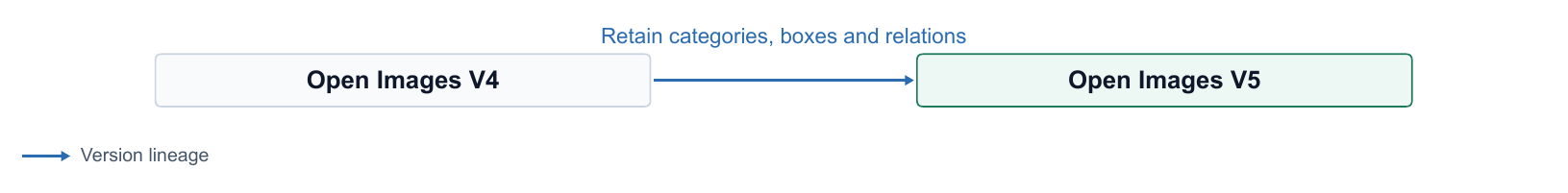}
\surveypanelcaption{Figure 58 (c)}{Annotation inheritance from Open Images V4 to V5.}
\end{figure}

\begin{quote}
\textbf{\textbullet{} Reuse materials but regenerate supervision.} ShipRSImageNet \cite{r398} incorporates images from sources like HRSC2016 \cite{r393}, re-aligning categories and bounding boxes. FineHARD \cite{r405} selects images from GRIT \cite{r399}, re-generating long descriptions and region boxes. Therefore, when comparing the results of the two, it cannot be assumed that the images are independent, nor can the later-generated annotations be considered direct inheritances. Similarly, Localized Narratives \cite{r395} re-collects audio and trajectories on images from Flickr30k \cite{r391}, COCO, ADE20K, and Open Images, not extending the entity boxes of Flickr30k Entities \cite{r391} or the masks of Open Images V5 \cite{r394} (Figure 58).

\textbf{\textbullet{} Reuse existing structures or versions.} Open Images V5 \cite{r394} added instance masks to the category, bounding box, and relationship annotations of V4. LocateAnything-Data \cite{r409} explicitly included referential data from Flickr30k Entities \cite{r391}. Other examples with clear origins include FineCops-Ref \cite{r401}'s use of GQA \cite{r328} scene graphs, BLIP3-GROUNDING-50M \cite{r400}'s filtering of DataComp-1B \cite{r371} images, and ST-Align \cite{r404}'s reconstruction of VidSTG spatiotemporal trajectories. Mentioning Open Images without specifying the version does not count as dependency on V5.

\end{quote}

\paragraph{Grounding units, reference frames, and annotation outputs}\label{sec:4.1.3.2}

\textbf{Select samples and define annotation units.} First, filter materials that can carry the target task, then clarify ``what to locate'' and ``in what reference frame.'' Instance-level grounding requires similar distractors of the same class in the scene. If the task involves ``left'' or ``closer,'' specify the observation perspective or distance from the reference object. The output format is also determined here: counting points for each matching instance, segmenting by pixels or point sets, and specifying object and time intervals for video localization. These conditions must be agreed upon to determine whether an annotation is correct, missing, or not applicable (Figure 59).

\begin{figure}[htb]
\centering
\surveypicture{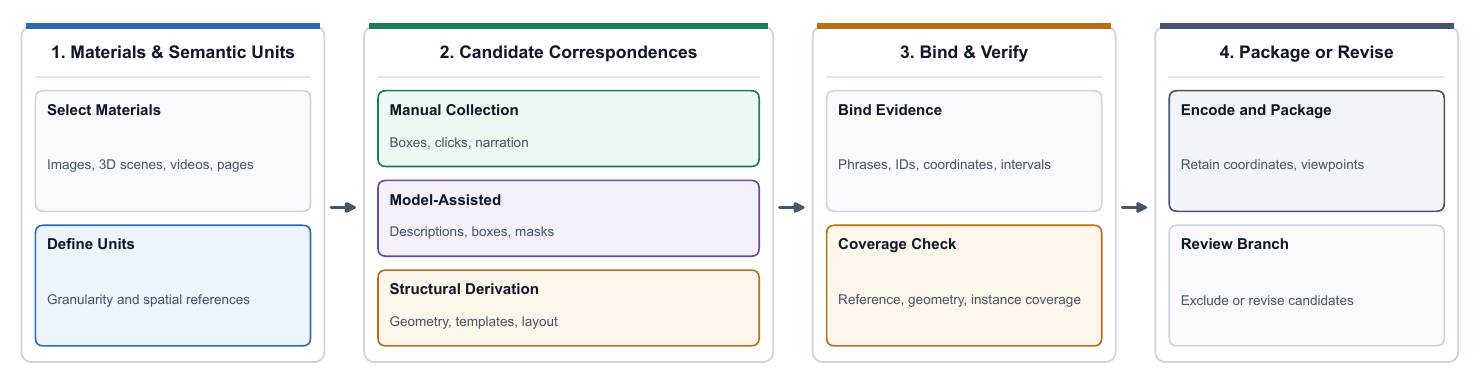}
\surveyfigcaption{Figure 59}{General pipeline from visual assets to spatially grounded supervision.}
\end{figure}

\textbf{Constructing candidates and establishing correspondences.} Language-driven approaches first extract phrases and then find visual regions, as in Flickr30k Entities \cite{r391} and GRIT \cite{r399}. Instance-driven approaches first determine 3D objects, detection boxes, or web elements, and then generate or write descriptions that can identify these objects, as in ScanRefer \cite{r396} and MultiUI \cite{r403}. For Youtu-VL pretraining, Wei et al.~\cite{r622} derived grounding queries from object detection and scene graph annotations, then reused grounding and detection data to construct counting examples. The images need not change: a localization query asks where a matching instance is, whereas a counting query requires all matching instances. Localized Narratives \cite{r395} adopt a third order: simultaneously collecting voice and pointer trajectories, and then connecting text to space with the start and end times of words. Human annotations, model predictions, and page structure can all supply candidate regions, but they provide different evidence. Rendering gives the bounds of an actual page element. A detector predicts a box that still needs verification.

\textbf{Verify semantics, geometry, and coverage before packaging.} Semantic verification addresses whether ``the description truly points to these objects,'' which can be done by independent annotators through blind selection or by testing with similar distractors. Geometric verification checks whether the bounding boxes, masks, or paths align with the target. Coverage verification checks whether plural expressions have missed any instances. Uniqueness is not a universal standard: ``that chair'' should exclude other candidates, while ``all cups'' should retain the complete set. ``none'' must be distinguished from invisibility, unselectability, or uncertainty. Finally, encode the text spans, instance identifiers, coordinates, and necessary time or perspective information into reusable samples. When shared rooms or reused images are involved, data sources and splits must be distinguished to avoid treating another perspective of the same scene as independent evaluation evidence.

\paragraph{Differentiated construction of fine-grained spatial grounding data}\label{sec:4.1.3.3}

\begingroup\surveyTableType
\setlength{\SurveyColSpace}{\dimexpr\linewidth-4\tabcolsep\relax}
\renewcommand{\arraystretch}{1.13}
\begin{longtable}{@{}>{\RaggedRight\arraybackslash}p{0.2\SurveyColSpace}>{\RaggedRight\arraybackslash}p{0.45\SurveyColSpace}>{\RaggedRight\arraybackslash}p{0.35\SurveyColSpace}@{}}
\surveyTableTitle{Table 26}{Differentiated construction of spatial grounding data}\\[3pt]
\toprule
\rowcolor{surveytablehead}
\textbf{Dataset / date} &
\textbf{Dataset-\allowbreak{}specific design} &
\textbf{Problems addressed} \\
\midrule\endfirsthead
\surveyTableContinuation{Table 26}{Differentiated construction of spatial grounding data}\\[2pt]
\toprule
\rowcolor{surveytablehead}
\textbf{Dataset / date} &
\textbf{Dataset-\allowbreak{}specific design} &
\textbf{Problems addressed} \\
\midrule\endhead
\midrule\endfoot
\bottomrule\endlastfoot
\surveyDatasetDate{Flickr30k Entities}{2015.05}{\cite{r391}}\label{sr:fill-26-1-0} &
\surveycircled{1} For each image, five phrases are extracted to denote nouns. Greedy Plus incrementally constructs co-reference chains across sentences. &
\surveycircled{1} Different expressions can share the same instance without needing to annotate each mention redundantly. \\
\surveyRowCarry{fill-26-1-0}{fill-26-1-1}{Flickr30k Entities} &
\surveycircled{2} First, determine if an instance is frameable, then differentiate its type. \surveycircled{3} Draw instance boxes, obtain an independent review and check coverage. Coreference IDs link phrases to their boxes. &
\surveycircled{2} Scene words, invisible targets, and plural expressions are no longer forced into a single bounding box.\par \surveycircled{3} Verify box accuracy separately from whether the annotations cover all instances. \\\addlinespace[3pt]
\surveyDatasetDate{Visual Genome}{2016.02}{\cite{r392}} &
\surveycircled{1} Starting from diverse regions, have annotators describe objects while drawing bounding boxes and limit repeated regions. \surveycircled{2} Perform syntactic parsing on the descriptions and verify objects, attributes, and relationships by human review. Standardize the meaning of words using WordNet and image disambiguation.\allowbreak{}\par \surveycircled{3} Merge cross-region objects based on overlapping bounding boxes and normalized tags to incorporate local relationships into the global scene graph. Also collect region questionnaires.\allowbreak{} &
\surveycircled{1} To avoid descriptions focusing only on the most prominent subject.\par \surveycircled{2} Freely expressed synonymous and polysemous expressions in natural language can be transformed into comparable concepts and relationships.\allowbreak{} \surveycircled{3} The same entity does not appear as different nodes across various regions. Relationships and questions can be traced back to local evidence. \\\addlinespace[3pt]
\surveyDatasetDate{HRSC2016}{2016}{\cite{r393}}\label{sr:fill-26-3-0} &
\surveycircled{1} Organizing the tree-like tags by hull type, functional category, and subcategory. &
\surveycircled{1} Support coarse and fine-scale object recognition for the same instance. \\
\surveyRowCarry{fill-26-3-0}{fill-26-3-1}{HRSC2016} &
\surveycircled{2} Concurrently annotating horizontal and rotated bounding boxes for the same instance. \surveycircled{3} Mark the head position separately for ships with a V-shaped bow. The point disambiguates direction along the long axis of the box. &
\surveycircled{2} For elongated and slanted objects, horizontal bounding boxes include too much background, whereas rotated bounding boxes better fit the contours. \surveycircled{3} The long axis cannot distinguish between opposite orientations. Additional point annotations eliminate head-tail ambiguity. \\\addlinespace[3pt]
\surveyDatasetDate{Open Images V5}{2019.05}{\cite{r394}}\label{sr:fill-26-4-0} &
\surveycircled{1} The existing tags, boxes, and visual relationships are inherited, with approximately 280,000 additional instance masks added to about 350 categories. &
\surveycircled{1} A bounding box includes background pixels and therefore does not trace the outline of the object. \\
\surveyRowCarry{fill-26-4-0}{fill-26-4-1}{Open Images V5} &
\surveycircled{2} Training parts use existing boxes to initialize segmentation, and annotators iteratively correct the foreground or background by clicking. Validation and test parts use manually annotated segments.\par \surveycircled{3} Uniform rules are established for the boundaries of object parts and accessories. &
\surveycircled{2} Pixel-\allowbreak{}by-\allowbreak{}pixel edge detection is expensive for large-scale datasets, while precise boundaries are needed for evaluation references. \surveycircled{3} Even if the contours are clear, different annotators may disagree on what parts belong to the object. \\\addlinespace[3pt]
\surveyDatasetDate{Localized Narratives}{2019.12}{\cite{r395}}\label{sr:fill-26-5-0} &
\surveycircled{1} Concurrently record oral descriptions and timestamped mouse trails on existing image databases. &
\surveycircled{1} No need to draw a box for each word in long descriptions to record the order of narration and pointing positions. \\
\surveyRowCarry{fill-26-5-0}{fill-26-5-1}{Localized Narratives} &
\surveycircled{2} After manual verification, align the transcriptions with the original audio and map each word's time window to trajectory segments. &
\surveycircled{2} After changes, the original timestamp may become invalid, but re-aligning can restore the correspondence between the words and their pointer traces.\allowbreak{} \\
\surveyRowCarry{fill-26-5-1}{fill-26-5-2}{Localized Narratives} &
\surveycircled{3} Screen for speech validity, trajectory activity, and synchronization, and replay a sample check. &
\surveycircled{3} Samples are removed where descriptions exist but are not pointing. Trajectories still point to clues, rather than pixel-level object contours. \\\addlinespace[3pt]
\surveyDatasetDate{ScanRefer}{2019.12}{\cite{r396}}\label{sr:fill-26-6-0} &
\surveycircled{1} The ScanNet instance segmentation is reused to compute aligned 3D bounding boxes, which are displayed alongside corresponding RGB frames in a rotatable 3D scene. &
\surveycircled{1} The 3D instance identity can be reused to recognize unclear textures in 2D frames. \\
\surveyRowCarry{fill-26-6-0}{fill-26-6-1}{ScanRefer} &
\surveycircled{2} The annotators write descriptions based on appearance, room location, and reference objects. Independent reviewers select targets without highlighting and exclude ambiguous samples or rewrite them. &
\surveycircled{2} A sentence being grammatically correct does not guarantee its precise localization. This allows for validation. \\
\surveyRowCarry{fill-26-6-1}{fill-26-6-2}{ScanRefer} &
\surveycircled{3} Scenes are isolated and categorized into Unique scenes, which do not contain class interference, and Multiple scenes, which do. &
\surveycircled{3} Separating category recognition from instance disambiguation capabilities reduces leakage from similar room layouts. \\\addlinespace[3pt]
\surveyDatasetDate{ReferIt3D (Nr3D and Sr3D)}{2020}{\cite{r397}}\label{sr:fill-26-7-0} &
\surveycircled{1} The target is required to have similar objects in the scene, and the category is restricted to appear rarely in certain scenes. \surveycircled{2} Sr3D derives geometric relationships from 3D boxes and synthesizes descriptions using a template specifying the target, its relation, and an anchor to filter ambiguous matches. &
\surveycircled{1} Suppression of shortcut to directly locate objects by class.\par \surveycircled{2} Generation of controlled statements based on calculable geometric conditions to avoid ambiguous references. \\
\surveyRowCarry{fill-26-7-0}{fill-26-7-1}{ReferIt3D} &
\surveycircled{3} Nr3D employs a double-agent referencing game: one agent describes the target known to them, and the other agent selects an instance based on this description and receives feedback. &
\surveycircled{3} Verification of natural language by actual listener choices to supplement attributes, perspectives, and statements that templates cannot cover. \\\addlinespace[3pt]
\surveyDatasetDate{FAIR1M}{2021.04}{\cite{r600}}\label{sr:fill-26-8-0} &
\surveycircled{1} Geometric correction, pansharpening, and color enhancement are performed on images from multiple sources and phases. &
\surveycircled{1} Adjusting imaging conditions and spatial registration discrepancies.\allowbreak{} \\
\surveyRowCarry{fill-26-8-0}{fill-26-8-1}{FAIR1M} &
\surveycircled{2} Five major categories are divided into 37 fine-grained subcategories with appropriate catch-all tags. &
\surveycircled{2} Balancing fine-grained categories and objects that cannot be reliably classified. \\
\surveyRowCarry{fill-26-8-1}{fill-26-8-2}{FAIR1M} &
\surveycircled{3} Rotated bounding boxes use clockwise quadrilateral vertices and a fixed starting point, and difficult instances are marked with a specified annotation size. &
\surveycircled{3} Reducing differences in the order of coordinates for arbitrary directions, avoiding labeling unreliable small targets as reliable. \\
\surveyRowCarry{fill-26-8-2}{fill-26-8-3}{FAIR1M} &
\surveycircled{4} Double annotator cross-\allowbreak{}annotation, supervisor verification, and expert final review are implemented. &
\surveycircled{4} Identifying omissions, class confusion, and inconsistent directions at the scale of a million labeled instances. \\\addlinespace[3pt]
\surveyDatasetDate{ShipRSImageNet}{2021.08}{\cite{r398}}\label{sr:fill-26-9-0} &
\surveycircled{1} Integration of HRSC2016, FGSD, and xView among other image and supplementary sources, with large images sliced into overlapping sections. &
\surveycircled{1} Expanding sensor coverage and scene types to mitigate edge truncation issues. \\
\surveyRowCarry{fill-26-9-0}{fill-26-9-1}{ShipRSImageNet} &
\surveycircled{2} Use a four-level taxonomy with 50 object categories: 49 ship types and a separate dock class.\par \surveycircled{3} Avoiding direct concatenation of old labels and instead uniformly re-label horizontal and rotated bounding boxes, re-verifying misclassified instances, and supplementing small targets. &
\surveycircled{2} Names or synonyms of the same category are unified under a common hierarchical structure. \surveycircled{3} Differences in old labels are avoided, and small instances are not inadvertently merged into the dataset. \\\addlinespace[3pt]
\surveyDatasetDate{PhraseRefer (3DPAG)}{2022.07}{\cite{r601}}\label{sr:fill-26-10-0} &
\surveycircled{1} The entire sentence is expanded into multiple object phrases within the sentence. &
\surveycircled{1} The model can verify whether the table is correctly identified as the reference in ``chair beside the table.'' \\
\surveyRowCarry{fill-26-10-0}{fill-26-10-1}{PhraseRefer} &
\surveycircled{2} Sr3D++ parses the target with the anchor. &
\surveycircled{2} Avoid redundant work on sentences with known structures, preserving necessary human explanations for free-form text. \\
\surveyRowCarry{fill-26-10-1}{fill-26-10-2}{PhraseRefer} &
\surveycircled{3} Nr3D++ and ScanRefer++ automatically match. \par \surveycircled{4} Multi-view auxiliary recognition combines uncertain markers, dual-person labeling, and verification.\allowbreak{} &
\surveycircled{3} Mitigate mismatches caused by occlusion, grid defects, and long sentences, ensuring uncertain annotations are not treated as certain facts. \\\addlinespace[3pt]
\surveyDatasetDate{GRIT}{2023.06}{\cite{r399}} &
\surveycircled{1} Filter image pairs, extract visual noun phrases, generate candidate boxes using an open vocabulary detector, and screen them based on confidence and non-maximum suppression. \surveycircled{2} Extend noun phrases along the dependency tree to inherit the bounding box of the core entity with modifiers.\par \surveycircled{3} Encode phrases with discrete location word tokens to link them to one or more boxes. &
\surveycircled{1} Whole-image weak supervision can be converted to local supervision without manually drawing bounding boxes for each image. \surveycircled{2} Avoiding the loss of attributes and context by only retaining subject nouns. \surveycircled{3} Learning text and location within the same sequence allows detection detectors to still enter pseudo-\allowbreak{}labels.\allowbreak{} \\\addlinespace[3pt]
\surveyDatasetDate{BLIP3-\allowbreak{}GROUNDING-\allowbreak{}50M}{2024.08}{\cite{r400}}\label{sr:fill-26-12-0} &
\surveycircled{1} DataComp-1B Screen, CogVLM Generation of Descriptions. RAM Provides Candidate Categories, Grounding DINO Predicts Boxes. &
\surveycircled{1} Short web page alt-texts can be mitigated with fuller entity descriptions. \\
\surveyRowCarry{fill-26-12-0}{fill-26-12-1}{BLIP3-\allowbreak{}GROUNDING-\allowbreak{}50M} &
\surveycircled{2} Matched Targets are Inlined, Unmatched Ones are Supplemented with Structured Summaries. &
\surveycircled{2} The description generation and detection lexicons need not match exactly. \\
\surveyRowCarry{fill-26-12-1}{fill-26-12-2}{BLIP3-\allowbreak{}GROUNDING-\allowbreak{}50M} &
\surveycircled{3} Retain Metadata for Coarse Cardinal Directions, Natural Language Coordinates, and Structured Boxes at the Same Grounding Locations. &
\surveycircled{3} Rough directions and precise coordinates can be learned separately, and metadata retention facilitates re-screening. Several expressions for one object do not supply independent geometric measurements. \\\addlinespace[3pt]
\surveyDatasetDate{FineCops-Ref}{2024.09}{\cite{r401}}\label{sr:fill-26-13-0} &
\surveycircled{1} Extract unique attribute or relational paths for targets on the GQA scene graph, dividing them into three levels of difficulty: no additional clues, a single clue and several clues. &
\surveycircled{1} Avoiding the use of sentence length to represent actual visual reasoning difficulty. \\
\surveyRowCarry{fill-26-13-0}{fill-26-13-1}{FineCops-Ref} &
\surveycircled{2} Rewrite the paths after insertion into the template and manually verify difficult positive examples.\par \surveycircled{3} Replace or swap objects, attributes, and relations to construct difficult negative texts. For test samples, also use flipping or local re-drawing to construct negative images and perform bias reduction, artifact elimination, and similarity screening. &
\surveycircled{2} Mitigating the non-\allowbreak{}uniqueness of references due to template singularity and omission of the original scene graph. \surveycircled{3} Concentrating errors on a few key details to verify whether the model truly matches the image, rather than identifying negatives based on syntax or generated traces. Negative images are used solely for testing. \\\addlinespace[3pt]
\surveyDatasetDate{PixMo-Points}{2024.09}{\cite{r402}}\label{sr:fill-26-14-0} &
\surveycircled{1} Distinguishing between general pointing and dense counting sampling, requiring clicks for each instance and explicitly collecting not-present instances. &
\surveycircled{1} Using lighter operations than instance bounding boxes to obtain a complete set of points, while distinguishing true absence from a missed annotation. \\
\surveyRowCarry{fill-26-14-0}{fill-26-14-1}{PixMo-Points} &
\surveycircled{2} Corresponding the point sequence for each instance to the total count. \surveycircled{3} In the subset of annotated instances with points, points are manually annotated and labeled, and the pure text model combines dense descriptions and OCR to organize answers, followed by manual verification of coordinate references. &
\surveycircled{2} Whether the total number is composed of correct objects can be verified.\par \surveycircled{3} Evidence in the answer can be traced back to manually specified locations, rather than relying solely on generated text. \\\addlinespace[3pt]
\surveyDatasetDate{MultiUI}{2024.10}{\cite{r403}}\label{sr:fill-26-15-0} &
\surveycircled{1} For desktop and mobile rendering of web pages, screenshots are corresponded with DOM and accessibility trees with normalized bounding boxes, and URLs overlapping with the evaluation baseline are excluded. &
\surveycircled{1} Web page content being the same does not mean that their positions are the same in different windows. The rendered geometry is the reference for screenshots. \\
\surveyRowCarry{fill-26-15-0}{fill-26-15-1}{MultiUI} &
\surveycircled{2} Samples can be constructed from element text and bounding boxes, or operations commands can be generated by reverse-\allowbreak{}engineering interactive elements.\par \surveycircled{3} Structured page content is utilized to filter out invalid screenshots, and common tasks are rewritten using templates for commands. &
\surveycircled{2} Ensure that the intention of actions like ``next page'' corresponds to specific controls, rather than limiting the recognition to screen text. \surveycircled{3} Reduce the likelihood of error pages and fixed phrases becoming the basis for model judgments. \\\addlinespace[3pt]
\surveyDatasetDate{ST-Align (video)}{2025.01}{\cite{r404}}\label{sr:fill-26-16-0} &
\surveycircled{1} ST-Align distinguishes global content, a single temporal or spatial dimension, and joint spatiotemporal supervision.\allowbreak{} \surveycircled{2} The pipeline reconstructs VidSTG event descriptions by binding start and end times to object boxes across frames. &
\surveycircled{1} Static image boxes and video segments can provide different forms of supervision without conflating them with complete trajectories.\allowbreak{} \surveycircled{2} Avoid conflating the location of an event with when it occurs. \\
\surveyRowCarry{fill-26-16-0}{fill-26-16-1}{ST-Align} &
\surveycircled{3} Time, width, and height are discretized separately to support spatiotemporal localization, event localization and description, and spatial localization at a given time. &
\surveycircled{3} Unify the output duration with image size while distinguishing temporal misjudgment from spatial tracking error. \\\addlinespace[3pt]
\surveyDatasetDate{FineHARD}{2025.05}{\cite{r405}} &
\surveycircled{1} Sample 12 million GRIT images, retain the short captions and use CogVLM2 to rewrite the long ones.\par \surveycircled{2} Extract phrases containing attributes from the long descriptions, use YOLO-World to locate, deduplicate, and filter, forming approximately 40 million bounding boxes with descriptions.\allowbreak{} \surveycircled{3} Fix the subject nouns, only replace colors, materials, or states as modifying attributes, screen about 10 million hard negative pairs, and sample for quality inspection. &
\surveycircled{1} FineHARD retains global concepts alongside details missing from the original description. \surveycircled{2} Each detail is tied to a specific region rather than only to a whole-image caption. \surveycircled{3} Positive and negative examples share the subject category, so the model must inspect the local region containing the replaced attribute. \\\addlinespace[3pt]
\surveyDatasetDate{Surprise3D}{2025.05}{\cite{r406}}\label{sr:fill-26-18-0} &
\surveycircled{1} In ScanNet++ v2 scenes, the target category names are hidden, the viewpoint is locked, and camera parameters are recorded. A mask is annotated for the 3D point clouds, to include every instance satisfying the criteria. &
\surveycircled{1} Simultaneously constrain class shortcuts and ambiguous ``left-right'' references to prevent collapsing the correct multi-object answer into a single box. \\
\surveyRowCarry{fill-26-18-0}{fill-26-18-1}{Surprise3D} &
\surveycircled{2} Spatial relationships and viewpoint transformations are manually specified. Function or intention queries are proposed by the model and revised by humans. &
\surveycircled{2} Separate the actual geometric judgments from language that can be generated based on common sense. \\
\surveyRowCarry{fill-26-18-1}{fill-26-18-2}{Surprise3D} &
\surveycircled{3} Rare categories are supplemented with samples, and data splits are isolated by scene. &
\surveycircled{3} Mitigate issues arising from common furniture dominating queries and identical rooms across different partitions. \\\addlinespace[3pt]
\surveyDatasetDate{MapTrace}{2025.10}{\cite{r407}} &
\surveycircled{1} MapTrace synthesizes guide maps and reviews candidate passage masks extracted by dominant color.\par \surveycircled{2} Passage-pixel density supplies weights and penalizes off-road routes when computing the weighted shortest path between two points. \surveycircled{3} The pipeline simplifies the path to a polyline, checks boundaries and obstacles, and exports a normalized coordinate sequence. &
\surveycircled{1} Reducing the cost of collecting real walkthrough images and manually annotating points. \surveycircled{2} A shorter geometric path does not necessarily follow an effective channel. Density constraints give the annotations a meaning of passage.\par \surveycircled{3} Balancing coordinate length and turning points, and identifying invalid paths propagated by mask errors. \\\addlinespace[3pt]
\surveyDatasetDate{SenseNova-\allowbreak{}Vision-\allowbreak{}Corpus-\allowbreak{}50M}{2026.06}{\cite{r602}}\label{sr:fill-26-20-0} &
\surveycircled{1} Encode detection, point localization, OCR, segmentation and multi-view geometry annotations as decodable responses containing text, images or both. &
\surveycircled{1} Heterogeneous annotations can preserve different geometric meanings under the same output protocol. \\
\surveyRowCarry{fill-26-20-0}{fill-26-20-1}{SenseNova-\allowbreak{}Vision-\allowbreak{}Corpus-\allowbreak{}50M} &
\surveycircled{2} Supplement missing supervision by tasks, such as bounding point selection, generating referential phrases for boxes, and completing sparse scenes with depth.\par \surveycircled{3} Explicitly bind multi-\allowbreak{}instance segmentation with phrases, color legends, and masks. Unify multi-view geometry to the first frame, and filter out invalid depths and abnormal sequences, keeping the original evaluation splits separate. &
\surveycircled{2} Use images with a single annotation, but the fill values should still differ from the true values. \surveycircled{3} The former reduces mismatch between textual and instance masks, while the latter reduces confusion due to mixed use of different reference frames and leakage of evaluation data. \\\addlinespace[3pt]
\surveyDatasetDate{Ground3D-LMM (Ground3D)}{2026.07}{\cite{r408}}\label{sr:fill-26-21-0} &
\surveycircled{1} Gradually positioning objects and parts of scenes from multiple viewpoints of ScanNet and ScanNet++ through multi-view frames, generating two-\allowbreak{}dimensional masks. Existing instances use three-\allowbreak{}dimensional tags for correction, and new parts contract uncertain edges. &
\surveycircled{1} Expand the vocabulary from holistic objects to components while controlling the propagation of two-\allowbreak{}dimensional edge errors into three dimensions. \\
\surveyRowCarry{fill-26-21-0}{fill-26-21-1}{Ground3D-LMM} &
\surveycircled{2} By depth and camera parameters, outliers are removed, and dimensions, distances, and relative relationships are computed from the current viewpoint's visible geometry. \surveycircled{3} Physical quantities and masks are embedded into single objects, dual objects, and multi-object question answering, and are manually verified against the test sets for rules, models, and tests. &
\surveycircled{2} Numerical answers are verifiable with point clouds and physical units, not estimated by language models. Their meaning is limited to the visible parts rather than the true dimensions of the entire object.\par \surveycircled{3} Distinguish between selecting the wrong target, referencing the wrong mask, and reporting incorrect measurements.\allowbreak{} \\\addlinespace[3pt]
\surveyDatasetDate{LocateAnything-\allowbreak{}Data}{2026.07}{\cite{r409}} &
Six sources of appearance, location, and function modifications are detected, interfaced, and annotated through OCR and layout analysis. For true bounding box verification, predicted points are used to generate boxes. Negative samples are set for existing targets, and they are encoded based on their positions. &
\surveycircled{1} Short category or control element names may not adequately express the actual search conditions of an object.\par \surveycircled{2} Different validation criteria should be used for data with true values and data without true values, neither of which should be treated as manually annotated.\par \surveycircled{3} Distinguish between ``no target'' and ``missed output,'' and reduce sequence differences arising from different arrangements of the same bounding boxes. \\
\surveyTableEndGuard
\end{longtable}\endgroup

\subsubsection{Rich Text and Document Structure}\label{sec:4.1.4}

Rich-text supervision links visible text to document structure. Reading the value 12.5 is insufficient if its row, column, or unit is unknown. A two-column page may likewise contain perfectly recognized words in the wrong reading order. Transcription supervises characters and words. Coordinates, cell spans, and caption anchors supervise layout. Questions grounded in a source table, image region, or passage test whether those relationships support an answer. A whole-page caption cannot substitute for all three targets.

\paragraph{Chronology and version relations of rich-text and document-structure data}\label{sec:4.1.4.1}

The timeline uses entry months where available. A month identifies an entry rather than establishing the exact date of release. Years and months are uniformly adopted from the entry titles in the relevant literature, rather than mixing the years from preprints, conference versions, or subsequent versions. IAM-line's 2024.01 is the date of the line item as listed in the document, where IAM's original database paper was published in 2002. 2024.09 marks the time of the Vary / GOT-OCR2.0 merged entry, which does not indicate simultaneous release of both works. The olmOCR-mix entry for 2025.10 corresponds to the updated version, with the original manuscript introducing the \texttt{0225} initial release. 2026.01 for TABLET-Large is the full version of TABLET, not a new independently collected corpus. PlotQA's entry time is 2019.09, with the conference version being WACV 2020. FinTabNet is listed as 2020.05 in the title, with the document body noting 2021, without asserting the month of its first public release.

\begin{figure}[htb]
\centering
\surveypicture{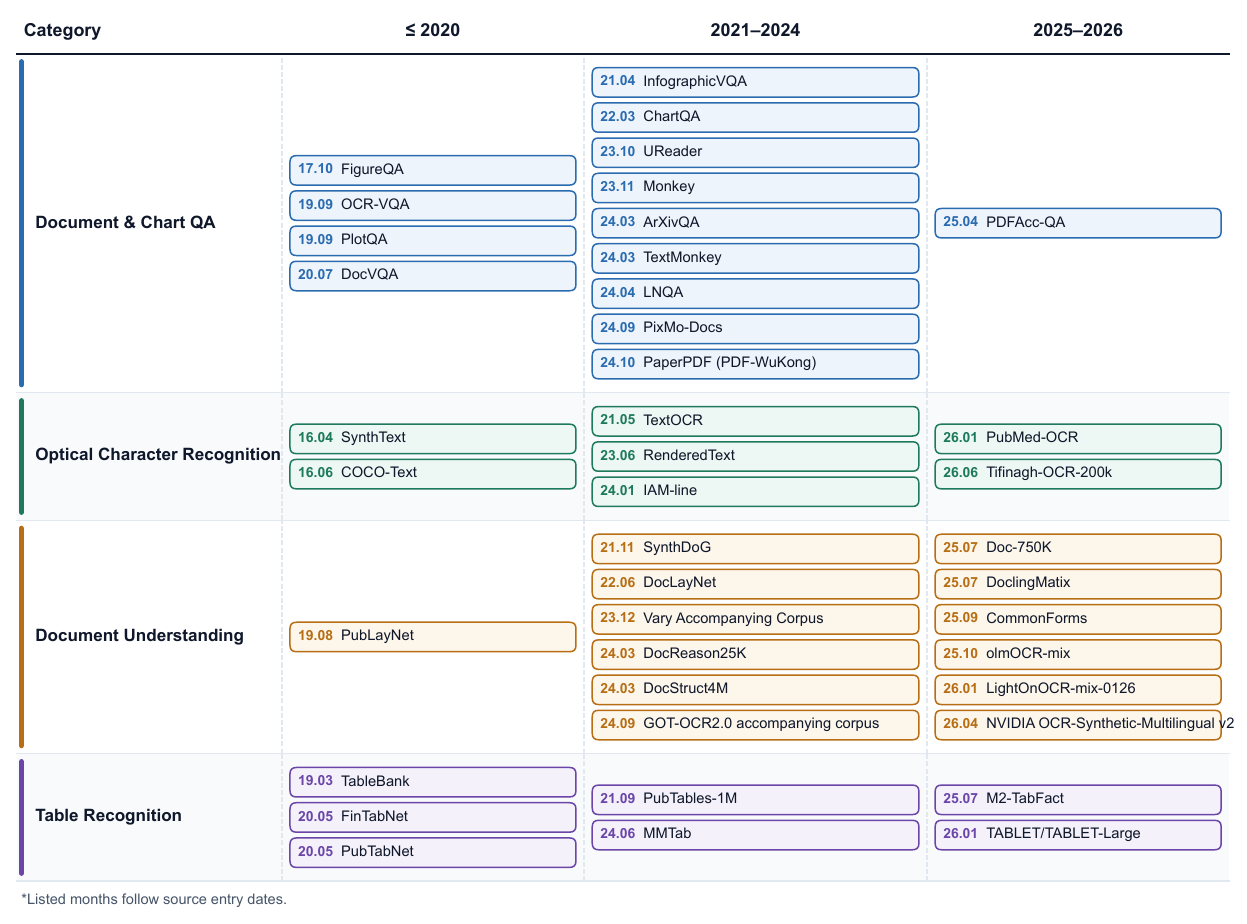}
\surveyfigcaption{Figure 60}{Chronological distribution of four categories of datasets.}
\end{figure}

SynthText \cite{r421} rendered words on real backgrounds in 2016. COCO-Text \cite{r422} instead annotated text already present in natural images. From 2019 to 2022, the targets expanded to include page regions and table structure. TableBank \cite{r439} obtained table boxes from source code, and PubTables-1M \cite{r442} located empty cells even when no visible character marked them. Later datasets reuse images for reading, localization or interpretation. PixMo-Docs \cite{r402} retains control over the source through synthesis, while TABLET \cite{r445} preserves layout cues that re-rendering can erase. The two strategies coexist because they preserve different evidence (Figure 60).

Solid arrows point from the source to the user, indicating direct adoption of images, samples, annotations, or underlying data, but not full inclusion.

\begin{figure}[!ht]
\centering
\surveypicture{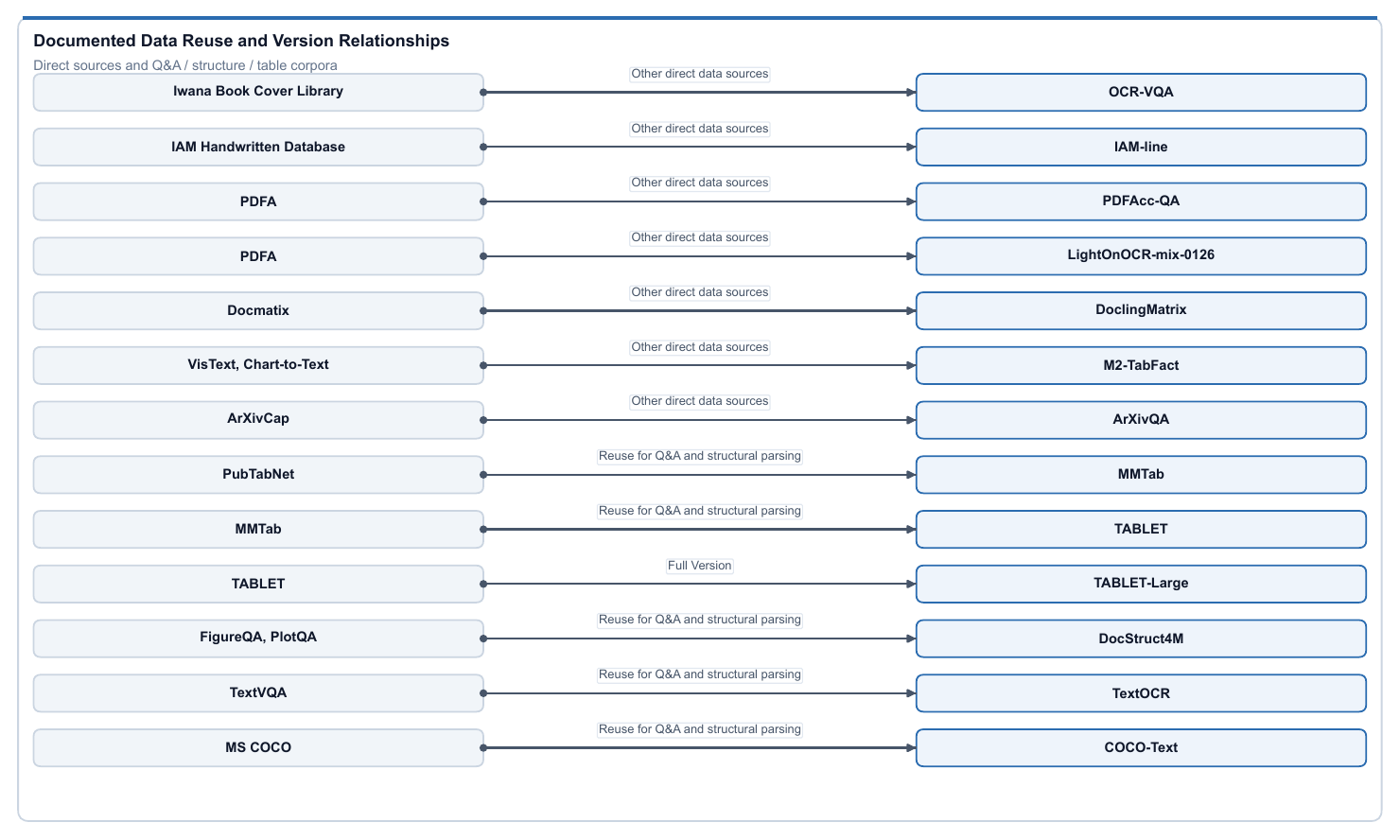}
\surveyfigcaption{Figure 61}{Documented data reuse and version relationships.}
\end{figure}

Figure 61 distinguishes data reuse from shared methods. Names grouped in one box have separate outgoing edges: Vary, for example, uses both DocVQA and ChartQA. The dashed line between TABLET and TABLET-Large marks a version change, not a new collection. InfoVQA and InfographicsVQA refer to InfographicVQA. Using the same model or comparing two methods is not evidence that one dataset supplied examples to the other.

Shared inputs do not imply identical supervision. DocVQA \cite{r411}, InfographicVQA \cite{r412}, and ChartQA \cite{r413} contribute to UReader \cite{r414}, TextMonkey \cite{r416}, DocStruct4M \cite{r431}, and DocReason25K \cite{r432}. The resulting resources unify tasks, localize answers, parse structure and ground it bidirectionally, or extend short answers with explanations. PubTabNet \cite{r441} supplies data to DocStruct4M and TABLET \cite{r445}.

By contrast, PubLayNet \cite{r428} supplied a table-localization method used by PubTabNet, not necessarily its labeled samples. M2-TabFact \cite{r444} uses tables from sources including VisText and Chart-to-Text, with TabFact serving as a task reference. Split independence must be checked against source images and documents, not inferred from dataset names (Figure 61).

\paragraph{Annotation sources and document-structure recovery}\label{sec:4.1.4.2}

\textbf{Choose the sampling unit.} The task determines whether a sample needs a word, a line, a page, a table or evidence from several parts of a document. Scans and scene photographs preserve fonts, occlusion and layout but often need OCR or human annotation. Native PDFs, HTML, XML and rendering code can supply character positions, structural hierarchies or the values used to draw a chart. An existing annotation can also support more than one task.

A text layer gives the words on a page without necessarily giving the order of its columns. Rendering code gives the values in a chart without establishing that readers can see them in the resulting image (Figure 62).

\textbf{Keep the relationships the target requires.} A word crop and its transcription can suffice for OCR. A layout target also needs the position, category and reading order of each block. Nonempty text alone cannot tell a reader which header governs a table cell or where a cell was left blank. Row and column indices, cell spans or the original HTML preserve those distinctions.

For document QA, an answer can be computed from source data or linked to the image region, paragraph or chart that supports it. Consider an invoice that lists the same amount twice. A correct number alone does not show whether the model read the requested field or copied the amount from another line. A bounding box or a link to the field header makes the two cases distinguishable.

\Needspace{16\baselineskip}
\textbf{Match the check to the annotation source.} Weak alignment labels can be tested for text matches, valid coordinates and consistent grids. Independent annotations and adjudication expose ambiguities in human-written questions. Multiple reference answers can preserve valid differences in wording.

\par\addvspace{7pt}\noindent\begin{minipage}{\linewidth}
\centering
\surveypicture{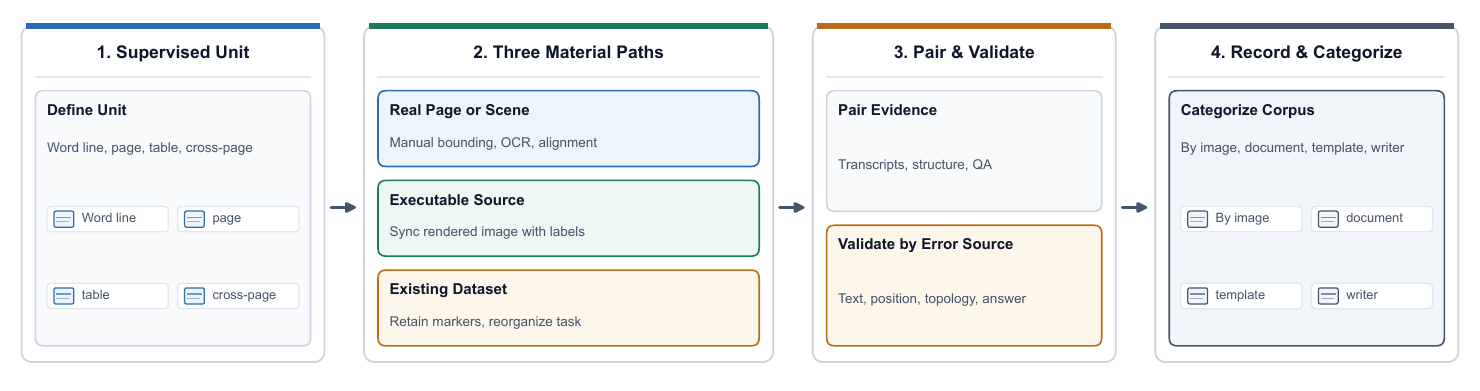}
\surveyfigcaption{Figure 62}{General pipeline organized by supervision source.}
\end{minipage}\par\addvspace{7pt}

For model-generated questions, check the output format and whether the image supports the proposed answer. The split unit depends on what neighboring examples share: DocVQA \cite{r411} by document, PubLayNet \cite{r428} by journal, and IAM-line \cite{r425} by writer to isolate adjacent pages, publishing templates, and individual handwriting, respectively. For aggregated corpora, retain the original partitions and source identifiers. When a release documents only training data, it provides no basis for inferring a test split or an unreported human review step.

\Needspace{9\baselineskip}
\paragraph{Document QA, OCR, understanding, and table data compared}\label{sec:4.1.4.3}

\textbf{(1) Document and Chart Question Answering} (Table 27)

\begingroup\surveyTableType
\setlength{\SurveyColSpace}{\dimexpr\linewidth-4\tabcolsep\relax}
\renewcommand{\arraystretch}{1.13}
\begin{longtable}{@{}>{\RaggedRight\arraybackslash}p{0.2\SurveyColSpace}>{\RaggedRight\arraybackslash}p{0.45\SurveyColSpace}>{\RaggedRight\arraybackslash}p{0.35\SurveyColSpace}@{}}
\surveyTableTitle{Table 27}{(1) Document and chart question answering data}\\[3pt]
\toprule
\rowcolor{surveytablehead}
\textbf{Dataset / date} &
\textbf{Dataset-\allowbreak{}specific design} &
\textbf{Problems addressed} \\
\midrule\endfirsthead
\surveyTableContinuation{Table 27}{(1) Document and chart question answering data}\\[2pt]
\toprule
\rowcolor{surveytablehead}
\textbf{Dataset / date} &
\textbf{Dataset-\allowbreak{}specific design} &
\textbf{Problems addressed} \\
\midrule\endhead
\midrule\endfoot
\bottomrule\endlastfoot
\surveyDatasetDate{FigureQA}{2017.10}{\cite{r603}}\label{sr:27-1-0} &
\surveycircled{1} Render five categories of charts by a random numerical source and derive element boxes, then compute the true or false answers for 15 templates. &
\surveycircled{1} The graphics, positions, and answers can be traced back to a common underlying variable, whereas comparisons and extremums need not be assigned manually. \\
\surveyRowCarry{27-1-0}{27-1-1}{FigureQA} &
\surveycircled{2} Balance positive and negative answers at the chart and template levels.\par \surveycircled{3} Swap the color sets and chart type combinations during training and testing. &
\surveycircled{2} Answers are constrained by prior knowledge guessing. \surveycircled{3} Distinction is made between following color conventions and genuinely recognizing the graphical relationships. This is not a test of colors unseen in the dataset. \\\addlinespace[3pt]
\surveyDatasetDate{PlotQA}{2019.09}{\cite{r604}}\label{sr:27-2-0} &
\surveycircled{1} Collect real entities, metrics, and numbers from public statistical databases, render charts, and export bounding boxes. \surveycircled{2} Aggregate and condense 7,000 crowdsourced problems collected on 1,400 images into 74 templates, and manually rewrite the metrics in different sentence structures. &
\surveycircled{1} Expand the numerical range to avoid synthetic tags lacking actual semantic meaning. The resulting images remain rendered rather than photographed.\par \surveycircled{2} Consider the naturalness of the questions and the size of the generated content. \\
\surveyRowCarry{27-2-0}{27-2-1}{PlotQA} &
\surveycircled{3} Compute open numerical answers such as differences, ratios, and means from source tables. &
\surveycircled{3} Expand the answer space from a few fixed categories to computational results outside the fixed answer vocabulary. \\\addlinespace[3pt]
\surveyDatasetDate{OCR-VQA}{2019.09}{\cite{r410}} &
\surveycircled{1} Repurpose the book cover images and metadata such as title, author, and category generated by Iwana et al.\par \surveycircled{2} OCR-VQA combines questions derived from rules with human-written paraphrases.\par \surveycircled{3} Divide by cover and separate the reading of book titles, authors, and the category based on cover judgment. &
\surveycircled{1} Avoid re-entering entities for each cover. \surveycircled{2} Prevent fixed phrases from overshadowing the semantic understanding of the problem. \surveycircled{3} Verify comprehension of unfamiliar book titles and names, while retaining samples that combine text, illustrations, and images for judgment. Publication years are not always visible on the cover. \\\addlinespace[3pt]
\surveyDatasetDate{DocVQA}{2020.07}{\cite{r411}}\label{sr:27-4-0} &
\surveycircled{1} Screen pages with forms, tables, and handwritten annotations from actual industrial archives. &
\surveycircled{1} Retain the degradation of scanned images and key-value layouts to avoid simplifying the task to reading clean paragraphs. \\
\surveyRowCarry{27-4-0}{27-4-1}{DocVQA} &
\surveycircled{2} Answer questions based on evidence within the page and record the document elements involved with nine types of tags. &
\surveycircled{2} Distinction is made between text recognition errors and layout relationship errors. \\
\surveyRowCarry{27-4-1}{27-4-2}{DocVQA} &
\surveycircled{3} Collect independent responses, arbitrate disagreements and keep multiple reference answers. Segment the document into parts. &
\surveycircled{3} Accept variant spellings of dates and amounts. Prevent leakage between splits from adjacent pages of one document. \\\addlinespace[3pt]
\surveyDatasetDate{InfographicVQA}{2021.04}{\cite{r412}}\label{sr:27-5-0} &
\surveycircled{1} First, remove visual redundancy by perceptual hashing, and then remove samples with unchanged content due to reprinting based on the Jaccard similarity of Optical Character Recognition (OCR) word tokens. &
\surveycircled{1} Capture near-\allowbreak{}duplicates of images that are not easily detected by pixel similarity. \\
\surveyRowCarry{27-5-0}{27-5-1}{InfographicVQA} &
\surveycircled{2} Train dedicated annotators and design problems that require a combination of textual, graphical, layout, or arithmetic elements. \surveycircled{3} Independently validate and test samples, and mark the sources of answers, types of evidence, and required operations. &
\surveycircled{2} Avoid degrading cross-\allowbreak{}element tasks to single-\allowbreak{}paragraph copying. \surveycircled{3} Distinguish between ``missing evidence'' and ``calculating errors on correct evidence,'' and identify genuinely unanswerable questions. \\\addlinespace[3pt]
\surveyDatasetDate{ChartQA}{2022.03}{\cite{r413}}\label{sr:27-6-0} &
\surveycircled{1} Collect four types of websites' published charts. When available, directly extract data from SVG/CSV files. When no source table is available, use ChartOCR to recover the data. &
\surveycircled{1} Preserve the actual graphics and layouts designed by the creators, and cover sources that contain only bitmap images. \\
\surveyRowCarry{27-6-0}{27-6-1}{ChartQA} &
\surveycircled{2} ChartQA-H generates questions based on color, position, and multi-step operations by human annotators. ChartQA-M extracts candidate answers from human summaries and generates corresponding questions using T5. \surveycircled{3} Charts are divided into groups and the test samples are distinguished.\allowbreak{} &
\surveycircled{2} Use manual problems to cover complex visual reasoning, and expand natural language samples through summaries rather than merely adding rule templates.\par \surveycircled{3} Avoid overlapping images across datasets, and also avoid the performance of machine-\allowbreak{}generated questions masking the difficulty of human-\allowbreak{}generated questions. \\\addlinespace[3pt]
\surveyDatasetDate{UReader}{2023.10}{\cite{r414}}\label{sr:27-7-0} &
\surveycircled{1} Convert the five categories of scenarios into a unified input and output format for questions, field extraction, truth determination, and image description.\par \surveycircled{2} Sequentially concatenate OCR word tokens according to the reading order, and randomly choose to start reading from the beginning or given a prefix. &
\surveycircled{1} Existing task tags are mutually incompatible.\allowbreak{} \surveycircled{2} Full-page transcription is prone to overemphasizing the beginning of the page, and insufficient supervision of the latter half of the text. \\
\surveyRowCarry{27-7-0}{27-7-1}{UReader} &
\surveycircled{3} Merge multiple questions from the same image into a statement of key points. Upsample smaller corpora based on the source. &
\surveycircled{3} Short answers are difficult to express the relationships between multiple facts, and large sources can overshadow scenarios with fewer samples. \\\addlinespace[3pt]
\surveyDatasetDate{Monkey}{2023.11}{\cite{r415}}\label{sr:27-8-0} &
\surveycircled{1} Extract the description of the entire image, the description of the region enclosed by a bounding box, the description of the segmented regions, and coordinate-linked OCR text. &
\surveycircled{1} One descriptor may miss background, small objects, or densely textured regions. \\
\surveyRowCarry{27-8-0}{27-8-1}{Monkey} &
\surveycircled{2} Use these evidences to constrain the language model to generate a long description, explicitly expressing local attributes and relative positions. &
\surveycircled{2} A global summary sentence cannot explain which regions contain which text. \\
\surveyRowCarry{27-8-1}{27-8-2}{Monkey} &
\surveycircled{3} Mix detailed descriptions with scenario text, document question-\allowbreak{}and-\allowbreak{}answer samples, and other samples. &
\surveycircled{3} Avoid retaining only one language target. The fused results may still inherit errors from upstream recognition. \\\addlinespace[3pt]
\surveyDatasetDate{TextMonkey}{2024.03}{\cite{r416}}\label{sr:27-9-0} &
\surveycircled{1} Locate the answers within the sections of existing question-\allowbreak{}and-\allowbreak{}answer (Q\&A) searches and simultaneously preserve direct and location-\allowbreak{}based responses. &
\surveycircled{1} Matching correct strings with the actual evidence locations for verification.\allowbreak{} \\
\surveyRowCarry{27-9-0}{27-9-1}{TextMonkey} &
\surveycircled{2} Map coordinates to a 0-1000 scale, maintaining a fixed representation of text before coordinates for tasks such as full-text, local, detection, and recognition.\par \surveycircled{3} Merge multiple questions from the same image into multi-round samples and expand the JSON parsing of charts and tables using native annotations. &
\surveycircled{2} Eliminating scale conflicts caused by differences in image resolution. \surveycircled{3} Reducing redundant encoding of high-\allowbreak{}resolution images and covering short answers that cannot express structural information. \\\addlinespace[3pt]
\surveyDatasetDate{ArXivQA}{2024.03}{\cite{r417}}\label{sr:27-10-0} &
\surveycircled{1} Leveraging ArXivCap to restore scientific figures, captions, and multi-level subfigures from LaTeX, while filtering short captions and anomalous images. &
\surveycircled{1} Preserving the relationship between subplot annotations and the main figure annotations to reduce mismatches between text and images. \\
\surveyRowCarry{27-10-0}{27-10-1}{ArXivQA} &
\surveycircled{2} Constraining GPT-4V to generate scientific multiple-\allowbreak{}choice questions based on figures, avoiding distractors and incorrect options.\par \surveycircled{3} After formatting, the sample human inspection is evaluated based on six dimensions. &
\surveycircled{2} The problems extend beyond surface readings. \surveycircled{3} Distinguishing between ``complete question'' and ``correct facts'': The consistency score in sampling is 0.6975/1, which is lower than the clarity and text unambiguity of the same batch of samples. \\\addlinespace[3pt]
\surveyDatasetDate{LNQA}{2024.04}{\cite{r418}}\label{sr:27-11-0} &
\surveycircled{1} Extract facts from the transcriptions of Localized Narratives' audio recordings, and then generate open-ended questions with complete sentences as answers.\par \surveycircled{2} Supplement negative examples for images where objects do not exist and extract candidate themes from a separate vocabulary resource. &
\surveycircled{1} Directly reducing errors in speech recognition to questions. The basis is transcription, not re-reading the image by the model. \surveycircled{2} Training to distinguish incorrect premise issues to avoid repetitive use of the same object in negative examples. \\
\surveyRowCarry{27-11-0}{27-11-1}{LNQA} &
\surveycircled{3} Optimize prompts with a small amount of human examples, and filter abnormal outputs using clustering of question-\allowbreak{}answer vectors and manual clustering. &
\surveycircled{3} Reducing manual review costs per question, but clustering checks do not equate to individual question verification.\allowbreak{} \\\addlinespace[3pt]
\surveyDatasetDate{PixMo-Docs}{2024.09}{\cite{r402}}\label{sr:27-12-0} &
\surveycircled{1} Driving the text model to generate rendering code based on themes and character settings, covering charts, tables, documents, and diagrams. &
\surveycircled{1} Reducing constraints imposed by rare layout templates on tail-end graphics. \\
\surveyRowCarry{27-12-0}{27-12-1}{PixMo-Docs} &
\surveycircled{2} Executing code generation of images, excluding samples that fail compilation or rendering. \surveycircled{3} Allowing the question-\allowbreak{}answering generator to read the same source code instead of reverse-\allowbreak{}identifying pixels. &
\surveycircled{2} Excluding code that cannot form finished images. \surveycircled{3} Mitigating errors due to reading fine numerical values by looking at images alone. Successful rendering does not necessarily mean the problem can be answered by the final image. \\\addlinespace[3pt]
\surveyDatasetDate{PaperPDF (PDF-WuKong)}{2024.10}{\cite{r419}}\label{sr:27-13-0} &
\surveycircled{1} Mix the parsing of Chinese and English papers, preserving the binding relationships between paragraphs, charts, and annotations. &
\surveycircled{1} Avoiding the separation of charts and explanations after page splitting. \\
\surveyRowCarry{27-13-0}{27-13-1}{PaperPDF} &
\surveycircled{2} Organize evidence using five strategies: single paragraph, single image and annotation, image-text references, entire sections, and cross-\allowbreak{}paragraphs\allowbreak{}.\allowbreak{} Record the relationship between the question, evidence, and answer. \surveycircled{3} Prohibit the use of chart numbers to leak positions, and maintain short and long answers, and rigorously test and validate each sample. &
\surveycircled{2} Decomposing cross-page reasoning into verifiable evidence retrieval and answering.\par \surveycircled{3} Preventing answers based solely on matching page numbers like ``Figure 4,'' while also distinguishing between answer accuracy and explanatory sufficiency. \\\addlinespace[3pt]
\surveyDatasetDate{PDFAcc-QA}{2025.04}{\cite{r420}}\label{sr:27-14-0} &
\surveycircled{1} Extracting genuine PDFs from PDFA: reading the text layer of native pages and extracting text from scanned pages using OCR. &
\surveycircled{1} Read the text layer of native pages and use OCR on scans. \\
\surveyRowCarry{27-14-0}{27-14-1}{PDFAcc-QA} &
\surveycircled{2} Generating five sets of questions and answers per page from an open-source pure text model, covering queries, comparisons, and summaries. &
\surveycircled{2} Generating questions from extracted text yields about 12 million question-answer pairs without running a vision model on every page. \\
\surveyRowCarry{27-14-1}{27-14-2}{PDFAcc-QA} &
\surveycircled{3} Restricting answer bases, removing duplicates, and filtering out abnormal or sensitive samples. &
\surveycircled{3} The text-only generator cannot detect a missing layout cue or an OCR error that changes a number. \\
\surveyTableEndGuard
\end{longtable}\endgroup

\subparagraph*{(2) Optical Character Recognition}

\begingroup\surveyTableType
\setlength{\SurveyColSpace}{\dimexpr\linewidth-4\tabcolsep\relax}
\renewcommand{\arraystretch}{1.13}
\begin{longtable}{@{}>{\RaggedRight\arraybackslash}p{0.2\SurveyColSpace}>{\RaggedRight\arraybackslash}p{0.45\SurveyColSpace}>{\RaggedRight\arraybackslash}p{0.35\SurveyColSpace}@{}}
\surveyTableTitle{Table 28}{(2) Optical character recognition data}\\[3pt]
\toprule
\rowcolor{surveytablehead}
\textbf{Dataset / date} &
\textbf{Dataset-\allowbreak{}specific design} &
\textbf{Problems addressed} \\
\midrule\endfirsthead
\surveyTableContinuation{Table 28}{(2) Optical character recognition data}\\[2pt]
\toprule
\rowcolor{surveytablehead}
\textbf{Dataset / date} &
\textbf{Dataset-\allowbreak{}specific design} &
\textbf{Problems addressed} \\
\midrule\endhead
\midrule\endfoot
\bottomrule\endlastfoot
\surveyDatasetDate{SynthText}{2016.04}{\cite{r421}}\label{sr:fill-28-1-0} &
\surveycircled{1} Dividing natural backgrounds into continuous regions to estimate local depth and surface orientation. &
\surveycircled{1} Place every text region on a single connected object in the scene. \\
\surveyRowCarry{fill-28-1-0}{fill-28-1-1}{SynthText} &
\surveycircled{2} Align characters without overlap on a rectified plane, then project them back onto the source image.\par \surveycircled{3} Matching background colors and performing Poisson blending, synchronously outputting character, word-level quadrilaterals, and transcription.\allowbreak{} &
\surveycircled{2} Minimize cases where text direction is inconsistent with walls or desktops. \surveycircled{3} Reduce texture effects and avoid manually drawing fine frames. The original method still has limitations in covering curved text. \\\addlinespace[3pt]
\surveyDatasetDate{COCO-Text}{2016.06}{\cite{r422}}\label{sr:fill-28-2-0} &
\surveycircled{1} Using photos from MS COCO without text for transcription, retaining images without text. \surveycircled{2} Utilizing multiple OCR systems to generate candidate boxes, with manual supplementation, and prioritizing additional annotation rounds for suspected omissions. &
\surveycircled{1} Retaining cases where natural scenes have scarce or nonexistent textual content.\par \surveycircled{2} Avoiding algorithmic candidate decisions that exceed recall limits, when adding small or ambiguous text regions. \\
\surveyRowCarry{fill-28-2-0}{fill-28-2-1}{COCO-Text} &
\surveycircled{3} Annotate legibility, script and print versus handwriting separately. Verify transcriptions independently. &
\surveycircled{3} Separating ``characters that cannot be read'' from ``no characters,'' not forcibly assigning answers to unread characters. \\\addlinespace[3pt]
\surveyDatasetDate{TextOCR}{2021.05}{\cite{r423}} &
\surveycircled{1} TextOCR adds word-level annotations to images with dense text in TextVQA.\par \surveycircled{2} Regular text uses quadrilaterals and curved text uses polygonal contours, with a specified starting vertex and direction. \surveycircled{3} Non-Latin or indiscernible words are marked by their position, replaced with placeholders, and local re-\allowbreak{}annotation is possible after a sample check. &
\surveycircled{1} Address the issue of sparse text in generic photographs. \surveycircled{2} Avoid excessive background inclusion in rectangular bounding boxes and inconsistent vertex orders causing geometric ambiguity. \surveycircled{3} Do not lose detection signals and do not treat unreliable transcriptions as true positives. \\\addlinespace[3pt]
\surveyDatasetDate{RenderedText}{2023.06}{\cite{r424}} &
\surveycircled{1} Project two-\allowbreak{}dimensional text onto a foldable, curvilinear three-\allowbreak{}dimensional paper grid, randomizing the font, texture, ambient light, and camera pose.\par \surveycircled{2} Map the deformed characters and text lines back onto the final image via camera projection and save the text and geometric annotations. &
\surveycircled{1} RenderedText models paper curvature, shadows, and perspective together rather than adding independent noise. \surveycircled{2} The annotations follow the folded image instead of remaining on the original plane. \\\addlinespace[3pt]
\surveyDatasetDate{IAM-line}{2024.01}{\cite{r425}} &
\surveycircled{1} Have multiple writers copy reference text on forms with positioning markers to project strokes across connected regions. \surveycircled{2} Verify and correct misspellings and omissions after aligning reference sentences by line.\par \surveycircled{3} Isolate by writer rather than text line to avoid false connections between words of the same height. &
\surveycircled{1} Correct errors in segment separation caused by adjacent rows with overlapping vertical parts. \surveycircled{2} Prevent misidentification of printed reference sentences as actual content on the paper.\par \surveycircled{3} Measure recognition on unfamiliar handwriting rather than memorizing a specific writing style. \\\addlinespace[3pt]
\surveyDatasetDate{PubMed-OCR}{2026.01}{\cite{r426}}\label{sr:fill-28-6-0} &
\surveycircled{1} The pipeline filters open-access PMC articles by license, renders PDF pages, and runs OCR without paired XML or embedded text layers. &
\surveycircled{1} Incorporate pages without usable text layers into the same processing workflow. \\
\surveyRowCarry{fill-28-6-0}{fill-28-6-1}{PubMed-OCR} &
\surveycircled{2} The pipeline reconstructs lines from vertical word positions and respects paragraph boundaries when generating word-, line-, and paragraph-level bounding boxes. \surveycircled{3} The annotations include license information and document identifiers. &
\surveycircled{2} Supplement line-level annotations that the recognition engine does not provide directly to avoid misjoining words of the same height. \surveycircled{3} Facilitate determining reusable ranges. Outputs still depend on a single OCR engine, not equivalent to manual word-by-word proofreading.\allowbreak{} \\\addlinespace[3pt]
\surveyDatasetDate{Tifinagh-\allowbreak{}OCR-\allowbreak{}200k}{2026.06}{\cite{r427}}\label{sr:fill-28-7-0} &
\surveycircled{1} Aggregate multiple Berber script variants and standardize the Tifinagh text encoding. &
\surveycircled{1} Provide scalable synthetic labels for rare transcriptions in real transcription systems. \\
\surveyRowCarry{fill-28-7-0}{fill-28-7-1}{Tifinagh-\allowbreak{}OCR-\allowbreak{}200k} &
\surveycircled{2} Mix multiple fonts, foreground and background colors, and adaptive line widths, and simulate degradation effects such as blurring and fading.\par \surveycircled{3} Bind line diagrams, Unicode transcriptions, colors, and sample identifiers and shuffle their order. &
\surveycircled{2} Reduce dependency on single glyph shapes and fixed canvases, while avoiding truncation of long lines. \surveycircled{3} Facilitate tracking of synthetic conditions. A single-line sample cannot replace validation of multi-column authentic archives. \\
\surveyTableEndGuard
\end{longtable}\endgroup

\subparagraph*{(3) Document Understanding and Analysis}

\begingroup\surveyTableType
\setlength{\SurveyColSpace}{\dimexpr\linewidth-4\tabcolsep\relax}
\renewcommand{\arraystretch}{1.13}
\begin{longtable}{@{}>{\RaggedRight\arraybackslash}p{0.2\SurveyColSpace}>{\RaggedRight\arraybackslash}p{0.45\SurveyColSpace}>{\RaggedRight\arraybackslash}p{0.35\SurveyColSpace}@{}}
\surveyTableTitle{Table 29}{(3) Document understanding and analysis data}\\[3pt]
\toprule
\rowcolor{surveytablehead}
\textbf{Dataset / date} &
\textbf{Dataset-\allowbreak{}specific design} &
\textbf{Problems addressed} \\
\midrule\endfirsthead
\surveyTableContinuation{Table 29}{(3) Document understanding and analysis data}\\[2pt]
\toprule
\rowcolor{surveytablehead}
\textbf{Dataset / date} &
\textbf{Dataset-\allowbreak{}specific design} &
\textbf{Problems addressed} \\
\midrule\endhead
\midrule\endfoot
\bottomrule\endlastfoot
\surveyDatasetDate{PubLayNet}{2019.08}{\cite{r428}}\label{sr:fill-29-1-0} &
\surveycircled{1} Standardize and fuzzily match XML semantic nodes with PDF text lines, splitting text boxes across semantic nodes when necessary.\par \surveycircled{2} Use annotations near blank areas and unmatched geometric objects to determine the main body of charts. Construct region masks based on text contours. &
\surveycircled{1} Combine category labels that lack coordinates with geometric objects that lack semantic labels. \surveycircled{2} Obtain five-page segmentation annotations without needing to hand-draw masks for each region. \\
\surveyRowCarry{fill-29-1-0}{fill-29-1-1}{PubLayNet} &
\surveycircled{3} Filter by page coverage and isolate by journal. &
\surveycircled{3} Exclude severely missed pages to reduce the model's reliance on memorizing journal templates. The dataset still primarily represents academic pages. \\\addlinespace[3pt]
\surveyDatasetDate{SynthDoG}{2021.11}{\cite{r429}} &
\surveycircled{1} SynthDoG renders separate layers for background, paper, a non-overlapping page grid and multilingual text. \surveycircled{2} The renderer records reading order before applying perspective, blur, and compression to the image.\par \surveycircled{3} Replacing the corpus and fonts changes the language of the generated pages. &
\surveycircled{1} Control changes in layout and font.\par \surveycircled{2} Infer true values without re-OCR degraded images. \surveycircled{3} Reduce multi-\allowbreak{}language annotation costs. Native rule grids are primarily suitable for paragraphs and cannot represent nested tables or formula layouts. \\\addlinespace[3pt]
\surveyDatasetDate{DocLayNet}{2022.06}{\cite{r430}} &
\surveycircled{1} Cover six categories of real documents with 11 page labels for annotations such as footnotes, formulas, and captions. \surveycircled{2} Constrain bounding boxes with expert guidelines, admission tests, and annotation tools that adhere to PDF text units.\par \surveycircled{3} Apply double or triple labeling to some pages, isolating them by source document or template. &
\surveycircled{1} Avoid learning from academic papers or a few broad categories.\par \surveycircled{2} Minimize discrepancies in the boundaries of neighboring elements and hierarchical judgments. \surveycircled{3} Quantify the uncertainty of manual annotations and reduce overestimation due to cross-set templates. \\\addlinespace[3pt]
\surveyDatasetDate{DocStruct4M}{2024.03}{\cite{r431}}\label{sr:fill-29-4-0} &
\surveycircled{1} Gather data from 17 public sources: documents are laid out with line breaks and indentation, tables are represented with spans in Markdown, and statistical graphs are converted into data tables retaining four significant digits. \surveycircled{2} Generate bidirectional samples at the word, phrase, line, and block granularity levels. &
\surveycircled{1} The method preserves two-\allowbreak{}dimensional relationships while avoiding overly verbose tags or precision beyond the image reading accuracy. \surveycircled{2} Local targets require precise positions in addition to a global parse. \\
\surveyRowCarry{fill-29-4-0}{fill-29-4-1}{DocStruct4M} &
\surveycircled{3} Filter out words that are too small or duplicated within the image, and package short targets. &
\surveycircled{3} Removing repeated strings avoids assigning one location to text that appears more than once. Packing lets the model train on several short targets together. \\\addlinespace[3pt]
\surveyDatasetDate{DocReason25K}{2024.03}{\cite{r432}}\label{sr:fill-29-5-0} &
\surveycircled{1} The samples are drawn from six existing QA sources: documents, infographics, tables, and web pages use retained layouts, while charts and scenario questions use original images. &
\surveycircled{1} Choose inputs based on whether evidence can be expressed in text to avoid losing color and trend information. \\
\surveyRowCarry{fill-29-5-0}{fill-29-5-1}{DocReason25K} &
\surveycircled{2} A short answer and detailed explanation are supplemented for the original question. &
\surveycircled{2} Supplement the original short answers to reflect the relationships and calculation processes not covered. \\
\surveyRowCarry{fill-29-5-1}{fill-29-5-2}{DocReason25K} &
\surveycircled{3} The new answer is compared for semantic and numerical consistency with the original human-\allowbreak{}generated answer, and samples that do not match are filtered out. &
\surveycircled{3} Exclude explanations with clearly incorrect conclusions. Even if conclusions are consistent, it does not prove that each step of the explanation is correct. \\\addlinespace[3pt]
\surveyDatasetDate{Vary Accompanying Corpus}{2023.12}{\cite{r294}} &
\surveycircled{1} Pairing Chinese and English PDF pages with their original text, and rendering charts to output a data dictionary. \surveycircled{2} Extracting LaTeX snippets and recompiling them, adding Mathpix Markdown to the page for formulas and tables. \surveycircled{3} Incorporating natural image negatives and using semantically related entities and numbers to supplement random charts. &
\surveycircled{1} Supplement supervision for dense documents and charts.\par \surveycircled{2} Overcome the issue of pure text transcription not being able to restore formula and table structures.\par \surveycircled{3} Distinguish natural photographs from pages to be parsed, and alleviate the problems of unrelated axis labels and data. \\\addlinespace[3pt]
\surveyDatasetDate{GOT-OCR2.0 accompanying corpus}{2024.09}{\cite{r433}} &
\surveycircled{1} Handwritten lines are stitched together to form longer samples from whole-page and local slices generated separately by scene OCR and PDF text layers.\par \surveycircled{2} For formulas, molecular structures, musical scores, geometric figures, and tables, corresponding renderers and symbolic representations are adopted.\par \surveycircled{3} Local recognition is constructed with bounding boxes or colored boxes, and large image slices and multi-page inputs are combined. &
\surveycircled{1} Balancing sparse text with full-page dense reading. \surveycircled{2} Extending the identified objects from ordinary characters to symbolic structures that cannot be linearly transcribed. \surveycircled{3} Allowing samples to specify ``where to read'' rather than requiring the entire page to be read. \\\addlinespace[3pt]
\surveyDatasetDate{Doc-750K}{2025.07}{\cite{r434}}\label{sr:fill-29-8-0} &
\surveycircled{1} Maintain both text and image integrated analysis and the original page-by-page appearance images for the same paper. \surveycircled{2} Separate the true review-reply tasks, the task of reconstructing tasks based on document structure, and the cross-page QA generated by models. &
\surveycircled{1} Balance text extractability with visual cues such as pagination and double-\allowbreak{}column layouts. \surveycircled{2} Do not require the model to fabricate expert discussions or abstracts that already exist. \\
\surveyRowCarry{fill-29-8-0}{fill-29-8-1}{Doc-750K} &
\surveycircled{3} For synthesized QA, require the use of chart numbers and original references, and mark the generation source. Conduct random sampling checks. &
\surveycircled{3} Support the synthesis of evidence with explicit citations. Unlike PaperPDF, this task design retains numbering, not for measuring promptless retrieval. \\\addlinespace[3pt]
\surveyDatasetDate{DoclingMatix}{2025.07}{\cite{r435}}\label{sr:fill-29-9-0} &
\surveycircled{1} Retain the multi-page images and existing QA from Docmatix, and add whole-page structural weak annotations with Docling. &
\surveycircled{1} Allow the same sample to have both QA and parsing objectives without re-labeling the entire document. \\
\surveyRowCarry{fill-29-9-0}{fill-29-9-1}{DoclingMatix} &
\surveycircled{2} DocTags are used to jointly express the reading order, element types, and discrete coordinates for tables. &
\surveycircled{2} Mitigate the issue of spatial location and table topology being difficult to express in free text. \\
\surveyRowCarry{fill-29-9-1}{fill-29-9-2}{DoclingMatix} &
\surveycircled{3} Return each annotation to its corresponding figure or table and label its page explicitly. &
\surveycircled{3} Avoid losing the attribution of annotations or page boundaries after linearization. The quality of annotations is constrained by automatic parsing. \\\addlinespace[3pt]
\surveyDatasetDate{CommonForms}{2025.09}{\cite{r436}}\label{sr:fill-29-10-0} &
\surveycircled{1} Directly read PDF interactive controls and map them to detection targets such as text inputs, selection buttons, and signature zones. \surveycircled{2} Remove shell forms of documents with only navigation buttons and forms that are too empty, over-sized, or abnormally overlapped. &
\surveycircled{1} No longer needing to infer fillable regions indirectly from printed lines and underlined text alone.\par \surveycircled{2} A PDF can contain a form object without having a valid input field. \\
\surveyRowCarry{fill-29-10-0}{fill-29-10-1}{CommonForms} &
\surveycircled{3} Compare the performance of screened and unscreened data samples on the same page count. &
\surveycircled{3} Reporting detection metrics of 57.9\% versus 53.6\% in the same settings, indicating that the gains from filtering are not solely due to differences in data volume. \\\addlinespace[3pt]
\surveyDatasetDate{olmOCR-mix}{2025.10}{\cite{r305}} &
\surveycircled{1} Mix original PDFs with historical scanned documents, updating difficult-\allowbreak{}to-\allowbreak{}read handwritten and typed files. \surveycircled{2} The page images and PDF text and bounding coordinates extracted from pages serve as dual evidence inputs to the teacher model.\par \surveycircled{3} Reading order is generated for the text, simultaneously recording attributes such as rotation and language. Pages and documents are deduplicated and removed from evaluation sources. &
\surveycircled{1} Avoid covering clean electronic documents entirely. \surveycircled{2} Mitigate visual misinterpretation of pure text flows, while avoiding reading order confusion caused by copying PDF text flows. \surveycircled{3} Differentiate content restoration from page states, and control near-\allowbreak{}repetition and test contamination.\allowbreak{} \\\addlinespace[3pt]
\surveyDatasetDate{LightOnOCR\allowbreak{}-\allowbreak{}mix-\allowbreak{}0126}{2026.01}{\cite{r437}} &
\surveycircled{1} The public portion primarily transcribes teacher models from PDF/A pages, publishes target and reversible metadata, and the original pages must be restored by their respective sources.\par \surveycircled{2} Using Markdown for the text, LaTeX for formulas, and minimal HTML for tables, and standardizing surface formatting. \surveycircled{3} Separating the image positions from the transcription of the main text, and annotating single-\allowbreak{}column positioning separately. &
\surveycircled{1} The public release contains about 16.43 million annotated pages. Additional internal training sources are not part of that count. \surveycircled{2} Normalize equivalent structural encodings and preserve merged cells that plain Markdown cannot represent.\par \surveycircled{3} Keep localization targets separate from running text so that coordinates do not interrupt the transcription. \\\addlinespace[3pt]
\surveyDatasetDate{NVIDIA OCR-\allowbreak{}Synthetic-\allowbreak{}Multilingual v2}{2026.04}{\cite{r438}}\label{sr:fill-29-13-0} &
\surveycircled{1} Sample by script and generate pages with a layout engine that supports ligatures, contextual shaping and different writing directions. \surveycircled{2} For each variable-size hierarchical layout, retain the reading order along with every block, its text and its semantic class. &
\surveycircled{1} Address the complex glyph rendering issues not resolved by replacing fonts alone.\par \surveycircled{2} Extend the concept of ``where the character is'' to include whether it is a heading or body text and where it should be read. \\
\surveyRowCarry{fill-29-13-0}{fill-29-13-1}{NVIDIA OCR-\allowbreak{}Synthetic-\allowbreak{}Multilingual v2} &
\surveycircled{3} Samples are divided by language, and sample numbers and verification information are recorded. &
\surveycircled{3} Sampling and reading-order checks can be stratified by script. The reported 28 scripts and 149 language/script entries count different units. \\
\surveyTableEndGuard
\end{longtable}\endgroup

\subparagraph*{(4) Table Recognition and Analysis}

\begingroup\surveyTableType
\setlength{\SurveyColSpace}{\dimexpr\linewidth-4\tabcolsep\relax}
\renewcommand{\arraystretch}{1.13}
\begin{longtable}{@{}>{\RaggedRight\arraybackslash}p{0.2\SurveyColSpace}>{\RaggedRight\arraybackslash}p{0.45\SurveyColSpace}>{\RaggedRight\arraybackslash}p{0.35\SurveyColSpace}@{}}
\surveyTableTitle{Table 30}{(4) Table recognition and analysis data}\\[3pt]
\toprule
\rowcolor{surveytablehead}
\textbf{Dataset / date} &
\textbf{Dataset-\allowbreak{}specific design} &
\textbf{Problems addressed} \\
\midrule\endfirsthead
\surveyTableContinuation{Table 30}{(4) Table recognition and analysis data}\\[2pt]
\toprule
\rowcolor{surveytablehead}
\textbf{Dataset / date} &
\textbf{Dataset-\allowbreak{}specific design relative to the general pipeline} &
\textbf{Problems addressed and applicability boundaries} \\
\midrule\endhead
\midrule\endfoot
\bottomrule\endlastfoot
\surveyDatasetDate{TableBank}{2019.03}{\cite{r439}} &
\surveycircled{1} Modifying the Word XML or LaTeX source code to generate versions with colored boxes and evenly spaced white boxes, aligning them for table frame detection based on pixel differences.\par \surveycircled{2} Map both source formats to simplified HTML, distinguishing empty cells from nonempty ones. Use the resulting structure for table detection and recognition. &
\surveycircled{1} Align the source structures directly instead of manually matching every page. A box moving to another page need not change the table structure.\par \surveycircled{2} To share logical structure representations between commercial documents and papers. This method does not provide independent physical boxes for each cell. \\\addlinespace[3pt]
\surveyDatasetDate{FinTabNet}{2020.05}{\cite{r440}}\label{sr:fill-30-2-0} &
\surveycircled{1} Align PDF and HTML versions of the same financial report using dynamic programming to synchronize HTML cell texts with PDF physical text blocks.\par \surveycircled{2} Merge matched characters or text blocks to form cell frames, preserving the logical positions of spaces. &
\surveycircled{1} In complex financial statements with sparse vertical lines and multi-level headers, structure is not inferred from grid lines. \surveycircled{2} Connecting logical rows and columns to their actual positions, without treating ``empty values'' as non-\allowbreak{}existent.\allowbreak{} \\
\surveyRowCarry{fill-30-2-0}{fill-30-2-1}{FinTabNet} &
\surveycircled{3} Filter out tables with low matching rates, overlapping anomalies, and incomplete spans across pages. &
\surveycircled{3} Reducing cross-format misalignment and limiting the scope of data applicability for cross-page tables. \\\addlinespace[3pt]
\surveyDatasetDate{PubTabNet}{2020.05}{\cite{r441}}\label{sr:fill-30-3-0} &
\surveycircled{1} Continuing the table region alignment pipeline of PubLayNet, matching paper PDFs with JATS XMLs. Simultaneously checking text similarity and length differences. \surveycircled{2} Cleaning invisible attributes, retaining cell contents, HTML levels, and spans. Version 2 adds boxes to non-empty cells. &
\surveycircled{1} Exclude samples that are positioned adjacent to tables and truncated but share local text similarity.\par \surveycircled{2} Align images with visible table structures rather than inferring unseen styles. \\
\surveyRowCarry{fill-30-3-0}{fill-30-3-1}{PubTabNet} &
\surveycircled{3} Differentiating merged cells and dividing them according to papers. &
\surveycircled{3} Observe errors separately on complex tables and simple tables, avoiding mixing similar styles from the same paper. \\\addlinespace[3pt]
\surveyDatasetDate{PubTables-1M}{2021.09}{\cite{r442}}\label{sr:fill-30-4-0} &
\surveycircled{1} Global alignment of XML and PDF characters, reconstructing grids, including empty cells, based on the geometric intersection of rows and columns. &
\surveycircled{1} Even cells without characters can receive geometric supervision. \\
\surveyRowCarry{fill-30-4-0}{fill-30-4-1}{PubTables-1M} &
\surveycircled{2} Normalizing headers: splitting merged empty cells and inferring missing header roles, then merging over-split cells by hierarchy. \surveycircled{3} Outputting table, row, span, and header annotations jointly. &
\surveycircled{2} Resolving conflicts between visual headers that can be interpreted as either a span cell or a cell with characters and spaces.\par \surveycircled{3} Distinguishing between correct positional restoration and correct interpretation of header functions. Structure judgment cannot be replaced by detection boxes. \\\addlinespace[3pt]
\surveyDatasetDate{MMTab}{2024.06}{\cite{r443}}\label{sr:fill-30-5-0} &
\surveycircled{1} Convert 14 tables to images, covering web, spreadsheet, and Markdown styles. &
\surveycircled{1} Introducing controllable visual changes for tables consisting solely of text. \\
\surveyRowCarry{fill-30-5-0}{fill-30-5-1}{MMTab} &
\surveycircled{2} Derive six structures: dimensions, values, coordinates, merged cells, rows and columns, and entire tables. \surveycircled{3} MMTab-pre pairs tables with images, evaluated across HTML, Markdown, and LaTeX. &
\surveycircled{2} Distinguishing value-based answer guessing from true comprehension of row and column indices.\par \surveycircled{3} Allowing the same visual structure to correspond to different sequential representations, and distinguishing intrinsic performance within a domain from cross-source transferability. Diversity in styles does not equate to restoring the original webpage. \\\addlinespace[3pt]
\surveyDatasetDate{M2-TabFact}{2025.07}{\cite{r444}}\label{sr:fill-30-6-0} &
\surveycircled{1} Dividing the source table into two parts and generating true or false statements through cross-part comparison, extremum values, or calculation rules.\par \surveycircled{2} Rendering one part as a statistical graph and rewriting the other part as a natural language summary. &
\surveycircled{1} Limiting validation to a single cell to be completed. \surveycircled{2} Distributing complete evidence across two representations to explicitly verify the combination of image reading and text reading. \\
\surveyRowCarry{fill-30-6-0}{fill-30-6-1}{M2-TabFact} &
\surveycircled{3} Rewriting statements and textual evidence using language models while preserving the judgment task constructed based on the source table. &
\surveycircled{3} Reducing the chance of leaking tags due to similar names. Data from TabFact cannot be assumed based on name similarity. \\\addlinespace[3pt]
\surveyDatasetDate{TABLET/TABLET-Large}{2026.01}{\cite{r445}}\label{sr:fill-30-7-0} &
\surveycircled{1} Match tables from 14 seed datasets to historical web revisions using their text and revision identifiers. \surveycircled{2} Use HTML nodes to highlight the relevant cells and exclude unreliable matches. &
\surveycircled{1} About 88.5\% of unique table images preserve the original visual features, avoiding the erasure of fonts, embedded images, and layouts through template rendering.\par \surveycircled{2} Highlighting the target cell avoids revealing its value in the question and preserves the need to read the table. \\
\surveyRowCarry{fill-30-7-0}{fill-30-7-1}{TABLET/TABLET-Large} &
\surveycircled{3} Keep the image, HTML and source IDs for each example. The Medium release caps the number of examples for each task. TABLET-Large includes every training example available for that task. &
\surveycircled{3} Support for re-review versions, re-rendering, and task pairing comparisons. The full training set consists of 3,505,311 entries, not equivalent to adding the same number of unique table images. \\
\surveyTableEndGuard
\end{longtable}\endgroup

\subsubsection{Code}\label{sec:4.1.5}

Multimodal code corpora pair a visual or geometric object with a symbolic representation of how it was constructed. Examples include a webpage screenshot paired with HTML and CSS, a formula image with LaTeX, a vector graphic with SVG paths, and a 3D object with a modeling script or parametric program. Such pairs constrain cross-modal prediction more tightly than captions: layout code specifies component nesting, and mathematical markup distinguishes superscripts and fraction boundaries. When a representation is executable, rendering checks appearance against the reference, though visual match does not imply a unique program and a single view cannot determine hidden 3D geometry. Normalization, multi-view rendering, and intermediate construction states address distinct ambiguities, while dedicated evaluation benchmarks should stay held out from training mixtures.

\paragraph{Three-year chronology and source lineage in multimodal code data}\label{sec:4.1.5.1}

\begin{figure}[!htb]
\centering
\surveypicture{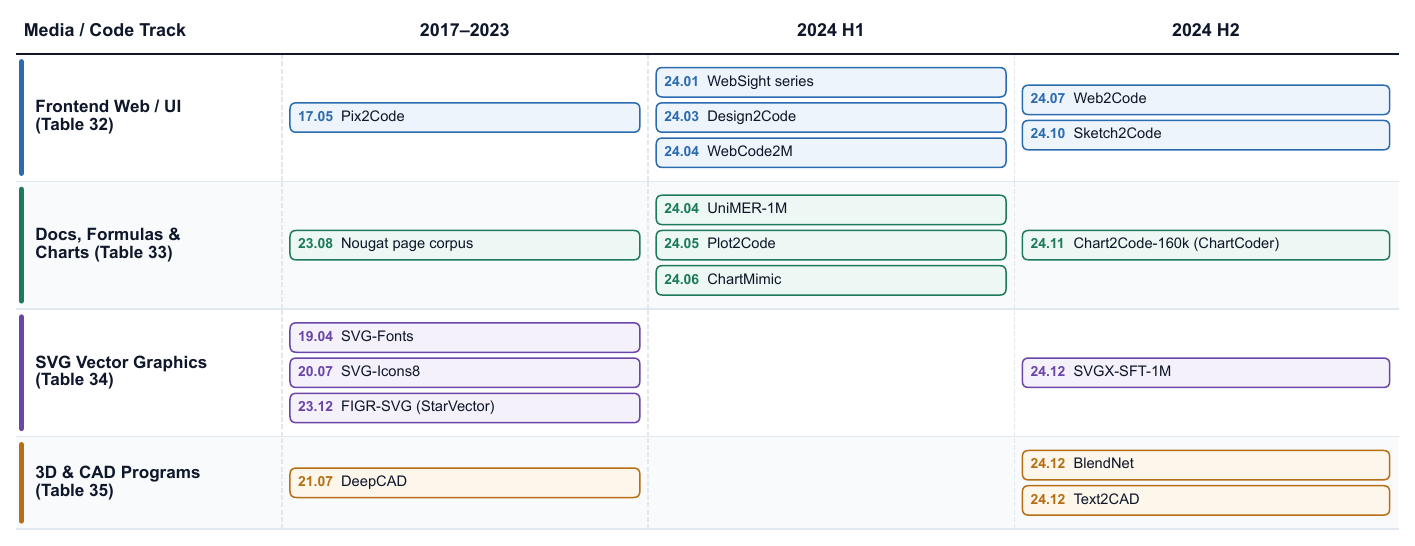}
\surveyfigcaption{Figure 63}{Multimodal code corpora through 2024.}
\end{figure}

Figure 63 covers resources through 2024. The web-to-code group includes Pix2Code~\cite{r447}, WebSight~\cite{r448}, Design2Code~\cite{r449}, WebCode2M~\cite{r450}, Web2Code~\cite{r451}, and Sketch2Code~\cite{r452}.

Plot2Code~\cite{r657} and ChartMimic~\cite{r658} evaluate chart reconstruction. SVG-Fonts~\cite{r459}, SVG-Icons8~\cite{r460}, and SVGX-SFT-1M~\cite{r462} cover vector graphics. DeepCAD~\cite{r476}, Text2CAD~\cite{r477}, and BlendNet~\cite{r469} cover modeling programs. Figures 63 to 65 group 49 resources or series by paper or dataset-card month. Tables 31 to 35 count the MeshCoder object corpus once.

Figure 64 includes both SVG corpora and symbolic reasoning benchmarks: SVG-Stack~\cite{r463}, MMSVG-2M~\cite{r465}, SVG-1M~\cite{r466}, UniSVG~\cite{r467}, HeisenVec~\cite{r468}, and VCode~\cite{r660}.

\FloatBarrier

\begin{figure}[!htb]
\centering
\surveypicture{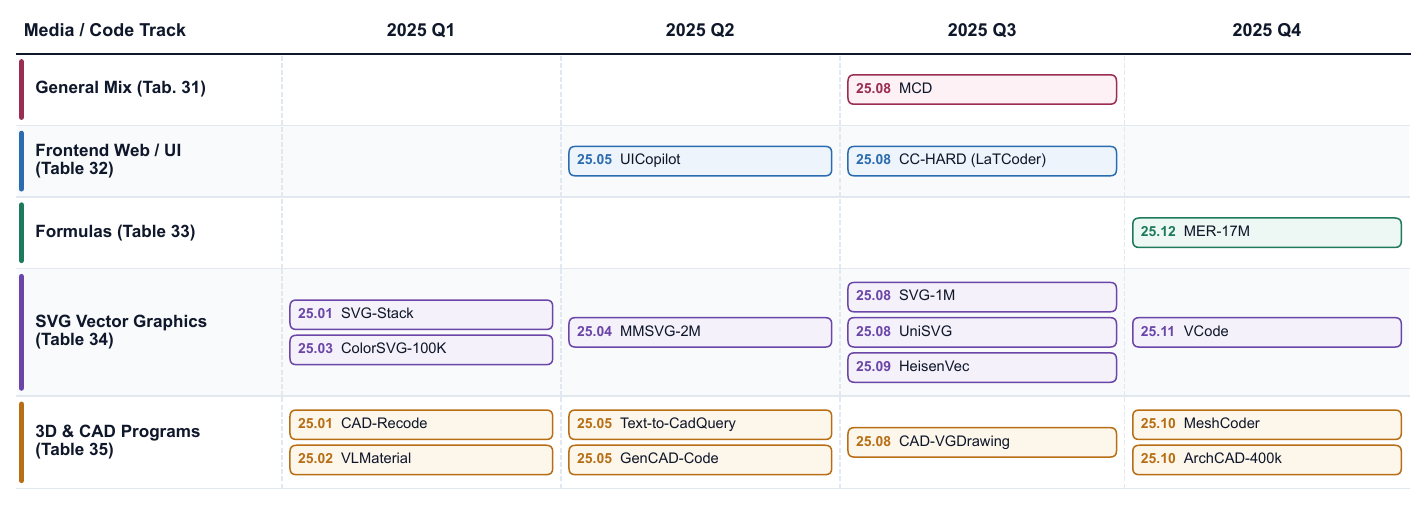}
\surveyfigcaption{Figure 64}{Multimodal code corpora in 2025.}
\end{figure}

{\emergencystretch=2em CAD-Recode~\cite{r478}, Text-to-CadQuery~\cite{r479}, and GenCAD-Code~\cite{r480} pair geometry with programs. CAD-VGDrawing~\cite{r659} and MeshCoder~\cite{r471} extend the geometry group. MCD~\cite{r446}, UICopilot~\cite{r453}, and MER-17M~\cite{r456} cover mixed code corpora, interfaces and formulas.\par}

\FloatBarrier

Figure 65 includes PrismaCoder-2M~\cite{r605}, Beagle+~\cite{r457}, and RAP~\cite{r458}, as well as 3DCodeData~\cite{r472}. The CAD entries include Zero-to-CAD 1M~\cite{r483}, CADFS~\cite{r484}, and BenchCAD~\cite{r661}. Ortho2CAD~\cite{r482} and CodeCAD v2~\cite{r485} cover other CAD representations. The remaining entries are BlenderLore~\cite{r473}, 3DCodeVerse-2M~\cite{r474}, sand3d-objaverse~\cite{r475}, and CAS-600K~\cite{r486}.

\begin{figure}[!htb]
\centering
\surveypicture{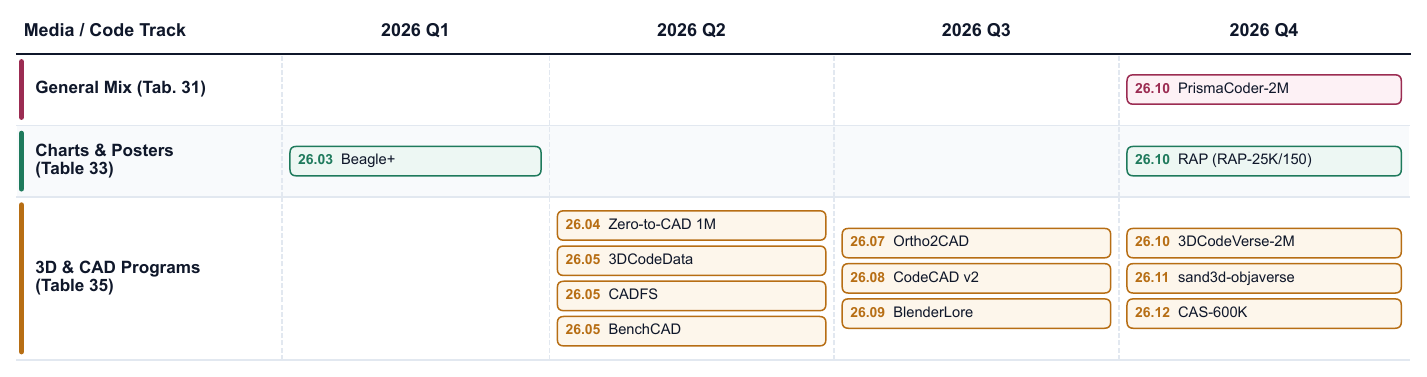}
\surveyfigcaption{Figure 65}{Multimodal code corpora in 2026.}
\end{figure}

Figure 66 separates source pages from design seeds.

\FloatBarrier

Sketch2Code~\cite{r452} adds hand-drawn wireframes for the 484 existing Design2Code pages.

\begin{figure}[!htb]
\centering
\surveypicture{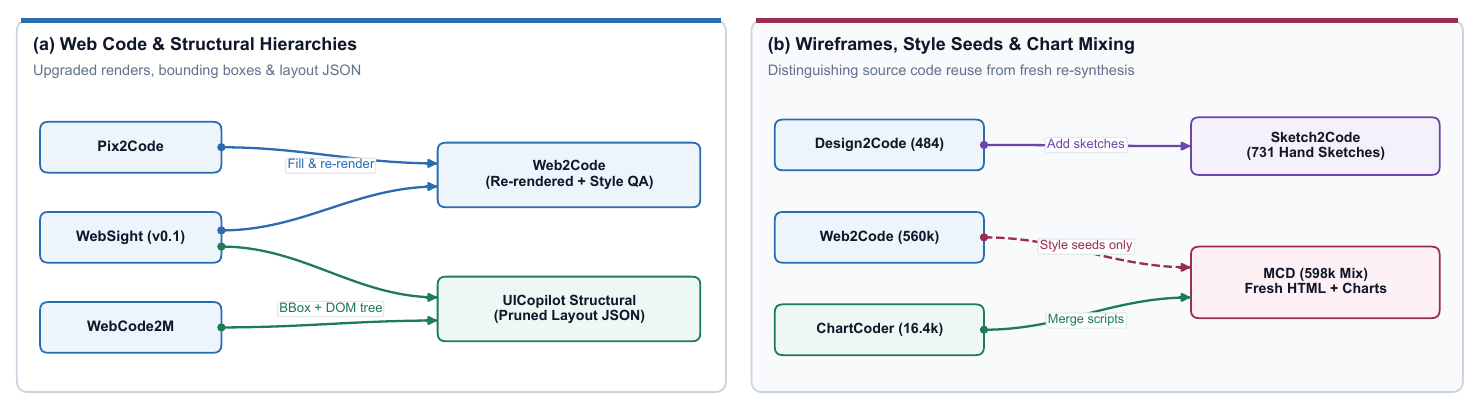}
\surveyfigcaption{Figure 66}{Sources and reuse of web, interface and chart code.}
\end{figure}

{\emergencystretch=2em MCD~\cite{r446} instead uses Web2Code~\cite{r451} screenshots as style seeds, generates fresh HTML, and re-renders new screenshots, so the new HTML is not recovered source code. MCD also incorporates 16.4k ChartCoder examples, whereas the standalone release is indexed as Chart2Code-160k~\cite{r455}, but the two snapshots are not known \mbox{to be identical.}\par}

\FloatBarrier

In the CAD lineage (Figure 67), the same underlying geometry can receive multiple layers of supervision: DeepCAD~\cite{r476} records modeling histories, Text2CAD~\cite{r477} adds multi-level design descriptions, and GenCAD-Code~\cite{r480} and Text-to-CadQuery~\cite{r479} translate operation sequences into executable CadQuery scripts, while Ortho2CAD~\cite{r482} draws on Zero-to-CAD 1M~\cite{r483}.

\begin{figure}[!htb]
\centering
\surveypicture{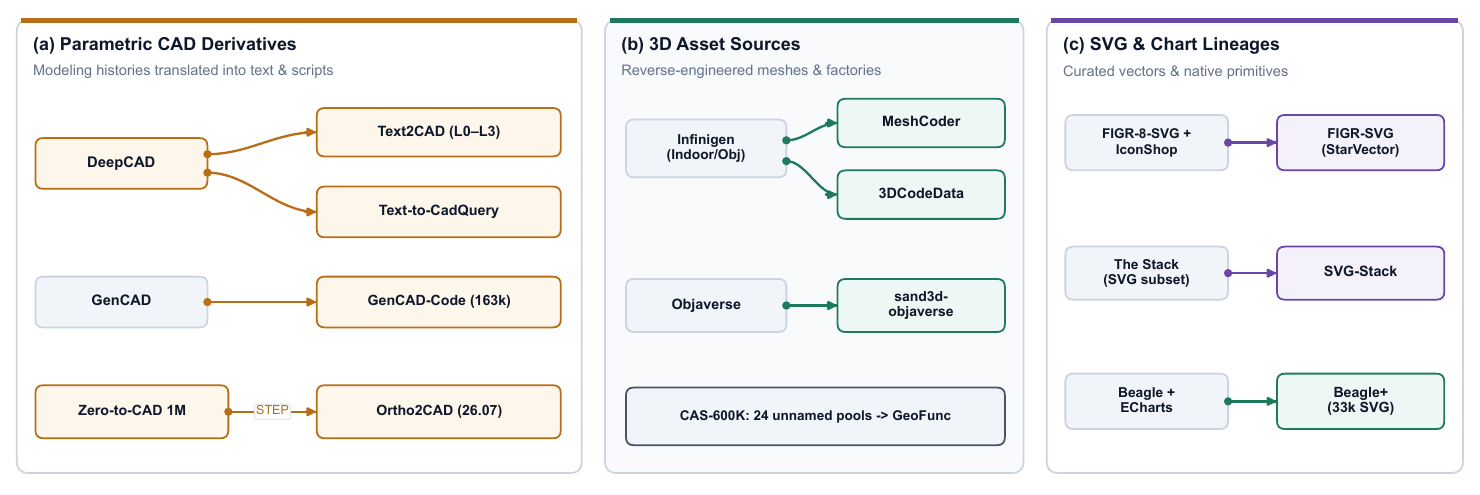}
\surveyfigcaption{Figure 67}{Reuse of CAD programs, 3D objects and vector graphics.}
\end{figure}

Shared geometry does not imply script inheritance: CADFS~\cite{r484} and DeepCAD share underlying Onshape objects without CADFS deriving from DeepCAD command sequences. Similarly, CAS-600K~\cite{r486} translates 24 public datasets into GeoFunc without enumerating all 24 sources by name, so matching file formats alone cannot establish a specific upstream link.

\FloatBarrier
\paragraph{Forward rendering, inverse reconstruction, and verification}\label{sec:4.1.5.2}

\textbf{Forward rendering versus inverse reconstruction.} Chart2Code~\cite{r455} starts from executable scripts and renders images, so rendering logs establish exact code-image provenance (Figure 68). RAP~\cite{r458} and sand3d-objaverse~\cite{r475} instead start from finished posters or 3D meshes and synthesize candidate programs. Even when a reconstructed script runs cleanly, its rendered layout or surface must still be checked against the original target, and reconstructed code cannot be treated as the original author's implementation. Existing pairs require neither re-rendering nor re-synthesis: Nougat~\cite{r454} focuses on aligning continuous LaTeX source to PDF page boundaries, while ArchCAD-400k~\cite{r481} corrects layer and instance labels directly on original vector CAD entities.

\begin{figure}[htb]
\centering
\surveypicture{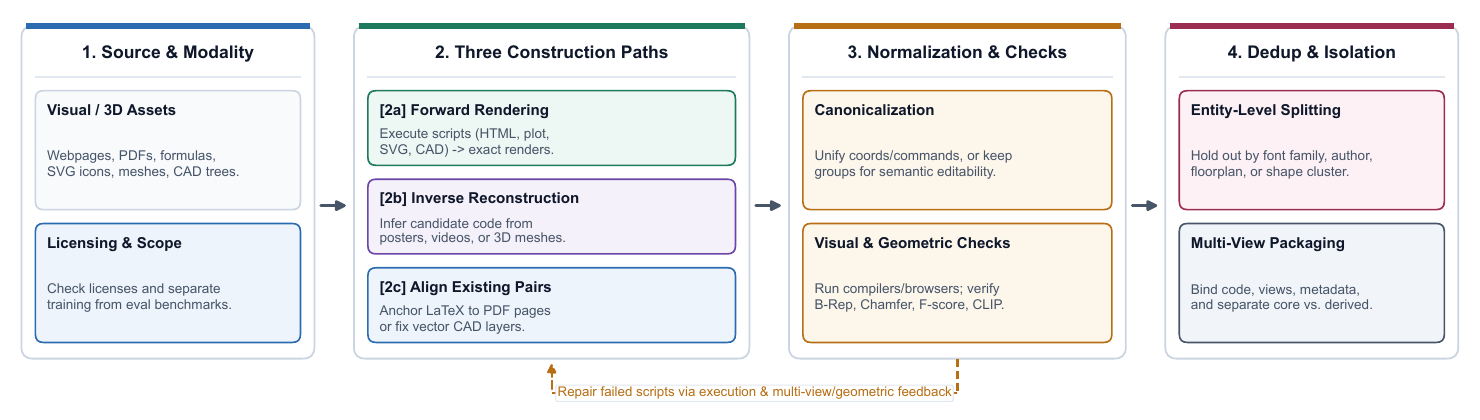}
\surveyfigcaption{Figure 68}{Constructing paired visual and code examples.}
\end{figure}

\textbf{Quality control and split isolation.} Normalization depends on what downstream editing must preserve. When geometric contour fidelity is the goal, unifying drawing primitives, coordinates, and path order reduces sequence ambiguity. When chart editing is the goal, flattening grouped data series into disconnected paths breaks semantic editability, so Beagle+~\cite{r457} keeps grouped primitives intact. Split isolation must match the unit of sharing: SVG-Fonts~\cite{r459} holds out entire font families, ArchCAD-400k keeps tiles from one floorplan in the same split, sand3d-objaverse isolates by creator and category, and CAS-600K~\cite{r486} removes cross-source geometric near-duplicates.

\paragraph{Five categories of multimodal code data compared}\label{sec:4.1.5.3}

\subparagraph*{(1) General Multimodal Code}

Tables 31-35 group the 49 resources in Figures 63-65 into general multimodal code, frontend web/UI, scientific documents/formulas/charts/posters, SVG, and 3D/CAD programs, ordered chronologically within each table.

\begingroup\surveyTableType
\setlength{\SurveyColSpace}{\dimexpr\linewidth-4\tabcolsep\relax}
\renewcommand{\arraystretch}{1.13}
\begin{longtable}{@{}>{\RaggedRight\arraybackslash}p{0.2\SurveyColSpace}>{\RaggedRight\arraybackslash}p{0.45\SurveyColSpace}>{\RaggedRight\arraybackslash}p{0.35\SurveyColSpace}@{}}
\surveyTableTitle{Table 31}{(1) Differentiated construction of general multimodal code data}\\[2pt]
\toprule
\rowcolor{surveytablehead}
\textbf{Dataset / date} &
\textbf{Construction and filtering} &
\textbf{Problems addressed and scope} \\
\midrule\endfirsthead
\surveyTableContinuation{Table 31}{(1) Differentiated construction of general multimodal code data}\\[2pt]
\toprule
\rowcolor{surveytablehead}
\textbf{Dataset / date} &
\textbf{Construction and filtering} &
\textbf{Problems addressed and scope} \\
\midrule\endhead
\midrule\endfoot
\bottomrule\endlastfoot
\surveyDatasetDate{MCD}{2025.08}{\cite{r446}} &
Draws 560,000 style seed screenshots from Web2Code to write fresh HTML and re-render 200,000 pairs, combines ChartCoder examples with normalized and visually/functionally scored real plotting scripts (46,000 pairs), adds image-bearing developer Q\&A with accepted answers plus pure algorithm samples, and runs SimHash against benchmarks. &
Link checks and rendering checks exclude stale URLs and empty plots. The corpus preserves plotting conventions and distinguishes explanatory figures from rendered output. The 598,000 examples span four subsets, not just image-code pairs. \\\addlinespace[3pt]
\surveyDatasetDate{PrismaCoder-\allowbreak{}2M (PrismaForge)}{2026.10}{\cite{r605}} &
Uses ASTs to split long scripts into single-image or single-scene units, verifies each format via browser, compiler, or parser while rejecting timeouts and empty renders, scores outputs with task-specific rubrics via independent models, and applies per-domain thresholds and long n-gram decontamination. &
Avoids mismatching whole projects against local renders, applies format-specific checks rather than one static screenshot criterion for animations or plots, and checks compliance separately from executability. \\
\surveyTableEndGuard
\end{longtable}\endgroup

\subparagraph*{(2) Frontend Web Pages and Interface Design}

Table 32 distinguishes synthetic DSL or HTML, paired DOMs and screenshots, and structural skeletons from the held-out Design2Code, Sketch2Code and CC-HARD benchmarks.

\begingroup\surveyTableType
\setlength{\SurveyColSpace}{\dimexpr\linewidth-4\tabcolsep\relax}
\renewcommand{\arraystretch}{1.13}
\begin{longtable}{@{}>{\RaggedRight\arraybackslash}p{0.2\SurveyColSpace}>{\RaggedRight\arraybackslash}p{0.45\SurveyColSpace}>{\RaggedRight\arraybackslash}p{0.35\SurveyColSpace}@{}}
\surveyTableTitle{Table 32}{(2) Differentiated construction of frontend web and interface design data}\\[2pt]
\toprule
\rowcolor{surveytablehead}
\textbf{Dataset / date} &
\textbf{Construction and filtering} &
\textbf{Problems addressed and scope} \\
\midrule\endfirsthead
\surveyTableContinuation{Table 32}{(2) Differentiated construction of frontend web and interface design data}\\[2pt]
\toprule
\rowcolor{surveytablehead}
\textbf{Dataset / date} &
\textbf{Construction and filtering} &
\textbf{Problems addressed and scope} \\
\midrule\endhead
\midrule\endfoot
\bottomrule\endlastfoot
\surveyDatasetDate{Pix2Code}{2017.05}{\cite{r447}} &
Sample components and hierarchies from a lightweight DSL with a constrained grammar. Compile each layout for the web, Android and iOS, retaining the DSL as the target. Deduplicate layouts and pair screenshots with sliding windows of preceding code tokens. &
Reduces lexical and styling variance across native UI code and yields cross-platform pairs without manual authoring. The fixed component library still limits coverage. \\\addlinespace[3pt]
\surveyDatasetDate{WebSight series}{2024.01}{\cite{r448}} &
Separates theme and layout ideation from HTML synthesis, upgrades v0.2 with Tailwind CSS, topical copy, and real images instead of monochrome placeholders, drops text-poor or off-topic pages, and captures full-page screenshots rather than fixed viewports. &
Limit repeated layouts but preserve long pages and varied aspect ratios. Align visible text and styling with the code. The two releases contain roughly 823k examples in v0.1 and 2M in v0.2. \\\addlinespace[3pt]
\surveyDatasetDate{Design2Code}{2024.03}{\cite{r449}} &
Collects real webpages linked from the C4 validation split, inlines styles, strips external scripts, replaces media with local placeholders, manually verifies standalone rendering to select 484 standard and 80 hard test cases, and color-codes text blocks on re-render to recover pixel boundaries. &
Isolates layout fidelity from external asset availability, catches style breakage after dependency removal, and reduces OCR false negatives in text-position scoring. Designed as a held-out evaluation benchmark. \\\addlinespace[3pt]
\surveyDatasetDate{WebCode2M}{2024.04}{\cite{r450}} &
Prunes invisible nodes and inactive CSS from crawled pages, trains a visual quality scorer on multi-dimensional human ratings alongside safety checks, extracts bounding boxes and DOM trees via browsers, deduplicates with perceptual hashing and manual checks, and stratifies by code length. &
Removes code unobservable from screenshots, filters broken styles and abnormal whitespace at scale, maps pixels to DOM hierarchy, and separates restoration difficulty for short and long pages. \\\addlinespace[3pt]
\surveyDatasetDate{Web2Code}{2024.07}{\cite{r451}} &
Web2Code generates styled pages, replaces Pix2Code placeholders and re-renders Pix2Code and WebSight pages with explicit styling prompts. It also generates questions about layout, colors, buttons and functions, and revises and deduplicates WebSRC questions. Of the 1,179.7k examples, 884.7k pair page images with HTML and 295k are QA pairs. &
Replaces meaningless placeholder text while linking screenshot reconstruction to explicit styling requirements and adding verifiable local visual-attribute QA in addition to full-code targets. \\\addlinespace[3pt]
\surveyDatasetDate{Sketch2Code}{2024.10}{\cite{r452}} &
The 484 Design2Code pages serve as references for 731 wireframes drawn by 21 vetted illustrators. Several illustrators cover some pages. A separate synthetic pipeline replaces images with crossed boxes and OCR text with perturbed lines. &
Tests generalization across varied hand-drawn styles on fixed target code rather than assuming polished screenshots. The synthetic pipeline is separate from the 731 manually drawn benchmark sketches. \\\addlinespace[3pt]
\surveyDatasetDate{UICopilot Structural Data}{2025.05}{\cite{r453}} &
Extracts or completes bounding boxes on WebSight v0.1 and WebCode2M, serializes tags, parent-child trees, and coordinates into JSON without fine-grained CSS or text, and prunes solid-color or sub-3\% nodes and pages left with fewer than 10 boxes. &
Decomposes long-page generation into predicting the coarse layout skeleton before local implementation, reducing interference from invisible nodes and minor decorations while acknowledging those details still matter in full rendering. \\\addlinespace[3pt]
\surveyDatasetDate{CC-HARD (LaTCoder)}{2025.08}{\cite{r606}} &
Experts select 128 Common Crawl webpages prioritizing tag diversity, nesting, and DOM depth over raw text length, paired with a recursive solid-line image-splitting method that protects OCR paragraph boxes before combining fragments that are too small. &
Separates genuinely complex DOM layouts from long yet simple pages and supplies uncut local inputs for long screenshots. Splitting is a processing method rather than a new page crawl, and CC-HARD serves as an evaluation benchmark. \\
\surveyTableEndGuard
\end{longtable}\endgroup

\subparagraph*{(3) Scientific Documents, Formulas, Charts, and Posters}

Table 33 covers academic page markup, printed and handwritten formula LaTeX, executable plotting scripts, editable chart SVGs, and paper-to-poster HTML templates.

\begingroup\surveyTableType
\setlength{\SurveyColSpace}{\dimexpr\linewidth-4\tabcolsep\relax}
\renewcommand{\arraystretch}{1.13}
\begin{longtable}{@{}>{\RaggedRight\arraybackslash}p{0.2\SurveyColSpace}>{\RaggedRight\arraybackslash}p{0.45\SurveyColSpace}>{\RaggedRight\arraybackslash}p{0.35\SurveyColSpace}@{}}
\surveyTableTitle{Table 33}{(3) Differentiated construction of scientific document, formula, chart, and poster code data}\\[2pt]
\toprule
\rowcolor{surveytablehead}
\textbf{Dataset / date} &
\textbf{Construction and filtering} &
\textbf{Problems addressed and scope} \\
\midrule\endfirsthead
\surveyTableContinuation{Table 33}{(3) Differentiated construction of scientific document, formula, chart, and poster code data}\\[2pt]
\toprule
\rowcolor{surveytablehead}
\textbf{Dataset / date} &
\textbf{Construction and filtering} &
\textbf{Problems addressed and scope} \\
\midrule\endhead
\midrule\endfoot
\bottomrule\endlastfoot
\surveyDatasetDate{Nougat page corpus}{2023.08}{\cite{r454}} &
Converts paper LaTeX/XML into unified MultiMarkdown with expanded macros, formulas, tables, and captions, locates continuous source page breaks via embedded PDF text to reposition floating elements, drops badly aligned pages, and adds simulated scan degradation and target perturbations. &
Reduces equivalent mathematical markup variants and resolves pagination mismatch for floating tables and figures that raw PDF cropping cannot label, while dropping misaligned pages and limiting hallucinations attributable to language priors. \\\addlinespace[3pt]
\surveyDatasetDate{UniMER-1M}{2024.04}{\cite{r607}} &
Resamples printed formulas by length to preserve complex expressions, adds CROHME and HME100K handwritten data, canonicalizes equivalent LaTeX across multi-line environments, renders printed formulas across eight fonts, varied resolutions, and simulated degradation, and checks test overlaps via perceptual hashing and human correction. &
Standard print, complex print and handwriting all appear. The construction limits shortcuts from fonts and scan cues, and keeps real test screenshots separate from synthetic training data. \\\addlinespace[3pt]
\surveyDatasetDate{Plot2Code}{2024.05}{\cite{r657}} &
Plot2Code pairs 368 executable plots with source code and text instructions. The collection comprises 132 plots selected from six types in the Matplotlib gallery and 236 Plotly plots: 150 in Python and 86 in R. The evaluation measures code pass rate and text matching, and compares each rendering against the reference plot. &
Tests faithful plot-to-code synthesis across libraries and reveals that text-dense scientific plots remain hard without textual hints. The release is a held-out benchmark. \\\addlinespace[3pt]
\surveyDatasetDate{ChartMimic}{2024.06}{\cite{r658}} &
Collects 4,800 human-curated figure, instruction and code triplets spanning authentic scientific charts across 18 regular and 4 advanced chart types (201 subcategories), defining Direct Mimic and Customized Mimic tasks graded by multi-level execution and similarity between the rendered charts. &
Tests both exact chart reproduction and transferring visual layout to customized new data from papers. Serves as a held-out chart-to-code evaluation benchmark rather than a training corpus. \\\addlinespace[3pt]
\surveyDatasetDate{Chart2Code-\allowbreak{}160k (ChartCoder)}{2024.11}{\cite{r455}} &
Constrains generation across 27 chart types and 79 runnable templates with synthesized topics, values, axes, and legends, samples plotting functions and decorations explicitly, executes scripts to reject empty or overlapping plots, and structures code into four ordered stages (layout, data/color, decoration, assembly). &
Varies chart types and numerical content beyond title swaps, adds rare visual details such as error bars and hatchings, and localizes omitted series or styling errors to specific code blocks. \\\addlinespace[3pt]
\surveyDatasetDate{MER-17M}{2025.12}{\cite{r456}} &
Parse inline, display and multi-line math from LaTeX trees, removing external references and repairing delimiters. Render at high resolution with CMER-Fit aspect-ratio adjustment. After visual deduplication, construct balanced CMER-3M and CMER-Bench sets with explicit structural markup. &
Prevents invisible cross-references from polluting formula labels, preserves tiny symbols in wide or tall multi-line formulas, and balances complexity while exposing 2D fraction and script structure in the output token sequence. \\\addlinespace[3pt]
\surveyDatasetDate{Beagle+}{2026.03}{\cite{r457}} &
Combines multi-tool Beagle charts with ECharts examples while excluding structurally divergent D3 subsets, normalizes canvases, inlines styles, and merges transforms while keeping series grouping and native primitives (rectangles, circles, lines), rendering 33,000 paired rasters under code-length bounds. &
Reduces exporter syntax noise while preserving semantic editability so entire data series or single elements remain selectable without truncating SVG structures. \\\addlinespace[3pt]
\surveyDatasetDate{RAP (RAP-25K / RAP-150)}{2026.10}{\cite{r458}} &
Pairs papers with human-designed posters stratified by domain, task, and method with held-out domain tests, infers text, image, and decorative slots with OCR-estimated font sizes to reconstruct fillable HTML/CSS templates, re-renders for pixel and layout comparison, and links source paper figures. &
Provides grounded content sources and human design references beyond static bounding boxes, separating runnable templates from faithful layout reconstructions and checking figure placement. \\
\surveyTableEndGuard
\end{longtable}\endgroup

\subparagraph*{(4) Scalable Vector Graphics}

Table 34 tracks canonicalization of font glyphs, monochrome and multi-color icons, real repository SVGs, and multi-task vector understanding and generation corpora.

\begingroup\surveyTableType
\setlength{\SurveyColSpace}{\dimexpr\linewidth-4\tabcolsep\relax}
\renewcommand{\arraystretch}{1.13}
\begin{longtable}{@{}>{\RaggedRight\arraybackslash}p{0.2\SurveyColSpace}>{\RaggedRight\arraybackslash}p{0.45\SurveyColSpace}>{\RaggedRight\arraybackslash}p{0.35\SurveyColSpace}@{}}
\surveyTableTitle{Table 34}{(4) Differentiated construction of scalable vector graphics data}\\[2pt]
\toprule
\rowcolor{surveytablehead}
\textbf{Dataset / date} &
\textbf{Construction and filtering} &
\textbf{Problems addressed and scope} \\
\midrule\endfirsthead
\surveyTableContinuation{Table 34}{(4) Differentiated construction of scalable vector graphics data}\\[2pt]
\toprule
\rowcolor{surveytablehead}
\textbf{Dataset / date} &
\textbf{Construction and filtering} &
\textbf{Problems addressed and scope} \\
\midrule\endhead
\midrule\endfoot
\bottomrule\endlastfoot
\surveyDatasetDate{SVG-Fonts}{2019.04}{\cite{r459}} &
Extracts glyph contours aligned by font metrics and baselines, consolidates curves into a compact command set with standardized contour start points and winding directions, supports optional raster pairing, and splits by font family rather than individual glyph. &
Prevents font-grid differences from masquerading as shape variation, reduces sequence ambiguity for closed contours with inner holes, and prevents cross-split leakage across weights of the same family. \\\addlinespace[3pt]
\surveyDatasetDate{SVG-Icons8}{2020.07}{\cite{r460}} &
Selects consistently styled icons across 56 categories, converts complex primitives to path commands, detects sharp corners before simplifying collinear points and refitting curves, fixes path starts and directions, quantizes coordinates, with separate representations for strokes, fills and holes. &
Studies geometric structure under controlled style, avoids smoothing away sharp corners or wasting tokens on dense control points, and removes implicit winding ambiguity for cut-outs. \\\addlinespace[3pt]
\surveyDatasetDate{FIGR-SVG (StarVector curated)}{2023.12}{\cite{r461}} &
Start from monochrome FIGR-8-SVG contours and expanded IconShop captions, preserving the links between tags, text and code. Standardize viewports and drop empty renders and overly long code. The 270k/27k/3k experimental split is distinct from the curated 1.33M release. &
Aligns sparse category tags and natural captions to the same contour, removes unclosed or blank outputs, and distinguishes full archive counts from the partitions used in individual experiments. \\\addlinespace[3pt]
\surveyDatasetDate{SVGX-SFT-1M}{2024.12}{\cite{r462}} &
Starts from about 250,000 human-designed graphics, normalizes canvases and coordinate precision into both raw SVG and 55-symbol compact encodings, adds global and group-level captions and primitive counts, and organizes generation, understanding, and hierarchy alignment across five task types. &
Reduces fragmented XML tokenization and maps visual regions to specific element groups. Million-scale counts reflect derived task examples rather than one million distinct source graphics. \\\addlinespace[3pt]
\surveyDatasetDate{SVG-Stack}{2025.01}{\cite{r463}} &
Cleans and deduplicates permissively licensed SVG files from The Stack while preserving text, gradients, and native primitives beyond bare paths, generates dual visual captions filtered by CLIP similarity, and applies code-space geometric, color, and curve augmentations before rendering the modified code. &
Retains real engineering syntax and diagram text, filters off-image captions, and keeps augmented rasters strictly synchronized with modified SVG source. \\\addlinespace[3pt]
\surveyDatasetDate{ColorSVG-\allowbreak{}100K}{2025.03}{\cite{r464}} &
Combines fill attributes, rendered pixels, and black-pixel ratios to reject monochrome graphics, propagates group attributes to child elements before flattening paths onto a unified canvas, and selects 500 frequent categories with labels screened by CLIP and samples drawn by stratum. &
Ensures genuine visual color beyond nominal code attributes, avoids losing inherited fills or transforms when ungrouping, and reduces noisy web category labels. \\\addlinespace[3pt]
\surveyDatasetDate{MMSVG-2M}{2025.04}{\cite{r465}} &
Stratifies icons, illustrations, and characters, synthesizes vector-style character bitmaps from references before vectorizing with PSNR/SSIM checks, unifies paths and fills into six command types, and verifies re-rendered captions with image-text similarity. &
Supplies complex multi-part character graphics rather than relying on simple icons, harmonizes representations across sources, and separates vectorization distortion from caption accuracy. \\\addlinespace[3pt]
\surveyDatasetDate{SVG-1M}{2025.08}{\cite{r466}} &
Defines four difficulty tiers combining color count and path length under compact absolute-coordinate commands, augments scarce multi-color icons via path and palette swaps, pairs monochrome items with coarse/fine captions, and adds human-checked step-by-step design notes for complex color items. &
Links code complexity and visual color in one difficulty axis, expands color diversity without inflating object-category counts, and matches supervision granularity to the complexity of each graphic. \\\addlinespace[3pt]
\surveyDatasetDate{UniSVG}{2025.08}{\cite{r467}} &
Filters source SVGs by renderability, perceptual hash, and curve count into 525k items, builds SVGDES descriptions covering structure, color, category, and purpose alongside code-extracted verifiable attributes, and separates image-to-code, text-to-code, and difficulty-tiered understanding tasks. &
Curbs visual near-duplicates and runaway paths, separates code-countable facts from interpretive descriptions, and avoids letting generation scores stand in as a measure of understanding the graphic. \\\addlinespace[3pt]
\surveyDatasetDate{HeisenVec}{2025.09}{\cite{r468}} &
Deterministically inlines styles, fuses transforms, and quantizes coordinates into four path commands, compares original versus normalized renders via DINOv2 similarity to drop distortions, writes four short-to-long captions per graphic, and compresses long sequences with 17 domain symbols. &
Removes authoring-tool syntax discrepancies and bounds loss from gradient simplification or integer rounding rather than assuming lossless normalization. Four captions still refer to one underlying graphic. \\\addlinespace[3pt]
\surveyDatasetDate{VCode}{2025.11}{\cite{r660}} &
Repurposes 464 visual question-answering pairs from MM-Vet (218), MMMU (146), and CV-Bench (100) into an image-to-SVG symbolic-representation benchmark, evaluating fidelity via CodeVQA (answering questions over the rendered SVG). &
Evaluates whether generated SVG code preserves task-relevant symbolic semantics for downstream reasoning rather than pixel similarity alone. The dataset is a benchmark rather than a training corpus. \\
\surveyTableEndGuard
\end{longtable}\endgroup

\subparagraph*{(5) 3D Assets, Scenes, and CAD Programs}

Table 35 lists Blender/OpenUSD 3D scripts, parametric CAD operation histories (Onshape/CadQuery/OpenSCAD/GeoFunc), and architectural 2D vector drawings (ArchCAD-400k).

\begingroup\surveyTableType
\setlength{\SurveyColSpace}{\dimexpr\linewidth-4\tabcolsep\relax}
\renewcommand{\arraystretch}{1.13}
\begin{longtable}{@{}>{\RaggedRight\arraybackslash}p{0.2\SurveyColSpace}>{\RaggedRight\arraybackslash}p{0.45\SurveyColSpace}>{\RaggedRight\arraybackslash}p{0.35\SurveyColSpace}@{}}
\surveyTableTitle{Table 35}{(5) Differentiated construction of 3D asset, scene, and CAD program data}\\[2pt]
\toprule
\rowcolor{surveytablehead}
\textbf{Dataset / date} &
\textbf{Construction and filtering} &
\textbf{Problems addressed and scope} \\
\midrule\endfirsthead
\surveyTableContinuation{Table 35}{(5) Differentiated construction of 3D asset, scene, and CAD program data}\\[2pt]
\toprule
\rowcolor{surveytablehead}
\textbf{Dataset / date} &
\textbf{Construction and filtering} &
\textbf{Problems addressed and scope} \\
\midrule\endhead
\midrule\endfoot
\bottomrule\endlastfoot
\surveyDatasetDate{DeepCAD}{2021.07}{\cite{r476}} &
Follow ABC links to Onshape feature trees and extract the sketch-and-extrude history, including lines, arcs, circles and extrusions. Normalize 3D coordinates and encode continuous parameters as fixed-length sequences with 256 discrete levels. &
Each solid is represented by an ordered sequence of discrete, replayable operations. The representation excludes advanced features such as lofts and NURBS surfaces. \\\addlinespace[3pt]
\surveyDatasetDate{BlendNet}{2024.12}{\cite{r469}} &
Organizes prompts across object category, description style, and complexity with deduplication, renders generated Blender scripts from four viewpoints to check shape, proportion, and layout against instructions, and separates automated checks from double-blind human review with third-party adjudication. &
Avoids narrow prompt concentration and single-view occlusion errors, keeping human verification for color and sizing rather than equating script execution with satisfying the instruction. \\\addlinespace[3pt]
\surveyDatasetDate{Text2CAD}{2024.12}{\cite{r477}} &
Extracts minimal geometric metadata from DeepCAD, renders multi-view observations of both final solids and intermediate states, generates L0-L3 descriptions from high-level shape summaries down to exact engineering dimensions, and filters via visual consistency and review by designers. &
Strips random IDs while pairing everyday shape descriptions with exact radii, planes, and extrusion distances, catching captions that match globally while misstating individual parameter values. \\\addlinespace[3pt]
\surveyDatasetDate{CAD-Recode}{2025.01}{\cite{r478}} &
Synthesizes random 2D contours with valid inner/outer loops and extrudes or merges them across reference planes without real CAD seeds, normalizes and quantizes parameters while folding low-level steps into box/cylinder primitives, and executes every script to verify B-Rep validity and remove sequence duplicates. &
Produces large-scale exact program-geometry pairs by rule, avoids verbose low-level repetition, and filters syntactically valid yet solids with degenerate geometry. \\\addlinespace[3pt]
\surveyDatasetDate{VLMaterial}{2025.02}{\cite{r470}} &
Traverses backward from Blender material output nodes to prune unused subgraphs and expand custom node groups, uses rendered JPEG size to drop degenerate textures, crosses material graphs to create new topologies, and applies sparse type-aware parameter perturbations with re-rendering (1,640 seeds expanded to over 550,000 pairs). &
Isolates computations that actually affect surface appearance and separates new material topologies from parameter variants while preventing code bloat or outputs with a single flat color. \\\addlinespace[3pt]
\surveyDatasetDate{Text-\allowbreak{}to-\allowbreak{}CadQuery}{2025.05}{\cite{r479}} &
Aligns DeepCAD operation histories with Text2CAD tiered prompts to translate closed sequences into CadQuery via both deterministic API mappings and model-assisted rewrites, checking runnable candidates with geometric kernel validation, point-cloud distance, and inspection from multiple views. &
Links text, Python CAD script, and 3D geometry in one record and contrasts strict translation against flexible idioms. Execution success alone does not exclude geometric drift, and reported distance tiers depend on the implementation. \\\addlinespace[3pt]
\surveyDatasetDate{GenCAD-Code}{2025.05}{\cite{r480}} &
Deterministically translates GenCAD workplanes, closed sketches, extrusions, and Booleans into CadQuery with a unified final solid variable, binds each script to the original five grayscale isometric views (standard plus scaled variants), and drops failed conversions to retain 163,671 records. &
Makes proprietary operation tokens executable in standard Python while preserving one-to-one alignment with existing views (noting the five scaled renders are not five distinct camera angles). Literal translation preserves replayability at the cost of verbosity. \\\addlinespace[3pt]
\surveyDatasetDate{CAD-VGDrawing (Drawing2CAD)}{2025.08}{\cite{r659}} &
Generates four-view 2D vector engineering drawings (Front, Top, Right, FrontTopRight) in SVG command sequences from DeepCAD solids via FreeCAD, filters invalid projections and sequences over 100 commands, and releases 157,591 paired SVG-to-CAD operation sequences (90/5/5 split). &
Links exact 2D vector drawing primitives directly to 3D parametric CAD commands without raster-image information loss, filling the gap between engineering drafting and 3D program synthesis. \\\addlinespace[3pt]
\surveyDatasetDate{MeshCoder (with object corpus)}{2025.10}{\cite{r471}} &
Synthesizes millions of part point clouds and scripts via sweep, bridge, Boolean, and array operators, then segments Infinigen-Indoor objects into named parts, infers canonical part code, transforms parts back into spatial assembly order, and requires every individual part to pass a Chamfer-distance threshold. &
Eliminates manual full-object scripting, preserves independently editable components such as legs and seats without arbitrary ordering noise, and prevents global averages from hiding part errors. The roughly 1M object pairs count whole assemblies rather than parts. \\\addlinespace[3pt]
\surveyDatasetDate{ArchCAD-400k}{2025.10}{\cite{r481}} &
Filters real architectural CAD drawings by layer naming conventions, infers classes and instances from layers and blocks with expert correction directly on vector entities, tiles drawings at standard physical scale, anonymizes and isolates by source drawing, and exports PNG, SVG, and per-entity annotations. &
Uses native CAD layer structure to cut manual tracing and avoid raster-occlusion misassignment while isolating adjacent tiles from crossing splits. Provides 2D architectural vector entity labeling rather than executable 3D modeling history. \\\addlinespace[3pt]
\surveyDatasetDate{Zero-to-CAD 1M}{2026.04}{\cite{r483}} &
Authors specifications across 65 mechanical part categories before generating parameterized scripts, repairs failures using execution logs, API docs, and deterministic geometric checks (positive volume, single connected component, valid topology, minimal faces), and clusters eight-view features into a 100,000-item diverse subset. &
Prevents generators from collapsing onto trivial extrusions and rejects syntactically valid fractured or degenerate solids, though kernel validity alone does not establish that engineering requirements are met. \\\addlinespace[3pt]
\surveyDatasetDate{3DCodeData (with 3DCodeBench)}{2026.05}{\cite{r472}} &
Extracts standalone Blender 5.0 scripts from the Infinigen object factory using execution checks, mesh analysis, multi-view comparison, and manual repair, keeping both material and pure-geometry code, four views, and meshes per instance while separating appearance, modeling-step, and parameter labels. &
Removes heavy upstream repository dependencies and catches post-migration topology shifts while letting geometry and material checks run independently. Roughly 13,000 paired instances do not represent 26,000 distinct objects. \\\addlinespace[3pt]
\surveyDatasetDate{CADFS}{2026.05}{\cite{r484}} &
Reconstruct native FeatureScript for 15 Onshape operation types. Make parameters explicit, unify units and rewrite topological queries and random IDs. Replay scripts in the original engine to compare geometry and deduplicate code and shapes. Separate models draft and audit the stepwise instructions. &
Expands beyond sketch-and-extrude to fillets, chamfers, and lofts with intact face/edge references, verifies that syntax cleanup preserves exact geometry, and reduces text-operation misalignment. \\\addlinespace[3pt]
\surveyDatasetDate{BenchCAD}{2026.05}{\cite{r661}} &
Collects 17,900 execution-verified CadQuery programs across 106 industrial part families (such as gears, springs, and drills), paired with BenchCAD-QA (2,400 image/code numeric QA items) and BenchCAD-Edit (748 dimensional and structural edit pairs) under the CC-BY-4.0 license. &
Tests realistic industrial CAD operations including sweeps, lofts, and twist-extrudes across unseen part families, serving as a held-out multimodal CAD evaluation suite. \\\addlinespace[3pt]
\surveyDatasetDate{Ortho2CAD drawings}{2026.07}{\cite{r482}} &
Generates first-angle orthographic three-view drawings from multi-source STEP solids (including Zero-to-CAD 1M) using solid visible contours, dashed hidden lines, and three global dimensions, keeps partial views from timed-out runs, and adds manual local dimension labels on 100 Fusion 360 test parts for which no standard CadQuery script is available. &
Encodes internal topology and scale explicitly in 2D engineering views, enables testing under incomplete evidence, and isolates annotation-density effects on fixed parts while distinguishing script-backed from geometry-only references. \\\addlinespace[3pt]
\surveyDatasetDate{CodeCAD v2}{2026.08}{\cite{r485}} &
Version 2 contains 76,047 human-written OpenSCAD models after additional filtering. Each record links source code and a rendered thumbnail to creator and license metadata. In v2, descriptions framed as construction instructions use both source geometry and the rendering as context. &
The source code identifies operations that the thumbnail and original title leave implicit. The generated instructions describe the design rather than recording the steps taken by its creator. \\\addlinespace[3pt]
\surveyDatasetDate{BlenderLore}{2026.09}{\cite{r473}} &
Aligns Blender tutorial frames, narration, hotkeys, and UI states chronologically to reconstruct editing sequences, restores project dependencies as executable scripts verified against multi-view or animation references by experts, and recombines verified modeling, material, and motion methods across tutorials. &
The project reports about 22,000 project instances associated with more than 3,000 tutorial videos. A project instance can reflect repair, reconstruction or reuse across tutorials. The instance count is not the number of independently recorded videos. \\\addlinespace[3pt]
\surveyDatasetDate{3DCodeVerse-\allowbreak{}2M}{2026.10}{\cite{r474}} &
Deterministically converts open-source 3D projects and custom formats while bundling code, assets, and runtime environments, decomposes scarce scenes and repairs scripts via execution, contact/collision checks, and multi-view feedback, and attaches brief, detailed, and step-by-step captions with verification logs. &
Improves cross-language reproducibility and separates merely compilable scenes from physically plausible layouts without floating or interpenetrating parts. Roughly 269.6k core programs expand into 2.028M task examples not 2M unique shapes. \\\addlinespace[3pt]
\surveyDatasetDate{sand3d-\allowbreak{}objaverse}{2026.11}{\cite{r475}} &
Selects hard-surface Objaverse assets by license and operator expressiveness with attribution preserved, reverse-engineers 66,887 meshes into Python \texttt{sand3d} programs (exporting OpenUSD and renders) that define named parametric parts and assembly relations, filters by surface F-score plus active-joint checks, and splits by creator and category. &
Turns hard-to-edit triangle meshes into adjustable parametric assemblies, prevents global similarity from hiding joint faults, and keeps each creator's assets in one split. \\\addlinespace[3pt]
\surveyDatasetDate{CAS-600K}{2026.12}{\cite{r486}} &
Translates 24 sources across 12 3D/CAD formats into GeoFunc while preserving named parameters, canonicalizes code, checks Chamfer distance, renders multi-view observations, balances oversized pools, bounds complexity, and excludes benchmark overlaps. &
Builds a unified cross-format parametric representation instead of flattening logic into vertex lists, separates runnable translation from shape-preserving translation, and prevents duplicate geometries from crossing splits under different formats. \\
\surveyTableEndGuard
\end{longtable}\endgroup

\subsection{Multi-Image and Image-Text Interaction}\label{sec:4.2}

\subsubsection{GUI and CUA}\label{sec:4.2.1}

In a graphical user interface (GUI), a computer-use agent (CUA) must act on what is visible at the time of the decision (Section~\ref{sec:2.3}). Consider the instruction ``export this file.'' A screenshot can locate the Export button. A recording can show that a dialog appeared, but may not reveal whether the user clicked the button or pressed a shortcut. A synchronized input log can resolve that ambiguity. Even then, opening the dialog does not establish that the file was saved.

The evidence recorded during a GUI session determines what counts as one sample. Computer Use Large~\cite{r537} provides screen recordings without native input events. RealCUA~\cite{r538} synchronizes video and input events and groups steps into tasks and workflows. A video clip, a labeled action, and a complete task trajectory therefore represent different units (Tables 36-40).

\paragraph{Timeline and action-representation evolution of GUI trajectory data}\label{sec:4.2.1.1}

Figures 69-71 show two shifts in emphasis.

\begin{figure}[!htb]
\centering
\surveypicture{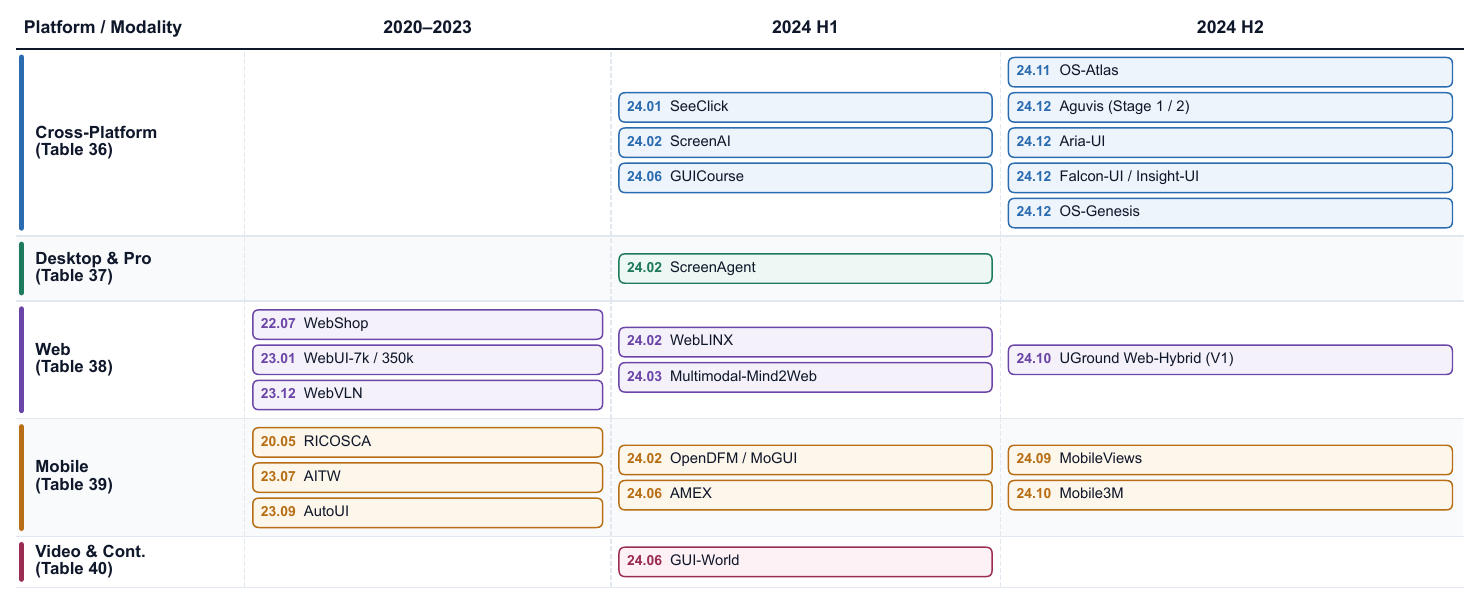}
\surveyfigcaption{Figure 69}{GUI and computer-use data from 2020 to 2024.}
\end{figure}

Early mobile and web resources include RICOSCA~\cite{r524} and WebShop~\cite{r516}. From 2023 onward, ScreenAgent~\cite{r503}, ScreenAI~\cite{r504}, SeeClick~\cite{r487}, OS-Atlas~\cite{r489}, and Aria-UI~\cite{r491} broadened coverage across mobile, web, and desktop interfaces. TongUI/GUI-Net and GUI-Net-1M are grouped, and WebUI subsets, Aguvis stages, and WebChain versions keep their names without duplicate project counting.

\FloatBarrier

The 2025 entries emphasize functional annotation, tutorial-inferred trajectories, and real desktop or professional software use, as in UI-TARS~\cite{r494}, TongUI/GUI-Net~\cite{r496}, Jedi~\cite{r505}, MONDAY~\cite{r530}, VideoCAD~\cite{r535}, AgentNet (OpenCUA)~\cite{r498}, and GUI-Drag~\cite{r508}.

\begin{figure}[!htb]
\centering
\surveypicture{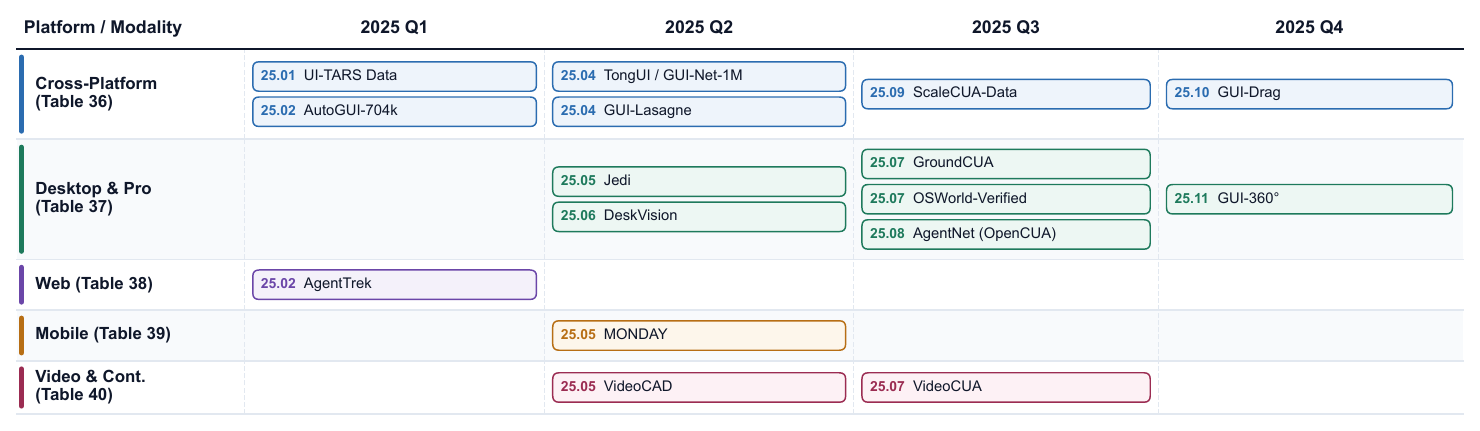}
\surveyfigcaption{Figure 70}{GUI and computer-use data in 2025.}
\end{figure}

The 2026 entries extend to diverse action representations, professional workflows, and long-horizon observation, including WebChain~\cite{r522}, ToolCUA~\cite{r511}, FigmaTrace~\cite{r514}, DeskForge-1M~\cite{r515}, ScreenRef~\cite{r501}, T2T~\cite{r502}, RealCUA~\cite{r538}, and MolmoWebMix2~\cite{r523}.

\FloatBarrier

Figures 69-71 organize entries by platform modality and entry month (same-month items are not ordered).

\begin{figure}[!htb]
\centering
\surveypicture{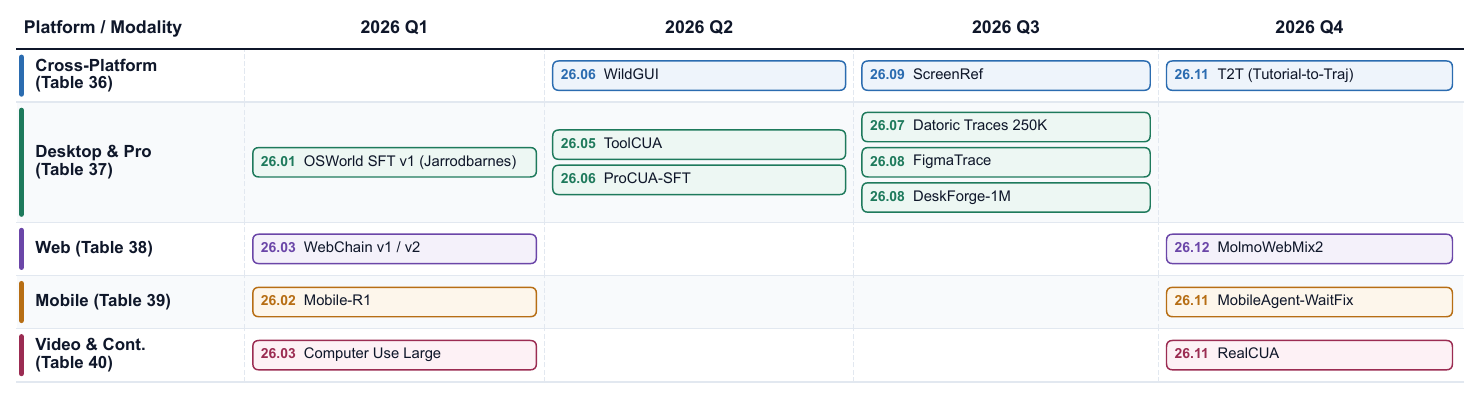}
\surveyfigcaption{Figure 71}{GUI and computer-use data in 2026.}
\end{figure}

\FloatBarrier

Figures 72 and 73 show two patterns of reuse.

\begin{figure}[!htb]
\centering
\surveypicture{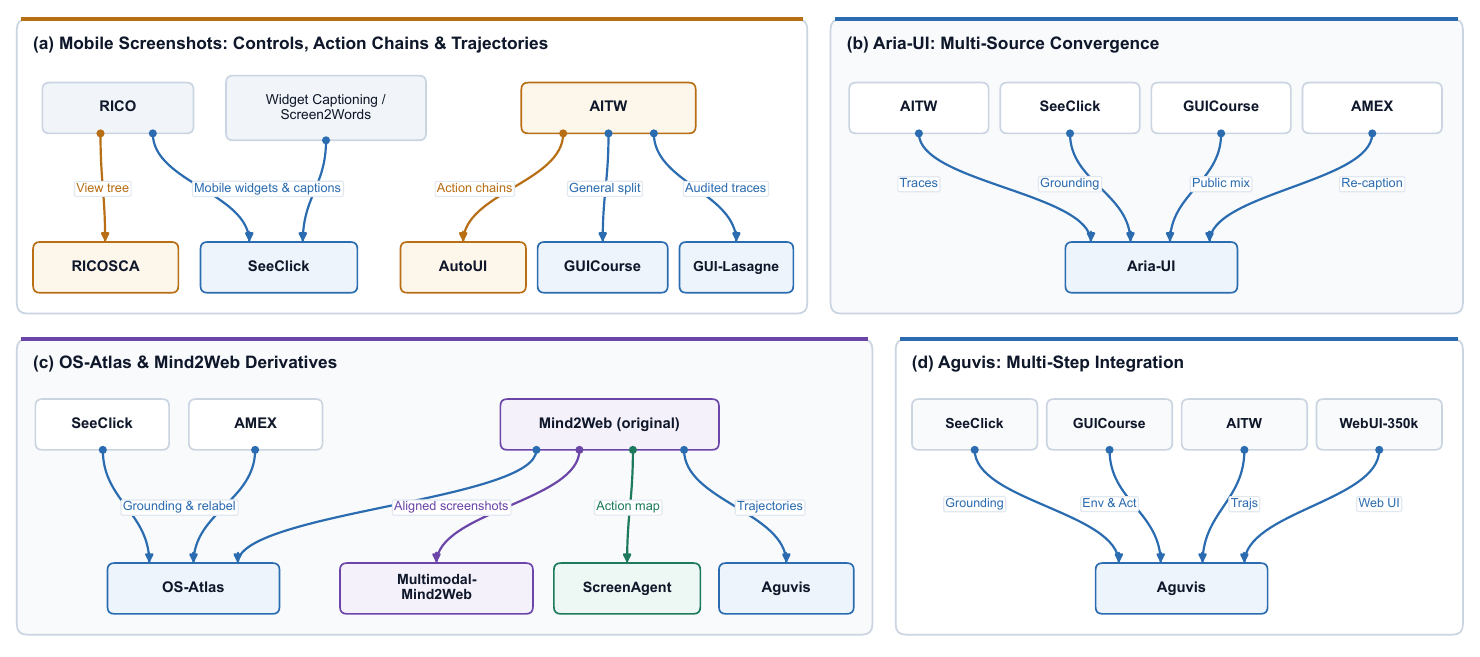}
\surveyfigcaption{Figure 72}{Reuse of mobile screenshots, tasks and user actions.}
\end{figure}

One pattern keeps the same interaction records while changing the action representation: AITW~\cite{r610} mobile logs are encoded as action chains in AutoUI~\cite{r525}, mapped into a cross-platform action space in GUICourse~\cite{r488}, and audited for step instruction generation in GUI-Lasagne~\cite{r497}.

Arrows indicate upstream screenshots, elements, tasks, or trajectories entering downstream datasets. Sharing a platform, benchmark, or annotator model alone does not constitute a data dependency.

\FloatBarrier

A second pattern keeps upstream screenshots while changing the prediction target: GUI-Drag~\cite{r508} draws text-dense screens from Jedi~\cite{r505} and UGround~\cite{r520} but annotates text-selection endpoints rather than click centers. GroundCUA~\cite{r507} and VideoCUA~\cite{r536} are paired outputs from the same capture engine, recording all visible controls in a keyframe versus continuous video with millisecond inputs, linked by \texttt{groundcua\_id} rather than reconstructed from screenshots. Aria-UI~\cite{r491} lists AutoGUI, but entry dates alone do not confirm AutoGUI-704k~\cite{r495} as the version used. TongUI~\cite{r496} uses UI-TARS~\cite{r494} as an annotator without inheriting the UI-TARS dataset. The dashed link from GroundCUA to VideoCUA indexes existing records. It does not reconstruct video from screenshots.

\begin{figure}[htb]
\centering
\surveypicture{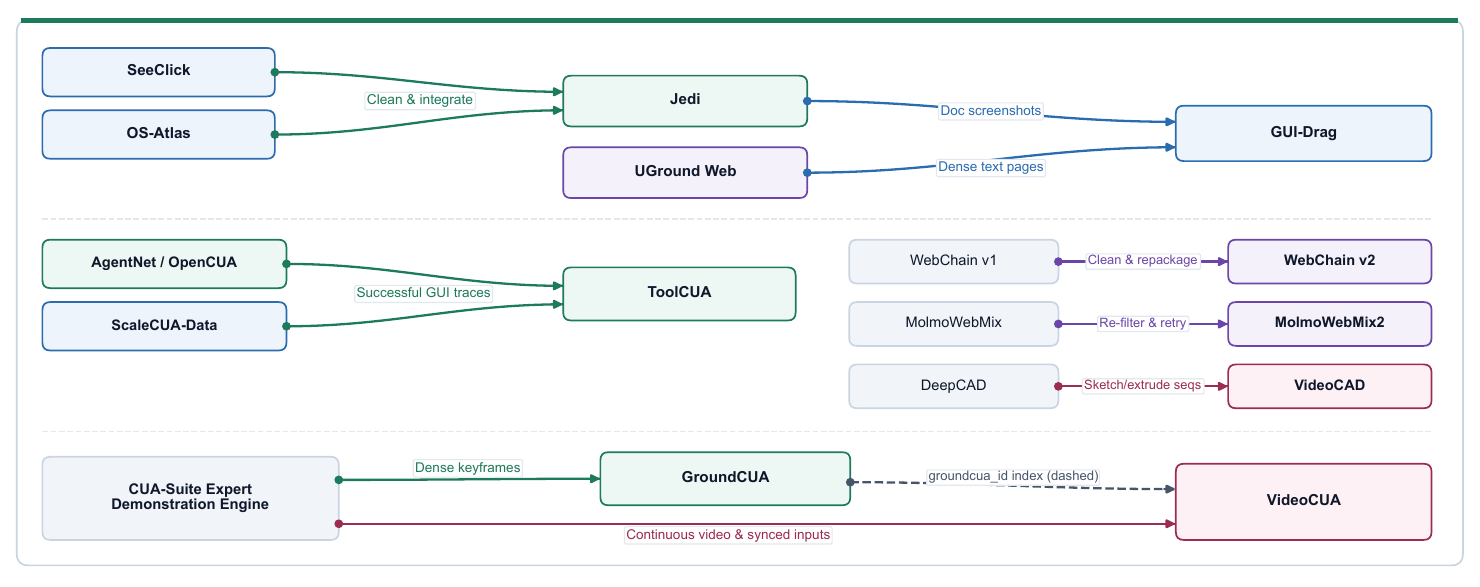}
\surveyfigcaption{Figure 73}{Desktop and web inputs, CAD workflows, and video indices.}
\end{figure}

\FloatBarrier
\paragraph{UI evidence collection, alignment, and trajectory construction}\label{sec:4.2.1.2}

\textbf{Collection and alignment.} Static paths must verify that structural nodes correspond to visible objects on screen (Figure 74). Web DOM and accessibility trees supply names and bounding boxes, yet nodes can lie outside the viewport, sit behind upper windows, or carry semantic labels without visible text. Interactive paths must capture what the operator saw at the moment of decision by aggregating raw key, scroll, and pointer events into semantic actions and aligning pre-action frames (before cursor pre-movement) with post-action states. For recordings without native input logs, captions, cursors, and local frame diffs remain candidate evidence: some pipelines infer and verify actions, whereas others release clean visual streams without unverified action labels. The three input paths reflect distinct evidence conditions. Convergence indicates shared quality criteria rather than requiring every project to execute all steps.

\begin{figure}[htb]
\centering
\surveypicture{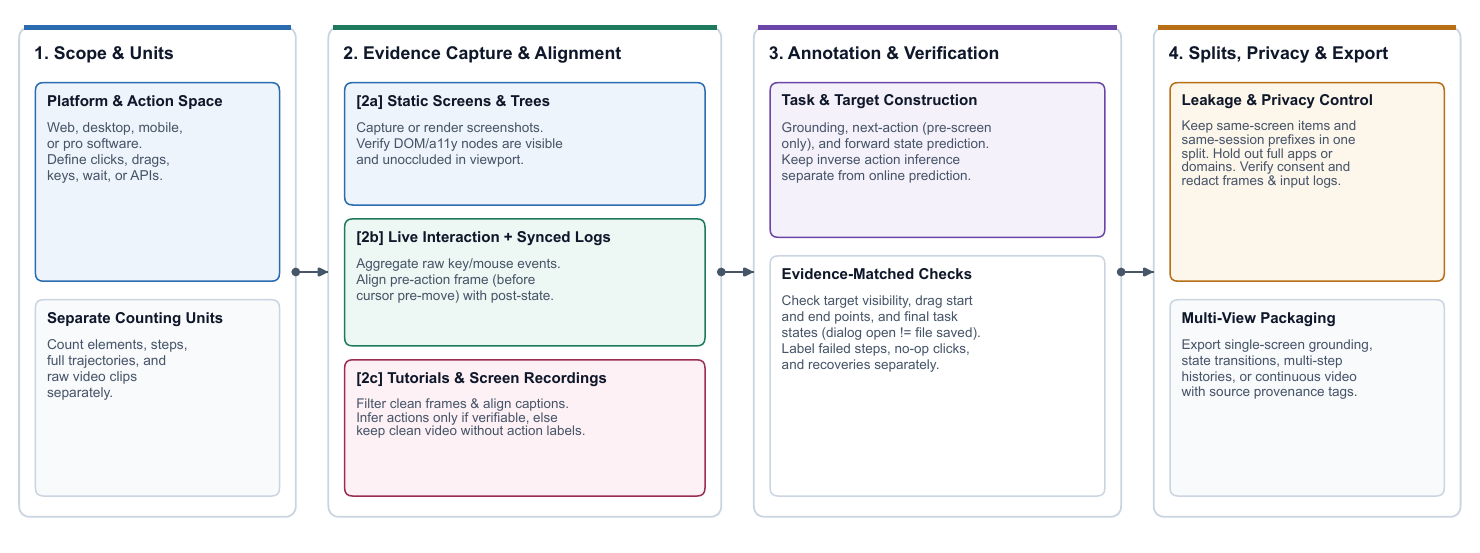}
\surveyfigcaption{Figure 74}{Building GUI and computer-use examples from three observation sources.}
\end{figure}

\textbf{Annotation and task construction.} Grounding pairs a description with a visible region. Next-action prediction supplies only the goal, interaction history, and pre-action screen. Forward state prediction adds the action and predicts the post-action screen. Inferring an action from both pre- and post-action screens is a distinct inverse task because it uses future evidence unavailable during online decision making. Splitting long sessions at subgoals must retain enough history to identify current progress.

\textbf{Verification and splitting.} Grounding checks target visibility, drag tasks check start and end points, and trajectories check final task states. Failed actions, unchanged states, and recoveries should be labeled separately. Instructions derived from the same screenshot and prefixes from the same session belong in the same split, while testing transfer to unseen apps or sites requires holding out entire apps or domains. Real user sessions also require consent checks and redaction across both frames and input logs.

\FloatBarrier
\paragraph{Cross-platform, desktop, web, mobile, and video operation data compared}\label{sec:4.2.1.3}

\subparagraph*{(1) Cross-Platform Datasets}

Tables 36-40 group entries into cross-platform, desktop and professional software, web, mobile, and video/continuous records ordered by entry month, distinguishing structural tree labels, synchronized input events, and video-inferred actions.

\begingroup\surveyTableType
\setlength{\SurveyColSpace}{\dimexpr\linewidth-4\tabcolsep\relax}
\renewcommand{\arraystretch}{1.13}
\begin{longtable}{@{}>{\RaggedRight\arraybackslash}p{0.2\SurveyColSpace}>{\RaggedRight\arraybackslash}p{0.45\SurveyColSpace}>{\RaggedRight\arraybackslash}p{0.35\SurveyColSpace}@{}}
\surveyTableTitle{Table 36}{(1) Differentiated construction of cross-platform GUI data}\\[2pt]
\toprule
\rowcolor{surveytablehead}
\textbf{Dataset / date} &
\textbf{Task sources and construction} &
\textbf{What the evidence establishes} \\
\midrule\endfirsthead
\surveyTableContinuation{Table 36}{(1) Differentiated construction of cross-platform GUI data}\\[2pt]
\toprule
\rowcolor{surveytablehead}
\textbf{Dataset / date} &
\textbf{Task sources and construction} &
\textbf{What the evidence establishes} \\
\midrule\endhead
\midrule\endfoot
\bottomrule\endlastfoot
\surveyDatasetDate{SeeClick}{2024.01}{\cite{r487}} &
The authors extract web elements from visible text and hover tooltips to build bidirectional text-to-point/box and point/box-to-text pairs, invert mobile widget captions, keep screen summaries, use relative coordinates, and upweight point localization. &
One bounding box supports both localization and content recognition, while functional captions cover unlabeled icons and screen summaries retain page context missing from tight crops. \\\addlinespace[3pt]
\surveyDatasetDate{ScreenAI}{2024.02}{\cite{r504}} &
Combine layout detection, OCR, icon classification and captions into a Screen Schema for mobile, web, desktop and infographic screens. A language model derives questions, grounding instructions and summaries. Independent models and people verify the outputs. &
Unifying text, icons, and charts into one located schema enables region search and cross-region QA on the same screen. The paper distinguishes internal synthetic corpora from public evaluation sets. \\\addlinespace[3pt]
\surveyDatasetDate{GUICourse}{2024.06}{\cite{r488}} &
GUIEnv uses full-page text and positions for questions on local crops. GUIAct maps web and mobile logs into a shared action space. GUIChat derives dialogues from screenshots and simplified DOMs, then submits them for human review. &
Separating full-page layout, control actions, and multi-turn semantics avoids equating screen reading with GUI operation, and a unified action schema removes platform-specific node IDs. \\\addlinespace[3pt]
\surveyDatasetDate{OS-Atlas}{2024.11}{\cite{r489}} &
The pipeline parses rendered web pages and traverses desktop and mobile accessibility trees, adds visual markers to target elements across before-and-after screenshots to infer step instructions, separates referring from intent grounding, before removing overlaps with benchmark data. &
Control names state what an element is rather than what clicking it accomplishes. State comparisons add functional semantics, and multi-platform capture closes single-web coverage gaps. \\\addlinespace[3pt]
\surveyDatasetDate{Aguvis (Stage 1 / 2)}{2024.12}{\cite{r490}} &
The authors unify heterogeneous actions into function calls, bundle multiple referring targets on one screenshot into multi-turn grounding examples, and annotate existing trajectories with observations, rationales, and low-level actions at varying detail levels. &
Multi-turn bundling cuts repeated screenshot encoding overhead, while separating transferable intent from platform-specific actions lets each step serve as either direct control or context-aware supervision. \\\addlinespace[3pt]
\surveyDatasetDate{Aria-UI}{2024.12}{\cite{r491}} &
The pipeline combines target crops, boxed context, and metadata to write detailed element descriptions before generating three natural instructions per element, re-captions AMEX mobile widgets, and builds both text-only and image-text interleaved histories. &
DOM tags miss how users refer to appearance, function, and relative position, while visual histories distinguish references to the same button across stages of a task. \\\addlinespace[3pt]
\surveyDatasetDate{Falcon-UI (Insight-UI)}{2024.12}{\cite{r492}} &
The collector records state transitions through autonomous exploration without pre-written instructions, selects actions using occlusion depth, newly revealed elements, and input proximity, and converts high-loss long paths into adjacent-frame action prediction. &
Task-free exploration cuts manual scripting and reduces repeated clicks on static navigation bars, avoiding forcing one detour as the sole answer when endpoints do not fix a unique path. \\\addlinespace[3pt]
\surveyDatasetDate{OS-Genesis}{2024.12}{\cite{r493}} &
Agents explore environments to log state transitions first, then infer low-level step instructions and high-level goals backward, re-aligning trajectories to goals when needed and grading partial fragments by completion and coherence. &
Writing tasks before exploration often requests features absent from the environment, whereas binary whole-trajectory filtering discards valid local steps within trajectories that do not reach the goal. \\\addlinespace[3pt]
\surveyDatasetDate{UI-TARS Data}{2025.01}{\cite{r494}} &
On the same screens, the pipeline builds element descriptions, dense layout captions, state-change explanations, and spatial QA using visual markers, unifying cross-platform actions and relative coordinates across perception, grounding, and base trajectories. &
A bare click label cannot explain why a control is actionable or what changed afterward. Layered annotations link local widgets to full-screen layout and feedback from the subsequent interaction. \\\addlinespace[3pt]
\surveyDatasetDate{AutoGUI-704k}{2025.02}{\cite{r495}} &
The authors infer control functionality from before-and-after interaction diffs, check clarity, relevance, and predictability, cross-validate across models, forbid copying visible button text verbatim, and convert descriptions into captioning and grounding tasks. &
State-diff checks separate intentional UI transitions such as opening menus or panels from unrelated refreshes and prevent superficial label echoing from passing as evidence of functional understanding. \\\addlinespace[3pt]
\surveyDatasetDate{TongUI / GUI-Net (incl. GUI-Net-1M)}{2025.04}{\cite{r496}} &
The pipeline parses text-and-image tutorials directly, samples video frames by speech timestamps and visual shifts, conditions an action annotator on the local step description rather than an overarching goal, breaks trajectories on illegal actions, and checks agreement between text and images. &
Tutorials without event logs can still supply cross-platform supervision, while local step grounding reduces same-screen ambiguity and prevents stitching over gaps in the action sequence. \\\addlinespace[3pt]
\surveyDatasetDate{GUI-Lasagne}{2025.04}{\cite{r497}} &
The corpus spans visual-text, visual-function, and multi-step navigation layers, captions unlabeled icons, builds region-to-local-DOM tasks, marks functional targets with high-contrast boxes, and audits AITW intermediate and terminal steps separately. &
Layered supervision covers unlabeled icons, local structure, and task goals while separating a correct intermediate click from proper task termination. \\\addlinespace[3pt]
\surveyDatasetDate{ScaleCUA-\allowbreak{}Data}{2025.09}{\cite{r499}} &
The pipeline pairs automated traversal for broad screen coverage with expert demonstrations for goal-directed trajectories, tightens accessibility boxes using pixel evidence, formats point, box, and action targets, and infers step semantics from before/after frames. &
Automated traversal and expert runs complement one another, while pixel-level box tightening reduces localization drift caused by oversized container bounds. \\\addlinespace[3pt]
\surveyDatasetDate{GUI-Drag}{2025.10}{\cite{r508}} &
The pipeline selects text-dense screenshots from UGround, Jedi, and document screens, samples phrase-to-multi-paragraph spans, aligns reading-order word-level OCR to label two drag endpoints, and checks simulated selections for extra or missing words. &
A paragraph box or a single click cannot identify arbitrary text within a paragraph. Word-level endpoints make multi-line drags verifiable in web pages, desktop interfaces and documents. \\\addlinespace[3pt]
\surveyDatasetDate{WildGUI}{2026.06}{\cite{r500}} &
Videos pass metadata filtering and topic, narration, and quality checks before history-carrying sliding windows segment atomic actions and state changes. Annotators inspect three frames around each timestamp in the original high-resolution video, labeling points or boxes only when visible (57,500 public training rows). &
Separating coarse video filtering from high-resolution frame inspection curbs coordinate errors from compression, audio-visual lag, and sudden screen transitions. \\\addlinespace[3pt]
\surveyDatasetDate{ScreenRef}{2026.09}{\cite{r501}} &
A live-screenshot branch checks native tree boxes with visual detection, while a tutorial branch locates change timestamps and verifies targets on stable frames, generating text, appearance, and spatial references alongside verified target-absent negatives. &
Visual verification catches invisible tree nodes and mid-transition tutorial frames, while explicit negatives allow the model to report that a target is absent rather than guessing its coordinates. \\\addlinespace[3pt]
\surveyDatasetDate{T2T (Tutorial-\allowbreak{}to-\allowbreak{}Trajectory)}{2026.11}{\cite{r502}} &
The pipeline filters tutorials and post-production highlights by platform, traces each action back to a frame with unchanged layout, visible target, and off-target cursor, checks target presence, and derives navigation, planning, forward state-prediction, and grounding examples from the same trace. &
Pre-cursor frames prevent cheating from tutorial arrows or pointer position, and reusing verified interactions across four tasks avoids forcing coordinates for controls not visible in the image. \\
\surveyTableEndGuard
\end{longtable}\endgroup

\subparagraph*{(2) Desktop and Professional Software}

Table 37 covers desktop OS, office suites, and professional design tools, emphasizing reproducible execution, dense all-widget labeling, offline tool synthesis, and benchmark isolation.

\begingroup\surveyTableType
\setlength{\SurveyColSpace}{\dimexpr\linewidth-4\tabcolsep\relax}
\renewcommand{\arraystretch}{1.13}
\begin{longtable}{@{}>{\RaggedRight\arraybackslash}p{0.21800\SurveyColSpace}>{\RaggedRight\arraybackslash}p{0.45484\SurveyColSpace}>{\RaggedRight\arraybackslash}p{0.32716\SurveyColSpace}@{}}
\surveyTableTitle{Table 37}{(2) Differentiated construction of desktop and professional software GUI data}\\[2pt]
\toprule
\rowcolor{surveytablehead}
\textbf{Dataset / date} &
\textbf{Task sources and construction} &
\textbf{What the evidence establishes} \\
\midrule\endfirsthead
\surveyTableContinuation{Table 37}{(2) Differentiated construction of desktop and professional software GUI data}\\[2pt]
\toprule
\rowcolor{surveytablehead}
\textbf{Dataset / date} &
\textbf{Task sources and construction} &
\textbf{What the evidence establishes} \\
\midrule\endhead
\midrule\endfoot
\bottomrule\endlastfoot
\surveyDatasetDate{ScreenAgent}{2024.02}{\cite{r503}} &
An annotator can correct each proposed action before execution on a remote desktop. Keep the original and corrected actions, mark planning, waiting and subtasks, and convert external examples to the same format. &
Linking each correction to the original proposal captures supervision for revision and avoids encoding waiting or replanning states as spurious clicks. \\\addlinespace[3pt]
\surveyDatasetDate{Jedi}{2025.05}{\cite{r505}} &
The authors construct icon, component, and layout tiers from icon assets, code-rendered widgets, design mocks, and real desktops, sample continuous control targets such as sliders parametrically, add mismatched negative pairs, and audit external labels. &
A slider needs a target value as well as a location. The release separates small-icon tasks from tasks where the requested target is not present. \\\addlinespace[3pt]
\surveyDatasetDate{DeskVision}{2025.06}{\cite{r506}} &
Iterative classifiers filter authentic desktop screenshots from web images, AutoCaptioner separates detection from captioning to fuse widget and text boxes, and farthest-point sampling spreads numbered region prompts over the screen. &
Filtering removes web-image noise and non-interactive text, while dispersed markers keep descriptions of adjacent toolbar icons from referring to the wrong neighboring control. \\\addlinespace[3pt]
\surveyDatasetDate{GroundCUA}{2025.07}{\cite{r507}} &
Experts perform tasks in professional applications and densely annotate every visible control on pre-action keyframes (not just the clicked item), linking text, type, and function to generate direct, functional, and instructions grounded in position. &
Full-frame expert labeling catches canvas objects, custom widgets, and tiny buttons missed by accessibility trees while preserving neighbor context needed to disambiguate similar icons. \\\addlinespace[3pt]
\surveyDatasetDate{OSWorld-\allowbreak{}Verified Trajectories}{2025.07}{\cite{r608}} &
OSWorld-Verified revises the benchmark tasks, setup and evaluators. The project publishes agent evaluation trajectories and records the allowed step budget. These runs are outputs of benchmark evaluations rather than an independently collected training split. &
An execution-based evaluator checks the final environment state, not reproduction of one reference click sequence. Released test trajectories are useful for error analysis but risk leaking benchmark tasks if reused for training. \\\addlinespace[3pt]
\surveyDatasetDate{AgentNet (OpenCUA)}{2025.08}{\cite{r498}} &
Background capture records real desktop video, keyboard/mouse events, and accessibility trees across Windows, macOS, and Ubuntu, aggregates raw inputs, shifts click frames back before cursor pre-movement, and compares pre/post states to mark errors, redundancy, recoveries, and actual versus intended goals. &
Aggregation removes redundant hardware events and cursor target leakage across three desktop operating systems, ensuring accidental human errors in real demonstrations are not treated as correct actions to imitate. \\\addlinespace[3pt]
\surveyDatasetDate{GUI-360\ensuremath{^\circ}}{2025.11}{\cite{r509}} &
Office demands mined from docs, forums, and search logs are instantiated onto reusable document templates, executed across difficulty tiers with both successes and failures retained, graded by fine-grained rubrics, and released in visual-only and accessibility views. &
Pre-populated templates make table and document edits executable, while multi-part rubrics catch runs that terminate with only partial completion. \\\addlinespace[3pt]
\surveyDatasetDate{OSWorld Reasoning SFT v1 (Jarrodbarnes)}{2026.01}{\cite{r510}} &
Repository update notes state that reasoning turns and repeated actions receive distinct loss masks, keeping about 94\% of reasoning turns. Broader pipeline details such as teacher sampling and success filtering reflect general practice not verified changes in this release. &
The documented mask specifically targets overweighting repeated actions, whereas public records do not establish sampler or verifier improvements relative to comparable releases. \\\addlinespace[3pt]
\surveyDatasetDate{ToolCUA}{2026.05}{\cite{r511}} &
The authors abstract multi-granularity tools from successful OpenCUA and ScaleCUA traces, verify simulated tool outputs against later screenshots in the source trace, merge shared-subgoal steps, and selectively remove tools to create GUI fallback switch points. &
Offline synthesis creates tool-unavailable fallbacks without re-recording sessions, bounded by real later screenshots. Synthesized tool calls remain offline abstractions rather than live API logs. \\\addlinespace[3pt]
\surveyDatasetDate{ProCUA-SFT}{2026.06}{\cite{r512}} &
Real office files are injected into desktop snapshots so one model proposes goals, checks preconditions, and executes tasks. Traces expand into step prefixes keeping recent screenshots and compressing older history while upsampling rare app combinations. &
Injecting files makes tasks feasible on otherwise empty snapshots. History compression limits the cost of multi-image inputs. Stratified sampling keeps frequent single-app tasks from dominating tasks across applications. \\\addlinespace[3pt]
\surveyDatasetDate{Datoric Computer-Use Traces 250K}{2026.07}{\cite{r513}} &
Demonstrations bind contributor consent, device metadata, and task batches to synchronized video, input logs, and structural snapshots, labeling outcomes, errors, and recoveries while redacting sensitive content from both frames and keystrokes. &
Real-world trace collections require traceable consent, outcome verification, and dual-channel redaction, and keeping recoveries avoids sanitizing real workflows into idealized error-free paths. \\\addlinespace[3pt]
\surveyDatasetDate{FigmaTrace}{2026.08}{\cite{r514}} &
Professional designers execute workflow tasks while observation steps mark visual updates without input (locating stable states at low resolution before grabbing full-resolution frames) and multi-granularity consensus segments design phases yielding 2,883 training records and 586 test records. &
Stable-frame detection avoids capturing mid-render states, and consensus boundaries preserve coherent layout, component, and styling phases rather than fixed-window cuts. \\\addlinespace[3pt]
\surveyDatasetDate{DeskForge-1M}{2026.08}{\cite{r515}} &
The generator varies window stacking, layout, themes, and resolutions, fuses pixel, accessibility, and window geometry to represent partially occluded widgets as multiple visible rectangles, exports visible and occluded views, and keeps no-op click transitions. &
Visible-rectangle decomposition keeps occluded areas from being marked clickable and separates semantic labels from visible text, while no-op clicks model ineffective actions explicitly. \\
\surveyTableEndGuard
\end{longtable}\endgroup

\subparagraph*{(3) Web}

Table 38 spans offline shopping simulators, multi-device rendering, live replay, and long-tail cross-site workflows, emphasizing DOM-pixel alignment and domain-level split isolation.

\begingroup\surveyTableType
\setlength{\SurveyColSpace}{\dimexpr\linewidth-4\tabcolsep\relax}
\renewcommand{\arraystretch}{1.13}
\begin{longtable}{@{}>{\RaggedRight\arraybackslash}p{0.2\SurveyColSpace}>{\RaggedRight\arraybackslash}p{0.45\SurveyColSpace}>{\RaggedRight\arraybackslash}p{0.35\SurveyColSpace}@{}}
\surveyTableTitle{Table 38}{(3) Differentiated construction of web GUI data}\\[2pt]
\toprule
\rowcolor{surveytablehead}
\textbf{Dataset / date} &
\textbf{Task sources and construction} &
\textbf{What the evidence establishes} \\
\midrule\endfirsthead
\surveyTableContinuation{Table 38}{(3) Differentiated construction of web GUI data}\\[2pt]
\toprule
\rowcolor{surveytablehead}
\textbf{Dataset / date} &
\textbf{Task sources and construction} &
\textbf{What the evidence establishes} \\
\midrule\endhead
\midrule\endfoot
\bottomrule\endlastfoot
\surveyDatasetDate{WebShop}{2022.07}{\cite{r516}} &
The authors build an offline store from real products and curated attributes, collect constrained natural-language requests backward from target items, record human shopping paths, and score completion by type, attributes, options, and price. &
The final state determines success, not a prescribed order of clicks. The main release pairs an interactive environment with example demonstrations. \\\addlinespace[3pt]
\surveyDatasetDate{WebUI-7k / 350k}{2023.01}{\cite{r609}} &
Each URL renders across six device profiles linking accessibility roles, box geometry, and styles, split by domain into tiered subsets with rare-class resampling for 7k plus occlusion and responsive-layout checks. &
Rendering on multiple devices distinguishes stable control functions from changes in layout. Domain-level splits reduce template leakage, while resampling limits the influence of body text. \\\addlinespace[3pt]
\surveyDatasetDate{WebVLN}{2023.12}{\cite{r517}} &
Directed navigation graphs built from real pages and clickable links restrict path sampling to reachable sequences, converting target-page visual semantics and cleaned HTML into human-verified QA with paths kept separate across splits. &
Questions require navigating to the evidence page rather than reading only the starting screen, and graph reachability prevents impossible jumps or paths that cannot be followed coherently. \\\addlinespace[3pt]
\surveyDatasetDate{WebLINX}{2024.02}{\cite{r518}} &
An instructor and navigator complete web tasks through dialogue. Video-frame similarity aligns asynchronous browser events with screenshots. History helps rank candidate nodes. The splits vary the sites, task types and whether the instructor can see the interface. &
Multi-turn dialogue captures evolving user intent missed by one-shot instructions, and frame realignment fixes visual-action lag from asynchronous rendering. \\\addlinespace[3pt]
\surveyDatasetDate{Multimodal-\allowbreak{}Mind2Web}{2024.03}{\cite{r519}} &
The authors extract real screenshots and HTML step by step from original Mind2Web recordings indexed one-to-one by valid action, pruning invisible nodes and redundant attributes while keeping candidate bounds and visual overlays with 7,775 training examples and test splits by domain and task. &
Pre-aligned extracts avoid rebuilding screenshots from raw archives and let each action be checked simultaneously against DOM nodes and screen pixels. \\\addlinespace[3pt]
\surveyDatasetDate{UGround Web-Hybrid (UGround-V1)}{2024.10}{\cite{r520}} &
The pipeline routes targets by whether visible text uniquely identifies them, combining local visual descriptions, HTML attributes, absolute/relative coordinates, and neighboring elements while downsampling common tags and capping per-page counts. &
Echoing the label cannot distinguish identical buttons or identify an unlabeled icon. Hybrid references use visual and spatial cues for disambiguation while limiting the influence of frequent tags. \\\addlinespace[3pt]
\surveyDatasetDate{AgentTrek}{2025.02}{\cite{r521}} &
Web tutorials are converted into goals, steps, and success criteria, filtered for live reproducibility, replayed on real sites to record state transitions, and audited by an independent judge for final state and first failure step (52,594 public training records). &
A tutorial does not establish that its steps still work on the live site. Replaying them records actual state transitions instead of inferring actions from static figures. \\\addlinespace[3pt]
\surveyDatasetDate{WebChain v1 / v2}{2026.03}{\cite{r522}} &
WebChain v1 aligns viewport screenshots, page structure, and action locations per step while keeping raw archives. Version v2 removes anomalous steps, embeds images inline, and ships full-trace and sliding-window views with explicit loss masks and integrity manifests. &
Inline packaging and manifests cut cross-file image-action mismatches while supporting multiple context budgets from one source, so v1 and v2 should not be double-counted as independent runs. \\\addlinespace[3pt]
\surveyDatasetDate{MolmoWebMix2}{2026.12}{\cite{r523}} &
The team re-filters first-generation traces, retries failed tasks with stronger agents, adds long-tail sites and cross-site workflows verified over full traces, pairs the current screenshot with textual history, and pairs near-duplicate executable versus refusal requests. &
Targeted expansion keeps simple single-site runs from dominating, textual history limits multi-image input cost, and paired prompts distinguish valid tasks from requests the agent should decline. \\
\surveyTableEndGuard
\end{longtable}\endgroup

\subparagraph*{(4) Mobile}

Table 39 spans multi-device Android demonstrations, app navigation graphs, Chinese and English real apps, and narrated tutorial extraction, separating live touch logs, stitched sequences, and video-inferred actions.

\begingroup\surveyTableType
\setlength{\SurveyColSpace}{\dimexpr\linewidth-4\tabcolsep\relax}
\renewcommand{\arraystretch}{1.13}
\begin{longtable}{@{}>{\RaggedRight\arraybackslash}p{0.2\SurveyColSpace}>{\RaggedRight\arraybackslash}p{0.45\SurveyColSpace}>{\RaggedRight\arraybackslash}p{0.35\SurveyColSpace}@{}}
\surveyTableTitle{Table 39}{(4) Differentiated construction of mobile GUI data}\\[2pt]
\toprule
\rowcolor{surveytablehead}
\textbf{Dataset / date} &
\textbf{Task sources and construction} &
\textbf{What the evidence establishes} \\
\midrule\endfirsthead
\surveyTableContinuation{Table 39}{(4) Differentiated construction of mobile GUI data}\\[2pt]
\toprule
\rowcolor{surveytablehead}
\textbf{Dataset / date} &
\textbf{Task sources and construction} &
\textbf{What the evidence establishes} \\
\midrule\endhead
\midrule\endfoot
\bottomrule\endlastfoot
\surveyDatasetDate{RICOSCA}{2020.05}{\cite{r524}} &
After manually checking RICO screenshots against view trees, the authors synthesize references from names, types, and absolute or relative positions, logging phrase spans, widget IDs, and parameters with optional dynamic concatenation of single steps. &
Synthesis builds fine-grained phrase-to-widget mappings cheaply. Concatenated sequences increase length but do not represent continuous multi-step execution inside a live app. \\\addlinespace[3pt]
\surveyDatasetDate{Android in the Wild (AITW)}{2023.07}{\cite{r610}} &
The collection captures real-task demonstrations across multiple Android devices, encodes taps and swipes via touch start and end points alongside text, system keys, and completion flags, aggregates micro-touches, and supplements view trees with OCR and icon detection. &
Dual-point gesture encoding and visual recognition normalize coordinate and gesture variance across devices and recover custom widgets absent from view trees. \\\addlinespace[3pt]
\surveyDatasetDate{AutoUI}{2023.09}{\cite{r525}} &
Rather than collecting new screens, AutoUI reformats AITW by anchoring directional swipes into unified action quadruples, feeding up to eight prior steps, and predicting up to four upcoming action types before predicting the exact current action. &
Fixed swipe anchors reduce coordinate variation across equivalent gestures. History and short-term plans record progress. Random splits by episode can still share instructions across sets. \\\addlinespace[3pt]
\surveyDatasetDate{OpenDFM/\allowbreak{}MoGUI}{2024.02}{\cite{r526}} &
Automated traversal pairs screenshots with XML and records transitions in a navigation graph. Fine-grained element labels come from RICO through the companion MoCon dataset, not directly from MoGUI. &
Navigation graphs add reachability to static page collections, and fine-grained element classes offset sparse semantic labels in the original view trees. \\\addlinespace[3pt]
\surveyDatasetDate{AMEX}{2024.06}{\cite{r527}} &
The dataset combines scripted traversal with complex human demonstrations, annotates clickability and scrollability, writes contextual functional descriptions and long action chains, marks answer regions on query tasks, and keeps partial self-corrections. &
Layered tags distinguish how a widget operates, what it does on that screen, and where the task answer resides, recognizing that a correct click does not guarantee reading the answer. \\\addlinespace[3pt]
\surveyDatasetDate{MobileViews}{2024.09}{\cite{r528}} &
Fixed rules drive initial app traversal, escalating to a language model on stalled or complex states and to humans when needed, running apps in parallel on native ARM clusters while deduplicating pairs of screenshots and view trees. &
Escalating control avoids getting stuck on entry pop-ups without paying model cost at every step, balancing deep-screen coverage, native ARM compatibility, and budget. \\\addlinespace[3pt]
\surveyDatasetDate{Mobile3M}{2024.10}{\cite{r529}} &
Breadth-first random walks explore Chinese apps, using coarse text retrieval plus element and pixel diffs to merge near-duplicate screens into unique page nodes while keeping directed edges corresponding to distinct actions at entry. &
Graph merging handles dynamic content that makes one functional page look different without erasing alternate arrival paths or wasting budget re-exploring loops. \\\addlinespace[3pt]
\surveyDatasetDate{MONDAY}{2025.05}{\cite{r530}} &
The pipeline crops phone screens from narrated tutorials, detects screen transitions using text and layout changes rather than raw pixel diffs, summarizes context from narration and adjacent frames, and selects numbered controls before zoomed local re-localization. &
Narration disambiguates visually similar widgets and zoomed reinspection improves small-target accuracy without system logs, though outputs remain video-inferred actions rather than native touch events. \\\addlinespace[3pt]
\surveyDatasetDate{Mobile-R1}{2026.02}{\cite{r531}} &
Tasks are authored and audited for Chinese apps with multiple executions per instruction, followed by human correction of state/plan notes, unambiguous action descriptions, structured parameters for eight atomic actions, and screenshot-verified click points for a public split of 3,924 training records. &
Multiple valid paths and recoveries reflect real Chinese app flows, and separating intent, action phrasing, and parameters pinpoints whether an error stems from planning or click grounding. \\\addlinespace[3pt]
\surveyDatasetDate{MobileAgent-\allowbreak{}SFT-\allowbreak{}Counterfactual-\allowbreak{}WaitFix (experimentalmachines)}{2026.11}{\cite{r532}} &
Public records list this collection as a MobileAgent derivative with updated mixing and splits (384,286 training rows plus two dev splits on the dataset card). Its title indicates counterfactual examples and wait-action fixes, though exact perturbation and wait-folding rules lack a full technical report. &
The stated focus separates states requiring waiting, continuation, or correction, while exact detection rules, class ratios, and empirical gains cannot yet be verified from the available public documentation. \\
\surveyTableEndGuard
\end{longtable}\endgroup

\subparagraph*{(5) Video and Continuous Operation Records}

Table 40 distinguishes continuous recordings with millisecond-synchronized inputs from silent video streams without native event logs.

\begingroup\surveyTableType
\setlength{\SurveyColSpace}{\dimexpr\linewidth-4\tabcolsep\relax}
\renewcommand{\arraystretch}{1.13}
\begin{longtable}{@{}>{\RaggedRight\arraybackslash}p{0.2\SurveyColSpace}>{\RaggedRight\arraybackslash}p{0.45\SurveyColSpace}>{\RaggedRight\arraybackslash}p{0.35\SurveyColSpace}@{}}
\surveyTableTitle{Table 40}{(5) Differentiated construction of video and continuous operation records}\\[2pt]
\toprule
\rowcolor{surveytablehead}
\textbf{Dataset / date} &
\textbf{Task sources and construction} &
\textbf{What the evidence establishes} \\
\midrule\endfirsthead
\surveyTableContinuation{Table 40}{(5) Differentiated construction of video and continuous operation records}\\[2pt]
\toprule
\rowcolor{surveytablehead}
\textbf{Dataset / date} &
\textbf{Task sources and construction} &
\textbf{What the evidence establishes} \\
\midrule\endhead
\midrule\endfoot
\bottomrule\endlastfoot
\surveyDatasetDate{GUI-World}{2024.06}{\cite{r533}} &
Select keyframes before and after an action in screen recordings or tutorials. Annotate hovering, typing and UI feedback. Human reviewers verify questions about the resulting change or evidence from multiple steps. &
Character entry and hover menus often alter only a few pixels that automatic frame sampling misses, so human keyframe selection ties every QA answer to an exact moment in the video. \\\addlinespace[3pt]
\surveyDatasetDate{VideoCAD}{2025.05}{\cite{r535}} &
The pipeline translates DeepCAD parametric sketch and extrusion sequences into executable Onshape UI operations, records synchronized video frame indices and input events, and filters trajectories by geometric similarity between isometric renders of the built and target 3D models. &
Parametric programs specify the modeling intent behind individual clicks. Rendering checks the final geometry. A script that finishes can still produce the wrong shape. \\\addlinespace[3pt]
\surveyDatasetDate{VideoCUA}{2025.07}{\cite{r536}} &
Continuous video and millisecond inputs from professional desktop demos link to densely labeled frames via \texttt{groundcua\_id}, sampling keyframes between actions (or before cursor pre-movement) and adding state, rationale, action, and reflection annotations. &
Continuous video preserves cursor motion and subtle UI feedback while pre-movement framing avoids target leakage. Model-generated rationales remain distinct from expert think-aloud logs. \\\addlinespace[3pt]
\surveyDatasetDate{Computer Use Large}{2026.03}{\cite{r537}} &
The curators collect software tutorials by application, strip presenter footage, transitions, unrelated segments, and audio, and index the resulting continuous screen recordings and metadata without native keyboard/mouse logs or click coordinates. &
The release supplies large-scale visual state streams for professional software lacking demonstration logs. Action labels require separate inference and verification, so silent clips should not be counted as trajectories with observed action labels. \\\addlinespace[3pt]
\surveyDatasetDate{RealCUA}{2026.11}{\cite{r538}} &
The capture suite records unscripted multi-task work without resetting the desktop, synchronizing video, inputs, window states, and structural snapshots, aggregating inputs into steps, preserving idle periods, and segmenting workflows and atomic tasks. &
Continuous capture preserves app switching, loading waits, and interruption recovery missed by single-goal short demos, making idle periods with context more informative than stripping all input-free clips. \\
\surveyTableEndGuard
\end{longtable}\endgroup

\subsubsection{Multi-Image Understanding and Reasoning}\label{sec:4.2.2}

Multi-image supervision depends on the relation among images, not simply their number. A multi-page question separates finding the evidence page from reading the answer. A comparison may require evidence from two views, while a sequence of edited images can show the outcomes of successive operations. Page identifiers and coordinates locate evidence, and aligned state changes supply prediction targets. MP-DocStruct1M \cite{r544} derives two tasks from the same pages: reading text at a specified page and finding the page that contains a text span. Fox moves from recognizing a region on one page to comparing specified regions across pages.

\paragraph{Timeline and direct inheritance in multi-image reasoning data}\label{sec:4.2.2.1}

Dates refer to the entries compared here, not necessarily to the first public release of each dataset.

\begin{figure}[!htb]
\centering
\surveypicture{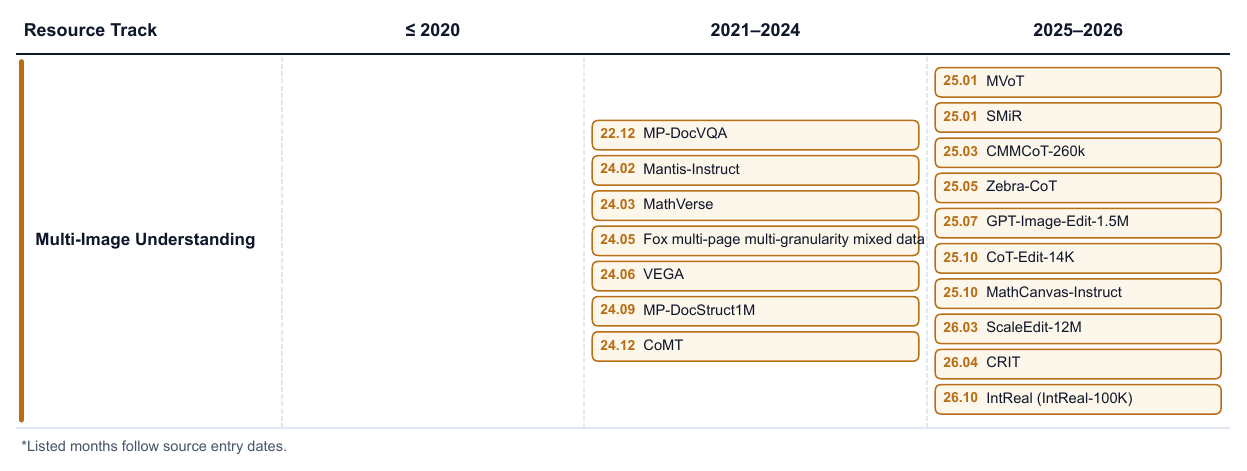}
\surveyfigcaption{Figure 75}{Timeline of 17 multi-image datasets.}
\end{figure}

Dashed arrows indicate a sequence of events but do not assign order to items within the same month.

\FloatBarrier

Figure 75 lists 17 datasets. MP-DocVQA \cite{r539} is the only 2022 entry in this collection. The 2024 entries include Mantis-Instruct \cite{r540}, MathVerse \cite{r541}, Fox, and VEGA in the first half of the year, followed by MP-DocStruct1M \cite{r544} and CoMT \cite{r545} in the second. Image editing and multistep reasoning feature in the 2025 entries: MVoT \cite{r546}, SMiR \cite{r547}, CMMCoT-260k \cite{r548}, Zebra-CoT \cite{r549}, GPT-Image-Edit-1.5M \cite{r550}, MathCanvas-Instruct \cite{r551}, and CoT-Edit-14K \cite{r552}. The 2026 entries are ScaleEdit-12M \cite{r553}, CRIT \cite{r554}, and IntReal \cite{r307}. Across these tasks, the relationship among images changes from page order to comparison, editing, or intermediate visual reasoning steps.

Each solid arrow names the samples or annotations reused in a new dataset. Some upstream corpora fall outside the timeline. A related method without documented sample reuse is not shown as a data source.

\begin{figure}[htb]
\centering
\surveypicture{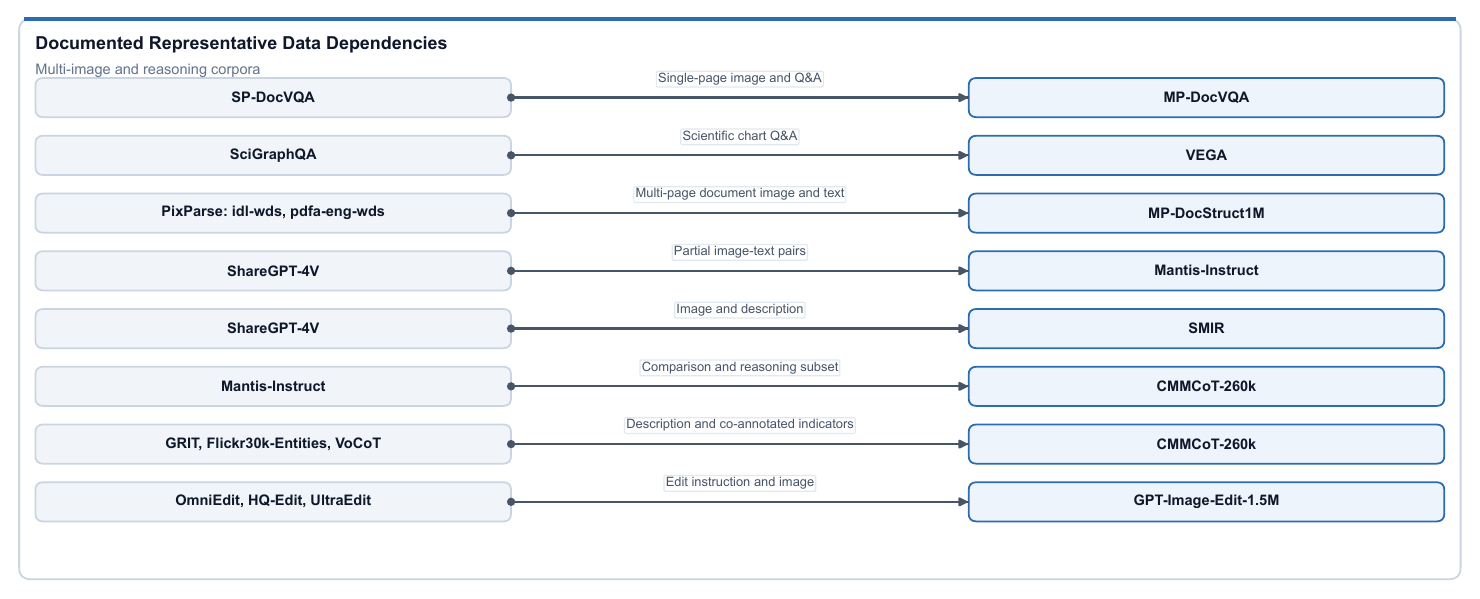}
\surveyfigcaption{Figure 76}{Documented representative data dependencies.}
\end{figure}

CMMCoT-260k \cite{r548} uses part of Mantis-Instruct \cite{r540}. Its comparison samples draw on Birds-to-Words and DreamSim, and its reasoning samples draw on NLVR2 and ImageCoDe. CMMCoT adds positions and image crops for the entities used in reasoning. This link covers 120,000 comparison and reasoning examples, not the entire set of 260,000. By contrast, both a Mantis-Instruct subset and SMiR \cite{r547} draw on ShareGPT-4V. That shared source does not make one a derivative of the other. MP-DocStruct1M \cite{r544} and DocStruct4M \cite{r431} are sampled together at training time. Such mixing is not evidence of derivation. Similar maze states or before-and-after editing images are not evidence of a shared source either (Figure 76).

\paragraph{Choosing evidence units and image composition strategies}\label{sec:4.2.2.2}

\textbf{First, determine the evidence unit, and then decide how to group the images.} If the question is ``which page contains the answer,'' it is best to retain adjacent pages from the same document because the true retrieval challenge lies in similar layouts and content rather than the number of irrelevant images. If the question is ``which candidate best matches the description,'' then images with commonalities while retaining discernible differences should be selected. If the task focuses on actions, drawings, or changes caused by edits, subsequent images must be generated from the same starting point and follow a clear set of operations. Random reordering would alter the sample's meaning. MathVerse \cite{r541} is a useful boundary case: it does not present six images to the model at once but instead provides conditions for the same problem in different versions with different modalities, thereby testing the model's reliance on visual evidence for solving the problem (Figure 77).

\begin{figure}[htb]
\centering
\surveypicture{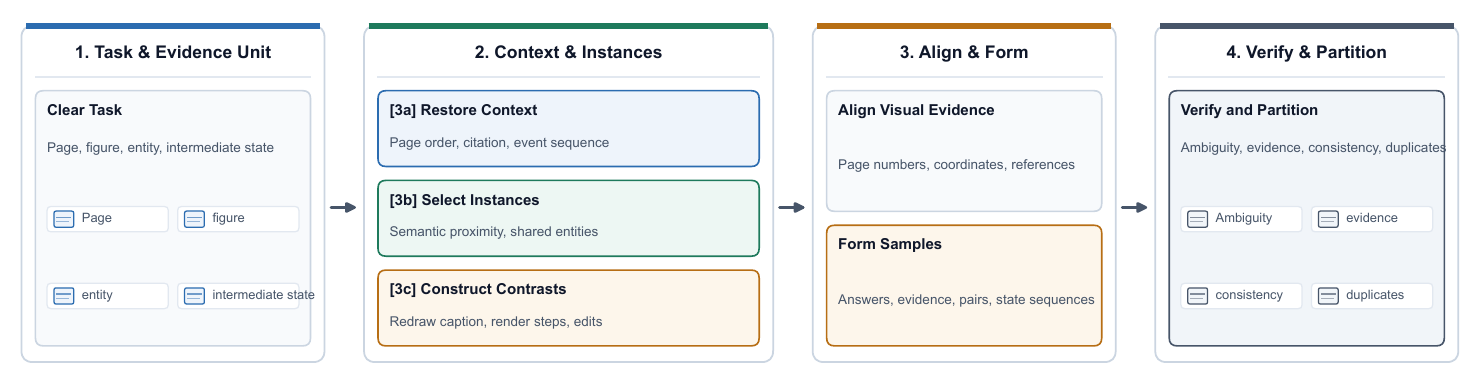}
\surveyfigcaption{Figure 77}{General processing pipeline for multi-image understanding and reasoning.}
\end{figure}

\textbf{Then, select the verification method based on the target.} For retrieval-type question answering, check if the answer is correct and if the referenced page or image is correct. For multi-hop reasoning, verify that the question or text does not leak attributes that should be read from the image. For status and edit sequences, check that adjacent steps follow action rules and that content outside the target area is not mistakenly modified. When splitting the data, the isolation units should correspond to the risk of repetition: MP-DocVQA \cite{r539} is split by the entire document, MVoT \cite{r546}'s maze task excludes repeated paths, and MathCanvas-Instruct \cite{r551} uses text similarity to screen for near-duplicates between training and evaluation questions. These three control different forms of information leakage and cannot be replaced by a single de-duplication rule.

\paragraph{Differentiated construction of multi-image understanding and reasoning data}\label{sec:4.2.2.3}

\begingroup\surveyTableType
\fontsize{9.05}{10.8}\selectfont
\setlength{\SurveyColSpace}{\dimexpr\linewidth-4\tabcolsep\relax}
\renewcommand{\arraystretch}{1.13}
\begin{longtable}{@{}>{\RaggedRight\arraybackslash}p{0.2\SurveyColSpace}>{\RaggedRight\arraybackslash}p{0.45\SurveyColSpace}>{\RaggedRight\arraybackslash}p{0.35\SurveyColSpace}@{}}
\surveyTableTitle{Table 41}{Differentiated construction of multi-image understanding and reasoning data}\\[3pt]
\toprule
\rowcolor{surveytablehead}
\textbf{Dataset / date} &
\textbf{Dataset-\allowbreak{}specific design} &
\textbf{Problems addressed} \\
\midrule\endfirsthead
\surveyTableContinuation{Table 41}{Differentiated construction of multi-image understanding and reasoning data}\\[2pt]
\toprule
\rowcolor{surveytablehead}
\textbf{Dataset / date} &
\textbf{Dataset-\allowbreak{}specific design} &
\textbf{Problems addressed} \\
\midrule\endhead
\midrule\endfoot
\bottomrule\endlastfoot
\surveyDatasetDate{MP-DocVQA}{2022.12}{\cite{r539}}\label{sr:41-1-0} &
\surveycircled{1} Reusing SP-DocVQA to recover pages before and after the document page numbers. For very long documents, the first 20 pages are extracted. &
\surveycircled{1} MP-DocVQA tests retrieval of the evidence page without inventing questions that require several pages. \\
\surveyRowCarry{41-1-0}{41-1-1}{MP-DocVQA} &
\surveycircled{2} Samples with ambiguous references are excluded, preventing the recovery of context samples.\par \surveycircled{3} Record the answer page and transcribe each page with OCR. \surveycircled{4} Documents are split by document. &
\surveycircled{2} To prevent a single page answer from becoming multiple plausible answers in multi-page inputs. \surveycircled{3} Separate checks score answer content and page identity, and page cues are retained.\par \surveycircled{4} To prevent leakage of pages from the same document across different collections. \\\addlinespace[2.5pt]
\surveyDatasetDate{Mantis-\allowbreak{}Instruct}{2024.02}{\cite{r540}}\label{sr:41-2-0} &
\surveycircled{1} The dataset is organized into 14 subsets: coreference, comparison, inference, and temporal understanding.\allowbreak{} \surveycircled{2} The Contrast-\allowbreak{}Caption group is reorganized into ``caption generation from description'' and ``description generation for a specified image''. Multi-VQA remains as image-\allowbreak{}to-\allowbreak{}question generation. &
\surveycircled{1} The distinction between language-\allowbreak{}based referencing and true cross-graph inference helps to separate them, reducing the chance of guessing the graph based on question-\allowbreak{}answer positions. \surveycircled{2} The former verifies bidirectional mappings, while the latter targets ``multiple graphs for a single answer.'' \\
\surveyRowCarry{41-2-0}{41-2-1}{Mantis-\allowbreak{}Instruct} &
\surveycircled{3} Fine-grained comparison, visual storytelling, and frame extraction tasks for videos are retained. &
\surveycircled{3} Additional static puzzles capture the finer details and temporal variations that static puzzles cannot express. \\
\surveyRowCarry{41-2-1}{41-2-2}{Mantis-\allowbreak{}Instruct} &
\surveycircled{4} Bring image placeholders and boxes into a common format and express classification tasks as choices among candidate answers. &
\surveycircled{4} Shared placeholders and answer choices accommodate short answers across different arrangements of images and text. \\\addlinespace[2.5pt]
\surveyDatasetDate{MathVerse}{2024.03}{\cite{r541}}\label{sr:41-3-0} &
\surveycircled{1} MathVerse separates the givens in 2,612 visual math questions into descriptions, implicit attributes, and the conditions needed to solve the problem. &
\surveycircled{1} Identify which structures are repeated in the text and which information requires observation or deduction. \\
\surveyRowCarry{41-3-0}{41-3-1}{MathVerse} &
\surveycircled{2} Shorten text, redraw annotations or render text in the figure without changing the question. The six versions are pure text, text-oriented, concise text, visually dense, visually dominant and purely visual. &
\surveycircled{2} Distinguish between ``understanding the graphic'' and ``utilizing redundant information in the question stem'' by comparing the same questions, avoiding misjudging the difficulty gap between different questions as a modality effect. \\
\surveyRowCarry{41-3-1}{41-3-2}{MathVerse} &
\surveycircled{3} Annotators with a mathematics background cross-check completeness of the givens and whether the answer is unique. &
\surveycircled{3} Prevent rewrite from leading to multiple or no solutions, and distinguish between correct deduction and accidental selection. \\\addlinespace[2.5pt]
\surveyDatasetDate{Fox multi-page multi-\allowbreak{}granularity mixed data}{2024.05}{\cite{r542}}\label{sr:41-4-0} &
\surveycircled{1} Embed natural images on PDF pages, then clean text and annotations by overlapping. \par \surveycircled{2} Color boxes indicate rows or regions in text areas, constructing full-page, regional, and line-level OCR for local translation, summary, and layout. &
\surveycircled{1} The document images contain natural image semantics and dense text, without requiring the model to recognize already invisible content. \surveycircled{2} The tasks link whole-page recognition to location-specific reading, including visual cues such as color. \\
\surveyRowCarry{41-4-0}{41-4-1}{Fox multi-page multi-\allowbreak{}granularity mixed data} &
\surveycircled{3} For 8-page sequences, construct multi-page recognition and cross-page comparison. &
\surveycircled{3} Cross-page addressing and comparison across similar layouts cannot be solved by recognizing one page alone. \\\addlinespace[2.5pt]
\surveyDatasetDate{VEGA}{2024.06}{\cite{r543}}\label{sr:41-5-0} &
\surveycircled{1} Start with a SciGraphQA target figure. Use TeX captions, labels and references to find its first mention in the paper. Build 4K- and 8K-token contexts containing 2 to 8 figures. &
\surveycircled{1} Use related image-text pairs from the same paper to create distractors, preventing the selection of graphs from topic alone. \\
\surveyRowCarry{41-5-0}{41-5-1}{VEGA} &
\surveycircled{2} Data filtering or rewriting refers to the problems, and the mappings of answers to the original graph numbers are maintained. \surveycircled{3} Graph annotations, first-\allowbreak{}mentioned paragraphs, and expanded paragraphs are paired for 3 and 5 graphs, respectively.\allowbreak{} &
\surveycircled{2} Address the ambiguity of ``which graph'' in multi-graph scenarios, ensuring that the answer and cited evidence can be independently verified.\par \surveycircled{3} Separate the image-text matching task from the main question-\allowbreak{}and-\allowbreak{}answer process, adjusting difficulty through the number of candidates and text length. \\\addlinespace[2.5pt]
\surveyDatasetDate{MP-\allowbreak{}DocStruct1\allowbreak{}M}{2024.09}{\cite{r544}}\label{sr:41-6-0} &
\surveycircled{1} Using the continuous pages within a document typically ranging from 2 to 20 pages in PixParse, the existing text on the pages is used to automatically generate tasks: parsing the entire document by page number and reverse-\allowbreak{}checking page numbers by text fragments.\par \surveycircled{2} Explicitly mark the image sequence numbers for each page, randomly selecting 1 or 2 evidence pages. &
\surveycircled{1} Avoid the cost-\allowbreak{}effectiveness of a single-page reading task and a single-page guessing task. \surveycircled{2} Ensure that the page numbers in the command correspond to the actual pages, and cover the scenario where a single query involves two pages. \\
\surveyRowCarry{41-6-0}{41-6-1}{MP-\allowbreak{}DocStruct1\allowbreak{}M} &
\surveycircled{3} In the usage scheme that continues pretraining, the samples from DocStruct4M, which consists of about 500,000 single-image samples, are mixed with the multi-page set, but these samples are not included in the multi-page set. &
\surveycircled{3} Preserve the single-page structural parsing signals when learning cross-page associations, and clarify the boundary between the dataset ontology and mixed corpora. \\\addlinespace[2.5pt]
\surveyDatasetDate{CoMT}{2024.12}{\cite{r545}}\label{sr:41-7-0} &
\surveycircled{1} In a unified multiple-\allowbreak{}choice format, bind solution steps to intermediate images using an image dictionary. Visual creation tasks can begin from a question without an input image. &
\surveycircled{1} The data can express ``which image is needed at each step,'' rather than just recording the final option. \\
\surveyRowCarry{41-7-0}{41-7-1}{CoMT} &
\surveycircled{2} CoMT renders four families of intermediate operations. Geometry tasks move figures from the problem to the solution. Counting hides objects in batches. Seven-piece puzzles color or annotate pieces in sequence. Difference-finding examples identify the positions and sizes of changed regions. \surveycircled{3} Adopt an entry approval system, dual human rechecks, and a rule requiring at least two consistent annotations. &
\surveycircled{2} Checkable steps include constructing a condition graph, excluding processed objects, accumulating annotations, and making local comparisons. \surveycircled{3} Filtering removes examples whose individual images appear plausible but whose full text-image sequence is inconsistent or ambiguous. \\\addlinespace[2.5pt]
\surveyDatasetDate{MVoT}{2025.01}{\cite{r546}}\label{sr:41-8-0} &
\surveycircled{1} In Maze, MiniBehavior, and FrozenLake tasks, actions are sampled either by search or policy, and the states are rendered progressively after each action. The maze task retains the cumulative path, while the other two tasks record the current state. &
\surveycircled{1} Ensure that each step in the text can be cross-\allowbreak{}verified with its corresponding environmental state, distinguishing tasks requiring historical paths from those needing only the current state. \\
\surveyRowCarry{41-8-0}{41-8-1}{MVoT} &
\surveycircled{2} For embodied tasks, the layout or objects are changed, and the same action sequence is replayed. For the ice lake task, successful, failed, and safe-\allowbreak{}stationary trajectories are retained, and partial failed trajectories are extended with actions.\par \surveycircled{3} Randomly execute visual encoding and decoding from 0 to 10 times on the input image to simulate the reconstruction noise generated by recursive generation. &
\surveycircled{2} Break the shortcut of assuming the same conclusion for the same action, verifying whether the model can detect failures occurring midway. \surveycircled{3} Minimize the differences between the cleaned state graphs and the gradually distorted images generated over multiple steps. \\\addlinespace[2.5pt]
\surveyDatasetDate{SMiR}{2025.01}{\cite{r547}}\label{sr:41-9-0} &
\surveycircled{1} The pipeline fuses and reduces embeddings of ShareGPT-4V images and descriptions. It compares cross-encoder cluster matching with iterative random sampling and adopts the latter, weighting candidates by distance from selected image groups. &
\surveycircled{1} Avoid images being unrelated randomly, and alleviate the narrowness of topics caused by sampling tightly clustered single clusters. Ensure that images are comparable and distinct. \\
\surveyRowCarry{41-9-0}{41-9-1}{SMiR} &
\surveycircled{2} An open-source language model generates dialogue from selected image descriptions. Short-answer templates and long-reasoning templates with 3 to 4 rounds cover comparison, sorting, storytelling, and counting. &
\surveycircled{2} Reduce the cost of large-scale manual annotation and closed-\allowbreak{}source generation, and allow subsequent problems to continue analyzing the same set of images. The generation is based on descriptions, and this cannot be taken as evidence of observations beyond what is described. \\\addlinespace[2.5pt]
\surveyDatasetDate{CMMCoT-260k}{2025.03}{\cite{r548}}\label{sr:41-10-0} &
\surveycircled{1} By task route: the 140,000 co reference and co reference samples are reused with existing bounding boxes and reorganized into multi-image sets. The 120,000 comparison and entailment samples are expanded from the Mantis-\allowbreak{}Instruct subset. &
\surveycircled{1} Focus high-cost fine-grained annotations on samples that require explanation, without redundantly generating the basic annotations already available. \\
\surveyRowCarry{41-10-0}{41-10-1}{CMMCoT-260k} &
\surveycircled{2} For complex tasks, first generate text derivations based on the problem and standard answer, then extract the ``entity + image number,'' perform localization and confidence verification, and finally fill in the coordinates and attach the cropped entity image.\par \surveycircled{3} Standardize image indices and normalize coordinates. For ImageCoDe, combine multiple candidate images in one N-in-One composite. &
\surveycircled{2} Point inference steps to verifiable entities, reducing the likelihood of text explanations involving incorrect images or non-existent objects. \surveycircled{3} Mitigate the issue of misalignment between image numbers, local regions, and text references when there are many similar candidate images. \\\addlinespace[2.5pt]
\surveyDatasetDate{Zebra-CoT}{2025.05}{\cite{r549}}\label{sr:41-11-0} &
\surveycircled{1} By domain, select trajectory sources: redraw existing solutions or actual operational trajectories, render algorithms and game states programmatically, or have models propose drawing guidelines and accept rendering from tools to continue solving. &
\surveycircled{1} The visual steps in a geometric construction, a board game and a planned route need not follow one template. \\
\surveyRowCarry{41-11-0}{41-11-1}{Zebra-CoT} &
\surveycircled{2} Explain why to draw and what new clues are obtained from the drawing before and after. Rewrite templates while preserving the original logic and answer. &
\surveycircled{2} Distinction must be made between images genuinely serving to advance reasoning and those merely accompanying text. \\
\surveyRowCarry{41-11-1}{41-11-2}{Zebra-CoT} &
\surveycircled{3} Verify the correspondence between images and placeholders. Verify paths or movements for tasks with established rules separately. &
\surveycircled{3} Errors must be excluded where the format is correct but the action is illegal, and where derivations are reasonable but images are missing or duplicated. \\\addlinespace[2.5pt]
\surveyDatasetDate{GPT-\allowbreak{}Image-\allowbreak{}Edit-\allowbreak{}1.\allowbreak{}5M}{2025.07}{\cite{r550}}\label{sr:41-12-0} &
\surveycircled{1} Merge OmniEdit, HQ-Edit, and UltraEdit. Minimize white space by scaling the source image, crop and restore the edited image to its original size, and filter out residual edges and obvious artifacts.\par \surveycircled{2} Categorize three types of post-\allowbreak{}processing: regenerate output images. For some OmniEdit samples, reverse-\allowbreak{}write based on actual preceding and succeeding images. For some HQ-Edit samples, regenerate along with the source image. &
\surveycircled{1} Avoid stretching, truncating the main subject, or irrelevant borders becoming surface differences due to fixed generation frames. \surveycircled{2} Address issues with low quality of previous target images, deviations from original instructions during editing, and limitations on source image quality. \\
\surveyRowCarry{41-12-0}{41-12-1}{GPT-\allowbreak{}Image-\allowbreak{}Edit-\allowbreak{}1.\allowbreak{}5M} &
\surveycircled{3} Compose a composite instruction from three atomic operations on some OmniEdit source images. &
\surveycircled{3} Expand coverage of single operations while limiting the loss of subject identity and consistency caused by excessive operations. Changes in subsequent images provide evidence of variation, not step-by-step inference annotations. \\\addlinespace[2.5pt]
\surveyDatasetDate{MathCanvas\allowbreak{}-\allowbreak{}Instruct}{2025.10}{\cite{r551}}\label{sr:41-13-0} &
\surveycircled{1} Start from about 632,000 multimodal math problems and solutions. Screen out decorative illustrations and normalize formulas. The released instruction set contains 219,000 examples. &
\surveycircled{1} Keep samples where ``drawing a diagram helps with subsequent derivations,'' rather than samples where ``the problem happens to have a diagram'' or ``drawing is just an ending step.'' \\
\surveyRowCarry{41-13-0}{41-13-1}{MathCanvas\allowbreak{}-\allowbreak{}Instruct} &
\surveycircled{2} Double-\allowbreak{}duplicate removal between text and images, enhanced with SwinIR and standardized dimensions. &
\surveycircled{2} Reduce the interference of repeated question types and ambiguous labeling on the learning of geometric details, and ensure that the domain coverage is verifiable. \\
\surveyRowCarry{41-13-1}{41-13-2}{MathCanvas\allowbreak{}-\allowbreak{}Instruct} &
\surveycircled{3} Interwoven encoding for images and text, preserving questions with images and those derived from text. \par \surveycircled{4} Of the 3,000 non-\allowbreak{}multiple-\allowbreak{}choice questions evaluated, those with a 5-gram Jaccard similarity greater than 0.4 were deemed nearly duplicates and removed. &
\surveycircled{3} Make ``when to draw a diagram and how the diagram serves the next step'' learnable decisions. \surveycircled{4} Lower the impact of guessing options and memorizing similar questions on the assessment results. \\\addlinespace[2.5pt]
\surveyDatasetDate{CoT-Edit-14K}{2025.10}{\cite{r552}} &
\surveycircled{1} Divide editing instructions into 10 categories, determining the required intermediate steps based on the task, without mandating the same number of intermediate images for each category.\par \surveycircled{2} Construct visual cues: region masks to define locations, independent object or style reference images to describe new content, and motion changes from video frames. \surveycircled{3} Write step-by-step instructions based on source images, instructions, and generated visual cues, interweaving them. Manually eliminate about 5,000 erroneous, artifact-\allowbreak{}containing, or inconsistent samples. &
\surveycircled{1} Avoid describing local replacements and global style modifications with the same template. \surveycircled{2} Break down ``what to change,'' ``how to change,'' and ``what to change into'' into visual evidence to compensate for the limitations of pure text in describing boundaries and appearances.\par \surveycircled{3} Base textual explanations on actual intermediate images rather than post-hoc justifications unrelated to the images. \\\addlinespace[2.5pt]
\surveyDatasetDate{ScaleEdit-\allowbreak{}12M}{2026.03}{\cite{r553}}\label{sr:41-15-0} &
\surveycircled{1} image-\allowbreak{}to-\allowbreak{}image search, text-\allowbreak{}to-\allowbreak{}image search to expand real sources, then generate variants by replacing attributes with fine-grained descriptions, and use perceptual hashing for deduplication.\allowbreak{} &
\surveycircled{1} Include less common scenes without repeatedly varying the same attribute. \\
\surveyRowCarry{41-15-0}{41-15-1}{ScaleEdit-\allowbreak{}12M} &
\surveycircled{2} For each image, sequentially exclude tasks that are not applicable, then assign suitable tasks to specialized instruction and editing modules, covering 6 categories with 23 items of editing.\par \surveycircled{3} Text editing uses OCR regions, mask layers, and character shape overlay layers. Knowledge editing retains original complex instructions, generating target images with rewritten executable instructions.\allowbreak{}\par \surveycircled{4} Evaluate instruction adherence, editing consistency, and generation quality separately for each task, retaining samples that score at least 3 for instruction adherence, at least 2 for editing consistency, and at least 2 for generation quality (full score is 3 for each). &
\surveycircled{2} Avoiding inappropriate task allocation for human-object scenery images. \surveycircled{3} Handling text replacement layout analysis to comprehend complex knowledge instructions.\allowbreak{} \surveycircled{4} Avoiding selection based solely on aesthetics. Prefer images in which the requested change is clearly visible. \\\addlinespace[2.5pt]
\surveyDatasetDate{CRIT}{2026.04}{\cite{r554}}\label{sr:41-16-0} &
\surveycircled{1} Construct a graph of visual and textual entities, excluding ambiguous referents. Textual relations connect visual nodes. \surveycircled{2} Withhold the target visual attribute from the generated passage while retaining the background relations needed to identify the entity. &
\surveycircled{1} To make multi-hop relationships traceable to structural sources, reducing the need for arbitrary concatenation of entities.\par \surveycircled{2} Addressing the pure text shortcut caused by summarizing the main text. \\
\surveyRowCarry{41-16-0}{41-16-1}{CRIT} &
\surveycircled{3} Generate questions and derivations from graph paths. A single-edge path can end at a visual entity and ask for one of its visible attributes.\par \surveycircled{4} Adapt the graph construction to images, videos, and papers. Filter intermediate steps or questions that can be answered without the image. &
\surveycircled{3} Distinguishing between the number of edges on a graph and actual cross-modal operations: even with only one edge, answering still requires text to locate the object first and then check the image. Filtering helps to verify whether the question still requires both sources. \\\addlinespace[2.5pt]
\surveyDatasetDate{IntReal (IntReal-100K)}{2026.10}{\cite{r307}}\label{sr:41-17-0} &
\surveycircled{1} Organize real web and video sequences for planning, knowledge, tutorials, and stories, while retaining the role of each image.\allowbreak{} &
\surveycircled{1} Avoid treating variations in tutorial actions, knowledge explanations, and story continuity as mere issues that a single image-text similarity score can resolve. \\
\surveyRowCarry{41-17-0}{41-17-1}{IntReal} &
\surveycircled{2} The criteria for resolution, watermarks and face screening vary by source. Also check whether two images are near duplicates. &
\surveycircled{2} Remove low-quality or redundant segments while avoiding the accidental deletion of necessary information such as character portraits or animated characters. \\
\surveyRowCarry{41-17-1}{41-17-2}{IntReal} &
\surveycircled{3} Color correct the text, mark figures, and annotate diagrams. \surveycircled{4} Build a set, without reviewing target images, verify conditions, and perform manual validation. &
\surveycircled{3} Reduce the risk of tampering when supplementing visual-\allowbreak{}textual correspondences, distinguishing between global and local contexts. \surveycircled{4} Ensure that images continue prior content and avoid retroactively applying lenient standards. \\
\surveyTableEndGuard
\end{longtable}\endgroup

\subsubsection{Video Description and Q\&A}\label{sec:4.2.3}

Video captions describe subjects, actions, and changes over an interval. A question instead determines which attribute, moment, or event must be checked. VTP uses a clip-level description as a text prediction target, while MineDojo \cite{r560} extracts clips from timestamped narration for video-text contrastive learning. Intervals locate an event in time, keyframes and boxes identify supporting objects, and answers that change over time can mark a change of state. What matters is whether the annotation locates the evidence, not the length of the clip.

\paragraph{Timeline and annotation objectives of video captioning and QA data}\label{sec:4.2.3.1}

The timeline uses the entry month rather than the conference year. Entries within a month are unordered.

\begin{figure}[!htb]
\centering
\surveypicture{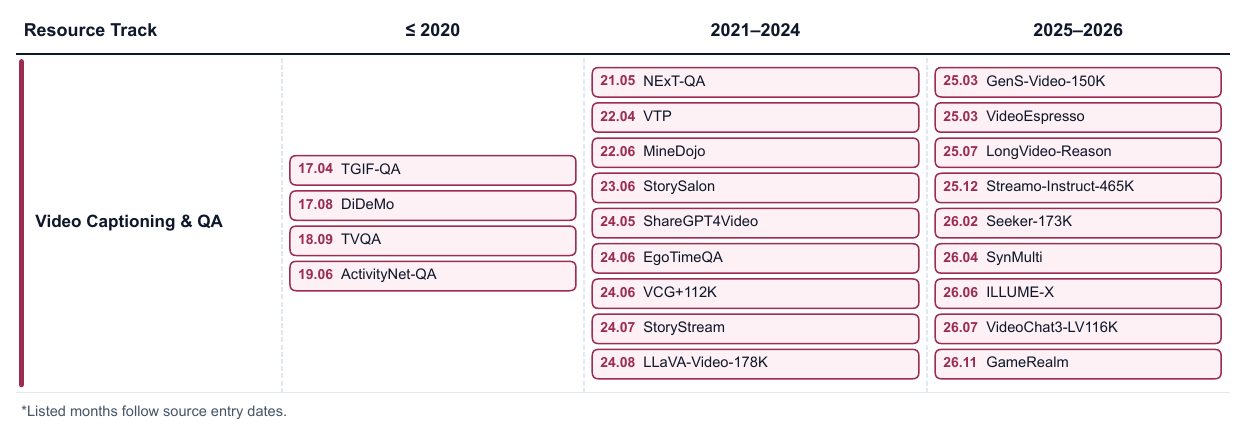}
\surveyfigcaption{Figure 78}{Timeline of 22 video captioning and QA datasets.}
\end{figure}

Early entries already demonstrated two different annotation goals: TGIF-QA \cite{r555} asked about the number of actions and event order, while DiDeMo \cite{r556} required readers to find the corresponding moments in the video based on the description.

\FloatBarrier

Both involved time, but the former tested the correctness of the answer, while the latter tested whether the description could distinguish different moments within the same video. By 2024, ShareGPT4Video \cite{r316}, VCG+112K, and LLaVA-Video-178K \cite{r565} used adjacent keyframe differences, human-generated subtitles, and hierarchical summaries, respectively, to construct video-level descriptions from local observations. Some datasets from 2025 to 2026 further extended the annotation targets to the solution process: GenS-Video-150K \cite{r567} scored relevant frames for the question, Streamo-Instruct-465K \cite{r569} marked when a response was needed, and Seeker-173K \cite{r570} recorded which segments needed to be retrieved before answering. These are parallel developments in annotation design, not sequential stages of technological replacement (Figure 78).

Solid lines indicate actual use of video, Q\&A, or annotations, while the text next to them specifies the reused objects. Dashed lines only indicate clear methodological borrowings. An omitted line is not evidence of disjoint data. The source may fall outside the diagram, or the available documentation may not establish direct reuse.

\begin{figure}[!htb]
\centering
\surveypicture{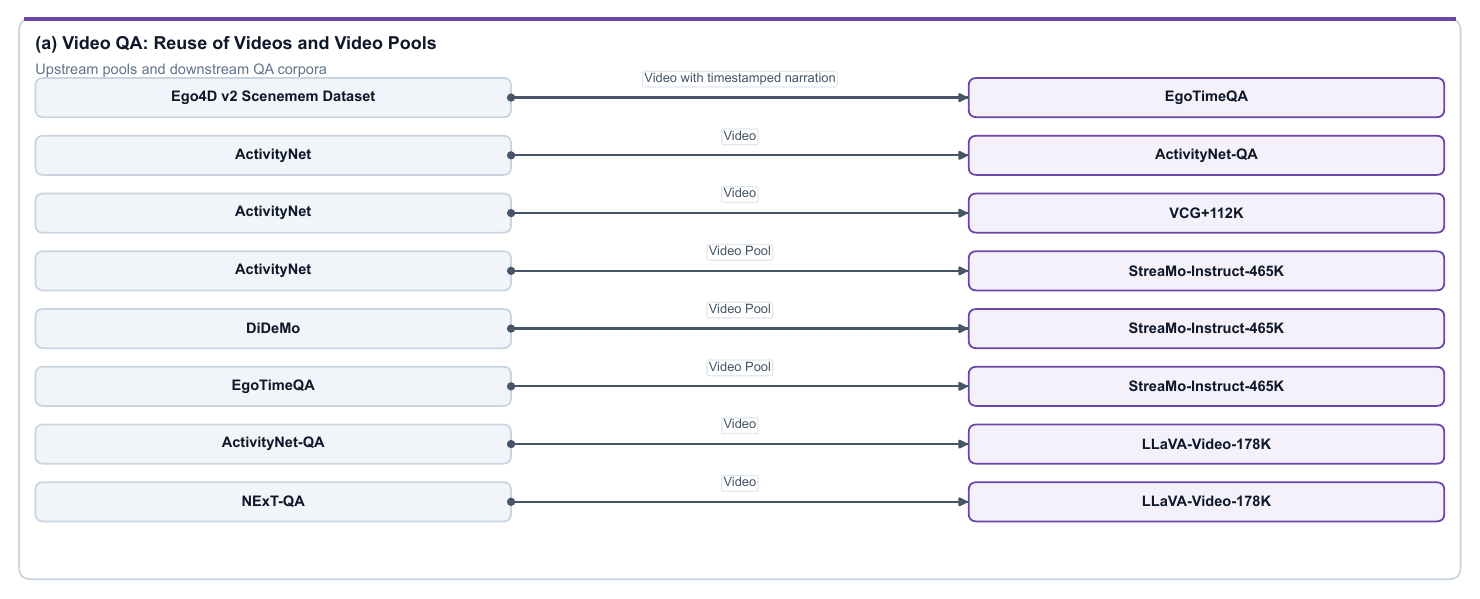}
\surveypanelcaption{Figure 79 (a)}{Video question answering: reuse of videos and video pools.}
\end{figure}

The most distinguishing feature in the figure is \textbf{video reuse and annotation reuse}. LLaVA-Video-178K \cite{r565} filters videos from sources like ActivityNet-QA \cite{r558}, NExT-QA \cite{r559}, and regenerates descriptions and questions on them. This does not mean that the original questions and answers are inherited. In contrast, Streamo-Instruct-465K \cite{r569}, in addition to unified annotation across multiple video sources, directly incorporates 65,000 existing offline questions and answers. Both Streamo-Instruct-465K and Seeker-173K \cite{r570} list their upstream as ``LLaVA-Video,'' so the name is retained in the figure without additional certification of the version or split used.

\FloatBarrier

Similarly, GenS-Video-150K \cite{r567} uses videos from YT-Temporal-1B. Its relationship with ShareGPT4Video \cite{r316} is one of borrowing differential descriptions rather than reusing the video or subtitles. StorySalon \cite{r561} and StoryStream \cite{r564} share a narrative format, but Figure 79 shows no documented transfer between them.

\begin{figure}[htb]
\centering
\surveypicture{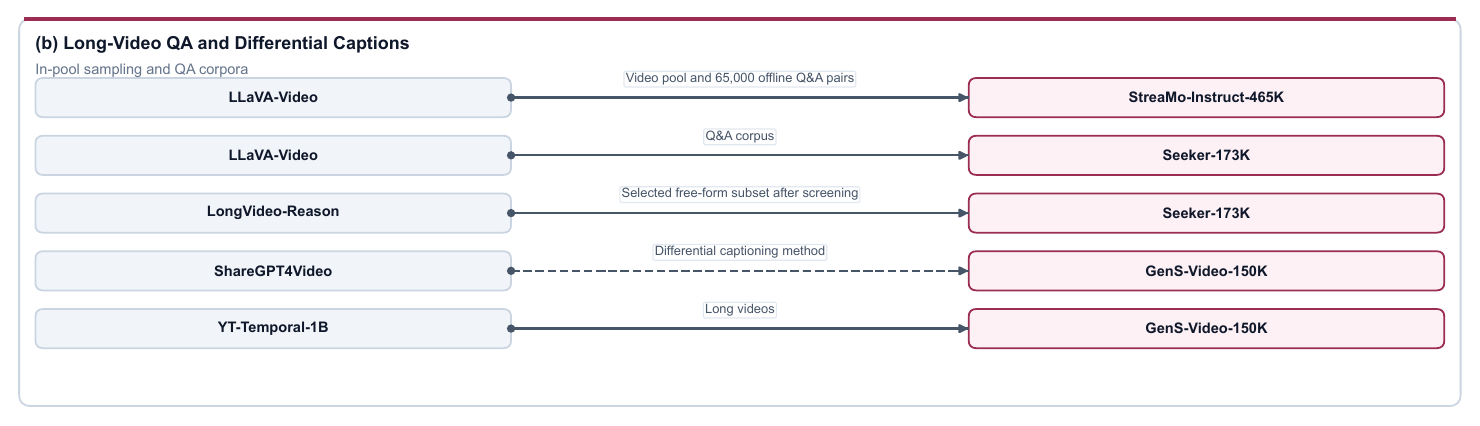}
\surveypanelcaption{Figure 79 (b)}{Long-video QA and differential captions: in-pool sampling and QA corpora.}
\end{figure}

\FloatBarrier

\paragraph{Temporal granularity, caption generation, and verifiable supervision}\label{sec:4.2.3.2}

The diagram summarizes the common construction decisions faced by various datasets, not all of which follow the same sequence of algorithms. The three middle paths correspond to reusing existing text, directly annotating the video frames, and synthesizing visual sequences from seed conditions. The same dataset can combine multiple paths.

\begin{figure}[htb]
\centering
\surveypicture{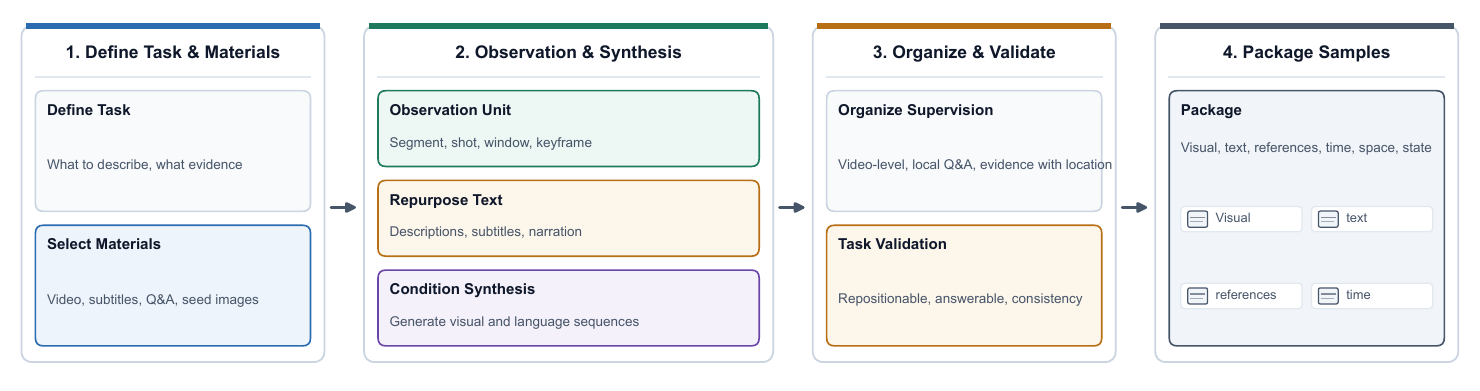}
\surveyfigcaption{Figure 80}{General pipeline from original sources to verifiable supervision samples.}
\end{figure}

\textbf{Task definition determines the time granularity.} When a whole video is paired with a single description, it is not necessary to annotate the start and end times for each word. If an action appears repeatedly in the video, different instances need to be distinguished. DiDeMo \cite{r556} uses a 5-second grid to convert continuous boundaries into selectable intervals. EgoTimeQA \cite{r563} deals with voiceovers that have only single-point timestamps, requiring an initial estimation of sentence windows and subsequent merging of nearby statements. Both ultimately obtain time intervals, but the former comes from human selection and independent repositioning, while the latter is an estimated label that cannot be equated to frame-by-frame verified boundaries (Figure 80).

\textbf{The generation direction of visual and language content determines the source of errors.} For existing subtitles, the primary issue is whether the text aligns with the video at the same time and with the same meaning: StorySalon \cite{r561} uses dynamic time warping to correct misalignments between spoken words and page turns, and writes descriptions of the video frames to distinguish visible facts from the story background. For text generated from the video, the primary issue is whether local descriptions are lost or inaccurate when aggregated: ShareGPT4Video \cite{r316} records changes between adjacent key frames, while VCG+112K uses manually written short subtitles to constrain the merging of frame descriptions. SynMulti \cite{r571} takes the opposite approach, first providing images and future event descriptions, then generating the video. Here, the check is whether the modalities follow the same conditions, rather than treating speculative futures as real footage.

\textbf{Quality assurance should target the evidence claimed by the samples.} For temporal localization, the ability of independent annotators or localization models to retrieve the original interval from the text is more discriminative than the text's fluency. For cross-segment Q\&A, one should check whether the answer can be guessed by looking at a single frame, a single segment, or just reading the question. For tool retrieval trajectories, the marked segments can be extracted to test whether these clues are sufficient to answer. Format checks, deduplication, and manual sampling can be integrated into different stages. Data source isolation, video-level non-overlapping splits, and multi-view filtering as a whole have their own applicable conditions and should not be written as fixed steps for all datasets.

\paragraph{Differentiated designs of video captioning and QA data}\label{sec:4.2.3.3}

\begingroup\surveyTableType
\setlength{\SurveyColSpace}{\dimexpr\linewidth-4\tabcolsep\relax}
\renewcommand{\arraystretch}{1.13}
\begin{longtable}{@{}>{\RaggedRight\arraybackslash}p{0.2\SurveyColSpace}>{\RaggedRight\arraybackslash}p{0.45\SurveyColSpace}>{\RaggedRight\arraybackslash}p{0.35\SurveyColSpace}@{}}
\surveyTableTitle{Table 42}{Differentiated construction of video captioning and QA data}\\[3pt]
\toprule
\rowcolor{surveytablehead}
\textbf{Dataset / date} &
\textbf{Dataset-\allowbreak{}specific design} &
\textbf{Problems addressed} \\
\midrule\endfirsthead
\surveyTableContinuation{Table 42}{Differentiated construction of video captioning and QA data}\\[2pt]
\toprule
\rowcolor{surveytablehead}
\textbf{Dataset / date} &
\textbf{Dataset-\allowbreak{}specific design} &
\textbf{Problems addressed} \\
\midrule\endhead
\midrule\endfoot
\bottomrule\endlastfoot
\surveyDatasetDate{TGIF-QA}{2017.04}{\cite{r555}}\label{sr:42-1-0} &
\surveycircled{1} Record the subject, action and repetition frequency or neighboring event, then use templates to generate questions about the recorded evidence. &
\surveycircled{1} Descriptions often explain what was done but fail to record how many times it was done or what was done before or after. \\
\surveyRowCarry{42-1-0}{42-1-1}{TGIF-QA} &
\surveycircled{2} For frame-level tasks, the original TGIF descriptions are parsed to extract attributes, objects, quantities, and locations to form questions. &
\surveycircled{2} Static information already has textual support, so there is no need to redundantly pay for dynamic annotations. \\
\surveyRowCarry{42-1-1}{42-1-2}{TGIF-QA} &
\surveycircled{3} For multiple-\allowbreak{}choice tasks, semantic equivalents but not equivalent options are identified, and annotations are verified by multiple annotators before being grouped by video. &
\surveycircled{3} At the same time, reduce irrelevant options, synonymous ambiguities, counting discrepancies, and issues of GIFs appearing in multiple partitions. \\\addlinespace[3pt]
\surveyDatasetDate{DiDeMo}{2017.08}{\cite{r556}} &
\surveycircled{1} The videos are segmented into segments of 5 seconds from the longest 30-second video, resulting in 21 continuous candidate intervals. \surveycircled{2} One group marks moments and describes distinctive events. Without seeing those intervals, a second group locates the moments again. Retain only consistent annotations. &
\surveycircled{1} Continuous boundary judgments are converted into a limited set of choices to reduce operational costs and minimize inter-\allowbreak{}annotator differences in boundaries, at the cost of not being able to express arbitrary fine-grained start and end points.\par \surveycircled{2} Descriptions that are correct on their own but can point to multiple locations within the same video are excluded. \\\addlinespace[3pt]
\surveyDatasetDate{TVQA}{2018.09}{\cite{r557}}\label{sr:42-3-0} &
\surveycircled{1} Aligning the scenes of a TV show with subtitle tracks containing speaker information requires questions that combine two modalities and use time references like when, before, or after.\par \surveycircled{2} Mark the intervals needed for answering within a 60-90-second segment, averaging about 10-15 seconds. &
\surveycircled{1} Reduce the possibility of degrading scene question-\allowbreak{}and-\allowbreak{}answer interactions into subtitle reading or static character recognition. \surveycircled{2} Separate the broader context of the entire scene from the specific events that truly support the answer. \\
\surveyRowCarry{42-3-0}{42-3-1}{TVQA} &
\surveycircled{3} Write relevant options that are nearly the same in length, and include independent re-answers and blind tests that only look at the question stem and options. &
\surveycircled{3} Identify options based on length, wording, and other non-visual shortcuts. \\\addlinespace[3pt]
\surveyDatasetDate{ActivityNet-\allowbreak{}QA}{2019.06}{\cite{r558}} &
\surveycircled{1} Untrimmed activity videos are sampled with balanced class labels, and unlabeled videos are randomly sampled. \surveycircled{2} Ten questions are manually written per video, with one question per class, and seven questions left for free. \surveycircled{3} Questions and answers are independently executed, and voting is balanced manually.\par \surveycircled{4} Four engines translate into Chinese, and CIDEr scores require manual re-\allowbreak{}evaluation\allowbreak{}.\allowbreak{} &
\surveycircled{1} Avoid subsets dominated by common activities. \surveycircled{2} Simultaneously cover the spatiotemporal relationships in long videos and natural questions outside templates.\par \surveycircled{3} Identify unanswerable questions to reduce the frequency of single-\allowbreak{}person judgment and answer discrepancies. \surveycircled{4} Concentrate on manual translation rechecks on samples with engine disagreements.\allowbreak{} \\\addlinespace[3pt]
\surveyDatasetDate{NExT-QA}{2021.05}{\cite{r559}}\label{sr:42-5-0} &
\surveycircled{1} From VidOR, videos with interactive elements are selected and annotated for causal, sequential, and descriptive questions, requiring visual evidence at both ends of the causal relationship. &
\surveycircled{1} To prevent commonsense explanations from substituting for observation of visible events, focus annotation on relations visible in the event. \\
\surveyRowCarry{42-5-0}{42-5-1}{NExT-QA} &
\surveycircled{2} Separate annotators ask and answer. Answerers correct or reject poor questions. Exclude videos unsuitable for questions and balance yes/no answers in validation and test. \surveycircled{3} For each nonbinary item, retrieve 50 similar same-type questions with Sentence-BERT. Filter their answers for duplicates and extreme similarity to the correct answer. Sample four distractors, randomize the correct position and review every item. &
\surveycircled{2} An independent answerer can identify an unanswerable question. Balancing yes and no limits a simple answer-frequency shortcut. \surveycircled{3} A near-duplicate distractor may also be correct. An unrelated one can be ruled out without looking at the video. \\\addlinespace[3pt]
\surveyDatasetDate{VTP}{2022.04}{\cite{r291}} &
\surveycircled{1} Collect videos with English descriptions from fewer than ten sites, excluding YouTube and Flickr. \surveycircled{2} Remove irrelevant dates and locations from captions. VTP contains 27 million video-text pairs. \surveycircled{3} Flamingo samples one frame per second and predicts the description from the video. &
\surveycircled{1} The lack of shared source sites is not a video-level check for duplicates.\par \surveycircled{2} Removing irrelevant metadata keeps it out of the prediction target.\par \surveycircled{3} A sentence describes the clip, not the timing of each event. \\\addlinespace[3pt]
\surveyDatasetDate{MineDojo}{2022.06}{\cite{r560}}\label{sr:42-7-0} &
\surveycircled{1} First, relevant Minecraft channels are recalled, and videos are selected based on game categories, English subtitles, viewership, duration, frame size, and age restrictions.\allowbreak{} Harmful content is detected in the accompanying titles and descriptions. &
\surveycircled{1} Balance channel-\allowbreak{}level broad coverage with cross-game noise. \\
\surveyRowCarry{42-7-0}{42-7-1}{MineDojo} &
\surveycircled{2} Match transcript segments to game entities, blocks or items. Randomly expand each matched segment to 16 to 77 tokens and extend the corresponding video clip from its center timestamp to a duration of 8 to 16 seconds. MineCLIP used about 640,000 video-text pairs for contrastive training.\par \surveycircled{3} Video IDs and metadata are published, rather than distributing the original videos directly. &
\surveycircled{2} Convert long-play commentary into localized samples relevant to specific game concepts while preserving necessary context. \surveycircled{3} Separate index releases from copyrighted original media. \\\addlinespace[3pt]
\surveyDatasetDate{StorySalon}{2023.06}{\cite{r561}}\label{sr:42-8-0} &
\surveycircled{1} Using illustrated story reading videos and open-\allowbreak{}licensed e-books, through DINO features to remove adjacent duplicate frames and filter out scenes showing only the reader. &
\surveycircled{1} Additional sources of story and artistic style are introduced to avoid prolonged pauses or intrusive reader sequences in sequences of illustrations.\allowbreak{} \\
\surveyRowCarry{42-8-0}{42-8-1}{StorySalon} &
\surveycircled{2} Use dynamic time warping to align the narrator with key frames, retaining both the story narration and objective visual descriptions on the same frame.\par \surveycircled{3} Detect embedded text, portrait frames, and hands entering the frame, and through masking to repair and retain the mask. &
\surveycircled{2} Separate issues of asynchronous voice and page turning, and psychological narrative not equating to visible facts are addressed. \surveycircled{3} Non-story elements are removed, and users can identify and repair the modified regions. \\\addlinespace[3pt]
\surveyDatasetDate{ShareGPT4Video}{2024.05}{\cite{r316}}\label{sr:42-9-0} &
\surveycircled{1} Selecting videos with different visual complexities and aesthetic qualities, and removing them based on cross-video feature similarity. &
\surveycircled{1} Reduce thematic homogeneity. \\
\surveyRowCarry{42-9-0}{42-9-1}{ShareGPT4Video} &
\surveycircled{2} Comparing the current frame with the previous retained frame, and sampling when significant changes are detected. \surveycircled{3} The Difference Sliding Window (DiffSW) first details the initial frame, then records changes with a double-frame window, and finally integrates the segment.\par \surveycircled{4} Train a specialized descriptor with approximately 40,000 annotated descriptions, expanding the annotations to approximately 4.8 million. &
\surveycircled{2} Avoid repetitive retention of static frames or loss of endings through uniform sampling. \surveycircled{3} Balance initial scene details with subsequent action changes, minimizing repetitive recitation of the same background. \surveycircled{4} Separate expensive fine annotations from large-scale production. \\\addlinespace[3pt]
\surveyDatasetDate{VCG+112K}{2024.06}{\cite{r562}}\label{sr:42-10-0} &
\surveycircled{1} The detection of scene boundaries involves taking one frame per scene, rather than extracting a fixed number of frames per video segment. &
\surveycircled{1} Reduce repetitive frame extraction in short videos and missed scene captures. \\
\surveyRowCarry{42-10-0}{42-10-1}{VCG+112K} &
\surveycircled{2} LLaVA-v1.6 generates dense descriptions at the frame level, which are then merged into video descriptions by GPT-4 based on human-\allowbreak{}generated short subtitles. \surveycircled{3} Approximately 112,000 question-\allowbreak{}answer pairs are generated from the merged text, covering spatial relationships, event sequences, and detailed inquiries. &
\surveycircled{2} Restrict frame-level generation contradictions and irrelevant details with manually annotated subtitles, and restore scene sequences. \surveycircled{3} Ensure questions do not merely rephrase a single video summary. \\\addlinespace[3pt]
\surveyDatasetDate{EgoTimeQA}{2024.06}{\cite{r563}}\label{sr:tight-egotimeqa-0} &
\surveycircled{1} By segmenting the Egocentric intervals, the single-point annotations of Egocentric4D v2 first-person videos are expanded into estimation windows. &
\surveycircled{1} Construct expandable weak temporal supervision from unmarked dialogue. \\
\surveyRowCarry{tight-egotimeqa-0}{tight-egotimeqa-1}{EgoTimeQA} &
\surveycircled{2} The continuous monologues are aggregated to no more than 5 sentences or 30 seconds, generating short past tense question-\allowbreak{}and-\allowbreak{}answer pairs and merging the windows to form about 303,000 ``question-\allowbreak{}answer-\allowbreak{}window'' triplets. \surveycircled{3} Three distractors are synthesized for closed-ended questions. &
\surveycircled{2} Overcome the shortness of single-\allowbreak{}sentence commentary and insufficient context, while retaining traceable fragments. \surveycircled{3} Minimize the impact of synonymous rewrites of open-ended \mbox{answers on evaluation.}\par The blind test and manual verification for the QaEgo4D Close evaluation set do not necessarily mean that all triplets have been individually confirmed by human raters. \\\addlinespace[3pt]
\surveyDatasetDate{StoryStream}{2024.07}{\cite{r564}} &
\surveycircled{1} Choose three animated sequences with fixed roles and stable styles.\par \surveycircled{2} Bind key frames, original subtitles, and frame-\allowbreak{}by-\allowbreak{}frame visual descriptions into basic units. \surveycircled{3} Group every 30 consecutive units into a segment, rewriting the entire story with frame descriptions, subtitles, and background settings, then aligning narration with frames. &
\surveycircled{1} To have a stable reference for cross-frame characters and styles, but also limiting coverage of new characters and realistic scenes. \surveycircled{2} Supplement expressions, actions, and scenes not explicitly mentioned in the dialogue.\par \surveycircled{3} Avoid processing large amounts of high-\allowbreak{}definition frames at once and handle the issue of frame captions that are accurate individually but disconnected over time.\allowbreak{} \\\addlinespace[3pt]
\surveyDatasetDate{LLaVA-\allowbreak{}Video-\allowbreak{}178K}{2024.08}{\cite{r565}}\label{sr:42-13-0} &
\surveycircled{1} From multi-source videos, materials are filtered based on duration, resolution, and changes in camera angles, excluding static or fragmented clips. &
\surveycircled{1} Avoid videos lacking traceable events despite being long. \\
\surveyRowCarry{42-13-0}{42-13-1}{LLaVA-\allowbreak{}Video-\allowbreak{}178K} &
\surveycircled{2} Sampling at 1 frame per second, generating local descriptions every 10 seconds, and recursively summarizing every 30 seconds. &
\surveycircled{2} Simultaneously preserve recent actions and event sequences from earlier stages within limited context. \\
\surveyRowCarry{42-13-1}{42-13-2}{LLaVA-\allowbreak{}Video-\allowbreak{}178K} &
\surveycircled{3} Generating open-ended questions, multiple-\allowbreak{}choice questions, and distractors based on global descriptions, and manually reviewing key subsets. &
\surveycircled{3} Allow the sampler to support multiple supervision forms and reduce the risk of a single question template dominating and spreading synthesis errors. \\\addlinespace[3pt]
\surveyDatasetDate{VideoEspresso}{2025.03}{\cite{r566}} &
\surveycircled{1} Adapting to scene changes, frames are first converted into textual descriptions, and then BGE-M3 is used in the language space to eliminate nearly duplicated frames. \surveycircled{2} Continuous 15 frames are grouped to generate cross-frame questions, with independent models screening subjective or lacking basis questions.\par \surveycircled{3} To extract core frames, key objects, and textual evidence, detection boxes and image-text matching are used to verify entities, and semantic search is employed to recover the original frame timestamps. &
\surveycircled{1} Differentiating scene differences from meaningful semantic changes related to events. \surveycircled{2} Controlling the context length to avoid degrading the task to single-frame recognition. \surveycircled{3} Linking explanations to specific moments or objects, and recovering the original scene when the evidence text is rewritten. \\\addlinespace[3pt]
\surveyDatasetDate{GenS-\allowbreak{}Video-\allowbreak{}150K}{2025.03}{\cite{r567}}\label{sr:42-15-0} &
\surveycircled{1} Extract one frame every 5 seconds and generate differential descriptions within a 50-frame window, synthesizing 12 timestamped questions with basis. &
\surveycircled{1} Provide initial frame selection basis for long video questions simultaneously. \\
\surveyRowCarry{42-15-0}{42-15-1}{GenS-\allowbreak{}Video-\allowbreak{}150K} &
\surveycircled{2} Use CLIP to expand candidate relevant frames from about 5\% to about 30\%, then combine global information to re-evaluate them on a scale of 0-5, resulting in about 20\% of frames having relevant annotations. &
\surveycircled{2} Distinguish between ``key frames,'' ``relevant context,'' and ``frames appearing in the same scene,'' avoiding retaining only the frames occasionally referenced during the generation of questions. \\
\surveyRowCarry{42-15-1}{42-15-2}{GenS-\allowbreak{}Video-\allowbreak{}150K} &
\surveycircled{3} Half of the questions are open-ended, and the other half are five-choice questions, with approximately 1\% of frames containing mismatched scenes. &
\surveycircled{3} Allow the sampler to express uncertainty without forcing the return of a segment for each question. \\\addlinespace[3pt]
\surveyDatasetDate{LongVideo-\allowbreak{}Reason}{2025.07}{\cite{r568}}\label{sr:42-16-0} &
\surveycircled{1} Shot2Story generates slice descriptions for high-\allowbreak{}resolution video frames by extracting object bounding boxes. \surveycircled{2} Constructs samples along the timeline by compressing redundant data. &
\surveycircled{1} Provide indexable events for cross-\allowbreak{}segment reasoning, supplementing geometric information difficult to express with text for precise location judgments.\par \surveycircled{2} Distinguish different inference requirements across different temporal periods. \\
\surveyRowCarry{42-16-0}{42-16-1}{LongVideo-\allowbreak{}Reason} &
\surveycircled{3} Answers each question independently ten times, retaining only correct and incorrect responses. &
\surveycircled{3} Exclude questions that are either too easy or always incorrect based on the model's performance, and the difficulty is relative to the model, not an absolute attribute of the question. \\\addlinespace[3pt]
\surveyDatasetDate{Streamo-\allowbreak{}Instruct-\allowbreak{}465K}{2025.12}{\cite{r569}}\label{sr:42-17-0} &
\surveycircled{1} A source video pool constructs 400,000 streaming samples and 65,000 offline questions. &
\surveycircled{1} Keep incompatible timing conventions from different sources out of a single sequence of labels. \\
\surveyRowCarry{42-17-0}{42-17-1}{Streamo-\allowbreak{}Instruct-\allowbreak{}465K} &
\surveycircled{2} Real-time captions for four types such as spoken text are constructed, with reverse validation for alignment, and binding to time-varying issues. &
\surveycircled{2} Distinguish the temporal meanings of ``current change,'' ``an event just ended,'' and ``the same question has changed''. \\
\surveyRowCarry{42-17-1}{42-17-2}{Streamo-\allowbreak{}Instruct-\allowbreak{}465K} &
\surveycircled{3} Status annotations are updated in real-time. &
\surveycircled{3} Separate events yet to start from those underway without enough evidence and those for which an answer is supported. An early answer need not be a correct one. \\\addlinespace[3pt]
\surveyDatasetDate{Seeker-173K}{2026.02}{\cite{r570}}\label{sr:42-18-0} &
\surveycircled{1} Reconstruct long video question-\allowbreak{}and-\allowbreak{}answer datasets by defining time windows, generating answers for individual segments, and verifying clues. &
\surveycircled{1} Exclude samples where the timestamp appears reasonable but the segment cannot support the answer. \\
\surveyRowCarry{42-18-0}{42-18-1}{Seeker-173K} &
\surveycircled{2} Synthesize trajectories to check logical consistency, construct answers through four combinations, and incorporate correction and free-format responses. &
\surveycircled{2} Make the order, scope, and cost of multi-hop retrievals observable. \\
\surveyRowCarry{42-18-1}{42-18-2}{Seeker-173K} &
\surveycircled{3} Generate answers based on clues and search methods, retaining only the final answer. &
\surveycircled{3} Cover scenarios where no retrieval is needed, where multiple retrievals are necessary, and where the initial retrieval fails, rather than treating the invocation of the retrieval tool itself as the correct target. \\\addlinespace[3pt]
\surveyDatasetDate{SynMulti}{2026.04}{\cite{r571}}\label{sr:42-19-0} &
\surveycircled{1} Using a single MSCOCO image as the visual anchor, retaining instance counting and generating descriptive text and questions for potential future events.\par \surveycircled{2} Using the original image and future description together as the video generation condition. &
\surveycircled{1} Introduce controllable event conditions in static scenarios with instance annotations, without model guessing dependency on counts. \surveycircled{2} Minimize drift in the generation of images, text, and videos by separate subjects and layouts. \\
\surveyRowCarry{42-19-0}{42-19-1}{SynMulti} &
\surveycircled{3} Segmenting objects in the first frame and propagating the mask along the generated video to allow audio generation from the video and text jointly. &
\surveycircled{3} Provide frame-\allowbreak{}by-\allowbreak{}frame pixel supervision for the same object and share scene semantics across selectable audio. Future events are synthesized conditions rather than observations of real later events. \\\addlinespace[3pt]
\surveyDatasetDate{ILLUME-X}{2026.06}{\cite{r572}}\label{sr:42-20-0} &
\surveycircled{1} The video extraction branch employs multi-time window sliding windows to screen frames based on clarity, aesthetics, optical flow, and visual features, generating global, single-frame, and cross-frame descriptions separately. \surveycircled{2} The context generation branch first plans the script, then generates the next frame by semantic differences with the previous frame and adjacent steps. &
\surveycircled{1} Balancing sampling between slow changes and fast actions, distinguishing static attributes from real motion changes.\par \surveycircled{2} Reducing inconsistency and plot discontinuity caused by independent generation of each frame. \\
\surveyRowCarry{42-20-0}{42-20-1}{ILLUME-X} &
\surveycircled{3} The self-\allowbreak{}reflection branch diagnoses the sequence according to the original instruction, iteratively modifies it, and finally reviews it. These three branches jointly constitute about 100,000 self-built samples. &
\surveycircled{3} Providing executable suggestions for missing specified details and discrepancies between text and images, rather than discarding the entire set at the end. \\\addlinespace[3pt]
\surveyDatasetDate{VideoChat3\allowbreak{}-\allowbreak{}LV116K}{2026.07}{\cite{r573}}\label{sr:42-21-0} &
\surveycircled{1} Segment long videos by shot boundaries and shortest and longest temporal limits. &
\surveycircled{1} Avoid truncating complete events or producing fragmented segments when a window ends mid-event. \\
\surveyRowCarry{42-21-0}{42-21-1}{VideoChat3\allowbreak{}-\allowbreak{}LV116K} &
\surveycircled{2} Register entities, actions, transitions, frame text, and timestamps for each segment, and reconstruct the full ``evidence ledger'' after verification by auxiliary models.\par \surveycircled{3} Generate single/\allowbreak{}multi-\allowbreak{}interval localization, event timelines, and cross-\allowbreak{}segment questions based on the same ledger, and filter samples that can be answered by single frame, isolated clips, or pure linguistic priors. &
\surveycircled{2} Ensure local facts are retrievable to reduce redundant or contradictory descriptions entering the global timeline. \surveycircled{3} Differentiate between ``the question comes from a long video'' and ``the answer indeed requires segment-\allowbreak{}level evidence,'' and reuse the same set of annotated trustworthy clips. \\\addlinespace[3pt]
\surveyDatasetDate{GameRealm}{2026.11}{\cite{r574}} &
\surveycircled{1} The engine synchronizes camera views, depth, poses, controls, audio and point trajectories. \surveycircled{2} Reject examples that fail any check on completeness, motion consistency or image quality. \surveycircled{3} Fuse local descriptions from the main viewpoint, keeping model-written descriptions distinct from geometric ground truth. &
\surveycircled{1} Engine records reduce errors from inferring geometry or actions from rendered images, while preserving purposeful interaction and scene coverage. \surveycircled{2} A distorted or unsynchronized view can invalidate correspondence across cameras. \surveycircled{3} Captions use information not visible from one view. Motion, control inputs and geometry remain independently verifiable. \\
\surveyTableEndGuard
\end{longtable}\endgroup

\subsection*{Chapter Summary}\phantomsection\addcontentsline{toc}{subsection}{Chapter Summary}

Vision mid-training varies what must be recovered from visual evidence. Captions link images to descriptions, grounding identifies instances or regions, document annotations recover reading order and structure, and code can reconstruct a rendered object. Multi-image, GUI, and video tasks also specify how evidence changes across pages, screens, or time. Independent image-text pairs provide direct local supervision. Interleaved samples preserve relations across observations that independent pairs omit. Neither format nor sample frequency establishes reasoning ability.

%% file: sections/outlook.tex
\section{Conclusion and Outlook}\label{sec:5}

Corpus size describes how much material is available, not what a training example can teach. Web deduplication changes how often a model sees a passage. Document parsing determines whether a number can still be traced to its row, column, and unit. A tool trace can expose the observation that prompted the next action, while a video annotation can identify the frames needed to answer a question. Across text and vision, the consequential choices are the unit of sampling, the evidence preserved within that unit, and the target used for training.

Four uncertainties recur across the surveyed datasets. Rewriting a source can diversify its expression without adding an independent fact, and repeated synthesis can propagate the same error. Removing duplicates within a corpus does not establish that its evaluation set is uncontaminated: the unit of comparison may be a document, a passage, or a short matching sequence. Licenses, redistribution rights, and personal information require separate checks and cannot be inferred from public availability. Finally, sample proportions do not measure token exposure across modalities. Reported results do not establish a single exchange rate between additional text, images, interleaved pages, and video.

\textbf{Measuring training utility.} Compare data recipes with the same model initialization, training budget, and evaluation protocol. Versioned sources, processing histories, deduplication signatures, and licenses let readers trace mixture changes to specific operations. Report what was removed or reweighted alongside the final corpus size.

\textbf{Verifying supervision.} The verification method should match the claim. A layout annotation can be checked against page coordinates, a temporal claim against the relevant interval, and an agent's reported state change against a replay in a resettable environment. Model scoring and human review remain useful when no executable check exists, but neither should be reported as execution evidence. Recording which check a sample passed enables later users to set a different acceptance threshold without reconstructing the entire dataset.

\textbf{Iterative data construction.} A model can generate examples, train on those a verifier accepts, and repeat. Do later rounds add independently supported knowledge or reproduce what the generator and verifier already favor? Distinguishing the two requires external sources, independent checks, and evaluations held outside the loop.